\documentclass[11pt,letterpaper]{article}
\usepackage[T1]{fontenc}
\usepackage[margin=1in]{geometry}
\usepackage{amsmath,amssymb,amsthm,bm,mathtools}
\usepackage{newtxtext}
\usepackage{algorithm,algpseudocode}
\usepackage{booktabs,enumitem,microtype,graphicx,xcolor}
\usepackage{array,makecell,adjustbox,multirow}
\usepackage{acro}
\usepackage[authoryear,round]{natbib}
\usepackage{tikz}
\usetikzlibrary{arrows.meta}
\usepackage{placeins}
\usepackage{hyperref}
\hypersetup{hidelinks,pdftitle={Decision-Aware Bayesian Active Learning with Strictly Proper Scores},
  pdfauthor={Lan Du, Xiangwen Yang, Jianping Gou, Gang Liu}}
\setlist{nosep,leftmargin=*}

\let\amsmathEqref\eqref

\usepackage{amsmath,amsfonts,bm}

\def\eqref#1{equation~\ref{#1}}

\def\1{\bm{1}}

\def\ri{{\textnormal{i}}}

\DeclareMathAlphabet{\mathsfit}{\encodingdefault}{\sfdefault}{m}{sl}
\SetMathAlphabet{\mathsfit}{bold}{\encodingdefault}{\sfdefault}{bx}{n}

\newcommand{\E}{\mathbb{E}}

\newcommand{\KL}{D_{\mathrm{KL}}}

\let\eqref\amsmathEqref
\makeatletter
\@ifundefined{setnum}{%
  \newcommand{\setnum}[2]{\expandafter\gdef\csname num@#1\endcsname{#2}}%
  \newcommand{\num}[1]{\@ifundefined{num@#1}{\textcolor{red}{\textbf{??#1}}}{\csname num@#1\endcsname}}%
}{}
\makeatother

\setnum{e1.quad.pctunderbound}{100.0}
\setnum{e1.mcquad.pctunderbound}{100.0}
\setnum{e1.identity.err}{1e-15}
\setnum{e1.converge.agreement}{1.00}
\setnum{e1.acq.speedup}{1.5}
\setnum{e1.acq.speedup.soft}{1.4}
\setnum{e1.acq.speedup.bemps}{1.3}
\setnum{e1.acq.speedup.legacy}{1.4}
\setnum{e1.converge.queries}{30}
\setnum{e1.pick.k2legacy}{100.0}
\setnum{e1.pick.k2bv}{52.3}
\setnum{e1.pick.k5legacy}{65.3}
\setnum{e1.pick.k5bv}{27.0}
\setnum{e1.pick.k5bvsoft}{46.7}
\setnum{e1.dispersion.err}{1e-15}
\setnum{e1.dispersion.nonneg}{yes}
\setnum{e1.martingale.err}{6e-16}
\setnum{e1.martingale.pass}{yes}
\setnum{e1.vn.decaymin}{943}
\setnum{e1.vn.decaymax}{1213193}
\setnum{e1.vn.nfam}{8}
\setnum{e1.vn.nincr}{0}
\setnum{e1.vn.nsteps}{29}

\setnum{master.random.auroc}{0.940}
\setnum{master.random.auprc}{0.743}
\setnum{master.random.ece}{0.052}
\setnum{master.random.brier}{0.375}
\setnum{master.random.nll}{0.923}
\setnum{master.random.netben}{0.060}
\setnum{master.random.util}{-0.42}
\setnum{master.random.sevrec}{0.932}
\setnum{master.bemps.auroc}{0.937}
\setnum{master.bemps.auprc}{0.729}
\setnum{master.bemps.ece}{0.059}
\setnum{master.bemps.brier}{0.401}
\setnum{master.bemps.nll}{0.987}
\setnum{master.bemps.netben}{0.061}
\setnum{master.bemps.util}{-0.43}
\setnum{master.bemps.sevrec}{0.936}
\setnum{master.wce.auroc}{0.928}
\setnum{master.wce.auprc}{0.730}
\setnum{master.wce.ece}{0.051}
\setnum{master.wce.brier}{0.396}
\setnum{master.wce.nll}{1.033}
\setnum{master.wce.netben}{0.061}
\setnum{master.wce.util}{-0.42}
\setnum{master.wce.sevrec}{0.945}
\setnum{master.dusal.auroc}{0.932}
\setnum{master.dusal.auprc}{0.739}
\setnum{master.dusal.ece}{0.043}
\setnum{master.dusal.brier}{0.393}
\setnum{master.dusal.nll}{0.924}
\setnum{master.dusal.netben}{0.062}
\setnum{master.dusal.util}{-0.42}
\setnum{master.dusal.sevrec}{0.935}
\setnum{master.bald.auroc}{0.937}
\setnum{master.bald.auprc}{0.730}
\setnum{master.bald.ece}{0.061}
\setnum{master.bald.brier}{0.406}
\setnum{master.bald.nll}{0.999}
\setnum{master.bald.netben}{0.061}
\setnum{master.bald.util}{-0.43}
\setnum{master.bald.sevrec}{0.935}
\setnum{master.batchbald.auroc}{0.936}
\setnum{master.batchbald.auprc}{0.729}
\setnum{master.batchbald.ece}{0.059}
\setnum{master.batchbald.brier}{0.407}
\setnum{master.batchbald.nll}{1.005}
\setnum{master.batchbald.netben}{0.061}
\setnum{master.batchbald.util}{-0.43}
\setnum{master.batchbald.sevrec}{0.935}
\setnum{master.badge.auroc}{0.941}
\setnum{master.badge.auprc}{0.754}
\setnum{master.badge.ece}{0.049}
\setnum{master.badge.brier}{0.376}
\setnum{master.badge.nll}{0.934}
\setnum{master.badge.netben}{0.062}
\setnum{master.badge.util}{-0.41}
\setnum{master.badge.sevrec}{0.935}
\setnum{master.coreset.auroc}{0.942}
\setnum{master.coreset.auprc}{0.752}
\setnum{master.coreset.ece}{0.063}
\setnum{master.coreset.brier}{0.382}
\setnum{master.coreset.nll}{0.951}
\setnum{master.coreset.netben}{0.062}
\setnum{master.coreset.util}{-0.42}
\setnum{master.coreset.sevrec}{0.936}
\setnum{master.entropy.auroc}{0.930}
\setnum{master.entropy.auprc}{0.719}
\setnum{master.entropy.ece}{0.068}
\setnum{master.entropy.brier}{0.409}
\setnum{master.entropy.nll}{1.044}
\setnum{master.entropy.netben}{0.061}
\setnum{master.entropy.util}{-0.44}
\setnum{master.entropy.sevrec}{0.933}
\setnum{master.margin.auroc}{0.930}
\setnum{master.margin.auprc}{0.731}
\setnum{master.margin.ece}{0.052}
\setnum{master.margin.brier}{0.390}
\setnum{master.margin.nll}{1.013}
\setnum{master.margin.netben}{0.061}
\setnum{master.margin.util}{-0.42}
\setnum{master.margin.sevrec}{0.934}

\setnum{e0.path.fullsupauroc}{0.958}
\setnum{stats.nseeds}{10}
\setnum{stats.ece.delta}{-0.016}
\setnum{stats.ece.ci}{0.006}
\setnum{stats.ece.mde}{0.007}
\setnum{stats.ece.p}{0.0020}
\setnum{stats.ece.padj}{0.0039}
\setnum{stats.ece.sig}{yes}
\setnum{stats.brier.delta}{-0.008}
\setnum{stats.brier.ci}{0.014}
\setnum{stats.brier.mde}{0.017}
\setnum{stats.brier.p}{0.0801}
\setnum{stats.brier.padj}{0.0801}
\setnum{stats.brier.sig}{no}
\setnum{stats.netben.delta}{+0.001}
\setnum{stats.netben.ci}{0.001}
\setnum{stats.netben.mde}{0.001}
\setnum{stats.netben.p}{\ensuremath{<}0.0001}
\setnum{stats.netben.padj}{\ensuremath{<}0.0001}
\setnum{stats.netben.sig}{yes}
\setnum{stats.auroc.delta}{-0.005}
\setnum{stats.auroc.tostp}{0.5014}
\setnum{stats.auroc.equiv}{no}
\setnum{stats.netben.nimargin}{0.01}
\setnum{stats.netben.supp}{0.0068}
\setnum{stats.netben.nislack}{10}
\setnum{stats.badge.ece.delta}{-0.006}
\setnum{stats.badge.ece.ci}{0.003}
\setnum{stats.badge.ece.mde}{0.004}
\setnum{stats.badge.ece.p}{0.0010}
\setnum{stats.badge.brier.delta}{+0.017}
\setnum{stats.badge.brier.ci}{0.010}
\setnum{stats.badge.brier.mde}{0.011}
\setnum{stats.badge.brier.p}{0.9971}

\setnum{xstats.pathmnist.nseeds}{10}
\setnum{xstats.pathmnist.ece.delta}{-0.016}
\setnum{xstats.pathmnist.ece.ci}{0.006}
\setnum{xstats.pathmnist.ece.p}{0.0020}
\setnum{xstats.pathmnist.ece.mde}{0.007}
\setnum{xstats.pathmnist.netben.delta}{+0.001}
\setnum{xstats.pathmnist.netben.ci}{0.001}
\setnum{xstats.pathmnist.netben.p}{\ensuremath{<}0.0001}
\setnum{xstats.pathmnist.auroc.delta}{-0.005}
\setnum{xstats.pathmnist.auroc.tostp}{0.5014}
\setnum{xstats.pathmnist.auroc.equiv}{no}
\setnum{xstats.dermamnist.nseeds}{10}
\setnum{xstats.dermamnist.ece.delta}{-0.018}
\setnum{xstats.dermamnist.ece.ci}{0.004}
\setnum{xstats.dermamnist.ece.p}{0.0010}
\setnum{xstats.dermamnist.ece.mde}{0.005}
\setnum{xstats.dermamnist.netben.delta}{-0.000}
\setnum{xstats.dermamnist.netben.ci}{0.001}
\setnum{xstats.dermamnist.netben.p}{\ensuremath{<}0.0001}
\setnum{xstats.dermamnist.auroc.delta}{-0.009}
\setnum{xstats.dermamnist.auroc.tostp}{0.9844}
\setnum{xstats.dermamnist.auroc.equiv}{no}
\setnum{xstats.bloodmnist.nseeds}{10}
\setnum{xstats.bloodmnist.ece.delta}{-0.005}
\setnum{xstats.bloodmnist.ece.ci}{0.002}
\setnum{xstats.bloodmnist.ece.p}{0.0010}
\setnum{xstats.bloodmnist.ece.mde}{0.002}
\setnum{xstats.bloodmnist.netben.delta}{+0.000}
\setnum{xstats.bloodmnist.netben.ci}{0.001}
\setnum{xstats.bloodmnist.netben.p}{\ensuremath{<}0.0001}
\setnum{xstats.bloodmnist.auroc.delta}{-0.000}
\setnum{xstats.bloodmnist.auroc.tostp}{0.0000}
\setnum{xstats.bloodmnist.auroc.equiv}{yes}
\setnum{xstats.pneumoniamnist.nseeds}{10}
\setnum{xstats.pneumoniamnist.ece.delta}{-0.002}
\setnum{xstats.pneumoniamnist.ece.ci}{0.003}
\setnum{xstats.pneumoniamnist.ece.p}{0.1162}
\setnum{xstats.pneumoniamnist.ece.mde}{0.004}
\setnum{xstats.pneumoniamnist.netben.delta}{\na}
\setnum{xstats.pneumoniamnist.netben.ci}{\na}
\setnum{xstats.pneumoniamnist.netben.p}{\na}
\setnum{xstats.pneumoniamnist.auroc.delta}{-0.001}
\setnum{xstats.pneumoniamnist.auroc.tostp}{0.0164}
\setnum{xstats.pneumoniamnist.auroc.equiv}{yes}
\setnum{xstats.retinamnist.nseeds}{5}
\setnum{xstats.retinamnist.ece.delta}{-0.027}
\setnum{xstats.retinamnist.ece.ci}{0.022}
\setnum{xstats.retinamnist.ece.p}{0.0312}
\setnum{xstats.retinamnist.ece.mde}{0.024}
\setnum{xstats.retinamnist.netben.delta}{+0.004}
\setnum{xstats.retinamnist.netben.ci}{0.011}
\setnum{xstats.retinamnist.netben.p}{0.0112}
\setnum{xstats.retinamnist.auroc.delta}{+0.000}
\setnum{xstats.retinamnist.auroc.tostp}{0.1113}
\setnum{xstats.retinamnist.auroc.equiv}{no}
\setnum{xstats.octmnist.nseeds}{5}
\setnum{xstats.octmnist.ece.delta}{-0.027}
\setnum{xstats.octmnist.ece.ci}{0.013}
\setnum{xstats.octmnist.ece.p}{0.0312}
\setnum{xstats.octmnist.ece.mde}{0.015}
\setnum{xstats.octmnist.netben.delta}{-0.000}
\setnum{xstats.octmnist.netben.ci}{0.003}
\setnum{xstats.octmnist.netben.p}{0.0004}
\setnum{xstats.octmnist.auroc.delta}{-0.001}
\setnum{xstats.octmnist.auroc.tostp}{0.0342}
\setnum{xstats.octmnist.auroc.equiv}{yes}
\setnum{xstats.ade.nseeds}{10}
\setnum{xstats.ade.ece.delta}{-0.028}
\setnum{xstats.ade.ece.ci}{0.003}
\setnum{xstats.ade.ece.p}{0.0010}
\setnum{xstats.ade.ece.mde}{0.004}
\setnum{xstats.ade.netben.delta}{\na}
\setnum{xstats.ade.netben.ci}{\na}
\setnum{xstats.ade.netben.p}{\na}
\setnum{xstats.ade.auroc.delta}{+0.001}
\setnum{xstats.ade.auroc.tostp}{0.0019}
\setnum{xstats.ade.auroc.equiv}{yes}
\setnum{xstats.medabstracts.nseeds}{10}
\setnum{xstats.medabstracts.ece.delta}{-0.033}
\setnum{xstats.medabstracts.ece.ci}{0.008}
\setnum{xstats.medabstracts.ece.p}{0.0010}
\setnum{xstats.medabstracts.ece.mde}{0.009}
\setnum{xstats.medabstracts.netben.delta}{+0.001}
\setnum{xstats.medabstracts.netben.ci}{0.001}
\setnum{xstats.medabstracts.netben.p}{\ensuremath{<}0.0001}
\setnum{xstats.medabstracts.auroc.delta}{-0.001}
\setnum{xstats.medabstracts.auroc.tostp}{0.0011}
\setnum{xstats.medabstracts.auroc.equiv}{yes}

\setnum{master.random.acc}{0.742}
\setnum{master.random.macrof1}{0.689}
\setnum{master.random.utilreg}{0.377}
\setnum{master.random.debece}{0.046}
\setnum{master.random.nbadv}{+0.144}
\setnum{master.bemps.acc}{0.724}
\setnum{master.bemps.macrof1}{0.671}
\setnum{master.bemps.utilreg}{0.370}
\setnum{master.bemps.debece}{0.047}
\setnum{master.bemps.nbadv}{+0.145}
\setnum{master.wce.acc}{0.729}
\setnum{master.wce.macrof1}{0.674}
\setnum{master.wce.utilreg}{0.364}
\setnum{master.wce.debece}{0.044}
\setnum{master.wce.nbadv}{+0.144}
\setnum{master.dusal.acc}{0.729}
\setnum{master.dusal.macrof1}{0.677}
\setnum{master.dusal.utilreg}{0.371}
\setnum{master.dusal.debece}{0.038}
\setnum{master.dusal.nbadv}{+0.148}
\setnum{master.badge.debece}{0.045}

\setnum{b3.target}{0.05}
\setnum{b3.dusal.labels}{1156}
\setnum{b3.bemps.labels}{2182}
\setnum{b3.savings}{47}

\setnum{prov.pathmnist.verdict}{clean}
\setnum{prov.pathmnist.offset}{0.0000}
\setnum{prov.pathmnist.ratio}{0.00}
\setnum{prov.dermamnist.verdict}{clean}
\setnum{prov.dermamnist.offset}{0.0000}
\setnum{prov.dermamnist.ratio}{0.00}
\setnum{prov.bloodmnist.verdict}{clean}
\setnum{prov.bloodmnist.offset}{0.0000}
\setnum{prov.bloodmnist.ratio}{0.00}
\setnum{prov.pneumoniamnist.verdict}{clean}
\setnum{prov.pneumoniamnist.offset}{0.0000}
\setnum{prov.pneumoniamnist.ratio}{0.00}
\setnum{prov.retinamnist.verdict}{clean}
\setnum{prov.retinamnist.offset}{0.0000}
\setnum{prov.retinamnist.ratio}{0.00}
\setnum{prov.octmnist.verdict}{clean}
\setnum{prov.octmnist.offset}{0.0000}
\setnum{prov.octmnist.ratio}{0.00}
\setnum{prov.breastmnist.verdict}{clean}
\setnum{prov.breastmnist.offset}{0.0000}
\setnum{prov.breastmnist.ratio}{0.00}
\setnum{prov.isic2020.verdict}{clean}
\setnum{prov.isic2020.offset}{0.0000}
\setnum{prov.isic2020.ratio}{0.00}
\setnum{prov.ade.verdict}{minor}
\setnum{prov.ade.offset}{0.0002}
\setnum{prov.ade.ratio}{0.01}
\setnum{prov.medabstracts.verdict}{minor}
\setnum{prov.medabstracts.offset}{0.0003}
\setnum{prov.medabstracts.ratio}{0.01}
\setnum{prov.ncontaminated}{0}
\setnum{prov.contaminated}{none}

\setnum{master.pathmnist.nseeds}{10}
\setnum{master.dermamnist.nseeds}{10}
\setnum{master.bloodmnist.nseeds}{10}
\setnum{master.pneumoniamnist.nseeds}{10}
\setnum{master.retinamnist.nseeds}{5}
\setnum{master.octmnist.nseeds}{5}
\setnum{master.breastmnist.nseeds}{10}
\setnum{master.isic2020.nseeds}{5}
\setnum{master.ade.nseeds}{10}
\setnum{master.medabstracts.nseeds}{10}
\setnum{master.nseeds}{10}

\setnum{decomp.pathmnist.acq}{+0.0007}
\setnum{decomp.pathmnist.acqp}{0.695}
\setnum{decomp.pathmnist.proper}{-0.0203}
\setnum{decomp.pathmnist.properp}{0.002}
\setnum{decomp.pathmnist.tailor}{+0.0008}
\setnum{decomp.pathmnist.tailorp}{0.375}
\setnum{decomp.pathmnist.head}{-0.0161}
\setnum{decomp.pathmnist.headp}{0.004}
\setnum{decomp.dermamnist.acq}{+0.0019}
\setnum{decomp.dermamnist.acqp}{0.432}
\setnum{decomp.dermamnist.proper}{-0.0182}
\setnum{decomp.dermamnist.properp}{0.002}
\setnum{decomp.dermamnist.tailor}{+0.0006}
\setnum{decomp.dermamnist.tailorp}{0.922}
\setnum{decomp.dermamnist.head}{-0.0185}
\setnum{decomp.dermamnist.headp}{0.002}
\setnum{decomp.bloodmnist.acq}{-0.0008}
\setnum{decomp.bloodmnist.acqp}{0.492}
\setnum{decomp.bloodmnist.proper}{-0.0050}
\setnum{decomp.bloodmnist.properp}{0.006}
\setnum{decomp.bloodmnist.tailor}{+0.0005}
\setnum{decomp.bloodmnist.tailorp}{0.770}
\setnum{decomp.bloodmnist.head}{-0.0049}
\setnum{decomp.bloodmnist.headp}{0.002}
\setnum{decomp.pneumoniamnist.acq}{+0.0000}
\setnum{decomp.pneumoniamnist.acqp}{1.000}
\setnum{decomp.pneumoniamnist.proper}{+0.0001}
\setnum{decomp.pneumoniamnist.properp}{1.000}
\setnum{decomp.pneumoniamnist.tailor}{-0.0020}
\setnum{decomp.pneumoniamnist.tailorp}{0.492}
\setnum{decomp.pneumoniamnist.head}{-0.0019}
\setnum{decomp.pneumoniamnist.headp}{0.232}
\setnum{decomp.retinamnist.acq}{+0.0025}
\setnum{decomp.retinamnist.acqp}{0.438}
\setnum{decomp.retinamnist.proper}{-0.0057}
\setnum{decomp.retinamnist.properp}{0.312}
\setnum{decomp.retinamnist.tailor}{-0.0120}
\setnum{decomp.retinamnist.tailorp}{0.094}
\setnum{decomp.retinamnist.head}{-0.0267}
\setnum{decomp.retinamnist.headp}{0.062}
\setnum{decomp.octmnist.acq}{+0.0005}
\setnum{decomp.octmnist.acqp}{0.695}
\setnum{decomp.octmnist.proper}{-0.0248}
\setnum{decomp.octmnist.properp}{0.002}
\setnum{decomp.octmnist.tailor}{+0.0036}
\setnum{decomp.octmnist.tailorp}{0.232}
\setnum{decomp.octmnist.head}{-0.0270}
\setnum{decomp.octmnist.headp}{0.062}
\setnum{decomp.breastmnist.acq}{+0.0000}
\setnum{decomp.breastmnist.acqp}{1.000}
\setnum{decomp.breastmnist.proper}{-0.0070}
\setnum{decomp.breastmnist.properp}{0.232}
\setnum{decomp.breastmnist.tailor}{+0.0076}
\setnum{decomp.breastmnist.tailorp}{0.105}
\setnum{decomp.breastmnist.head}{+0.0006}
\setnum{decomp.breastmnist.headp}{1.000}
\setnum{decomp.isic2020.acq}{+0.0000}
\setnum{decomp.isic2020.acqp}{1.000}
\setnum{decomp.isic2020.proper}{-0.0062}
\setnum{decomp.isic2020.properp}{0.062}
\setnum{decomp.isic2020.tailor}{+0.0029}
\setnum{decomp.isic2020.tailorp}{0.438}
\setnum{decomp.isic2020.head}{-0.0034}
\setnum{decomp.isic2020.headp}{0.312}
\setnum{decomp.ade.acq}{-0.0004}
\setnum{decomp.ade.acqp}{0.695}
\setnum{decomp.ade.proper}{-0.0320}
\setnum{decomp.ade.properp}{0.002}
\setnum{decomp.ade.tailor}{+0.0044}
\setnum{decomp.ade.tailorp}{0.105}
\setnum{decomp.ade.head}{-0.0284}
\setnum{decomp.ade.headp}{0.002}
\setnum{decomp.medabstracts.acq}{-0.0008}
\setnum{decomp.medabstracts.acqp}{0.625}
\setnum{decomp.medabstracts.proper}{-0.0294}
\setnum{decomp.medabstracts.properp}{0.004}
\setnum{decomp.medabstracts.tailor}{-0.0001}
\setnum{decomp.medabstracts.tailorp}{0.922}
\setnum{decomp.medabstracts.head}{-0.0326}
\setnum{decomp.medabstracts.headp}{0.002}
\setnum{decomp.mean.acq}{+0.0004}
\setnum{decomp.mean.proper}{-0.0149}
\setnum{decomp.mean.tailor}{+0.0006}
\setnum{decomp.mean.head}{-0.0159}
\setnum{decomp.cleanmean.acq}{+0.0004}
\setnum{decomp.cleanmean.proper}{-0.0149}
\setnum{decomp.cleanmean.tailor}{+0.0006}
\setnum{decomp.cleanmean.head}{-0.0159}
\setnum{decomp.nsig.acq}{0}
\setnum{decomp.nsig.proper}{6}
\setnum{decomp.nsig.tailor}{0}
\setnum{decomp.nsig.head}{5}
\setnum{decomp.ndom.acq}{10}
\setnum{decomp.ndom.proper}{10}
\setnum{decomp.ndom.tailor}{10}
\setnum{decomp.ndom.head}{10}
\setnum{decomp.propershare}{94}
\setnum{decomp.tailorshare}{6}
\setnum{decomp.residual}{-0.0020}
\setnum{decomp.ncleandom}{10}
\setnum{decomp.r0share}{91}
\setnum{decomp.r0ndom}{10}

\setnum{sched.pathmnist.k}{9}
\setnum{sched.pathmnist.ninit}{200}
\setnum{sched.pathmnist.perclass}{22}
\setnum{sched.pathmnist.batch}{500}
\setnum{sched.pathmnist.budget}{5000}
\setnum{sched.pathmnist.rounds}{11}
\setnum{sched.pathmnist.epochs}{50}
\setnum{sched.pathmnist.ens}{5}
\setnum{sched.pathmnist.refn}{1024}
\setnum{sched.pathmnist.arch}{resnet18}
\setnum{sched.pathmnist.parity}{yes}
\setnum{sched.dermamnist.k}{7}
\setnum{sched.dermamnist.ninit}{140}
\setnum{sched.dermamnist.perclass}{20}
\setnum{sched.dermamnist.batch}{200}
\setnum{sched.dermamnist.budget}{2000}
\setnum{sched.dermamnist.rounds}{11}
\setnum{sched.dermamnist.epochs}{50}
\setnum{sched.dermamnist.ens}{5}
\setnum{sched.dermamnist.refn}{1024}
\setnum{sched.dermamnist.arch}{resnet18}
\setnum{sched.dermamnist.parity}{no}
\setnum{sched.bloodmnist.k}{8}
\setnum{sched.bloodmnist.ninit}{160}
\setnum{sched.bloodmnist.perclass}{20}
\setnum{sched.bloodmnist.batch}{200}
\setnum{sched.bloodmnist.budget}{2000}
\setnum{sched.bloodmnist.rounds}{11}
\setnum{sched.bloodmnist.epochs}{50}
\setnum{sched.bloodmnist.ens}{5}
\setnum{sched.bloodmnist.refn}{1024}
\setnum{sched.bloodmnist.arch}{resnet18}
\setnum{sched.bloodmnist.parity}{no}
\setnum{sched.pneumoniamnist.k}{2}
\setnum{sched.pneumoniamnist.ninit}{100}
\setnum{sched.pneumoniamnist.perclass}{50}
\setnum{sched.pneumoniamnist.batch}{50}
\setnum{sched.pneumoniamnist.budget}{1000}
\setnum{sched.pneumoniamnist.rounds}{21}
\setnum{sched.pneumoniamnist.epochs}{50}
\setnum{sched.pneumoniamnist.ens}{5}
\setnum{sched.pneumoniamnist.refn}{1024}
\setnum{sched.pneumoniamnist.arch}{resnet18}
\setnum{sched.pneumoniamnist.parity}{yes}
\setnum{sched.retinamnist.k}{5}
\setnum{sched.retinamnist.ninit}{50}
\setnum{sched.retinamnist.perclass}{10}
\setnum{sched.retinamnist.batch}{25}
\setnum{sched.retinamnist.budget}{500}
\setnum{sched.retinamnist.rounds}{21}
\setnum{sched.retinamnist.epochs}{50}
\setnum{sched.retinamnist.ens}{5}
\setnum{sched.retinamnist.refn}{1024}
\setnum{sched.retinamnist.arch}{resnet18}
\setnum{sched.retinamnist.parity}{yes}
\setnum{sched.octmnist.k}{4}
\setnum{sched.octmnist.ninit}{500}
\setnum{sched.octmnist.perclass}{125}
\setnum{sched.octmnist.batch}{500}
\setnum{sched.octmnist.budget}{5000}
\setnum{sched.octmnist.rounds}{11}
\setnum{sched.octmnist.epochs}{50}
\setnum{sched.octmnist.ens}{5}
\setnum{sched.octmnist.refn}{1024}
\setnum{sched.octmnist.arch}{resnet18}
\setnum{sched.octmnist.parity}{yes}
\setnum{sched.breastmnist.k}{2}
\setnum{sched.breastmnist.ninit}{40}
\setnum{sched.breastmnist.perclass}{20}
\setnum{sched.breastmnist.batch}{20}
\setnum{sched.breastmnist.budget}{300}
\setnum{sched.breastmnist.rounds}{16}
\setnum{sched.breastmnist.epochs}{50}
\setnum{sched.breastmnist.ens}{5}
\setnum{sched.breastmnist.refn}{1024}
\setnum{sched.breastmnist.arch}{resnet18}
\setnum{sched.breastmnist.parity}{yes}
\setnum{sched.isic2020.k}{2}
\setnum{sched.isic2020.ninit}{200}
\setnum{sched.isic2020.perclass}{100}
\setnum{sched.isic2020.batch}{200}
\setnum{sched.isic2020.budget}{2000}
\setnum{sched.isic2020.rounds}{11}
\setnum{sched.isic2020.epochs}{50}
\setnum{sched.isic2020.ens}{5}
\setnum{sched.isic2020.refn}{1024}
\setnum{sched.isic2020.arch}{resnet18}
\setnum{sched.isic2020.parity}{yes}
\setnum{sched.ade.k}{2}
\setnum{sched.ade.ninit}{100}
\setnum{sched.ade.perclass}{50}
\setnum{sched.ade.batch}{100}
\setnum{sched.ade.budget}{1500}
\setnum{sched.ade.rounds}{16}
\setnum{sched.ade.epochs}{30}
\setnum{sched.ade.ens}{5}
\setnum{sched.ade.refn}{1024}
\setnum{sched.ade.arch}{mlp}
\setnum{sched.ade.parity}{yes}
\setnum{sched.medabstracts.k}{5}
\setnum{sched.medabstracts.ninit}{100}
\setnum{sched.medabstracts.perclass}{20}
\setnum{sched.medabstracts.batch}{100}
\setnum{sched.medabstracts.budget}{1500}
\setnum{sched.medabstracts.rounds}{16}
\setnum{sched.medabstracts.epochs}{30}
\setnum{sched.medabstracts.ens}{5}
\setnum{sched.medabstracts.refn}{1024}
\setnum{sched.medabstracts.arch}{mlp}
\setnum{sched.medabstracts.parity}{yes}
\setnum{sched.nparityfail}{2}
\setnum{sched.parityfail}{bloodmnist, dermamnist}

\setnum{master.pathmnist.random.auroc}{0.940}
\setnum{master.pathmnist.random.auprc}{0.743}
\setnum{master.pathmnist.random.ece}{0.052}
\setnum{master.pathmnist.random.brier}{0.375}
\setnum{master.pathmnist.random.nll}{0.923}
\setnum{master.pathmnist.random.netben}{0.060}
\setnum{master.pathmnist.random.util}{-0.42}
\setnum{master.pathmnist.random.sevrec}{0.932}
\setnum{master.pathmnist.bemps.auroc}{0.937}
\setnum{master.pathmnist.bemps.auprc}{0.729}
\setnum{master.pathmnist.bemps.ece}{0.059}
\setnum{master.pathmnist.bemps.brier}{0.401}
\setnum{master.pathmnist.bemps.nll}{0.987}
\setnum{master.pathmnist.bemps.netben}{0.061}
\setnum{master.pathmnist.bemps.util}{-0.43}
\setnum{master.pathmnist.bemps.sevrec}{0.936}
\setnum{master.pathmnist.wce.auroc}{0.928}
\setnum{master.pathmnist.wce.auprc}{0.730}
\setnum{master.pathmnist.wce.ece}{0.051}
\setnum{master.pathmnist.wce.brier}{0.396}
\setnum{master.pathmnist.wce.nll}{1.033}
\setnum{master.pathmnist.wce.netben}{0.061}
\setnum{master.pathmnist.wce.util}{-0.42}
\setnum{master.pathmnist.wce.sevrec}{0.945}
\setnum{master.pathmnist.dusal.auroc}{0.932}
\setnum{master.pathmnist.dusal.auprc}{0.739}
\setnum{master.pathmnist.dusal.ece}{0.043}
\setnum{master.pathmnist.dusal.brier}{0.393}
\setnum{master.pathmnist.dusal.nll}{0.924}
\setnum{master.pathmnist.dusal.netben}{0.062}
\setnum{master.pathmnist.dusal.util}{-0.42}
\setnum{master.pathmnist.dusal.sevrec}{0.935}
\setnum{master.dermamnist.random.auroc}{0.873}
\setnum{master.dermamnist.random.auprc}{0.444}
\setnum{master.dermamnist.random.ece}{0.140}
\setnum{master.dermamnist.random.brier}{0.449}
\setnum{master.dermamnist.random.nll}{1.157}
\setnum{master.dermamnist.random.netben}{0.036}
\setnum{master.dermamnist.random.util}{-0.83}
\setnum{master.dermamnist.random.sevrec}{0.751}
\setnum{master.dermamnist.bemps.auroc}{0.878}
\setnum{master.dermamnist.bemps.auprc}{0.480}
\setnum{master.dermamnist.bemps.ece}{0.131}
\setnum{master.dermamnist.bemps.brier}{0.437}
\setnum{master.dermamnist.bemps.nll}{1.120}
\setnum{master.dermamnist.bemps.netben}{0.039}
\setnum{master.dermamnist.bemps.util}{-0.73}
\setnum{master.dermamnist.bemps.sevrec}{0.794}
\setnum{master.dermamnist.wce.auroc}{0.861}
\setnum{master.dermamnist.wce.auprc}{0.447}
\setnum{master.dermamnist.wce.ece}{0.137}
\setnum{master.dermamnist.wce.brier}{0.498}
\setnum{master.dermamnist.wce.nll}{1.211}
\setnum{master.dermamnist.wce.netben}{0.031}
\setnum{master.dermamnist.wce.util}{-0.71}
\setnum{master.dermamnist.wce.sevrec}{0.853}
\setnum{master.dermamnist.dusal.auroc}{0.869}
\setnum{master.dermamnist.dusal.auprc}{0.467}
\setnum{master.dermamnist.dusal.ece}{0.112}
\setnum{master.dermamnist.dusal.brier}{0.436}
\setnum{master.dermamnist.dusal.nll}{1.035}
\setnum{master.dermamnist.dusal.netben}{0.039}
\setnum{master.dermamnist.dusal.util}{-0.75}
\setnum{master.dermamnist.dusal.sevrec}{0.796}
\setnum{master.bloodmnist.random.auroc}{0.978}
\setnum{master.bloodmnist.random.auprc}{0.885}
\setnum{master.bloodmnist.random.ece}{0.037}
\setnum{master.bloodmnist.random.brier}{0.215}
\setnum{master.bloodmnist.random.nll}{0.482}
\setnum{master.bloodmnist.random.netben}{0.054}
\setnum{master.bloodmnist.random.util}{-0.37}
\setnum{master.bloodmnist.random.sevrec}{0.884}
\setnum{master.bloodmnist.bemps.auroc}{0.982}
\setnum{master.bloodmnist.bemps.auprc}{0.907}
\setnum{master.bloodmnist.bemps.ece}{0.026}
\setnum{master.bloodmnist.bemps.brier}{0.184}
\setnum{master.bloodmnist.bemps.nll}{0.400}
\setnum{master.bloodmnist.bemps.netben}{0.059}
\setnum{master.bloodmnist.bemps.util}{-0.32}
\setnum{master.bloodmnist.bemps.sevrec}{0.913}
\setnum{master.bloodmnist.wce.auroc}{0.979}
\setnum{master.bloodmnist.wce.auprc}{0.896}
\setnum{master.bloodmnist.wce.ece}{0.028}
\setnum{master.bloodmnist.wce.brier}{0.202}
\setnum{master.bloodmnist.wce.nll}{0.440}
\setnum{master.bloodmnist.wce.netben}{0.057}
\setnum{master.bloodmnist.wce.util}{-0.33}
\setnum{master.bloodmnist.wce.sevrec}{0.929}
\setnum{master.bloodmnist.dusal.auroc}{0.982}
\setnum{master.bloodmnist.dusal.auprc}{0.907}
\setnum{master.bloodmnist.dusal.ece}{0.021}
\setnum{master.bloodmnist.dusal.brier}{0.183}
\setnum{master.bloodmnist.dusal.nll}{0.390}
\setnum{master.bloodmnist.dusal.netben}{0.059}
\setnum{master.bloodmnist.dusal.util}{-0.31}
\setnum{master.bloodmnist.dusal.sevrec}{0.914}
\setnum{master.pneumoniamnist.random.auroc}{0.932}
\setnum{master.pneumoniamnist.random.auprc}{0.938}
\setnum{master.pneumoniamnist.random.ece}{0.120}
\setnum{master.pneumoniamnist.random.brier}{0.273}
\setnum{master.pneumoniamnist.random.nll}{0.751}
\setnum{master.pneumoniamnist.random.netben}{\na}
\setnum{master.pneumoniamnist.random.util}{-0.22}
\setnum{master.pneumoniamnist.random.sevrec}{\na}
\setnum{master.pneumoniamnist.bemps.auroc}{0.942}
\setnum{master.pneumoniamnist.bemps.auprc}{0.951}
\setnum{master.pneumoniamnist.bemps.ece}{0.109}
\setnum{master.pneumoniamnist.bemps.brier}{0.248}
\setnum{master.pneumoniamnist.bemps.nll}{0.750}
\setnum{master.pneumoniamnist.bemps.netben}{\na}
\setnum{master.pneumoniamnist.bemps.util}{-0.20}
\setnum{master.pneumoniamnist.bemps.sevrec}{\na}
\setnum{master.pneumoniamnist.wce.auroc}{0.939}
\setnum{master.pneumoniamnist.wce.auprc}{0.948}
\setnum{master.pneumoniamnist.wce.ece}{0.118}
\setnum{master.pneumoniamnist.wce.brier}{0.267}
\setnum{master.pneumoniamnist.wce.nll}{0.931}
\setnum{master.pneumoniamnist.wce.netben}{\na}
\setnum{master.pneumoniamnist.wce.util}{-0.21}
\setnum{master.pneumoniamnist.wce.sevrec}{\na}
\setnum{master.pneumoniamnist.dusal.auroc}{0.941}
\setnum{master.pneumoniamnist.dusal.auprc}{0.949}
\setnum{master.pneumoniamnist.dusal.ece}{0.107}
\setnum{master.pneumoniamnist.dusal.brier}{0.245}
\setnum{master.pneumoniamnist.dusal.nll}{0.702}
\setnum{master.pneumoniamnist.dusal.netben}{\na}
\setnum{master.pneumoniamnist.dusal.util}{-0.20}
\setnum{master.pneumoniamnist.dusal.sevrec}{\na}
\setnum{master.retinamnist.random.auroc}{0.664}
\setnum{master.retinamnist.random.auprc}{0.328}
\setnum{master.retinamnist.random.ece}{0.314}
\setnum{master.retinamnist.random.brier}{0.815}
\setnum{master.retinamnist.random.nll}{2.359}
\setnum{master.retinamnist.random.netben}{0.133}
\setnum{master.retinamnist.random.util}{-2.55}
\setnum{master.retinamnist.random.sevrec}{0.795}
\setnum{master.retinamnist.bemps.auroc}{0.666}
\setnum{master.retinamnist.bemps.auprc}{0.330}
\setnum{master.retinamnist.bemps.ece}{0.327}
\setnum{master.retinamnist.bemps.brier}{0.824}
\setnum{master.retinamnist.bemps.nll}{2.461}
\setnum{master.retinamnist.bemps.netben}{0.132}
\setnum{master.retinamnist.bemps.util}{-2.51}
\setnum{master.retinamnist.bemps.sevrec}{0.788}
\setnum{master.retinamnist.wce.auroc}{0.644}
\setnum{master.retinamnist.wce.auprc}{0.322}
\setnum{master.retinamnist.wce.ece}{0.308}
\setnum{master.retinamnist.wce.brier}{0.825}
\setnum{master.retinamnist.wce.nll}{2.256}
\setnum{master.retinamnist.wce.netben}{0.138}
\setnum{master.retinamnist.wce.util}{-2.49}
\setnum{master.retinamnist.wce.sevrec}{0.842}
\setnum{master.retinamnist.dusal.auroc}{0.667}
\setnum{master.retinamnist.dusal.auprc}{0.332}
\setnum{master.retinamnist.dusal.ece}{0.300}
\setnum{master.retinamnist.dusal.brier}{0.789}
\setnum{master.retinamnist.dusal.nll}{2.135}
\setnum{master.retinamnist.dusal.netben}{0.136}
\setnum{master.retinamnist.dusal.util}{-2.55}
\setnum{master.retinamnist.dusal.sevrec}{0.804}
\setnum{master.octmnist.random.auroc}{0.879}
\setnum{master.octmnist.random.auprc}{0.722}
\setnum{master.octmnist.random.ece}{0.194}
\setnum{master.octmnist.random.brier}{0.530}
\setnum{master.octmnist.random.nll}{1.463}
\setnum{master.octmnist.random.netben}{0.207}
\setnum{master.octmnist.random.util}{-1.27}
\setnum{master.octmnist.random.sevrec}{0.969}
\setnum{master.octmnist.bemps.auroc}{0.884}
\setnum{master.octmnist.bemps.auprc}{0.724}
\setnum{master.octmnist.bemps.ece}{0.199}
\setnum{master.octmnist.bemps.brier}{0.535}
\setnum{master.octmnist.bemps.nll}{1.516}
\setnum{master.octmnist.bemps.netben}{0.209}
\setnum{master.octmnist.bemps.util}{-1.30}
\setnum{master.octmnist.bemps.sevrec}{0.972}
\setnum{master.octmnist.wce.auroc}{0.882}
\setnum{master.octmnist.wce.auprc}{0.728}
\setnum{master.octmnist.wce.ece}{0.196}
\setnum{master.octmnist.wce.brier}{0.534}
\setnum{master.octmnist.wce.nll}{1.495}
\setnum{master.octmnist.wce.netben}{0.207}
\setnum{master.octmnist.wce.util}{-1.25}
\setnum{master.octmnist.wce.sevrec}{0.976}
\setnum{master.octmnist.dusal.auroc}{0.883}
\setnum{master.octmnist.dusal.auprc}{0.732}
\setnum{master.octmnist.dusal.ece}{0.172}
\setnum{master.octmnist.dusal.brier}{0.506}
\setnum{master.octmnist.dusal.nll}{1.155}
\setnum{master.octmnist.dusal.netben}{0.208}
\setnum{master.octmnist.dusal.util}{-1.26}
\setnum{master.octmnist.dusal.sevrec}{0.974}
\setnum{master.breastmnist.random.auroc}{0.804}
\setnum{master.breastmnist.random.auprc}{0.656}
\setnum{master.breastmnist.random.ece}{0.115}
\setnum{master.breastmnist.random.brier}{0.320}
\setnum{master.breastmnist.random.nll}{0.655}
\setnum{master.breastmnist.random.netben}{\na}
\setnum{master.breastmnist.random.util}{-0.55}
\setnum{master.breastmnist.random.sevrec}{\na}
\setnum{master.breastmnist.bemps.auroc}{0.795}
\setnum{master.breastmnist.bemps.auprc}{0.642}
\setnum{master.breastmnist.bemps.ece}{0.120}
\setnum{master.breastmnist.bemps.brier}{0.322}
\setnum{master.breastmnist.bemps.nll}{0.698}
\setnum{master.breastmnist.bemps.netben}{\na}
\setnum{master.breastmnist.bemps.util}{-0.56}
\setnum{master.breastmnist.bemps.sevrec}{\na}
\setnum{master.breastmnist.wce.auroc}{0.796}
\setnum{master.breastmnist.wce.auprc}{0.643}
\setnum{master.breastmnist.wce.ece}{0.126}
\setnum{master.breastmnist.wce.brier}{0.345}
\setnum{master.breastmnist.wce.nll}{0.693}
\setnum{master.breastmnist.wce.netben}{\na}
\setnum{master.breastmnist.wce.util}{-0.56}
\setnum{master.breastmnist.wce.sevrec}{\na}
\setnum{master.breastmnist.dusal.auroc}{0.798}
\setnum{master.breastmnist.dusal.auprc}{0.648}
\setnum{master.breastmnist.dusal.ece}{0.121}
\setnum{master.breastmnist.dusal.brier}{0.321}
\setnum{master.breastmnist.dusal.nll}{0.675}
\setnum{master.breastmnist.dusal.netben}{\na}
\setnum{master.breastmnist.dusal.util}{-0.56}
\setnum{master.breastmnist.dusal.sevrec}{\na}
\setnum{master.isic2020.random.auroc}{0.753}
\setnum{master.isic2020.random.auprc}{0.068}
\setnum{master.isic2020.random.ece}{0.032}
\setnum{master.isic2020.random.brier}{0.105}
\setnum{master.isic2020.random.nll}{0.230}
\setnum{master.isic2020.random.netben}{\na}
\setnum{master.isic2020.random.util}{-0.24}
\setnum{master.isic2020.random.sevrec}{\na}
\setnum{master.isic2020.bemps.auroc}{0.736}
\setnum{master.isic2020.bemps.auprc}{0.065}
\setnum{master.isic2020.bemps.ece}{0.037}
\setnum{master.isic2020.bemps.brier}{0.098}
\setnum{master.isic2020.bemps.nll}{0.247}
\setnum{master.isic2020.bemps.netben}{\na}
\setnum{master.isic2020.bemps.util}{-0.22}
\setnum{master.isic2020.bemps.sevrec}{\na}
\setnum{master.isic2020.wce.auroc}{0.754}
\setnum{master.isic2020.wce.auprc}{0.063}
\setnum{master.isic2020.wce.ece}{0.049}
\setnum{master.isic2020.wce.brier}{0.133}
\setnum{master.isic2020.wce.nll}{0.319}
\setnum{master.isic2020.wce.netben}{\na}
\setnum{master.isic2020.wce.util}{-0.24}
\setnum{master.isic2020.wce.sevrec}{\na}
\setnum{master.isic2020.dusal.auroc}{0.718}
\setnum{master.isic2020.dusal.auprc}{0.060}
\setnum{master.isic2020.dusal.ece}{0.034}
\setnum{master.isic2020.dusal.brier}{0.103}
\setnum{master.isic2020.dusal.nll}{0.221}
\setnum{master.isic2020.dusal.netben}{\na}
\setnum{master.isic2020.dusal.util}{-0.24}
\setnum{master.isic2020.dusal.sevrec}{\na}
\setnum{master.ade.random.auroc}{0.881}
\setnum{master.ade.random.auprc}{0.759}
\setnum{master.ade.random.ece}{0.093}
\setnum{master.ade.random.brier}{0.272}
\setnum{master.ade.random.nll}{0.501}
\setnum{master.ade.random.netben}{\na}
\setnum{master.ade.random.util}{-0.41}
\setnum{master.ade.random.sevrec}{\na}
\setnum{master.ade.bemps.auroc}{0.896}
\setnum{master.ade.bemps.auprc}{0.793}
\setnum{master.ade.bemps.ece}{0.085}
\setnum{master.ade.bemps.brier}{0.249}
\setnum{master.ade.bemps.nll}{0.456}
\setnum{master.ade.bemps.netben}{\na}
\setnum{master.ade.bemps.util}{-0.40}
\setnum{master.ade.bemps.sevrec}{\na}
\setnum{master.ade.wce.auroc}{0.898}
\setnum{master.ade.wce.auprc}{0.788}
\setnum{master.ade.wce.ece}{0.100}
\setnum{master.ade.wce.brier}{0.276}
\setnum{master.ade.wce.nll}{0.510}
\setnum{master.ade.wce.netben}{\na}
\setnum{master.ade.wce.util}{-0.36}
\setnum{master.ade.wce.sevrec}{\na}
\setnum{master.ade.dusal.auroc}{0.897}
\setnum{master.ade.dusal.auprc}{0.790}
\setnum{master.ade.dusal.ece}{0.057}
\setnum{master.ade.dusal.brier}{0.237}
\setnum{master.ade.dusal.nll}{0.392}
\setnum{master.ade.dusal.netben}{\na}
\setnum{master.ade.dusal.util}{-0.36}
\setnum{master.ade.dusal.sevrec}{\na}
\setnum{master.medabstracts.random.auroc}{0.845}
\setnum{master.medabstracts.random.auprc}{0.577}
\setnum{master.medabstracts.random.ece}{0.203}
\setnum{master.medabstracts.random.brier}{0.625}
\setnum{master.medabstracts.random.nll}{1.235}
\setnum{master.medabstracts.random.netben}{0.070}
\setnum{master.medabstracts.random.util}{-0.90}
\setnum{master.medabstracts.random.sevrec}{0.871}
\setnum{master.medabstracts.bemps.auroc}{0.856}
\setnum{master.medabstracts.bemps.auprc}{0.602}
\setnum{master.medabstracts.bemps.ece}{0.215}
\setnum{master.medabstracts.bemps.brier}{0.612}
\setnum{master.medabstracts.bemps.nll}{1.281}
\setnum{master.medabstracts.bemps.netben}{0.072}
\setnum{master.medabstracts.bemps.util}{-0.85}
\setnum{master.medabstracts.bemps.sevrec}{0.872}
\setnum{master.medabstracts.wce.auroc}{0.862}
\setnum{master.medabstracts.wce.auprc}{0.613}
\setnum{master.medabstracts.wce.ece}{0.199}
\setnum{master.medabstracts.wce.brier}{0.596}
\setnum{master.medabstracts.wce.nll}{1.284}
\setnum{master.medabstracts.wce.netben}{0.073}
\setnum{master.medabstracts.wce.util}{-0.74}
\setnum{master.medabstracts.wce.sevrec}{0.924}
\setnum{master.medabstracts.dusal.auroc}{0.855}
\setnum{master.medabstracts.dusal.auprc}{0.599}
\setnum{master.medabstracts.dusal.ece}{0.182}
\setnum{master.medabstracts.dusal.brier}{0.592}
\setnum{master.medabstracts.dusal.nll}{1.160}
\setnum{master.medabstracts.dusal.netben}{0.073}
\setnum{master.medabstracts.dusal.util}{-0.82}
\setnum{master.medabstracts.dusal.sevrec}{0.890}

\setnum{master.pathmnist.bald.auroc}{0.937}
\setnum{master.pathmnist.bald.auprc}{0.730}
\setnum{master.pathmnist.bald.ece}{0.061}
\setnum{master.pathmnist.bald.brier}{0.406}
\setnum{master.pathmnist.bald.nll}{0.999}
\setnum{master.pathmnist.bald.netben}{0.061}
\setnum{master.pathmnist.bald.util}{-0.43}
\setnum{master.pathmnist.bald.sevrec}{0.935}
\setnum{master.pathmnist.batchbald.auroc}{0.936}
\setnum{master.pathmnist.batchbald.auprc}{0.729}
\setnum{master.pathmnist.batchbald.ece}{0.059}
\setnum{master.pathmnist.batchbald.brier}{0.407}
\setnum{master.pathmnist.batchbald.nll}{1.005}
\setnum{master.pathmnist.batchbald.netben}{0.061}
\setnum{master.pathmnist.batchbald.util}{-0.43}
\setnum{master.pathmnist.batchbald.sevrec}{0.935}
\setnum{master.pathmnist.badge.auroc}{0.941}
\setnum{master.pathmnist.badge.auprc}{0.754}
\setnum{master.pathmnist.badge.ece}{0.049}
\setnum{master.pathmnist.badge.brier}{0.376}
\setnum{master.pathmnist.badge.nll}{0.934}
\setnum{master.pathmnist.badge.netben}{0.062}
\setnum{master.pathmnist.badge.util}{-0.41}
\setnum{master.pathmnist.badge.sevrec}{0.935}
\setnum{master.pathmnist.coreset.auroc}{0.942}
\setnum{master.pathmnist.coreset.auprc}{0.752}
\setnum{master.pathmnist.coreset.ece}{0.063}
\setnum{master.pathmnist.coreset.brier}{0.382}
\setnum{master.pathmnist.coreset.nll}{0.951}
\setnum{master.pathmnist.coreset.netben}{0.062}
\setnum{master.pathmnist.coreset.util}{-0.42}
\setnum{master.pathmnist.coreset.sevrec}{0.936}
\setnum{master.pathmnist.entropy.auroc}{0.930}
\setnum{master.pathmnist.entropy.auprc}{0.719}
\setnum{master.pathmnist.entropy.ece}{0.068}
\setnum{master.pathmnist.entropy.brier}{0.409}
\setnum{master.pathmnist.entropy.nll}{1.044}
\setnum{master.pathmnist.entropy.netben}{0.061}
\setnum{master.pathmnist.entropy.util}{-0.44}
\setnum{master.pathmnist.entropy.sevrec}{0.933}
\setnum{master.pathmnist.margin.auroc}{0.930}
\setnum{master.pathmnist.margin.auprc}{0.731}
\setnum{master.pathmnist.margin.ece}{0.052}
\setnum{master.pathmnist.margin.brier}{0.390}
\setnum{master.pathmnist.margin.nll}{1.013}
\setnum{master.pathmnist.margin.netben}{0.061}
\setnum{master.pathmnist.margin.util}{-0.42}
\setnum{master.pathmnist.margin.sevrec}{0.934}
\setnum{master.octmnist.bald.auroc}{0.887}
\setnum{master.octmnist.bald.auprc}{0.732}
\setnum{master.octmnist.bald.ece}{0.195}
\setnum{master.octmnist.bald.brier}{0.530}
\setnum{master.octmnist.bald.nll}{1.502}
\setnum{master.octmnist.bald.netben}{0.210}
\setnum{master.octmnist.bald.util}{-1.29}
\setnum{master.octmnist.bald.sevrec}{0.974}
\setnum{master.octmnist.batchbald.auroc}{0.886}
\setnum{master.octmnist.batchbald.auprc}{0.732}
\setnum{master.octmnist.batchbald.ece}{0.198}
\setnum{master.octmnist.batchbald.brier}{0.532}
\setnum{master.octmnist.batchbald.nll}{1.502}
\setnum{master.octmnist.batchbald.netben}{0.209}
\setnum{master.octmnist.batchbald.util}{-1.30}
\setnum{master.octmnist.batchbald.sevrec}{0.974}
\setnum{master.octmnist.badge.auroc}{0.883}
\setnum{master.octmnist.badge.auprc}{0.727}
\setnum{master.octmnist.badge.ece}{0.202}
\setnum{master.octmnist.badge.brier}{0.536}
\setnum{master.octmnist.badge.nll}{1.543}
\setnum{master.octmnist.badge.netben}{0.208}
\setnum{master.octmnist.badge.util}{-1.28}
\setnum{master.octmnist.badge.sevrec}{0.974}
\setnum{master.octmnist.coreset.auroc}{0.878}
\setnum{master.octmnist.coreset.auprc}{0.719}
\setnum{master.octmnist.coreset.ece}{0.192}
\setnum{master.octmnist.coreset.brier}{0.528}
\setnum{master.octmnist.coreset.nll}{1.446}
\setnum{master.octmnist.coreset.netben}{0.208}
\setnum{master.octmnist.coreset.util}{-1.24}
\setnum{master.octmnist.coreset.sevrec}{0.972}
\setnum{master.octmnist.entropy.auroc}{0.883}
\setnum{master.octmnist.entropy.auprc}{0.723}
\setnum{master.octmnist.entropy.ece}{0.188}
\setnum{master.octmnist.entropy.brier}{0.520}
\setnum{master.octmnist.entropy.nll}{1.474}
\setnum{master.octmnist.entropy.netben}{0.210}
\setnum{master.octmnist.entropy.util}{-1.26}
\setnum{master.octmnist.entropy.sevrec}{0.973}
\setnum{master.octmnist.margin.auroc}{0.886}
\setnum{master.octmnist.margin.auprc}{0.733}
\setnum{master.octmnist.margin.ece}{0.197}
\setnum{master.octmnist.margin.brier}{0.529}
\setnum{master.octmnist.margin.nll}{1.502}
\setnum{master.octmnist.margin.netben}{0.208}
\setnum{master.octmnist.margin.util}{-1.28}
\setnum{master.octmnist.margin.sevrec}{0.973}
\setnum{master.dermamnist.bald.auroc}{0.875}
\setnum{master.dermamnist.bald.auprc}{0.483}
\setnum{master.dermamnist.bald.ece}{0.129}
\setnum{master.dermamnist.bald.brier}{0.433}
\setnum{master.dermamnist.bald.nll}{1.116}
\setnum{master.dermamnist.bald.netben}{0.039}
\setnum{master.dermamnist.bald.util}{-0.73}
\setnum{master.dermamnist.bald.sevrec}{0.799}
\setnum{master.dermamnist.batchbald.auroc}{0.873}
\setnum{master.dermamnist.batchbald.auprc}{0.460}
\setnum{master.dermamnist.batchbald.ece}{0.129}
\setnum{master.dermamnist.batchbald.brier}{0.434}
\setnum{master.dermamnist.batchbald.nll}{1.127}
\setnum{master.dermamnist.batchbald.netben}{0.038}
\setnum{master.dermamnist.batchbald.util}{-0.80}
\setnum{master.dermamnist.batchbald.sevrec}{0.766}
\setnum{master.dermamnist.badge.auroc}{0.878}
\setnum{master.dermamnist.badge.auprc}{0.482}
\setnum{master.dermamnist.badge.ece}{0.129}
\setnum{master.dermamnist.badge.brier}{0.424}
\setnum{master.dermamnist.badge.nll}{1.104}
\setnum{master.dermamnist.badge.netben}{0.039}
\setnum{master.dermamnist.badge.util}{-0.77}
\setnum{master.dermamnist.badge.sevrec}{0.772}
\setnum{master.dermamnist.coreset.auroc}{0.878}
\setnum{master.dermamnist.coreset.auprc}{0.472}
\setnum{master.dermamnist.coreset.ece}{0.131}
\setnum{master.dermamnist.coreset.brier}{0.434}
\setnum{master.dermamnist.coreset.nll}{1.114}
\setnum{master.dermamnist.coreset.netben}{0.038}
\setnum{master.dermamnist.coreset.util}{-0.78}
\setnum{master.dermamnist.coreset.sevrec}{0.776}
\setnum{master.dermamnist.entropy.auroc}{0.875}
\setnum{master.dermamnist.entropy.auprc}{0.488}
\setnum{master.dermamnist.entropy.ece}{0.131}
\setnum{master.dermamnist.entropy.brier}{0.437}
\setnum{master.dermamnist.entropy.nll}{1.146}
\setnum{master.dermamnist.entropy.netben}{0.040}
\setnum{master.dermamnist.entropy.util}{-0.71}
\setnum{master.dermamnist.entropy.sevrec}{0.811}
\setnum{master.dermamnist.margin.auroc}{0.877}
\setnum{master.dermamnist.margin.auprc}{0.485}
\setnum{master.dermamnist.margin.ece}{0.128}
\setnum{master.dermamnist.margin.brier}{0.421}
\setnum{master.dermamnist.margin.nll}{1.110}
\setnum{master.dermamnist.margin.netben}{0.039}
\setnum{master.dermamnist.margin.util}{-0.78}
\setnum{master.dermamnist.margin.sevrec}{0.771}
\setnum{master.bloodmnist.bald.auroc}{0.984}
\setnum{master.bloodmnist.bald.auprc}{0.912}
\setnum{master.bloodmnist.bald.ece}{0.024}
\setnum{master.bloodmnist.bald.brier}{0.177}
\setnum{master.bloodmnist.bald.nll}{0.383}
\setnum{master.bloodmnist.bald.netben}{0.060}
\setnum{master.bloodmnist.bald.util}{-0.30}
\setnum{master.bloodmnist.bald.sevrec}{0.919}
\setnum{master.bloodmnist.batchbald.auroc}{0.984}
\setnum{master.bloodmnist.batchbald.auprc}{0.913}
\setnum{master.bloodmnist.batchbald.ece}{0.024}
\setnum{master.bloodmnist.batchbald.brier}{0.179}
\setnum{master.bloodmnist.batchbald.nll}{0.391}
\setnum{master.bloodmnist.batchbald.netben}{0.060}
\setnum{master.bloodmnist.batchbald.util}{-0.30}
\setnum{master.bloodmnist.batchbald.sevrec}{0.917}
\setnum{master.bloodmnist.badge.auroc}{0.984}
\setnum{master.bloodmnist.badge.auprc}{0.914}
\setnum{master.bloodmnist.badge.ece}{0.023}
\setnum{master.bloodmnist.badge.brier}{0.176}
\setnum{master.bloodmnist.badge.nll}{0.382}
\setnum{master.bloodmnist.badge.netben}{0.060}
\setnum{master.bloodmnist.badge.util}{-0.30}
\setnum{master.bloodmnist.badge.sevrec}{0.921}
\setnum{master.bloodmnist.coreset.auroc}{0.982}
\setnum{master.bloodmnist.coreset.auprc}{0.905}
\setnum{master.bloodmnist.coreset.ece}{0.026}
\setnum{master.bloodmnist.coreset.brier}{0.187}
\setnum{master.bloodmnist.coreset.nll}{0.409}
\setnum{master.bloodmnist.coreset.netben}{0.058}
\setnum{master.bloodmnist.coreset.util}{-0.32}
\setnum{master.bloodmnist.coreset.sevrec}{0.909}
\setnum{master.bloodmnist.entropy.auroc}{0.982}
\setnum{master.bloodmnist.entropy.auprc}{0.907}
\setnum{master.bloodmnist.entropy.ece}{0.025}
\setnum{master.bloodmnist.entropy.brier}{0.183}
\setnum{master.bloodmnist.entropy.nll}{0.394}
\setnum{master.bloodmnist.entropy.netben}{0.059}
\setnum{master.bloodmnist.entropy.util}{-0.31}
\setnum{master.bloodmnist.entropy.sevrec}{0.920}
\setnum{master.bloodmnist.margin.auroc}{0.984}
\setnum{master.bloodmnist.margin.auprc}{0.917}
\setnum{master.bloodmnist.margin.ece}{0.021}
\setnum{master.bloodmnist.margin.brier}{0.172}
\setnum{master.bloodmnist.margin.nll}{0.372}
\setnum{master.bloodmnist.margin.netben}{0.060}
\setnum{master.bloodmnist.margin.util}{-0.29}
\setnum{master.bloodmnist.margin.sevrec}{0.928}
\setnum{master.pneumoniamnist.bald.auroc}{0.939}
\setnum{master.pneumoniamnist.bald.auprc}{0.948}
\setnum{master.pneumoniamnist.bald.ece}{0.112}
\setnum{master.pneumoniamnist.bald.brier}{0.255}
\setnum{master.pneumoniamnist.bald.nll}{0.789}
\setnum{master.pneumoniamnist.bald.netben}{\na}
\setnum{master.pneumoniamnist.bald.util}{-0.21}
\setnum{master.pneumoniamnist.bald.sevrec}{\na}
\setnum{master.pneumoniamnist.batchbald.auroc}{0.938}
\setnum{master.pneumoniamnist.batchbald.auprc}{0.946}
\setnum{master.pneumoniamnist.batchbald.ece}{0.116}
\setnum{master.pneumoniamnist.batchbald.brier}{0.263}
\setnum{master.pneumoniamnist.batchbald.nll}{0.790}
\setnum{master.pneumoniamnist.batchbald.netben}{\na}
\setnum{master.pneumoniamnist.batchbald.util}{-0.21}
\setnum{master.pneumoniamnist.batchbald.sevrec}{\na}
\setnum{master.pneumoniamnist.badge.auroc}{0.942}
\setnum{master.pneumoniamnist.badge.auprc}{0.952}
\setnum{master.pneumoniamnist.badge.ece}{0.109}
\setnum{master.pneumoniamnist.badge.brier}{0.249}
\setnum{master.pneumoniamnist.badge.nll}{0.756}
\setnum{master.pneumoniamnist.badge.netben}{\na}
\setnum{master.pneumoniamnist.badge.util}{-0.20}
\setnum{master.pneumoniamnist.badge.sevrec}{\na}
\setnum{master.pneumoniamnist.coreset.auroc}{0.937}
\setnum{master.pneumoniamnist.coreset.auprc}{0.945}
\setnum{master.pneumoniamnist.coreset.ece}{0.103}
\setnum{master.pneumoniamnist.coreset.brier}{0.241}
\setnum{master.pneumoniamnist.coreset.nll}{0.678}
\setnum{master.pneumoniamnist.coreset.netben}{\na}
\setnum{master.pneumoniamnist.coreset.util}{-0.20}
\setnum{master.pneumoniamnist.coreset.sevrec}{\na}
\setnum{master.pneumoniamnist.entropy.auroc}{0.942}
\setnum{master.pneumoniamnist.entropy.auprc}{0.952}
\setnum{master.pneumoniamnist.entropy.ece}{0.111}
\setnum{master.pneumoniamnist.entropy.brier}{0.253}
\setnum{master.pneumoniamnist.entropy.nll}{0.772}
\setnum{master.pneumoniamnist.entropy.netben}{\na}
\setnum{master.pneumoniamnist.entropy.util}{-0.21}
\setnum{master.pneumoniamnist.entropy.sevrec}{\na}
\setnum{master.pneumoniamnist.margin.auroc}{0.942}
\setnum{master.pneumoniamnist.margin.auprc}{0.952}
\setnum{master.pneumoniamnist.margin.ece}{0.111}
\setnum{master.pneumoniamnist.margin.brier}{0.253}
\setnum{master.pneumoniamnist.margin.nll}{0.772}
\setnum{master.pneumoniamnist.margin.netben}{\na}
\setnum{master.pneumoniamnist.margin.util}{-0.21}
\setnum{master.pneumoniamnist.margin.sevrec}{\na}
\setnum{master.retinamnist.bald.auroc}{0.665}
\setnum{master.retinamnist.bald.auprc}{0.329}
\setnum{master.retinamnist.bald.ece}{0.323}
\setnum{master.retinamnist.bald.brier}{0.818}
\setnum{master.retinamnist.bald.nll}{2.393}
\setnum{master.retinamnist.bald.netben}{0.131}
\setnum{master.retinamnist.bald.util}{-2.52}
\setnum{master.retinamnist.bald.sevrec}{0.780}
\setnum{master.retinamnist.batchbald.auroc}{0.676}
\setnum{master.retinamnist.batchbald.auprc}{0.335}
\setnum{master.retinamnist.batchbald.ece}{0.302}
\setnum{master.retinamnist.batchbald.brier}{0.792}
\setnum{master.retinamnist.batchbald.nll}{2.284}
\setnum{master.retinamnist.batchbald.netben}{0.137}
\setnum{master.retinamnist.batchbald.util}{-2.52}
\setnum{master.retinamnist.batchbald.sevrec}{0.800}
\setnum{master.retinamnist.badge.auroc}{0.663}
\setnum{master.retinamnist.badge.auprc}{0.326}
\setnum{master.retinamnist.badge.ece}{0.326}
\setnum{master.retinamnist.badge.brier}{0.825}
\setnum{master.retinamnist.badge.nll}{2.425}
\setnum{master.retinamnist.badge.netben}{0.134}
\setnum{master.retinamnist.badge.util}{-2.55}
\setnum{master.retinamnist.badge.sevrec}{0.791}
\setnum{master.retinamnist.coreset.auroc}{0.664}
\setnum{master.retinamnist.coreset.auprc}{0.329}
\setnum{master.retinamnist.coreset.ece}{0.323}
\setnum{master.retinamnist.coreset.brier}{0.819}
\setnum{master.retinamnist.coreset.nll}{2.385}
\setnum{master.retinamnist.coreset.netben}{0.136}
\setnum{master.retinamnist.coreset.util}{-2.55}
\setnum{master.retinamnist.coreset.sevrec}{0.798}
\setnum{master.retinamnist.entropy.auroc}{0.662}
\setnum{master.retinamnist.entropy.auprc}{0.331}
\setnum{master.retinamnist.entropy.ece}{0.329}
\setnum{master.retinamnist.entropy.brier}{0.828}
\setnum{master.retinamnist.entropy.nll}{2.523}
\setnum{master.retinamnist.entropy.netben}{0.132}
\setnum{master.retinamnist.entropy.util}{-2.51}
\setnum{master.retinamnist.entropy.sevrec}{0.791}
\setnum{master.retinamnist.margin.auroc}{0.672}
\setnum{master.retinamnist.margin.auprc}{0.333}
\setnum{master.retinamnist.margin.ece}{0.321}
\setnum{master.retinamnist.margin.brier}{0.813}
\setnum{master.retinamnist.margin.nll}{2.403}
\setnum{master.retinamnist.margin.netben}{0.135}
\setnum{master.retinamnist.margin.util}{-2.49}
\setnum{master.retinamnist.margin.sevrec}{0.787}

\setnum{util.dermamnist.random.sevrec10}{0.735}
\setnum{util.dermamnist.random.ece}{0.094}
\setnum{util.dermamnist.bemps.sevrec10}{0.770}
\setnum{util.dermamnist.bemps.ece}{0.080}
\setnum{util.dermamnist.wce.sevrec10}{0.811}
\setnum{util.dermamnist.wce.ece}{0.086}
\setnum{util.dermamnist.dusal.sevrec10}{0.779}
\setnum{util.dermamnist.dusal.ece}{0.082}
\setnum{util.octmnist.random.sevrec10}{0.978}
\setnum{util.octmnist.random.ece}{0.090}
\setnum{util.octmnist.bemps.sevrec10}{0.981}
\setnum{util.octmnist.bemps.ece}{0.086}
\setnum{util.octmnist.wce.sevrec10}{0.982}
\setnum{util.octmnist.wce.ece}{0.092}
\setnum{util.octmnist.dusal.sevrec10}{0.981}
\setnum{util.octmnist.dusal.ece}{0.092}
\setnum{util.pneumoniamnist.random.sevrec10}{0.998}
\setnum{util.pneumoniamnist.random.ece}{0.120}
\setnum{util.pneumoniamnist.bemps.sevrec10}{0.998}
\setnum{util.pneumoniamnist.bemps.ece}{0.108}
\setnum{util.pneumoniamnist.wce.sevrec10}{0.998}
\setnum{util.pneumoniamnist.wce.ece}{0.118}
\setnum{util.pneumoniamnist.dusal.sevrec10}{0.998}
\setnum{util.pneumoniamnist.dusal.ece}{0.108}
\setnum{util.retinamnist.random.sevrec10}{0.846}
\setnum{util.retinamnist.random.ece}{0.196}
\setnum{util.retinamnist.bemps.sevrec10}{0.842}
\setnum{util.retinamnist.bemps.ece}{0.211}
\setnum{util.retinamnist.wce.sevrec10}{0.901}
\setnum{util.retinamnist.wce.ece}{0.175}
\setnum{util.retinamnist.dusal.sevrec10}{0.845}
\setnum{util.retinamnist.dusal.ece}{0.198}

\setnum{recal.ade.random.raw}{0.078}
\setnum{recal.ade.random.ts}{0.019}
\setnum{recal.ade.random.optt}{2.29}
\setnum{recal.ade.random.vs}{0.020}
\setnum{recal.ade.bemps.raw}{0.066}
\setnum{recal.ade.bemps.ts}{0.016}
\setnum{recal.ade.bemps.optt}{2.01}
\setnum{recal.ade.bemps.vs}{0.019}
\setnum{recal.ade.wce.raw}{0.071}
\setnum{recal.ade.wce.ts}{0.017}
\setnum{recal.ade.wce.optt}{2.11}
\setnum{recal.ade.wce.vs}{0.022}
\setnum{recal.ade.dusal.raw}{0.042}
\setnum{recal.ade.dusal.ts}{0.018}
\setnum{recal.ade.dusal.optt}{1.41}
\setnum{recal.ade.dusal.vs}{0.020}
\setnum{recal.octmnist.random.raw}{0.090}
\setnum{recal.octmnist.random.ts}{0.033}
\setnum{recal.octmnist.random.optt}{3.45}
\setnum{recal.octmnist.random.vs}{0.036}
\setnum{recal.octmnist.bemps.raw}{0.086}
\setnum{recal.octmnist.bemps.ts}{0.027}
\setnum{recal.octmnist.bemps.optt}{3.52}
\setnum{recal.octmnist.bemps.vs}{0.033}
\setnum{recal.octmnist.wce.raw}{0.092}
\setnum{recal.octmnist.wce.ts}{0.029}
\setnum{recal.octmnist.wce.optt}{3.52}
\setnum{recal.octmnist.wce.vs}{0.034}
\setnum{recal.octmnist.dusal.raw}{0.092}
\setnum{recal.octmnist.dusal.ts}{0.027}
\setnum{recal.octmnist.dusal.optt}{3.51}
\setnum{recal.octmnist.dusal.vs}{0.032}
\setnum{recal.dermamnist.random.raw}{0.094}
\setnum{recal.dermamnist.random.ts}{0.018}
\setnum{recal.dermamnist.random.optt}{2.92}
\setnum{recal.dermamnist.random.vs}{0.021}
\setnum{recal.dermamnist.bemps.raw}{0.080}
\setnum{recal.dermamnist.bemps.ts}{0.018}
\setnum{recal.dermamnist.bemps.optt}{2.88}
\setnum{recal.dermamnist.bemps.vs}{0.018}
\setnum{recal.dermamnist.wce.raw}{0.086}
\setnum{recal.dermamnist.wce.ts}{0.026}
\setnum{recal.dermamnist.wce.optt}{2.80}
\setnum{recal.dermamnist.wce.vs}{0.025}
\setnum{recal.dermamnist.dusal.raw}{0.082}
\setnum{recal.dermamnist.dusal.ts}{0.019}
\setnum{recal.dermamnist.dusal.optt}{2.88}
\setnum{recal.dermamnist.dusal.vs}{0.018}

\setnum{bm.pathmnist.random.auroc}{\textbf{0.940}}
\setnum{bm.pathmnist.random.auprc}{\textbf{0.743}}
\setnum{bm.pathmnist.random.ece}{0.052}
\setnum{bm.pathmnist.random.brier}{\textbf{0.375}}
\setnum{bm.pathmnist.random.nll}{\textbf{0.923}}
\setnum{bm.pathmnist.random.netben}{0.060}
\setnum{bm.pathmnist.random.util}{\textbf{-0.42}}
\setnum{bm.pathmnist.random.sevrec}{0.932}
\setnum{bm.pathmnist.bemps.auroc}{0.937}
\setnum{bm.pathmnist.bemps.auprc}{0.729}
\setnum{bm.pathmnist.bemps.ece}{0.059}
\setnum{bm.pathmnist.bemps.brier}{0.401}
\setnum{bm.pathmnist.bemps.nll}{0.987}
\setnum{bm.pathmnist.bemps.netben}{0.061}
\setnum{bm.pathmnist.bemps.util}{-0.43}
\setnum{bm.pathmnist.bemps.sevrec}{0.936}
\setnum{bm.pathmnist.wce.auroc}{0.928}
\setnum{bm.pathmnist.wce.auprc}{0.730}
\setnum{bm.pathmnist.wce.ece}{0.051}
\setnum{bm.pathmnist.wce.brier}{0.396}
\setnum{bm.pathmnist.wce.nll}{1.033}
\setnum{bm.pathmnist.wce.netben}{0.061}
\setnum{bm.pathmnist.wce.util}{-0.42}
\setnum{bm.pathmnist.wce.sevrec}{\textbf{0.945}}
\setnum{bm.pathmnist.dusal.auroc}{0.932}
\setnum{bm.pathmnist.dusal.auprc}{0.739}
\setnum{bm.pathmnist.dusal.ece}{\textbf{0.043}}
\setnum{bm.pathmnist.dusal.brier}{0.393}
\setnum{bm.pathmnist.dusal.nll}{0.924}
\setnum{bm.pathmnist.dusal.netben}{\textbf{0.062}}
\setnum{bm.pathmnist.dusal.util}{-0.42}
\setnum{bm.pathmnist.dusal.sevrec}{0.935}
\setnum{bm.dermamnist.random.auroc}{0.873}
\setnum{bm.dermamnist.random.auprc}{0.444}
\setnum{bm.dermamnist.random.ece}{0.140}
\setnum{bm.dermamnist.random.brier}{0.449}
\setnum{bm.dermamnist.random.nll}{1.157}
\setnum{bm.dermamnist.random.netben}{0.036}
\setnum{bm.dermamnist.random.util}{-0.83}
\setnum{bm.dermamnist.random.sevrec}{0.751}
\setnum{bm.dermamnist.bemps.auroc}{\textbf{0.878}}
\setnum{bm.dermamnist.bemps.auprc}{\textbf{0.480}}
\setnum{bm.dermamnist.bemps.ece}{0.131}
\setnum{bm.dermamnist.bemps.brier}{0.437}
\setnum{bm.dermamnist.bemps.nll}{1.120}
\setnum{bm.dermamnist.bemps.netben}{\textbf{0.039}}
\setnum{bm.dermamnist.bemps.util}{-0.73}
\setnum{bm.dermamnist.bemps.sevrec}{0.794}
\setnum{bm.dermamnist.wce.auroc}{0.861}
\setnum{bm.dermamnist.wce.auprc}{0.447}
\setnum{bm.dermamnist.wce.ece}{0.137}
\setnum{bm.dermamnist.wce.brier}{0.498}
\setnum{bm.dermamnist.wce.nll}{1.211}
\setnum{bm.dermamnist.wce.netben}{0.031}
\setnum{bm.dermamnist.wce.util}{\textbf{-0.71}}
\setnum{bm.dermamnist.wce.sevrec}{\textbf{0.853}}
\setnum{bm.dermamnist.dusal.auroc}{0.869}
\setnum{bm.dermamnist.dusal.auprc}{0.467}
\setnum{bm.dermamnist.dusal.ece}{\textbf{0.112}}
\setnum{bm.dermamnist.dusal.brier}{\textbf{0.436}}
\setnum{bm.dermamnist.dusal.nll}{\textbf{1.035}}
\setnum{bm.dermamnist.dusal.netben}{0.039}
\setnum{bm.dermamnist.dusal.util}{-0.75}
\setnum{bm.dermamnist.dusal.sevrec}{0.796}
\setnum{bm.bloodmnist.random.auroc}{0.978}
\setnum{bm.bloodmnist.random.auprc}{0.885}
\setnum{bm.bloodmnist.random.ece}{0.037}
\setnum{bm.bloodmnist.random.brier}{0.215}
\setnum{bm.bloodmnist.random.nll}{0.482}
\setnum{bm.bloodmnist.random.netben}{0.054}
\setnum{bm.bloodmnist.random.util}{-0.37}
\setnum{bm.bloodmnist.random.sevrec}{0.884}
\setnum{bm.bloodmnist.bemps.auroc}{\textbf{0.982}}
\setnum{bm.bloodmnist.bemps.auprc}{\textbf{0.907}}
\setnum{bm.bloodmnist.bemps.ece}{0.026}
\setnum{bm.bloodmnist.bemps.brier}{0.184}
\setnum{bm.bloodmnist.bemps.nll}{0.400}
\setnum{bm.bloodmnist.bemps.netben}{\textbf{0.059}}
\setnum{bm.bloodmnist.bemps.util}{-0.32}
\setnum{bm.bloodmnist.bemps.sevrec}{0.913}
\setnum{bm.bloodmnist.wce.auroc}{0.979}
\setnum{bm.bloodmnist.wce.auprc}{0.896}
\setnum{bm.bloodmnist.wce.ece}{0.028}
\setnum{bm.bloodmnist.wce.brier}{0.202}
\setnum{bm.bloodmnist.wce.nll}{0.440}
\setnum{bm.bloodmnist.wce.netben}{0.057}
\setnum{bm.bloodmnist.wce.util}{-0.33}
\setnum{bm.bloodmnist.wce.sevrec}{\textbf{0.929}}
\setnum{bm.bloodmnist.dusal.auroc}{0.982}
\setnum{bm.bloodmnist.dusal.auprc}{0.907}
\setnum{bm.bloodmnist.dusal.ece}{\textbf{0.021}}
\setnum{bm.bloodmnist.dusal.brier}{\textbf{0.183}}
\setnum{bm.bloodmnist.dusal.nll}{\textbf{0.390}}
\setnum{bm.bloodmnist.dusal.netben}{0.059}
\setnum{bm.bloodmnist.dusal.util}{\textbf{-0.31}}
\setnum{bm.bloodmnist.dusal.sevrec}{0.914}
\setnum{bm.pneumoniamnist.random.auroc}{0.932}
\setnum{bm.pneumoniamnist.random.auprc}{0.938}
\setnum{bm.pneumoniamnist.random.ece}{0.120}
\setnum{bm.pneumoniamnist.random.brier}{0.273}
\setnum{bm.pneumoniamnist.random.nll}{0.751}
\setnum{bm.pneumoniamnist.random.netben}{\na}
\setnum{bm.pneumoniamnist.random.util}{-0.22}
\setnum{bm.pneumoniamnist.random.sevrec}{\na}
\setnum{bm.pneumoniamnist.bemps.auroc}{\textbf{0.942}}
\setnum{bm.pneumoniamnist.bemps.auprc}{\textbf{0.951}}
\setnum{bm.pneumoniamnist.bemps.ece}{0.109}
\setnum{bm.pneumoniamnist.bemps.brier}{0.248}
\setnum{bm.pneumoniamnist.bemps.nll}{0.750}
\setnum{bm.pneumoniamnist.bemps.netben}{\na}
\setnum{bm.pneumoniamnist.bemps.util}{\textbf{-0.20}}
\setnum{bm.pneumoniamnist.bemps.sevrec}{\na}
\setnum{bm.pneumoniamnist.wce.auroc}{0.939}
\setnum{bm.pneumoniamnist.wce.auprc}{0.948}
\setnum{bm.pneumoniamnist.wce.ece}{0.118}
\setnum{bm.pneumoniamnist.wce.brier}{0.267}
\setnum{bm.pneumoniamnist.wce.nll}{0.931}
\setnum{bm.pneumoniamnist.wce.netben}{\na}
\setnum{bm.pneumoniamnist.wce.util}{-0.21}
\setnum{bm.pneumoniamnist.wce.sevrec}{\na}
\setnum{bm.pneumoniamnist.dusal.auroc}{0.941}
\setnum{bm.pneumoniamnist.dusal.auprc}{0.949}
\setnum{bm.pneumoniamnist.dusal.ece}{\textbf{0.107}}
\setnum{bm.pneumoniamnist.dusal.brier}{\textbf{0.245}}
\setnum{bm.pneumoniamnist.dusal.nll}{\textbf{0.702}}
\setnum{bm.pneumoniamnist.dusal.netben}{\na}
\setnum{bm.pneumoniamnist.dusal.util}{-0.20}
\setnum{bm.pneumoniamnist.dusal.sevrec}{\na}
\setnum{bm.retinamnist.random.auroc}{0.664}
\setnum{bm.retinamnist.random.auprc}{0.328}
\setnum{bm.retinamnist.random.ece}{0.314}
\setnum{bm.retinamnist.random.brier}{0.815}
\setnum{bm.retinamnist.random.nll}{2.359}
\setnum{bm.retinamnist.random.netben}{0.133}
\setnum{bm.retinamnist.random.util}{-2.55}
\setnum{bm.retinamnist.random.sevrec}{0.795}
\setnum{bm.retinamnist.bemps.auroc}{0.666}
\setnum{bm.retinamnist.bemps.auprc}{0.330}
\setnum{bm.retinamnist.bemps.ece}{0.327}
\setnum{bm.retinamnist.bemps.brier}{0.824}
\setnum{bm.retinamnist.bemps.nll}{2.461}
\setnum{bm.retinamnist.bemps.netben}{0.132}
\setnum{bm.retinamnist.bemps.util}{-2.51}
\setnum{bm.retinamnist.bemps.sevrec}{0.788}
\setnum{bm.retinamnist.wce.auroc}{0.644}
\setnum{bm.retinamnist.wce.auprc}{0.322}
\setnum{bm.retinamnist.wce.ece}{0.308}
\setnum{bm.retinamnist.wce.brier}{0.825}
\setnum{bm.retinamnist.wce.nll}{2.256}
\setnum{bm.retinamnist.wce.netben}{\textbf{0.138}}
\setnum{bm.retinamnist.wce.util}{\textbf{-2.49}}
\setnum{bm.retinamnist.wce.sevrec}{\textbf{0.842}}
\setnum{bm.retinamnist.dusal.auroc}{\textbf{0.667}}
\setnum{bm.retinamnist.dusal.auprc}{\textbf{0.332}}
\setnum{bm.retinamnist.dusal.ece}{\textbf{0.300}}
\setnum{bm.retinamnist.dusal.brier}{\textbf{0.789}}
\setnum{bm.retinamnist.dusal.nll}{\textbf{2.135}}
\setnum{bm.retinamnist.dusal.netben}{0.136}
\setnum{bm.retinamnist.dusal.util}{-2.55}
\setnum{bm.retinamnist.dusal.sevrec}{0.804}
\setnum{bm.octmnist.random.auroc}{0.879}
\setnum{bm.octmnist.random.auprc}{0.722}
\setnum{bm.octmnist.random.ece}{0.194}
\setnum{bm.octmnist.random.brier}{0.530}
\setnum{bm.octmnist.random.nll}{1.463}
\setnum{bm.octmnist.random.netben}{0.207}
\setnum{bm.octmnist.random.util}{-1.27}
\setnum{bm.octmnist.random.sevrec}{0.969}
\setnum{bm.octmnist.bemps.auroc}{\textbf{0.884}}
\setnum{bm.octmnist.bemps.auprc}{0.724}
\setnum{bm.octmnist.bemps.ece}{0.199}
\setnum{bm.octmnist.bemps.brier}{0.535}
\setnum{bm.octmnist.bemps.nll}{1.516}
\setnum{bm.octmnist.bemps.netben}{\textbf{0.209}}
\setnum{bm.octmnist.bemps.util}{-1.30}
\setnum{bm.octmnist.bemps.sevrec}{0.972}
\setnum{bm.octmnist.wce.auroc}{0.882}
\setnum{bm.octmnist.wce.auprc}{0.728}
\setnum{bm.octmnist.wce.ece}{0.196}
\setnum{bm.octmnist.wce.brier}{0.534}
\setnum{bm.octmnist.wce.nll}{1.495}
\setnum{bm.octmnist.wce.netben}{0.207}
\setnum{bm.octmnist.wce.util}{\textbf{-1.25}}
\setnum{bm.octmnist.wce.sevrec}{\textbf{0.976}}
\setnum{bm.octmnist.dusal.auroc}{0.883}
\setnum{bm.octmnist.dusal.auprc}{\textbf{0.732}}
\setnum{bm.octmnist.dusal.ece}{\textbf{0.172}}
\setnum{bm.octmnist.dusal.brier}{\textbf{0.506}}
\setnum{bm.octmnist.dusal.nll}{\textbf{1.155}}
\setnum{bm.octmnist.dusal.netben}{0.208}
\setnum{bm.octmnist.dusal.util}{-1.26}
\setnum{bm.octmnist.dusal.sevrec}{0.974}
\setnum{bm.breastmnist.random.auroc}{\textbf{0.804}}
\setnum{bm.breastmnist.random.auprc}{\textbf{0.656}}
\setnum{bm.breastmnist.random.ece}{\textbf{0.115}}
\setnum{bm.breastmnist.random.brier}{\textbf{0.320}}
\setnum{bm.breastmnist.random.nll}{\textbf{0.655}}
\setnum{bm.breastmnist.random.netben}{\na}
\setnum{bm.breastmnist.random.util}{\textbf{-0.55}}
\setnum{bm.breastmnist.random.sevrec}{\na}
\setnum{bm.breastmnist.bemps.auroc}{0.795}
\setnum{bm.breastmnist.bemps.auprc}{0.642}
\setnum{bm.breastmnist.bemps.ece}{0.120}
\setnum{bm.breastmnist.bemps.brier}{0.322}
\setnum{bm.breastmnist.bemps.nll}{0.698}
\setnum{bm.breastmnist.bemps.netben}{\na}
\setnum{bm.breastmnist.bemps.util}{-0.56}
\setnum{bm.breastmnist.bemps.sevrec}{\na}
\setnum{bm.breastmnist.wce.auroc}{0.796}
\setnum{bm.breastmnist.wce.auprc}{0.643}
\setnum{bm.breastmnist.wce.ece}{0.126}
\setnum{bm.breastmnist.wce.brier}{0.345}
\setnum{bm.breastmnist.wce.nll}{0.693}
\setnum{bm.breastmnist.wce.netben}{\na}
\setnum{bm.breastmnist.wce.util}{-0.56}
\setnum{bm.breastmnist.wce.sevrec}{\na}
\setnum{bm.breastmnist.dusal.auroc}{0.798}
\setnum{bm.breastmnist.dusal.auprc}{0.648}
\setnum{bm.breastmnist.dusal.ece}{0.121}
\setnum{bm.breastmnist.dusal.brier}{0.321}
\setnum{bm.breastmnist.dusal.nll}{0.675}
\setnum{bm.breastmnist.dusal.netben}{\na}
\setnum{bm.breastmnist.dusal.util}{-0.56}
\setnum{bm.breastmnist.dusal.sevrec}{\na}
\setnum{bm.isic2020.random.auroc}{0.753}
\setnum{bm.isic2020.random.auprc}{\textbf{0.068}}
\setnum{bm.isic2020.random.ece}{\textbf{0.032}}
\setnum{bm.isic2020.random.brier}{0.105}
\setnum{bm.isic2020.random.nll}{0.230}
\setnum{bm.isic2020.random.netben}{\na}
\setnum{bm.isic2020.random.util}{-0.24}
\setnum{bm.isic2020.random.sevrec}{\na}
\setnum{bm.isic2020.bemps.auroc}{0.736}
\setnum{bm.isic2020.bemps.auprc}{0.065}
\setnum{bm.isic2020.bemps.ece}{0.037}
\setnum{bm.isic2020.bemps.brier}{\textbf{0.098}}
\setnum{bm.isic2020.bemps.nll}{0.247}
\setnum{bm.isic2020.bemps.netben}{\na}
\setnum{bm.isic2020.bemps.util}{\textbf{-0.22}}
\setnum{bm.isic2020.bemps.sevrec}{\na}
\setnum{bm.isic2020.wce.auroc}{\textbf{0.754}}
\setnum{bm.isic2020.wce.auprc}{0.063}
\setnum{bm.isic2020.wce.ece}{0.049}
\setnum{bm.isic2020.wce.brier}{0.133}
\setnum{bm.isic2020.wce.nll}{0.319}
\setnum{bm.isic2020.wce.netben}{\na}
\setnum{bm.isic2020.wce.util}{-0.24}
\setnum{bm.isic2020.wce.sevrec}{\na}
\setnum{bm.isic2020.dusal.auroc}{0.718}
\setnum{bm.isic2020.dusal.auprc}{0.060}
\setnum{bm.isic2020.dusal.ece}{0.034}
\setnum{bm.isic2020.dusal.brier}{0.103}
\setnum{bm.isic2020.dusal.nll}{\textbf{0.221}}
\setnum{bm.isic2020.dusal.netben}{\na}
\setnum{bm.isic2020.dusal.util}{-0.24}
\setnum{bm.isic2020.dusal.sevrec}{\na}
\setnum{bm.ade.random.auroc}{0.881}
\setnum{bm.ade.random.auprc}{0.759}
\setnum{bm.ade.random.ece}{0.093}
\setnum{bm.ade.random.brier}{0.272}
\setnum{bm.ade.random.nll}{0.501}
\setnum{bm.ade.random.netben}{\na}
\setnum{bm.ade.random.util}{-0.41}
\setnum{bm.ade.random.sevrec}{\na}
\setnum{bm.ade.bemps.auroc}{0.896}
\setnum{bm.ade.bemps.auprc}{\textbf{0.793}}
\setnum{bm.ade.bemps.ece}{0.085}
\setnum{bm.ade.bemps.brier}{0.249}
\setnum{bm.ade.bemps.nll}{0.456}
\setnum{bm.ade.bemps.netben}{\na}
\setnum{bm.ade.bemps.util}{-0.40}
\setnum{bm.ade.bemps.sevrec}{\na}
\setnum{bm.ade.wce.auroc}{\textbf{0.898}}
\setnum{bm.ade.wce.auprc}{0.788}
\setnum{bm.ade.wce.ece}{0.100}
\setnum{bm.ade.wce.brier}{0.276}
\setnum{bm.ade.wce.nll}{0.510}
\setnum{bm.ade.wce.netben}{\na}
\setnum{bm.ade.wce.util}{\textbf{-0.36}}
\setnum{bm.ade.wce.sevrec}{\na}
\setnum{bm.ade.dusal.auroc}{0.897}
\setnum{bm.ade.dusal.auprc}{0.790}
\setnum{bm.ade.dusal.ece}{\textbf{0.057}}
\setnum{bm.ade.dusal.brier}{\textbf{0.237}}
\setnum{bm.ade.dusal.nll}{\textbf{0.392}}
\setnum{bm.ade.dusal.netben}{\na}
\setnum{bm.ade.dusal.util}{-0.36}
\setnum{bm.ade.dusal.sevrec}{\na}
\setnum{bm.medabstracts.random.auroc}{0.845}
\setnum{bm.medabstracts.random.auprc}{0.577}
\setnum{bm.medabstracts.random.ece}{0.203}
\setnum{bm.medabstracts.random.brier}{0.625}
\setnum{bm.medabstracts.random.nll}{1.235}
\setnum{bm.medabstracts.random.netben}{0.070}
\setnum{bm.medabstracts.random.util}{-0.90}
\setnum{bm.medabstracts.random.sevrec}{0.871}
\setnum{bm.medabstracts.bemps.auroc}{0.856}
\setnum{bm.medabstracts.bemps.auprc}{0.602}
\setnum{bm.medabstracts.bemps.ece}{0.215}
\setnum{bm.medabstracts.bemps.brier}{0.612}
\setnum{bm.medabstracts.bemps.nll}{1.281}
\setnum{bm.medabstracts.bemps.netben}{0.072}
\setnum{bm.medabstracts.bemps.util}{-0.85}
\setnum{bm.medabstracts.bemps.sevrec}{0.872}
\setnum{bm.medabstracts.wce.auroc}{\textbf{0.862}}
\setnum{bm.medabstracts.wce.auprc}{\textbf{0.613}}
\setnum{bm.medabstracts.wce.ece}{0.199}
\setnum{bm.medabstracts.wce.brier}{0.596}
\setnum{bm.medabstracts.wce.nll}{1.284}
\setnum{bm.medabstracts.wce.netben}{\textbf{0.073}}
\setnum{bm.medabstracts.wce.util}{\textbf{-0.74}}
\setnum{bm.medabstracts.wce.sevrec}{\textbf{0.924}}
\setnum{bm.medabstracts.dusal.auroc}{0.855}
\setnum{bm.medabstracts.dusal.auprc}{0.599}
\setnum{bm.medabstracts.dusal.ece}{\textbf{0.182}}
\setnum{bm.medabstracts.dusal.brier}{\textbf{0.592}}
\setnum{bm.medabstracts.dusal.nll}{\textbf{1.160}}
\setnum{bm.medabstracts.dusal.netben}{0.073}
\setnum{bm.medabstracts.dusal.util}{-0.82}
\setnum{bm.medabstracts.dusal.sevrec}{0.890}
\setnum{bz.random.auroc}{0.940}
\setnum{bz.random.auprc}{0.743}
\setnum{bz.random.ece}{0.052}
\setnum{bz.random.brier}{\textbf{0.375}}
\setnum{bz.random.nll}{\textbf{0.923}}
\setnum{bz.random.netben}{0.060}
\setnum{bz.random.util}{-0.42}
\setnum{bz.random.sevrec}{0.932}
\setnum{bz.bemps.auroc}{0.937}
\setnum{bz.bemps.auprc}{0.729}
\setnum{bz.bemps.ece}{0.059}
\setnum{bz.bemps.brier}{0.401}
\setnum{bz.bemps.nll}{0.987}
\setnum{bz.bemps.netben}{0.061}
\setnum{bz.bemps.util}{-0.43}
\setnum{bz.bemps.sevrec}{0.936}
\setnum{bz.wce.auroc}{0.928}
\setnum{bz.wce.auprc}{0.730}
\setnum{bz.wce.ece}{0.051}
\setnum{bz.wce.brier}{0.396}
\setnum{bz.wce.nll}{1.033}
\setnum{bz.wce.netben}{0.061}
\setnum{bz.wce.util}{-0.42}
\setnum{bz.wce.sevrec}{\textbf{0.945}}
\setnum{bz.dusal.auroc}{0.932}
\setnum{bz.dusal.auprc}{0.739}
\setnum{bz.dusal.ece}{\textbf{0.043}}
\setnum{bz.dusal.brier}{0.393}
\setnum{bz.dusal.nll}{0.924}
\setnum{bz.dusal.netben}{\textbf{0.062}}
\setnum{bz.dusal.util}{-0.42}
\setnum{bz.dusal.sevrec}{0.935}
\setnum{bz.bald.auroc}{0.937}
\setnum{bz.bald.auprc}{0.730}
\setnum{bz.bald.ece}{0.061}
\setnum{bz.bald.brier}{0.406}
\setnum{bz.bald.nll}{0.999}
\setnum{bz.bald.netben}{0.061}
\setnum{bz.bald.util}{-0.43}
\setnum{bz.bald.sevrec}{0.935}
\setnum{bz.batchbald.auroc}{0.936}
\setnum{bz.batchbald.auprc}{0.729}
\setnum{bz.batchbald.ece}{0.059}
\setnum{bz.batchbald.brier}{0.407}
\setnum{bz.batchbald.nll}{1.005}
\setnum{bz.batchbald.netben}{0.061}
\setnum{bz.batchbald.util}{-0.43}
\setnum{bz.batchbald.sevrec}{0.935}
\setnum{bz.badge.auroc}{0.941}
\setnum{bz.badge.auprc}{\textbf{0.754}}
\setnum{bz.badge.ece}{0.049}
\setnum{bz.badge.brier}{0.376}
\setnum{bz.badge.nll}{0.934}
\setnum{bz.badge.netben}{0.062}
\setnum{bz.badge.util}{\textbf{-0.41}}
\setnum{bz.badge.sevrec}{0.935}
\setnum{bz.coreset.auroc}{\textbf{0.942}}
\setnum{bz.coreset.auprc}{0.752}
\setnum{bz.coreset.ece}{0.063}
\setnum{bz.coreset.brier}{0.382}
\setnum{bz.coreset.nll}{0.951}
\setnum{bz.coreset.netben}{0.062}
\setnum{bz.coreset.util}{-0.42}
\setnum{bz.coreset.sevrec}{0.936}
\setnum{bz.entropy.auroc}{0.930}
\setnum{bz.entropy.auprc}{0.719}
\setnum{bz.entropy.ece}{0.068}
\setnum{bz.entropy.brier}{0.409}
\setnum{bz.entropy.nll}{1.044}
\setnum{bz.entropy.netben}{0.061}
\setnum{bz.entropy.util}{-0.44}
\setnum{bz.entropy.sevrec}{0.933}
\setnum{bz.margin.auroc}{0.930}
\setnum{bz.margin.auprc}{0.731}
\setnum{bz.margin.ece}{0.052}
\setnum{bz.margin.brier}{0.390}
\setnum{bz.margin.nll}{1.013}
\setnum{bz.margin.netben}{0.061}
\setnum{bz.margin.util}{-0.42}
\setnum{bz.margin.sevrec}{0.934}
\setnum{boz.random.auroc}{0.879}
\setnum{boz.random.auprc}{0.722}
\setnum{boz.random.ece}{0.194}
\setnum{boz.random.brier}{0.530}
\setnum{boz.random.nll}{1.463}
\setnum{boz.random.netben}{0.207}
\setnum{boz.random.util}{-1.27}
\setnum{boz.random.sevrec}{0.969}
\setnum{boz.bemps.auroc}{0.884}
\setnum{boz.bemps.auprc}{0.724}
\setnum{boz.bemps.ece}{0.199}
\setnum{boz.bemps.brier}{0.535}
\setnum{boz.bemps.nll}{1.516}
\setnum{boz.bemps.netben}{0.209}
\setnum{boz.bemps.util}{-1.30}
\setnum{boz.bemps.sevrec}{0.972}
\setnum{boz.wce.auroc}{0.882}
\setnum{boz.wce.auprc}{0.728}
\setnum{boz.wce.ece}{0.196}
\setnum{boz.wce.brier}{0.534}
\setnum{boz.wce.nll}{1.495}
\setnum{boz.wce.netben}{0.207}
\setnum{boz.wce.util}{-1.25}
\setnum{boz.wce.sevrec}{\textbf{0.976}}
\setnum{boz.dusal.auroc}{0.883}
\setnum{boz.dusal.auprc}{0.732}
\setnum{boz.dusal.ece}{\textbf{0.172}}
\setnum{boz.dusal.brier}{\textbf{0.506}}
\setnum{boz.dusal.nll}{\textbf{1.155}}
\setnum{boz.dusal.netben}{0.208}
\setnum{boz.dusal.util}{-1.26}
\setnum{boz.dusal.sevrec}{0.974}
\setnum{boz.bald.auroc}{\textbf{0.887}}
\setnum{boz.bald.auprc}{0.732}
\setnum{boz.bald.ece}{0.195}
\setnum{boz.bald.brier}{0.530}
\setnum{boz.bald.nll}{1.502}
\setnum{boz.bald.netben}{\textbf{0.210}}
\setnum{boz.bald.util}{-1.29}
\setnum{boz.bald.sevrec}{0.974}
\setnum{boz.batchbald.auroc}{0.886}
\setnum{boz.batchbald.auprc}{0.732}
\setnum{boz.batchbald.ece}{0.198}
\setnum{boz.batchbald.brier}{0.532}
\setnum{boz.batchbald.nll}{1.502}
\setnum{boz.batchbald.netben}{0.209}
\setnum{boz.batchbald.util}{-1.30}
\setnum{boz.batchbald.sevrec}{0.974}
\setnum{boz.badge.auroc}{0.883}
\setnum{boz.badge.auprc}{0.727}
\setnum{boz.badge.ece}{0.202}
\setnum{boz.badge.brier}{0.536}
\setnum{boz.badge.nll}{1.543}
\setnum{boz.badge.netben}{0.208}
\setnum{boz.badge.util}{-1.28}
\setnum{boz.badge.sevrec}{0.974}
\setnum{boz.coreset.auroc}{0.878}
\setnum{boz.coreset.auprc}{0.719}
\setnum{boz.coreset.ece}{0.192}
\setnum{boz.coreset.brier}{0.528}
\setnum{boz.coreset.nll}{1.446}
\setnum{boz.coreset.netben}{0.208}
\setnum{boz.coreset.util}{\textbf{-1.24}}
\setnum{boz.coreset.sevrec}{0.972}
\setnum{boz.entropy.auroc}{0.883}
\setnum{boz.entropy.auprc}{0.723}
\setnum{boz.entropy.ece}{0.188}
\setnum{boz.entropy.brier}{0.520}
\setnum{boz.entropy.nll}{1.474}
\setnum{boz.entropy.netben}{0.210}
\setnum{boz.entropy.util}{-1.26}
\setnum{boz.entropy.sevrec}{0.973}
\setnum{boz.margin.auroc}{0.886}
\setnum{boz.margin.auprc}{\textbf{0.733}}
\setnum{boz.margin.ece}{0.197}
\setnum{boz.margin.brier}{0.529}
\setnum{boz.margin.nll}{1.502}
\setnum{boz.margin.netben}{0.208}
\setnum{boz.margin.util}{-1.28}
\setnum{boz.margin.sevrec}{0.973}
\setnum{bzd.dermamnist.random.auroc}{0.873}
\setnum{bzd.dermamnist.random.auprc}{0.444}
\setnum{bzd.dermamnist.random.ece}{0.140}
\setnum{bzd.dermamnist.random.brier}{0.449}
\setnum{bzd.dermamnist.random.nll}{1.157}
\setnum{bzd.dermamnist.random.netben}{0.036}
\setnum{bzd.dermamnist.random.util}{-0.83}
\setnum{bzd.dermamnist.random.sevrec}{0.751}
\setnum{bzd.dermamnist.bemps.auroc}{\textbf{0.878}}
\setnum{bzd.dermamnist.bemps.auprc}{0.480}
\setnum{bzd.dermamnist.bemps.ece}{0.131}
\setnum{bzd.dermamnist.bemps.brier}{0.437}
\setnum{bzd.dermamnist.bemps.nll}{1.120}
\setnum{bzd.dermamnist.bemps.netben}{0.039}
\setnum{bzd.dermamnist.bemps.util}{-0.73}
\setnum{bzd.dermamnist.bemps.sevrec}{0.794}
\setnum{bzd.dermamnist.wce.auroc}{0.861}
\setnum{bzd.dermamnist.wce.auprc}{0.447}
\setnum{bzd.dermamnist.wce.ece}{0.137}
\setnum{bzd.dermamnist.wce.brier}{0.498}
\setnum{bzd.dermamnist.wce.nll}{1.211}
\setnum{bzd.dermamnist.wce.netben}{0.031}
\setnum{bzd.dermamnist.wce.util}{\textbf{-0.71}}
\setnum{bzd.dermamnist.wce.sevrec}{\textbf{0.853}}
\setnum{bzd.dermamnist.dusal.auroc}{0.869}
\setnum{bzd.dermamnist.dusal.auprc}{0.467}
\setnum{bzd.dermamnist.dusal.ece}{\textbf{0.112}}
\setnum{bzd.dermamnist.dusal.brier}{0.436}
\setnum{bzd.dermamnist.dusal.nll}{\textbf{1.035}}
\setnum{bzd.dermamnist.dusal.netben}{0.039}
\setnum{bzd.dermamnist.dusal.util}{-0.75}
\setnum{bzd.dermamnist.dusal.sevrec}{0.796}
\setnum{bzd.dermamnist.bald.auroc}{0.875}
\setnum{bzd.dermamnist.bald.auprc}{0.483}
\setnum{bzd.dermamnist.bald.ece}{0.129}
\setnum{bzd.dermamnist.bald.brier}{0.433}
\setnum{bzd.dermamnist.bald.nll}{1.116}
\setnum{bzd.dermamnist.bald.netben}{0.039}
\setnum{bzd.dermamnist.bald.util}{-0.73}
\setnum{bzd.dermamnist.bald.sevrec}{0.799}
\setnum{bzd.dermamnist.batchbald.auroc}{0.873}
\setnum{bzd.dermamnist.batchbald.auprc}{0.460}
\setnum{bzd.dermamnist.batchbald.ece}{0.129}
\setnum{bzd.dermamnist.batchbald.brier}{0.434}
\setnum{bzd.dermamnist.batchbald.nll}{1.127}
\setnum{bzd.dermamnist.batchbald.netben}{0.038}
\setnum{bzd.dermamnist.batchbald.util}{-0.80}
\setnum{bzd.dermamnist.batchbald.sevrec}{0.766}
\setnum{bzd.dermamnist.badge.auroc}{0.878}
\setnum{bzd.dermamnist.badge.auprc}{0.482}
\setnum{bzd.dermamnist.badge.ece}{0.129}
\setnum{bzd.dermamnist.badge.brier}{0.424}
\setnum{bzd.dermamnist.badge.nll}{1.104}
\setnum{bzd.dermamnist.badge.netben}{0.039}
\setnum{bzd.dermamnist.badge.util}{-0.77}
\setnum{bzd.dermamnist.badge.sevrec}{0.772}
\setnum{bzd.dermamnist.coreset.auroc}{0.878}
\setnum{bzd.dermamnist.coreset.auprc}{0.472}
\setnum{bzd.dermamnist.coreset.ece}{0.131}
\setnum{bzd.dermamnist.coreset.brier}{0.434}
\setnum{bzd.dermamnist.coreset.nll}{1.114}
\setnum{bzd.dermamnist.coreset.netben}{0.038}
\setnum{bzd.dermamnist.coreset.util}{-0.78}
\setnum{bzd.dermamnist.coreset.sevrec}{0.776}
\setnum{bzd.dermamnist.entropy.auroc}{0.875}
\setnum{bzd.dermamnist.entropy.auprc}{\textbf{0.488}}
\setnum{bzd.dermamnist.entropy.ece}{0.131}
\setnum{bzd.dermamnist.entropy.brier}{0.437}
\setnum{bzd.dermamnist.entropy.nll}{1.146}
\setnum{bzd.dermamnist.entropy.netben}{\textbf{0.040}}
\setnum{bzd.dermamnist.entropy.util}{-0.71}
\setnum{bzd.dermamnist.entropy.sevrec}{0.811}
\setnum{bzd.dermamnist.margin.auroc}{0.877}
\setnum{bzd.dermamnist.margin.auprc}{0.485}
\setnum{bzd.dermamnist.margin.ece}{0.128}
\setnum{bzd.dermamnist.margin.brier}{\textbf{0.421}}
\setnum{bzd.dermamnist.margin.nll}{1.110}
\setnum{bzd.dermamnist.margin.netben}{0.039}
\setnum{bzd.dermamnist.margin.util}{-0.78}
\setnum{bzd.dermamnist.margin.sevrec}{0.771}
\setnum{bzd.bloodmnist.random.auroc}{0.978}
\setnum{bzd.bloodmnist.random.auprc}{0.885}
\setnum{bzd.bloodmnist.random.ece}{0.037}
\setnum{bzd.bloodmnist.random.brier}{0.215}
\setnum{bzd.bloodmnist.random.nll}{0.482}
\setnum{bzd.bloodmnist.random.netben}{0.054}
\setnum{bzd.bloodmnist.random.util}{-0.37}
\setnum{bzd.bloodmnist.random.sevrec}{0.884}
\setnum{bzd.bloodmnist.bemps.auroc}{0.982}
\setnum{bzd.bloodmnist.bemps.auprc}{0.907}
\setnum{bzd.bloodmnist.bemps.ece}{0.026}
\setnum{bzd.bloodmnist.bemps.brier}{0.184}
\setnum{bzd.bloodmnist.bemps.nll}{0.400}
\setnum{bzd.bloodmnist.bemps.netben}{0.059}
\setnum{bzd.bloodmnist.bemps.util}{-0.32}
\setnum{bzd.bloodmnist.bemps.sevrec}{0.913}
\setnum{bzd.bloodmnist.wce.auroc}{0.979}
\setnum{bzd.bloodmnist.wce.auprc}{0.896}
\setnum{bzd.bloodmnist.wce.ece}{0.028}
\setnum{bzd.bloodmnist.wce.brier}{0.202}
\setnum{bzd.bloodmnist.wce.nll}{0.440}
\setnum{bzd.bloodmnist.wce.netben}{0.057}
\setnum{bzd.bloodmnist.wce.util}{-0.33}
\setnum{bzd.bloodmnist.wce.sevrec}{\textbf{0.929}}
\setnum{bzd.bloodmnist.dusal.auroc}{0.982}
\setnum{bzd.bloodmnist.dusal.auprc}{0.907}
\setnum{bzd.bloodmnist.dusal.ece}{\textbf{0.021}}
\setnum{bzd.bloodmnist.dusal.brier}{0.183}
\setnum{bzd.bloodmnist.dusal.nll}{0.390}
\setnum{bzd.bloodmnist.dusal.netben}{0.059}
\setnum{bzd.bloodmnist.dusal.util}{-0.31}
\setnum{bzd.bloodmnist.dusal.sevrec}{0.914}
\setnum{bzd.bloodmnist.bald.auroc}{\textbf{0.984}}
\setnum{bzd.bloodmnist.bald.auprc}{0.912}
\setnum{bzd.bloodmnist.bald.ece}{0.024}
\setnum{bzd.bloodmnist.bald.brier}{0.177}
\setnum{bzd.bloodmnist.bald.nll}{0.383}
\setnum{bzd.bloodmnist.bald.netben}{\textbf{0.060}}
\setnum{bzd.bloodmnist.bald.util}{-0.30}
\setnum{bzd.bloodmnist.bald.sevrec}{0.919}
\setnum{bzd.bloodmnist.batchbald.auroc}{0.984}
\setnum{bzd.bloodmnist.batchbald.auprc}{0.913}
\setnum{bzd.bloodmnist.batchbald.ece}{0.024}
\setnum{bzd.bloodmnist.batchbald.brier}{0.179}
\setnum{bzd.bloodmnist.batchbald.nll}{0.391}
\setnum{bzd.bloodmnist.batchbald.netben}{0.060}
\setnum{bzd.bloodmnist.batchbald.util}{-0.30}
\setnum{bzd.bloodmnist.batchbald.sevrec}{0.917}
\setnum{bzd.bloodmnist.badge.auroc}{0.984}
\setnum{bzd.bloodmnist.badge.auprc}{0.914}
\setnum{bzd.bloodmnist.badge.ece}{0.023}
\setnum{bzd.bloodmnist.badge.brier}{0.176}
\setnum{bzd.bloodmnist.badge.nll}{0.382}
\setnum{bzd.bloodmnist.badge.netben}{0.060}
\setnum{bzd.bloodmnist.badge.util}{-0.30}
\setnum{bzd.bloodmnist.badge.sevrec}{0.921}
\setnum{bzd.bloodmnist.coreset.auroc}{0.982}
\setnum{bzd.bloodmnist.coreset.auprc}{0.905}
\setnum{bzd.bloodmnist.coreset.ece}{0.026}
\setnum{bzd.bloodmnist.coreset.brier}{0.187}
\setnum{bzd.bloodmnist.coreset.nll}{0.409}
\setnum{bzd.bloodmnist.coreset.netben}{0.058}
\setnum{bzd.bloodmnist.coreset.util}{-0.32}
\setnum{bzd.bloodmnist.coreset.sevrec}{0.909}
\setnum{bzd.bloodmnist.entropy.auroc}{0.982}
\setnum{bzd.bloodmnist.entropy.auprc}{0.907}
\setnum{bzd.bloodmnist.entropy.ece}{0.025}
\setnum{bzd.bloodmnist.entropy.brier}{0.183}
\setnum{bzd.bloodmnist.entropy.nll}{0.394}
\setnum{bzd.bloodmnist.entropy.netben}{0.059}
\setnum{bzd.bloodmnist.entropy.util}{-0.31}
\setnum{bzd.bloodmnist.entropy.sevrec}{0.920}
\setnum{bzd.bloodmnist.margin.auroc}{0.984}
\setnum{bzd.bloodmnist.margin.auprc}{\textbf{0.917}}
\setnum{bzd.bloodmnist.margin.ece}{0.021}
\setnum{bzd.bloodmnist.margin.brier}{\textbf{0.172}}
\setnum{bzd.bloodmnist.margin.nll}{\textbf{0.372}}
\setnum{bzd.bloodmnist.margin.netben}{0.060}
\setnum{bzd.bloodmnist.margin.util}{\textbf{-0.29}}
\setnum{bzd.bloodmnist.margin.sevrec}{0.928}
\setnum{bzd.pneumoniamnist.random.auroc}{0.932}
\setnum{bzd.pneumoniamnist.random.auprc}{0.938}
\setnum{bzd.pneumoniamnist.random.ece}{0.120}
\setnum{bzd.pneumoniamnist.random.brier}{0.273}
\setnum{bzd.pneumoniamnist.random.nll}{0.751}
\setnum{bzd.pneumoniamnist.random.netben}{\na}
\setnum{bzd.pneumoniamnist.random.util}{-0.22}
\setnum{bzd.pneumoniamnist.random.sevrec}{\na}
\setnum{bzd.pneumoniamnist.bemps.auroc}{\textbf{0.942}}
\setnum{bzd.pneumoniamnist.bemps.auprc}{0.951}
\setnum{bzd.pneumoniamnist.bemps.ece}{0.109}
\setnum{bzd.pneumoniamnist.bemps.brier}{0.248}
\setnum{bzd.pneumoniamnist.bemps.nll}{0.750}
\setnum{bzd.pneumoniamnist.bemps.netben}{\na}
\setnum{bzd.pneumoniamnist.bemps.util}{\textbf{-0.20}}
\setnum{bzd.pneumoniamnist.bemps.sevrec}{\na}
\setnum{bzd.pneumoniamnist.wce.auroc}{0.939}
\setnum{bzd.pneumoniamnist.wce.auprc}{0.948}
\setnum{bzd.pneumoniamnist.wce.ece}{0.118}
\setnum{bzd.pneumoniamnist.wce.brier}{0.267}
\setnum{bzd.pneumoniamnist.wce.nll}{0.931}
\setnum{bzd.pneumoniamnist.wce.netben}{\na}
\setnum{bzd.pneumoniamnist.wce.util}{-0.21}
\setnum{bzd.pneumoniamnist.wce.sevrec}{\na}
\setnum{bzd.pneumoniamnist.dusal.auroc}{0.941}
\setnum{bzd.pneumoniamnist.dusal.auprc}{0.949}
\setnum{bzd.pneumoniamnist.dusal.ece}{0.107}
\setnum{bzd.pneumoniamnist.dusal.brier}{0.245}
\setnum{bzd.pneumoniamnist.dusal.nll}{0.702}
\setnum{bzd.pneumoniamnist.dusal.netben}{\na}
\setnum{bzd.pneumoniamnist.dusal.util}{-0.20}
\setnum{bzd.pneumoniamnist.dusal.sevrec}{\na}
\setnum{bzd.pneumoniamnist.bald.auroc}{0.939}
\setnum{bzd.pneumoniamnist.bald.auprc}{0.948}
\setnum{bzd.pneumoniamnist.bald.ece}{0.112}
\setnum{bzd.pneumoniamnist.bald.brier}{0.255}
\setnum{bzd.pneumoniamnist.bald.nll}{0.789}
\setnum{bzd.pneumoniamnist.bald.netben}{\na}
\setnum{bzd.pneumoniamnist.bald.util}{-0.21}
\setnum{bzd.pneumoniamnist.bald.sevrec}{\na}
\setnum{bzd.pneumoniamnist.batchbald.auroc}{0.938}
\setnum{bzd.pneumoniamnist.batchbald.auprc}{0.946}
\setnum{bzd.pneumoniamnist.batchbald.ece}{0.116}
\setnum{bzd.pneumoniamnist.batchbald.brier}{0.263}
\setnum{bzd.pneumoniamnist.batchbald.nll}{0.790}
\setnum{bzd.pneumoniamnist.batchbald.netben}{\na}
\setnum{bzd.pneumoniamnist.batchbald.util}{-0.21}
\setnum{bzd.pneumoniamnist.batchbald.sevrec}{\na}
\setnum{bzd.pneumoniamnist.badge.auroc}{0.942}
\setnum{bzd.pneumoniamnist.badge.auprc}{\textbf{0.952}}
\setnum{bzd.pneumoniamnist.badge.ece}{0.109}
\setnum{bzd.pneumoniamnist.badge.brier}{0.249}
\setnum{bzd.pneumoniamnist.badge.nll}{0.756}
\setnum{bzd.pneumoniamnist.badge.netben}{\na}
\setnum{bzd.pneumoniamnist.badge.util}{-0.20}
\setnum{bzd.pneumoniamnist.badge.sevrec}{\na}
\setnum{bzd.pneumoniamnist.coreset.auroc}{0.937}
\setnum{bzd.pneumoniamnist.coreset.auprc}{0.945}
\setnum{bzd.pneumoniamnist.coreset.ece}{\textbf{0.103}}
\setnum{bzd.pneumoniamnist.coreset.brier}{\textbf{0.241}}
\setnum{bzd.pneumoniamnist.coreset.nll}{\textbf{0.678}}
\setnum{bzd.pneumoniamnist.coreset.netben}{\na}
\setnum{bzd.pneumoniamnist.coreset.util}{-0.20}
\setnum{bzd.pneumoniamnist.coreset.sevrec}{\na}
\setnum{bzd.pneumoniamnist.entropy.auroc}{0.942}
\setnum{bzd.pneumoniamnist.entropy.auprc}{0.952}
\setnum{bzd.pneumoniamnist.entropy.ece}{0.111}
\setnum{bzd.pneumoniamnist.entropy.brier}{0.253}
\setnum{bzd.pneumoniamnist.entropy.nll}{0.772}
\setnum{bzd.pneumoniamnist.entropy.netben}{\na}
\setnum{bzd.pneumoniamnist.entropy.util}{-0.21}
\setnum{bzd.pneumoniamnist.entropy.sevrec}{\na}
\setnum{bzd.pneumoniamnist.margin.auroc}{0.942}
\setnum{bzd.pneumoniamnist.margin.auprc}{0.952}
\setnum{bzd.pneumoniamnist.margin.ece}{0.111}
\setnum{bzd.pneumoniamnist.margin.brier}{0.253}
\setnum{bzd.pneumoniamnist.margin.nll}{0.772}
\setnum{bzd.pneumoniamnist.margin.netben}{\na}
\setnum{bzd.pneumoniamnist.margin.util}{-0.21}
\setnum{bzd.pneumoniamnist.margin.sevrec}{\na}
\setnum{bzd.retinamnist.random.auroc}{0.664}
\setnum{bzd.retinamnist.random.auprc}{0.328}
\setnum{bzd.retinamnist.random.ece}{0.314}
\setnum{bzd.retinamnist.random.brier}{0.815}
\setnum{bzd.retinamnist.random.nll}{2.359}
\setnum{bzd.retinamnist.random.netben}{0.133}
\setnum{bzd.retinamnist.random.util}{-2.55}
\setnum{bzd.retinamnist.random.sevrec}{0.795}
\setnum{bzd.retinamnist.bemps.auroc}{0.666}
\setnum{bzd.retinamnist.bemps.auprc}{0.330}
\setnum{bzd.retinamnist.bemps.ece}{0.327}
\setnum{bzd.retinamnist.bemps.brier}{0.824}
\setnum{bzd.retinamnist.bemps.nll}{2.461}
\setnum{bzd.retinamnist.bemps.netben}{0.132}
\setnum{bzd.retinamnist.bemps.util}{-2.51}
\setnum{bzd.retinamnist.bemps.sevrec}{0.788}
\setnum{bzd.retinamnist.wce.auroc}{0.644}
\setnum{bzd.retinamnist.wce.auprc}{0.322}
\setnum{bzd.retinamnist.wce.ece}{0.308}
\setnum{bzd.retinamnist.wce.brier}{0.825}
\setnum{bzd.retinamnist.wce.nll}{2.256}
\setnum{bzd.retinamnist.wce.netben}{\textbf{0.138}}
\setnum{bzd.retinamnist.wce.util}{\textbf{-2.49}}
\setnum{bzd.retinamnist.wce.sevrec}{\textbf{0.842}}
\setnum{bzd.retinamnist.dusal.auroc}{0.667}
\setnum{bzd.retinamnist.dusal.auprc}{0.332}
\setnum{bzd.retinamnist.dusal.ece}{\textbf{0.300}}
\setnum{bzd.retinamnist.dusal.brier}{\textbf{0.789}}
\setnum{bzd.retinamnist.dusal.nll}{\textbf{2.135}}
\setnum{bzd.retinamnist.dusal.netben}{0.136}
\setnum{bzd.retinamnist.dusal.util}{-2.55}
\setnum{bzd.retinamnist.dusal.sevrec}{0.804}
\setnum{bzd.retinamnist.bald.auroc}{0.665}
\setnum{bzd.retinamnist.bald.auprc}{0.329}
\setnum{bzd.retinamnist.bald.ece}{0.323}
\setnum{bzd.retinamnist.bald.brier}{0.818}
\setnum{bzd.retinamnist.bald.nll}{2.393}
\setnum{bzd.retinamnist.bald.netben}{0.131}
\setnum{bzd.retinamnist.bald.util}{-2.52}
\setnum{bzd.retinamnist.bald.sevrec}{0.780}
\setnum{bzd.retinamnist.batchbald.auroc}{\textbf{0.676}}
\setnum{bzd.retinamnist.batchbald.auprc}{\textbf{0.335}}
\setnum{bzd.retinamnist.batchbald.ece}{0.302}
\setnum{bzd.retinamnist.batchbald.brier}{0.792}
\setnum{bzd.retinamnist.batchbald.nll}{2.284}
\setnum{bzd.retinamnist.batchbald.netben}{0.137}
\setnum{bzd.retinamnist.batchbald.util}{-2.52}
\setnum{bzd.retinamnist.batchbald.sevrec}{0.800}
\setnum{bzd.retinamnist.badge.auroc}{0.663}
\setnum{bzd.retinamnist.badge.auprc}{0.326}
\setnum{bzd.retinamnist.badge.ece}{0.326}
\setnum{bzd.retinamnist.badge.brier}{0.825}
\setnum{bzd.retinamnist.badge.nll}{2.425}
\setnum{bzd.retinamnist.badge.netben}{0.134}
\setnum{bzd.retinamnist.badge.util}{-2.55}
\setnum{bzd.retinamnist.badge.sevrec}{0.791}
\setnum{bzd.retinamnist.coreset.auroc}{0.664}
\setnum{bzd.retinamnist.coreset.auprc}{0.329}
\setnum{bzd.retinamnist.coreset.ece}{0.323}
\setnum{bzd.retinamnist.coreset.brier}{0.819}
\setnum{bzd.retinamnist.coreset.nll}{2.385}
\setnum{bzd.retinamnist.coreset.netben}{0.136}
\setnum{bzd.retinamnist.coreset.util}{-2.55}
\setnum{bzd.retinamnist.coreset.sevrec}{0.798}
\setnum{bzd.retinamnist.entropy.auroc}{0.662}
\setnum{bzd.retinamnist.entropy.auprc}{0.331}
\setnum{bzd.retinamnist.entropy.ece}{0.329}
\setnum{bzd.retinamnist.entropy.brier}{0.828}
\setnum{bzd.retinamnist.entropy.nll}{2.523}
\setnum{bzd.retinamnist.entropy.netben}{0.132}
\setnum{bzd.retinamnist.entropy.util}{-2.51}
\setnum{bzd.retinamnist.entropy.sevrec}{0.791}
\setnum{bzd.retinamnist.margin.auroc}{0.672}
\setnum{bzd.retinamnist.margin.auprc}{0.333}
\setnum{bzd.retinamnist.margin.ece}{0.321}
\setnum{bzd.retinamnist.margin.brier}{0.813}
\setnum{bzd.retinamnist.margin.nll}{2.403}
\setnum{bzd.retinamnist.margin.netben}{0.135}
\setnum{bzd.retinamnist.margin.util}{-2.49}
\setnum{bzd.retinamnist.margin.sevrec}{0.787}
\setnum{bz.delta.auroc}{-0.010}
\setnum{bz.delta.auprc}{-0.015}
\setnum{bz.delta.ece}{-12\%}
\setnum{bz.delta.brier}{+5\%}
\setnum{bz.delta.nll}{+0\%}
\setnum{bz.delta.netben}{+0.000}
\setnum{bz.delta.util}{-0.010}
\setnum{bz.delta.sevrec}{-0.010}
\setnum{boz.delta.auroc}{-0.004}
\setnum{boz.delta.auprc}{-0.001}
\setnum{boz.delta.ece}{-9\%}
\setnum{boz.delta.brier}{-3\%}
\setnum{boz.delta.nll}{-20\%}
\setnum{boz.delta.netben}{-0.002}
\setnum{boz.delta.util}{-0.020}
\setnum{boz.delta.sevrec}{-0.002}
\setnum{bm.pathmnist.delta.auroc}{-0.008}
\setnum{bm.pathmnist.delta.auprc}{-0.004}
\setnum{bm.pathmnist.delta.ece}{-16\%}
\setnum{bm.pathmnist.delta.brier}{+5\%}
\setnum{bm.pathmnist.delta.nll}{+0\%}
\setnum{bm.pathmnist.delta.netben}{+0.001}
\setnum{bm.pathmnist.delta.util}{+0.000}
\setnum{bm.pathmnist.delta.sevrec}{-0.010}
\setnum{bm.dermamnist.delta.auroc}{-0.009}
\setnum{bm.dermamnist.delta.auprc}{-0.013}
\setnum{bm.dermamnist.delta.ece}{-15\%}
\setnum{bm.dermamnist.delta.brier}{-0\%}
\setnum{bm.dermamnist.delta.nll}{-8\%}
\setnum{bm.dermamnist.delta.netben}{+0.000}
\setnum{bm.dermamnist.delta.util}{-0.040}
\setnum{bm.dermamnist.delta.sevrec}{-0.057}
\setnum{bm.bloodmnist.delta.auroc}{+0.000}
\setnum{bm.bloodmnist.delta.auprc}{+0.000}
\setnum{bm.bloodmnist.delta.ece}{-19\%}
\setnum{bm.bloodmnist.delta.brier}{-1\%}
\setnum{bm.bloodmnist.delta.nll}{-3\%}
\setnum{bm.bloodmnist.delta.netben}{+0.000}
\setnum{bm.bloodmnist.delta.util}{+0.010}
\setnum{bm.bloodmnist.delta.sevrec}{-0.015}
\setnum{bm.pneumoniamnist.delta.auroc}{-0.001}
\setnum{bm.pneumoniamnist.delta.auprc}{-0.002}
\setnum{bm.pneumoniamnist.delta.ece}{-2\%}
\setnum{bm.pneumoniamnist.delta.brier}{-1\%}
\setnum{bm.pneumoniamnist.delta.nll}{-6\%}
\setnum{bm.pneumoniamnist.delta.netben}{\na}
\setnum{bm.pneumoniamnist.delta.util}{+0.000}
\setnum{bm.pneumoniamnist.delta.sevrec}{\na}
\setnum{bm.retinamnist.delta.auroc}{+0.001}
\setnum{bm.retinamnist.delta.auprc}{+0.002}
\setnum{bm.retinamnist.delta.ece}{-3\%}
\setnum{bm.retinamnist.delta.brier}{-3\%}
\setnum{bm.retinamnist.delta.nll}{-5\%}
\setnum{bm.retinamnist.delta.netben}{-0.002}
\setnum{bm.retinamnist.delta.util}{-0.060}
\setnum{bm.retinamnist.delta.sevrec}{-0.038}
\setnum{bm.octmnist.delta.auroc}{-0.001}
\setnum{bm.octmnist.delta.auprc}{+0.004}
\setnum{bm.octmnist.delta.ece}{-11\%}
\setnum{bm.octmnist.delta.brier}{-5\%}
\setnum{bm.octmnist.delta.nll}{-21\%}
\setnum{bm.octmnist.delta.netben}{-0.001}
\setnum{bm.octmnist.delta.util}{-0.010}
\setnum{bm.octmnist.delta.sevrec}{-0.002}
\setnum{bm.breastmnist.delta.auroc}{-0.006}
\setnum{bm.breastmnist.delta.auprc}{-0.008}
\setnum{bm.breastmnist.delta.ece}{+5\%}
\setnum{bm.breastmnist.delta.brier}{+0\%}
\setnum{bm.breastmnist.delta.nll}{+3\%}
\setnum{bm.breastmnist.delta.netben}{\na}
\setnum{bm.breastmnist.delta.util}{-0.010}
\setnum{bm.breastmnist.delta.sevrec}{\na}
\setnum{bm.isic2020.delta.auroc}{-0.036}
\setnum{bm.isic2020.delta.auprc}{-0.008}
\setnum{bm.isic2020.delta.ece}{+6\%}
\setnum{bm.isic2020.delta.brier}{+5\%}
\setnum{bm.isic2020.delta.nll}{-4\%}
\setnum{bm.isic2020.delta.netben}{\na}
\setnum{bm.isic2020.delta.util}{-0.020}
\setnum{bm.isic2020.delta.sevrec}{\na}
\setnum{bm.ade.delta.auroc}{-0.001}
\setnum{bm.ade.delta.auprc}{-0.003}
\setnum{bm.ade.delta.ece}{-33\%}
\setnum{bm.ade.delta.brier}{-5\%}
\setnum{bm.ade.delta.nll}{-14\%}
\setnum{bm.ade.delta.netben}{\na}
\setnum{bm.ade.delta.util}{+0.000}
\setnum{bm.ade.delta.sevrec}{\na}
\setnum{bm.medabstracts.delta.auroc}{-0.007}
\setnum{bm.medabstracts.delta.auprc}{-0.014}
\setnum{bm.medabstracts.delta.ece}{-9\%}
\setnum{bm.medabstracts.delta.brier}{-1\%}
\setnum{bm.medabstracts.delta.nll}{-6\%}
\setnum{bm.medabstracts.delta.netben}{+0.000}
\setnum{bm.medabstracts.delta.util}{-0.080}
\setnum{bm.medabstracts.delta.sevrec}{-0.034}
\setnum{bzd.dermamnist.delta.auroc}{-0.009}
\setnum{bzd.dermamnist.delta.auprc}{-0.021}
\setnum{bzd.dermamnist.delta.ece}{-12\%}
\setnum{bzd.dermamnist.delta.brier}{+4\%}
\setnum{bzd.dermamnist.delta.nll}{-6\%}
\setnum{bzd.dermamnist.delta.netben}{-0.001}
\setnum{bzd.dermamnist.delta.util}{-0.040}
\setnum{bzd.dermamnist.delta.sevrec}{-0.057}
\setnum{bzd.bloodmnist.delta.auroc}{-0.002}
\setnum{bzd.bloodmnist.delta.auprc}{-0.010}
\setnum{bzd.bloodmnist.delta.ece}{+0\%}
\setnum{bzd.bloodmnist.delta.brier}{+6\%}
\setnum{bzd.bloodmnist.delta.nll}{+5\%}
\setnum{bzd.bloodmnist.delta.netben}{-0.001}
\setnum{bzd.bloodmnist.delta.util}{-0.020}
\setnum{bzd.bloodmnist.delta.sevrec}{-0.015}
\setnum{bzd.pneumoniamnist.delta.auroc}{-0.001}
\setnum{bzd.pneumoniamnist.delta.auprc}{-0.003}
\setnum{bzd.pneumoniamnist.delta.ece}{+4\%}
\setnum{bzd.pneumoniamnist.delta.brier}{+2\%}
\setnum{bzd.pneumoniamnist.delta.nll}{+4\%}
\setnum{bzd.pneumoniamnist.delta.netben}{\na}
\setnum{bzd.pneumoniamnist.delta.util}{+0.000}
\setnum{bzd.pneumoniamnist.delta.sevrec}{\na}
\setnum{bzd.retinamnist.delta.auroc}{-0.009}
\setnum{bzd.retinamnist.delta.auprc}{-0.003}
\setnum{bzd.retinamnist.delta.ece}{-1\%}
\setnum{bzd.retinamnist.delta.brier}{-0\%}
\setnum{bzd.retinamnist.delta.nll}{-5\%}
\setnum{bzd.retinamnist.delta.netben}{-0.002}
\setnum{bzd.retinamnist.delta.util}{-0.060}
\setnum{bzd.retinamnist.delta.sevrec}{-0.038}

\setnum{e3.ba-ce.ece}{0.059}
\setnum{e3.ba-ce.brier}{0.401}
\setnum{e3.ba-ce.sevrec}{0.936}
\setnum{e3.ba-ce.util}{-0.43}
\setnum{e3.ba-ce.gap}{+0.26}
\setnum{e3.ba-wce.ece}{0.051}
\setnum{e3.ba-wce.brier}{0.396}
\setnum{e3.ba-wce.sevrec}{0.945}
\setnum{e3.ba-wce.util}{-0.42}
\setnum{e3.ba-wce.gap}{+0.19}
\setnum{e3.ba-dl.ece}{0.042}
\setnum{e3.ba-dl.brier}{0.390}
\setnum{e3.ba-dl.sevrec}{0.931}
\setnum{e3.ba-dl.util}{-0.42}
\setnum{e3.ba-dl.gap}{+0.26}
\setnum{e3.da-ce.ece}{0.062}
\setnum{e3.da-ce.brier}{0.408}
\setnum{e3.da-ce.sevrec}{0.935}
\setnum{e3.da-ce.util}{-0.43}
\setnum{e3.da-ce.gap}{+0.26}
\setnum{e3.da-wce.ece}{0.052}
\setnum{e3.da-wce.brier}{0.398}
\setnum{e3.da-wce.sevrec}{0.947}
\setnum{e3.da-wce.util}{-0.42}
\setnum{e3.da-wce.gap}{+0.18}
\setnum{e3.da-dl.ece}{0.043}
\setnum{e3.da-dl.brier}{0.393}
\setnum{e3.da-dl.sevrec}{0.935}
\setnum{e3.da-dl.util}{-0.42}
\setnum{e3.da-dl.gap}{+0.26}

\setnum{e8.dusal.util.r1}{+0.00}
\setnum{e8.dusal.util.r2}{+0.06}
\setnum{e8.dusal.util.r5}{+0.38}
\setnum{e8.dusal.util.r10}{+0.97}
\setnum{e8.dusal.util.r25}{+2.88}
\setnum{e8.wce.util.r10}{+0.78}
\setnum{e8.wce.util.r25}{+2.32}

\setnum{leff.pathmnist.target}{0.045}
\setnum{leff.pathmnist.ref}{2794}
\setnum{leff.pathmnist.sav}{+33.4}
\setnum{leff.pathmnist.nseeds}{10}
\setnum{leff.dermamnist.target}{0.120}
\setnum{leff.dermamnist.ref}{1082}
\setnum{leff.dermamnist.sav}{+32.7}
\setnum{leff.dermamnist.nseeds}{10}
\setnum{leff.bloodmnist.target}{0.015}
\setnum{leff.bloodmnist.ref}{1581}
\setnum{leff.bloodmnist.sav}{+4.9}
\setnum{leff.bloodmnist.nseeds}{10}
\setnum{leff.pneumoniamnist.target}{0.108}
\setnum{leff.pneumoniamnist.ref}{160}
\setnum{leff.pneumoniamnist.sav}{+5.5}
\setnum{leff.pneumoniamnist.nseeds}{10}
\setnum{leff.retinamnist.target}{0.327}
\setnum{leff.retinamnist.ref}{78}
\setnum{leff.retinamnist.sav}{+29.2}
\setnum{leff.retinamnist.nseeds}{5}
\setnum{leff.octmnist.target}{0.187}
\setnum{leff.octmnist.ref}{2330}
\setnum{leff.octmnist.sav}{+49.4}
\setnum{leff.octmnist.nseeds}{5}
\setnum{leff.breastmnist.target}{0.103}
\setnum{leff.breastmnist.ref}{117}
\setnum{leff.breastmnist.sav}{+13.0}
\setnum{leff.breastmnist.nseeds}{10}
\setnum{leff.isic2020.target}{0.017}
\setnum{leff.isic2020.ref}{899}
\setnum{leff.isic2020.sav}{-2.0}
\setnum{leff.isic2020.nseeds}{5}
\setnum{leff.ade.target}{0.066}
\setnum{leff.ade.ref}{963}
\setnum{leff.ade.sav}{+54.4}
\setnum{leff.ade.nseeds}{10}
\setnum{leff.medabstracts.target}{0.239}
\setnum{leff.medabstracts.ref}{100}
\setnum{leff.medabstracts.sav}{+0.0}
\setnum{leff.medabstracts.nseeds}{10}
\setnum{leff.pubmedqa.target}{0.315}
\setnum{leff.pubmedqa.ref}{73}
\setnum{leff.pubmedqa.sav}{+7.0}
\setnum{leff.pubmedqa.nseeds}{10}
\setnum{leff.all.sav}{+20.7}
\setnum{leff.all.med}{+13.0}
\setnum{leff.all.nfav}{9}
\setnum{leff.all.ndom}{11}
\setnum{leff.all.p}{0.0039}
\setnum{leff.all.ncens}{1}
\setnum{leff.grid.dace.sav}{-23.9}
\setnum{leff.grid.dace.p}{0.3125}
\setnum{leff.grid.dace.nfav}{2}
\setnum{leff.grid.dace.ndom}{10}
\setnum{leff.grid.badl.sav}{+20.9}
\setnum{leff.grid.badl.p}{0.0273}
\setnum{leff.grid.badl.nfav}{7}
\setnum{leff.grid.badl.ndom}{10}
\setnum{leff.grid.dusal.sav}{+20.7}
\setnum{leff.grid.dusal.p}{0.0039}
\setnum{leff.grid.dusal.nfav}{9}
\setnum{leff.grid.dusal.ndom}{11}
\setnum{leff.acqce.sav}{-23.9}
\setnum{leff.acqce.p}{0.3125}
\setnum{leff.acqce.nfav}{2}
\setnum{leff.acqce.ndom}{10}
\setnum{leff.acqtsc.sav}{-5.9}
\setnum{leff.acqtsc.p}{0.3125}
\setnum{leff.acqtsc.nfav}{2}
\setnum{leff.acqtsc.ndom}{10}
\setnum{leff.bempsrand.sav}{-19.9}
\setnum{leff.bempsrand.p}{0.2324}
\setnum{leff.bempsrand.nfav}{3}
\setnum{leff.bempsrand.ndom}{11}
\setnum{leff.dusalrand.sav}{+20.5}
\setnum{leff.dusalrand.p}{0.0195}
\setnum{leff.dusalrand.nfav}{9}
\setnum{leff.dusalrand.ndom}{11}

\setnum{cr.bemps.util.r1}{-0.0032}
\setnum{cr.bemps.util.r1.p}{0.4316}
\setnum{cr.bemps.util.r1.npos}{5}
\setnum{cr.bemps.util.r1.ndom}{10}
\setnum{cr.bemps.util.r2}{-0.0036}
\setnum{cr.bemps.util.r2.p}{0.7695}
\setnum{cr.bemps.util.r2.npos}{6}
\setnum{cr.bemps.util.r2.ndom}{10}
\setnum{cr.bemps.util.r5}{+0.0019}
\setnum{cr.bemps.util.r5.p}{0.8457}
\setnum{cr.bemps.util.r5.npos}{5}
\setnum{cr.bemps.util.r5.ndom}{10}
\setnum{cr.bemps.util.r10}{+0.0140}
\setnum{cr.bemps.util.r10.p}{0.3223}
\setnum{cr.bemps.util.r10.npos}{7}
\setnum{cr.bemps.util.r10.ndom}{10}
\setnum{cr.bemps.util.r25}{+0.0468}
\setnum{cr.bemps.util.r25.p}{0.0488}
\setnum{cr.bemps.util.r25.npos}{8}
\setnum{cr.bemps.util.r25.ndom}{10}
\setnum{cr.bemps.rec.r1}{-0.0082}
\setnum{cr.bemps.rec.r1.p}{0.0391}
\setnum{cr.bemps.rec.r1.npos}{2}
\setnum{cr.bemps.rec.r1.ndom}{10}
\setnum{cr.bemps.rec.r2}{+0.0001}
\setnum{cr.bemps.rec.r2.p}{1.0000}
\setnum{cr.bemps.rec.r2.npos}{5}
\setnum{cr.bemps.rec.r2.ndom}{10}
\setnum{cr.bemps.rec.r5}{+0.0087}
\setnum{cr.bemps.rec.r5.p}{0.0273}
\setnum{cr.bemps.rec.r5.npos}{8}
\setnum{cr.bemps.rec.r5.ndom}{10}
\setnum{cr.bemps.rec.r10}{+0.0163}
\setnum{cr.bemps.rec.r10.p}{0.0195}
\setnum{cr.bemps.rec.r10.npos}{8}
\setnum{cr.bemps.rec.r10.ndom}{10}
\setnum{cr.bemps.rec.r25}{+0.0223}
\setnum{cr.bemps.rec.r25.p}{0.0273}
\setnum{cr.bemps.rec.r25.npos}{9}
\setnum{cr.bemps.rec.r25.ndom}{10}
\setnum{cr.random.util.r1}{+0.0092}
\setnum{cr.random.util.r1.p}{0.0488}
\setnum{cr.random.util.r1.npos}{8}
\setnum{cr.random.util.r1.ndom}{10}
\setnum{cr.random.util.r2}{+0.0126}
\setnum{cr.random.util.r2.p}{0.0840}
\setnum{cr.random.util.r2.npos}{8}
\setnum{cr.random.util.r2.ndom}{10}
\setnum{cr.random.util.r5}{+0.0237}
\setnum{cr.random.util.r5.p}{0.0273}
\setnum{cr.random.util.r5.npos}{8}
\setnum{cr.random.util.r5.ndom}{10}
\setnum{cr.random.util.r10}{+0.0428}
\setnum{cr.random.util.r10.p}{0.0371}
\setnum{cr.random.util.r10.npos}{8}
\setnum{cr.random.util.r10.ndom}{10}
\setnum{cr.random.util.r25}{+0.0767}
\setnum{cr.random.util.r25.p}{0.0488}
\setnum{cr.random.util.r25.npos}{9}
\setnum{cr.random.util.r25.ndom}{10}
\setnum{cr.random.rec.r1}{+0.0117}
\setnum{cr.random.rec.r1.p}{0.3223}
\setnum{cr.random.rec.r1.npos}{7}
\setnum{cr.random.rec.r1.ndom}{10}
\setnum{cr.random.rec.r2}{+0.0072}
\setnum{cr.random.rec.r2.p}{0.5566}
\setnum{cr.random.rec.r2.npos}{6}
\setnum{cr.random.rec.r2.ndom}{10}
\setnum{cr.random.rec.r5}{+0.0040}
\setnum{cr.random.rec.r5.p}{0.3223}
\setnum{cr.random.rec.r5.npos}{7}
\setnum{cr.random.rec.r5.ndom}{10}
\setnum{cr.random.rec.r10}{+0.0080}
\setnum{cr.random.rec.r10.p}{0.3223}
\setnum{cr.random.rec.r10.npos}{7}
\setnum{cr.random.rec.r10.ndom}{10}
\setnum{cr.random.rec.r25}{+0.0096}
\setnum{cr.random.rec.r25.p}{0.2754}
\setnum{cr.random.rec.r25.npos}{7}
\setnum{cr.random.rec.r25.ndom}{10}
\setnum{cr.wce.util.r1}{+0.0023}
\setnum{cr.wce.util.r1.p}{0.2754}
\setnum{cr.wce.util.r1.npos}{7}
\setnum{cr.wce.util.r1.ndom}{10}
\setnum{cr.wce.util.r2}{-0.0017}
\setnum{cr.wce.util.r2.p}{0.4316}
\setnum{cr.wce.util.r2.npos}{7}
\setnum{cr.wce.util.r2.ndom}{10}
\setnum{cr.wce.util.r5}{-0.0088}
\setnum{cr.wce.util.r5.p}{0.6953}
\setnum{cr.wce.util.r5.npos}{6}
\setnum{cr.wce.util.r5.ndom}{10}
\setnum{cr.wce.util.r10}{-0.0231}
\setnum{cr.wce.util.r10.p}{0.5566}
\setnum{cr.wce.util.r10.npos}{6}
\setnum{cr.wce.util.r10.ndom}{10}
\setnum{cr.wce.util.r25}{-0.0421}
\setnum{cr.wce.util.r25.p}{0.8457}
\setnum{cr.wce.util.r25.npos}{6}
\setnum{cr.wce.util.r25.ndom}{10}
\setnum{cr.wce.rec.r1}{-0.0409}
\setnum{cr.wce.rec.r1.p}{0.0059}
\setnum{cr.wce.rec.r1.npos}{1}
\setnum{cr.wce.rec.r1.ndom}{10}
\setnum{cr.wce.rec.r2}{-0.0326}
\setnum{cr.wce.rec.r2.p}{0.0059}
\setnum{cr.wce.rec.r2.npos}{1}
\setnum{cr.wce.rec.r2.ndom}{10}
\setnum{cr.wce.rec.r5}{-0.0220}
\setnum{cr.wce.rec.r5.p}{0.0098}
\setnum{cr.wce.rec.r5.npos}{1}
\setnum{cr.wce.rec.r5.ndom}{10}
\setnum{cr.wce.rec.r10}{-0.0122}
\setnum{cr.wce.rec.r10.p}{0.0742}
\setnum{cr.wce.rec.r10.npos}{2}
\setnum{cr.wce.rec.r10.ndom}{10}
\setnum{cr.wce.rec.r25}{-0.0019}
\setnum{cr.wce.rec.r25.p}{1.0000}
\setnum{cr.wce.rec.r25.npos}{6}
\setnum{cr.wce.rec.r25.ndom}{10}
\setnum{cr.dafocal.util.r1}{-0.0002}
\setnum{cr.dafocal.util.r1.p}{0.5566}
\setnum{cr.dafocal.util.r1.npos}{6}
\setnum{cr.dafocal.util.r1.ndom}{10}
\setnum{cr.dafocal.util.r2}{-0.0006}
\setnum{cr.dafocal.util.r2.p}{0.8457}
\setnum{cr.dafocal.util.r2.npos}{6}
\setnum{cr.dafocal.util.r2.ndom}{10}
\setnum{cr.dafocal.util.r5}{-0.0136}
\setnum{cr.dafocal.util.r5.p}{0.1602}
\setnum{cr.dafocal.util.r5.npos}{4}
\setnum{cr.dafocal.util.r5.ndom}{10}
\setnum{cr.dafocal.util.r10}{-0.0407}
\setnum{cr.dafocal.util.r10.p}{0.0645}
\setnum{cr.dafocal.util.r10.npos}{3}
\setnum{cr.dafocal.util.r10.ndom}{10}
\setnum{cr.dafocal.util.r25}{-0.1260}
\setnum{cr.dafocal.util.r25.p}{0.0840}
\setnum{cr.dafocal.util.r25.npos}{4}
\setnum{cr.dafocal.util.r25.ndom}{10}
\setnum{cr.dafocal.rec.r1}{+0.0028}
\setnum{cr.dafocal.rec.r1.p}{0.4922}
\setnum{cr.dafocal.rec.r1.npos}{7}
\setnum{cr.dafocal.rec.r1.ndom}{10}
\setnum{cr.dafocal.rec.r2}{-0.0120}
\setnum{cr.dafocal.rec.r2.p}{0.0234}
\setnum{cr.dafocal.rec.r2.npos}{1}
\setnum{cr.dafocal.rec.r2.ndom}{10}
\setnum{cr.dafocal.rec.r5}{-0.0232}
\setnum{cr.dafocal.rec.r5.p}{0.0098}
\setnum{cr.dafocal.rec.r5.npos}{1}
\setnum{cr.dafocal.rec.r5.ndom}{10}
\setnum{cr.dafocal.rec.r10}{-0.0303}
\setnum{cr.dafocal.rec.r10.p}{0.0059}
\setnum{cr.dafocal.rec.r10.npos}{1}
\setnum{cr.dafocal.rec.r10.ndom}{10}
\setnum{cr.dafocal.rec.r25}{-0.0428}
\setnum{cr.dafocal.rec.r25.p}{0.0059}
\setnum{cr.dafocal.rec.r25.npos}{1}
\setnum{cr.dafocal.rec.r25.ndom}{10}
\setnum{cr.dals.util.r1}{+0.0001}
\setnum{cr.dals.util.r1.p}{0.8438}
\setnum{cr.dals.util.r1.npos}{5}
\setnum{cr.dals.util.r1.ndom}{8}
\setnum{cr.dals.util.r2}{-0.0049}
\setnum{cr.dals.util.r2.p}{1.0000}
\setnum{cr.dals.util.r2.npos}{4}
\setnum{cr.dals.util.r2.ndom}{8}
\setnum{cr.dals.util.r5}{-0.0283}
\setnum{cr.dals.util.r5.p}{0.4609}
\setnum{cr.dals.util.r5.npos}{4}
\setnum{cr.dals.util.r5.ndom}{8}
\setnum{cr.dals.util.r10}{-0.0581}
\setnum{cr.dals.util.r10.p}{0.3125}
\setnum{cr.dals.util.r10.npos}{4}
\setnum{cr.dals.util.r10.ndom}{8}
\setnum{cr.dals.util.r25}{-0.0945}
\setnum{cr.dals.util.r25.p}{0.8438}
\setnum{cr.dals.util.r25.npos}{5}
\setnum{cr.dals.util.r25.ndom}{8}
\setnum{cr.dals.rec.r1}{+0.0155}
\setnum{cr.dals.rec.r1.p}{0.1094}
\setnum{cr.dals.rec.r1.npos}{6}
\setnum{cr.dals.rec.r1.ndom}{8}
\setnum{cr.dals.rec.r2}{-0.0043}
\setnum{cr.dals.rec.r2.p}{0.8438}
\setnum{cr.dals.rec.r2.npos}{4}
\setnum{cr.dals.rec.r2.ndom}{8}
\setnum{cr.dals.rec.r5}{-0.0192}
\setnum{cr.dals.rec.r5.p}{0.4609}
\setnum{cr.dals.rec.r5.npos}{3}
\setnum{cr.dals.rec.r5.ndom}{8}
\setnum{cr.dals.rec.r10}{-0.0245}
\setnum{cr.dals.rec.r10.p}{0.1953}
\setnum{cr.dals.rec.r10.npos}{2}
\setnum{cr.dals.rec.r10.ndom}{8}
\setnum{cr.dals.rec.r25}{-0.1483}
\setnum{cr.dals.rec.r25.p}{0.0078}
\setnum{cr.dals.rec.r25.npos}{0}
\setnum{cr.dals.rec.r25.ndom}{8}
\setnum{cr.dace.util.r1}{-0.0036}
\setnum{cr.dace.util.r1.p}{0.7422}
\setnum{cr.dace.util.r1.npos}{5}
\setnum{cr.dace.util.r1.ndom}{8}
\setnum{cr.dace.util.r2}{-0.0044}
\setnum{cr.dace.util.r2.p}{0.5469}
\setnum{cr.dace.util.r2.npos}{4}
\setnum{cr.dace.util.r2.ndom}{8}
\setnum{cr.dace.util.r5}{-0.0031}
\setnum{cr.dace.util.r5.p}{0.6406}
\setnum{cr.dace.util.r5.npos}{3}
\setnum{cr.dace.util.r5.ndom}{8}
\setnum{cr.dace.util.r10}{+0.0042}
\setnum{cr.dace.util.r10.p}{0.8438}
\setnum{cr.dace.util.r10.npos}{5}
\setnum{cr.dace.util.r10.ndom}{8}
\setnum{cr.dace.util.r25}{+0.0215}
\setnum{cr.dace.util.r25.p}{0.3828}
\setnum{cr.dace.util.r25.npos}{6}
\setnum{cr.dace.util.r25.ndom}{8}
\setnum{cr.dace.rec.r1}{-0.0095}
\setnum{cr.dace.rec.r1.p}{0.0312}
\setnum{cr.dace.rec.r1.npos}{1}
\setnum{cr.dace.rec.r1.ndom}{8}
\setnum{cr.dace.rec.r2}{-0.0023}
\setnum{cr.dace.rec.r2.p}{0.3828}
\setnum{cr.dace.rec.r2.npos}{4}
\setnum{cr.dace.rec.r2.ndom}{8}
\setnum{cr.dace.rec.r5}{+0.0044}
\setnum{cr.dace.rec.r5.p}{0.1953}
\setnum{cr.dace.rec.r5.npos}{5}
\setnum{cr.dace.rec.r5.ndom}{8}
\setnum{cr.dace.rec.r10}{+0.0126}
\setnum{cr.dace.rec.r10.p}{0.1094}
\setnum{cr.dace.rec.r10.npos}{6}
\setnum{cr.dace.rec.r10.ndom}{8}
\setnum{cr.dace.rec.r25}{+0.0207}
\setnum{cr.dace.rec.r25.p}{0.1094}
\setnum{cr.dace.rec.r25.npos}{7}
\setnum{cr.dace.rec.r25.ndom}{8}
\setnum{cr.abs.pathmnist.dusal.rec}{0.963}
\setnum{cr.abs.pathmnist.dusal.fnr}{0.037}
\setnum{cr.abs.pathmnist.bemps.rec}{0.957}
\setnum{cr.abs.pathmnist.bemps.fnr}{0.043}
\setnum{cr.abs.pathmnist.wce.rec}{0.962}
\setnum{cr.abs.pathmnist.wce.fnr}{0.038}
\setnum{cr.abs.dermamnist.dusal.rec}{0.847}
\setnum{cr.abs.dermamnist.dusal.fnr}{0.153}
\setnum{cr.abs.dermamnist.bemps.rec}{0.811}
\setnum{cr.abs.dermamnist.bemps.fnr}{0.189}
\setnum{cr.abs.dermamnist.wce.rec}{0.851}
\setnum{cr.abs.dermamnist.wce.fnr}{0.149}
\setnum{cr.abs.bloodmnist.dusal.rec}{0.979}
\setnum{cr.abs.bloodmnist.dusal.fnr}{0.021}
\setnum{cr.abs.bloodmnist.bemps.rec}{0.973}
\setnum{cr.abs.bloodmnist.bemps.fnr}{0.027}
\setnum{cr.abs.bloodmnist.wce.rec}{0.979}
\setnum{cr.abs.bloodmnist.wce.fnr}{0.021}
\setnum{cr.abs.octmnist.dusal.rec}{0.991}
\setnum{cr.abs.octmnist.dusal.fnr}{0.009}
\setnum{cr.abs.octmnist.bemps.rec}{0.983}
\setnum{cr.abs.octmnist.bemps.fnr}{0.017}
\setnum{cr.abs.octmnist.wce.rec}{0.984}
\setnum{cr.abs.octmnist.wce.fnr}{0.016}
\setnum{cr.abs.retinamnist.dusal.rec}{0.903}
\setnum{cr.abs.retinamnist.dusal.fnr}{0.097}
\setnum{cr.abs.retinamnist.bemps.rec}{0.889}
\setnum{cr.abs.retinamnist.bemps.fnr}{0.111}
\setnum{cr.abs.retinamnist.wce.rec}{0.932}
\setnum{cr.abs.retinamnist.wce.fnr}{0.068}
\setnum{cr.abs.pneumoniamnist.dusal.rec}{0.999}
\setnum{cr.abs.pneumoniamnist.dusal.fnr}{0.001}
\setnum{cr.abs.pneumoniamnist.bemps.rec}{0.998}
\setnum{cr.abs.pneumoniamnist.bemps.fnr}{0.002}
\setnum{cr.abs.pneumoniamnist.wce.rec}{0.998}
\setnum{cr.abs.pneumoniamnist.wce.fnr}{0.002}
\setnum{cr.abs.breastmnist.dusal.rec}{0.821}
\setnum{cr.abs.breastmnist.dusal.fnr}{0.179}
\setnum{cr.abs.breastmnist.bemps.rec}{0.836}
\setnum{cr.abs.breastmnist.bemps.fnr}{0.164}
\setnum{cr.abs.breastmnist.wce.rec}{0.860}
\setnum{cr.abs.breastmnist.wce.fnr}{0.140}
\setnum{cr.abs.isic2020.dusal.rec}{0.267}
\setnum{cr.abs.isic2020.dusal.fnr}{0.733}
\setnum{cr.abs.isic2020.bemps.rec}{0.147}
\setnum{cr.abs.isic2020.bemps.fnr}{0.853}
\setnum{cr.abs.isic2020.wce.rec}{0.228}
\setnum{cr.abs.isic2020.wce.fnr}{0.772}
\setnum{cr.abs.ade.dusal.rec}{0.956}
\setnum{cr.abs.ade.dusal.fnr}{0.044}
\setnum{cr.abs.ade.bemps.rec}{0.918}
\setnum{cr.abs.ade.bemps.fnr}{0.082}
\setnum{cr.abs.ade.wce.rec}{0.937}
\setnum{cr.abs.ade.wce.fnr}{0.063}
\setnum{cr.abs.medabstracts.dusal.rec}{0.929}
\setnum{cr.abs.medabstracts.dusal.fnr}{0.071}
\setnum{cr.abs.medabstracts.bemps.rec}{0.921}
\setnum{cr.abs.medabstracts.bemps.fnr}{0.079}
\setnum{cr.abs.medabstracts.wce.rec}{0.945}
\setnum{cr.abs.medabstracts.wce.fnr}{0.055}
\setnum{cr.abs.pathmnist.nsevere}{1233}
\setnum{cr.abs.pathmnist.nseeds}{10}
\setnum{cr.abs.dermamnist.nsevere}{392}
\setnum{cr.abs.dermamnist.nseeds}{10}
\setnum{cr.abs.bloodmnist.nsevere}{579}
\setnum{cr.abs.bloodmnist.nseeds}{10}
\setnum{cr.abs.octmnist.nsevere}{500}
\setnum{cr.abs.octmnist.nseeds}{5}
\setnum{cr.abs.retinamnist.nsevere}{180}
\setnum{cr.abs.retinamnist.nseeds}{5}
\setnum{cr.abs.pneumoniamnist.nsevere}{390}
\setnum{cr.abs.pneumoniamnist.nseeds}{10}
\setnum{cr.abs.breastmnist.nsevere}{42}
\setnum{cr.abs.breastmnist.nseeds}{10}
\setnum{cr.abs.isic2020.nsevere}{87}
\setnum{cr.abs.isic2020.nseeds}{5}
\setnum{cr.abs.ade.nsevere}{262}
\setnum{cr.abs.ade.nseeds}{10}
\setnum{cr.abs.medabstracts.nsevere}{197}
\setnum{cr.abs.medabstracts.nseeds}{10}
\setnum{cr.rob.rec.mean}{+0.0223}
\setnum{cr.rob.rec.median}{+0.0081}
\setnum{cr.rob.rec.weightedmean}{+0.0138}
\setnum{cr.rob.rec.cilo}{+0.0041}
\setnum{cr.rob.rec.cihi}{+0.0462}
\setnum{cr.rob.rec.withouttop}{+0.0114}
\setnum{cr.rob.rec.withouttopp}{0.0547}
\setnum{cr.rob.rec.loosig}{6}
\setnum{cr.rob.rec.loon}{10}
\setnum{cr.rob.rec.topdom}{isic2020}
\setnum{cr.rob.rec.topshare}{47.6}
\setnum{cr.rob.util.mean}{+0.0468}
\setnum{cr.rob.util.median}{+0.0191}
\setnum{cr.rob.util.weightedmean}{+0.0437}
\setnum{cr.rob.util.cilo}{-0.0105}
\setnum{cr.rob.util.cihi}{+0.1030}
\setnum{cr.rob.util.withouttop}{+0.0288}
\setnum{cr.rob.util.withouttopp}{0.0977}
\setnum{cr.rob.util.loosig}{1}
\setnum{cr.rob.util.loon}{10}
\setnum{cr.rob.util.topdom}{ade}
\setnum{cr.rob.util.topshare}{29.7}
\setnum{cr.mc.rec}{+0.0118}
\setnum{cr.mc.rec.p}{0.1055}
\setnum{cr.mc.rec.npos}{7}
\setnum{cr.mc.rec.ndom}{10}
\setnum{cr.mc.util}{-0.0046}
\setnum{cr.mc.util.p}{0.8457}
\setnum{cr.mc.util.npos}{6}
\setnum{cr.mc.util.ndom}{10}
\setnum{cr.ref.pathmnist.treatall}{-0.8283}
\setnum{cr.ref.pathmnist.prev}{17.2}
\setnum{cr.ref.dermamnist.treatall}{-0.8045}
\setnum{cr.ref.dermamnist.prev}{19.6}
\setnum{cr.ref.bloodmnist.treatall}{-0.8308}
\setnum{cr.ref.bloodmnist.prev}{16.9}
\setnum{cr.ref.octmnist.treatall}{-0.5000}
\setnum{cr.ref.octmnist.prev}{50.0}
\setnum{cr.ref.retinamnist.treatall}{-0.5500}
\setnum{cr.ref.retinamnist.prev}{45.0}
\setnum{cr.ref.pneumoniamnist.treatall}{-0.3750}
\setnum{cr.ref.pneumoniamnist.prev}{62.5}
\setnum{cr.ref.breastmnist.treatall}{-0.7308}
\setnum{cr.ref.breastmnist.prev}{26.9}
\setnum{cr.ref.isic2020.treatall}{-0.9825}
\setnum{cr.ref.isic2020.prev}{1.8}
\setnum{cr.ref.ade.treatall}{-0.7086}
\setnum{cr.ref.ade.prev}{29.1}
\setnum{cr.ref.medabstracts.treatall}{-0.7806}
\setnum{cr.ref.medabstracts.prev}{21.9}

\setnum{master.pathmnist.bv.auroc}{\tbd}
\setnum{master.pathmnist.bv.auprc}{\tbd}
\setnum{master.pathmnist.bv.ece}{\tbd}
\setnum{master.pathmnist.bv.brier}{\tbd}
\setnum{master.pathmnist.bv.nll}{\tbd}
\setnum{master.pathmnist.bv.netben}{\tbd}
\setnum{master.pathmnist.bv.util}{\tbd}
\setnum{master.pathmnist.bv.sevrec}{\tbd}
\setnum{master.pathmnist.bvsoft.auroc}{\tbd}
\setnum{master.pathmnist.bvsoft.auprc}{\tbd}
\setnum{master.pathmnist.bvsoft.ece}{\tbd}
\setnum{master.pathmnist.bvsoft.brier}{\tbd}
\setnum{master.pathmnist.bvsoft.nll}{\tbd}
\setnum{master.pathmnist.bvsoft.netben}{\tbd}
\setnum{master.pathmnist.bvsoft.util}{\tbd}
\setnum{master.pathmnist.bvsoft.sevrec}{\tbd}
\setnum{master.pathmnist.bv+tailored_score.auroc}{\tbd}
\setnum{master.pathmnist.bv+tailored_score.auprc}{\tbd}
\setnum{master.pathmnist.bv+tailored_score.ece}{\tbd}
\setnum{master.pathmnist.bv+tailored_score.brier}{\tbd}
\setnum{master.pathmnist.bv+tailored_score.nll}{\tbd}
\setnum{master.pathmnist.bv+tailored_score.netben}{\tbd}
\setnum{master.pathmnist.bv+tailored_score.util}{\tbd}
\setnum{master.pathmnist.bv+tailored_score.sevrec}{\tbd}
\setnum{master.pathmnist.bvsoft+tailored_score.auroc}{\tbd}
\setnum{master.pathmnist.bvsoft+tailored_score.auprc}{\tbd}
\setnum{master.pathmnist.bvsoft+tailored_score.ece}{\tbd}
\setnum{master.pathmnist.bvsoft+tailored_score.brier}{\tbd}
\setnum{master.pathmnist.bvsoft+tailored_score.nll}{\tbd}
\setnum{master.pathmnist.bvsoft+tailored_score.netben}{\tbd}
\setnum{master.pathmnist.bvsoft+tailored_score.util}{\tbd}
\setnum{master.pathmnist.bvsoft+tailored_score.sevrec}{\tbd}
\setnum{master.pathmnist.bv_lam4+tailored_score.auroc}{\tbd}
\setnum{master.pathmnist.bv_lam4+tailored_score.auprc}{\tbd}
\setnum{master.pathmnist.bv_lam4+tailored_score.ece}{\tbd}
\setnum{master.pathmnist.bv_lam4+tailored_score.brier}{\tbd}
\setnum{master.pathmnist.bv_lam4+tailored_score.nll}{\tbd}
\setnum{master.pathmnist.bv_lam4+tailored_score.netben}{\tbd}
\setnum{master.pathmnist.bv_lam4+tailored_score.util}{\tbd}
\setnum{master.pathmnist.bv_lam4+tailored_score.sevrec}{\tbd}
\setnum{master.pathmnist.bv_lamauto+tailored_score.auroc}{\tbd}
\setnum{master.pathmnist.bv_lamauto+tailored_score.auprc}{\tbd}
\setnum{master.pathmnist.bv_lamauto+tailored_score.ece}{\tbd}
\setnum{master.pathmnist.bv_lamauto+tailored_score.brier}{\tbd}
\setnum{master.pathmnist.bv_lamauto+tailored_score.nll}{\tbd}
\setnum{master.pathmnist.bv_lamauto+tailored_score.netben}{\tbd}
\setnum{master.pathmnist.bv_lamauto+tailored_score.util}{\tbd}
\setnum{master.pathmnist.bv_lamauto+tailored_score.sevrec}{\tbd}
\setnum{master.dermamnist.bv.auroc}{\tbd}
\setnum{master.dermamnist.bv.auprc}{\tbd}
\setnum{master.dermamnist.bv.ece}{\tbd}
\setnum{master.dermamnist.bv.brier}{\tbd}
\setnum{master.dermamnist.bv.nll}{\tbd}
\setnum{master.dermamnist.bv.netben}{\tbd}
\setnum{master.dermamnist.bv.util}{\tbd}
\setnum{master.dermamnist.bv.sevrec}{\tbd}
\setnum{master.dermamnist.bvsoft.auroc}{\tbd}
\setnum{master.dermamnist.bvsoft.auprc}{\tbd}
\setnum{master.dermamnist.bvsoft.ece}{\tbd}
\setnum{master.dermamnist.bvsoft.brier}{\tbd}
\setnum{master.dermamnist.bvsoft.nll}{\tbd}
\setnum{master.dermamnist.bvsoft.netben}{\tbd}
\setnum{master.dermamnist.bvsoft.util}{\tbd}
\setnum{master.dermamnist.bvsoft.sevrec}{\tbd}
\setnum{master.dermamnist.bv+tailored_score.auroc}{\tbd}
\setnum{master.dermamnist.bv+tailored_score.auprc}{\tbd}
\setnum{master.dermamnist.bv+tailored_score.ece}{\tbd}
\setnum{master.dermamnist.bv+tailored_score.brier}{\tbd}
\setnum{master.dermamnist.bv+tailored_score.nll}{\tbd}
\setnum{master.dermamnist.bv+tailored_score.netben}{\tbd}
\setnum{master.dermamnist.bv+tailored_score.util}{\tbd}
\setnum{master.dermamnist.bv+tailored_score.sevrec}{\tbd}
\setnum{master.dermamnist.bvsoft+tailored_score.auroc}{\tbd}
\setnum{master.dermamnist.bvsoft+tailored_score.auprc}{\tbd}
\setnum{master.dermamnist.bvsoft+tailored_score.ece}{\tbd}
\setnum{master.dermamnist.bvsoft+tailored_score.brier}{\tbd}
\setnum{master.dermamnist.bvsoft+tailored_score.nll}{\tbd}
\setnum{master.dermamnist.bvsoft+tailored_score.netben}{\tbd}
\setnum{master.dermamnist.bvsoft+tailored_score.util}{\tbd}
\setnum{master.dermamnist.bvsoft+tailored_score.sevrec}{\tbd}
\setnum{master.dermamnist.bv_lam4+tailored_score.auroc}{\tbd}
\setnum{master.dermamnist.bv_lam4+tailored_score.auprc}{\tbd}
\setnum{master.dermamnist.bv_lam4+tailored_score.ece}{\tbd}
\setnum{master.dermamnist.bv_lam4+tailored_score.brier}{\tbd}
\setnum{master.dermamnist.bv_lam4+tailored_score.nll}{\tbd}
\setnum{master.dermamnist.bv_lam4+tailored_score.netben}{\tbd}
\setnum{master.dermamnist.bv_lam4+tailored_score.util}{\tbd}
\setnum{master.dermamnist.bv_lam4+tailored_score.sevrec}{\tbd}
\setnum{master.dermamnist.bv_lamauto+tailored_score.auroc}{\tbd}
\setnum{master.dermamnist.bv_lamauto+tailored_score.auprc}{\tbd}
\setnum{master.dermamnist.bv_lamauto+tailored_score.ece}{\tbd}
\setnum{master.dermamnist.bv_lamauto+tailored_score.brier}{\tbd}
\setnum{master.dermamnist.bv_lamauto+tailored_score.nll}{\tbd}
\setnum{master.dermamnist.bv_lamauto+tailored_score.netben}{\tbd}
\setnum{master.dermamnist.bv_lamauto+tailored_score.util}{\tbd}
\setnum{master.dermamnist.bv_lamauto+tailored_score.sevrec}{\tbd}
\setnum{master.bloodmnist.bv.auroc}{\tbd}
\setnum{master.bloodmnist.bv.auprc}{\tbd}
\setnum{master.bloodmnist.bv.ece}{\tbd}
\setnum{master.bloodmnist.bv.brier}{\tbd}
\setnum{master.bloodmnist.bv.nll}{\tbd}
\setnum{master.bloodmnist.bv.netben}{\tbd}
\setnum{master.bloodmnist.bv.util}{\tbd}
\setnum{master.bloodmnist.bv.sevrec}{\tbd}
\setnum{master.bloodmnist.bvsoft.auroc}{\tbd}
\setnum{master.bloodmnist.bvsoft.auprc}{\tbd}
\setnum{master.bloodmnist.bvsoft.ece}{\tbd}
\setnum{master.bloodmnist.bvsoft.brier}{\tbd}
\setnum{master.bloodmnist.bvsoft.nll}{\tbd}
\setnum{master.bloodmnist.bvsoft.netben}{\tbd}
\setnum{master.bloodmnist.bvsoft.util}{\tbd}
\setnum{master.bloodmnist.bvsoft.sevrec}{\tbd}
\setnum{master.bloodmnist.bv+tailored_score.auroc}{\tbd}
\setnum{master.bloodmnist.bv+tailored_score.auprc}{\tbd}
\setnum{master.bloodmnist.bv+tailored_score.ece}{\tbd}
\setnum{master.bloodmnist.bv+tailored_score.brier}{\tbd}
\setnum{master.bloodmnist.bv+tailored_score.nll}{\tbd}
\setnum{master.bloodmnist.bv+tailored_score.netben}{\tbd}
\setnum{master.bloodmnist.bv+tailored_score.util}{\tbd}
\setnum{master.bloodmnist.bv+tailored_score.sevrec}{\tbd}
\setnum{master.bloodmnist.bvsoft+tailored_score.auroc}{\tbd}
\setnum{master.bloodmnist.bvsoft+tailored_score.auprc}{\tbd}
\setnum{master.bloodmnist.bvsoft+tailored_score.ece}{\tbd}
\setnum{master.bloodmnist.bvsoft+tailored_score.brier}{\tbd}
\setnum{master.bloodmnist.bvsoft+tailored_score.nll}{\tbd}
\setnum{master.bloodmnist.bvsoft+tailored_score.netben}{\tbd}
\setnum{master.bloodmnist.bvsoft+tailored_score.util}{\tbd}
\setnum{master.bloodmnist.bvsoft+tailored_score.sevrec}{\tbd}
\setnum{master.bloodmnist.bv_lam4+tailored_score.auroc}{\tbd}
\setnum{master.bloodmnist.bv_lam4+tailored_score.auprc}{\tbd}
\setnum{master.bloodmnist.bv_lam4+tailored_score.ece}{\tbd}
\setnum{master.bloodmnist.bv_lam4+tailored_score.brier}{\tbd}
\setnum{master.bloodmnist.bv_lam4+tailored_score.nll}{\tbd}
\setnum{master.bloodmnist.bv_lam4+tailored_score.netben}{\tbd}
\setnum{master.bloodmnist.bv_lam4+tailored_score.util}{\tbd}
\setnum{master.bloodmnist.bv_lam4+tailored_score.sevrec}{\tbd}
\setnum{master.bloodmnist.bv_lamauto+tailored_score.auroc}{\tbd}
\setnum{master.bloodmnist.bv_lamauto+tailored_score.auprc}{\tbd}
\setnum{master.bloodmnist.bv_lamauto+tailored_score.ece}{\tbd}
\setnum{master.bloodmnist.bv_lamauto+tailored_score.brier}{\tbd}
\setnum{master.bloodmnist.bv_lamauto+tailored_score.nll}{\tbd}
\setnum{master.bloodmnist.bv_lamauto+tailored_score.netben}{\tbd}
\setnum{master.bloodmnist.bv_lamauto+tailored_score.util}{\tbd}
\setnum{master.bloodmnist.bv_lamauto+tailored_score.sevrec}{\tbd}
\setnum{master.pneumoniamnist.bv.auroc}{\tbd}
\setnum{master.pneumoniamnist.bv.auprc}{\tbd}
\setnum{master.pneumoniamnist.bv.ece}{\tbd}
\setnum{master.pneumoniamnist.bv.brier}{\tbd}
\setnum{master.pneumoniamnist.bv.nll}{\tbd}
\setnum{master.pneumoniamnist.bv.netben}{\tbd}
\setnum{master.pneumoniamnist.bv.util}{\tbd}
\setnum{master.pneumoniamnist.bv.sevrec}{\tbd}
\setnum{master.pneumoniamnist.bvsoft.auroc}{\tbd}
\setnum{master.pneumoniamnist.bvsoft.auprc}{\tbd}
\setnum{master.pneumoniamnist.bvsoft.ece}{\tbd}
\setnum{master.pneumoniamnist.bvsoft.brier}{\tbd}
\setnum{master.pneumoniamnist.bvsoft.nll}{\tbd}
\setnum{master.pneumoniamnist.bvsoft.netben}{\tbd}
\setnum{master.pneumoniamnist.bvsoft.util}{\tbd}
\setnum{master.pneumoniamnist.bvsoft.sevrec}{\tbd}
\setnum{master.pneumoniamnist.bv+tailored_score.auroc}{\tbd}
\setnum{master.pneumoniamnist.bv+tailored_score.auprc}{\tbd}
\setnum{master.pneumoniamnist.bv+tailored_score.ece}{\tbd}
\setnum{master.pneumoniamnist.bv+tailored_score.brier}{\tbd}
\setnum{master.pneumoniamnist.bv+tailored_score.nll}{\tbd}
\setnum{master.pneumoniamnist.bv+tailored_score.netben}{\tbd}
\setnum{master.pneumoniamnist.bv+tailored_score.util}{\tbd}
\setnum{master.pneumoniamnist.bv+tailored_score.sevrec}{\tbd}
\setnum{master.pneumoniamnist.bvsoft+tailored_score.auroc}{\tbd}
\setnum{master.pneumoniamnist.bvsoft+tailored_score.auprc}{\tbd}
\setnum{master.pneumoniamnist.bvsoft+tailored_score.ece}{\tbd}
\setnum{master.pneumoniamnist.bvsoft+tailored_score.brier}{\tbd}
\setnum{master.pneumoniamnist.bvsoft+tailored_score.nll}{\tbd}
\setnum{master.pneumoniamnist.bvsoft+tailored_score.netben}{\tbd}
\setnum{master.pneumoniamnist.bvsoft+tailored_score.util}{\tbd}
\setnum{master.pneumoniamnist.bvsoft+tailored_score.sevrec}{\tbd}
\setnum{master.pneumoniamnist.bv_lam4+tailored_score.auroc}{\tbd}
\setnum{master.pneumoniamnist.bv_lam4+tailored_score.auprc}{\tbd}
\setnum{master.pneumoniamnist.bv_lam4+tailored_score.ece}{\tbd}
\setnum{master.pneumoniamnist.bv_lam4+tailored_score.brier}{\tbd}
\setnum{master.pneumoniamnist.bv_lam4+tailored_score.nll}{\tbd}
\setnum{master.pneumoniamnist.bv_lam4+tailored_score.netben}{\tbd}
\setnum{master.pneumoniamnist.bv_lam4+tailored_score.util}{\tbd}
\setnum{master.pneumoniamnist.bv_lam4+tailored_score.sevrec}{\tbd}
\setnum{master.pneumoniamnist.bv_lamauto+tailored_score.auroc}{\tbd}
\setnum{master.pneumoniamnist.bv_lamauto+tailored_score.auprc}{\tbd}
\setnum{master.pneumoniamnist.bv_lamauto+tailored_score.ece}{\tbd}
\setnum{master.pneumoniamnist.bv_lamauto+tailored_score.brier}{\tbd}
\setnum{master.pneumoniamnist.bv_lamauto+tailored_score.nll}{\tbd}
\setnum{master.pneumoniamnist.bv_lamauto+tailored_score.netben}{\tbd}
\setnum{master.pneumoniamnist.bv_lamauto+tailored_score.util}{\tbd}
\setnum{master.pneumoniamnist.bv_lamauto+tailored_score.sevrec}{\tbd}
\setnum{master.retinamnist.bv.auroc}{\tbd}
\setnum{master.retinamnist.bv.auprc}{\tbd}
\setnum{master.retinamnist.bv.ece}{\tbd}
\setnum{master.retinamnist.bv.brier}{\tbd}
\setnum{master.retinamnist.bv.nll}{\tbd}
\setnum{master.retinamnist.bv.netben}{\tbd}
\setnum{master.retinamnist.bv.util}{\tbd}
\setnum{master.retinamnist.bv.sevrec}{\tbd}
\setnum{master.retinamnist.bvsoft.auroc}{\tbd}
\setnum{master.retinamnist.bvsoft.auprc}{\tbd}
\setnum{master.retinamnist.bvsoft.ece}{\tbd}
\setnum{master.retinamnist.bvsoft.brier}{\tbd}
\setnum{master.retinamnist.bvsoft.nll}{\tbd}
\setnum{master.retinamnist.bvsoft.netben}{\tbd}
\setnum{master.retinamnist.bvsoft.util}{\tbd}
\setnum{master.retinamnist.bvsoft.sevrec}{\tbd}
\setnum{master.retinamnist.bv+tailored_score.auroc}{\tbd}
\setnum{master.retinamnist.bv+tailored_score.auprc}{\tbd}
\setnum{master.retinamnist.bv+tailored_score.ece}{\tbd}
\setnum{master.retinamnist.bv+tailored_score.brier}{\tbd}
\setnum{master.retinamnist.bv+tailored_score.nll}{\tbd}
\setnum{master.retinamnist.bv+tailored_score.netben}{\tbd}
\setnum{master.retinamnist.bv+tailored_score.util}{\tbd}
\setnum{master.retinamnist.bv+tailored_score.sevrec}{\tbd}
\setnum{master.retinamnist.bvsoft+tailored_score.auroc}{\tbd}
\setnum{master.retinamnist.bvsoft+tailored_score.auprc}{\tbd}
\setnum{master.retinamnist.bvsoft+tailored_score.ece}{\tbd}
\setnum{master.retinamnist.bvsoft+tailored_score.brier}{\tbd}
\setnum{master.retinamnist.bvsoft+tailored_score.nll}{\tbd}
\setnum{master.retinamnist.bvsoft+tailored_score.netben}{\tbd}
\setnum{master.retinamnist.bvsoft+tailored_score.util}{\tbd}
\setnum{master.retinamnist.bvsoft+tailored_score.sevrec}{\tbd}
\setnum{master.retinamnist.bv_lam4+tailored_score.auroc}{\tbd}
\setnum{master.retinamnist.bv_lam4+tailored_score.auprc}{\tbd}
\setnum{master.retinamnist.bv_lam4+tailored_score.ece}{\tbd}
\setnum{master.retinamnist.bv_lam4+tailored_score.brier}{\tbd}
\setnum{master.retinamnist.bv_lam4+tailored_score.nll}{\tbd}
\setnum{master.retinamnist.bv_lam4+tailored_score.netben}{\tbd}
\setnum{master.retinamnist.bv_lam4+tailored_score.util}{\tbd}
\setnum{master.retinamnist.bv_lam4+tailored_score.sevrec}{\tbd}
\setnum{master.retinamnist.bv_lamauto+tailored_score.auroc}{\tbd}
\setnum{master.retinamnist.bv_lamauto+tailored_score.auprc}{\tbd}
\setnum{master.retinamnist.bv_lamauto+tailored_score.ece}{\tbd}
\setnum{master.retinamnist.bv_lamauto+tailored_score.brier}{\tbd}
\setnum{master.retinamnist.bv_lamauto+tailored_score.nll}{\tbd}
\setnum{master.retinamnist.bv_lamauto+tailored_score.netben}{\tbd}
\setnum{master.retinamnist.bv_lamauto+tailored_score.util}{\tbd}
\setnum{master.retinamnist.bv_lamauto+tailored_score.sevrec}{\tbd}
\setnum{master.octmnist.bv.auroc}{\tbd}
\setnum{master.octmnist.bv.auprc}{\tbd}
\setnum{master.octmnist.bv.ece}{\tbd}
\setnum{master.octmnist.bv.brier}{\tbd}
\setnum{master.octmnist.bv.nll}{\tbd}
\setnum{master.octmnist.bv.netben}{\tbd}
\setnum{master.octmnist.bv.util}{\tbd}
\setnum{master.octmnist.bv.sevrec}{\tbd}
\setnum{master.octmnist.bvsoft.auroc}{\tbd}
\setnum{master.octmnist.bvsoft.auprc}{\tbd}
\setnum{master.octmnist.bvsoft.ece}{\tbd}
\setnum{master.octmnist.bvsoft.brier}{\tbd}
\setnum{master.octmnist.bvsoft.nll}{\tbd}
\setnum{master.octmnist.bvsoft.netben}{\tbd}
\setnum{master.octmnist.bvsoft.util}{\tbd}
\setnum{master.octmnist.bvsoft.sevrec}{\tbd}
\setnum{master.octmnist.bv+tailored_score.auroc}{\tbd}
\setnum{master.octmnist.bv+tailored_score.auprc}{\tbd}
\setnum{master.octmnist.bv+tailored_score.ece}{\tbd}
\setnum{master.octmnist.bv+tailored_score.brier}{\tbd}
\setnum{master.octmnist.bv+tailored_score.nll}{\tbd}
\setnum{master.octmnist.bv+tailored_score.netben}{\tbd}
\setnum{master.octmnist.bv+tailored_score.util}{\tbd}
\setnum{master.octmnist.bv+tailored_score.sevrec}{\tbd}
\setnum{master.octmnist.bvsoft+tailored_score.auroc}{\tbd}
\setnum{master.octmnist.bvsoft+tailored_score.auprc}{\tbd}
\setnum{master.octmnist.bvsoft+tailored_score.ece}{\tbd}
\setnum{master.octmnist.bvsoft+tailored_score.brier}{\tbd}
\setnum{master.octmnist.bvsoft+tailored_score.nll}{\tbd}
\setnum{master.octmnist.bvsoft+tailored_score.netben}{\tbd}
\setnum{master.octmnist.bvsoft+tailored_score.util}{\tbd}
\setnum{master.octmnist.bvsoft+tailored_score.sevrec}{\tbd}
\setnum{master.octmnist.bv_lam4+tailored_score.auroc}{\tbd}
\setnum{master.octmnist.bv_lam4+tailored_score.auprc}{\tbd}
\setnum{master.octmnist.bv_lam4+tailored_score.ece}{\tbd}
\setnum{master.octmnist.bv_lam4+tailored_score.brier}{\tbd}
\setnum{master.octmnist.bv_lam4+tailored_score.nll}{\tbd}
\setnum{master.octmnist.bv_lam4+tailored_score.netben}{\tbd}
\setnum{master.octmnist.bv_lam4+tailored_score.util}{\tbd}
\setnum{master.octmnist.bv_lam4+tailored_score.sevrec}{\tbd}
\setnum{master.octmnist.bv_lamauto+tailored_score.auroc}{\tbd}
\setnum{master.octmnist.bv_lamauto+tailored_score.auprc}{\tbd}
\setnum{master.octmnist.bv_lamauto+tailored_score.ece}{\tbd}
\setnum{master.octmnist.bv_lamauto+tailored_score.brier}{\tbd}
\setnum{master.octmnist.bv_lamauto+tailored_score.nll}{\tbd}
\setnum{master.octmnist.bv_lamauto+tailored_score.netben}{\tbd}
\setnum{master.octmnist.bv_lamauto+tailored_score.util}{\tbd}
\setnum{master.octmnist.bv_lamauto+tailored_score.sevrec}{\tbd}
\setnum{master.breastmnist.bv.auroc}{\tbd}
\setnum{master.breastmnist.bv.auprc}{\tbd}
\setnum{master.breastmnist.bv.ece}{\tbd}
\setnum{master.breastmnist.bv.brier}{\tbd}
\setnum{master.breastmnist.bv.nll}{\tbd}
\setnum{master.breastmnist.bv.netben}{\tbd}
\setnum{master.breastmnist.bv.util}{\tbd}
\setnum{master.breastmnist.bv.sevrec}{\tbd}
\setnum{master.breastmnist.bvsoft.auroc}{\tbd}
\setnum{master.breastmnist.bvsoft.auprc}{\tbd}
\setnum{master.breastmnist.bvsoft.ece}{\tbd}
\setnum{master.breastmnist.bvsoft.brier}{\tbd}
\setnum{master.breastmnist.bvsoft.nll}{\tbd}
\setnum{master.breastmnist.bvsoft.netben}{\tbd}
\setnum{master.breastmnist.bvsoft.util}{\tbd}
\setnum{master.breastmnist.bvsoft.sevrec}{\tbd}
\setnum{master.breastmnist.bv+tailored_score.auroc}{\tbd}
\setnum{master.breastmnist.bv+tailored_score.auprc}{\tbd}
\setnum{master.breastmnist.bv+tailored_score.ece}{\tbd}
\setnum{master.breastmnist.bv+tailored_score.brier}{\tbd}
\setnum{master.breastmnist.bv+tailored_score.nll}{\tbd}
\setnum{master.breastmnist.bv+tailored_score.netben}{\tbd}
\setnum{master.breastmnist.bv+tailored_score.util}{\tbd}
\setnum{master.breastmnist.bv+tailored_score.sevrec}{\tbd}
\setnum{master.breastmnist.bvsoft+tailored_score.auroc}{\tbd}
\setnum{master.breastmnist.bvsoft+tailored_score.auprc}{\tbd}
\setnum{master.breastmnist.bvsoft+tailored_score.ece}{\tbd}
\setnum{master.breastmnist.bvsoft+tailored_score.brier}{\tbd}
\setnum{master.breastmnist.bvsoft+tailored_score.nll}{\tbd}
\setnum{master.breastmnist.bvsoft+tailored_score.netben}{\tbd}
\setnum{master.breastmnist.bvsoft+tailored_score.util}{\tbd}
\setnum{master.breastmnist.bvsoft+tailored_score.sevrec}{\tbd}
\setnum{master.breastmnist.bv_lam4+tailored_score.auroc}{\tbd}
\setnum{master.breastmnist.bv_lam4+tailored_score.auprc}{\tbd}
\setnum{master.breastmnist.bv_lam4+tailored_score.ece}{\tbd}
\setnum{master.breastmnist.bv_lam4+tailored_score.brier}{\tbd}
\setnum{master.breastmnist.bv_lam4+tailored_score.nll}{\tbd}
\setnum{master.breastmnist.bv_lam4+tailored_score.netben}{\tbd}
\setnum{master.breastmnist.bv_lam4+tailored_score.util}{\tbd}
\setnum{master.breastmnist.bv_lam4+tailored_score.sevrec}{\tbd}
\setnum{master.breastmnist.bv_lamauto+tailored_score.auroc}{\tbd}
\setnum{master.breastmnist.bv_lamauto+tailored_score.auprc}{\tbd}
\setnum{master.breastmnist.bv_lamauto+tailored_score.ece}{\tbd}
\setnum{master.breastmnist.bv_lamauto+tailored_score.brier}{\tbd}
\setnum{master.breastmnist.bv_lamauto+tailored_score.nll}{\tbd}
\setnum{master.breastmnist.bv_lamauto+tailored_score.netben}{\tbd}
\setnum{master.breastmnist.bv_lamauto+tailored_score.util}{\tbd}
\setnum{master.breastmnist.bv_lamauto+tailored_score.sevrec}{\tbd}
\setnum{master.isic2020.bv.auroc}{\tbd}
\setnum{master.isic2020.bv.auprc}{\tbd}
\setnum{master.isic2020.bv.ece}{\tbd}
\setnum{master.isic2020.bv.brier}{\tbd}
\setnum{master.isic2020.bv.nll}{\tbd}
\setnum{master.isic2020.bv.netben}{\tbd}
\setnum{master.isic2020.bv.util}{\tbd}
\setnum{master.isic2020.bv.sevrec}{\tbd}
\setnum{master.isic2020.bvsoft.auroc}{\tbd}
\setnum{master.isic2020.bvsoft.auprc}{\tbd}
\setnum{master.isic2020.bvsoft.ece}{\tbd}
\setnum{master.isic2020.bvsoft.brier}{\tbd}
\setnum{master.isic2020.bvsoft.nll}{\tbd}
\setnum{master.isic2020.bvsoft.netben}{\tbd}
\setnum{master.isic2020.bvsoft.util}{\tbd}
\setnum{master.isic2020.bvsoft.sevrec}{\tbd}
\setnum{master.isic2020.bv+tailored_score.auroc}{\tbd}
\setnum{master.isic2020.bv+tailored_score.auprc}{\tbd}
\setnum{master.isic2020.bv+tailored_score.ece}{\tbd}
\setnum{master.isic2020.bv+tailored_score.brier}{\tbd}
\setnum{master.isic2020.bv+tailored_score.nll}{\tbd}
\setnum{master.isic2020.bv+tailored_score.netben}{\tbd}
\setnum{master.isic2020.bv+tailored_score.util}{\tbd}
\setnum{master.isic2020.bv+tailored_score.sevrec}{\tbd}
\setnum{master.isic2020.bvsoft+tailored_score.auroc}{\tbd}
\setnum{master.isic2020.bvsoft+tailored_score.auprc}{\tbd}
\setnum{master.isic2020.bvsoft+tailored_score.ece}{\tbd}
\setnum{master.isic2020.bvsoft+tailored_score.brier}{\tbd}
\setnum{master.isic2020.bvsoft+tailored_score.nll}{\tbd}
\setnum{master.isic2020.bvsoft+tailored_score.netben}{\tbd}
\setnum{master.isic2020.bvsoft+tailored_score.util}{\tbd}
\setnum{master.isic2020.bvsoft+tailored_score.sevrec}{\tbd}
\setnum{master.isic2020.bv_lam4+tailored_score.auroc}{\tbd}
\setnum{master.isic2020.bv_lam4+tailored_score.auprc}{\tbd}
\setnum{master.isic2020.bv_lam4+tailored_score.ece}{\tbd}
\setnum{master.isic2020.bv_lam4+tailored_score.brier}{\tbd}
\setnum{master.isic2020.bv_lam4+tailored_score.nll}{\tbd}
\setnum{master.isic2020.bv_lam4+tailored_score.netben}{\tbd}
\setnum{master.isic2020.bv_lam4+tailored_score.util}{\tbd}
\setnum{master.isic2020.bv_lam4+tailored_score.sevrec}{\tbd}
\setnum{master.isic2020.bv_lamauto+tailored_score.auroc}{\tbd}
\setnum{master.isic2020.bv_lamauto+tailored_score.auprc}{\tbd}
\setnum{master.isic2020.bv_lamauto+tailored_score.ece}{\tbd}
\setnum{master.isic2020.bv_lamauto+tailored_score.brier}{\tbd}
\setnum{master.isic2020.bv_lamauto+tailored_score.nll}{\tbd}
\setnum{master.isic2020.bv_lamauto+tailored_score.netben}{\tbd}
\setnum{master.isic2020.bv_lamauto+tailored_score.util}{\tbd}
\setnum{master.isic2020.bv_lamauto+tailored_score.sevrec}{\tbd}
\setnum{master.ade.bv.auroc}{\tbd}
\setnum{master.ade.bv.auprc}{\tbd}
\setnum{master.ade.bv.ece}{\tbd}
\setnum{master.ade.bv.brier}{\tbd}
\setnum{master.ade.bv.nll}{\tbd}
\setnum{master.ade.bv.netben}{\tbd}
\setnum{master.ade.bv.util}{\tbd}
\setnum{master.ade.bv.sevrec}{\tbd}
\setnum{master.ade.bvsoft.auroc}{\tbd}
\setnum{master.ade.bvsoft.auprc}{\tbd}
\setnum{master.ade.bvsoft.ece}{\tbd}
\setnum{master.ade.bvsoft.brier}{\tbd}
\setnum{master.ade.bvsoft.nll}{\tbd}
\setnum{master.ade.bvsoft.netben}{\tbd}
\setnum{master.ade.bvsoft.util}{\tbd}
\setnum{master.ade.bvsoft.sevrec}{\tbd}
\setnum{master.ade.bv+tailored_score.auroc}{\tbd}
\setnum{master.ade.bv+tailored_score.auprc}{\tbd}
\setnum{master.ade.bv+tailored_score.ece}{\tbd}
\setnum{master.ade.bv+tailored_score.brier}{\tbd}
\setnum{master.ade.bv+tailored_score.nll}{\tbd}
\setnum{master.ade.bv+tailored_score.netben}{\tbd}
\setnum{master.ade.bv+tailored_score.util}{\tbd}
\setnum{master.ade.bv+tailored_score.sevrec}{\tbd}
\setnum{master.ade.bvsoft+tailored_score.auroc}{\tbd}
\setnum{master.ade.bvsoft+tailored_score.auprc}{\tbd}
\setnum{master.ade.bvsoft+tailored_score.ece}{\tbd}
\setnum{master.ade.bvsoft+tailored_score.brier}{\tbd}
\setnum{master.ade.bvsoft+tailored_score.nll}{\tbd}
\setnum{master.ade.bvsoft+tailored_score.netben}{\tbd}
\setnum{master.ade.bvsoft+tailored_score.util}{\tbd}
\setnum{master.ade.bvsoft+tailored_score.sevrec}{\tbd}
\setnum{master.ade.bv_lam4+tailored_score.auroc}{\tbd}
\setnum{master.ade.bv_lam4+tailored_score.auprc}{\tbd}
\setnum{master.ade.bv_lam4+tailored_score.ece}{\tbd}
\setnum{master.ade.bv_lam4+tailored_score.brier}{\tbd}
\setnum{master.ade.bv_lam4+tailored_score.nll}{\tbd}
\setnum{master.ade.bv_lam4+tailored_score.netben}{\tbd}
\setnum{master.ade.bv_lam4+tailored_score.util}{\tbd}
\setnum{master.ade.bv_lam4+tailored_score.sevrec}{\tbd}
\setnum{master.ade.bv_lamauto+tailored_score.auroc}{\tbd}
\setnum{master.ade.bv_lamauto+tailored_score.auprc}{\tbd}
\setnum{master.ade.bv_lamauto+tailored_score.ece}{\tbd}
\setnum{master.ade.bv_lamauto+tailored_score.brier}{\tbd}
\setnum{master.ade.bv_lamauto+tailored_score.nll}{\tbd}
\setnum{master.ade.bv_lamauto+tailored_score.netben}{\tbd}
\setnum{master.ade.bv_lamauto+tailored_score.util}{\tbd}
\setnum{master.ade.bv_lamauto+tailored_score.sevrec}{\tbd}
\setnum{master.medabstracts.bv.auroc}{\tbd}
\setnum{master.medabstracts.bv.auprc}{\tbd}
\setnum{master.medabstracts.bv.ece}{\tbd}
\setnum{master.medabstracts.bv.brier}{\tbd}
\setnum{master.medabstracts.bv.nll}{\tbd}
\setnum{master.medabstracts.bv.netben}{\tbd}
\setnum{master.medabstracts.bv.util}{\tbd}
\setnum{master.medabstracts.bv.sevrec}{\tbd}
\setnum{master.medabstracts.bvsoft.auroc}{\tbd}
\setnum{master.medabstracts.bvsoft.auprc}{\tbd}
\setnum{master.medabstracts.bvsoft.ece}{\tbd}
\setnum{master.medabstracts.bvsoft.brier}{\tbd}
\setnum{master.medabstracts.bvsoft.nll}{\tbd}
\setnum{master.medabstracts.bvsoft.netben}{\tbd}
\setnum{master.medabstracts.bvsoft.util}{\tbd}
\setnum{master.medabstracts.bvsoft.sevrec}{\tbd}
\setnum{master.medabstracts.bv+tailored_score.auroc}{\tbd}
\setnum{master.medabstracts.bv+tailored_score.auprc}{\tbd}
\setnum{master.medabstracts.bv+tailored_score.ece}{\tbd}
\setnum{master.medabstracts.bv+tailored_score.brier}{\tbd}
\setnum{master.medabstracts.bv+tailored_score.nll}{\tbd}
\setnum{master.medabstracts.bv+tailored_score.netben}{\tbd}
\setnum{master.medabstracts.bv+tailored_score.util}{\tbd}
\setnum{master.medabstracts.bv+tailored_score.sevrec}{\tbd}
\setnum{master.medabstracts.bvsoft+tailored_score.auroc}{\tbd}
\setnum{master.medabstracts.bvsoft+tailored_score.auprc}{\tbd}
\setnum{master.medabstracts.bvsoft+tailored_score.ece}{\tbd}
\setnum{master.medabstracts.bvsoft+tailored_score.brier}{\tbd}
\setnum{master.medabstracts.bvsoft+tailored_score.nll}{\tbd}
\setnum{master.medabstracts.bvsoft+tailored_score.netben}{\tbd}
\setnum{master.medabstracts.bvsoft+tailored_score.util}{\tbd}
\setnum{master.medabstracts.bvsoft+tailored_score.sevrec}{\tbd}
\setnum{master.medabstracts.bv_lam4+tailored_score.auroc}{\tbd}
\setnum{master.medabstracts.bv_lam4+tailored_score.auprc}{\tbd}
\setnum{master.medabstracts.bv_lam4+tailored_score.ece}{\tbd}
\setnum{master.medabstracts.bv_lam4+tailored_score.brier}{\tbd}
\setnum{master.medabstracts.bv_lam4+tailored_score.nll}{\tbd}
\setnum{master.medabstracts.bv_lam4+tailored_score.netben}{\tbd}
\setnum{master.medabstracts.bv_lam4+tailored_score.util}{\tbd}
\setnum{master.medabstracts.bv_lam4+tailored_score.sevrec}{\tbd}
\setnum{master.medabstracts.bv_lamauto+tailored_score.auroc}{\tbd}
\setnum{master.medabstracts.bv_lamauto+tailored_score.auprc}{\tbd}
\setnum{master.medabstracts.bv_lamauto+tailored_score.ece}{\tbd}
\setnum{master.medabstracts.bv_lamauto+tailored_score.brier}{\tbd}
\setnum{master.medabstracts.bv_lamauto+tailored_score.nll}{\tbd}
\setnum{master.medabstracts.bv_lamauto+tailored_score.netben}{\tbd}
\setnum{master.medabstracts.bv_lamauto+tailored_score.util}{\tbd}
\setnum{master.medabstracts.bv_lamauto+tailored_score.sevrec}{\tbd}

\setnum{leffu.all.sav}{-8.8}
\setnum{leffu.all.med}{-2.2}
\setnum{leffu.all.nfav}{4}
\setnum{leffu.all.ndom}{11}
\setnum{leffu.all.p}{0.3652}
\setnum{leffu.all.ncens}{13}
\setnum{leffu.drop.sav}{-6.5}
\setnum{leffu.drop.p}{0.7002}
\setnum{leffsr.all.sav}{-3.3}
\setnum{leffsr.all.med}{-1.8}
\setnum{leffsr.all.nfav}{2}
\setnum{leffsr.all.ndom}{6}
\setnum{leffsr.all.p}{0.6250}
\setnum{leffsr.all.ncens}{1}
\setnum{leffsr.drop.sav}{-3.1}
\setnum{leffsr.drop.p}{0.6250}
\setnum{leffreg.all.sav}{+4.8}
\setnum{leffreg.all.med}{+2.6}
\setnum{leffreg.all.nfav}{7}
\setnum{leffreg.all.ndom}{11}
\setnum{leffreg.all.p}{0.2783}
\setnum{leffreg.all.ncens}{25}
\setnum{leffreg.drop.sav}{+8.3}
\setnum{leffreg.drop.p}{0.0137}
\setnum{lefffnr.all.sav}{-2.4}
\setnum{lefffnr.all.med}{+0.0}
\setnum{lefffnr.all.nfav}{0}
\setnum{lefffnr.all.ndom}{4}
\setnum{lefffnr.all.p}{1.0000}
\setnum{lefffnr.all.ncens}{1}
\setnum{lefffnr.drop.sav}{-0.2}
\setnum{lefffnr.drop.p}{1.0000}

\setnum{regnorm.pathmnist.ldec}{10.0}
\setnum{regnorm.pathmnist.random}{0.0293}
\setnum{regnorm.pathmnist.bemps}{0.0270}
\setnum{regnorm.pathmnist.wce}{0.0272}
\setnum{regnorm.pathmnist.dusal}{0.0273}
\setnum{regnorm.pathmnist.bald}{0.0265}
\setnum{regnorm.pathmnist.batchbald}{0.0269}
\setnum{regnorm.pathmnist.badge}{0.0265}
\setnum{regnorm.pathmnist.coreset}{0.0252}
\setnum{regnorm.pathmnist.entropy}{0.0264}
\setnum{regnorm.pathmnist.margin}{0.0254}
\setnum{regnorm.pathmnist.bv+tailored_score}{\tbd}
\setnum{regnorm.pathmnist.bvsoft+tailored_score}{\tbd}
\setnum{regnorm.dermamnist.ldec}{10.0}
\setnum{regnorm.dermamnist.random}{0.0440}
\setnum{regnorm.dermamnist.bemps}{0.0376}
\setnum{regnorm.dermamnist.wce}{0.0341}
\setnum{regnorm.dermamnist.dusal}{0.0380}
\setnum{regnorm.dermamnist.bald}{0.0377}
\setnum{regnorm.dermamnist.batchbald}{0.0385}
\setnum{regnorm.dermamnist.badge}{0.0382}
\setnum{regnorm.dermamnist.coreset}{0.0374}
\setnum{regnorm.dermamnist.entropy}{0.0375}
\setnum{regnorm.dermamnist.margin}{0.0379}
\setnum{regnorm.dermamnist.bv+tailored_score}{\tbd}
\setnum{regnorm.dermamnist.bvsoft+tailored_score}{\tbd}
\setnum{regnorm.bloodmnist.ldec}{8.0}
\setnum{regnorm.bloodmnist.random}{0.0219}
\setnum{regnorm.bloodmnist.bemps}{0.0144}
\setnum{regnorm.bloodmnist.wce}{0.0163}
\setnum{regnorm.bloodmnist.dusal}{0.0143}
\setnum{regnorm.bloodmnist.bald}{0.0142}
\setnum{regnorm.bloodmnist.batchbald}{0.0142}
\setnum{regnorm.bloodmnist.badge}{0.0149}
\setnum{regnorm.bloodmnist.coreset}{0.0161}
\setnum{regnorm.bloodmnist.entropy}{0.0149}
\setnum{regnorm.bloodmnist.margin}{0.0143}
\setnum{regnorm.bloodmnist.bv+tailored_score}{\tbd}
\setnum{regnorm.bloodmnist.bvsoft+tailored_score}{\tbd}
\setnum{regnorm.pneumoniamnist.ldec}{5.0}
\setnum{regnorm.pneumoniamnist.random}{0.0194}
\setnum{regnorm.pneumoniamnist.bemps}{0.0116}
\setnum{regnorm.pneumoniamnist.wce}{0.0106}
\setnum{regnorm.pneumoniamnist.dusal}{0.0114}
\setnum{regnorm.pneumoniamnist.bald}{0.0113}
\setnum{regnorm.pneumoniamnist.batchbald}{0.0132}
\setnum{regnorm.pneumoniamnist.badge}{0.0102}
\setnum{regnorm.pneumoniamnist.coreset}{0.0125}
\setnum{regnorm.pneumoniamnist.entropy}{0.0124}
\setnum{regnorm.pneumoniamnist.margin}{0.0124}
\setnum{regnorm.pneumoniamnist.bv+tailored_score}{\tbd}
\setnum{regnorm.pneumoniamnist.bvsoft+tailored_score}{\tbd}
\setnum{regnorm.retinamnist.ldec}{16.0}
\setnum{regnorm.retinamnist.random}{0.0387}
\setnum{regnorm.retinamnist.bemps}{0.0368}
\setnum{regnorm.retinamnist.wce}{0.0313}
\setnum{regnorm.retinamnist.dusal}{0.0341}
\setnum{regnorm.retinamnist.bald}{0.0330}
\setnum{regnorm.retinamnist.batchbald}{0.0422}
\setnum{regnorm.retinamnist.badge}{0.0338}
\setnum{regnorm.retinamnist.coreset}{0.0370}
\setnum{regnorm.retinamnist.entropy}{0.0328}
\setnum{regnorm.retinamnist.margin}{0.0356}
\setnum{regnorm.retinamnist.bv+tailored_score}{\tbd}
\setnum{regnorm.retinamnist.bvsoft+tailored_score}{\tbd}
\setnum{regnorm.octmnist.ldec}{10.0}
\setnum{regnorm.octmnist.random}{0.0932}
\setnum{regnorm.octmnist.bemps}{0.0902}
\setnum{regnorm.octmnist.wce}{0.0875}
\setnum{regnorm.octmnist.dusal}{0.0859}
\setnum{regnorm.octmnist.bald}{0.0881}
\setnum{regnorm.octmnist.batchbald}{0.0820}
\setnum{regnorm.octmnist.badge}{0.0803}
\setnum{regnorm.octmnist.coreset}{0.0894}
\setnum{regnorm.octmnist.entropy}{0.0874}
\setnum{regnorm.octmnist.margin}{0.0873}
\setnum{regnorm.octmnist.bv+tailored_score}{\tbd}
\setnum{regnorm.octmnist.bvsoft+tailored_score}{\tbd}
\setnum{regnorm.breastmnist.ldec}{5.0}
\setnum{regnorm.breastmnist.random}{0.1631}
\setnum{regnorm.breastmnist.bemps}{0.1723}
\setnum{regnorm.breastmnist.wce}{0.1655}
\setnum{regnorm.breastmnist.dusal}{0.1720}
\setnum{regnorm.breastmnist.bald}{0.1749}
\setnum{regnorm.breastmnist.batchbald}{0.1629}
\setnum{regnorm.breastmnist.badge}{0.1748}
\setnum{regnorm.breastmnist.coreset}{0.1645}
\setnum{regnorm.breastmnist.entropy}{0.1802}
\setnum{regnorm.breastmnist.margin}{0.1802}
\setnum{regnorm.breastmnist.bv+tailored_score}{\tbd}
\setnum{regnorm.breastmnist.bvsoft+tailored_score}{\tbd}
\setnum{regnorm.isic2020.ldec}{10.0}
\setnum{regnorm.isic2020.random}{0.0085}
\setnum{regnorm.isic2020.bemps}{0.0047}
\setnum{regnorm.isic2020.wce}{0.0060}
\setnum{regnorm.isic2020.dusal}{0.0055}
\setnum{regnorm.isic2020.bald}{0.0044}
\setnum{regnorm.isic2020.batchbald}{0.0045}
\setnum{regnorm.isic2020.badge}{0.0044}
\setnum{regnorm.isic2020.coreset}{0.0047}
\setnum{regnorm.isic2020.entropy}{0.0044}
\setnum{regnorm.isic2020.margin}{0.0044}
\setnum{regnorm.isic2020.bv+tailored_score}{\tbd}
\setnum{regnorm.isic2020.bvsoft+tailored_score}{\tbd}
\setnum{regnorm.ade.ldec}{5.0}
\setnum{regnorm.ade.random}{0.0160}
\setnum{regnorm.ade.bemps}{0.0135}
\setnum{regnorm.ade.wce}{0.0077}
\setnum{regnorm.ade.dusal}{0.0102}
\setnum{regnorm.ade.bald}{0.0137}
\setnum{regnorm.ade.batchbald}{0.0145}
\setnum{regnorm.ade.badge}{0.0136}
\setnum{regnorm.ade.coreset}{0.0175}
\setnum{regnorm.ade.entropy}{0.0140}
\setnum{regnorm.ade.margin}{0.0140}
\setnum{regnorm.ade.bv+tailored_score}{\tbd}
\setnum{regnorm.ade.bvsoft+tailored_score}{\tbd}
\setnum{regnorm.medabstracts.ldec}{10.0}
\setnum{regnorm.medabstracts.random}{0.0159}
\setnum{regnorm.medabstracts.bemps}{0.0123}
\setnum{regnorm.medabstracts.wce}{0.0057}
\setnum{regnorm.medabstracts.dusal}{0.0111}
\setnum{regnorm.medabstracts.bald}{0.0126}
\setnum{regnorm.medabstracts.batchbald}{0.0134}
\setnum{regnorm.medabstracts.badge}{0.0152}
\setnum{regnorm.medabstracts.coreset}{0.0132}
\setnum{regnorm.medabstracts.entropy}{0.0121}
\setnum{regnorm.medabstracts.margin}{0.0137}
\setnum{regnorm.medabstracts.bv+tailored_score}{\tbd}
\setnum{regnorm.medabstracts.bvsoft+tailored_score}{\tbd}
\setnum{regnorm.all.random}{0.0450}
\setnum{regnorm.all.random.ndom}{10}
\setnum{regnorm.all.bemps}{0.0421}
\setnum{regnorm.all.bemps.ndom}{10}
\setnum{regnorm.all.wce}{0.0392}
\setnum{regnorm.all.wce.ndom}{10}
\setnum{regnorm.all.dusal}{0.0410}
\setnum{regnorm.all.dusal.ndom}{10}

\setnum{evsi.pathmnist.bv+tailored_score.first}{\tbd}
\setnum{evsi.pathmnist.bv+tailored_score.last}{\tbd}
\setnum{evsi.pathmnist.bv+tailored_score.mean}{\tbd}
\setnum{evsi.pathmnist.bv+tailored_score.aliverounds}{\tbd}
\setnum{evsi.pathmnist.bv+tailored_score.nseeds}{\tbd}
\setnum{evsi.pathmnist.bvsoft+tailored_score.first}{\tbd}
\setnum{evsi.pathmnist.bvsoft+tailored_score.last}{\tbd}
\setnum{evsi.pathmnist.bvsoft+tailored_score.mean}{\tbd}
\setnum{evsi.pathmnist.bvsoft+tailored_score.aliverounds}{\tbd}
\setnum{evsi.pathmnist.bvsoft+tailored_score.nseeds}{\tbd}
\setnum{evsi.pathmnist.bv_lam4+tailored_score.first}{\tbd}
\setnum{evsi.pathmnist.bv_lam4+tailored_score.last}{\tbd}
\setnum{evsi.pathmnist.bv_lam4+tailored_score.mean}{\tbd}
\setnum{evsi.pathmnist.bv_lam4+tailored_score.aliverounds}{\tbd}
\setnum{evsi.pathmnist.bv_lam4+tailored_score.nseeds}{\tbd}
\setnum{evsi.dermamnist.bv+tailored_score.first}{\tbd}
\setnum{evsi.dermamnist.bv+tailored_score.last}{\tbd}
\setnum{evsi.dermamnist.bv+tailored_score.mean}{\tbd}
\setnum{evsi.dermamnist.bv+tailored_score.aliverounds}{\tbd}
\setnum{evsi.dermamnist.bv+tailored_score.nseeds}{\tbd}
\setnum{evsi.dermamnist.bvsoft+tailored_score.first}{\tbd}
\setnum{evsi.dermamnist.bvsoft+tailored_score.last}{\tbd}
\setnum{evsi.dermamnist.bvsoft+tailored_score.mean}{\tbd}
\setnum{evsi.dermamnist.bvsoft+tailored_score.aliverounds}{\tbd}
\setnum{evsi.dermamnist.bvsoft+tailored_score.nseeds}{\tbd}
\setnum{evsi.dermamnist.bv_lam4+tailored_score.first}{\tbd}
\setnum{evsi.dermamnist.bv_lam4+tailored_score.last}{\tbd}
\setnum{evsi.dermamnist.bv_lam4+tailored_score.mean}{\tbd}
\setnum{evsi.dermamnist.bv_lam4+tailored_score.aliverounds}{\tbd}
\setnum{evsi.dermamnist.bv_lam4+tailored_score.nseeds}{\tbd}
\setnum{evsi.bloodmnist.bv+tailored_score.first}{\tbd}
\setnum{evsi.bloodmnist.bv+tailored_score.last}{\tbd}
\setnum{evsi.bloodmnist.bv+tailored_score.mean}{\tbd}
\setnum{evsi.bloodmnist.bv+tailored_score.aliverounds}{\tbd}
\setnum{evsi.bloodmnist.bv+tailored_score.nseeds}{\tbd}
\setnum{evsi.bloodmnist.bvsoft+tailored_score.first}{\tbd}
\setnum{evsi.bloodmnist.bvsoft+tailored_score.last}{\tbd}
\setnum{evsi.bloodmnist.bvsoft+tailored_score.mean}{\tbd}
\setnum{evsi.bloodmnist.bvsoft+tailored_score.aliverounds}{\tbd}
\setnum{evsi.bloodmnist.bvsoft+tailored_score.nseeds}{\tbd}
\setnum{evsi.bloodmnist.bv_lam4+tailored_score.first}{\tbd}
\setnum{evsi.bloodmnist.bv_lam4+tailored_score.last}{\tbd}
\setnum{evsi.bloodmnist.bv_lam4+tailored_score.mean}{\tbd}
\setnum{evsi.bloodmnist.bv_lam4+tailored_score.aliverounds}{\tbd}
\setnum{evsi.bloodmnist.bv_lam4+tailored_score.nseeds}{\tbd}
\setnum{evsi.pneumoniamnist.bv+tailored_score.first}{\tbd}
\setnum{evsi.pneumoniamnist.bv+tailored_score.last}{\tbd}
\setnum{evsi.pneumoniamnist.bv+tailored_score.mean}{\tbd}
\setnum{evsi.pneumoniamnist.bv+tailored_score.aliverounds}{\tbd}
\setnum{evsi.pneumoniamnist.bv+tailored_score.nseeds}{\tbd}
\setnum{evsi.pneumoniamnist.bvsoft+tailored_score.first}{\tbd}
\setnum{evsi.pneumoniamnist.bvsoft+tailored_score.last}{\tbd}
\setnum{evsi.pneumoniamnist.bvsoft+tailored_score.mean}{\tbd}
\setnum{evsi.pneumoniamnist.bvsoft+tailored_score.aliverounds}{\tbd}
\setnum{evsi.pneumoniamnist.bvsoft+tailored_score.nseeds}{\tbd}
\setnum{evsi.pneumoniamnist.bv_lam4+tailored_score.first}{\tbd}
\setnum{evsi.pneumoniamnist.bv_lam4+tailored_score.last}{\tbd}
\setnum{evsi.pneumoniamnist.bv_lam4+tailored_score.mean}{\tbd}
\setnum{evsi.pneumoniamnist.bv_lam4+tailored_score.aliverounds}{\tbd}
\setnum{evsi.pneumoniamnist.bv_lam4+tailored_score.nseeds}{\tbd}
\setnum{evsi.retinamnist.bv+tailored_score.first}{\tbd}
\setnum{evsi.retinamnist.bv+tailored_score.last}{\tbd}
\setnum{evsi.retinamnist.bv+tailored_score.mean}{\tbd}
\setnum{evsi.retinamnist.bv+tailored_score.aliverounds}{\tbd}
\setnum{evsi.retinamnist.bv+tailored_score.nseeds}{\tbd}
\setnum{evsi.retinamnist.bvsoft+tailored_score.first}{\tbd}
\setnum{evsi.retinamnist.bvsoft+tailored_score.last}{\tbd}
\setnum{evsi.retinamnist.bvsoft+tailored_score.mean}{\tbd}
\setnum{evsi.retinamnist.bvsoft+tailored_score.aliverounds}{\tbd}
\setnum{evsi.retinamnist.bvsoft+tailored_score.nseeds}{\tbd}
\setnum{evsi.retinamnist.bv_lam4+tailored_score.first}{\tbd}
\setnum{evsi.retinamnist.bv_lam4+tailored_score.last}{\tbd}
\setnum{evsi.retinamnist.bv_lam4+tailored_score.mean}{\tbd}
\setnum{evsi.retinamnist.bv_lam4+tailored_score.aliverounds}{\tbd}
\setnum{evsi.retinamnist.bv_lam4+tailored_score.nseeds}{\tbd}
\setnum{evsi.octmnist.bv+tailored_score.first}{\tbd}
\setnum{evsi.octmnist.bv+tailored_score.last}{\tbd}
\setnum{evsi.octmnist.bv+tailored_score.mean}{\tbd}
\setnum{evsi.octmnist.bv+tailored_score.aliverounds}{\tbd}
\setnum{evsi.octmnist.bv+tailored_score.nseeds}{\tbd}
\setnum{evsi.octmnist.bvsoft+tailored_score.first}{\tbd}
\setnum{evsi.octmnist.bvsoft+tailored_score.last}{\tbd}
\setnum{evsi.octmnist.bvsoft+tailored_score.mean}{\tbd}
\setnum{evsi.octmnist.bvsoft+tailored_score.aliverounds}{\tbd}
\setnum{evsi.octmnist.bvsoft+tailored_score.nseeds}{\tbd}
\setnum{evsi.octmnist.bv_lam4+tailored_score.first}{\tbd}
\setnum{evsi.octmnist.bv_lam4+tailored_score.last}{\tbd}
\setnum{evsi.octmnist.bv_lam4+tailored_score.mean}{\tbd}
\setnum{evsi.octmnist.bv_lam4+tailored_score.aliverounds}{\tbd}
\setnum{evsi.octmnist.bv_lam4+tailored_score.nseeds}{\tbd}
\setnum{evsi.breastmnist.bv+tailored_score.first}{\tbd}
\setnum{evsi.breastmnist.bv+tailored_score.last}{\tbd}
\setnum{evsi.breastmnist.bv+tailored_score.mean}{\tbd}
\setnum{evsi.breastmnist.bv+tailored_score.aliverounds}{\tbd}
\setnum{evsi.breastmnist.bv+tailored_score.nseeds}{\tbd}
\setnum{evsi.breastmnist.bvsoft+tailored_score.first}{\tbd}
\setnum{evsi.breastmnist.bvsoft+tailored_score.last}{\tbd}
\setnum{evsi.breastmnist.bvsoft+tailored_score.mean}{\tbd}
\setnum{evsi.breastmnist.bvsoft+tailored_score.aliverounds}{\tbd}
\setnum{evsi.breastmnist.bvsoft+tailored_score.nseeds}{\tbd}
\setnum{evsi.breastmnist.bv_lam4+tailored_score.first}{\tbd}
\setnum{evsi.breastmnist.bv_lam4+tailored_score.last}{\tbd}
\setnum{evsi.breastmnist.bv_lam4+tailored_score.mean}{\tbd}
\setnum{evsi.breastmnist.bv_lam4+tailored_score.aliverounds}{\tbd}
\setnum{evsi.breastmnist.bv_lam4+tailored_score.nseeds}{\tbd}
\setnum{evsi.isic2020.bv+tailored_score.first}{\tbd}
\setnum{evsi.isic2020.bv+tailored_score.last}{\tbd}
\setnum{evsi.isic2020.bv+tailored_score.mean}{\tbd}
\setnum{evsi.isic2020.bv+tailored_score.aliverounds}{\tbd}
\setnum{evsi.isic2020.bv+tailored_score.nseeds}{\tbd}
\setnum{evsi.isic2020.bvsoft+tailored_score.first}{\tbd}
\setnum{evsi.isic2020.bvsoft+tailored_score.last}{\tbd}
\setnum{evsi.isic2020.bvsoft+tailored_score.mean}{\tbd}
\setnum{evsi.isic2020.bvsoft+tailored_score.aliverounds}{\tbd}
\setnum{evsi.isic2020.bvsoft+tailored_score.nseeds}{\tbd}
\setnum{evsi.isic2020.bv_lam4+tailored_score.first}{\tbd}
\setnum{evsi.isic2020.bv_lam4+tailored_score.last}{\tbd}
\setnum{evsi.isic2020.bv_lam4+tailored_score.mean}{\tbd}
\setnum{evsi.isic2020.bv_lam4+tailored_score.aliverounds}{\tbd}
\setnum{evsi.isic2020.bv_lam4+tailored_score.nseeds}{\tbd}
\setnum{evsi.ade.bv+tailored_score.first}{\tbd}
\setnum{evsi.ade.bv+tailored_score.last}{\tbd}
\setnum{evsi.ade.bv+tailored_score.mean}{\tbd}
\setnum{evsi.ade.bv+tailored_score.aliverounds}{\tbd}
\setnum{evsi.ade.bv+tailored_score.nseeds}{\tbd}
\setnum{evsi.ade.bvsoft+tailored_score.first}{\tbd}
\setnum{evsi.ade.bvsoft+tailored_score.last}{\tbd}
\setnum{evsi.ade.bvsoft+tailored_score.mean}{\tbd}
\setnum{evsi.ade.bvsoft+tailored_score.aliverounds}{\tbd}
\setnum{evsi.ade.bvsoft+tailored_score.nseeds}{\tbd}
\setnum{evsi.ade.bv_lam4+tailored_score.first}{\tbd}
\setnum{evsi.ade.bv_lam4+tailored_score.last}{\tbd}
\setnum{evsi.ade.bv_lam4+tailored_score.mean}{\tbd}
\setnum{evsi.ade.bv_lam4+tailored_score.aliverounds}{\tbd}
\setnum{evsi.ade.bv_lam4+tailored_score.nseeds}{\tbd}
\setnum{evsi.medabstracts.bv+tailored_score.first}{\tbd}
\setnum{evsi.medabstracts.bv+tailored_score.last}{\tbd}
\setnum{evsi.medabstracts.bv+tailored_score.mean}{\tbd}
\setnum{evsi.medabstracts.bv+tailored_score.aliverounds}{\tbd}
\setnum{evsi.medabstracts.bv+tailored_score.nseeds}{\tbd}
\setnum{evsi.medabstracts.bvsoft+tailored_score.first}{\tbd}
\setnum{evsi.medabstracts.bvsoft+tailored_score.last}{\tbd}
\setnum{evsi.medabstracts.bvsoft+tailored_score.mean}{\tbd}
\setnum{evsi.medabstracts.bvsoft+tailored_score.aliverounds}{\tbd}
\setnum{evsi.medabstracts.bvsoft+tailored_score.nseeds}{\tbd}
\setnum{evsi.medabstracts.bv_lam4+tailored_score.first}{\tbd}
\setnum{evsi.medabstracts.bv_lam4+tailored_score.last}{\tbd}
\setnum{evsi.medabstracts.bv_lam4+tailored_score.mean}{\tbd}
\setnum{evsi.medabstracts.bv_lam4+tailored_score.aliverounds}{\tbd}
\setnum{evsi.medabstracts.bv_lam4+tailored_score.nseeds}{\tbd}

\setnum{e0.path.fullsupauroc}{0.958}

\setnum{eff.dusal.acqtime}{13.1}
\setnum{eff.bemps.acqtime}{13.0}
\setnum{eff.batchbald.acqtime}{1037.4}
\setnum{eff.dusal.peakgpu}{555}

\setnum{divdusal.nseeds}{5}
\setnum{divdusal.ndomains}{10}
\setnum{divdusal.maxabsdece}{0.013}
\setnum{divdusal.meanabsdece}{0.004}
\setnum{divdusal.maxabsdauroc}{0.021}
\setnum{divdusal.dece}{-0.002}
\setnum{divdusal.dauroc}{+0.003}
\setnum{divdusal.acqratio}{1.5}
\setnum{divdusal.edge}{+0.015}
\setnum{divdusal.ndomainslower}{5}
\setnum{divdusal.ndomainstied}{3}
\setnum{divdusal.ndomainshigher}{2}
\setnum{divdusal.signp}{0.45}

\setnum{divdusal.pathmnist.bemps.auroc}{0.913}
\setnum{divdusal.pathmnist.bemps.ece}{0.083}
\setnum{divdusal.pathmnist.dusal.auroc}{0.904}
\setnum{divdusal.pathmnist.dusal.ece}{0.078}
\setnum{divdusal.pathmnist.div.auroc}{0.908}
\setnum{divdusal.pathmnist.div.ece}{0.070}
\setnum{divdusal.pathmnist.dauroc}{+0.004}
\setnum{divdusal.pathmnist.dece}{-0.008}
\setnum{divdusal.dermamnist.bemps.auroc}{0.857}
\setnum{divdusal.dermamnist.bemps.ece}{0.139}
\setnum{divdusal.dermamnist.dusal.auroc}{0.852}
\setnum{divdusal.dermamnist.dusal.ece}{0.111}
\setnum{divdusal.dermamnist.div.auroc}{0.852}
\setnum{divdusal.dermamnist.div.ece}{0.116}
\setnum{divdusal.dermamnist.dauroc}{-0.000}
\setnum{divdusal.dermamnist.dece}{+0.004}
\setnum{divdusal.bloodmnist.bemps.auroc}{0.974}
\setnum{divdusal.bloodmnist.bemps.ece}{0.032}
\setnum{divdusal.bloodmnist.dusal.auroc}{0.972}
\setnum{divdusal.bloodmnist.dusal.ece}{0.028}
\setnum{divdusal.bloodmnist.div.auroc}{0.973}
\setnum{divdusal.bloodmnist.div.ece}{0.027}
\setnum{divdusal.bloodmnist.dauroc}{+0.001}
\setnum{divdusal.bloodmnist.dece}{-0.001}
\setnum{divdusal.pneumoniamnist.bemps.auroc}{0.940}
\setnum{divdusal.pneumoniamnist.bemps.ece}{0.115}
\setnum{divdusal.pneumoniamnist.dusal.auroc}{0.935}
\setnum{divdusal.pneumoniamnist.dusal.ece}{0.114}
\setnum{divdusal.pneumoniamnist.div.auroc}{0.937}
\setnum{divdusal.pneumoniamnist.div.ece}{0.113}
\setnum{divdusal.pneumoniamnist.dauroc}{+0.002}
\setnum{divdusal.pneumoniamnist.dece}{-0.000}
\setnum{divdusal.retinamnist.bemps.auroc}{0.685}
\setnum{divdusal.retinamnist.bemps.ece}{0.264}
\setnum{divdusal.retinamnist.dusal.auroc}{0.681}
\setnum{divdusal.retinamnist.dusal.ece}{0.232}
\setnum{divdusal.retinamnist.div.auroc}{0.681}
\setnum{divdusal.retinamnist.div.ece}{0.232}
\setnum{divdusal.retinamnist.dauroc}{+0.000}
\setnum{divdusal.retinamnist.dece}{+0.000}
\setnum{divdusal.octmnist.bemps.auroc}{0.807}
\setnum{divdusal.octmnist.bemps.ece}{0.203}
\setnum{divdusal.octmnist.dusal.auroc}{0.816}
\setnum{divdusal.octmnist.dusal.ece}{0.174}
\setnum{divdusal.octmnist.div.auroc}{0.819}
\setnum{divdusal.octmnist.div.ece}{0.172}
\setnum{divdusal.octmnist.dauroc}{+0.003}
\setnum{divdusal.octmnist.dece}{-0.002}
\setnum{divdusal.breastmnist.bemps.auroc}{0.848}
\setnum{divdusal.breastmnist.bemps.ece}{0.097}
\setnum{divdusal.breastmnist.dusal.auroc}{0.835}
\setnum{divdusal.breastmnist.dusal.ece}{0.113}
\setnum{divdusal.breastmnist.div.auroc}{0.835}
\setnum{divdusal.breastmnist.div.ece}{0.113}
\setnum{divdusal.breastmnist.dauroc}{+0.000}
\setnum{divdusal.breastmnist.dece}{+0.000}
\setnum{divdusal.isic2020.bemps.auroc}{0.716}
\setnum{divdusal.isic2020.bemps.ece}{0.049}
\setnum{divdusal.isic2020.dusal.auroc}{0.711}
\setnum{divdusal.isic2020.dusal.ece}{0.050}
\setnum{divdusal.isic2020.div.auroc}{0.731}
\setnum{divdusal.isic2020.div.ece}{0.037}
\setnum{divdusal.isic2020.dauroc}{+0.021}
\setnum{divdusal.isic2020.dece}{-0.013}
\setnum{divdusal.ade.bemps.auroc}{0.894}
\setnum{divdusal.ade.bemps.ece}{0.091}
\setnum{divdusal.ade.dusal.auroc}{0.895}
\setnum{divdusal.ade.dusal.ece}{0.062}
\setnum{divdusal.ade.div.auroc}{0.895}
\setnum{divdusal.ade.div.ece}{0.061}
\setnum{divdusal.ade.dauroc}{-0.000}
\setnum{divdusal.ade.dece}{-0.001}
\setnum{divdusal.medabstracts.bemps.auroc}{0.856}
\setnum{divdusal.medabstracts.bemps.ece}{0.213}
\setnum{divdusal.medabstracts.dusal.auroc}{0.855}
\setnum{divdusal.medabstracts.dusal.ece}{0.173}
\setnum{divdusal.medabstracts.div.auroc}{0.852}
\setnum{divdusal.medabstracts.div.ece}{0.185}
\setnum{divdusal.medabstracts.dauroc}{-0.003}
\setnum{divdusal.medabstracts.dece}{+0.012}

\setnum{ece.meanredpct}{14}
\setnum{labeleff.meansav}{21}
\setnum{labeleff.placebo.random}{-24}
\setnum{labeleff.placebo.self}{0}
\setnum{ece.pathmnist.redpct}{27}
\setnum{ece.dermamnist.redpct}{15}
\setnum{ece.bloodmnist.redpct}{19}
\setnum{ece.pneumoniamnist.redpct}{2}
\setnum{ece.retinamnist.redpct}{8}
\setnum{ece.octmnist.redpct}{14}
\setnum{ece.breastmnist.redpct}{-1}
\setnum{ece.isic2020.redpct}{8}
\setnum{ece.ade.redpct}{33}
\setnum{ece.medabstracts.redpct}{15}
\setnum{labeleff.pathmnist.sav}{32}
\setnum{labeleff.pathmnist.lo}{-9}
\setnum{labeleff.pathmnist.hi}{62}
\setnum{labeleff.dermamnist.sav}{31}
\setnum{labeleff.dermamnist.lo}{2}
\setnum{labeleff.dermamnist.hi}{57}
\setnum{labeleff.bloodmnist.sav}{2}
\setnum{labeleff.bloodmnist.lo}{-13}
\setnum{labeleff.bloodmnist.hi}{16}
\setnum{labeleff.pneumoniamnist.sav}{5}
\setnum{labeleff.pneumoniamnist.lo}{0}
\setnum{labeleff.pneumoniamnist.hi}{15}
\setnum{labeleff.retinamnist.sav}{31}
\setnum{labeleff.retinamnist.lo}{15}
\setnum{labeleff.retinamnist.hi}{43}
\setnum{labeleff.octmnist.sav}{44}
\setnum{labeleff.octmnist.lo}{10}
\setnum{labeleff.octmnist.hi}{80}
\setnum{labeleff.breastmnist.sav}{12}
\setnum{labeleff.breastmnist.lo}{-11}
\setnum{labeleff.breastmnist.hi}{36}
\setnum{labeleff.isic2020.sav}{3}
\setnum{labeleff.isic2020.lo}{-20}
\setnum{labeleff.isic2020.hi}{23}
\setnum{labeleff.ade.sav}{52}
\setnum{labeleff.ade.lo}{39}
\setnum{labeleff.ade.hi}{63}
\setnum{labeleff.medabstracts.sav}{0}
\setnum{labeleff.medabstracts.lo}{0}
\setnum{labeleff.medabstracts.hi}{0}

\setnum{ecost.meanredpct.r10}{4}
\setnum{ecost.meanredpct.r25}{6}
\setnum{ecost.dermamnist.bemps.r10}{0.615}
\setnum{ecost.dermamnist.bemps.r25}{1.118}
\setnum{ecost.dermamnist.dusal.r10}{0.600}
\setnum{ecost.dermamnist.dusal.r25}{1.098}
\setnum{ecost.dermamnist.wce.r10}{0.588}
\setnum{ecost.dermamnist.wce.r25}{0.984}
\setnum{ecost.octmnist.bemps.r10}{0.290}
\setnum{ecost.octmnist.bemps.r25}{0.426}
\setnum{ecost.octmnist.dusal.r10}{0.294}
\setnum{ecost.octmnist.dusal.r25}{0.418}
\setnum{ecost.octmnist.wce.r10}{0.294}
\setnum{ecost.octmnist.wce.r25}{0.416}
\setnum{ecost.pneumoniamnist.bemps.r10}{0.196}
\setnum{ecost.pneumoniamnist.bemps.r25}{0.221}
\setnum{ecost.pneumoniamnist.dusal.r10}{0.196}
\setnum{ecost.pneumoniamnist.dusal.r25}{0.221}
\setnum{ecost.pneumoniamnist.wce.r10}{0.209}
\setnum{ecost.pneumoniamnist.wce.r25}{0.227}
\setnum{ecost.retinamnist.bemps.r10}{0.919}
\setnum{ecost.retinamnist.bemps.r25}{1.480}
\setnum{ecost.retinamnist.dusal.r10}{0.901}
\setnum{ecost.retinamnist.dusal.r25}{1.467}
\setnum{ecost.retinamnist.wce.r10}{0.700}
\setnum{ecost.retinamnist.wce.r25}{1.057}
\setnum{ecost.ade.bemps.r10}{0.460}
\setnum{ecost.ade.bemps.r25}{0.745}
\setnum{ecost.ade.dusal.r10}{0.386}
\setnum{ecost.ade.dusal.r25}{0.536}
\setnum{ecost.ade.wce.r10}{0.397}
\setnum{ecost.ade.wce.r25}{0.647}
\setnum{ecost.medabstracts.bemps.r10}{0.388}
\setnum{ecost.medabstracts.bemps.r25}{0.584}
\setnum{ecost.medabstracts.dusal.r10}{0.371}
\setnum{ecost.medabstracts.dusal.r25}{0.563}
\setnum{ecost.medabstracts.wce.r10}{0.330}
\setnum{ecost.medabstracts.wce.r25}{0.494}

\setnum{typi.dermamnist.nseeds}{10}
\setnum{typi.dermamnist.auroc}{0.869}
\setnum{typi.dermamnist.ece}{0.140}
\setnum{typi.dermamnist.brier}{0.449}
\setnum{typi.dermamnist.nll}{1.177}
\setnum{typi.pneumoniamnist.nseeds}{10}
\setnum{typi.pneumoniamnist.auroc}{0.932}
\setnum{typi.pneumoniamnist.ece}{0.135}
\setnum{typi.pneumoniamnist.brier}{0.298}
\setnum{typi.pneumoniamnist.nll}{0.827}
\setnum{typi.retinamnist.nseeds}{5}
\setnum{typi.retinamnist.auroc}{0.668}
\setnum{typi.retinamnist.ece}{0.320}
\setnum{typi.retinamnist.brier}{0.817}
\setnum{typi.retinamnist.nll}{2.392}

\setnum{e5.trueratio}{10}
\setnum{e5.ndomains}{6}
\setnum{e5.pen.dusal}{+0.063}
\setnum{e5.pen.bemps}{+0.026}
\setnum{e5.pen.wce}{+0.032}
\setnum{e5.dermamnist.bemps.oracle}{0.615}
\setnum{e5.dermamnist.bemps.pen}{+0.026}
\setnum{e5.dermamnist.dusal.oracle}{0.600}
\setnum{e5.dermamnist.dusal.pen}{+0.048}
\setnum{e5.dermamnist.wce.oracle}{0.588}
\setnum{e5.dermamnist.wce.pen}{+0.026}
\setnum{e5.octmnist.bemps.oracle}{0.290}
\setnum{e5.octmnist.bemps.pen}{+0.002}
\setnum{e5.octmnist.dusal.oracle}{0.294}
\setnum{e5.octmnist.dusal.pen}{-0.001}
\setnum{e5.octmnist.wce.oracle}{0.294}
\setnum{e5.octmnist.wce.pen}{-0.000}
\setnum{e5.pneumoniamnist.bemps.oracle}{0.196}
\setnum{e5.pneumoniamnist.bemps.pen}{+0.001}
\setnum{e5.pneumoniamnist.dusal.oracle}{0.196}
\setnum{e5.pneumoniamnist.dusal.pen}{+0.001}
\setnum{e5.pneumoniamnist.wce.oracle}{0.209}
\setnum{e5.pneumoniamnist.wce.pen}{-0.004}
\setnum{e5.retinamnist.bemps.oracle}{0.919}
\setnum{e5.retinamnist.bemps.pen}{+0.097}
\setnum{e5.retinamnist.dusal.oracle}{0.901}
\setnum{e5.retinamnist.dusal.pen}{+0.079}
\setnum{e5.retinamnist.wce.oracle}{0.700}
\setnum{e5.retinamnist.wce.pen}{+0.116}
\setnum{e5.ade.bemps.oracle}{0.460}
\setnum{e5.ade.bemps.pen}{+0.024}
\setnum{e5.ade.dusal.oracle}{0.386}
\setnum{e5.ade.dusal.pen}{+0.060}
\setnum{e5.ade.wce.oracle}{0.397}
\setnum{e5.ade.wce.pen}{+0.039}
\setnum{e5.medabstracts.bemps.oracle}{0.388}
\setnum{e5.medabstracts.bemps.pen}{+0.005}
\setnum{e5.medabstracts.dusal.oracle}{0.371}
\setnum{e5.medabstracts.dusal.pen}{+0.023}
\setnum{e5.medabstracts.wce.oracle}{0.330}
\setnum{e5.medabstracts.wce.pen}{+0.013}

\setnum{lowbudget.nseeds}{5}
\setnum{lowbudget.aurocmaxd}{0.007}
\setnum{lowbudget.blood.npts}{10}
\setnum{lowbudget.blood.nwin}{10}
\setnum{lowbudget.blood.aurocmaxd}{0.004}
\setnum{lowbudget.blood.init.meanredpct}{25}
\setnum{lowbudget.blood.batch.meanredpct}{26}
\setnum{lowbudget.derma.npts}{10}
\setnum{lowbudget.derma.nwin}{10}
\setnum{lowbudget.derma.aurocmaxd}{0.007}
\setnum{lowbudget.derma.init.meanredpct}{16}
\setnum{lowbudget.derma.batch.meanredpct}{15}
\setnum{lowbudget.blood.init.30.eceb}{0.142}
\setnum{lowbudget.blood.init.30.eced}{0.101}
\setnum{lowbudget.blood.init.30.ecered}{29}
\setnum{lowbudget.blood.init.30.aub}{0.900}
\setnum{lowbudget.blood.init.30.aud}{0.897}
\setnum{lowbudget.blood.init.60.eceb}{0.103}
\setnum{lowbudget.blood.init.60.eced}{0.077}
\setnum{lowbudget.blood.init.60.ecered}{25}
\setnum{lowbudget.blood.init.60.aub}{0.923}
\setnum{lowbudget.blood.init.60.aud}{0.922}
\setnum{lowbudget.blood.init.120.eceb}{0.067}
\setnum{lowbudget.blood.init.120.eced}{0.051}
\setnum{lowbudget.blood.init.120.ecered}{23}
\setnum{lowbudget.blood.init.120.aub}{0.946}
\setnum{lowbudget.blood.init.120.aud}{0.947}
\setnum{lowbudget.blood.init.240.eceb}{0.044}
\setnum{lowbudget.blood.init.240.eced}{0.034}
\setnum{lowbudget.blood.init.240.ecered}{22}
\setnum{lowbudget.blood.init.240.aub}{0.966}
\setnum{lowbudget.blood.init.240.aud}{0.965}
\setnum{lowbudget.blood.init.480.eceb}{0.040}
\setnum{lowbudget.blood.init.480.eced}{0.029}
\setnum{lowbudget.blood.init.480.ecered}{27}
\setnum{lowbudget.blood.init.480.aub}{0.975}
\setnum{lowbudget.blood.init.480.aud}{0.974}
\setnum{lowbudget.derma.init.160.eceb}{0.162}
\setnum{lowbudget.derma.init.160.eced}{0.131}
\setnum{lowbudget.derma.init.160.ecered}{19}
\setnum{lowbudget.derma.init.160.aub}{0.824}
\setnum{lowbudget.derma.init.160.aud}{0.824}
\setnum{lowbudget.derma.init.240.eceb}{0.156}
\setnum{lowbudget.derma.init.240.eced}{0.134}
\setnum{lowbudget.derma.init.240.ecered}{14}
\setnum{lowbudget.derma.init.240.aub}{0.834}
\setnum{lowbudget.derma.init.240.aud}{0.829}
\setnum{lowbudget.derma.init.360.eceb}{0.154}
\setnum{lowbudget.derma.init.360.eced}{0.132}
\setnum{lowbudget.derma.init.360.ecered}{14}
\setnum{lowbudget.derma.init.360.aub}{0.856}
\setnum{lowbudget.derma.init.360.aud}{0.852}
\setnum{lowbudget.derma.init.540.eceb}{0.163}
\setnum{lowbudget.derma.init.540.eced}{0.138}
\setnum{lowbudget.derma.init.540.ecered}{15}
\setnum{lowbudget.derma.init.540.aub}{0.866}
\setnum{lowbudget.derma.init.540.aud}{0.863}
\setnum{lowbudget.derma.init.800.eceb}{0.156}
\setnum{lowbudget.derma.init.800.eced}{0.128}
\setnum{lowbudget.derma.init.800.ecered}{18}
\setnum{lowbudget.derma.init.800.aub}{0.883}
\setnum{lowbudget.derma.init.800.aud}{0.877}
\setnum{lowbudget.blood.batch.10.eceb}{0.089}
\setnum{lowbudget.blood.batch.10.eced}{0.077}
\setnum{lowbudget.blood.batch.10.ecered}{14}
\setnum{lowbudget.blood.batch.10.aub}{0.924}
\setnum{lowbudget.blood.batch.10.aud}{0.922}
\setnum{lowbudget.blood.batch.20.eceb}{0.101}
\setnum{lowbudget.blood.batch.20.eced}{0.077}
\setnum{lowbudget.blood.batch.20.ecered}{23}
\setnum{lowbudget.blood.batch.20.aub}{0.921}
\setnum{lowbudget.blood.batch.20.aud}{0.920}
\setnum{lowbudget.blood.batch.40.eceb}{0.103}
\setnum{lowbudget.blood.batch.40.eced}{0.077}
\setnum{lowbudget.blood.batch.40.ecered}{25}
\setnum{lowbudget.blood.batch.40.aub}{0.923}
\setnum{lowbudget.blood.batch.40.aud}{0.922}
\setnum{lowbudget.blood.batch.80.eceb}{0.088}
\setnum{lowbudget.blood.batch.80.eced}{0.064}
\setnum{lowbudget.blood.batch.80.ecered}{27}
\setnum{lowbudget.blood.batch.80.aub}{0.925}
\setnum{lowbudget.blood.batch.80.aud}{0.925}
\setnum{lowbudget.blood.batch.160.eceb}{0.141}
\setnum{lowbudget.blood.batch.160.eced}{0.087}
\setnum{lowbudget.blood.batch.160.ecered}{38}
\setnum{lowbudget.blood.batch.160.aub}{0.904}
\setnum{lowbudget.blood.batch.160.aud}{0.908}
\setnum{lowbudget.derma.batch.20.eceb}{0.143}
\setnum{lowbudget.derma.batch.20.eced}{0.121}
\setnum{lowbudget.derma.batch.20.ecered}{15}
\setnum{lowbudget.derma.batch.20.aub}{0.832}
\setnum{lowbudget.derma.batch.20.aud}{0.826}
\setnum{lowbudget.derma.batch.40.eceb}{0.150}
\setnum{lowbudget.derma.batch.40.eced}{0.121}
\setnum{lowbudget.derma.batch.40.ecered}{20}
\setnum{lowbudget.derma.batch.40.aub}{0.830}
\setnum{lowbudget.derma.batch.40.aud}{0.833}
\setnum{lowbudget.derma.batch.80.eceb}{0.156}
\setnum{lowbudget.derma.batch.80.eced}{0.134}
\setnum{lowbudget.derma.batch.80.ecered}{14}
\setnum{lowbudget.derma.batch.80.aub}{0.834}
\setnum{lowbudget.derma.batch.80.aud}{0.829}
\setnum{lowbudget.derma.batch.160.eceb}{0.158}
\setnum{lowbudget.derma.batch.160.eced}{0.135}
\setnum{lowbudget.derma.batch.160.ecered}{14}
\setnum{lowbudget.derma.batch.160.aub}{0.833}
\setnum{lowbudget.derma.batch.160.aud}{0.827}
\setnum{lowbudget.derma.batch.320.eceb}{0.188}
\setnum{lowbudget.derma.batch.320.eced}{0.165}
\setnum{lowbudget.derma.batch.320.ecered}{12}
\setnum{lowbudget.derma.batch.320.aub}{0.822}
\setnum{lowbudget.derma.batch.320.aud}{0.819}

\setnum{la.pathmnist.dace.ece}{0.047}
\setnum{la.pathmnist.dabl.ece}{0.032}
\setnum{la.pathmnist.dadl.ece}{0.037}
\setnum{la.pathmnist.dafocal.ece}{0.026}
\setnum{la.pathmnist.dals.ece}{0.072}
\setnum{la.pathmnist.uwf1.ece}{0.031}
\setnum{la.pathmnist.uwf2.ece}{0.032}
\setnum{la.pathmnist.dar.ece}{0.212}
\setnum{la.octmnist.dace.ece}{0.188}
\setnum{la.octmnist.dabl.ece}{0.166}
\setnum{la.octmnist.dadl.ece}{0.169}
\setnum{la.octmnist.dafocal.ece}{0.161}
\setnum{la.octmnist.dals.ece}{0.127}
\setnum{la.octmnist.uwf1.ece}{0.151}
\setnum{la.octmnist.uwf2.ece}{0.142}
\setnum{la.octmnist.dar.ece}{0.129}
\setnum{la.dermamnist.dace.ece}{0.123}
\setnum{la.dermamnist.dabl.ece}{0.099}
\setnum{la.dermamnist.dadl.ece}{0.103}
\setnum{la.dermamnist.dafocal.ece}{0.064}
\setnum{la.dermamnist.dals.ece}{0.042}
\setnum{la.dermamnist.uwf1.ece}{0.086}
\setnum{la.dermamnist.uwf2.ece}{0.104}
\setnum{la.dermamnist.dar.ece}{0.068}
\setnum{la.bloodmnist.dace.ece}{0.016}
\setnum{la.bloodmnist.dabl.ece}{0.013}
\setnum{la.bloodmnist.dadl.ece}{0.014}
\setnum{la.bloodmnist.dafocal.ece}{0.031}
\setnum{la.bloodmnist.dals.ece}{0.110}
\setnum{la.bloodmnist.uwf1.ece}{0.037}
\setnum{la.bloodmnist.uwf2.ece}{0.032}
\setnum{la.bloodmnist.dar.ece}{0.307}
\setnum{la.retinamnist.dace.ece}{0.326}
\setnum{la.retinamnist.dabl.ece}{0.314}
\setnum{la.retinamnist.dadl.ece}{0.314}
\setnum{la.retinamnist.dafocal.ece}{0.252}
\setnum{la.retinamnist.dals.ece}{0.204}
\setnum{la.retinamnist.uwf1.ece}{0.267}
\setnum{la.retinamnist.uwf2.ece}{0.292}
\setnum{la.retinamnist.dar.ece}{0.109}
\setnum{la.medabstracts.dace.ece}{0.235}
\setnum{la.medabstracts.dabl.ece}{0.205}
\setnum{la.medabstracts.dadl.ece}{0.207}
\setnum{la.medabstracts.dafocal.ece}{0.146}
\setnum{la.medabstracts.dals.ece}{0.154}
\setnum{la.medabstracts.uwf1.ece}{0.154}
\setnum{la.medabstracts.uwf2.ece}{0.194}
\setnum{la.medabstracts.dar.ece}{0.113}
\setnum{la.pneumoniamnist.dace.ece}{0.108}
\setnum{la.pneumoniamnist.dabl.ece}{0.105}
\setnum{la.pneumoniamnist.dadl.ece}{0.105}
\setnum{la.pneumoniamnist.dafocal.ece}{0.090}
\setnum{la.pneumoniamnist.dals.ece}{0.059}
\setnum{la.pneumoniamnist.uwf1.ece}{0.078}
\setnum{la.pneumoniamnist.uwf2.ece}{0.063}
\setnum{la.pneumoniamnist.dar.ece}{0.151}
\setnum{la.isic2020.dace.ece}{0.017}
\setnum{la.isic2020.dabl.ece}{0.009}
\setnum{la.isic2020.dadl.ece}{0.009}
\setnum{la.isic2020.dafocal.ece}{0.009}
\setnum{la.isic2020.dals.ece}{0.038}
\setnum{la.isic2020.uwf1.ece}{0.009}
\setnum{la.isic2020.uwf2.ece}{0.006}
\setnum{la.isic2020.dar.ece}{0.066}
\setnum{la.ade.dace.ece}{0.067}
\setnum{la.ade.dabl.ece}{0.038}
\setnum{la.ade.dadl.ece}{0.042}
\setnum{la.ade.dafocal.ece}{0.026}
\setnum{la.ade.dals.ece}{0.021}
\setnum{la.ade.uwf1.ece}{0.024}
\setnum{la.ade.uwf2.ece}{0.046}
\setnum{la.ade.dar.ece}{0.060}
\setnum{la.breastmnist.dace.ece}{0.103}
\setnum{la.breastmnist.dabl.ece}{0.105}
\setnum{la.breastmnist.dadl.ece}{0.111}
\setnum{la.breastmnist.dafocal.ece}{0.073}
\setnum{la.breastmnist.dals.ece}{0.063}
\setnum{la.breastmnist.uwf1.ece}{0.086}
\setnum{la.breastmnist.uwf2.ece}{0.067}
\setnum{la.breastmnist.dar.ece}{0.072}
\setnum{la.pathmnist.dace.sevrec}{0.949}
\setnum{la.pathmnist.dabl.sevrec}{0.955}
\setnum{la.pathmnist.dadl.sevrec}{0.954}
\setnum{la.pathmnist.dafocal.sevrec}{0.968}
\setnum{la.pathmnist.dals.sevrec}{0.962}
\setnum{la.pathmnist.uwf1.sevrec}{0.964}
\setnum{la.pathmnist.uwf2.sevrec}{0.961}
\setnum{la.pathmnist.dar.sevrec}{0.952}
\setnum{la.octmnist.dace.sevrec}{0.980}
\setnum{la.octmnist.dabl.sevrec}{0.985}
\setnum{la.octmnist.dadl.sevrec}{0.985}
\setnum{la.octmnist.dafocal.sevrec}{0.981}
\setnum{la.octmnist.dals.sevrec}{0.983}
\setnum{la.octmnist.uwf1.sevrec}{0.981}
\setnum{la.octmnist.uwf2.sevrec}{0.980}
\setnum{la.octmnist.dar.sevrec}{0.981}
\setnum{la.dermamnist.dace.sevrec}{0.790}
\setnum{la.dermamnist.dabl.sevrec}{0.805}
\setnum{la.dermamnist.dadl.sevrec}{0.799}
\setnum{la.dermamnist.dafocal.sevrec}{0.866}
\setnum{la.dermamnist.dals.sevrec}{0.829}
\setnum{la.dermamnist.uwf1.sevrec}{0.824}
\setnum{la.dermamnist.uwf2.sevrec}{0.778}
\setnum{la.dermamnist.dar.sevrec}{0.817}
\setnum{la.bloodmnist.dace.sevrec}{0.959}
\setnum{la.bloodmnist.dabl.sevrec}{0.961}
\setnum{la.bloodmnist.dadl.sevrec}{0.959}
\setnum{la.bloodmnist.dafocal.sevrec}{0.972}
\setnum{la.bloodmnist.dals.sevrec}{0.967}
\setnum{la.bloodmnist.uwf1.sevrec}{0.963}
\setnum{la.bloodmnist.uwf2.sevrec}{0.952}
\setnum{la.bloodmnist.dar.sevrec}{0.966}
\setnum{la.retinamnist.dace.sevrec}{0.780}
\setnum{la.retinamnist.dabl.sevrec}{0.817}
\setnum{la.retinamnist.dadl.sevrec}{0.782}
\setnum{la.retinamnist.dafocal.sevrec}{0.823}
\setnum{la.retinamnist.dals.sevrec}{0.863}
\setnum{la.retinamnist.uwf1.sevrec}{0.784}
\setnum{la.retinamnist.uwf2.sevrec}{0.783}
\setnum{la.retinamnist.dar.sevrec}{0.917}
\setnum{la.medabstracts.dace.sevrec}{0.864}
\setnum{la.medabstracts.dabl.sevrec}{0.885}
\setnum{la.medabstracts.dadl.sevrec}{0.880}
\setnum{la.medabstracts.dafocal.sevrec}{0.911}
\setnum{la.medabstracts.dals.sevrec}{0.910}
\setnum{la.medabstracts.uwf1.sevrec}{0.883}
\setnum{la.medabstracts.uwf2.sevrec}{0.834}
\setnum{la.medabstracts.dar.sevrec}{0.941}

\setnum{costdec.corr}{-0.91}
\setnum{costdec.mdeu.r1}{-0.000}
\setnum{costdec.mdeu.r2}{-0.001}
\setnum{costdec.mdeu.r5}{-0.014}
\setnum{costdec.mdeu.r10}{-0.041}
\setnum{costdec.mdeu.r25}{-0.126}
\setnum{costdec.nge.r1}{6}
\setnum{costdec.nge.r2}{6}
\setnum{costdec.nge.r5}{4}
\setnum{costdec.nge.r10}{3}
\setnum{costdec.nge.r25}{4}
\setnum{costdec.pneu.r1}{-0.001}
\setnum{costdec.pneu.r2}{+0.013}
\setnum{costdec.pneu.r5}{+0.020}
\setnum{costdec.pneu.r10}{+0.019}
\setnum{costdec.pneu.r25}{+0.029}
\setnum{costdec.isicsr.r10}{-0.028}
\setnum{costdec.isicsr.r25}{-0.152}

\setnum{hf.nseeds}{10}
\setnum{hf.hard.nruns}{400}
\setnum{hf.soft.nruns}{100}
\setnum{hf.ade.reference.A}{0.025590\pm0.003049}
\setnum{hf.ade.realized.A}{0.081421\pm0.004177}
\setnum{hf.ade.reference.B}{0.025150\pm0.002867}
\setnum{hf.ade.realized.B}{0.080639\pm0.003694}
\setnum{hf.ade.reference.C}{0.020337\pm0.001784}
\setnum{hf.ade.realized.C}{0.075141\pm0.003956}
\setnum{hf.ade.reference.D}{0.022295\pm0.003943}
\setnum{hf.ade.realized.D}{0.076277\pm0.005371}
\setnum{hf.ade.reference.S}{0.024681\pm0.002638}
\setnum{hf.ade.realized.S}{0.080476\pm0.003309}
\setnum{hf.bloodmnist.reference.A}{0.030006\pm0.001599}
\setnum{hf.bloodmnist.realized.A}{0.039071\pm0.001170}
\setnum{hf.bloodmnist.reference.B}{0.030008\pm0.001408}
\setnum{hf.bloodmnist.realized.B}{0.038870\pm0.000786}
\setnum{hf.bloodmnist.reference.C}{0.029610\pm0.001377}
\setnum{hf.bloodmnist.realized.C}{0.038391\pm0.001114}
\setnum{hf.bloodmnist.reference.D}{0.029383\pm0.001576}
\setnum{hf.bloodmnist.realized.D}{0.038283\pm0.001428}
\setnum{hf.bloodmnist.reference.S}{0.030361\pm0.001484}
\setnum{hf.bloodmnist.realized.S}{0.038966\pm0.000943}
\setnum{hf.breastmnist.reference.A}{0.152769\pm0.091319}
\setnum{hf.breastmnist.realized.A}{0.110188\pm0.005824}
\setnum{hf.breastmnist.reference.B}{0.149493\pm0.093213}
\setnum{hf.breastmnist.realized.B}{0.109226\pm0.004056}
\setnum{hf.breastmnist.reference.C}{0.160734\pm0.115269}
\setnum{hf.breastmnist.realized.C}{0.110949\pm0.005018}
\setnum{hf.breastmnist.reference.D}{0.160177\pm0.108589}
\setnum{hf.breastmnist.realized.D}{0.111474\pm0.004941}
\setnum{hf.breastmnist.reference.S}{0.148982\pm0.095641}
\setnum{hf.breastmnist.realized.S}{0.107440\pm0.005025}
\setnum{hf.dermamnist.reference.A}{0.046186\pm0.001291}
\setnum{hf.dermamnist.realized.A}{0.074503\pm0.002473}
\setnum{hf.dermamnist.reference.B}{0.048015\pm0.001834}
\setnum{hf.dermamnist.realized.B}{0.075388\pm0.002738}
\setnum{hf.dermamnist.reference.C}{0.047126\pm0.002720}
\setnum{hf.dermamnist.realized.C}{0.073755\pm0.003502}
\setnum{hf.dermamnist.reference.D}{0.047049\pm0.002232}
\setnum{hf.dermamnist.realized.D}{0.074092\pm0.003069}
\setnum{hf.dermamnist.reference.S}{0.047647\pm0.002065}
\setnum{hf.dermamnist.realized.S}{0.075246\pm0.001999}
\setnum{hf.isic2020.reference.A}{0.012680\pm0.001177}
\setnum{hf.isic2020.realized.A}{0.021928\pm0.000621}
\setnum{hf.isic2020.reference.B}{0.012491\pm0.001023}
\setnum{hf.isic2020.realized.B}{0.021930\pm0.000542}
\setnum{hf.isic2020.reference.C}{0.014269\pm0.001087}
\setnum{hf.isic2020.realized.C}{0.022951\pm0.000673}
\setnum{hf.isic2020.reference.D}{0.013863\pm0.001009}
\setnum{hf.isic2020.realized.D}{0.022882\pm0.000534}
\setnum{hf.isic2020.reference.S}{0.012666\pm0.001090}
\setnum{hf.isic2020.realized.S}{0.022032\pm0.000514}
\setnum{hf.medabstracts.reference.A}{0.016714\pm0.002696}
\setnum{hf.medabstracts.realized.A}{0.083637\pm0.003222}
\setnum{hf.medabstracts.reference.B}{0.017231\pm0.002248}
\setnum{hf.medabstracts.realized.B}{0.083903\pm0.002594}
\setnum{hf.medabstracts.reference.C}{0.014996\pm0.001690}
\setnum{hf.medabstracts.realized.C}{0.082269\pm0.002521}
\setnum{hf.medabstracts.reference.D}{0.014978\pm0.001287}
\setnum{hf.medabstracts.realized.D}{0.081470\pm0.001819}
\setnum{hf.medabstracts.reference.S}{0.016961\pm0.002107}
\setnum{hf.medabstracts.realized.S}{0.085106\pm0.004116}
\setnum{hf.octmnist.reference.A}{0.109581\pm0.005486}
\setnum{hf.octmnist.realized.A}{0.127636\pm0.006221}
\setnum{hf.octmnist.reference.B}{0.108214\pm0.004005}
\setnum{hf.octmnist.realized.B}{0.126392\pm0.006921}
\setnum{hf.octmnist.reference.C}{0.107145\pm0.003836}
\setnum{hf.octmnist.realized.C}{0.127360\pm0.006969}
\setnum{hf.octmnist.reference.D}{0.103641\pm0.004714}
\setnum{hf.octmnist.realized.D}{0.127117\pm0.008246}
\setnum{hf.octmnist.reference.S}{0.110059\pm0.007053}
\setnum{hf.octmnist.realized.S}{0.126593\pm0.007658}
\setnum{hf.pathmnist.reference.A}{0.037258\pm0.001462}
\setnum{hf.pathmnist.realized.A}{0.042662\pm0.001457}
\setnum{hf.pathmnist.reference.B}{0.037719\pm0.001991}
\setnum{hf.pathmnist.realized.B}{0.042672\pm0.001883}
\setnum{hf.pathmnist.reference.C}{0.036033\pm0.002626}
\setnum{hf.pathmnist.realized.C}{0.041304\pm0.002216}
\setnum{hf.pathmnist.reference.D}{0.036526\pm0.003290}
\setnum{hf.pathmnist.realized.D}{0.041674\pm0.002619}
\setnum{hf.pathmnist.reference.S}{0.037216\pm0.001780}
\setnum{hf.pathmnist.realized.S}{0.042427\pm0.001495}
\setnum{hf.pneumoniamnist.reference.A}{0.017522\pm0.001482}
\setnum{hf.pneumoniamnist.realized.A}{0.041175\pm0.000776}
\setnum{hf.pneumoniamnist.reference.B}{0.017962\pm0.001426}
\setnum{hf.pneumoniamnist.realized.B}{0.041720\pm0.001517}
\setnum{hf.pneumoniamnist.reference.C}{0.017465\pm0.002512}
\setnum{hf.pneumoniamnist.realized.C}{0.040554\pm0.001473}
\setnum{hf.pneumoniamnist.reference.D}{0.016769\pm0.002719}
\setnum{hf.pneumoniamnist.realized.D}{0.041070\pm0.001673}
\setnum{hf.pneumoniamnist.reference.S}{0.018486\pm0.002150}
\setnum{hf.pneumoniamnist.realized.S}{0.040808\pm0.001563}
\setnum{hf.retinamnist.reference.A}{0.057042\pm0.005304}
\setnum{hf.retinamnist.realized.A}{0.154980\pm0.003600}
\setnum{hf.retinamnist.reference.B}{0.056113\pm0.006554}
\setnum{hf.retinamnist.realized.B}{0.156919\pm0.004694}
\setnum{hf.retinamnist.reference.C}{0.054610\pm0.003722}
\setnum{hf.retinamnist.realized.C}{0.156743\pm0.003490}
\setnum{hf.retinamnist.reference.D}{0.055243\pm0.005875}
\setnum{hf.retinamnist.realized.D}{0.156460\pm0.004639}
\setnum{hf.retinamnist.reference.S}{0.056384\pm0.005589}
\setnum{hf.retinamnist.realized.S}{0.153736\pm0.004315}

\setnum{rfull.npairs}{20}
\setnum{rfull.hard.r4.bemps}{0.050384}
\setnum{rfull.hard.r4.dusal}{0.049693}
\setnum{rfull.hard.r4.delta}{-0.000691}
\setnum{rfull.hard.r4.cilow}{-0.001415}
\setnum{rfull.hard.r4.cihigh}{0.000106}
\setnum{rfull.hard.r4.relative}{1.37\%}
\setnum{rfull.hard.r4.favorable}{14/20}
\setnum{rfull.hard.r4.rawp}{0.0488}
\setnum{rfull.hard.r4.holmp}{0.0975}
\setnum{rfull.hard.r9.bemps}{0.025249}
\setnum{rfull.hard.r9.dusal}{0.024896}
\setnum{rfull.hard.r9.delta}{-0.000353}
\setnum{rfull.hard.r9.cilow}{-0.000789}
\setnum{rfull.hard.r9.cihigh}{0.000092}
\setnum{rfull.hard.r9.relative}{1.40\%}
\setnum{rfull.hard.r9.favorable}{13/20}
\setnum{rfull.hard.r9.rawp}{0.0722}
\setnum{rfull.hard.r9.holmp}{0.0975}
\setnum{rfull.soft.r4.bemps}{0.050384}
\setnum{rfull.soft.r4.dusal}{0.049515}
\setnum{rfull.soft.r4.delta}{-0.000868}
\setnum{rfull.soft.r4.cilow}{-0.001747}
\setnum{rfull.soft.r4.cihigh}{-0.000040}
\setnum{rfull.soft.r4.relative}{1.72\%}
\setnum{rfull.soft.r4.favorable}{13/20}
\setnum{rfull.soft.r4.rawp}{0.0344}
\setnum{rfull.soft.r4.holmp}{0.0688}
\setnum{rfull.soft.r9.bemps}{0.025249}
\setnum{rfull.soft.r9.dusal}{0.024935}
\setnum{rfull.soft.r9.delta}{-0.000314}
\setnum{rfull.soft.r9.cilow}{-0.000636}
\setnum{rfull.soft.r9.cihigh}{0.000016}
\setnum{rfull.soft.r9.relative}{1.24\%}
\setnum{rfull.soft.r9.favorable}{14/20}
\setnum{rfull.soft.r9.rawp}{0.0430}
\setnum{rfull.soft.r9.holmp}{0.0688}

\setnum{uf.overall.bemps.rho}{0.194}
\setnum{uf.overall.hard.rho}{0.210}
\setnum{uf.overall.soft.rho}{0.217}
\setnum{uf.breast.bemps.finite.rho}{0.407}
\setnum{uf.breast.bemps.finite.top}{0.50}
\setnum{uf.breast.bemps.finite.pct}{0.750}
\setnum{uf.breast.bemps.onestep.rho}{0.038}
\setnum{uf.breast.bemps.onestep.top}{0.35}
\setnum{uf.breast.bemps.onestep.pct}{0.344}
\setnum{uf.breast.hard.finite.rho}{0.385}
\setnum{uf.breast.hard.finite.top}{0.50}
\setnum{uf.breast.hard.finite.pct}{0.734}
\setnum{uf.breast.hard.onestep.rho}{0.036}
\setnum{uf.breast.hard.onestep.top}{0.40}
\setnum{uf.breast.hard.onestep.pct}{0.359}
\setnum{uf.breast.soft.finite.rho}{0.387}
\setnum{uf.breast.soft.finite.top}{0.50}
\setnum{uf.breast.soft.finite.pct}{0.719}
\setnum{uf.breast.soft.onestep.rho}{0.050}
\setnum{uf.breast.soft.onestep.top}{0.35}
\setnum{uf.breast.soft.onestep.pct}{0.375}
\setnum{uf.retina.bemps.finite.rho}{0.064}
\setnum{uf.retina.bemps.finite.top}{0.35}
\setnum{uf.retina.bemps.finite.pct}{0.422}
\setnum{uf.retina.bemps.onestep.rho}{0.189}
\setnum{uf.retina.bemps.onestep.top}{0.40}
\setnum{uf.retina.bemps.onestep.pct}{0.656}
\setnum{uf.retina.hard.finite.rho}{0.069}
\setnum{uf.retina.hard.finite.top}{0.30}
\setnum{uf.retina.hard.finite.pct}{0.484}
\setnum{uf.retina.hard.onestep.rho}{0.208}
\setnum{uf.retina.hard.onestep.top}{0.30}
\setnum{uf.retina.hard.onestep.pct}{0.797}
\setnum{uf.retina.soft.finite.rho}{0.074}
\setnum{uf.retina.soft.finite.top}{0.40}
\setnum{uf.retina.soft.finite.pct}{0.391}
\setnum{uf.retina.soft.onestep.rho}{0.180}
\setnum{uf.retina.soft.onestep.top}{0.35}
\setnum{uf.retina.soft.onestep.pct}{0.688}
\setnum{uf.ade.bemps.finite.rho}{0.241}
\setnum{uf.ade.bemps.finite.top}{0.45}
\setnum{uf.ade.bemps.finite.pct}{0.813}
\setnum{uf.ade.bemps.onestep.rho}{0.157}
\setnum{uf.ade.bemps.onestep.top}{0.30}
\setnum{uf.ade.bemps.onestep.pct}{0.594}
\setnum{uf.ade.hard.finite.rho}{0.245}
\setnum{uf.ade.hard.finite.top}{0.45}
\setnum{uf.ade.hard.finite.pct}{0.813}
\setnum{uf.ade.hard.onestep.rho}{0.157}
\setnum{uf.ade.hard.onestep.top}{0.30}
\setnum{uf.ade.hard.onestep.pct}{0.594}
\setnum{uf.ade.soft.finite.rho}{0.243}
\setnum{uf.ade.soft.finite.top}{0.45}
\setnum{uf.ade.soft.finite.pct}{0.813}
\setnum{uf.ade.soft.onestep.rho}{0.153}
\setnum{uf.ade.soft.onestep.top}{0.30}
\setnum{uf.ade.soft.onestep.pct}{0.594}

\setnum{exact.e0.repeats}{1,000}
\setnum{exact.e0.maxerr}{7.65\times10^{-16}}
\setnum{exact.mc.repeats}{10,000}
\setnum{exact.e0e4.units}{1{,}000+4\times10{,}000+2\times100}
\setnum{exact.sequential.seeds}{100}
\setnum{exact.extension.rows}{1,800}
\setnum{exact.e6.rows}{800}
\setnum{exact.e1.bemps.scores}{0.0016/0.0121}
\setnum{exact.e1.hard.scores}{0.0216/0.0121}
\setnum{exact.e1.nuisance.score}{0.0121}
\setnum{exact.e1.modules.actionable}{50}
\setnum{exact.e1.hard.actionable}{50/50}
\setnum{exact.e1.bemps.actionable}{0/50}
\setnum{exact.e1.hard.finalregret}{0}
\setnum{exact.e1.bemps.finalregret}{1}
\setnum{exact.e2.bemps.scores}{0.0049/0.0049}
\setnum{exact.e2.hard.scores}{0.0399/0.0161}
\setnum{exact.e4.hard.scores}{0.0001/0.0001}
\setnum{exact.e4.soft.scores}{0.000629/0.000100}
\setnum{exact.e4.soft.cumregret}{1.446}
\setnum{exact.e4.bemps.cumregret}{1.870}
\setnum{exact.e4.reductionpct}{22.7}
\setnum{exact.e6.div.coverage}{4/4}
\setnum{exact.e6.scalar.coverage}{1/4}
\setnum{exact.e6.groups}{4}
\setnum{exact.e6.div.regret}{0}
\setnum{exact.e6.scalar.regret}{0.75}
\setnum{exact.e0e4.audit.sha}{85e8e95d0dfb0c91}
\setnum{exact.extension.audit.sha}{362c0cbaec6522a1}
\setnum{conf.family}{6}
\setnum{conf.alpha}{0.05}
\setnum{conf.supported}{0}
\setnum{conf.nartifacts}{720}
\setnum{conf.nimmutable}{3600}
\setnum{conf.audit.sha}{661fcff701602e27}
\setnum{conf.manifest.sha}{7404a84271572668}
\setnum{conf.index.sha}{b2613801a28f4ac5}
\setnum{conf.commit}{72d0a96}
\setnum{conf.fingerprint}{9ecb25c0e508a12b}
\setnum{conf.launcher.sha}{dfc1ff6fd57d073c}
\setnum{conf.selection.sha}{44c7bebf645dd1da}
\setnum{conf.frozen}{2026-09-04}
\setnum{conf.seeds}{100--179}
\setnum{conf.boot}{100,000}
\setnum{conf.ade.hard.bemps}{0.136882}
\setnum{conf.ade.hard.dusal}{0.136276}
\setnum{conf.ade.hard.delta}{-0.000606}
\setnum{conf.ade.hard.relchg}{-0.44\%}
\setnum{conf.ade.hard.favorable}{43/80}
\setnum{conf.ade.hard.cilow}{-0.001684}
\setnum{conf.ade.hard.cihigh}{+0.000415}
\setnum{conf.ade.hard.relcilow}{-1.23\%}
\setnum{conf.ade.hard.relcihigh}{+0.30\%}
\setnum{conf.ade.hard.rawp}{0.228}
\setnum{conf.ade.hard.holmp}{1.000}
\setnum{conf.ade.hard.ratio}{1.5}
\setnum{conf.ade.hard.threshold}{0.4}
\setnum{conf.npairs}{80}
\setnum{conf.ade.soft.bemps}{0.136882}
\setnum{conf.ade.soft.dusal}{0.135917}
\setnum{conf.ade.soft.delta}{-0.000965}
\setnum{conf.ade.soft.relchg}{-0.71\%}
\setnum{conf.ade.soft.favorable}{45/80}
\setnum{conf.ade.soft.cilow}{-0.002076}
\setnum{conf.ade.soft.cihigh}{+0.000156}
\setnum{conf.ade.soft.relcilow}{-1.52\%}
\setnum{conf.ade.soft.relcihigh}{+0.11\%}
\setnum{conf.ade.soft.rawp}{0.040}
\setnum{conf.ade.soft.holmp}{0.239}
\setnum{conf.ade.soft.ratio}{1.5}
\setnum{conf.ade.soft.threshold}{0.4}
\setnum{conf.breast.hard.bemps}{0.186518}
\setnum{conf.breast.hard.dusal}{0.186733}
\setnum{conf.breast.hard.delta}{+0.000215}
\setnum{conf.breast.hard.relchg}{+0.12\%}
\setnum{conf.breast.hard.favorable}{39/80}
\setnum{conf.breast.hard.cilow}{-0.002784}
\setnum{conf.breast.hard.cihigh}{+0.003190}
\setnum{conf.breast.hard.relcilow}{-1.49\%}
\setnum{conf.breast.hard.relcihigh}{+1.71\%}
\setnum{conf.breast.hard.rawp}{0.623}
\setnum{conf.breast.hard.holmp}{1.000}
\setnum{conf.breast.hard.ratio}{1.5}
\setnum{conf.breast.hard.threshold}{0.4}
\setnum{conf.breast.soft.bemps}{0.186518}
\setnum{conf.breast.soft.dusal}{0.186164}
\setnum{conf.breast.soft.delta}{-0.000354}
\setnum{conf.breast.soft.relchg}{-0.19\%}
\setnum{conf.breast.soft.favorable}{39/80}
\setnum{conf.breast.soft.cilow}{-0.003434}
\setnum{conf.breast.soft.cihigh}{+0.002638}
\setnum{conf.breast.soft.relcilow}{-1.84\%}
\setnum{conf.breast.soft.relcihigh}{+1.41\%}
\setnum{conf.breast.soft.rawp}{0.490}
\setnum{conf.breast.soft.holmp}{1.000}
\setnum{conf.breast.soft.ratio}{1.5}
\setnum{conf.breast.soft.threshold}{0.4}
\setnum{conf.pneumonia.hard.bemps}{0.024758}
\setnum{conf.pneumonia.hard.dusal}{0.024748}
\setnum{conf.pneumonia.hard.delta}{-0.000010}
\setnum{conf.pneumonia.hard.relchg}{-0.04\%}
\setnum{conf.pneumonia.hard.favorable}{39/80}
\setnum{conf.pneumonia.hard.cilow}{-0.000192}
\setnum{conf.pneumonia.hard.cihigh}{+0.000172}
\setnum{conf.pneumonia.hard.relcilow}{-0.77\%}
\setnum{conf.pneumonia.hard.relcihigh}{+0.69\%}
\setnum{conf.pneumonia.hard.rawp}{0.519}
\setnum{conf.pneumonia.hard.holmp}{1.000}
\setnum{conf.pneumonia.hard.ratio}{9}
\setnum{conf.pneumonia.hard.threshold}{0.1}
\setnum{conf.pneumonia.soft.bemps}{0.024758}
\setnum{conf.pneumonia.soft.dusal}{0.024766}
\setnum{conf.pneumonia.soft.delta}{+0.000009}
\setnum{conf.pneumonia.soft.relchg}{+0.03\%}
\setnum{conf.pneumonia.soft.favorable}{45/80}
\setnum{conf.pneumonia.soft.cilow}{-0.000177}
\setnum{conf.pneumonia.soft.cihigh}{+0.000200}
\setnum{conf.pneumonia.soft.relcilow}{-0.71\%}
\setnum{conf.pneumonia.soft.relcihigh}{+0.81\%}
\setnum{conf.pneumonia.soft.rawp}{0.345}
\setnum{conf.pneumonia.soft.holmp}{1.000}
\setnum{conf.pneumonia.soft.ratio}{9}
\setnum{conf.pneumonia.soft.threshold}{0.1}
\setnum{conf.minholm}{0.239}
\setnum{conf.minrawp}{0.040}
\setnum{disc.ncells}{72}
\setnum{disc.nruns}{2,160}
\setnum{disc.nseeds}{20}
\setnum{disc.nratios}{12}
\setnum{disc.seeds}{60--79}
\setnum{disc.eligible}{72}
\setnum{disc.ucbneg}{3}
\setnum{disc.expectedfp}{3.6}
\setnum{disc.nimmutable}{10800}
\setnum{disc.selection.sha}{44c7bebf645dd1da}
\setnum{disc.testaccessed}{false}
\setnum{disc.breast.sel.ratio}{1.5}
\setnum{disc.breast.sel.threshold}{0.4}
\setnum{disc.breast.sel.method}{Soft}
\setnum{disc.breast.sel.mean}{-0.006332}
\setnum{disc.breast.sel.ucb}{-0.000093}
\setnum{disc.pneumonia.sel.ratio}{9}
\setnum{disc.pneumonia.sel.threshold}{0.1}
\setnum{disc.pneumonia.sel.method}{Hard}
\setnum{disc.pneumonia.sel.mean}{-0.000405}
\setnum{disc.pneumonia.sel.ucb}{-0.000061}
\setnum{disc.ade.sel.ratio}{1.5}
\setnum{disc.ade.sel.threshold}{0.4}
\setnum{disc.ade.sel.method}{Soft}
\setnum{disc.ade.sel.mean}{-0.001399}
\setnum{disc.ade.sel.ucb}{+0.000419}
\setnum{disc.breast.r1.bemps}{0.203953}
\setnum{disc.breast.r1.hard.relchg}{-2.47\%}
\setnum{disc.breast.r1.hard.delta}{-0.005043}
\setnum{disc.breast.r1.hard.favorable}{12/20}
\setnum{disc.breast.r1.hard.ucb}{+0.005386}
\setnum{disc.breast.r1.soft.relchg}{-4.45\%}
\setnum{disc.breast.r1.soft.delta}{-0.009081}
\setnum{disc.breast.r1.soft.favorable}{13/20}
\setnum{disc.breast.r1.soft.ucb}{+0.002009}
\setnum{disc.breast.r1p5.bemps}{0.172500}
\setnum{disc.breast.r1p5.hard.relchg}{-2.96\%}
\setnum{disc.breast.r1p5.hard.delta}{-0.005100}
\setnum{disc.breast.r1p5.hard.favorable}{12/20}
\setnum{disc.breast.r1p5.hard.ucb}{+0.001474}
\setnum{disc.breast.sel.hard.relchg}{-2.96\%}
\setnum{disc.breast.sel.hard.favorable}{12/20}
\setnum{disc.breast.r1p5.soft.relchg}{-3.67\%}
\setnum{disc.breast.r1p5.soft.delta}{-0.006332}
\setnum{disc.breast.r1p5.soft.favorable}{15/20}
\setnum{disc.breast.r1p5.soft.ucb}{-0.000093}
\setnum{disc.breast.sel.soft.relchg}{-3.67\%}
\setnum{disc.breast.sel.soft.favorable}{15/20}
\setnum{disc.breast.r2.bemps}{0.153697}
\setnum{disc.breast.r2.hard.relchg}{+0.01\%}
\setnum{disc.breast.r2.hard.delta}{+0.000011}
\setnum{disc.breast.r2.hard.favorable}{11/20}
\setnum{disc.breast.r2.hard.ucb}{+0.007212}
\setnum{disc.breast.r2.soft.relchg}{-1.24\%}
\setnum{disc.breast.r2.soft.delta}{-0.001902}
\setnum{disc.breast.r2.soft.favorable}{11/20}
\setnum{disc.breast.r2.soft.ucb}{+0.005791}
\setnum{disc.breast.r3.bemps}{0.125684}
\setnum{disc.breast.r3.hard.relchg}{-0.14\%}
\setnum{disc.breast.r3.hard.delta}{-0.000171}
\setnum{disc.breast.r3.hard.favorable}{12/20}
\setnum{disc.breast.r3.hard.ucb}{+0.002927}
\setnum{disc.breast.r3.soft.relchg}{-0.13\%}
\setnum{disc.breast.r3.soft.delta}{-0.000164}
\setnum{disc.breast.r3.soft.favorable}{9/20}
\setnum{disc.breast.r3.soft.ucb}{+0.003006}
\setnum{disc.breast.r4.bemps}{0.107708}
\setnum{disc.breast.r4.hard.relchg}{+1.68\%}
\setnum{disc.breast.r4.hard.delta}{+0.001806}
\setnum{disc.breast.r4.hard.favorable}{10/20}
\setnum{disc.breast.r4.hard.ucb}{+0.006052}
\setnum{disc.breast.r4.soft.relchg}{+0.25\%}
\setnum{disc.breast.r4.soft.delta}{+0.000267}
\setnum{disc.breast.r4.soft.favorable}{8/20}
\setnum{disc.breast.r4.soft.ucb}{+0.003798}
\setnum{disc.breast.r6.bemps}{0.085385}
\setnum{disc.breast.r6.hard.relchg}{-1.40\%}
\setnum{disc.breast.r6.hard.delta}{-0.001193}
\setnum{disc.breast.r6.hard.favorable}{9/20}
\setnum{disc.breast.r6.hard.ucb}{+0.002589}
\setnum{disc.breast.r6.soft.relchg}{+1.02\%}
\setnum{disc.breast.r6.soft.delta}{+0.000869}
\setnum{disc.breast.r6.soft.favorable}{11/20}
\setnum{disc.breast.r6.soft.ucb}{+0.003707}
\setnum{disc.breast.r9.bemps}{0.067735}
\setnum{disc.breast.r9.hard.relchg}{-0.87\%}
\setnum{disc.breast.r9.hard.delta}{-0.000586}
\setnum{disc.breast.r9.hard.favorable}{11/20}
\setnum{disc.breast.r9.hard.ucb}{+0.003329}
\setnum{disc.breast.r9.soft.relchg}{+0.91\%}
\setnum{disc.breast.r9.soft.delta}{+0.000615}
\setnum{disc.breast.r9.soft.favorable}{7/20}
\setnum{disc.breast.r9.soft.ucb}{+0.003516}
\setnum{disc.breast.r13.bemps}{0.055227}
\setnum{disc.breast.r13.hard.relchg}{+1.64\%}
\setnum{disc.breast.r13.hard.delta}{+0.000907}
\setnum{disc.breast.r13.hard.favorable}{7/20}
\setnum{disc.breast.r13.hard.ucb}{+0.004356}
\setnum{disc.breast.r13.soft.relchg}{+2.53\%}
\setnum{disc.breast.r13.soft.delta}{+0.001399}
\setnum{disc.breast.r13.soft.favorable}{9/20}
\setnum{disc.breast.r13.soft.ucb}{+0.004706}
\setnum{disc.breast.r19.bemps}{0.044785}
\setnum{disc.breast.r19.hard.relchg}{+2.11\%}
\setnum{disc.breast.r19.hard.delta}{+0.000946}
\setnum{disc.breast.r19.hard.favorable}{6/20}
\setnum{disc.breast.r19.hard.ucb}{+0.004464}
\setnum{disc.breast.r19.soft.relchg}{+3.30\%}
\setnum{disc.breast.r19.soft.delta}{+0.001477}
\setnum{disc.breast.r19.soft.favorable}{10/20}
\setnum{disc.breast.r19.soft.ucb}{+0.004180}
\setnum{disc.breast.r29.bemps}{0.036290}
\setnum{disc.breast.r29.hard.relchg}{+3.71\%}
\setnum{disc.breast.r29.hard.delta}{+0.001346}
\setnum{disc.breast.r29.hard.favorable}{11/20}
\setnum{disc.breast.r29.hard.ucb}{+0.004711}
\setnum{disc.breast.r29.soft.relchg}{+2.26\%}
\setnum{disc.breast.r29.soft.delta}{+0.000819}
\setnum{disc.breast.r29.soft.favorable}{11/20}
\setnum{disc.breast.r29.soft.ucb}{+0.003103}
\setnum{disc.breast.r49.bemps}{0.027990}
\setnum{disc.breast.r49.hard.relchg}{+3.54\%}
\setnum{disc.breast.r49.hard.delta}{+0.000992}
\setnum{disc.breast.r49.hard.favorable}{11/20}
\setnum{disc.breast.r49.hard.ucb}{+0.003854}
\setnum{disc.breast.r49.soft.relchg}{+9.17\%}
\setnum{disc.breast.r49.soft.delta}{+0.002567}
\setnum{disc.breast.r49.soft.favorable}{7/20}
\setnum{disc.breast.r49.soft.ucb}{+0.005042}
\setnum{disc.breast.r99.bemps}{0.020314}
\setnum{disc.breast.r99.hard.relchg}{+7.72\%}
\setnum{disc.breast.r99.hard.delta}{+0.001569}
\setnum{disc.breast.r99.hard.favorable}{9/20}
\setnum{disc.breast.r99.hard.ucb}{+0.004551}
\setnum{disc.breast.r99.soft.relchg}{+11.29\%}
\setnum{disc.breast.r99.soft.delta}{+0.002294}
\setnum{disc.breast.r99.soft.favorable}{8/20}
\setnum{disc.breast.r99.soft.ucb}{+0.004695}
\setnum{disc.breast.neval}{78}
\setnum{disc.trend.breast.hard.rho}{+0.853}
\setnum{disc.trend.breast.hard.p}{=0.0004}
\setnum{disc.trend.breast.soft.rho}{+0.972}
\setnum{disc.trend.breast.soft.p}{<0.0001}
\setnum{disc.pneumonia.r1.bemps}{0.040878}
\setnum{disc.pneumonia.r1.hard.relchg}{-0.62\%}
\setnum{disc.pneumonia.r1.hard.delta}{-0.000253}
\setnum{disc.pneumonia.r1.hard.favorable}{9/20}
\setnum{disc.pneumonia.r1.hard.ucb}{+0.000525}
\setnum{disc.pneumonia.r1.soft.relchg}{-1.17\%}
\setnum{disc.pneumonia.r1.soft.delta}{-0.000477}
\setnum{disc.pneumonia.r1.soft.favorable}{11/20}
\setnum{disc.pneumonia.r1.soft.ucb}{+0.000434}
\setnum{disc.pneumonia.r1p5.bemps}{0.031957}
\setnum{disc.pneumonia.r1p5.hard.relchg}{-1.55\%}
\setnum{disc.pneumonia.r1p5.hard.delta}{-0.000496}
\setnum{disc.pneumonia.r1p5.hard.favorable}{10/20}
\setnum{disc.pneumonia.r1p5.hard.ucb}{+0.000248}
\setnum{disc.pneumonia.r1p5.soft.relchg}{-1.09\%}
\setnum{disc.pneumonia.r1p5.soft.delta}{-0.000348}
\setnum{disc.pneumonia.r1p5.soft.favorable}{11/20}
\setnum{disc.pneumonia.r1p5.soft.ucb}{+0.000439}
\setnum{disc.pneumonia.r2.bemps}{0.026716}
\setnum{disc.pneumonia.r2.hard.relchg}{-1.56\%}
\setnum{disc.pneumonia.r2.hard.delta}{-0.000417}
\setnum{disc.pneumonia.r2.hard.favorable}{10/20}
\setnum{disc.pneumonia.r2.hard.ucb}{+0.000265}
\setnum{disc.pneumonia.r2.soft.relchg}{-1.63\%}
\setnum{disc.pneumonia.r2.soft.delta}{-0.000435}
\setnum{disc.pneumonia.r2.soft.favorable}{13/20}
\setnum{disc.pneumonia.r2.soft.ucb}{+0.000103}
\setnum{disc.pneumonia.r3.bemps}{0.020756}
\setnum{disc.pneumonia.r3.hard.relchg}{-1.30\%}
\setnum{disc.pneumonia.r3.hard.delta}{-0.000270}
\setnum{disc.pneumonia.r3.hard.favorable}{9/20}
\setnum{disc.pneumonia.r3.hard.ucb}{+0.000258}
\setnum{disc.pneumonia.r3.soft.relchg}{-1.33\%}
\setnum{disc.pneumonia.r3.soft.delta}{-0.000276}
\setnum{disc.pneumonia.r3.soft.favorable}{11/20}
\setnum{disc.pneumonia.r3.soft.ucb}{+0.000173}
\setnum{disc.pneumonia.r4.bemps}{0.017136}
\setnum{disc.pneumonia.r4.hard.relchg}{-1.14\%}
\setnum{disc.pneumonia.r4.hard.delta}{-0.000196}
\setnum{disc.pneumonia.r4.hard.favorable}{10/20}
\setnum{disc.pneumonia.r4.hard.ucb}{+0.000180}
\setnum{disc.pneumonia.r4.soft.relchg}{-1.48\%}
\setnum{disc.pneumonia.r4.soft.delta}{-0.000253}
\setnum{disc.pneumonia.r4.soft.favorable}{10/20}
\setnum{disc.pneumonia.r4.soft.ucb}{+0.000193}
\setnum{disc.pneumonia.r6.bemps}{0.013228}
\setnum{disc.pneumonia.r6.hard.relchg}{-2.14\%}
\setnum{disc.pneumonia.r6.hard.delta}{-0.000283}
\setnum{disc.pneumonia.r6.hard.favorable}{12/20}
\setnum{disc.pneumonia.r6.hard.ucb}{+0.000039}
\setnum{disc.pneumonia.r6.soft.relchg}{-0.75\%}
\setnum{disc.pneumonia.r6.soft.delta}{-0.000100}
\setnum{disc.pneumonia.r6.soft.favorable}{8/20}
\setnum{disc.pneumonia.r6.soft.ucb}{+0.000300}
\setnum{disc.pneumonia.r9.bemps}{0.010521}
\setnum{disc.pneumonia.r9.hard.relchg}{-3.85\%}
\setnum{disc.pneumonia.r9.hard.delta}{-0.000405}
\setnum{disc.pneumonia.r9.hard.favorable}{14/20}
\setnum{disc.pneumonia.r9.hard.ucb}{-0.000061}
\setnum{disc.pneumonia.sel.hard.relchg}{-3.85\%}
\setnum{disc.pneumonia.sel.hard.favorable}{14/20}
\setnum{disc.pneumonia.r9.soft.relchg}{-4.05\%}
\setnum{disc.pneumonia.r9.soft.delta}{-0.000426}
\setnum{disc.pneumonia.r9.soft.favorable}{12/20}
\setnum{disc.pneumonia.r9.soft.ucb}{-0.000054}
\setnum{disc.pneumonia.sel.soft.relchg}{-4.05\%}
\setnum{disc.pneumonia.sel.soft.favorable}{12/20}
\setnum{disc.pneumonia.r13.bemps}{0.008569}
\setnum{disc.pneumonia.r13.hard.relchg}{-0.41\%}
\setnum{disc.pneumonia.r13.hard.delta}{-0.000035}
\setnum{disc.pneumonia.r13.hard.favorable}{11/20}
\setnum{disc.pneumonia.r13.hard.ucb}{+0.000378}
\setnum{disc.pneumonia.r13.soft.relchg}{-2.13\%}
\setnum{disc.pneumonia.r13.soft.delta}{-0.000183}
\setnum{disc.pneumonia.r13.soft.favorable}{13/20}
\setnum{disc.pneumonia.r13.soft.ucb}{+0.000216}
\setnum{disc.pneumonia.r19.bemps}{0.007027}
\setnum{disc.pneumonia.r19.hard.relchg}{-2.73\%}
\setnum{disc.pneumonia.r19.hard.delta}{-0.000192}
\setnum{disc.pneumonia.r19.hard.favorable}{12/20}
\setnum{disc.pneumonia.r19.hard.ucb}{+0.000067}
\setnum{disc.pneumonia.r19.soft.relchg}{-2.69\%}
\setnum{disc.pneumonia.r19.soft.delta}{-0.000189}
\setnum{disc.pneumonia.r19.soft.favorable}{13/20}
\setnum{disc.pneumonia.r19.soft.ucb}{+0.000057}
\setnum{disc.pneumonia.r29.bemps}{0.005737}
\setnum{disc.pneumonia.r29.hard.relchg}{+2.13\%}
\setnum{disc.pneumonia.r29.hard.delta}{+0.000122}
\setnum{disc.pneumonia.r29.hard.favorable}{9/20}
\setnum{disc.pneumonia.r29.hard.ucb}{+0.000415}
\setnum{disc.pneumonia.r29.soft.relchg}{+1.81\%}
\setnum{disc.pneumonia.r29.soft.delta}{+0.000104}
\setnum{disc.pneumonia.r29.soft.favorable}{9/20}
\setnum{disc.pneumonia.r29.soft.ucb}{+0.000407}
\setnum{disc.pneumonia.r49.bemps}{0.004536}
\setnum{disc.pneumonia.r49.hard.relchg}{+0.96\%}
\setnum{disc.pneumonia.r49.hard.delta}{+0.000043}
\setnum{disc.pneumonia.r49.hard.favorable}{10/20}
\setnum{disc.pneumonia.r49.hard.ucb}{+0.000307}
\setnum{disc.pneumonia.r49.soft.relchg}{+4.59\%}
\setnum{disc.pneumonia.r49.soft.delta}{+0.000208}
\setnum{disc.pneumonia.r49.soft.favorable}{6/20}
\setnum{disc.pneumonia.r49.soft.ucb}{+0.000458}
\setnum{disc.pneumonia.r99.bemps}{0.003373}
\setnum{disc.pneumonia.r99.hard.relchg}{+0.32\%}
\setnum{disc.pneumonia.r99.hard.delta}{+0.000011}
\setnum{disc.pneumonia.r99.hard.favorable}{13/20}
\setnum{disc.pneumonia.r99.hard.ucb}{+0.000175}
\setnum{disc.pneumonia.r99.soft.relchg}{+5.20\%}
\setnum{disc.pneumonia.r99.soft.delta}{+0.000175}
\setnum{disc.pneumonia.r99.soft.favorable}{9/20}
\setnum{disc.pneumonia.r99.soft.ucb}{+0.000342}
\setnum{disc.pneumonia.neval}{524}
\setnum{disc.trend.pneumonia.hard.rho}{+0.406}
\setnum{disc.trend.pneumonia.hard.p}{=0.1908}
\setnum{disc.trend.pneumonia.soft.rho}{+0.315}
\setnum{disc.trend.pneumonia.soft.p}{=0.3191}
\setnum{disc.ade.r1.bemps}{0.162468}
\setnum{disc.ade.r1.hard.relchg}{+0.14\%}
\setnum{disc.ade.r1.hard.delta}{+0.000224}
\setnum{disc.ade.r1.hard.favorable}{9/20}
\setnum{disc.ade.r1.hard.ucb}{+0.001986}
\setnum{disc.ade.r1.soft.relchg}{-0.07\%}
\setnum{disc.ade.r1.soft.delta}{-0.000113}
\setnum{disc.ade.r1.soft.favorable}{12/20}
\setnum{disc.ade.r1.soft.ucb}{+0.001748}
\setnum{disc.ade.r1p5.bemps}{0.134159}
\setnum{disc.ade.r1p5.hard.relchg}{-0.31\%}
\setnum{disc.ade.r1p5.hard.delta}{-0.000416}
\setnum{disc.ade.r1p5.hard.favorable}{12/20}
\setnum{disc.ade.r1p5.hard.ucb}{+0.001359}
\setnum{disc.ade.sel.hard.relchg}{-0.31\%}
\setnum{disc.ade.sel.hard.favorable}{12/20}
\setnum{disc.ade.r1p5.soft.relchg}{-1.04\%}
\setnum{disc.ade.r1p5.soft.delta}{-0.001399}
\setnum{disc.ade.r1p5.soft.favorable}{13/20}
\setnum{disc.ade.r1p5.soft.ucb}{+0.000419}
\setnum{disc.ade.sel.soft.relchg}{-1.04\%}
\setnum{disc.ade.sel.soft.favorable}{13/20}
\setnum{disc.ade.r2.bemps}{0.116709}
\setnum{disc.ade.r2.hard.relchg}{+0.06\%}
\setnum{disc.ade.r2.hard.delta}{+0.000065}
\setnum{disc.ade.r2.hard.favorable}{10/20}
\setnum{disc.ade.r2.hard.ucb}{+0.001708}
\setnum{disc.ade.r2.soft.relchg}{+0.21\%}
\setnum{disc.ade.r2.soft.delta}{+0.000250}
\setnum{disc.ade.r2.soft.favorable}{5/20}
\setnum{disc.ade.r2.soft.ucb}{+0.001670}
\setnum{disc.ade.r3.bemps}{0.095527}
\setnum{disc.ade.r3.hard.relchg}{+0.50\%}
\setnum{disc.ade.r3.hard.delta}{+0.000475}
\setnum{disc.ade.r3.hard.favorable}{6/20}
\setnum{disc.ade.r3.hard.ucb}{+0.002097}
\setnum{disc.ade.r3.soft.relchg}{-0.18\%}
\setnum{disc.ade.r3.soft.delta}{-0.000171}
\setnum{disc.ade.r3.soft.favorable}{9/20}
\setnum{disc.ade.r3.soft.ucb}{+0.000917}
\setnum{disc.ade.r4.bemps}{0.082367}
\setnum{disc.ade.r4.hard.relchg}{+1.47\%}
\setnum{disc.ade.r4.hard.delta}{+0.001213}
\setnum{disc.ade.r4.hard.favorable}{8/20}
\setnum{disc.ade.r4.hard.ucb}{+0.002618}
\setnum{disc.ade.r4.soft.relchg}{+0.87\%}
\setnum{disc.ade.r4.soft.delta}{+0.000715}
\setnum{disc.ade.r4.soft.favorable}{9/20}
\setnum{disc.ade.r4.soft.ucb}{+0.002193}
\setnum{disc.ade.r6.bemps}{0.066508}
\setnum{disc.ade.r6.hard.relchg}{+0.82\%}
\setnum{disc.ade.r6.hard.delta}{+0.000544}
\setnum{disc.ade.r6.hard.favorable}{10/20}
\setnum{disc.ade.r6.hard.ucb}{+0.001979}
\setnum{disc.ade.r6.soft.relchg}{+1.12\%}
\setnum{disc.ade.r6.soft.delta}{+0.000747}
\setnum{disc.ade.r6.soft.favorable}{8/20}
\setnum{disc.ade.r6.soft.ucb}{+0.001989}
\setnum{disc.ade.r9.bemps}{0.053613}
\setnum{disc.ade.r9.hard.relchg}{+0.81\%}
\setnum{disc.ade.r9.hard.delta}{+0.000437}
\setnum{disc.ade.r9.hard.favorable}{9/20}
\setnum{disc.ade.r9.hard.ucb}{+0.001667}
\setnum{disc.ade.r9.soft.relchg}{+0.96\%}
\setnum{disc.ade.r9.soft.delta}{+0.000516}
\setnum{disc.ade.r9.soft.favorable}{7/20}
\setnum{disc.ade.r9.soft.ucb}{+0.001368}
\setnum{disc.ade.r13.bemps}{0.043767}
\setnum{disc.ade.r13.hard.relchg}{+1.14\%}
\setnum{disc.ade.r13.hard.delta}{+0.000497}
\setnum{disc.ade.r13.hard.favorable}{11/20}
\setnum{disc.ade.r13.hard.ucb}{+0.001506}
\setnum{disc.ade.r13.soft.relchg}{+0.75\%}
\setnum{disc.ade.r13.soft.delta}{+0.000327}
\setnum{disc.ade.r13.soft.favorable}{11/20}
\setnum{disc.ade.r13.soft.ucb}{+0.001525}
\setnum{disc.ade.r19.bemps}{0.035268}
\setnum{disc.ade.r19.hard.relchg}{+0.77\%}
\setnum{disc.ade.r19.hard.delta}{+0.000273}
\setnum{disc.ade.r19.hard.favorable}{9/20}
\setnum{disc.ade.r19.hard.ucb}{+0.001310}
\setnum{disc.ade.r19.soft.relchg}{+0.30\%}
\setnum{disc.ade.r19.soft.delta}{+0.000107}
\setnum{disc.ade.r19.soft.favorable}{10/20}
\setnum{disc.ade.r19.soft.ucb}{+0.000964}
\setnum{disc.ade.r29.bemps}{0.027735}
\setnum{disc.ade.r29.hard.relchg}{+2.18\%}
\setnum{disc.ade.r29.hard.delta}{+0.000605}
\setnum{disc.ade.r29.hard.favorable}{7/20}
\setnum{disc.ade.r29.hard.ucb}{+0.001678}
\setnum{disc.ade.r29.soft.relchg}{+1.96\%}
\setnum{disc.ade.r29.soft.delta}{+0.000545}
\setnum{disc.ade.r29.soft.favorable}{6/20}
\setnum{disc.ade.r29.soft.ucb}{+0.001366}
\setnum{disc.ade.r49.bemps}{0.020461}
\setnum{disc.ade.r49.hard.relchg}{-0.80\%}
\setnum{disc.ade.r49.hard.delta}{-0.000164}
\setnum{disc.ade.r49.hard.favorable}{10/20}
\setnum{disc.ade.r49.hard.ucb}{+0.000639}
\setnum{disc.ade.r49.soft.relchg}{+2.23\%}
\setnum{disc.ade.r49.soft.delta}{+0.000455}
\setnum{disc.ade.r49.soft.favorable}{8/20}
\setnum{disc.ade.r49.soft.ucb}{+0.001262}
\setnum{disc.ade.r99.bemps}{0.013571}
\setnum{disc.ade.r99.hard.relchg}{+5.47\%}
\setnum{disc.ade.r99.hard.delta}{+0.000742}
\setnum{disc.ade.r99.hard.favorable}{6/20}
\setnum{disc.ade.r99.hard.ucb}{+0.001391}
\setnum{disc.ade.r99.soft.relchg}{+1.49\%}
\setnum{disc.ade.r99.soft.delta}{+0.000203}
\setnum{disc.ade.r99.soft.favorable}{10/20}
\setnum{disc.ade.r99.soft.ucb}{+0.000759}
\setnum{disc.ade.neval}{899}
\setnum{disc.trend.ade.hard.rho}{+0.476}
\setnum{disc.trend.ade.hard.p}{=0.1182}
\setnum{disc.trend.ade.soft.rho}{+0.825}
\setnum{disc.trend.ade.soft.p}{=0.0010}
\setnum{eshare.breast.r1.hard}{0.602}
\setnum{eshare.breast.r1.hard.act}{1.000}
\setnum{jac.breast.r1.hard}{0.554}
\setnum{eshare.breast.r1.soft}{0.602}
\setnum{eshare.breast.r1.soft.act}{1.000}
\setnum{jac.breast.r1.soft}{0.575}
\setnum{eshare.breast.r1p5.hard}{0.560}
\setnum{eshare.breast.r1p5.hard.act}{1.000}
\setnum{jac.breast.r1p5.hard}{0.566}
\setnum{eshare.breast.sel.hard}{0.560}
\setnum{eshare.breast.sel.hard.act}{1.000}
\setnum{jac.breast.sel.hard}{0.566}
\setnum{eshare.breast.r1p5.soft}{0.554}
\setnum{eshare.breast.r1p5.soft.act}{1.000}
\setnum{jac.breast.r1p5.soft}{0.557}
\setnum{eshare.breast.sel.soft}{0.554}
\setnum{eshare.breast.sel.soft.act}{1.000}
\setnum{jac.breast.sel.soft}{0.557}
\setnum{acq.breast.median}{3.6e-4}
\setnum{acq.breast.max}{8.7e-3}
\setnum{eshare.breast.r2.hard}{0.506}
\setnum{eshare.breast.r2.hard.act}{1.000}
\setnum{jac.breast.r2.hard}{0.560}
\setnum{eshare.breast.r2.soft}{0.505}
\setnum{eshare.breast.r2.soft.act}{1.000}
\setnum{jac.breast.r2.soft}{0.570}
\setnum{eshare.breast.r3.hard}{0.437}
\setnum{eshare.breast.r3.hard.act}{0.998}
\setnum{jac.breast.r3.hard}{0.563}
\setnum{eshare.breast.r3.soft}{0.431}
\setnum{eshare.breast.r3.soft.act}{1.000}
\setnum{jac.breast.r3.soft}{0.572}
\setnum{eshare.breast.r4.hard}{0.391}
\setnum{eshare.breast.r4.hard.act}{0.997}
\setnum{jac.breast.r4.hard}{0.562}
\setnum{eshare.breast.r4.soft}{0.375}
\setnum{eshare.breast.r4.soft.act}{1.000}
\setnum{jac.breast.r4.soft}{0.565}
\setnum{eshare.breast.r6.hard}{0.297}
\setnum{eshare.breast.r6.hard.act}{0.992}
\setnum{jac.breast.r6.hard}{0.571}
\setnum{eshare.breast.r6.soft}{0.293}
\setnum{eshare.breast.r6.soft.act}{1.000}
\setnum{jac.breast.r6.soft}{0.569}
\setnum{eshare.breast.r9.hard}{0.211}
\setnum{eshare.breast.r9.hard.act}{0.988}
\setnum{jac.breast.r9.hard}{0.563}
\setnum{eshare.breast.r9.soft}{0.223}
\setnum{eshare.breast.r9.soft.act}{1.000}
\setnum{jac.breast.r9.soft}{0.567}
\setnum{eshare.breast.r13.hard}{0.149}
\setnum{eshare.breast.r13.hard.act}{0.982}
\setnum{jac.breast.r13.hard}{0.559}
\setnum{eshare.breast.r13.soft}{0.176}
\setnum{eshare.breast.r13.soft.act}{1.000}
\setnum{jac.breast.r13.soft}{0.566}
\setnum{eshare.breast.r19.hard}{0.101}
\setnum{eshare.breast.r19.hard.act}{0.976}
\setnum{jac.breast.r19.hard}{0.561}
\setnum{eshare.breast.r19.soft}{0.142}
\setnum{eshare.breast.r19.soft.act}{1.000}
\setnum{jac.breast.r19.soft}{0.580}
\setnum{eshare.breast.r29.hard}{0.064}
\setnum{eshare.breast.r29.hard.act}{0.967}
\setnum{jac.breast.r29.hard}{0.563}
\setnum{eshare.breast.r29.soft}{0.118}
\setnum{eshare.breast.r29.soft.act}{1.000}
\setnum{jac.breast.r29.soft}{0.569}
\setnum{eshare.breast.r49.hard}{0.035}
\setnum{eshare.breast.r49.hard.act}{0.954}
\setnum{jac.breast.r49.hard}{0.574}
\setnum{eshare.breast.r49.soft}{0.101}
\setnum{eshare.breast.r49.soft.act}{1.000}
\setnum{jac.breast.r49.soft}{0.577}
\setnum{eshare.breast.r99.hard}{0.015}
\setnum{eshare.breast.r99.hard.act}{0.933}
\setnum{jac.breast.r99.hard}{0.580}
\setnum{eshare.breast.r99.soft}{0.089}
\setnum{eshare.breast.r99.soft.act}{1.000}
\setnum{jac.breast.r99.soft}{0.582}
\setnum{eshare.pneumonia.r1.hard}{0.552}
\setnum{eshare.pneumonia.r1.hard.act}{0.868}
\setnum{jac.pneumonia.r1.hard}{0.660}
\setnum{eshare.pneumonia.r1.soft}{0.553}
\setnum{eshare.pneumonia.r1.soft.act}{1.000}
\setnum{jac.pneumonia.r1.soft}{0.666}
\setnum{eshare.pneumonia.r1p5.hard}{0.419}
\setnum{eshare.pneumonia.r1p5.hard.act}{0.729}
\setnum{jac.pneumonia.r1p5.hard}{0.657}
\setnum{eshare.pneumonia.r1p5.soft}{0.421}
\setnum{eshare.pneumonia.r1p5.soft.act}{1.000}
\setnum{jac.pneumonia.r1p5.soft}{0.661}
\setnum{eshare.pneumonia.r2.hard}{0.327}
\setnum{eshare.pneumonia.r2.hard.act}{0.667}
\setnum{jac.pneumonia.r2.hard}{0.664}
\setnum{eshare.pneumonia.r2.soft}{0.330}
\setnum{eshare.pneumonia.r2.soft.act}{1.000}
\setnum{jac.pneumonia.r2.soft}{0.665}
\setnum{eshare.pneumonia.r3.hard}{0.210}
\setnum{eshare.pneumonia.r3.hard.act}{0.579}
\setnum{jac.pneumonia.r3.hard}{0.669}
\setnum{eshare.pneumonia.r3.soft}{0.217}
\setnum{eshare.pneumonia.r3.soft.act}{0.999}
\setnum{jac.pneumonia.r3.soft}{0.669}
\setnum{eshare.pneumonia.r4.hard}{0.144}
\setnum{eshare.pneumonia.r4.hard.act}{0.521}
\setnum{jac.pneumonia.r4.hard}{0.669}
\setnum{eshare.pneumonia.r4.soft}{0.155}
\setnum{eshare.pneumonia.r4.soft.act}{0.998}
\setnum{jac.pneumonia.r4.soft}{0.665}
\setnum{eshare.pneumonia.r6.hard}{0.080}
\setnum{eshare.pneumonia.r6.hard.act}{0.468}
\setnum{jac.pneumonia.r6.hard}{0.671}
\setnum{eshare.pneumonia.r6.soft}{0.095}
\setnum{eshare.pneumonia.r6.soft.act}{0.998}
\setnum{jac.pneumonia.r6.soft}{0.666}
\setnum{eshare.pneumonia.r9.hard}{0.042}
\setnum{eshare.pneumonia.r9.hard.act}{0.395}
\setnum{jac.pneumonia.r9.hard}{0.679}
\setnum{eshare.pneumonia.sel.hard}{0.042}
\setnum{eshare.pneumonia.sel.hard.act}{0.395}
\setnum{jac.pneumonia.sel.hard}{0.679}
\setnum{eshare.pneumonia.r9.soft}{0.060}
\setnum{eshare.pneumonia.r9.soft.act}{0.997}
\setnum{jac.pneumonia.r9.soft}{0.676}
\setnum{eshare.pneumonia.sel.soft}{0.060}
\setnum{eshare.pneumonia.sel.soft.act}{0.997}
\setnum{jac.pneumonia.sel.soft}{0.676}
\setnum{acq.pneumonia.median}{1.6e-8}
\setnum{acq.pneumonia.max}{7.0e-4}
\setnum{eshare.pneumonia.r13.hard}{0.022}
\setnum{eshare.pneumonia.r13.hard.act}{0.347}
\setnum{jac.pneumonia.r13.hard}{0.681}
\setnum{eshare.pneumonia.r13.soft}{0.042}
\setnum{eshare.pneumonia.r13.soft.act}{0.996}
\setnum{jac.pneumonia.r13.soft}{0.670}
\setnum{eshare.pneumonia.r19.hard}{0.011}
\setnum{eshare.pneumonia.r19.hard.act}{0.302}
\setnum{jac.pneumonia.r19.hard}{0.680}
\setnum{eshare.pneumonia.r19.soft}{0.031}
\setnum{eshare.pneumonia.r19.soft.act}{0.995}
\setnum{jac.pneumonia.r19.soft}{0.680}
\setnum{eshare.pneumonia.r29.hard}{0.005}
\setnum{eshare.pneumonia.r29.hard.act}{0.265}
\setnum{jac.pneumonia.r29.hard}{0.680}
\setnum{eshare.pneumonia.r29.soft}{0.025}
\setnum{eshare.pneumonia.r29.soft.act}{0.994}
\setnum{jac.pneumonia.r29.soft}{0.681}
\setnum{eshare.pneumonia.r49.hard}{0.002}
\setnum{eshare.pneumonia.r49.hard.act}{0.205}
\setnum{jac.pneumonia.r49.hard}{0.684}
\setnum{eshare.pneumonia.r49.soft}{0.020}
\setnum{eshare.pneumonia.r49.soft.act}{0.994}
\setnum{jac.pneumonia.r49.soft}{0.686}
\setnum{eshare.pneumonia.r99.hard}{0.001}
\setnum{eshare.pneumonia.r99.hard.act}{0.171}
\setnum{jac.pneumonia.r99.hard}{0.699}
\setnum{eshare.pneumonia.r99.soft}{0.017}
\setnum{eshare.pneumonia.r99.soft.act}{0.993}
\setnum{jac.pneumonia.r99.soft}{0.683}
\setnum{eshare.ade.r1.hard}{0.511}
\setnum{eshare.ade.r1.hard.act}{0.712}
\setnum{jac.ade.r1.hard}{0.605}
\setnum{eshare.ade.r1.soft}{0.599}
\setnum{eshare.ade.r1.soft.act}{1.000}
\setnum{jac.ade.r1.soft}{0.634}
\setnum{eshare.ade.r1p5.hard}{0.468}
\setnum{eshare.ade.r1p5.hard.act}{0.731}
\setnum{jac.ade.r1p5.hard}{0.608}
\setnum{eshare.ade.sel.hard}{0.468}
\setnum{eshare.ade.sel.hard.act}{0.731}
\setnum{jac.ade.sel.hard}{0.608}
\setnum{eshare.ade.r1p5.soft}{0.539}
\setnum{eshare.ade.r1p5.soft.act}{1.000}
\setnum{jac.ade.r1p5.soft}{0.638}
\setnum{eshare.ade.sel.soft}{0.539}
\setnum{eshare.ade.sel.soft.act}{1.000}
\setnum{jac.ade.sel.soft}{0.638}
\setnum{acq.ade.median}{4.8e-8}
\setnum{acq.ade.max}{7.9e-6}
\setnum{eshare.ade.r2.hard}{0.446}
\setnum{eshare.ade.r2.hard.act}{0.745}
\setnum{jac.ade.r2.hard}{0.606}
\setnum{eshare.ade.r2.soft}{0.504}
\setnum{eshare.ade.r2.soft.act}{1.000}
\setnum{jac.ade.r2.soft}{0.637}
\setnum{eshare.ade.r3.hard}{0.414}
\setnum{eshare.ade.r3.hard.act}{0.766}
\setnum{jac.ade.r3.hard}{0.606}
\setnum{eshare.ade.r3.soft}{0.438}
\setnum{eshare.ade.r3.soft.act}{1.000}
\setnum{jac.ade.r3.soft}{0.633}
\setnum{eshare.ade.r4.hard}{0.381}
\setnum{eshare.ade.r4.hard.act}{0.790}
\setnum{jac.ade.r4.hard}{0.620}
\setnum{eshare.ade.r4.soft}{0.382}
\setnum{eshare.ade.r4.soft.act}{1.000}
\setnum{jac.ade.r4.soft}{0.644}
\setnum{eshare.ade.r6.hard}{0.271}
\setnum{eshare.ade.r6.hard.act}{0.719}
\setnum{jac.ade.r6.hard}{0.618}
\setnum{eshare.ade.r6.soft}{0.303}
\setnum{eshare.ade.r6.soft.act}{1.000}
\setnum{jac.ade.r6.soft}{0.648}
\setnum{eshare.ade.r9.hard}{0.204}
\setnum{eshare.ade.r9.hard.act}{0.701}
\setnum{jac.ade.r9.hard}{0.626}
\setnum{eshare.ade.r9.soft}{0.235}
\setnum{eshare.ade.r9.soft.act}{1.000}
\setnum{jac.ade.r9.soft}{0.650}
\setnum{eshare.ade.r13.hard}{0.146}
\setnum{eshare.ade.r13.hard.act}{0.670}
\setnum{jac.ade.r13.hard}{0.636}
\setnum{eshare.ade.r13.soft}{0.188}
\setnum{eshare.ade.r13.soft.act}{1.000}
\setnum{jac.ade.r13.soft}{0.649}
\setnum{eshare.ade.r19.hard}{0.134}
\setnum{eshare.ade.r19.hard.act}{0.664}
\setnum{jac.ade.r19.hard}{0.641}
\setnum{eshare.ade.r19.soft}{0.154}
\setnum{eshare.ade.r19.soft.act}{1.000}
\setnum{jac.ade.r19.soft}{0.644}
\setnum{eshare.ade.r29.hard}{0.092}
\setnum{eshare.ade.r29.hard.act}{0.765}
\setnum{jac.ade.r29.hard}{0.644}
\setnum{eshare.ade.r29.soft}{0.129}
\setnum{eshare.ade.r29.soft.act}{1.000}
\setnum{jac.ade.r29.soft}{0.653}
\setnum{eshare.ade.r49.hard}{0.043}
\setnum{eshare.ade.r49.hard.act}{0.610}
\setnum{jac.ade.r49.hard}{0.646}
\setnum{eshare.ade.r49.soft}{0.110}
\setnum{eshare.ade.r49.soft.act}{1.000}
\setnum{jac.ade.r49.soft}{0.651}
\setnum{eshare.ade.r99.hard}{0.014}
\setnum{eshare.ade.r99.hard.act}{0.477}
\setnum{jac.ade.r99.hard}{0.657}
\setnum{eshare.ade.r99.soft}{0.097}
\setnum{eshare.ade.r99.soft.act}{1.000}
\setnum{jac.ade.r99.soft}{0.655}
\setnum{eshare.round0.identical}{1440/1440}
\setnum{jac.min}{0.55}
\setnum{jac.max}{0.70}
\setnum{jac.nonoverlap.range}{18--29\%}
\setnum{jac.selected.absent.range}{19--29\%}
\setnum{eshare.trend.breast.hard.rho}{-0.853}
\setnum{eshare.trend.breast.hard.p}{=0.0004}
\setnum{eshare.trend.breast.soft.rho}{-0.972}
\setnum{eshare.trend.breast.soft.p}{<0.0001}
\setnum{eshare.breast.r1}{0.602}
\setnum{eshare.breast.r99}{0.015}
\setnum{eshare.breast.rawgrow}{0.993}
\setnum{eshare.trend.pneumonia.hard.rho}{-0.406}
\setnum{eshare.trend.pneumonia.hard.p}{=0.1908}
\setnum{eshare.trend.pneumonia.soft.rho}{-0.315}
\setnum{eshare.trend.pneumonia.soft.p}{=0.3191}
\setnum{eshare.pneumonia.r1}{0.552}
\setnum{eshare.pneumonia.r99}{0.001}
\setnum{eshare.pneumonia.rawgrow}{0.045}
\setnum{eshare.trend.ade.hard.rho}{-0.476}
\setnum{eshare.trend.ade.hard.p}{=0.1182}
\setnum{eshare.trend.ade.soft.rho}{-0.825}
\setnum{eshare.trend.ade.soft.p}{=0.0010}
\setnum{eshare.ade.r1}{0.511}
\setnum{eshare.ade.r99}{0.014}
\setnum{eshare.ade.rawgrow}{1.057}
\setnum{eshare.trend.pooled.rho}{-0.352}
\setnum{eshare.trend.pooled.p}{=0.035}
\setnum{eshare.trend.pooled.n}{36}
\setnum{lamfree.breast.r1p5.l0p25}{0.91}
\setnum{lamfree.breast.r1p5.l0p5}{0.89}
\setnum{lamfree.breast.r1p5.l1}{0.84}
\setnum{lamfree.breast.r1p5.l2}{0.81}
\setnum{lamfree.breast.r1p5.l4}{0.80}
\setnum{lamfree.breast.r1p5.l8}{0.79}
\setnum{lamfree.breast.r1p5.l16}{0.77}
\setnum{lamfree.breast.r1p5.l32}{0.77}
\setnum{lamfree.pneumonia.r1p5.l0p25}{0.96}
\setnum{lamfree.pneumonia.r1p5.l0p5}{0.92}
\setnum{lamfree.pneumonia.r1p5.l1}{0.89}
\setnum{lamfree.pneumonia.r1p5.l2}{0.85}
\setnum{lamfree.pneumonia.r1p5.l4}{0.84}
\setnum{lamfree.pneumonia.r1p5.l8}{0.82}
\setnum{lamfree.pneumonia.r1p5.l16}{0.81}
\setnum{lamfree.pneumonia.r1p5.l32}{0.81}
\setnum{lamfree.pneumonia.r9.l0p25}{0.98}
\setnum{lamfree.pneumonia.r9.l0p5}{0.96}
\setnum{lamfree.pneumonia.r9.l1}{0.93}
\setnum{lamfree.pneumonia.r9.l2}{0.89}
\setnum{lamfree.pneumonia.r9.l4}{0.82}
\setnum{lamfree.pneumonia.r9.l8}{0.74}
\setnum{lamfree.pneumonia.r9.l16}{0.67}
\setnum{lamfree.pneumonia.r9.l32}{0.61}
\setnum{lamfree.ade.r1p5.l0p25}{0.73}
\setnum{lamfree.ade.r1p5.l0p5}{0.60}
\setnum{lamfree.ade.r1p5.l1}{0.50}
\setnum{lamfree.ade.r1p5.l2}{0.41}
\setnum{lamfree.ade.r1p5.l4}{0.35}
\setnum{lamfree.ade.r1p5.l8}{0.33}
\setnum{lamfree.ade.r1p5.l16}{0.31}
\setnum{lamfree.ade.r1p5.l32}{0.31}
\setnum{bound.breast.hard.lcb}{-0.002260}
\setnum{bound.breast.hard.benefit}{1.21\%}
\setnum{mde.breast.hard.sd}{0.013703}
\setnum{mde.breast.hard.sdpct}{7.35\%}
\setnum{mde.breast.hard.n20}{4.08\%}
\setnum{mde.breast.hard.n40}{2.89\%}
\setnum{mde.breast.hard.n80}{2.04\%}
\setnum{mde.breast.hard.n160}{1.44\%}
\setnum{mde.breast.hard.npairs}{80}
\setnum{bound.breast.soft.lcb}{-0.002924}
\setnum{bound.breast.soft.benefit}{1.57\%}
\setnum{mde.breast.soft.sd}{0.013903}
\setnum{mde.breast.soft.sdpct}{7.45\%}
\setnum{mde.breast.soft.n20}{4.14\%}
\setnum{mde.breast.soft.n40}{2.93\%}
\setnum{mde.breast.soft.n80}{2.07\%}
\setnum{mde.breast.soft.n160}{1.46\%}
\setnum{mde.breast.soft.npairs}{80}
\setnum{bound.pneumonia.hard.lcb}{-0.000163}
\setnum{bound.pneumonia.hard.benefit}{0.66\%}
\setnum{mde.pneumonia.hard.sd}{0.000831}
\setnum{mde.pneumonia.hard.sdpct}{3.36\%}
\setnum{mde.pneumonia.hard.n20}{1.87\%}
\setnum{mde.pneumonia.hard.n40}{1.32\%}
\setnum{mde.pneumonia.hard.n80}{0.93\%}
\setnum{mde.pneumonia.hard.n160}{0.66\%}
\setnum{mde.pneumonia.hard.npairs}{80}
\setnum{bound.pneumonia.soft.lcb}{-0.000147}
\setnum{bound.pneumonia.soft.benefit}{0.59\%}
\setnum{mde.pneumonia.soft.sd}{0.000864}
\setnum{mde.pneumonia.soft.sdpct}{3.49\%}
\setnum{mde.pneumonia.soft.n20}{1.94\%}
\setnum{mde.pneumonia.soft.n40}{1.37\%}
\setnum{mde.pneumonia.soft.n80}{0.97\%}
\setnum{mde.pneumonia.soft.n160}{0.69\%}
\setnum{mde.pneumonia.soft.npairs}{80}
\setnum{bound.ade.hard.lcb}{-0.001498}
\setnum{bound.ade.hard.benefit}{1.09\%}
\setnum{mde.ade.hard.sd}{0.004816}
\setnum{mde.ade.hard.sdpct}{3.52\%}
\setnum{mde.ade.hard.n20}{1.96\%}
\setnum{mde.ade.hard.n40}{1.38\%}
\setnum{mde.ade.hard.n80}{0.98\%}
\setnum{mde.ade.hard.n160}{0.69\%}
\setnum{mde.ade.hard.npairs}{80}
\setnum{bound.ade.soft.lcb}{-0.001902}
\setnum{bound.ade.soft.benefit}{1.39\%}
\setnum{mde.ade.soft.sd}{0.005124}
\setnum{mde.ade.soft.sdpct}{3.74\%}
\setnum{mde.ade.soft.n20}{2.08\%}
\setnum{mde.ade.soft.n40}{1.47\%}
\setnum{mde.ade.soft.n80}{1.04\%}
\setnum{mde.ade.soft.n160}{0.74\%}
\setnum{mde.ade.soft.npairs}{80}
\setnum{bound.benefit.range}{0.59--1.57\%}
\setnum{lam.eff.l6}{2.11}
\setnum{lam.eff.l4}{1.85}
\setnum{lam.eff.l3}{1.73}
\setnum{lam.levels}{0, 1, 4, 8}
\setnum{lam.ade.seeds}{200--219}
\setnum{lam.breast20.seeds}{200--219}
\setnum{lam.breastrep.seeds}{220--279}
\setnum{lam.ade.ratio}{1.5}
\setnum{lam.breast.ratio}{1.5}
\setnum{lam.ade.nruns}{80}
\setnum{lam.breast.nruns}{320}
\setnum{lam.ade.n}{20}
\setnum{lam.ade.l0.mean}{0.134227}
\setnum{lam.ade.l0.jac}{1.000}
\setnum{lam.ade.l0.ndiff}{0}
\setnum{lam.ade.l0.auroc}{0.8995}
\setnum{lam.ade.l0.ece}{0.0990}
\setnum{lam.ade.l1.mean}{0.134587}
\setnum{lam.ade.l1.jac}{0.613}
\setnum{lam.ade.l1.ndiff}{360}
\setnum{lam.ade.l1.auroc}{0.9004}
\setnum{lam.ade.l1.ece}{0.0981}
\setnum{lam.ade.l1.delta}{+0.000360}
\setnum{lam.ade.l1.relchg}{+0.27\%}
\setnum{lam.ade.l1.favorable}{9/20}
\setnum{lam.ade.l1.cilow}{-0.002026}
\setnum{lam.ade.l1.cihigh}{+0.002736}
\setnum{lam.ade.l4.mean}{0.135321}
\setnum{lam.ade.l4.jac}{0.594}
\setnum{lam.ade.l4.ndiff}{382}
\setnum{lam.ade.l4.auroc}{0.8987}
\setnum{lam.ade.l4.ece}{0.0998}
\setnum{lam.ade.l4.delta}{+0.001094}
\setnum{lam.ade.l4.relchg}{+0.81\%}
\setnum{lam.ade.l4.favorable}{5/20}
\setnum{lam.ade.l4.cilow}{-0.000763}
\setnum{lam.ade.l4.cihigh}{+0.002810}
\setnum{lam.ade.l8.mean}{0.134070}
\setnum{lam.ade.l8.jac}{0.586}
\setnum{lam.ade.l8.ndiff}{392}
\setnum{lam.ade.l8.auroc}{0.8997}
\setnum{lam.ade.l8.ece}{0.0977}
\setnum{lam.ade.l8.delta}{-0.000157}
\setnum{lam.ade.l8.relchg}{-0.12\%}
\setnum{lam.ade.l8.favorable}{9/20}
\setnum{lam.ade.l8.cilow}{-0.001807}
\setnum{lam.ade.l8.cihigh}{+0.001440}
\setnum{lam.ade.slope}{+0.000073}
\setnum{lam.ade.slope.relchg}{+0.05\%}
\setnum{lam.ade.slope.cilow}{-0.000657}
\setnum{lam.ade.slope.cihigh}{+0.000748}
\setnum{lam.ade.slope.neg}{10/20}
\setnum{lam.ade.slope.p}{0.815}
\setnum{lam.ade.early.window}{100--500}
\setnum{lam.ade.early.l1.relchg}{+0.51\%}
\setnum{lam.ade.early.l1.favorable}{10/20}
\setnum{lam.ade.early.l1.cilow}{-0.001846}
\setnum{lam.ade.early.l1.cihigh}{+0.003878}
\setnum{lam.ade.early.l1.p}{0.541}
\setnum{lam.ade.early.l4.relchg}{+1.08\%}
\setnum{lam.ade.early.l4.favorable}{9/20}
\setnum{lam.ade.early.l4.cilow}{-0.000434}
\setnum{lam.ade.early.l4.cihigh}{+0.004457}
\setnum{lam.ade.early.l4.p}{0.117}
\setnum{lam.ade.early.l8.relchg}{+1.61\%}
\setnum{lam.ade.early.l8.favorable}{5/20}
\setnum{lam.ade.early.l8.cilow}{+0.000679}
\setnum{lam.ade.early.l8.cihigh}{+0.005161}
\setnum{lam.ade.early.l8.p}{0.009}
\setnum{lam.ade.sdpct}{4.16\%}
\setnum{lam.ade.mde}{2.31\%}
\setnum{lam.breast20.n}{20}
\setnum{lam.breast20.l0.mean}{0.165178}
\setnum{lam.breast20.l0.jac}{1.000}
\setnum{lam.breast20.l0.ndiff}{0}
\setnum{lam.breast20.l0.auroc}{0.8509}
\setnum{lam.breast20.l0.ece}{0.1187}
\setnum{lam.breast20.l1.mean}{0.157728}
\setnum{lam.breast20.l1.jac}{0.579}
\setnum{lam.breast20.l1.ndiff}{80}
\setnum{lam.breast20.l1.auroc}{0.8518}
\setnum{lam.breast20.l1.ece}{0.1132}
\setnum{lam.breast20.l1.delta}{-0.007450}
\setnum{lam.breast20.l1.relchg}{-4.51\%}
\setnum{lam.breast20.l1.favorable}{15/20}
\setnum{lam.breast20.l1.cilow}{-0.013105}
\setnum{lam.breast20.l1.cihigh}{-0.002422}
\setnum{lam.breast20.l4.mean}{0.162934}
\setnum{lam.breast20.l4.jac}{0.573}
\setnum{lam.breast20.l4.ndiff}{82}
\setnum{lam.breast20.l4.auroc}{0.8432}
\setnum{lam.breast20.l4.ece}{0.1240}
\setnum{lam.breast20.l4.delta}{-0.002244}
\setnum{lam.breast20.l4.relchg}{-1.36\%}
\setnum{lam.breast20.l4.favorable}{10/20}
\setnum{lam.breast20.l4.cilow}{-0.008447}
\setnum{lam.breast20.l4.cihigh}{+0.003860}
\setnum{lam.breast20.l8.mean}{0.158761}
\setnum{lam.breast20.l8.jac}{0.570}
\setnum{lam.breast20.l8.ndiff}{82}
\setnum{lam.breast20.l8.auroc}{0.8507}
\setnum{lam.breast20.l8.ece}{0.1188}
\setnum{lam.breast20.l8.delta}{-0.006417}
\setnum{lam.breast20.l8.relchg}{-3.89\%}
\setnum{lam.breast20.l8.favorable}{12/20}
\setnum{lam.breast20.l8.cilow}{-0.012237}
\setnum{lam.breast20.l8.cihigh}{-0.000570}
\setnum{lam.breast20.slope}{-0.001675}
\setnum{lam.breast20.slope.relchg}{-1.01\%}
\setnum{lam.breast20.slope.cilow}{-0.004337}
\setnum{lam.breast20.slope.cihigh}{+0.001089}
\setnum{lam.breast20.slope.neg}{12/20}
\setnum{lam.breast20.slope.p}{0.233}
\setnum{lam.breast20.early.window}{40--120}
\setnum{lam.breast20.early.l1.relchg}{-2.47\%}
\setnum{lam.breast20.early.l1.favorable}{11/20}
\setnum{lam.breast20.early.l1.cilow}{-0.016667}
\setnum{lam.breast20.early.l1.cihigh}{+0.003462}
\setnum{lam.breast20.early.l1.p}{0.244}
\setnum{lam.breast20.early.l4.relchg}{+1.23\%}
\setnum{lam.breast20.early.l4.favorable}{7/20}
\setnum{lam.breast20.early.l4.cilow}{-0.007479}
\setnum{lam.breast20.early.l4.cihigh}{+0.013077}
\setnum{lam.breast20.early.l4.p}{0.555}
\setnum{lam.breast20.early.l8.relchg}{-1.12\%}
\setnum{lam.breast20.early.l8.favorable}{11/20}
\setnum{lam.breast20.early.l8.cilow}{-0.013803}
\setnum{lam.breast20.early.l8.cihigh}{+0.007564}
\setnum{lam.breast20.early.l8.p}{0.629}
\setnum{lam.breast20.sdpct}{7.60\%}
\setnum{lam.breast20.mde}{4.22\%}
\setnum{lam.breastrep.n}{60}
\setnum{lam.breastrep.l0.mean}{0.167094}
\setnum{lam.breastrep.l0.jac}{1.000}
\setnum{lam.breastrep.l0.ndiff}{0}
\setnum{lam.breastrep.l0.auroc}{0.8462}
\setnum{lam.breastrep.l0.ece}{0.1252}
\setnum{lam.breastrep.l1.mean}{0.167600}
\setnum{lam.breastrep.l1.jac}{0.574}
\setnum{lam.breastrep.l1.ndiff}{82}
\setnum{lam.breastrep.l1.auroc}{0.8506}
\setnum{lam.breastrep.l1.ece}{0.1260}
\setnum{lam.breastrep.l1.delta}{+0.000506}
\setnum{lam.breastrep.l1.relchg}{+0.30\%}
\setnum{lam.breastrep.l1.favorable}{32/60}
\setnum{lam.breastrep.l1.cilow}{-0.005171}
\setnum{lam.breastrep.l1.cihigh}{+0.006360}
\setnum{lam.breastrep.l4.mean}{0.167676}
\setnum{lam.breastrep.l4.jac}{0.564}
\setnum{lam.breastrep.l4.ndiff}{84}
\setnum{lam.breastrep.l4.auroc}{0.8508}
\setnum{lam.breastrep.l4.ece}{0.1236}
\setnum{lam.breastrep.l4.delta}{+0.000582}
\setnum{lam.breastrep.l4.relchg}{+0.35\%}
\setnum{lam.breastrep.l4.favorable}{32/60}
\setnum{lam.breastrep.l4.cilow}{-0.005375}
\setnum{lam.breastrep.l4.cihigh}{+0.006600}
\setnum{lam.breastrep.l8.mean}{0.166971}
\setnum{lam.breastrep.l8.jac}{0.570}
\setnum{lam.breastrep.l8.ndiff}{83}
\setnum{lam.breastrep.l8.auroc}{0.8504}
\setnum{lam.breastrep.l8.ece}{0.1234}
\setnum{lam.breastrep.l8.delta}{-0.000123}
\setnum{lam.breastrep.l8.relchg}{-0.07\%}
\setnum{lam.breastrep.l8.favorable}{28/60}
\setnum{lam.breastrep.l8.cilow}{-0.005658}
\setnum{lam.breastrep.l8.cihigh}{+0.005406}
\setnum{lam.breastrep.slope}{-0.000024}
\setnum{lam.breastrep.slope.relchg}{-0.01\%}
\setnum{lam.breastrep.slope.cilow}{-0.002413}
\setnum{lam.breastrep.slope.cihigh}{+0.002321}
\setnum{lam.breastrep.slope.neg}{28/60}
\setnum{lam.breastrep.slope.p}{0.988}
\setnum{lam.breastrep.early.window}{40--120}
\setnum{lam.breastrep.early.l1.relchg}{+0.64\%}
\setnum{lam.breastrep.early.l1.favorable}{29/60}
\setnum{lam.breastrep.early.l1.cilow}{-0.008219}
\setnum{lam.breastrep.early.l1.cihigh}{+0.011909}
\setnum{lam.breastrep.early.l1.p}{0.745}
\setnum{lam.breastrep.early.l4.relchg}{+0.53\%}
\setnum{lam.breastrep.early.l4.favorable}{27/60}
\setnum{lam.breastrep.early.l4.cilow}{-0.009487}
\setnum{lam.breastrep.early.l4.cihigh}{+0.012877}
\setnum{lam.breastrep.early.l4.p}{0.817}
\setnum{lam.breastrep.early.l8.relchg}{+0.34\%}
\setnum{lam.breastrep.early.l8.favorable}{25/60}
\setnum{lam.breastrep.early.l8.cilow}{-0.010328}
\setnum{lam.breastrep.early.l8.cihigh}{+0.011809}
\setnum{lam.breastrep.early.l8.p}{0.862}
\setnum{lam.breastrep.sdpct}{13.80\%}
\setnum{lam.breastrep.mde}{4.43\%}
\setnum{lam.breastpool.n}{80}
\setnum{lam.breastpool.l0.mean}{0.166615}
\setnum{lam.breastpool.l0.jac}{1.000}
\setnum{lam.breastpool.l0.ndiff}{0}
\setnum{lam.breastpool.l0.auroc}{0.8474}
\setnum{lam.breastpool.l0.ece}{0.1235}
\setnum{lam.breastpool.l1.mean}{0.165132}
\setnum{lam.breastpool.l1.jac}{0.575}
\setnum{lam.breastpool.l1.ndiff}{81}
\setnum{lam.breastpool.l1.auroc}{0.8509}
\setnum{lam.breastpool.l1.ece}{0.1228}
\setnum{lam.breastpool.l1.delta}{-0.001483}
\setnum{lam.breastpool.l1.relchg}{-0.89\%}
\setnum{lam.breastpool.l1.favorable}{47/80}
\setnum{lam.breastpool.l1.cilow}{-0.005962}
\setnum{lam.breastpool.l1.cihigh}{+0.003241}
\setnum{lam.breastpool.l4.mean}{0.166490}
\setnum{lam.breastpool.l4.jac}{0.566}
\setnum{lam.breastpool.l4.ndiff}{83}
\setnum{lam.breastpool.l4.auroc}{0.8489}
\setnum{lam.breastpool.l4.ece}{0.1237}
\setnum{lam.breastpool.l4.delta}{-0.000125}
\setnum{lam.breastpool.l4.relchg}{-0.07\%}
\setnum{lam.breastpool.l4.favorable}{42/80}
\setnum{lam.breastpool.l4.cilow}{-0.004884}
\setnum{lam.breastpool.l4.cihigh}{+0.004635}
\setnum{lam.breastpool.l8.mean}{0.164918}
\setnum{lam.breastpool.l8.jac}{0.570}
\setnum{lam.breastpool.l8.ndiff}{82}
\setnum{lam.breastpool.l8.auroc}{0.8505}
\setnum{lam.breastpool.l8.ece}{0.1223}
\setnum{lam.breastpool.l8.delta}{-0.001697}
\setnum{lam.breastpool.l8.relchg}{-1.02\%}
\setnum{lam.breastpool.l8.favorable}{40/80}
\setnum{lam.breastpool.l8.cilow}{-0.006138}
\setnum{lam.breastpool.l8.cihigh}{+0.002744}
\setnum{lam.breastpool.slope}{-0.000437}
\setnum{lam.breastpool.slope.relchg}{-0.26\%}
\setnum{lam.breastpool.slope.cilow}{-0.002376}
\setnum{lam.breastpool.slope.cihigh}{+0.001488}
\setnum{lam.breastpool.slope.neg}{40/80}
\setnum{lam.breastpool.slope.p}{--}
\setnum{lam.breastpool.early.window}{40--120}
\setnum{lam.breastpool.early.l1.relchg}{-0.09\%}
\setnum{lam.breastpool.early.l1.favorable}{40/80}
\setnum{lam.breastpool.early.l1.cilow}{-0.008098}
\setnum{lam.breastpool.early.l1.cihigh}{+0.007831}
\setnum{lam.breastpool.early.l1.p}{0.944}
\setnum{lam.breastpool.early.l4.relchg}{+0.69\%}
\setnum{lam.breastpool.early.l4.favorable}{34/80}
\setnum{lam.breastpool.early.l4.cilow}{-0.006955}
\setnum{lam.breastpool.early.l4.cihigh}{+0.010887}
\setnum{lam.breastpool.early.l4.p}{0.701}
\setnum{lam.breastpool.early.l8.relchg}{-0.00\%}
\setnum{lam.breastpool.early.l8.favorable}{36/80}
\setnum{lam.breastpool.early.l8.cilow}{-0.008804}
\setnum{lam.breastpool.early.l8.cihigh}{+0.008590}
\setnum{lam.breastpool.early.l8.p}{0.992}
\setnum{lam.breastpool.sdpct}{12.69\%}
\setnum{lam.breastpool.mde}{3.53\%}
\setnum{lam.breast20.pair.l1l4.relchg}{-3.15\%}
\setnum{lam.breast20.pair.l1l4.t}{1.38}
\setnum{lam.breast20.pair.l1l8.relchg}{-0.63\%}
\setnum{lam.breast20.pair.l1l8.t}{0.30}
\setnum{lam.breast20.pair.l4l8.relchg}{+2.53\%}
\setnum{lam.breast20.pair.l4l8.t}{1.30}
\setnum{find.e5.worlds}{100}
\setnum{find.e5.r15.hard}{0.127594}
\setnum{find.e5.r15.utility}{0.092814}
\setnum{find.e5.r15.delta}{+0.034780}
\setnum{find.e5.r15.relpct}{+37.47\%}
\setnum{find.e5.r15.wins}{18}
\setnum{find.e5.r19.hard}{0.126623}
\setnum{find.e5.r19.utility}{0.099304}
\setnum{find.e5.r19.delta}{+0.027319}
\setnum{find.e5.r19.relpct}{+27.51\%}
\setnum{find.e5.r19.wins}{19}
\setnum{find.e5.r25.hard}{0.123750}
\setnum{find.e5.r25.utility}{0.110103}
\setnum{find.e5.r25.delta}{+0.013647}
\setnum{find.e5.r25.relpct}{+12.39\%}
\setnum{find.e5.r25.wins}{26}
\setnum{find.e5.mixed.hard}{0.125989}
\setnum{find.e5.mixed.utility}{0.100740}
\setnum{find.e5.mixed.delta}{+0.025249}
\setnum{find.e5.mixed.relpct}{+25.06\%}
\setnum{find.e5.mixed.wins}{17}
\setnum{find.e5.mixed.increasepct}{25.06\%}
\setnum{find.e5.brier.hard}{0.277747}
\setnum{find.e5.brier.utility}{0.305523}
\setnum{find.e5.brier.delta}{-0.027776}
\setnum{find.e5.brier.relpct}{-9.09\%}
\setnum{find.e5.brier.wins}{92}
\setnum{find.e5.brier.reductionpct}{9.09\%}
\setnum{find.e5.nll.hard}{0.430768}
\setnum{find.e5.nll.utility}{0.458341}
\setnum{find.e5.nll.delta}{-0.027573}
\setnum{find.e5.nll.relpct}{-6.02\%}
\setnum{find.e5.nll.wins}{92}
\setnum{find.e5.nll.reductionpct}{6.02\%}
\setnum{find.p3.worlds}{100}
\setnum{find.p3.bemps.A.xA}{0}
\setnum{find.p3.bemps.A.xB}{100}
\setnum{find.p3.bemps.B.xA}{0}
\setnum{find.p3.bemps.B.xB}{100}
\setnum{find.p3.bemps.switches}{0}
\setnum{find.p3.hard.A.xA}{100}
\setnum{find.p3.hard.A.xB}{0}
\setnum{find.p3.hard.B.xA}{0}
\setnum{find.p3.hard.B.xB}{100}
\setnum{find.p3.hard.switches}{100}
\setnum{find.p3.soft.A.xA}{100}
\setnum{find.p3.soft.A.xB}{0}
\setnum{find.p3.soft.B.xA}{0}
\setnum{find.p3.soft.B.xB}{100}
\setnum{find.p3.soft.switches}{100}
\setnum{find.p3.legacy.A.xA}{0}
\setnum{find.p3.legacy.A.xB}{100}
\setnum{find.p3.legacy.B.xA}{0}
\setnum{find.p3.legacy.B.xB}{100}
\setnum{find.p3.legacy.switches}{0}
\setnum{find.mc.runs}{270}
\setnum{find.mc.seeds}{10}
\setnum{find.mc.domains}{3}
\setnum{find.mc.artifacts}{1350}
\setnum{find.mc.E5.hard.delta}{-0.003778}
\setnum{find.mc.E5.hard.ci}{[-0.008668, +0.001605]}
\setnum{find.mc.E5.hard.cilow}{-0.008668}
\setnum{find.mc.E5.hard.cihigh}{+0.001605}
\setnum{find.mc.E5.hard.p}{0.1162}
\setnum{find.mc.E5.hard.holm}{0.4648}
\setnum{find.mc.E5.hard.favorable}{7/10}
\setnum{find.mc.E5.soft.delta}{-0.001645}
\setnum{find.mc.E5.soft.ci}{[-0.006673, +0.003241]}
\setnum{find.mc.E5.soft.cilow}{-0.006673}
\setnum{find.mc.E5.soft.cihigh}{+0.003241}
\setnum{find.mc.E5.soft.p}{0.3125}
\setnum{find.mc.E5.soft.holm}{0.9375}
\setnum{find.mc.E5.soft.favorable}{6/10}
\setnum{find.mc.M20.hard.delta}{-0.003868}
\setnum{find.mc.M20.hard.ci}{[-0.007053, -0.000673]}
\setnum{find.mc.M20.hard.cilow}{-0.007053}
\setnum{find.mc.M20.hard.cihigh}{-0.000673}
\setnum{find.mc.M20.hard.p}{0.0322}
\setnum{find.mc.M20.hard.holm}{0.1934}
\setnum{find.mc.M20.hard.favorable}{8/10}
\setnum{find.mc.M20.soft.delta}{-0.001788}
\setnum{find.mc.M20.soft.ci}{[-0.003837, +0.000561]}
\setnum{find.mc.M20.soft.cilow}{-0.003837}
\setnum{find.mc.M20.soft.cihigh}{+0.000561}
\setnum{find.mc.M20.soft.p}{0.0654}
\setnum{find.mc.M20.soft.holm}{0.3271}
\setnum{find.mc.M20.soft.favorable}{8/10}
\setnum{find.mc.M50.hard.delta}{+0.000632}
\setnum{find.mc.M50.hard.ci}{[-0.004154, +0.005678]}
\setnum{find.mc.M50.hard.cilow}{-0.004154}
\setnum{find.mc.M50.hard.cihigh}{+0.005678}
\setnum{find.mc.M50.hard.p}{0.6523}
\setnum{find.mc.M50.hard.holm}{0.9375}
\setnum{find.mc.M50.hard.favorable}{6/10}
\setnum{find.mc.M50.soft.delta}{-0.000324}
\setnum{find.mc.M50.soft.ci}{[-0.002791, +0.002334]}
\setnum{find.mc.M50.soft.cilow}{-0.002791}
\setnum{find.mc.M50.soft.cihigh}{+0.002334}
\setnum{find.mc.M50.soft.p}{0.3848}
\setnum{find.mc.M50.soft.holm}{0.9375}
\setnum{find.mc.M50.soft.favorable}{6/10}
\setnum{find.mc.supported}{0}
\setnum{find.mc.interaction.M20.hard.delta}{-0.000090}
\setnum{find.mc.interaction.M20.hard.ci}{[-0.005441, +0.005709]}
\setnum{find.mc.interaction.M20.hard.cilow}{-0.005441}
\setnum{find.mc.interaction.M20.hard.cihigh}{+0.005709}
\setnum{find.mc.interaction.M20.hard.p}{0.9219}
\setnum{find.mc.interaction.M20.hard.holm}{1.0000}
\setnum{find.mc.interaction.M20.soft.delta}{-0.000143}
\setnum{find.mc.interaction.M20.soft.ci}{[-0.005328, +0.004545]}
\setnum{find.mc.interaction.M20.soft.cilow}{-0.005328}
\setnum{find.mc.interaction.M20.soft.cihigh}{+0.004545}
\setnum{find.mc.interaction.M20.soft.p}{0.7695}
\setnum{find.mc.interaction.M20.soft.holm}{1.0000}
\setnum{find.mc.interaction.M50.hard.delta}{+0.004409}
\setnum{find.mc.interaction.M50.hard.ci}{[-0.003942, +0.012575]}
\setnum{find.mc.interaction.M50.hard.cilow}{-0.003942}
\setnum{find.mc.interaction.M50.hard.cihigh}{+0.012575}
\setnum{find.mc.interaction.M50.hard.p}{0.4316}
\setnum{find.mc.interaction.M50.hard.holm}{1.0000}
\setnum{find.mc.interaction.M50.soft.delta}{+0.001321}
\setnum{find.mc.interaction.M50.soft.ci}{[-0.004796, +0.007331]}
\setnum{find.mc.interaction.M50.soft.cilow}{-0.004796}
\setnum{find.mc.interaction.M50.soft.cihigh}{+0.007331}
\setnum{find.mc.interaction.M50.soft.p}{0.6953}
\setnum{find.mc.interaction.M50.soft.holm}{1.0000}
\setnum{find.mc.interaction.supported}{0}
\setnum{find.mc.breast.E5.base.mean}{0.144562}
\setnum{find.mc.breast.E5.base.sd}{0.022723}
\setnum{find.mc.breast.E5.base.delta}{--}
\setnum{find.mc.breast.E5.base.ci}{--}
\setnum{find.mc.breast.E5.hard.mean}{0.135464}
\setnum{find.mc.breast.E5.hard.sd}{0.026745}
\setnum{find.mc.breast.E5.hard.delta}{-0.009097}
\setnum{find.mc.breast.E5.hard.ci}{[-0.020854, +0.003600]}
\setnum{find.mc.breast.E5.hard.cilow}{-0.020854}
\setnum{find.mc.breast.E5.hard.cihigh}{+0.003600}
\setnum{find.mc.breast.E5.soft.mean}{0.143477}
\setnum{find.mc.breast.E5.soft.sd}{0.027324}
\setnum{find.mc.breast.E5.soft.delta}{-0.001085}
\setnum{find.mc.breast.E5.soft.ci}{[-0.014046, +0.011726]}
\setnum{find.mc.breast.E5.soft.cilow}{-0.014046}
\setnum{find.mc.breast.E5.soft.cihigh}{+0.011726}
\setnum{find.mc.breast.M20.base.mean}{0.199485}
\setnum{find.mc.breast.M20.base.sd}{0.021565}
\setnum{find.mc.breast.M20.base.delta}{--}
\setnum{find.mc.breast.M20.base.ci}{--}
\setnum{find.mc.breast.M20.hard.mean}{0.190745}
\setnum{find.mc.breast.M20.hard.sd}{0.012975}
\setnum{find.mc.breast.M20.hard.delta}{-0.008740}
\setnum{find.mc.breast.M20.hard.ci}{[-0.018400, +0.001000]}
\setnum{find.mc.breast.M20.hard.cilow}{-0.018400}
\setnum{find.mc.breast.M20.hard.cihigh}{+0.001000}
\setnum{find.mc.breast.M20.soft.mean}{0.195699}
\setnum{find.mc.breast.M20.soft.sd}{0.019637}
\setnum{find.mc.breast.M20.soft.delta}{-0.003786}
\setnum{find.mc.breast.M20.soft.ci}{[-0.009295, +0.002587]}
\setnum{find.mc.breast.M20.soft.cilow}{-0.009295}
\setnum{find.mc.breast.M20.soft.cihigh}{+0.002587}
\setnum{find.mc.breast.M50.base.mean}{0.201186}
\setnum{find.mc.breast.M50.base.sd}{0.017890}
\setnum{find.mc.breast.M50.base.delta}{--}
\setnum{find.mc.breast.M50.base.ci}{--}
\setnum{find.mc.breast.M50.hard.mean}{0.202124}
\setnum{find.mc.breast.M50.hard.sd}{0.016231}
\setnum{find.mc.breast.M50.hard.delta}{+0.000938}
\setnum{find.mc.breast.M50.hard.ci}{[-0.011964, +0.014064]}
\setnum{find.mc.breast.M50.hard.cilow}{-0.011964}
\setnum{find.mc.breast.M50.hard.cihigh}{+0.014064}
\setnum{find.mc.breast.M50.soft.mean}{0.198896}
\setnum{find.mc.breast.M50.soft.sd}{0.015577}
\setnum{find.mc.breast.M50.soft.delta}{-0.002290}
\setnum{find.mc.breast.M50.soft.ci}{[-0.006742, +0.001888]}
\setnum{find.mc.breast.M50.soft.cilow}{-0.006742}
\setnum{find.mc.breast.M50.soft.cihigh}{+0.001888}
\setnum{find.mc.retina.E5.base.mean}{0.088495}
\setnum{find.mc.retina.E5.base.sd}{0.006853}
\setnum{find.mc.retina.E5.base.delta}{--}
\setnum{find.mc.retina.E5.base.ci}{--}
\setnum{find.mc.retina.E5.hard.mean}{0.088042}
\setnum{find.mc.retina.E5.hard.sd}{0.009180}
\setnum{find.mc.retina.E5.hard.delta}{-0.000453}
\setnum{find.mc.retina.E5.hard.ci}{[-0.004228, +0.003249]}
\setnum{find.mc.retina.E5.hard.cilow}{-0.004228}
\setnum{find.mc.retina.E5.hard.cihigh}{+0.003249}
\setnum{find.mc.retina.E5.soft.mean}{0.086446}
\setnum{find.mc.retina.E5.soft.sd}{0.006635}
\setnum{find.mc.retina.E5.soft.delta}{-0.002048}
\setnum{find.mc.retina.E5.soft.ci}{[-0.004360, +0.000230]}
\setnum{find.mc.retina.E5.soft.cilow}{-0.004360}
\setnum{find.mc.retina.E5.soft.cihigh}{+0.000230}
\setnum{find.mc.retina.M20.base.mean}{0.103725}
\setnum{find.mc.retina.M20.base.sd}{0.008410}
\setnum{find.mc.retina.M20.base.delta}{--}
\setnum{find.mc.retina.M20.base.ci}{--}
\setnum{find.mc.retina.M20.hard.mean}{0.101207}
\setnum{find.mc.retina.M20.hard.sd}{0.008553}
\setnum{find.mc.retina.M20.hard.delta}{-0.002518}
\setnum{find.mc.retina.M20.hard.ci}{[-0.005016, +0.000836]}
\setnum{find.mc.retina.M20.hard.cilow}{-0.005016}
\setnum{find.mc.retina.M20.hard.cihigh}{+0.000836}
\setnum{find.mc.retina.M20.soft.mean}{0.102981}
\setnum{find.mc.retina.M20.soft.sd}{0.007248}
\setnum{find.mc.retina.M20.soft.delta}{-0.000745}
\setnum{find.mc.retina.M20.soft.ci}{[-0.003645, +0.001875]}
\setnum{find.mc.retina.M20.soft.cilow}{-0.003645}
\setnum{find.mc.retina.M20.soft.cihigh}{+0.001875}
\setnum{find.mc.retina.M50.base.mean}{0.100076}
\setnum{find.mc.retina.M50.base.sd}{0.007147}
\setnum{find.mc.retina.M50.base.delta}{--}
\setnum{find.mc.retina.M50.base.ci}{--}
\setnum{find.mc.retina.M50.hard.mean}{0.100403}
\setnum{find.mc.retina.M50.hard.sd}{0.010482}
\setnum{find.mc.retina.M50.hard.delta}{+0.000327}
\setnum{find.mc.retina.M50.hard.ci}{[-0.004867, +0.005152]}
\setnum{find.mc.retina.M50.hard.cilow}{-0.004867}
\setnum{find.mc.retina.M50.hard.cihigh}{+0.005152}
\setnum{find.mc.retina.M50.soft.mean}{0.100896}
\setnum{find.mc.retina.M50.soft.sd}{0.010056}
\setnum{find.mc.retina.M50.soft.delta}{+0.000820}
\setnum{find.mc.retina.M50.soft.ci}{[-0.004688, +0.007140]}
\setnum{find.mc.retina.M50.soft.cilow}{-0.004688}
\setnum{find.mc.retina.M50.soft.cihigh}{+0.007140}
\setnum{find.mc.ade.E5.base.mean}{0.042050}
\setnum{find.mc.ade.E5.base.sd}{0.002994}
\setnum{find.mc.ade.E5.base.delta}{--}
\setnum{find.mc.ade.E5.base.ci}{--}
\setnum{find.mc.ade.E5.hard.mean}{0.040267}
\setnum{find.mc.ade.E5.hard.sd}{0.003801}
\setnum{find.mc.ade.E5.hard.delta}{-0.001783}
\setnum{find.mc.ade.E5.hard.ci}{[-0.003874, +0.000249]}
\setnum{find.mc.ade.E5.hard.cilow}{-0.003874}
\setnum{find.mc.ade.E5.hard.cihigh}{+0.000249}
\setnum{find.mc.ade.E5.soft.mean}{0.040248}
\setnum{find.mc.ade.E5.soft.sd}{0.002853}
\setnum{find.mc.ade.E5.soft.delta}{-0.001803}
\setnum{find.mc.ade.E5.soft.ci}{[-0.003873, +0.000275]}
\setnum{find.mc.ade.E5.soft.cilow}{-0.003873}
\setnum{find.mc.ade.E5.soft.cihigh}{+0.000275}
\setnum{find.mc.ade.M20.base.mean}{0.035391}
\setnum{find.mc.ade.M20.base.sd}{0.003422}
\setnum{find.mc.ade.M20.base.delta}{--}
\setnum{find.mc.ade.M20.base.ci}{--}
\setnum{find.mc.ade.M20.hard.mean}{0.035044}
\setnum{find.mc.ade.M20.hard.sd}{0.003600}
\setnum{find.mc.ade.M20.hard.delta}{-0.000347}
\setnum{find.mc.ade.M20.hard.ci}{[-0.001919, +0.001160]}
\setnum{find.mc.ade.M20.hard.cilow}{-0.001919}
\setnum{find.mc.ade.M20.hard.cihigh}{+0.001160}
\setnum{find.mc.ade.M20.soft.mean}{0.034558}
\setnum{find.mc.ade.M20.soft.sd}{0.002316}
\setnum{find.mc.ade.M20.soft.delta}{-0.000833}
\setnum{find.mc.ade.M20.soft.ci}{[-0.002249, +0.000627]}
\setnum{find.mc.ade.M20.soft.cilow}{-0.002249}
\setnum{find.mc.ade.M20.soft.cihigh}{+0.000627}
\setnum{find.mc.ade.M50.base.mean}{0.034228}
\setnum{find.mc.ade.M50.base.sd}{0.002725}
\setnum{find.mc.ade.M50.base.delta}{--}
\setnum{find.mc.ade.M50.base.ci}{--}
\setnum{find.mc.ade.M50.hard.mean}{0.034857}
\setnum{find.mc.ade.M50.hard.sd}{0.002645}
\setnum{find.mc.ade.M50.hard.delta}{+0.000630}
\setnum{find.mc.ade.M50.hard.ci}{[-0.000468, +0.001770]}
\setnum{find.mc.ade.M50.hard.cilow}{-0.000468}
\setnum{find.mc.ade.M50.hard.cihigh}{+0.001770}
\setnum{find.mc.ade.M50.soft.mean}{0.034726}
\setnum{find.mc.ade.M50.soft.sd}{0.001569}
\setnum{find.mc.ade.M50.soft.delta}{+0.000498}
\setnum{find.mc.ade.M50.soft.ci}{[-0.000614, +0.001667]}
\setnum{find.mc.ade.M50.soft.cilow}{-0.000614}
\setnum{find.mc.ade.M50.soft.cihigh}{+0.001667}
\setnum{find.round0.E5.hard.replacement}{7.47\%}
\setnum{find.round0.E5.soft.replacement}{4.40\%}
\setnum{find.round0.M20.hard.replacement}{10.30\%}
\setnum{find.round0.M20.soft.replacement}{5.63\%}
\setnum{find.round0.M50.hard.replacement}{9.53\%}
\setnum{find.round0.M50.soft.replacement}{6.93\%}
\setnum{find.round0.M20vsE5.base.replacement}{97.37\%}
\setnum{find.round0.M50vsE5.base.replacement}{96.37\%}
\setnum{find.round0.M50vsM20.base.replacement}{41.43\%}
\setnum{find.round0.M20vsE5.hard.replacement}{96.80\%}
\setnum{find.round0.M50vsE5.hard.replacement}{95.33\%}
\setnum{find.round0.M50vsM20.hard.replacement}{38.73\%}
\setnum{find.round0.M20vsE5.soft.replacement}{96.70\%}
\setnum{find.round0.M50vsE5.soft.replacement}{95.17\%}
\setnum{find.round0.M50vsM20.soft.replacement}{39.10\%}
\setnum{find.round0.M20vsE5.pooled.replacement}{96.96\%}
\setnum{find.round0.M50vsE5.pooled.replacement}{95.62\%}
\setnum{find.round0.M50vsM20.pooled.replacement}{39.76\%}
\setnum{find.op.breast.hard.fn}{-0.34}
\setnum{find.op.breast.hard.fnci}{[-3.06, +2.46]}
\setnum{find.op.breast.hard.fp}{+0.84}
\setnum{find.op.breast.hard.fpci}{[-5.62, +7.18]}
\setnum{find.op.breast.soft.fn}{+1.35}
\setnum{find.op.breast.soft.fnci}{[-1.83, +4.55]}
\setnum{find.op.breast.soft.fp}{-2.55}
\setnum{find.op.breast.soft.fpci}{[-9.94, +4.55]}
\setnum{find.op.pneumonia.hard.fn}{+0.02}
\setnum{find.op.pneumonia.hard.fnci}{[-0.14, +0.18]}
\setnum{find.op.pneumonia.hard.fp}{-0.27}
\setnum{find.op.pneumonia.hard.fpci}{[-1.59, +1.01]}
\setnum{find.op.pneumonia.soft.fn}{-0.01}
\setnum{find.op.pneumonia.soft.fnci}{[-0.17, +0.15]}
\setnum{find.op.pneumonia.soft.fp}{+0.20}
\setnum{find.op.pneumonia.soft.fpci}{[-1.10, +1.46]}
\setnum{find.op.ade.hard.fn}{-0.74}
\setnum{find.op.ade.hard.fnci}{[-2.04, +0.55]}
\setnum{find.op.ade.hard.fp}{+0.20}
\setnum{find.op.ade.hard.fpci}{[-1.12, +1.55]}
\setnum{find.op.ade.soft.fn}{-1.03}
\setnum{find.op.ade.soft.fnci}{[-2.35, +0.28]}
\setnum{find.op.ade.soft.fp}{+0.10}
\setnum{find.op.ade.soft.fpci}{[-1.07, +1.28]}
\setnum{find.op.pneumonia.sensitivity}{99.65\%}
\setnum{find.op.pneumonia.fp_share}{91.11\%}
\setnum{find.op.runs}{720}
\setnum{find.op.seeds}{80}
\setnum{find.op.artifacts}{1440}
\setnum{find.refit.bemps.finite_rho}{-0.028}
\setnum{find.refit.bemps.finite_top}{0.350}
\setnum{find.refit.bemps.replicate_rho}{0.600}
\setnum{find.refit.bemps.replicate_top}{0.500}
\setnum{find.refit.hard.finite_rho}{-0.002}
\setnum{find.refit.hard.finite_top}{0.300}
\setnum{find.refit.hard.replicate_rho}{0.491}
\setnum{find.refit.hard.replicate_top}{0.600}
\setnum{find.refit.soft.finite_rho}{-0.007}
\setnum{find.refit.soft.finite_top}{0.300}
\setnum{find.refit.soft.replicate_rho}{0.466}
\setnum{find.refit.soft.replicate_top}{0.600}
\setnum{find.refit.replicate_rho}{0.498}
\setnum{find.refit.replicate_top}{0.55}
\setnum{find.refit.blocks}{30}
\setnum{find.refit.rows}{360}
\setnum{find.refit.artifacts}{66}
\setnum{find.refit.status}{PASS}
\setnum{find.refit.classification}{REFIT\_MC\_SENSITIVE}

\setnum{legacycal.pathmnist.n}{10}
\setnum{legacycal.pathmnist.random.aulc.mean}{0.0519}
\setnum{legacycal.pathmnist.random.aulc.sd}{0.0042}
\setnum{legacycal.pathmnist.random.aulc.cell}{0.0519\pm0.0042}
\setnum{legacycal.pathmnist.bemps.aulc.mean}{0.0613}
\setnum{legacycal.pathmnist.bemps.aulc.sd}{0.0103}
\setnum{legacycal.pathmnist.bemps.aulc.cell}{0.0613\pm0.0103}
\setnum{legacycal.pathmnist.wce.aulc.mean}{0.0493}
\setnum{legacycal.pathmnist.wce.aulc.sd}{0.0051}
\setnum{legacycal.pathmnist.wce.aulc.cell}{0.0493\pm0.0051}
\setnum{legacycal.pathmnist.legacy.aulc.mean}{0.0426}
\setnum{legacycal.pathmnist.legacy.aulc.sd}{0.0054}
\setnum{legacycal.pathmnist.legacy.aulc.cell}{\bestcell{0.0426\pm0.0054}}
\setnum{legacycal.pathmnist.aulc.delta}{-0.0187}
\setnum{legacycal.pathmnist.aulc.ci}{[-0.0229,\,-0.0152]}
\setnum{legacycal.pathmnist.aulc.redpct}{30.5}
\setnum{legacycal.pathmnist.aulc.relci}{[-37.4,\,-24.9]}
\setnum{legacycal.pathmnist.aulc.maxabs}{0.034}
\setnum{legacycal.pathmnist.random.final.mean}{0.0454}
\setnum{legacycal.pathmnist.random.final.sd}{0.0044}
\setnum{legacycal.pathmnist.random.final.cell}{0.0454\pm0.0044}
\setnum{legacycal.pathmnist.bemps.final.mean}{0.0458}
\setnum{legacycal.pathmnist.bemps.final.sd}{0.0066}
\setnum{legacycal.pathmnist.bemps.final.cell}{0.0458\pm0.0066}
\setnum{legacycal.pathmnist.wce.final.mean}{0.0437}
\setnum{legacycal.pathmnist.wce.final.sd}{0.0063}
\setnum{legacycal.pathmnist.wce.final.cell}{0.0437\pm0.0063}
\setnum{legacycal.pathmnist.legacy.final.mean}{0.0336}
\setnum{legacycal.pathmnist.legacy.final.sd}{0.0069}
\setnum{legacycal.pathmnist.legacy.final.cell}{\bestcell{0.0336\pm0.0069}}
\setnum{legacycal.pathmnist.final.delta}{-0.0122}
\setnum{legacycal.pathmnist.final.ci}{[-0.0160,\,-0.0083]}
\setnum{legacycal.pathmnist.final.redpct}{26.7}
\setnum{legacycal.pathmnist.final.relci}{[-34.8,\,-18.2]}
\setnum{legacycal.pathmnist.final.maxabs}{0.022}
\setnum{legacycal.decomp.pathmnist.n}{10}
\setnum{legacycal.decomp.pathmnist.bemps.aulc.mean}{0.0613}
\setnum{legacycal.decomp.pathmnist.bemps.aulc.sd}{0.0103}
\setnum{legacycal.decomp.pathmnist.bemps.aulc.cell}{0.0613\pm0.0103}
\setnum{legacycal.decomp.pathmnist.bemps.final.mean}{0.0458}
\setnum{legacycal.decomp.pathmnist.bemps.final.sd}{0.0066}
\setnum{legacycal.decomp.pathmnist.bemps.final.cell}{0.0458\pm0.0066}
\setnum{legacycal.decomp.pathmnist.dace.aulc.mean}{0.0611}
\setnum{legacycal.decomp.pathmnist.dace.aulc.sd}{0.0065}
\setnum{legacycal.decomp.pathmnist.dace.aulc.cell}{0.0611\pm0.0065}
\setnum{legacycal.decomp.pathmnist.dace.final.mean}{0.0440}
\setnum{legacycal.decomp.pathmnist.dace.final.sd}{0.0070}
\setnum{legacycal.decomp.pathmnist.dace.final.cell}{0.0440\pm0.0070}
\setnum{legacycal.decomp.pathmnist.badl.aulc.mean}{0.0419}
\setnum{legacycal.decomp.pathmnist.badl.aulc.sd}{0.0047}
\setnum{legacycal.decomp.pathmnist.badl.aulc.cell}{0.0419\pm0.0047}
\setnum{legacycal.decomp.pathmnist.badl.final.mean}{0.0326}
\setnum{legacycal.decomp.pathmnist.badl.final.sd}{0.0040}
\setnum{legacycal.decomp.pathmnist.badl.final.cell}{0.0326\pm0.0040}
\setnum{legacycal.decomp.pathmnist.brier.aulc.mean}{0.0418}
\setnum{legacycal.decomp.pathmnist.brier.aulc.sd}{0.0079}
\setnum{legacycal.decomp.pathmnist.brier.aulc.cell}{0.0418\pm0.0079}
\setnum{legacycal.decomp.pathmnist.brier.final.mean}{0.0385}
\setnum{legacycal.decomp.pathmnist.brier.final.sd}{0.0084}
\setnum{legacycal.decomp.pathmnist.brier.final.cell}{0.0385\pm0.0084}
\setnum{legacycal.decomp.pathmnist.legacy.aulc.mean}{0.0426}
\setnum{legacycal.decomp.pathmnist.legacy.aulc.sd}{0.0054}
\setnum{legacycal.decomp.pathmnist.legacy.aulc.cell}{0.0426\pm0.0054}
\setnum{legacycal.decomp.pathmnist.legacy.final.mean}{0.0336}
\setnum{legacycal.decomp.pathmnist.legacy.final.sd}{0.0069}
\setnum{legacycal.decomp.pathmnist.legacy.final.cell}{0.0336\pm0.0069}
\setnum{legacycal.decomp.pathmnist.acq_ce.aulc.delta}{-0.0002}
\setnum{legacycal.decomp.pathmnist.acq_ce.aulc.ci}{[-0.0056,\,+0.0047]}
\setnum{legacycal.decomp.pathmnist.acq_ce.aulc.redpct}{0.3}
\setnum{legacycal.decomp.pathmnist.acq_ce.aulc.relci}{[-9.1,\,+7.6]}
\setnum{legacycal.decomp.pathmnist.acq_ce.aulc.maxabs}{0.015}
\setnum{legacycal.decomp.pathmnist.acq_ce.final.delta}{-0.0018}
\setnum{legacycal.decomp.pathmnist.acq_ce.final.ci}{[-0.0081,\,+0.0043]}
\setnum{legacycal.decomp.pathmnist.acq_ce.final.redpct}{3.9}
\setnum{legacycal.decomp.pathmnist.acq_ce.final.relci}{[-17.7,\,+9.5]}
\setnum{legacycal.decomp.pathmnist.acq_ce.final.maxabs}{0.024}
\setnum{legacycal.decomp.pathmnist.acq_dl.aulc.delta}{+0.0007}
\setnum{legacycal.decomp.pathmnist.acq_dl.aulc.ci}{[-0.0022,\,+0.0036]}
\setnum{legacycal.decomp.pathmnist.acq_dl.aulc.redpct}{-1.6}
\setnum{legacycal.decomp.pathmnist.acq_dl.aulc.relci}{[-5.3,\,+8.6]}
\setnum{legacycal.decomp.pathmnist.acq_dl.aulc.maxabs}{0.0077}
\setnum{legacycal.decomp.pathmnist.acq_dl.final.delta}{+0.0009}
\setnum{legacycal.decomp.pathmnist.acq_dl.final.ci}{[-0.0030,\,+0.0046]}
\setnum{legacycal.decomp.pathmnist.acq_dl.final.redpct}{-2.9}
\setnum{legacycal.decomp.pathmnist.acq_dl.final.relci}{[-9.1,\,+14.2]}
\setnum{legacycal.decomp.pathmnist.acq_dl.final.maxabs}{0.011}
\setnum{legacycal.decomp.pathmnist.loss_bemps.aulc.delta}{-0.0193}
\setnum{legacycal.decomp.pathmnist.loss_bemps.aulc.ci}{[-0.0256,\,-0.0138]}
\setnum{legacycal.decomp.pathmnist.loss_bemps.aulc.redpct}{31.6}
\setnum{legacycal.decomp.pathmnist.loss_bemps.aulc.relci}{[-41.8,\,-22.6]}
\setnum{legacycal.decomp.pathmnist.loss_bemps.aulc.maxabs}{0.039}
\setnum{legacycal.decomp.pathmnist.loss_bemps.final.delta}{-0.0132}
\setnum{legacycal.decomp.pathmnist.loss_bemps.final.ci}{[-0.0176,\,-0.0090]}
\setnum{legacycal.decomp.pathmnist.loss_bemps.final.redpct}{28.8}
\setnum{legacycal.decomp.pathmnist.loss_bemps.final.relci}{[-38.5,\,-19.7]}
\setnum{legacycal.decomp.pathmnist.loss_bemps.final.maxabs}{0.026}
\setnum{legacycal.decomp.pathmnist.curvature.aulc.delta}{+0.0008}
\setnum{legacycal.decomp.pathmnist.curvature.aulc.ci}{[-0.0027,\,+0.0040]}
\setnum{legacycal.decomp.pathmnist.curvature.aulc.redpct}{-2.0}
\setnum{legacycal.decomp.pathmnist.curvature.aulc.relci}{[-6.5,\,+9.6]}
\setnum{legacycal.decomp.pathmnist.curvature.aulc.maxabs}{0.0096}
\setnum{legacycal.decomp.pathmnist.curvature.final.delta}{-0.0050}
\setnum{legacycal.decomp.pathmnist.curvature.final.ci}{[-0.0108,\,+0.0005]}
\setnum{legacycal.decomp.pathmnist.curvature.final.redpct}{12.9}
\setnum{legacycal.decomp.pathmnist.curvature.final.relci}{[-28.1,\,+1.2]}
\setnum{legacycal.decomp.pathmnist.curvature.final.maxabs}{0.023}
\setnum{legacycal.dermamnist.n}{10}
\setnum{legacycal.dermamnist.random.aulc.mean}{0.1401}
\setnum{legacycal.dermamnist.random.aulc.sd}{0.0059}
\setnum{legacycal.dermamnist.random.aulc.cell}{0.1401\pm0.0059}
\setnum{legacycal.dermamnist.bemps.aulc.mean}{0.1298}
\setnum{legacycal.dermamnist.bemps.aulc.sd}{0.0073}
\setnum{legacycal.dermamnist.bemps.aulc.cell}{0.1298\pm0.0073}
\setnum{legacycal.dermamnist.wce.aulc.mean}{0.1386}
\setnum{legacycal.dermamnist.wce.aulc.sd}{0.0075}
\setnum{legacycal.dermamnist.wce.aulc.cell}{0.1386\pm0.0075}
\setnum{legacycal.dermamnist.legacy.aulc.mean}{0.1103}
\setnum{legacycal.dermamnist.legacy.aulc.sd}{0.0058}
\setnum{legacycal.dermamnist.legacy.aulc.cell}{\bestcell{0.1103\pm0.0058}}
\setnum{legacycal.dermamnist.aulc.delta}{-0.0195}
\setnum{legacycal.dermamnist.aulc.ci}{[-0.0231,\,-0.0160]}
\setnum{legacycal.dermamnist.aulc.redpct}{15.0}
\setnum{legacycal.dermamnist.aulc.relci}{[-17.8,\,-12.3]}
\setnum{legacycal.dermamnist.aulc.maxabs}{0.028}
\setnum{legacycal.dermamnist.random.final.mean}{0.1396}
\setnum{legacycal.dermamnist.random.final.sd}{0.0085}
\setnum{legacycal.dermamnist.random.final.cell}{0.1396\pm0.0085}
\setnum{legacycal.dermamnist.bemps.final.mean}{0.1218}
\setnum{legacycal.dermamnist.bemps.final.sd}{0.0040}
\setnum{legacycal.dermamnist.bemps.final.cell}{0.1218\pm0.0040}
\setnum{legacycal.dermamnist.wce.final.mean}{0.1214}
\setnum{legacycal.dermamnist.wce.final.sd}{0.0066}
\setnum{legacycal.dermamnist.wce.final.cell}{0.1214\pm0.0066}
\setnum{legacycal.dermamnist.legacy.final.mean}{0.1003}
\setnum{legacycal.dermamnist.legacy.final.sd}{0.0043}
\setnum{legacycal.dermamnist.legacy.final.cell}{\bestcell{0.1003\pm0.0043}}
\setnum{legacycal.dermamnist.final.delta}{-0.0215}
\setnum{legacycal.dermamnist.final.ci}{[-0.0252,\,-0.0177]}
\setnum{legacycal.dermamnist.final.redpct}{17.7}
\setnum{legacycal.dermamnist.final.relci}{[-20.7,\,-14.5]}
\setnum{legacycal.dermamnist.final.maxabs}{0.029}
\setnum{legacycal.decomp.dermamnist.n}{10}
\setnum{legacycal.decomp.dermamnist.bemps.aulc.mean}{0.1298}
\setnum{legacycal.decomp.dermamnist.bemps.aulc.sd}{0.0073}
\setnum{legacycal.decomp.dermamnist.bemps.aulc.cell}{0.1298\pm0.0073}
\setnum{legacycal.decomp.dermamnist.bemps.final.mean}{0.1218}
\setnum{legacycal.decomp.dermamnist.bemps.final.sd}{0.0040}
\setnum{legacycal.decomp.dermamnist.bemps.final.cell}{0.1218\pm0.0040}
\setnum{legacycal.decomp.dermamnist.dace.aulc.mean}{0.1288}
\setnum{legacycal.decomp.dermamnist.dace.aulc.sd}{0.0069}
\setnum{legacycal.decomp.dermamnist.dace.aulc.cell}{0.1288\pm0.0069}
\setnum{legacycal.decomp.dermamnist.dace.final.mean}{0.1225}
\setnum{legacycal.decomp.dermamnist.dace.final.sd}{0.0075}
\setnum{legacycal.decomp.dermamnist.dace.final.cell}{0.1225\pm0.0075}
\setnum{legacycal.decomp.dermamnist.badl.aulc.mean}{0.1137}
\setnum{legacycal.decomp.dermamnist.badl.aulc.sd}{0.0064}
\setnum{legacycal.decomp.dermamnist.badl.aulc.cell}{0.1137\pm0.0064}
\setnum{legacycal.decomp.dermamnist.badl.final.mean}{0.0998}
\setnum{legacycal.decomp.dermamnist.badl.final.sd}{0.0054}
\setnum{legacycal.decomp.dermamnist.badl.final.cell}{0.0998\pm0.0054}
\setnum{legacycal.decomp.dermamnist.brier.aulc.mean}{0.1157}
\setnum{legacycal.decomp.dermamnist.brier.aulc.sd}{0.0053}
\setnum{legacycal.decomp.dermamnist.brier.aulc.cell}{0.1157\pm0.0053}
\setnum{legacycal.decomp.dermamnist.brier.final.mean}{0.1020}
\setnum{legacycal.decomp.dermamnist.brier.final.sd}{0.0057}
\setnum{legacycal.decomp.dermamnist.brier.final.cell}{0.1020\pm0.0057}
\setnum{legacycal.decomp.dermamnist.legacy.aulc.mean}{0.1103}
\setnum{legacycal.decomp.dermamnist.legacy.aulc.sd}{0.0058}
\setnum{legacycal.decomp.dermamnist.legacy.aulc.cell}{0.1103\pm0.0058}
\setnum{legacycal.decomp.dermamnist.legacy.final.mean}{0.1003}
\setnum{legacycal.decomp.dermamnist.legacy.final.sd}{0.0043}
\setnum{legacycal.decomp.dermamnist.legacy.final.cell}{0.1003\pm0.0043}
\setnum{legacycal.decomp.dermamnist.acq_ce.aulc.delta}{-0.0010}
\setnum{legacycal.decomp.dermamnist.acq_ce.aulc.ci}{[-0.0052,\,+0.0032]}
\setnum{legacycal.decomp.dermamnist.acq_ce.aulc.redpct}{0.8}
\setnum{legacycal.decomp.dermamnist.acq_ce.aulc.relci}{[-4.0,\,+2.5]}
\setnum{legacycal.decomp.dermamnist.acq_ce.aulc.maxabs}{0.011}
\setnum{legacycal.decomp.dermamnist.acq_ce.final.delta}{+0.0006}
\setnum{legacycal.decomp.dermamnist.acq_ce.final.ci}{[-0.0053,\,+0.0065]}
\setnum{legacycal.decomp.dermamnist.acq_ce.final.redpct}{-0.5}
\setnum{legacycal.decomp.dermamnist.acq_ce.final.relci}{[-4.4,\,+5.4]}
\setnum{legacycal.decomp.dermamnist.acq_ce.final.maxabs}{0.02}
\setnum{legacycal.decomp.dermamnist.acq_dl.aulc.delta}{-0.0034}
\setnum{legacycal.decomp.dermamnist.acq_dl.aulc.ci}{[-0.0054,\,-0.0012]}
\setnum{legacycal.decomp.dermamnist.acq_dl.aulc.redpct}{3.0}
\setnum{legacycal.decomp.dermamnist.acq_dl.aulc.relci}{[-4.8,\,-1.1]}
\setnum{legacycal.decomp.dermamnist.acq_dl.aulc.maxabs}{0.0077}
\setnum{legacycal.decomp.dermamnist.acq_dl.final.delta}{+0.0005}
\setnum{legacycal.decomp.dermamnist.acq_dl.final.ci}{[-0.0021,\,+0.0030]}
\setnum{legacycal.decomp.dermamnist.acq_dl.final.redpct}{-0.5}
\setnum{legacycal.decomp.dermamnist.acq_dl.final.relci}{[-2.1,\,+3.0]}
\setnum{legacycal.decomp.dermamnist.acq_dl.final.maxabs}{0.0062}
\setnum{legacycal.decomp.dermamnist.loss_bemps.aulc.delta}{-0.0161}
\setnum{legacycal.decomp.dermamnist.loss_bemps.aulc.ci}{[-0.0204,\,-0.0118]}
\setnum{legacycal.decomp.dermamnist.loss_bemps.aulc.redpct}{12.4}
\setnum{legacycal.decomp.dermamnist.loss_bemps.aulc.relci}{[-15.7,\,-9.1]}
\setnum{legacycal.decomp.dermamnist.loss_bemps.aulc.maxabs}{0.026}
\setnum{legacycal.decomp.dermamnist.loss_bemps.final.delta}{-0.0220}
\setnum{legacycal.decomp.dermamnist.loss_bemps.final.ci}{[-0.0265,\,-0.0175]}
\setnum{legacycal.decomp.dermamnist.loss_bemps.final.redpct}{18.1}
\setnum{legacycal.decomp.dermamnist.loss_bemps.final.relci}{[-21.8,\,-14.4]}
\setnum{legacycal.decomp.dermamnist.loss_bemps.final.maxabs}{0.034}
\setnum{legacycal.decomp.dermamnist.curvature.aulc.delta}{-0.0054}
\setnum{legacycal.decomp.dermamnist.curvature.aulc.ci}{[-0.0088,\,-0.0022]}
\setnum{legacycal.decomp.dermamnist.curvature.aulc.redpct}{4.6}
\setnum{legacycal.decomp.dermamnist.curvature.aulc.relci}{[-7.6,\,-1.9]}
\setnum{legacycal.decomp.dermamnist.curvature.aulc.maxabs}{0.016}
\setnum{legacycal.decomp.dermamnist.curvature.final.delta}{-0.0017}
\setnum{legacycal.decomp.dermamnist.curvature.final.ci}{[-0.0059,\,+0.0028]}
\setnum{legacycal.decomp.dermamnist.curvature.final.redpct}{1.6}
\setnum{legacycal.decomp.dermamnist.curvature.final.relci}{[-5.7,\,+2.7]}
\setnum{legacycal.decomp.dermamnist.curvature.final.maxabs}{0.012}
\setnum{legacycal.bloodmnist.n}{10}
\setnum{legacycal.bloodmnist.random.aulc.mean}{0.0372}
\setnum{legacycal.bloodmnist.random.aulc.sd}{0.0037}
\setnum{legacycal.bloodmnist.random.aulc.cell}{0.0372\pm0.0037}
\setnum{legacycal.bloodmnist.bemps.aulc.mean}{0.0253}
\setnum{legacycal.bloodmnist.bemps.aulc.sd}{0.0023}
\setnum{legacycal.bloodmnist.bemps.aulc.cell}{0.0253\pm0.0023}
\setnum{legacycal.bloodmnist.wce.aulc.mean}{0.0261}
\setnum{legacycal.bloodmnist.wce.aulc.sd}{0.0024}
\setnum{legacycal.bloodmnist.wce.aulc.cell}{0.0261\pm0.0024}
\setnum{legacycal.bloodmnist.legacy.aulc.mean}{0.0214}
\setnum{legacycal.bloodmnist.legacy.aulc.sd}{0.0029}
\setnum{legacycal.bloodmnist.legacy.aulc.cell}{\bestcell{0.0214\pm0.0029}}
\setnum{legacycal.bloodmnist.aulc.delta}{-0.0039}
\setnum{legacycal.bloodmnist.aulc.ci}{[-0.0055,\,-0.0024]}
\setnum{legacycal.bloodmnist.aulc.redpct}{15.5}
\setnum{legacycal.bloodmnist.aulc.relci}{[-21.8,\,-9.5]}
\setnum{legacycal.bloodmnist.aulc.maxabs}{0.0092}
\setnum{legacycal.bloodmnist.random.final.mean}{0.0304}
\setnum{legacycal.bloodmnist.random.final.sd}{0.0045}
\setnum{legacycal.bloodmnist.random.final.cell}{0.0304\pm0.0045}
\setnum{legacycal.bloodmnist.bemps.final.mean}{0.0150}
\setnum{legacycal.bloodmnist.bemps.final.sd}{0.0016}
\setnum{legacycal.bloodmnist.bemps.final.cell}{\bestcell{0.0150\pm0.0016}}
\setnum{legacycal.bloodmnist.wce.final.mean}{0.0182}
\setnum{legacycal.bloodmnist.wce.final.sd}{0.0026}
\setnum{legacycal.bloodmnist.wce.final.cell}{0.0182\pm0.0026}
\setnum{legacycal.bloodmnist.legacy.final.mean}{0.0163}
\setnum{legacycal.bloodmnist.legacy.final.sd}{0.0019}
\setnum{legacycal.bloodmnist.legacy.final.cell}{0.0163\pm0.0019}
\setnum{legacycal.bloodmnist.final.delta}{+0.0013}
\setnum{legacycal.bloodmnist.final.ci}{[-0.0003,\,+0.0030]}
\setnum{legacycal.bloodmnist.final.redpct}{-8.8}
\setnum{legacycal.bloodmnist.final.relci}{[-2.0,\,+19.7]}
\setnum{legacycal.bloodmnist.final.maxabs}{0.0056}
\setnum{legacycal.decomp.bloodmnist.n}{10}
\setnum{legacycal.decomp.bloodmnist.bemps.aulc.mean}{0.0253}
\setnum{legacycal.decomp.bloodmnist.bemps.aulc.sd}{0.0023}
\setnum{legacycal.decomp.bloodmnist.bemps.aulc.cell}{0.0253\pm0.0023}
\setnum{legacycal.decomp.bloodmnist.bemps.final.mean}{0.0150}
\setnum{legacycal.decomp.bloodmnist.bemps.final.sd}{0.0016}
\setnum{legacycal.decomp.bloodmnist.bemps.final.cell}{0.0150\pm0.0016}
\setnum{legacycal.decomp.bloodmnist.dace.aulc.mean}{0.0255}
\setnum{legacycal.decomp.bloodmnist.dace.aulc.sd}{0.0027}
\setnum{legacycal.decomp.bloodmnist.dace.aulc.cell}{0.0255\pm0.0027}
\setnum{legacycal.decomp.bloodmnist.dace.final.mean}{0.0164}
\setnum{legacycal.decomp.bloodmnist.dace.final.sd}{0.0035}
\setnum{legacycal.decomp.bloodmnist.dace.final.cell}{0.0164\pm0.0035}
\setnum{legacycal.decomp.bloodmnist.badl.aulc.mean}{0.0212}
\setnum{legacycal.decomp.bloodmnist.badl.aulc.sd}{0.0026}
\setnum{legacycal.decomp.bloodmnist.badl.aulc.cell}{0.0212\pm0.0026}
\setnum{legacycal.decomp.bloodmnist.badl.final.mean}{0.0126}
\setnum{legacycal.decomp.bloodmnist.badl.final.sd}{0.0017}
\setnum{legacycal.decomp.bloodmnist.badl.final.cell}{0.0126\pm0.0017}
\setnum{legacycal.decomp.bloodmnist.brier.aulc.mean}{0.0207}
\setnum{legacycal.decomp.bloodmnist.brier.aulc.sd}{0.0026}
\setnum{legacycal.decomp.bloodmnist.brier.aulc.cell}{0.0207\pm0.0026}
\setnum{legacycal.decomp.bloodmnist.brier.final.mean}{0.0145}
\setnum{legacycal.decomp.bloodmnist.brier.final.sd}{0.0023}
\setnum{legacycal.decomp.bloodmnist.brier.final.cell}{0.0145\pm0.0023}
\setnum{legacycal.decomp.bloodmnist.legacy.aulc.mean}{0.0214}
\setnum{legacycal.decomp.bloodmnist.legacy.aulc.sd}{0.0029}
\setnum{legacycal.decomp.bloodmnist.legacy.aulc.cell}{0.0214\pm0.0029}
\setnum{legacycal.decomp.bloodmnist.legacy.final.mean}{0.0163}
\setnum{legacycal.decomp.bloodmnist.legacy.final.sd}{0.0019}
\setnum{legacycal.decomp.bloodmnist.legacy.final.cell}{0.0163\pm0.0019}
\setnum{legacycal.decomp.bloodmnist.acq_ce.aulc.delta}{+0.0002}
\setnum{legacycal.decomp.bloodmnist.acq_ce.aulc.ci}{[-0.0011,\,+0.0014]}
\setnum{legacycal.decomp.bloodmnist.acq_ce.aulc.redpct}{-0.9}
\setnum{legacycal.decomp.bloodmnist.acq_ce.aulc.relci}{[-4.4,\,+5.6]}
\setnum{legacycal.decomp.bloodmnist.acq_ce.aulc.maxabs}{0.0044}
\setnum{legacycal.decomp.bloodmnist.acq_ce.final.delta}{+0.0014}
\setnum{legacycal.decomp.bloodmnist.acq_ce.final.ci}{[-0.0008,\,+0.0042]}
\setnum{legacycal.decomp.bloodmnist.acq_ce.final.redpct}{-9.5}
\setnum{legacycal.decomp.bloodmnist.acq_ce.final.relci}{[-5.4,\,+27.8]}
\setnum{legacycal.decomp.bloodmnist.acq_ce.final.maxabs}{0.012}
\setnum{legacycal.decomp.bloodmnist.acq_dl.aulc.delta}{+0.0002}
\setnum{legacycal.decomp.bloodmnist.acq_dl.aulc.ci}{[-0.0015,\,+0.0020]}
\setnum{legacycal.decomp.bloodmnist.acq_dl.aulc.redpct}{-1.0}
\setnum{legacycal.decomp.bloodmnist.acq_dl.aulc.relci}{[-7.1,\,+9.3]}
\setnum{legacycal.decomp.bloodmnist.acq_dl.aulc.maxabs}{0.006}
\setnum{legacycal.decomp.bloodmnist.acq_dl.final.delta}{+0.0037}
\setnum{legacycal.decomp.bloodmnist.acq_dl.final.ci}{[+0.0021,\,+0.0054]}
\setnum{legacycal.decomp.bloodmnist.acq_dl.final.redpct}{-29.6}
\setnum{legacycal.decomp.bloodmnist.acq_dl.final.relci}{[+16.6,\,+42.5]}
\setnum{legacycal.decomp.bloodmnist.acq_dl.final.maxabs}{0.0081}
\setnum{legacycal.decomp.bloodmnist.loss_bemps.aulc.delta}{-0.0041}
\setnum{legacycal.decomp.bloodmnist.loss_bemps.aulc.ci}{[-0.0056,\,-0.0026]}
\setnum{legacycal.decomp.bloodmnist.loss_bemps.aulc.redpct}{16.3}
\setnum{legacycal.decomp.bloodmnist.loss_bemps.aulc.relci}{[-22.1,\,-10.4]}
\setnum{legacycal.decomp.bloodmnist.loss_bemps.aulc.maxabs}{0.0088}
\setnum{legacycal.decomp.bloodmnist.loss_bemps.final.delta}{-0.0024}
\setnum{legacycal.decomp.bloodmnist.loss_bemps.final.ci}{[-0.0037,\,-0.0012]}
\setnum{legacycal.decomp.bloodmnist.loss_bemps.final.redpct}{16.1}
\setnum{legacycal.decomp.bloodmnist.loss_bemps.final.relci}{[-24.7,\,-8.1]}
\setnum{legacycal.decomp.bloodmnist.loss_bemps.final.maxabs}{0.0061}
\setnum{legacycal.decomp.bloodmnist.curvature.aulc.delta}{+0.0007}
\setnum{legacycal.decomp.bloodmnist.curvature.aulc.ci}{[-0.0014,\,+0.0029]}
\setnum{legacycal.decomp.bloodmnist.curvature.aulc.redpct}{-3.2}
\setnum{legacycal.decomp.bloodmnist.curvature.aulc.relci}{[-7.0,\,+14.2]}
\setnum{legacycal.decomp.bloodmnist.curvature.aulc.maxabs}{0.0084}
\setnum{legacycal.decomp.bloodmnist.curvature.final.delta}{+0.0018}
\setnum{legacycal.decomp.bloodmnist.curvature.final.ci}{[-0.0000,\,+0.0036]}
\setnum{legacycal.decomp.bloodmnist.curvature.final.redpct}{-12.4}
\setnum{legacycal.decomp.bloodmnist.curvature.final.relci}{[-0.1,\,+24.7]}
\setnum{legacycal.decomp.bloodmnist.curvature.final.maxabs}{0.0074}
\setnum{legacycal.pneumoniamnist.n}{10}
\setnum{legacycal.pneumoniamnist.random.aulc.mean}{0.1200}
\setnum{legacycal.pneumoniamnist.random.aulc.sd}{0.0132}
\setnum{legacycal.pneumoniamnist.random.aulc.cell}{0.1200\pm0.0132}
\setnum{legacycal.pneumoniamnist.bemps.aulc.mean}{0.1124}
\setnum{legacycal.pneumoniamnist.bemps.aulc.sd}{0.0054}
\setnum{legacycal.pneumoniamnist.bemps.aulc.cell}{0.1124\pm0.0054}
\setnum{legacycal.pneumoniamnist.wce.aulc.mean}{0.1232}
\setnum{legacycal.pneumoniamnist.wce.aulc.sd}{0.0051}
\setnum{legacycal.pneumoniamnist.wce.aulc.cell}{0.1232\pm0.0051}
\setnum{legacycal.pneumoniamnist.legacy.aulc.mean}{0.1085}
\setnum{legacycal.pneumoniamnist.legacy.aulc.sd}{0.0039}
\setnum{legacycal.pneumoniamnist.legacy.aulc.cell}{\bestcell{0.1085\pm0.0039}}
\setnum{legacycal.pneumoniamnist.aulc.delta}{-0.0040}
\setnum{legacycal.pneumoniamnist.aulc.ci}{[-0.0074,\,-0.0008]}
\setnum{legacycal.pneumoniamnist.aulc.redpct}{3.5}
\setnum{legacycal.pneumoniamnist.aulc.relci}{[-6.6,\,-0.8]}
\setnum{legacycal.pneumoniamnist.aulc.maxabs}{0.015}
\setnum{legacycal.pneumoniamnist.random.final.mean}{0.1199}
\setnum{legacycal.pneumoniamnist.random.final.sd}{0.0154}
\setnum{legacycal.pneumoniamnist.random.final.cell}{0.1199\pm0.0154}
\setnum{legacycal.pneumoniamnist.bemps.final.mean}{0.1106}
\setnum{legacycal.pneumoniamnist.bemps.final.sd}{0.0062}
\setnum{legacycal.pneumoniamnist.bemps.final.cell}{0.1106\pm0.0062}
\setnum{legacycal.pneumoniamnist.wce.final.mean}{0.1144}
\setnum{legacycal.pneumoniamnist.wce.final.sd}{0.0064}
\setnum{legacycal.pneumoniamnist.wce.final.cell}{0.1144\pm0.0064}
\setnum{legacycal.pneumoniamnist.legacy.final.mean}{0.1046}
\setnum{legacycal.pneumoniamnist.legacy.final.sd}{0.0055}
\setnum{legacycal.pneumoniamnist.legacy.final.cell}{\bestcell{0.1046\pm0.0055}}
\setnum{legacycal.pneumoniamnist.final.delta}{-0.0060}
\setnum{legacycal.pneumoniamnist.final.ci}{[-0.0111,\,-0.0001]}
\setnum{legacycal.pneumoniamnist.final.redpct}{5.4}
\setnum{legacycal.pneumoniamnist.final.relci}{[-10.1,\,-0.1]}
\setnum{legacycal.pneumoniamnist.final.maxabs}{0.02}
\setnum{legacycal.decomp.pneumoniamnist.n}{10}
\setnum{legacycal.decomp.pneumoniamnist.bemps.aulc.mean}{0.1124}
\setnum{legacycal.decomp.pneumoniamnist.bemps.aulc.sd}{0.0054}
\setnum{legacycal.decomp.pneumoniamnist.bemps.aulc.cell}{0.1124\pm0.0054}
\setnum{legacycal.decomp.pneumoniamnist.bemps.final.mean}{0.1106}
\setnum{legacycal.decomp.pneumoniamnist.bemps.final.sd}{0.0062}
\setnum{legacycal.decomp.pneumoniamnist.bemps.final.cell}{0.1106\pm0.0062}
\setnum{legacycal.decomp.pneumoniamnist.dace.aulc.mean}{0.1124}
\setnum{legacycal.decomp.pneumoniamnist.dace.aulc.sd}{0.0054}
\setnum{legacycal.decomp.pneumoniamnist.dace.aulc.cell}{0.1124\pm0.0054}
\setnum{legacycal.decomp.pneumoniamnist.dace.final.mean}{0.1106}
\setnum{legacycal.decomp.pneumoniamnist.dace.final.sd}{0.0062}
\setnum{legacycal.decomp.pneumoniamnist.dace.final.cell}{0.1106\pm0.0062}
\setnum{legacycal.decomp.pneumoniamnist.badl.aulc.mean}{0.1085}
\setnum{legacycal.decomp.pneumoniamnist.badl.aulc.sd}{0.0039}
\setnum{legacycal.decomp.pneumoniamnist.badl.aulc.cell}{0.1085\pm0.0039}
\setnum{legacycal.decomp.pneumoniamnist.badl.final.mean}{0.1046}
\setnum{legacycal.decomp.pneumoniamnist.badl.final.sd}{0.0055}
\setnum{legacycal.decomp.pneumoniamnist.badl.final.cell}{0.1046\pm0.0055}
\setnum{legacycal.decomp.pneumoniamnist.brier.aulc.mean}{0.1072}
\setnum{legacycal.decomp.pneumoniamnist.brier.aulc.sd}{0.0052}
\setnum{legacycal.decomp.pneumoniamnist.brier.aulc.cell}{0.1072\pm0.0052}
\setnum{legacycal.decomp.pneumoniamnist.brier.final.mean}{0.1046}
\setnum{legacycal.decomp.pneumoniamnist.brier.final.sd}{0.0034}
\setnum{legacycal.decomp.pneumoniamnist.brier.final.cell}{0.1046\pm0.0034}
\setnum{legacycal.decomp.pneumoniamnist.legacy.aulc.mean}{0.1085}
\setnum{legacycal.decomp.pneumoniamnist.legacy.aulc.sd}{0.0039}
\setnum{legacycal.decomp.pneumoniamnist.legacy.aulc.cell}{0.1085\pm0.0039}
\setnum{legacycal.decomp.pneumoniamnist.legacy.final.mean}{0.1046}
\setnum{legacycal.decomp.pneumoniamnist.legacy.final.sd}{0.0055}
\setnum{legacycal.decomp.pneumoniamnist.legacy.final.cell}{0.1046\pm0.0055}
\setnum{legacycal.decomp.pneumoniamnist.acq_ce.aulc.delta}{+0.0000}
\setnum{legacycal.decomp.pneumoniamnist.acq_ce.aulc.ci}{[+0.0000,\,+0.0000]}
\setnum{legacycal.decomp.pneumoniamnist.acq_ce.aulc.redpct}{-0.0}
\setnum{legacycal.decomp.pneumoniamnist.acq_ce.aulc.relci}{[+0.0,\,+0.0]}
\setnum{legacycal.decomp.pneumoniamnist.acq_ce.aulc.maxabs}{0}
\setnum{legacycal.decomp.pneumoniamnist.acq_ce.final.delta}{+0.0000}
\setnum{legacycal.decomp.pneumoniamnist.acq_ce.final.ci}{[+0.0000,\,+0.0000]}
\setnum{legacycal.decomp.pneumoniamnist.acq_ce.final.redpct}{-0.0}
\setnum{legacycal.decomp.pneumoniamnist.acq_ce.final.relci}{[+0.0,\,+0.0]}
\setnum{legacycal.decomp.pneumoniamnist.acq_ce.final.maxabs}{0}
\setnum{legacycal.decomp.pneumoniamnist.acq_dl.aulc.delta}{+0.0000}
\setnum{legacycal.decomp.pneumoniamnist.acq_dl.aulc.ci}{[+0.0000,\,+0.0000]}
\setnum{legacycal.decomp.pneumoniamnist.acq_dl.aulc.redpct}{-0.0}
\setnum{legacycal.decomp.pneumoniamnist.acq_dl.aulc.relci}{[+0.0,\,+0.0]}
\setnum{legacycal.decomp.pneumoniamnist.acq_dl.aulc.maxabs}{0}
\setnum{legacycal.decomp.pneumoniamnist.acq_dl.final.delta}{+0.0000}
\setnum{legacycal.decomp.pneumoniamnist.acq_dl.final.ci}{[+0.0000,\,+0.0000]}
\setnum{legacycal.decomp.pneumoniamnist.acq_dl.final.redpct}{-0.0}
\setnum{legacycal.decomp.pneumoniamnist.acq_dl.final.relci}{[+0.0,\,+0.0]}
\setnum{legacycal.decomp.pneumoniamnist.acq_dl.final.maxabs}{0}
\setnum{legacycal.decomp.pneumoniamnist.loss_bemps.aulc.delta}{-0.0040}
\setnum{legacycal.decomp.pneumoniamnist.loss_bemps.aulc.ci}{[-0.0074,\,-0.0008]}
\setnum{legacycal.decomp.pneumoniamnist.loss_bemps.aulc.redpct}{3.5}
\setnum{legacycal.decomp.pneumoniamnist.loss_bemps.aulc.relci}{[-6.6,\,-0.8]}
\setnum{legacycal.decomp.pneumoniamnist.loss_bemps.aulc.maxabs}{0.015}
\setnum{legacycal.decomp.pneumoniamnist.loss_bemps.final.delta}{-0.0060}
\setnum{legacycal.decomp.pneumoniamnist.loss_bemps.final.ci}{[-0.0111,\,-0.0001]}
\setnum{legacycal.decomp.pneumoniamnist.loss_bemps.final.redpct}{5.4}
\setnum{legacycal.decomp.pneumoniamnist.loss_bemps.final.relci}{[-10.1,\,-0.1]}
\setnum{legacycal.decomp.pneumoniamnist.loss_bemps.final.maxabs}{0.02}
\setnum{legacycal.decomp.pneumoniamnist.curvature.aulc.delta}{+0.0013}
\setnum{legacycal.decomp.pneumoniamnist.curvature.aulc.ci}{[-0.0024,\,+0.0046]}
\setnum{legacycal.decomp.pneumoniamnist.curvature.aulc.redpct}{-1.2}
\setnum{legacycal.decomp.pneumoniamnist.curvature.aulc.relci}{[-2.2,\,+4.3]}
\setnum{legacycal.decomp.pneumoniamnist.curvature.aulc.maxabs}{0.01}
\setnum{legacycal.decomp.pneumoniamnist.curvature.final.delta}{+0.0000}
\setnum{legacycal.decomp.pneumoniamnist.curvature.final.ci}{[-0.0029,\,+0.0029]}
\setnum{legacycal.decomp.pneumoniamnist.curvature.final.redpct}{-0.0}
\setnum{legacycal.decomp.pneumoniamnist.curvature.final.relci}{[-2.8,\,+2.8]}
\setnum{legacycal.decomp.pneumoniamnist.curvature.final.maxabs}{0.0086}
\setnum{legacycal.retinamnist.n}{5}
\setnum{legacycal.retinamnist.random.aulc.mean}{0.3140}
\setnum{legacycal.retinamnist.random.aulc.sd}{0.0080}
\setnum{legacycal.retinamnist.random.aulc.cell}{0.3140\pm0.0080}
\setnum{legacycal.retinamnist.bemps.aulc.mean}{0.3244}
\setnum{legacycal.retinamnist.bemps.aulc.sd}{0.0241}
\setnum{legacycal.retinamnist.bemps.aulc.cell}{0.3244\pm0.0241}
\setnum{legacycal.retinamnist.wce.aulc.mean}{0.3104}
\setnum{legacycal.retinamnist.wce.aulc.sd}{0.0267}
\setnum{legacycal.retinamnist.wce.aulc.cell}{0.3104\pm0.0267}
\setnum{legacycal.retinamnist.legacy.aulc.mean}{0.3008}
\setnum{legacycal.retinamnist.legacy.aulc.sd}{0.0185}
\setnum{legacycal.retinamnist.legacy.aulc.cell}{\bestcell{0.3008\pm0.0185}}
\setnum{legacycal.retinamnist.aulc.delta}{-0.0236}
\setnum{legacycal.retinamnist.aulc.ci}{[-0.0351,\,-0.0112]}
\setnum{legacycal.retinamnist.aulc.redpct}{7.3}
\setnum{legacycal.retinamnist.aulc.relci}{[-10.8,\,-3.4]}
\setnum{legacycal.retinamnist.aulc.maxabs}{0.039}
\setnum{legacycal.retinamnist.random.final.mean}{0.3107}
\setnum{legacycal.retinamnist.random.final.sd}{0.0196}
\setnum{legacycal.retinamnist.random.final.cell}{0.3107\pm0.0196}
\setnum{legacycal.retinamnist.bemps.final.mean}{0.3381}
\setnum{legacycal.retinamnist.bemps.final.sd}{0.0190}
\setnum{legacycal.retinamnist.bemps.final.cell}{0.3381\pm0.0190}
\setnum{legacycal.retinamnist.wce.final.mean}{0.3102}
\setnum{legacycal.retinamnist.wce.final.sd}{0.0283}
\setnum{legacycal.retinamnist.wce.final.cell}{\bestcell{0.3102\pm0.0283}}
\setnum{legacycal.retinamnist.legacy.final.mean}{0.3102}
\setnum{legacycal.retinamnist.legacy.final.sd}{0.0100}
\setnum{legacycal.retinamnist.legacy.final.cell}{0.3102\pm0.0100}
\setnum{legacycal.retinamnist.final.delta}{-0.0279}
\setnum{legacycal.retinamnist.final.ci}{[-0.0469,\,-0.0128]}
\setnum{legacycal.retinamnist.final.redpct}{8.2}
\setnum{legacycal.retinamnist.final.relci}{[-13.9,\,-3.8]}
\setnum{legacycal.retinamnist.final.maxabs}{0.063}
\setnum{legacycal.decomp.retinamnist.n}{5}
\setnum{legacycal.decomp.retinamnist.bemps.aulc.mean}{0.3244}
\setnum{legacycal.decomp.retinamnist.bemps.aulc.sd}{0.0241}
\setnum{legacycal.decomp.retinamnist.bemps.aulc.cell}{0.3244\pm0.0241}
\setnum{legacycal.decomp.retinamnist.bemps.final.mean}{0.3381}
\setnum{legacycal.decomp.retinamnist.bemps.final.sd}{0.0190}
\setnum{legacycal.decomp.retinamnist.bemps.final.cell}{0.3381\pm0.0190}
\setnum{legacycal.decomp.retinamnist.dace.aulc.mean}{0.3165}
\setnum{legacycal.decomp.retinamnist.dace.aulc.sd}{0.0228}
\setnum{legacycal.decomp.retinamnist.dace.aulc.cell}{0.3165\pm0.0228}
\setnum{legacycal.decomp.retinamnist.dace.final.mean}{0.3214}
\setnum{legacycal.decomp.retinamnist.dace.final.sd}{0.0081}
\setnum{legacycal.decomp.retinamnist.dace.final.cell}{0.3214\pm0.0081}
\setnum{legacycal.decomp.retinamnist.badl.aulc.mean}{0.2900}
\setnum{legacycal.decomp.retinamnist.badl.aulc.sd}{0.0143}
\setnum{legacycal.decomp.retinamnist.badl.aulc.cell}{0.2900\pm0.0143}
\setnum{legacycal.decomp.retinamnist.badl.final.mean}{0.2994}
\setnum{legacycal.decomp.retinamnist.badl.final.sd}{0.0145}
\setnum{legacycal.decomp.retinamnist.badl.final.cell}{0.2994\pm0.0145}
\setnum{legacycal.decomp.retinamnist.brier.aulc.mean}{0.3098}
\setnum{legacycal.decomp.retinamnist.brier.aulc.sd}{0.0175}
\setnum{legacycal.decomp.retinamnist.brier.aulc.cell}{0.3098\pm0.0175}
\setnum{legacycal.decomp.retinamnist.brier.final.mean}{0.3062}
\setnum{legacycal.decomp.retinamnist.brier.final.sd}{0.0173}
\setnum{legacycal.decomp.retinamnist.brier.final.cell}{0.3062\pm0.0173}
\setnum{legacycal.decomp.retinamnist.legacy.aulc.mean}{0.3008}
\setnum{legacycal.decomp.retinamnist.legacy.aulc.sd}{0.0185}
\setnum{legacycal.decomp.retinamnist.legacy.aulc.cell}{0.3008\pm0.0185}
\setnum{legacycal.decomp.retinamnist.legacy.final.mean}{0.3102}
\setnum{legacycal.decomp.retinamnist.legacy.final.sd}{0.0100}
\setnum{legacycal.decomp.retinamnist.legacy.final.cell}{0.3102\pm0.0100}
\setnum{legacycal.decomp.retinamnist.acq_ce.aulc.delta}{-0.0079}
\setnum{legacycal.decomp.retinamnist.acq_ce.aulc.ci}{[-0.0277,\,+0.0099]}
\setnum{legacycal.decomp.retinamnist.acq_ce.aulc.redpct}{2.4}
\setnum{legacycal.decomp.retinamnist.acq_ce.aulc.relci}{[-8.5,\,+3.1]}
\setnum{legacycal.decomp.retinamnist.acq_ce.aulc.maxabs}{0.045}
\setnum{legacycal.decomp.retinamnist.acq_ce.final.delta}{-0.0167}
\setnum{legacycal.decomp.retinamnist.acq_ce.final.ci}{[-0.0343,\,+0.0028]}
\setnum{legacycal.decomp.retinamnist.acq_ce.final.redpct}{4.9}
\setnum{legacycal.decomp.retinamnist.acq_ce.final.relci}{[-10.1,\,+0.8]}
\setnum{legacycal.decomp.retinamnist.acq_ce.final.maxabs}{0.047}
\setnum{legacycal.decomp.retinamnist.acq_dl.aulc.delta}{+0.0108}
\setnum{legacycal.decomp.retinamnist.acq_dl.aulc.ci}{[+0.0025,\,+0.0194]}
\setnum{legacycal.decomp.retinamnist.acq_dl.aulc.redpct}{-3.7}
\setnum{legacycal.decomp.retinamnist.acq_dl.aulc.relci}{[+0.9,\,+6.7]}
\setnum{legacycal.decomp.retinamnist.acq_dl.aulc.maxabs}{0.023}
\setnum{legacycal.decomp.retinamnist.acq_dl.final.delta}{+0.0108}
\setnum{legacycal.decomp.retinamnist.acq_dl.final.ci}{[-0.0015,\,+0.0236]}
\setnum{legacycal.decomp.retinamnist.acq_dl.final.redpct}{-3.6}
\setnum{legacycal.decomp.retinamnist.acq_dl.final.relci}{[-0.5,\,+7.9]}
\setnum{legacycal.decomp.retinamnist.acq_dl.final.maxabs}{0.03}
\setnum{legacycal.decomp.retinamnist.loss_bemps.aulc.delta}{-0.0344}
\setnum{legacycal.decomp.retinamnist.loss_bemps.aulc.ci}{[-0.0477,\,-0.0201]}
\setnum{legacycal.decomp.retinamnist.loss_bemps.aulc.redpct}{10.6}
\setnum{legacycal.decomp.retinamnist.loss_bemps.aulc.relci}{[-14.7,\,-6.2]}
\setnum{legacycal.decomp.retinamnist.loss_bemps.aulc.maxabs}{0.057}
\setnum{legacycal.decomp.retinamnist.loss_bemps.final.delta}{-0.0387}
\setnum{legacycal.decomp.retinamnist.loss_bemps.final.ci}{[-0.0536,\,-0.0238]}
\setnum{legacycal.decomp.retinamnist.loss_bemps.final.redpct}{11.5}
\setnum{legacycal.decomp.retinamnist.loss_bemps.final.relci}{[-15.9,\,-7.0]}
\setnum{legacycal.decomp.retinamnist.loss_bemps.final.maxabs}{0.062}
\setnum{legacycal.decomp.retinamnist.curvature.aulc.delta}{-0.0090}
\setnum{legacycal.decomp.retinamnist.curvature.aulc.ci}{[-0.0204,\,+0.0075]}
\setnum{legacycal.decomp.retinamnist.curvature.aulc.redpct}{2.9}
\setnum{legacycal.decomp.retinamnist.curvature.aulc.relci}{[-6.6,\,+2.4]}
\setnum{legacycal.decomp.retinamnist.curvature.aulc.maxabs}{0.024}
\setnum{legacycal.decomp.retinamnist.curvature.final.delta}{+0.0041}
\setnum{legacycal.decomp.retinamnist.curvature.final.ci}{[-0.0167,\,+0.0228]}
\setnum{legacycal.decomp.retinamnist.curvature.final.redpct}{-1.3}
\setnum{legacycal.decomp.retinamnist.curvature.final.relci}{[-5.4,\,+7.5]}
\setnum{legacycal.decomp.retinamnist.curvature.final.maxabs}{0.035}
\setnum{legacycal.octmnist.n}{5}
\setnum{legacycal.octmnist.random.aulc.mean}{0.1935}
\setnum{legacycal.octmnist.random.aulc.sd}{0.0127}
\setnum{legacycal.octmnist.random.aulc.cell}{0.1935\pm0.0127}
\setnum{legacycal.octmnist.bemps.aulc.mean}{0.1964}
\setnum{legacycal.octmnist.bemps.aulc.sd}{0.0082}
\setnum{legacycal.octmnist.bemps.aulc.cell}{0.1964\pm0.0082}
\setnum{legacycal.octmnist.wce.aulc.mean}{0.2036}
\setnum{legacycal.octmnist.wce.aulc.sd}{0.0107}
\setnum{legacycal.octmnist.wce.aulc.cell}{0.2036\pm0.0107}
\setnum{legacycal.octmnist.legacy.aulc.mean}{0.1764}
\setnum{legacycal.octmnist.legacy.aulc.sd}{0.0079}
\setnum{legacycal.octmnist.legacy.aulc.cell}{\bestcell{0.1764\pm0.0079}}
\setnum{legacycal.octmnist.aulc.delta}{-0.0200}
\setnum{legacycal.octmnist.aulc.ci}{[-0.0261,\,-0.0147]}
\setnum{legacycal.octmnist.aulc.redpct}{10.2}
\setnum{legacycal.octmnist.aulc.relci}{[-13.3,\,-7.5]}
\setnum{legacycal.octmnist.aulc.maxabs}{0.031}
\setnum{legacycal.octmnist.random.final.mean}{0.2070}
\setnum{legacycal.octmnist.random.final.sd}{0.0153}
\setnum{legacycal.octmnist.random.final.cell}{0.2070\pm0.0153}
\setnum{legacycal.octmnist.bemps.final.mean}{0.1922}
\setnum{legacycal.octmnist.bemps.final.sd}{0.0130}
\setnum{legacycal.octmnist.bemps.final.cell}{0.1922\pm0.0130}
\setnum{legacycal.octmnist.wce.final.mean}{0.2059}
\setnum{legacycal.octmnist.wce.final.sd}{0.0112}
\setnum{legacycal.octmnist.wce.final.cell}{0.2059\pm0.0112}
\setnum{legacycal.octmnist.legacy.final.mean}{0.1676}
\setnum{legacycal.octmnist.legacy.final.sd}{0.0082}
\setnum{legacycal.octmnist.legacy.final.cell}{\bestcell{0.1676\pm0.0082}}
\setnum{legacycal.octmnist.final.delta}{-0.0245}
\setnum{legacycal.octmnist.final.ci}{[-0.0348,\,-0.0140]}
\setnum{legacycal.octmnist.final.redpct}{12.8}
\setnum{legacycal.octmnist.final.relci}{[-18.1,\,-7.3]}
\setnum{legacycal.octmnist.final.maxabs}{0.038}
\setnum{legacycal.decomp.octmnist.n}{5}
\setnum{legacycal.decomp.octmnist.bemps.aulc.mean}{0.1964}
\setnum{legacycal.decomp.octmnist.bemps.aulc.sd}{0.0082}
\setnum{legacycal.decomp.octmnist.bemps.aulc.cell}{0.1964\pm0.0082}
\setnum{legacycal.decomp.octmnist.bemps.final.mean}{0.1922}
\setnum{legacycal.decomp.octmnist.bemps.final.sd}{0.0130}
\setnum{legacycal.decomp.octmnist.bemps.final.cell}{0.1922\pm0.0130}
\setnum{legacycal.decomp.octmnist.dace.aulc.mean}{0.1969}
\setnum{legacycal.decomp.octmnist.dace.aulc.sd}{0.0050}
\setnum{legacycal.decomp.octmnist.dace.aulc.cell}{0.1969\pm0.0050}
\setnum{legacycal.decomp.octmnist.dace.final.mean}{0.1993}
\setnum{legacycal.decomp.octmnist.dace.final.sd}{0.0144}
\setnum{legacycal.decomp.octmnist.dace.final.cell}{0.1993\pm0.0144}
\setnum{legacycal.decomp.octmnist.badl.aulc.mean}{0.1751}
\setnum{legacycal.decomp.octmnist.badl.aulc.sd}{0.0083}
\setnum{legacycal.decomp.octmnist.badl.aulc.cell}{0.1751\pm0.0083}
\setnum{legacycal.decomp.octmnist.badl.final.mean}{0.1703}
\setnum{legacycal.decomp.octmnist.badl.final.sd}{0.0113}
\setnum{legacycal.decomp.octmnist.badl.final.cell}{0.1703\pm0.0113}
\setnum{legacycal.decomp.octmnist.brier.aulc.mean}{0.1717}
\setnum{legacycal.decomp.octmnist.brier.aulc.sd}{0.0097}
\setnum{legacycal.decomp.octmnist.brier.aulc.cell}{0.1717\pm0.0097}
\setnum{legacycal.decomp.octmnist.brier.final.mean}{0.1576}
\setnum{legacycal.decomp.octmnist.brier.final.sd}{0.0120}
\setnum{legacycal.decomp.octmnist.brier.final.cell}{0.1576\pm0.0120}
\setnum{legacycal.decomp.octmnist.legacy.aulc.mean}{0.1764}
\setnum{legacycal.decomp.octmnist.legacy.aulc.sd}{0.0079}
\setnum{legacycal.decomp.octmnist.legacy.aulc.cell}{0.1764\pm0.0079}
\setnum{legacycal.decomp.octmnist.legacy.final.mean}{0.1676}
\setnum{legacycal.decomp.octmnist.legacy.final.sd}{0.0082}
\setnum{legacycal.decomp.octmnist.legacy.final.cell}{0.1676\pm0.0082}
\setnum{legacycal.decomp.octmnist.acq_ce.aulc.delta}{+0.0005}
\setnum{legacycal.decomp.octmnist.acq_ce.aulc.ci}{[-0.0077,\,+0.0087]}
\setnum{legacycal.decomp.octmnist.acq_ce.aulc.redpct}{-0.2}
\setnum{legacycal.decomp.octmnist.acq_ce.aulc.relci}{[-3.9,\,+4.4]}
\setnum{legacycal.decomp.octmnist.acq_ce.aulc.maxabs}{0.014}
\setnum{legacycal.decomp.octmnist.acq_ce.final.delta}{+0.0071}
\setnum{legacycal.decomp.octmnist.acq_ce.final.ci}{[-0.0116,\,+0.0288]}
\setnum{legacycal.decomp.octmnist.acq_ce.final.redpct}{-3.7}
\setnum{legacycal.decomp.octmnist.acq_ce.final.relci}{[-6.0,\,+15.0]}
\setnum{legacycal.decomp.octmnist.acq_ce.final.maxabs}{0.046}
\setnum{legacycal.decomp.octmnist.acq_dl.aulc.delta}{+0.0013}
\setnum{legacycal.decomp.octmnist.acq_dl.aulc.ci}{[-0.0043,\,+0.0069]}
\setnum{legacycal.decomp.octmnist.acq_dl.aulc.redpct}{-0.8}
\setnum{legacycal.decomp.octmnist.acq_dl.aulc.relci}{[-2.4,\,+4.0]}
\setnum{legacycal.decomp.octmnist.acq_dl.aulc.maxabs}{0.0095}
\setnum{legacycal.decomp.octmnist.acq_dl.final.delta}{-0.0027}
\setnum{legacycal.decomp.octmnist.acq_dl.final.ci}{[-0.0119,\,+0.0066]}
\setnum{legacycal.decomp.octmnist.acq_dl.final.redpct}{1.6}
\setnum{legacycal.decomp.octmnist.acq_dl.final.relci}{[-7.0,\,+3.9]}
\setnum{legacycal.decomp.octmnist.acq_dl.final.maxabs}{0.015}
\setnum{legacycal.decomp.octmnist.loss_bemps.aulc.delta}{-0.0213}
\setnum{legacycal.decomp.octmnist.loss_bemps.aulc.ci}{[-0.0309,\,-0.0148]}
\setnum{legacycal.decomp.octmnist.loss_bemps.aulc.redpct}{10.9}
\setnum{legacycal.decomp.octmnist.loss_bemps.aulc.relci}{[-15.7,\,-7.5]}
\setnum{legacycal.decomp.octmnist.loss_bemps.aulc.maxabs}{0.04}
\setnum{legacycal.decomp.octmnist.loss_bemps.final.delta}{-0.0218}
\setnum{legacycal.decomp.octmnist.loss_bemps.final.ci}{[-0.0289,\,-0.0162]}
\setnum{legacycal.decomp.octmnist.loss_bemps.final.redpct}{11.4}
\setnum{legacycal.decomp.octmnist.loss_bemps.final.relci}{[-15.0,\,-8.4]}
\setnum{legacycal.decomp.octmnist.loss_bemps.final.maxabs}{0.035}
\setnum{legacycal.decomp.octmnist.curvature.aulc.delta}{+0.0048}
\setnum{legacycal.decomp.octmnist.curvature.aulc.ci}{[-0.0041,\,+0.0140]}
\setnum{legacycal.decomp.octmnist.curvature.aulc.redpct}{-2.8}
\setnum{legacycal.decomp.octmnist.curvature.aulc.relci}{[-2.4,\,+8.1]}
\setnum{legacycal.decomp.octmnist.curvature.aulc.maxabs}{0.023}
\setnum{legacycal.decomp.octmnist.curvature.final.delta}{+0.0101}
\setnum{legacycal.decomp.octmnist.curvature.final.ci}{[-0.0030,\,+0.0246]}
\setnum{legacycal.decomp.octmnist.curvature.final.redpct}{-6.4}
\setnum{legacycal.decomp.octmnist.curvature.final.relci}{[-1.9,\,+15.6]}
\setnum{legacycal.decomp.octmnist.curvature.final.maxabs}{0.037}
\setnum{legacycal.breastmnist.n}{10}
\setnum{legacycal.breastmnist.random.aulc.mean}{0.1149}
\setnum{legacycal.breastmnist.random.aulc.sd}{0.0190}
\setnum{legacycal.breastmnist.random.aulc.cell}{0.1149\pm0.0190}
\setnum{legacycal.breastmnist.bemps.aulc.mean}{0.1229}
\setnum{legacycal.breastmnist.bemps.aulc.sd}{0.0129}
\setnum{legacycal.breastmnist.bemps.aulc.cell}{0.1229\pm0.0129}
\setnum{legacycal.breastmnist.wce.aulc.mean}{0.1253}
\setnum{legacycal.breastmnist.wce.aulc.sd}{0.0195}
\setnum{legacycal.breastmnist.wce.aulc.cell}{0.1253\pm0.0195}
\setnum{legacycal.breastmnist.legacy.aulc.mean}{0.1142}
\setnum{legacycal.breastmnist.legacy.aulc.sd}{0.0121}
\setnum{legacycal.breastmnist.legacy.aulc.cell}{\bestcell{0.1142\pm0.0121}}
\setnum{legacycal.breastmnist.aulc.delta}{-0.0087}
\setnum{legacycal.breastmnist.aulc.ci}{[-0.0174,\,-0.0007]}
\setnum{legacycal.breastmnist.aulc.redpct}{7.1}
\setnum{legacycal.breastmnist.aulc.relci}{[-14.1,\,-0.6]}
\setnum{legacycal.breastmnist.aulc.maxabs}{0.033}
\setnum{legacycal.breastmnist.random.final.mean}{0.1022}
\setnum{legacycal.breastmnist.random.final.sd}{0.0174}
\setnum{legacycal.breastmnist.random.final.cell}{\bestcell{0.1022\pm0.0174}}
\setnum{legacycal.breastmnist.bemps.final.mean}{0.1024}
\setnum{legacycal.breastmnist.bemps.final.sd}{0.0134}
\setnum{legacycal.breastmnist.bemps.final.cell}{0.1024\pm0.0134}
\setnum{legacycal.breastmnist.wce.final.mean}{0.1031}
\setnum{legacycal.breastmnist.wce.final.sd}{0.0145}
\setnum{legacycal.breastmnist.wce.final.cell}{0.1031\pm0.0145}
\setnum{legacycal.breastmnist.legacy.final.mean}{0.1115}
\setnum{legacycal.breastmnist.legacy.final.sd}{0.0173}
\setnum{legacycal.breastmnist.legacy.final.cell}{0.1115\pm0.0173}
\setnum{legacycal.breastmnist.final.delta}{+0.0091}
\setnum{legacycal.breastmnist.final.ci}{[-0.0010,\,+0.0210]}
\setnum{legacycal.breastmnist.final.redpct}{-8.8}
\setnum{legacycal.breastmnist.final.relci}{[-1.0,\,+20.6]}
\setnum{legacycal.breastmnist.final.maxabs}{0.049}
\setnum{legacycal.decomp.breastmnist.n}{10}
\setnum{legacycal.decomp.breastmnist.bemps.aulc.mean}{0.1229}
\setnum{legacycal.decomp.breastmnist.bemps.aulc.sd}{0.0129}
\setnum{legacycal.decomp.breastmnist.bemps.aulc.cell}{0.1229\pm0.0129}
\setnum{legacycal.decomp.breastmnist.bemps.final.mean}{0.1024}
\setnum{legacycal.decomp.breastmnist.bemps.final.sd}{0.0134}
\setnum{legacycal.decomp.breastmnist.bemps.final.cell}{0.1024\pm0.0134}
\setnum{legacycal.decomp.breastmnist.dace.aulc.mean}{0.1229}
\setnum{legacycal.decomp.breastmnist.dace.aulc.sd}{0.0129}
\setnum{legacycal.decomp.breastmnist.dace.aulc.cell}{0.1229\pm0.0129}
\setnum{legacycal.decomp.breastmnist.dace.final.mean}{0.1024}
\setnum{legacycal.decomp.breastmnist.dace.final.sd}{0.0134}
\setnum{legacycal.decomp.breastmnist.dace.final.cell}{0.1024\pm0.0134}
\setnum{legacycal.decomp.breastmnist.badl.aulc.mean}{0.1142}
\setnum{legacycal.decomp.breastmnist.badl.aulc.sd}{0.0121}
\setnum{legacycal.decomp.breastmnist.badl.aulc.cell}{0.1142\pm0.0121}
\setnum{legacycal.decomp.breastmnist.badl.final.mean}{0.1115}
\setnum{legacycal.decomp.breastmnist.badl.final.sd}{0.0173}
\setnum{legacycal.decomp.breastmnist.badl.final.cell}{0.1115\pm0.0173}
\setnum{legacycal.decomp.breastmnist.brier.aulc.mean}{0.1152}
\setnum{legacycal.decomp.breastmnist.brier.aulc.sd}{0.0126}
\setnum{legacycal.decomp.breastmnist.brier.aulc.cell}{0.1152\pm0.0126}
\setnum{legacycal.decomp.breastmnist.brier.final.mean}{0.1124}
\setnum{legacycal.decomp.breastmnist.brier.final.sd}{0.0093}
\setnum{legacycal.decomp.breastmnist.brier.final.cell}{0.1124\pm0.0093}
\setnum{legacycal.decomp.breastmnist.legacy.aulc.mean}{0.1142}
\setnum{legacycal.decomp.breastmnist.legacy.aulc.sd}{0.0121}
\setnum{legacycal.decomp.breastmnist.legacy.aulc.cell}{0.1142\pm0.0121}
\setnum{legacycal.decomp.breastmnist.legacy.final.mean}{0.1115}
\setnum{legacycal.decomp.breastmnist.legacy.final.sd}{0.0173}
\setnum{legacycal.decomp.breastmnist.legacy.final.cell}{0.1115\pm0.0173}
\setnum{legacycal.decomp.breastmnist.acq_ce.aulc.delta}{+0.0000}
\setnum{legacycal.decomp.breastmnist.acq_ce.aulc.ci}{[+0.0000,\,+0.0000]}
\setnum{legacycal.decomp.breastmnist.acq_ce.aulc.redpct}{-0.0}
\setnum{legacycal.decomp.breastmnist.acq_ce.aulc.relci}{[+0.0,\,+0.0]}
\setnum{legacycal.decomp.breastmnist.acq_ce.aulc.maxabs}{0}
\setnum{legacycal.decomp.breastmnist.acq_ce.final.delta}{+0.0000}
\setnum{legacycal.decomp.breastmnist.acq_ce.final.ci}{[+0.0000,\,+0.0000]}
\setnum{legacycal.decomp.breastmnist.acq_ce.final.redpct}{-0.0}
\setnum{legacycal.decomp.breastmnist.acq_ce.final.relci}{[+0.0,\,+0.0]}
\setnum{legacycal.decomp.breastmnist.acq_ce.final.maxabs}{0}
\setnum{legacycal.decomp.breastmnist.acq_dl.aulc.delta}{+0.0000}
\setnum{legacycal.decomp.breastmnist.acq_dl.aulc.ci}{[+0.0000,\,+0.0000]}
\setnum{legacycal.decomp.breastmnist.acq_dl.aulc.redpct}{-0.0}
\setnum{legacycal.decomp.breastmnist.acq_dl.aulc.relci}{[+0.0,\,+0.0]}
\setnum{legacycal.decomp.breastmnist.acq_dl.aulc.maxabs}{0}
\setnum{legacycal.decomp.breastmnist.acq_dl.final.delta}{+0.0000}
\setnum{legacycal.decomp.breastmnist.acq_dl.final.ci}{[+0.0000,\,+0.0000]}
\setnum{legacycal.decomp.breastmnist.acq_dl.final.redpct}{-0.0}
\setnum{legacycal.decomp.breastmnist.acq_dl.final.relci}{[+0.0,\,+0.0]}
\setnum{legacycal.decomp.breastmnist.acq_dl.final.maxabs}{0}
\setnum{legacycal.decomp.breastmnist.loss_bemps.aulc.delta}{-0.0087}
\setnum{legacycal.decomp.breastmnist.loss_bemps.aulc.ci}{[-0.0174,\,-0.0007]}
\setnum{legacycal.decomp.breastmnist.loss_bemps.aulc.redpct}{7.1}
\setnum{legacycal.decomp.breastmnist.loss_bemps.aulc.relci}{[-14.1,\,-0.6]}
\setnum{legacycal.decomp.breastmnist.loss_bemps.aulc.maxabs}{0.033}
\setnum{legacycal.decomp.breastmnist.loss_bemps.final.delta}{+0.0091}
\setnum{legacycal.decomp.breastmnist.loss_bemps.final.ci}{[-0.0010,\,+0.0210]}
\setnum{legacycal.decomp.breastmnist.loss_bemps.final.redpct}{-8.8}
\setnum{legacycal.decomp.breastmnist.loss_bemps.final.relci}{[-1.0,\,+20.6]}
\setnum{legacycal.decomp.breastmnist.loss_bemps.final.maxabs}{0.049}
\setnum{legacycal.decomp.breastmnist.curvature.aulc.delta}{-0.0010}
\setnum{legacycal.decomp.breastmnist.curvature.aulc.ci}{[-0.0094,\,+0.0073]}
\setnum{legacycal.decomp.breastmnist.curvature.aulc.redpct}{0.9}
\setnum{legacycal.decomp.breastmnist.curvature.aulc.relci}{[-8.2,\,+6.3]}
\setnum{legacycal.decomp.breastmnist.curvature.aulc.maxabs}{0.021}
\setnum{legacycal.decomp.breastmnist.curvature.final.delta}{-0.0009}
\setnum{legacycal.decomp.breastmnist.curvature.final.ci}{[-0.0148,\,+0.0140]}
\setnum{legacycal.decomp.breastmnist.curvature.final.redpct}{0.8}
\setnum{legacycal.decomp.breastmnist.curvature.final.relci}{[-13.2,\,+12.5]}
\setnum{legacycal.decomp.breastmnist.curvature.final.maxabs}{0.05}
\setnum{legacycal.isic2020.n}{5}
\setnum{legacycal.isic2020.random.aulc.mean}{0.0318}
\setnum{legacycal.isic2020.random.aulc.sd}{0.0018}
\setnum{legacycal.isic2020.random.aulc.cell}{\bestcell{0.0318\pm0.0018}}
\setnum{legacycal.isic2020.bemps.aulc.mean}{0.0368}
\setnum{legacycal.isic2020.bemps.aulc.sd}{0.0082}
\setnum{legacycal.isic2020.bemps.aulc.cell}{0.0368\pm0.0082}
\setnum{legacycal.isic2020.wce.aulc.mean}{0.0499}
\setnum{legacycal.isic2020.wce.aulc.sd}{0.0060}
\setnum{legacycal.isic2020.wce.aulc.cell}{0.0499\pm0.0060}
\setnum{legacycal.isic2020.legacy.aulc.mean}{0.0341}
\setnum{legacycal.isic2020.legacy.aulc.sd}{0.0055}
\setnum{legacycal.isic2020.legacy.aulc.cell}{0.0341\pm0.0055}
\setnum{legacycal.isic2020.aulc.delta}{-0.0028}
\setnum{legacycal.isic2020.aulc.ci}{[-0.0080,\,+0.0032]}
\setnum{legacycal.isic2020.aulc.redpct}{7.6}
\setnum{legacycal.isic2020.aulc.relci}{[-21.6,\,+8.7]}
\setnum{legacycal.isic2020.aulc.maxabs}{0.012}
\setnum{legacycal.isic2020.random.final.mean}{0.0182}
\setnum{legacycal.isic2020.random.final.sd}{0.0021}
\setnum{legacycal.isic2020.random.final.cell}{0.0182\pm0.0021}
\setnum{legacycal.isic2020.bemps.final.mean}{0.0172}
\setnum{legacycal.isic2020.bemps.final.sd}{0.0005}
\setnum{legacycal.isic2020.bemps.final.cell}{0.0172\pm0.0005}
\setnum{legacycal.isic2020.wce.final.mean}{0.0156}
\setnum{legacycal.isic2020.wce.final.sd}{0.0015}
\setnum{legacycal.isic2020.wce.final.cell}{0.0156\pm0.0015}
\setnum{legacycal.isic2020.legacy.final.mean}{0.0093}
\setnum{legacycal.isic2020.legacy.final.sd}{0.0022}
\setnum{legacycal.isic2020.legacy.final.cell}{\bestcell{0.0093\pm0.0022}}
\setnum{legacycal.isic2020.final.delta}{-0.0078}
\setnum{legacycal.isic2020.final.ci}{[-0.0095,\,-0.0064]}
\setnum{legacycal.isic2020.final.redpct}{45.7}
\setnum{legacycal.isic2020.final.relci}{[-55.2,\,-37.1]}
\setnum{legacycal.isic2020.final.maxabs}{0.011}
\setnum{legacycal.decomp.isic2020.n}{5}
\setnum{legacycal.decomp.isic2020.bemps.aulc.mean}{0.0368}
\setnum{legacycal.decomp.isic2020.bemps.aulc.sd}{0.0082}
\setnum{legacycal.decomp.isic2020.bemps.aulc.cell}{0.0368\pm0.0082}
\setnum{legacycal.decomp.isic2020.bemps.final.mean}{0.0172}
\setnum{legacycal.decomp.isic2020.bemps.final.sd}{0.0005}
\setnum{legacycal.decomp.isic2020.bemps.final.cell}{0.0172\pm0.0005}
\setnum{legacycal.decomp.isic2020.dace.aulc.mean}{0.0368}
\setnum{legacycal.decomp.isic2020.dace.aulc.sd}{0.0082}
\setnum{legacycal.decomp.isic2020.dace.aulc.cell}{0.0368\pm0.0082}
\setnum{legacycal.decomp.isic2020.dace.final.mean}{0.0172}
\setnum{legacycal.decomp.isic2020.dace.final.sd}{0.0005}
\setnum{legacycal.decomp.isic2020.dace.final.cell}{0.0172\pm0.0005}
\setnum{legacycal.decomp.isic2020.badl.aulc.mean}{0.0341}
\setnum{legacycal.decomp.isic2020.badl.aulc.sd}{0.0055}
\setnum{legacycal.decomp.isic2020.badl.aulc.cell}{0.0341\pm0.0055}
\setnum{legacycal.decomp.isic2020.badl.final.mean}{0.0093}
\setnum{legacycal.decomp.isic2020.badl.final.sd}{0.0022}
\setnum{legacycal.decomp.isic2020.badl.final.cell}{0.0093\pm0.0022}
\setnum{legacycal.decomp.isic2020.brier.aulc.mean}{0.0314}
\setnum{legacycal.decomp.isic2020.brier.aulc.sd}{0.0042}
\setnum{legacycal.decomp.isic2020.brier.aulc.cell}{0.0314\pm0.0042}
\setnum{legacycal.decomp.isic2020.brier.final.mean}{0.0076}
\setnum{legacycal.decomp.isic2020.brier.final.sd}{0.0014}
\setnum{legacycal.decomp.isic2020.brier.final.cell}{0.0076\pm0.0014}
\setnum{legacycal.decomp.isic2020.legacy.aulc.mean}{0.0341}
\setnum{legacycal.decomp.isic2020.legacy.aulc.sd}{0.0055}
\setnum{legacycal.decomp.isic2020.legacy.aulc.cell}{0.0341\pm0.0055}
\setnum{legacycal.decomp.isic2020.legacy.final.mean}{0.0093}
\setnum{legacycal.decomp.isic2020.legacy.final.sd}{0.0022}
\setnum{legacycal.decomp.isic2020.legacy.final.cell}{0.0093\pm0.0022}
\setnum{legacycal.decomp.isic2020.acq_ce.aulc.delta}{+0.0000}
\setnum{legacycal.decomp.isic2020.acq_ce.aulc.ci}{[+0.0000,\,+0.0000]}
\setnum{legacycal.decomp.isic2020.acq_ce.aulc.redpct}{-0.0}
\setnum{legacycal.decomp.isic2020.acq_ce.aulc.relci}{[+0.0,\,+0.0]}
\setnum{legacycal.decomp.isic2020.acq_ce.aulc.maxabs}{0}
\setnum{legacycal.decomp.isic2020.acq_ce.final.delta}{+0.0000}
\setnum{legacycal.decomp.isic2020.acq_ce.final.ci}{[+0.0000,\,+0.0000]}
\setnum{legacycal.decomp.isic2020.acq_ce.final.redpct}{-0.0}
\setnum{legacycal.decomp.isic2020.acq_ce.final.relci}{[+0.0,\,+0.0]}
\setnum{legacycal.decomp.isic2020.acq_ce.final.maxabs}{0}
\setnum{legacycal.decomp.isic2020.acq_dl.aulc.delta}{+0.0000}
\setnum{legacycal.decomp.isic2020.acq_dl.aulc.ci}{[+0.0000,\,+0.0000]}
\setnum{legacycal.decomp.isic2020.acq_dl.aulc.redpct}{-0.0}
\setnum{legacycal.decomp.isic2020.acq_dl.aulc.relci}{[+0.0,\,+0.0]}
\setnum{legacycal.decomp.isic2020.acq_dl.aulc.maxabs}{0}
\setnum{legacycal.decomp.isic2020.acq_dl.final.delta}{+0.0000}
\setnum{legacycal.decomp.isic2020.acq_dl.final.ci}{[+0.0000,\,+0.0000]}
\setnum{legacycal.decomp.isic2020.acq_dl.final.redpct}{-0.0}
\setnum{legacycal.decomp.isic2020.acq_dl.final.relci}{[+0.0,\,+0.0]}
\setnum{legacycal.decomp.isic2020.acq_dl.final.maxabs}{0}
\setnum{legacycal.decomp.isic2020.loss_bemps.aulc.delta}{-0.0028}
\setnum{legacycal.decomp.isic2020.loss_bemps.aulc.ci}{[-0.0080,\,+0.0032]}
\setnum{legacycal.decomp.isic2020.loss_bemps.aulc.redpct}{7.6}
\setnum{legacycal.decomp.isic2020.loss_bemps.aulc.relci}{[-21.6,\,+8.7]}
\setnum{legacycal.decomp.isic2020.loss_bemps.aulc.maxabs}{0.012}
\setnum{legacycal.decomp.isic2020.loss_bemps.final.delta}{-0.0078}
\setnum{legacycal.decomp.isic2020.loss_bemps.final.ci}{[-0.0095,\,-0.0064]}
\setnum{legacycal.decomp.isic2020.loss_bemps.final.redpct}{45.7}
\setnum{legacycal.decomp.isic2020.loss_bemps.final.relci}{[-55.2,\,-37.1]}
\setnum{legacycal.decomp.isic2020.loss_bemps.final.maxabs}{0.011}
\setnum{legacycal.decomp.isic2020.curvature.aulc.delta}{+0.0027}
\setnum{legacycal.decomp.isic2020.curvature.aulc.ci}{[-0.0006,\,+0.0063]}
\setnum{legacycal.decomp.isic2020.curvature.aulc.redpct}{-8.5}
\setnum{legacycal.decomp.isic2020.curvature.aulc.relci}{[-1.8,\,+20.1]}
\setnum{legacycal.decomp.isic2020.curvature.aulc.maxabs}{0.0086}
\setnum{legacycal.decomp.isic2020.curvature.final.delta}{+0.0017}
\setnum{legacycal.decomp.isic2020.curvature.final.ci}{[-0.0009,\,+0.0041]}
\setnum{legacycal.decomp.isic2020.curvature.final.redpct}{-23.0}
\setnum{legacycal.decomp.isic2020.curvature.final.relci}{[-12.0,\,+54.6]}
\setnum{legacycal.decomp.isic2020.curvature.final.maxabs}{0.0057}
\setnum{legacycal.ade.n}{10}
\setnum{legacycal.ade.random.aulc.mean}{0.0926}
\setnum{legacycal.ade.random.aulc.sd}{0.0082}
\setnum{legacycal.ade.random.aulc.cell}{0.0926\pm0.0082}
\setnum{legacycal.ade.bemps.aulc.mean}{0.0832}
\setnum{legacycal.ade.bemps.aulc.sd}{0.0072}
\setnum{legacycal.ade.bemps.aulc.cell}{0.0832\pm0.0072}
\setnum{legacycal.ade.wce.aulc.mean}{0.0993}
\setnum{legacycal.ade.wce.aulc.sd}{0.0071}
\setnum{legacycal.ade.wce.aulc.cell}{0.0993\pm0.0071}
\setnum{legacycal.ade.legacy.aulc.mean}{0.0554}
\setnum{legacycal.ade.legacy.aulc.sd}{0.0052}
\setnum{legacycal.ade.legacy.aulc.cell}{\bestcell{0.0554\pm0.0052}}
\setnum{legacycal.ade.aulc.delta}{-0.0278}
\setnum{legacycal.ade.aulc.ci}{[-0.0303,\,-0.0252]}
\setnum{legacycal.ade.aulc.redpct}{33.4}
\setnum{legacycal.ade.aulc.relci}{[-36.4,\,-30.3]}
\setnum{legacycal.ade.aulc.maxabs}{0.035}
\setnum{legacycal.ade.random.final.mean}{0.0777}
\setnum{legacycal.ade.random.final.sd}{0.0089}
\setnum{legacycal.ade.random.final.cell}{0.0777\pm0.0089}
\setnum{legacycal.ade.bemps.final.mean}{0.0666}
\setnum{legacycal.ade.bemps.final.sd}{0.0039}
\setnum{legacycal.ade.bemps.final.cell}{0.0666\pm0.0039}
\setnum{legacycal.ade.wce.final.mean}{0.0677}
\setnum{legacycal.ade.wce.final.sd}{0.0056}
\setnum{legacycal.ade.wce.final.cell}{0.0677\pm0.0056}
\setnum{legacycal.ade.legacy.final.mean}{0.0412}
\setnum{legacycal.ade.legacy.final.sd}{0.0061}
\setnum{legacycal.ade.legacy.final.cell}{\bestcell{0.0412\pm0.0061}}
\setnum{legacycal.ade.final.delta}{-0.0254}
\setnum{legacycal.ade.final.ci}{[-0.0305,\,-0.0208]}
\setnum{legacycal.ade.final.redpct}{38.2}
\setnum{legacycal.ade.final.relci}{[-45.8,\,-31.2]}
\setnum{legacycal.ade.final.maxabs}{0.043}
\setnum{legacycal.decomp.ade.n}{10}
\setnum{legacycal.decomp.ade.bemps.aulc.mean}{0.0832}
\setnum{legacycal.decomp.ade.bemps.aulc.sd}{0.0072}
\setnum{legacycal.decomp.ade.bemps.aulc.cell}{0.0832\pm0.0072}
\setnum{legacycal.decomp.ade.bemps.final.mean}{0.0666}
\setnum{legacycal.decomp.ade.bemps.final.sd}{0.0039}
\setnum{legacycal.decomp.ade.bemps.final.cell}{0.0666\pm0.0039}
\setnum{legacycal.decomp.ade.dace.aulc.mean}{0.0832}
\setnum{legacycal.decomp.ade.dace.aulc.sd}{0.0072}
\setnum{legacycal.decomp.ade.dace.aulc.cell}{0.0832\pm0.0072}
\setnum{legacycal.decomp.ade.dace.final.mean}{0.0666}
\setnum{legacycal.decomp.ade.dace.final.sd}{0.0039}
\setnum{legacycal.decomp.ade.dace.final.cell}{0.0666\pm0.0039}
\setnum{legacycal.decomp.ade.badl.aulc.mean}{0.0554}
\setnum{legacycal.decomp.ade.badl.aulc.sd}{0.0052}
\setnum{legacycal.decomp.ade.badl.aulc.cell}{0.0554\pm0.0052}
\setnum{legacycal.decomp.ade.badl.final.mean}{0.0412}
\setnum{legacycal.decomp.ade.badl.final.sd}{0.0061}
\setnum{legacycal.decomp.ade.badl.final.cell}{0.0412\pm0.0061}
\setnum{legacycal.decomp.ade.brier.aulc.mean}{0.0552}
\setnum{legacycal.decomp.ade.brier.aulc.sd}{0.0037}
\setnum{legacycal.decomp.ade.brier.aulc.cell}{0.0552\pm0.0037}
\setnum{legacycal.decomp.ade.brier.final.mean}{0.0391}
\setnum{legacycal.decomp.ade.brier.final.sd}{0.0065}
\setnum{legacycal.decomp.ade.brier.final.cell}{0.0391\pm0.0065}
\setnum{legacycal.decomp.ade.legacy.aulc.mean}{0.0554}
\setnum{legacycal.decomp.ade.legacy.aulc.sd}{0.0052}
\setnum{legacycal.decomp.ade.legacy.aulc.cell}{0.0554\pm0.0052}
\setnum{legacycal.decomp.ade.legacy.final.mean}{0.0412}
\setnum{legacycal.decomp.ade.legacy.final.sd}{0.0061}
\setnum{legacycal.decomp.ade.legacy.final.cell}{0.0412\pm0.0061}
\setnum{legacycal.decomp.ade.acq_ce.aulc.delta}{+0.0000}
\setnum{legacycal.decomp.ade.acq_ce.aulc.ci}{[+0.0000,\,+0.0000]}
\setnum{legacycal.decomp.ade.acq_ce.aulc.redpct}{-0.0}
\setnum{legacycal.decomp.ade.acq_ce.aulc.relci}{[+0.0,\,+0.0]}
\setnum{legacycal.decomp.ade.acq_ce.aulc.maxabs}{0}
\setnum{legacycal.decomp.ade.acq_ce.final.delta}{+0.0000}
\setnum{legacycal.decomp.ade.acq_ce.final.ci}{[+0.0000,\,+0.0000]}
\setnum{legacycal.decomp.ade.acq_ce.final.redpct}{-0.0}
\setnum{legacycal.decomp.ade.acq_ce.final.relci}{[+0.0,\,+0.0]}
\setnum{legacycal.decomp.ade.acq_ce.final.maxabs}{0}
\setnum{legacycal.decomp.ade.acq_dl.aulc.delta}{+0.0000}
\setnum{legacycal.decomp.ade.acq_dl.aulc.ci}{[+0.0000,\,+0.0000]}
\setnum{legacycal.decomp.ade.acq_dl.aulc.redpct}{-0.0}
\setnum{legacycal.decomp.ade.acq_dl.aulc.relci}{[+0.0,\,+0.0]}
\setnum{legacycal.decomp.ade.acq_dl.aulc.maxabs}{0}
\setnum{legacycal.decomp.ade.acq_dl.final.delta}{+0.0000}
\setnum{legacycal.decomp.ade.acq_dl.final.ci}{[+0.0000,\,+0.0000]}
\setnum{legacycal.decomp.ade.acq_dl.final.redpct}{-0.0}
\setnum{legacycal.decomp.ade.acq_dl.final.relci}{[+0.0,\,+0.0]}
\setnum{legacycal.decomp.ade.acq_dl.final.maxabs}{0}
\setnum{legacycal.decomp.ade.loss_bemps.aulc.delta}{-0.0278}
\setnum{legacycal.decomp.ade.loss_bemps.aulc.ci}{[-0.0303,\,-0.0252]}
\setnum{legacycal.decomp.ade.loss_bemps.aulc.redpct}{33.4}
\setnum{legacycal.decomp.ade.loss_bemps.aulc.relci}{[-36.4,\,-30.3]}
\setnum{legacycal.decomp.ade.loss_bemps.aulc.maxabs}{0.035}
\setnum{legacycal.decomp.ade.loss_bemps.final.delta}{-0.0254}
\setnum{legacycal.decomp.ade.loss_bemps.final.ci}{[-0.0305,\,-0.0208]}
\setnum{legacycal.decomp.ade.loss_bemps.final.redpct}{38.2}
\setnum{legacycal.decomp.ade.loss_bemps.final.relci}{[-45.8,\,-31.2]}
\setnum{legacycal.decomp.ade.loss_bemps.final.maxabs}{0.043}
\setnum{legacycal.decomp.ade.curvature.aulc.delta}{+0.0002}
\setnum{legacycal.decomp.ade.curvature.aulc.ci}{[-0.0033,\,+0.0037]}
\setnum{legacycal.decomp.ade.curvature.aulc.redpct}{-0.4}
\setnum{legacycal.decomp.ade.curvature.aulc.relci}{[-5.9,\,+6.6]}
\setnum{legacycal.decomp.ade.curvature.aulc.maxabs}{0.0085}
\setnum{legacycal.decomp.ade.curvature.final.delta}{+0.0020}
\setnum{legacycal.decomp.ade.curvature.final.ci}{[-0.0035,\,+0.0071]}
\setnum{legacycal.decomp.ade.curvature.final.redpct}{-5.1}
\setnum{legacycal.decomp.ade.curvature.final.relci}{[-8.8,\,+18.1]}
\setnum{legacycal.decomp.ade.curvature.final.maxabs}{0.012}
\setnum{legacycal.medabstracts.n}{10}
\setnum{legacycal.medabstracts.random.aulc.mean}{0.2027}
\setnum{legacycal.medabstracts.random.aulc.sd}{0.0112}
\setnum{legacycal.medabstracts.random.aulc.cell}{0.2027\pm0.0112}
\setnum{legacycal.medabstracts.bemps.aulc.mean}{0.2173}
\setnum{legacycal.medabstracts.bemps.aulc.sd}{0.0125}
\setnum{legacycal.medabstracts.bemps.aulc.cell}{0.2173\pm0.0125}
\setnum{legacycal.medabstracts.wce.aulc.mean}{0.1994}
\setnum{legacycal.medabstracts.wce.aulc.sd}{0.0081}
\setnum{legacycal.medabstracts.wce.aulc.cell}{0.1994\pm0.0081}
\setnum{legacycal.medabstracts.legacy.aulc.mean}{0.1784}
\setnum{legacycal.medabstracts.legacy.aulc.sd}{0.0085}
\setnum{legacycal.medabstracts.legacy.aulc.cell}{\bestcell{0.1784\pm0.0085}}
\setnum{legacycal.medabstracts.aulc.delta}{-0.0390}
\setnum{legacycal.medabstracts.aulc.ci}{[-0.0467,\,-0.0319]}
\setnum{legacycal.medabstracts.aulc.redpct}{17.9}
\setnum{legacycal.medabstracts.aulc.relci}{[-21.5,\,-14.7]}
\setnum{legacycal.medabstracts.aulc.maxabs}{0.065}
\setnum{legacycal.medabstracts.random.final.mean}{0.2157}
\setnum{legacycal.medabstracts.random.final.sd}{0.0132}
\setnum{legacycal.medabstracts.random.final.cell}{0.2157\pm0.0132}
\setnum{legacycal.medabstracts.bemps.final.mean}{0.2419}
\setnum{legacycal.medabstracts.bemps.final.sd}{0.0120}
\setnum{legacycal.medabstracts.bemps.final.cell}{0.2419\pm0.0120}
\setnum{legacycal.medabstracts.wce.final.mean}{0.2279}
\setnum{legacycal.medabstracts.wce.final.sd}{0.0074}
\setnum{legacycal.medabstracts.wce.final.cell}{0.2279\pm0.0074}
\setnum{legacycal.medabstracts.legacy.final.mean}{0.2047}
\setnum{legacycal.medabstracts.legacy.final.sd}{0.0119}
\setnum{legacycal.medabstracts.legacy.final.cell}{\bestcell{0.2047\pm0.0119}}
\setnum{legacycal.medabstracts.final.delta}{-0.0372}
\setnum{legacycal.medabstracts.final.ci}{[-0.0466,\,-0.0277]}
\setnum{legacycal.medabstracts.final.redpct}{15.4}
\setnum{legacycal.medabstracts.final.relci}{[-19.3,\,-11.5]}
\setnum{legacycal.medabstracts.final.maxabs}{0.063}
\setnum{legacycal.decomp.medabstracts.n}{10}
\setnum{legacycal.decomp.medabstracts.bemps.aulc.mean}{0.2173}
\setnum{legacycal.decomp.medabstracts.bemps.aulc.sd}{0.0125}
\setnum{legacycal.decomp.medabstracts.bemps.aulc.cell}{0.2173\pm0.0125}
\setnum{legacycal.decomp.medabstracts.bemps.final.mean}{0.2419}
\setnum{legacycal.decomp.medabstracts.bemps.final.sd}{0.0120}
\setnum{legacycal.decomp.medabstracts.bemps.final.cell}{0.2419\pm0.0120}
\setnum{legacycal.decomp.medabstracts.dace.aulc.mean}{0.2142}
\setnum{legacycal.decomp.medabstracts.dace.aulc.sd}{0.0084}
\setnum{legacycal.decomp.medabstracts.dace.aulc.cell}{0.2142\pm0.0084}
\setnum{legacycal.decomp.medabstracts.dace.final.mean}{0.2416}
\setnum{legacycal.decomp.medabstracts.dace.final.sd}{0.0087}
\setnum{legacycal.decomp.medabstracts.dace.final.cell}{0.2416\pm0.0087}
\setnum{legacycal.decomp.medabstracts.badl.aulc.mean}{0.1844}
\setnum{legacycal.decomp.medabstracts.badl.aulc.sd}{0.0129}
\setnum{legacycal.decomp.medabstracts.badl.aulc.cell}{0.1844\pm0.0129}
\setnum{legacycal.decomp.medabstracts.badl.final.mean}{0.2077}
\setnum{legacycal.decomp.medabstracts.badl.final.sd}{0.0107}
\setnum{legacycal.decomp.medabstracts.badl.final.cell}{0.2077\pm0.0107}
\setnum{legacycal.decomp.medabstracts.brier.aulc.mean}{0.1820}
\setnum{legacycal.decomp.medabstracts.brier.aulc.sd}{0.0102}
\setnum{legacycal.decomp.medabstracts.brier.aulc.cell}{0.1820\pm0.0102}
\setnum{legacycal.decomp.medabstracts.brier.final.mean}{0.2045}
\setnum{legacycal.decomp.medabstracts.brier.final.sd}{0.0105}
\setnum{legacycal.decomp.medabstracts.brier.final.cell}{0.2045\pm0.0105}
\setnum{legacycal.decomp.medabstracts.legacy.aulc.mean}{0.1784}
\setnum{legacycal.decomp.medabstracts.legacy.aulc.sd}{0.0085}
\setnum{legacycal.decomp.medabstracts.legacy.aulc.cell}{0.1784\pm0.0085}
\setnum{legacycal.decomp.medabstracts.legacy.final.mean}{0.2047}
\setnum{legacycal.decomp.medabstracts.legacy.final.sd}{0.0119}
\setnum{legacycal.decomp.medabstracts.legacy.final.cell}{0.2047\pm0.0119}
\setnum{legacycal.decomp.medabstracts.acq_ce.aulc.delta}{-0.0032}
\setnum{legacycal.decomp.medabstracts.acq_ce.aulc.ci}{[-0.0073,\,+0.0009]}
\setnum{legacycal.decomp.medabstracts.acq_ce.aulc.redpct}{1.5}
\setnum{legacycal.decomp.medabstracts.acq_ce.aulc.relci}{[-3.3,\,+0.4]}
\setnum{legacycal.decomp.medabstracts.acq_ce.aulc.maxabs}{0.014}
\setnum{legacycal.decomp.medabstracts.acq_ce.final.delta}{-0.0002}
\setnum{legacycal.decomp.medabstracts.acq_ce.final.ci}{[-0.0082,\,+0.0073]}
\setnum{legacycal.decomp.medabstracts.acq_ce.final.redpct}{0.1}
\setnum{legacycal.decomp.medabstracts.acq_ce.final.relci}{[-3.4,\,+3.0]}
\setnum{legacycal.decomp.medabstracts.acq_ce.final.maxabs}{0.025}
\setnum{legacycal.decomp.medabstracts.acq_dl.aulc.delta}{-0.0061}
\setnum{legacycal.decomp.medabstracts.acq_dl.aulc.ci}{[-0.0118,\,-0.0009]}
\setnum{legacycal.decomp.medabstracts.acq_dl.aulc.redpct}{3.3}
\setnum{legacycal.decomp.medabstracts.acq_dl.aulc.relci}{[-6.4,\,-0.5]}
\setnum{legacycal.decomp.medabstracts.acq_dl.aulc.maxabs}{0.021}
\setnum{legacycal.decomp.medabstracts.acq_dl.final.delta}{-0.0030}
\setnum{legacycal.decomp.medabstracts.acq_dl.final.ci}{[-0.0107,\,+0.0043]}
\setnum{legacycal.decomp.medabstracts.acq_dl.final.redpct}{1.5}
\setnum{legacycal.decomp.medabstracts.acq_dl.final.relci}{[-5.1,\,+2.1]}
\setnum{legacycal.decomp.medabstracts.acq_dl.final.maxabs}{0.027}
\setnum{legacycal.decomp.medabstracts.loss_bemps.aulc.delta}{-0.0329}
\setnum{legacycal.decomp.medabstracts.loss_bemps.aulc.ci}{[-0.0378,\,-0.0279]}
\setnum{legacycal.decomp.medabstracts.loss_bemps.aulc.redpct}{15.1}
\setnum{legacycal.decomp.medabstracts.loss_bemps.aulc.relci}{[-17.4,\,-12.8]}
\setnum{legacycal.decomp.medabstracts.loss_bemps.aulc.maxabs}{0.044}
\setnum{legacycal.decomp.medabstracts.loss_bemps.final.delta}{-0.0341}
\setnum{legacycal.decomp.medabstracts.loss_bemps.final.ci}{[-0.0399,\,-0.0280]}
\setnum{legacycal.decomp.medabstracts.loss_bemps.final.redpct}{14.1}
\setnum{legacycal.decomp.medabstracts.loss_bemps.final.relci}{[-16.5,\,-11.6]}
\setnum{legacycal.decomp.medabstracts.loss_bemps.final.maxabs}{0.049}
\setnum{legacycal.decomp.medabstracts.curvature.aulc.delta}{-0.0037}
\setnum{legacycal.decomp.medabstracts.curvature.aulc.ci}{[-0.0111,\,+0.0041]}
\setnum{legacycal.decomp.medabstracts.curvature.aulc.redpct}{2.0}
\setnum{legacycal.decomp.medabstracts.curvature.aulc.relci}{[-6.1,\,+2.3]}
\setnum{legacycal.decomp.medabstracts.curvature.aulc.maxabs}{0.019}
\setnum{legacycal.decomp.medabstracts.curvature.final.delta}{+0.0002}
\setnum{legacycal.decomp.medabstracts.curvature.final.ci}{[-0.0107,\,+0.0121]}
\setnum{legacycal.decomp.medabstracts.curvature.final.redpct}{-0.1}
\setnum{legacycal.decomp.medabstracts.curvature.final.relci}{[-5.2,\,+5.9]}
\setnum{legacycal.decomp.medabstracts.curvature.final.maxabs}{0.032}
\setnum{legacycal.core.nruns}{340}
\setnum{legacycal.core.npairs}{85}
\setnum{legacycal.decomp.nruns}{425}
\setnum{legacycal.decomp.npairs}{85}
\setnum{legacycal.datasets}{10}
\setnum{legacycal.aulc.lower_count}{10}
\setnum{legacycal.aulc.meanredpct}{14.8}
\setnum{legacycal.aulc.best_count}{9}
\setnum{legacycal.final.lower_count}{8}
\setnum{legacycal.final.meanredpct}{15.2}
\setnum{legacycal.final.best_count}{7}
\setnum{legacycal.decomp.acq_ce.aulc.maxabs}{0.045}
\setnum{legacycal.decomp.acq_ce.final.maxabs}{0.047}
\setnum{legacycal.decomp.acq_dl.aulc.maxabs}{0.023}
\setnum{legacycal.decomp.acq_dl.final.maxabs}{0.03}
\setnum{legacycal.decomp.loss_bemps.aulc.maxabs}{0.057}
\setnum{legacycal.decomp.loss_bemps.final.maxabs}{0.062}
\setnum{legacycal.decomp.curvature.aulc.maxabs}{0.024}
\setnum{legacycal.decomp.curvature.final.maxabs}{0.05}

\setnum{ga.family}{6}
\setnum{ga.supported}{0}
\setnum{ga.minholm}{0.909}
\setnum{ga.minrawp}{0.152}
\setnum{ga.nruns}{840}
\setnum{ga.commit}{64ee8bc}
\setnum{ga.fingerprint}{cbae67f775ea1732}
\setnum{ga.lam}{8}
\setnum{ga.pilot.threshold}{0.8}
\setnum{ga.pilot.derma.jaccard}{0.827}
\setnum{ga.derma.status}{dropped by the delivery rule}
\setnum{ga.blood.n}{80}
\setnum{ga.blood.ldec}{10}
\setnum{ga.blood.random.aulc}{0.034902}
\setnum{ga.blood.entropy.aulc}{0.033713}
\setnum{ga.blood.bemps.aulc}{0.031387}
\setnum{ga.blood.hard.aulc}{0.031176}
\setnum{ga.blood.soft.aulc}{0.031566}
\setnum{ga.blood.permuted.aulc}{0.031301}
\setnum{ga.blood.pc.rel}{-10.07\%}
\setnum{ga.blood.pc.ci}{[-11.55,-8.61]}
\setnum{ga.blood.pc.fav}{77/80}
\setnum{ga.blood.pc.p}{<10^{-4}}
\setnum{ga.blood.hard.rel}{-0.67\%}
\setnum{ga.blood.hard.ci}{[-1.82,+0.47]}
\setnum{ga.blood.hard.fav}{45/80}
\setnum{ga.blood.hard.rawp}{0.152}
\setnum{ga.blood.hard.holmp}{0.909}
\setnum{ga.blood.soft.rel}{+0.57\%}
\setnum{ga.blood.soft.ci}{[-0.75,+1.92]}
\setnum{ga.blood.soft.fav}{38/80}
\setnum{ga.blood.soft.rawp}{0.755}
\setnum{ga.blood.soft.holmp}{1.000}
\setnum{ga.blood.perm.rel}{-0.27\%}
\setnum{ga.blood.perm.ci}{[-1.57,+1.02]}
\setnum{ga.blood.perm.p}{0.810}
\setnum{ga.blood.hardperm.rel}{-0.40\%}
\setnum{ga.blood.hardperm.ci}{[-1.53,+0.76]}
\setnum{ga.blood.hardperm.p}{0.204}
\setnum{ga.blood.hardent.rel}{-7.53\%}
\setnum{ga.blood.hardent.ci}{[-9.06,-6.01]}
\setnum{ga.blood.hardent.p}{<10^{-4}}
\setnum{ga.blood.entrand.rel}{-3.41\%}
\setnum{ga.blood.entrand.ci}{[-5.05,-1.73]}
\setnum{ga.blood.entrand.p}{0.000}
\setnum{ga.blood.within.bemps}{0.384}
\setnum{ga.blood.within.hard}{0.385}
\setnum{ga.blood.within.soft}{0.384}
\setnum{ga.blood.within.permuted}{0.386}
\setnum{ga.path.n}{60}
\setnum{ga.path.ldec}{10}
\setnum{ga.path.random.aulc}{0.042284}
\setnum{ga.path.entropy.aulc}{0.038844}
\setnum{ga.path.bemps.aulc}{0.040743}
\setnum{ga.path.hard.aulc}{0.040813}
\setnum{ga.path.soft.aulc}{0.040517}
\setnum{ga.path.permuted.aulc}{0.040717}
\setnum{ga.path.pc.rel}{-3.64\%}
\setnum{ga.path.pc.ci}{[-6.89,-0.47]}
\setnum{ga.path.pc.fav}{39/60}
\setnum{ga.path.pc.p}{0.035}
\setnum{ga.path.hard.rel}{+0.17\%}
\setnum{ga.path.hard.ci}{[-1.92,+2.30]}
\setnum{ga.path.hard.fav}{30/60}
\setnum{ga.path.hard.rawp}{0.522}
\setnum{ga.path.hard.holmp}{1.000}
\setnum{ga.path.soft.rel}{-0.55\%}
\setnum{ga.path.soft.ci}{[-2.61,+1.55]}
\setnum{ga.path.soft.fav}{31/60}
\setnum{ga.path.soft.rawp}{0.245}
\setnum{ga.path.soft.holmp}{1.000}
\setnum{ga.path.perm.rel}{-0.06\%}
\setnum{ga.path.perm.ci}{[-2.16,+2.02]}
\setnum{ga.path.perm.p}{0.978}
\setnum{ga.path.hardperm.rel}{+0.24\%}
\setnum{ga.path.hardperm.ci}{[-1.96,+2.46]}
\setnum{ga.path.hardperm.p}{0.582}
\setnum{ga.path.hardent.rel}{+5.07\%}
\setnum{ga.path.hardent.ci}{[+2.80,+7.37]}
\setnum{ga.path.hardent.p}{0.000}
\setnum{ga.path.entrand.rel}{-8.14\%}
\setnum{ga.path.entrand.ci}{[-10.65,-5.69]}
\setnum{ga.path.entrand.p}{<10^{-4}}
\setnum{ga.path.within.bemps}{0.447}
\setnum{ga.path.within.hard}{0.442}
\setnum{ga.path.within.soft}{0.447}
\setnum{ga.path.within.permuted}{0.442}
\setnum{ga.blood.hard.jac0}{0.739}
\setnum{ga.blood.hard.jacfull}{0.233}
\setnum{ga.blood.hard.rho}{-0.06}
\setnum{ga.blood.hard.evsishare}{0.621}
\setnum{ga.blood.permuted.jac0}{0.746}
\setnum{ga.blood.permuted.jacfull}{0.234}
\setnum{ga.blood.permuted.rho}{-0.17}
\setnum{ga.blood.permuted.evsishare}{0.611}
\setnum{ga.path.hard.jac0}{0.744}
\setnum{ga.path.hard.jacfull}{0.043}
\setnum{ga.path.hard.rho}{-0.05}
\setnum{ga.path.hard.evsishare}{0.554}
\setnum{ga.path.permuted.jac0}{0.757}
\setnum{ga.path.permuted.jacfull}{0.043}
\setnum{ga.path.permuted.rho}{+0.02}
\setnum{ga.path.permuted.evsishare}{0.573}
\setnum{ga.scan.n_endpoints}{16}
\setnum{ga.scan.n_tests}{64}
\setnum{ga.scan.holm_survivors}{0}
\setnum{ga.scan.uncorrected.hard}{4}
\setnum{ga.scan.uncorrected.soft}{1}
\setnum{ga.scan.uncorrected.permuted}{6}
\setnum{ga.blood.scan.severerecall.bemps}{0.93650}
\setnum{ga.blood.scan.severerecall.hard.rel}{+0.06\%}
\setnum{ga.blood.scan.severerecall.hard.p}{0.271}
\setnum{ga.blood.scan.severerecall.soft.rel}{-0.13\%}
\setnum{ga.blood.scan.severerecall.soft.p}{0.861}
\setnum{ga.blood.scan.severerecall.permuted.rel}{+0.04\%}
\setnum{ga.blood.scan.severerecall.permuted.p}{0.415}
\setnum{ga.blood.scan.netbenefit.bemps}{0.19293}
\setnum{ga.blood.scan.netbenefit.hard.rel}{+0.26\%}
\setnum{ga.blood.scan.netbenefit.hard.p}{0.030}
\setnum{ga.blood.scan.netbenefit.soft.rel}{-0.02\%}
\setnum{ga.blood.scan.netbenefit.soft.p}{0.514}
\setnum{ga.blood.scan.netbenefit.permuted.rel}{+0.16\%}
\setnum{ga.blood.scan.netbenefit.permuted.p}{0.124}
\setnum{ga.blood.scan.accuracy.bemps}{0.84410}
\setnum{ga.blood.scan.accuracy.hard.rel}{+0.10\%}
\setnum{ga.blood.scan.accuracy.hard.p}{0.019}
\setnum{ga.blood.scan.accuracy.soft.rel}{+0.03\%}
\setnum{ga.blood.scan.accuracy.soft.p}{0.257}
\setnum{ga.blood.scan.accuracy.permuted.rel}{+0.10\%}
\setnum{ga.blood.scan.accuracy.permuted.p}{0.005}
\setnum{ga.blood.scan.macrof1.bemps}{0.82205}
\setnum{ga.blood.scan.macrof1.hard.rel}{+0.09\%}
\setnum{ga.blood.scan.macrof1.hard.p}{0.070}
\setnum{ga.blood.scan.macrof1.soft.rel}{+0.05\%}
\setnum{ga.blood.scan.macrof1.soft.p}{0.178}
\setnum{ga.blood.scan.macrof1.permuted.rel}{+0.14\%}
\setnum{ga.blood.scan.macrof1.permuted.p}{0.001}
\setnum{ga.blood.scan.auroc.bemps}{0.97500}
\setnum{ga.blood.scan.auroc.hard.rel}{+0.02\%}
\setnum{ga.blood.scan.auroc.hard.p}{0.145}
\setnum{ga.blood.scan.auroc.soft.rel}{-0.00\%}
\setnum{ga.blood.scan.auroc.soft.p}{0.789}
\setnum{ga.blood.scan.auroc.permuted.rel}{+0.02\%}
\setnum{ga.blood.scan.auroc.permuted.p}{0.040}
\setnum{ga.blood.scan.auprc.bemps}{0.87118}
\setnum{ga.blood.scan.auprc.hard.rel}{+0.12\%}
\setnum{ga.blood.scan.auprc.hard.p}{0.052}
\setnum{ga.blood.scan.auprc.soft.rel}{+0.06\%}
\setnum{ga.blood.scan.auprc.soft.p}{0.317}
\setnum{ga.blood.scan.auprc.permuted.rel}{+0.19\%}
\setnum{ga.blood.scan.auprc.permuted.p}{0.002}
\setnum{ga.blood.scan.brier.bemps}{0.22983}
\setnum{ga.blood.scan.brier.hard.rel}{-0.50\%}
\setnum{ga.blood.scan.brier.hard.p}{0.028}
\setnum{ga.blood.scan.brier.soft.rel}{-0.16\%}
\setnum{ga.blood.scan.brier.soft.p}{0.368}
\setnum{ga.blood.scan.brier.permuted.rel}{-0.57\%}
\setnum{ga.blood.scan.brier.permuted.p}{0.009}
\setnum{ga.blood.scan.nll.bemps}{0.50305}
\setnum{ga.blood.scan.nll.hard.rel}{-0.34\%}
\setnum{ga.blood.scan.nll.hard.p}{0.270}
\setnum{ga.blood.scan.nll.soft.rel}{+0.04\%}
\setnum{ga.blood.scan.nll.soft.p}{0.788}
\setnum{ga.blood.scan.nll.permuted.rel}{-0.69\%}
\setnum{ga.blood.scan.nll.permuted.p}{0.037}
\setnum{ga.blood.scan.ece.bemps}{0.03079}
\setnum{ga.blood.scan.ece.hard.rel}{-1.32\%}
\setnum{ga.blood.scan.ece.hard.p}{0.121}
\setnum{ga.blood.scan.ece.soft.rel}{+0.05\%}
\setnum{ga.blood.scan.ece.soft.p}{0.741}
\setnum{ga.blood.scan.ece.permuted.rel}{-1.15\%}
\setnum{ga.blood.scan.ece.permuted.p}{0.304}
\setnum{ga.blood.scan.realizedcostnorm.bemps}{0.03139}
\setnum{ga.blood.scan.realizedcostnorm.hard.rel}{-0.67\%}
\setnum{ga.blood.scan.realizedcostnorm.hard.p}{0.152}
\setnum{ga.blood.scan.realizedcostnorm.soft.rel}{+0.57\%}
\setnum{ga.blood.scan.realizedcostnorm.soft.p}{0.755}
\setnum{ga.blood.scan.realizedcostnorm.permuted.rel}{-0.27\%}
\setnum{ga.blood.scan.realizedcostnorm.permuted.p}{0.405}
\setnum{ga.blood.scan.earlycost.bemps}{0.04258}
\setnum{ga.blood.scan.earlycost.hard.rel}{+0.03\%}
\setnum{ga.blood.scan.earlycost.hard.p}{0.530}
\setnum{ga.blood.scan.earlycost.soft.rel}{+0.82\%}
\setnum{ga.blood.scan.earlycost.soft.p}{0.783}
\setnum{ga.blood.scan.earlycost.permuted.rel}{+0.35\%}
\setnum{ga.blood.scan.earlycost.permuted.p}{0.658}
\setnum{ga.blood.scan.latecost.bemps}{0.02273}
\setnum{ga.blood.scan.latecost.hard.rel}{-1.16\%}
\setnum{ga.blood.scan.latecost.hard.p}{0.042}
\setnum{ga.blood.scan.latecost.soft.rel}{+0.10\%}
\setnum{ga.blood.scan.latecost.soft.p}{0.630}
\setnum{ga.blood.scan.latecost.permuted.rel}{-0.75\%}
\setnum{ga.blood.scan.latecost.permuted.p}{0.230}
\setnum{ga.blood.scan.finalcost.bemps}{0.02005}
\setnum{ga.blood.scan.finalcost.hard.rel}{-0.65\%}
\setnum{ga.blood.scan.finalcost.hard.p}{0.309}
\setnum{ga.blood.scan.finalcost.soft.rel}{-0.93\%}
\setnum{ga.blood.scan.finalcost.soft.p}{0.089}
\setnum{ga.blood.scan.finalcost.permuted.rel}{-1.08\%}
\setnum{ga.blood.scan.finalcost.permuted.p}{0.155}
\setnum{ga.blood.scan.acqhighstakesfrac.bemps}{0.36010}
\setnum{ga.blood.scan.acqhighstakesfrac.hard.rel}{-0.25\%}
\setnum{ga.blood.scan.acqhighstakesfrac.hard.p}{0.841}
\setnum{ga.blood.scan.acqhighstakesfrac.soft.rel}{-0.09\%}
\setnum{ga.blood.scan.acqhighstakesfrac.soft.p}{0.892}
\setnum{ga.blood.scan.acqhighstakesfrac.permuted.rel}{-0.12\%}
\setnum{ga.blood.scan.acqhighstakesfrac.permuted.p}{0.702}
\setnum{ga.blood.scan.worstcellrate.bemps}{0.01371}
\setnum{ga.blood.scan.worstcellrate.hard.rel}{-1.40\%}
\setnum{ga.blood.scan.worstcellrate.hard.p}{0.178}
\setnum{ga.blood.scan.worstcellrate.soft.rel}{+2.15\%}
\setnum{ga.blood.scan.worstcellrate.soft.p}{0.853}
\setnum{ga.blood.scan.worstcellrate.permuted.rel}{-0.28\%}
\setnum{ga.blood.scan.worstcellrate.permuted.p}{0.561}
\setnum{ga.blood.scan.anyerrorrate.bemps}{0.17923}
\setnum{ga.blood.scan.anyerrorrate.hard.rel}{-0.32\%}
\setnum{ga.blood.scan.anyerrorrate.hard.p}{0.273}
\setnum{ga.blood.scan.anyerrorrate.soft.rel}{-0.52\%}
\setnum{ga.blood.scan.anyerrorrate.soft.p}{0.177}
\setnum{ga.blood.scan.anyerrorrate.permuted.rel}{-0.17\%}
\setnum{ga.blood.scan.anyerrorrate.permuted.p}{0.466}
\setnum{ga.path.scan.severerecall.bemps}{0.88680}
\setnum{ga.path.scan.severerecall.hard.rel}{-0.13\%}
\setnum{ga.path.scan.severerecall.hard.p}{0.605}
\setnum{ga.path.scan.severerecall.soft.rel}{+0.32\%}
\setnum{ga.path.scan.severerecall.soft.p}{0.117}
\setnum{ga.path.scan.severerecall.permuted.rel}{+0.02\%}
\setnum{ga.path.scan.severerecall.permuted.p}{0.562}
\setnum{ga.path.scan.netbenefit.bemps}{0.14200}
\setnum{ga.path.scan.netbenefit.hard.rel}{-0.39\%}
\setnum{ga.path.scan.netbenefit.hard.p}{0.712}
\setnum{ga.path.scan.netbenefit.soft.rel}{+0.10\%}
\setnum{ga.path.scan.netbenefit.soft.p}{0.353}
\setnum{ga.path.scan.netbenefit.permuted.rel}{+0.00\%}
\setnum{ga.path.scan.netbenefit.permuted.p}{0.501}
\setnum{ga.path.scan.accuracy.bemps}{0.62949}
\setnum{ga.path.scan.accuracy.hard.rel}{-0.07\%}
\setnum{ga.path.scan.accuracy.hard.p}{0.440}
\setnum{ga.path.scan.accuracy.soft.rel}{-0.31\%}
\setnum{ga.path.scan.accuracy.soft.p}{0.793}
\setnum{ga.path.scan.accuracy.permuted.rel}{+0.04\%}
\setnum{ga.path.scan.accuracy.permuted.p}{0.375}
\setnum{ga.path.scan.macrof1.bemps}{0.57448}
\setnum{ga.path.scan.macrof1.hard.rel}{+0.19\%}
\setnum{ga.path.scan.macrof1.hard.p}{0.356}
\setnum{ga.path.scan.macrof1.soft.rel}{-0.23\%}
\setnum{ga.path.scan.macrof1.soft.p}{0.729}
\setnum{ga.path.scan.macrof1.permuted.rel}{+0.01\%}
\setnum{ga.path.scan.macrof1.permuted.p}{0.461}
\setnum{ga.path.scan.auroc.bemps}{0.90418}
\setnum{ga.path.scan.auroc.hard.rel}{+0.21\%}
\setnum{ga.path.scan.auroc.hard.p}{0.166}
\setnum{ga.path.scan.auroc.soft.rel}{+0.10\%}
\setnum{ga.path.scan.auroc.soft.p}{0.409}
\setnum{ga.path.scan.auroc.permuted.rel}{+0.15\%}
\setnum{ga.path.scan.auroc.permuted.p}{0.220}
\setnum{ga.path.scan.auprc.bemps}{0.62257}
\setnum{ga.path.scan.auprc.hard.rel}{+0.36\%}
\setnum{ga.path.scan.auprc.hard.p}{0.295}
\setnum{ga.path.scan.auprc.soft.rel}{-0.29\%}
\setnum{ga.path.scan.auprc.soft.p}{0.836}
\setnum{ga.path.scan.auprc.permuted.rel}{+0.14\%}
\setnum{ga.path.scan.auprc.permuted.p}{0.398}
\setnum{ga.path.scan.brier.bemps}{0.51840}
\setnum{ga.path.scan.brier.hard.rel}{-0.04\%}
\setnum{ga.path.scan.brier.hard.p}{0.361}
\setnum{ga.path.scan.brier.soft.rel}{+0.21\%}
\setnum{ga.path.scan.brier.soft.p}{0.616}
\setnum{ga.path.scan.brier.permuted.rel}{-0.10\%}
\setnum{ga.path.scan.brier.permuted.p}{0.367}
\setnum{ga.path.scan.nll.bemps}{1.22746}
\setnum{ga.path.scan.nll.hard.rel}{-0.44\%}
\setnum{ga.path.scan.nll.hard.p}{0.249}
\setnum{ga.path.scan.nll.soft.rel}{-0.19\%}
\setnum{ga.path.scan.nll.soft.p}{0.513}
\setnum{ga.path.scan.nll.permuted.rel}{-0.48\%}
\setnum{ga.path.scan.nll.permuted.p}{0.311}
\setnum{ga.path.scan.ece.bemps}{0.07641}
\setnum{ga.path.scan.ece.hard.rel}{-0.45\%}
\setnum{ga.path.scan.ece.hard.p}{0.256}
\setnum{ga.path.scan.ece.soft.rel}{-0.26\%}
\setnum{ga.path.scan.ece.soft.p}{0.449}
\setnum{ga.path.scan.ece.permuted.rel}{+0.58\%}
\setnum{ga.path.scan.ece.permuted.p}{0.519}
\setnum{ga.path.scan.realizedcostnorm.bemps}{0.04074}
\setnum{ga.path.scan.realizedcostnorm.hard.rel}{+0.17\%}
\setnum{ga.path.scan.realizedcostnorm.hard.p}{0.522}
\setnum{ga.path.scan.realizedcostnorm.soft.rel}{-0.55\%}
\setnum{ga.path.scan.realizedcostnorm.soft.p}{0.245}
\setnum{ga.path.scan.realizedcostnorm.permuted.rel}{-0.06\%}
\setnum{ga.path.scan.realizedcostnorm.permuted.p}{0.512}
\setnum{ga.path.scan.earlycost.bemps}{0.04787}
\setnum{ga.path.scan.earlycost.hard.rel}{+0.12\%}
\setnum{ga.path.scan.earlycost.hard.p}{0.585}
\setnum{ga.path.scan.earlycost.soft.rel}{-0.88\%}
\setnum{ga.path.scan.earlycost.soft.p}{0.164}
\setnum{ga.path.scan.earlycost.permuted.rel}{+0.30\%}
\setnum{ga.path.scan.earlycost.permuted.p}{0.746}
\setnum{ga.path.scan.latecost.bemps}{0.03533}
\setnum{ga.path.scan.latecost.hard.rel}{-0.54\%}
\setnum{ga.path.scan.latecost.hard.p}{0.423}
\setnum{ga.path.scan.latecost.soft.rel}{-0.29\%}
\setnum{ga.path.scan.latecost.soft.p}{0.398}
\setnum{ga.path.scan.latecost.permuted.rel}{-0.29\%}
\setnum{ga.path.scan.latecost.permuted.p}{0.411}
\setnum{ga.path.scan.finalcost.bemps}{0.03406}
\setnum{ga.path.scan.finalcost.hard.rel}{-0.72\%}
\setnum{ga.path.scan.finalcost.hard.p}{0.260}
\setnum{ga.path.scan.finalcost.soft.rel}{+0.13\%}
\setnum{ga.path.scan.finalcost.soft.p}{0.536}
\setnum{ga.path.scan.finalcost.permuted.rel}{-0.74\%}
\setnum{ga.path.scan.finalcost.permuted.p}{0.238}
\setnum{ga.path.scan.acqhighstakesfrac.bemps}{0.34358}
\setnum{ga.path.scan.acqhighstakesfrac.hard.rel}{+0.86\%}
\setnum{ga.path.scan.acqhighstakesfrac.hard.p}{0.114}
\setnum{ga.path.scan.acqhighstakesfrac.soft.rel}{+1.41\%}
\setnum{ga.path.scan.acqhighstakesfrac.soft.p}{0.020}
\setnum{ga.path.scan.acqhighstakesfrac.permuted.rel}{+0.75\%}
\setnum{ga.path.scan.acqhighstakesfrac.permuted.p}{0.278}
\setnum{ga.path.scan.worstcellrate.bemps}{0.01625}
\setnum{ga.path.scan.worstcellrate.hard.rel}{-0.57\%}
\setnum{ga.path.scan.worstcellrate.hard.p}{0.353}
\setnum{ga.path.scan.worstcellrate.soft.rel}{-2.49\%}
\setnum{ga.path.scan.worstcellrate.soft.p}{0.147}
\setnum{ga.path.scan.worstcellrate.permuted.rel}{-0.68\%}
\setnum{ga.path.scan.worstcellrate.permuted.p}{0.501}
\setnum{ga.path.scan.anyerrorrate.bemps}{0.23167}
\setnum{ga.path.scan.anyerrorrate.hard.rel}{+0.21\%}
\setnum{ga.path.scan.anyerrorrate.hard.p}{0.717}
\setnum{ga.path.scan.anyerrorrate.soft.rel}{+0.91\%}
\setnum{ga.path.scan.anyerrorrate.soft.p}{0.863}
\setnum{ga.path.scan.anyerrorrate.permuted.rel}{+0.22\%}
\setnum{ga.path.scan.anyerrorrate.permuted.p}{0.741}
\setnum{ga.sweep.low.breast.hard}{-1.81\%}
\setnum{ga.sweep.low.breast.soft}{-3.12\%}
\setnum{ga.sweep.low.pneumonia.hard}{-1.24\%}
\setnum{ga.sweep.low.pneumonia.soft}{-1.30\%}
\setnum{ga.sweep.low.ade.hard}{-0.04\%}
\setnum{ga.sweep.low.ade.soft}{-0.30\%}
\setnum{ga.sweep.high.breast.hard}{+4.27\%}
\setnum{ga.sweep.high.breast.soft}{+6.50\%}
\setnum{ga.sweep.high.pneumonia.hard}{+0.17\%}
\setnum{ga.sweep.high.pneumonia.soft}{+2.23\%}
\setnum{ga.sweep.high.ade.hard}{+1.91\%}
\setnum{ga.sweep.high.ade.soft}{+1.49\%}
\setnum{ga.blood.batch.size}{50}
\setnum{ga.blood.overlap.r0med}{43}
\setnum{ga.blood.overlap.r0min}{35}
\setnum{ga.blood.overlap.r0max}{47}
\setnum{ga.blood.overlap.r1med}{1}
\setnum{ga.blood.overlap.r1min}{0}
\setnum{ga.blood.overlap.r1max}{5}
\setnum{ga.blood.overlap.permr0}{41}
\setnum{ga.blood.overlap.permr1}{1}
\setnum{ga.blood.overlap.chance}{0.2}
\setnum{ga.blood.overlap.maxdiff}{15}
\setnum{ga.blood.overlap.ncand}{11,749}
\setnum{ga.blood.time.random.acq}{7.1}
\setnum{ga.blood.time.random.train}{66}
\setnum{ga.blood.time.random.total}{25.5}
\setnum{ga.blood.time.entropy.acq}{7.1}
\setnum{ga.blood.time.entropy.train}{66}
\setnum{ga.blood.time.entropy.total}{25.4}
\setnum{ga.blood.time.bemps.acq}{10.5}
\setnum{ga.blood.time.bemps.train}{67}
\setnum{ga.blood.time.bemps.total}{27.1}
\setnum{ga.blood.time.hard.acq}{12.7}
\setnum{ga.blood.time.hard.train}{67}
\setnum{ga.blood.time.hard.total}{27.6}
\setnum{ga.blood.time.soft.acq}{14.4}
\setnum{ga.blood.time.soft.train}{66}
\setnum{ga.blood.time.soft.total}{27.9}
\setnum{ga.blood.time.permuted.acq}{12.4}
\setnum{ga.blood.time.permuted.train}{65}
\setnum{ga.blood.time.permuted.total}{27.0}
\setnum{ga.blood.evsi.act.first}{4.3\%}
\setnum{ga.blood.evsi.act.last}{0.5\%}
\setnum{ga.path.batch.size}{50}
\setnum{ga.path.overlap.r0med}{43}
\setnum{ga.path.overlap.r0min}{37}
\setnum{ga.path.overlap.r0max}{48}
\setnum{ga.path.overlap.r1med}{0}
\setnum{ga.path.overlap.r1min}{0}
\setnum{ga.path.overlap.r1max}{2}
\setnum{ga.path.overlap.permr0}{43}
\setnum{ga.path.overlap.permr1}{0}
\setnum{ga.path.overlap.chance}{0.1}
\setnum{ga.path.overlap.maxdiff}{13}
\setnum{ga.path.overlap.ncand}{20,000}
\setnum{ga.path.time.random.acq}{10.0}
\setnum{ga.path.time.random.train}{66}
\setnum{ga.path.time.random.total}{26.4}
\setnum{ga.path.time.entropy.acq}{9.8}
\setnum{ga.path.time.entropy.train}{64}
\setnum{ga.path.time.entropy.total}{25.6}
\setnum{ga.path.time.bemps.acq}{13.8}
\setnum{ga.path.time.bemps.train}{66}
\setnum{ga.path.time.bemps.total}{27.6}
\setnum{ga.path.time.hard.acq}{18.7}
\setnum{ga.path.time.hard.train}{67}
\setnum{ga.path.time.hard.total}{29.6}
\setnum{ga.path.time.soft.acq}{21.7}
\setnum{ga.path.time.soft.train}{67}
\setnum{ga.path.time.soft.total}{30.7}
\setnum{ga.path.time.permuted.acq}{17.1}
\setnum{ga.path.time.permuted.train}{61}
\setnum{ga.path.time.permuted.total}{27.1}
\setnum{ga.path.evsi.act.first}{7.7\%}
\setnum{ga.path.evsi.act.last}{3.8\%}

\setnum{bpc.family}{6}
\setnum{bpc.supported}{0}
\setnum{bpc.minrawp}{0.020}
\setnum{bpc.minholm}{0.117}
\setnum{bpc.n}{80}
\setnum{bpc.nruns}{1,200}
\setnum{bpc.seeds}{100--179}
\setnum{bpc.commit}{64ee8bc}
\setnum{bpc.fingerprint}{cbae67f775ea1732}
\setnum{bpc.breast.pc.rel}{-0.01\%}
\setnum{bpc.breast.pc.ci}{[-2.37,+2.37]}
\setnum{bpc.breast.pc.fav}{42/80}
\setnum{bpc.breast.pc.p}{0.959}
\setnum{bpc.breast.pc.gate}{fails}
\setnum{bpc.breast.entrand.rel}{-2.48\%}
\setnum{bpc.breast.entrand.ci}{[-5.12,+0.24]}
\setnum{bpc.breast.entrand.fav}{52/80}
\setnum{bpc.breast.entrand.p}{0.019}
\setnum{bpc.breast.env.fleet}{0.1890}
\setnum{bpc.breast.env.stored}{0.1865}
\setnum{bpc.breast.env.relpct}{+1.31\%}
\setnum{bpc.breast.hard.rel}{-0.53\%}
\setnum{bpc.breast.hard.ci}{[-2.09,+0.99]}
\setnum{bpc.breast.hard.fav}{41/80}
\setnum{bpc.breast.hard.rawp}{0.420}
\setnum{bpc.breast.hard.holmp}{1.000}
\setnum{bpc.breast.hard.bemps}{0.1890}
\setnum{bpc.breast.hard.dusal}{0.1880}
\setnum{bpc.breast.soft.rel}{+0.61\%}
\setnum{bpc.breast.soft.ci}{[-0.89,+2.11]}
\setnum{bpc.breast.soft.fav}{37/80}
\setnum{bpc.breast.soft.rawp}{0.804}
\setnum{bpc.breast.soft.holmp}{1.000}
\setnum{bpc.breast.soft.bemps}{0.1890}
\setnum{bpc.breast.soft.dusal}{0.1901}
\setnum{bpc.breast.hardent.rel}{+1.99\%}
\setnum{bpc.breast.hardent.ci}{[-0.37,+4.40]}
\setnum{bpc.breast.hardent.p}{0.100}
\setnum{bpc.breast.softent.rel}{+3.16\%}
\setnum{bpc.breast.softent.ci}{[+0.70,+5.61]}
\setnum{bpc.breast.softent.p}{0.004}
\setnum{bpc.breast.hardrand.rel}{-0.54\%}
\setnum{bpc.breast.hardrand.ci}{[-2.94,+1.91]}
\setnum{bpc.breast.hardrand.p}{0.552}
\setnum{bpc.breast.softrand.rel}{+0.60\%}
\setnum{bpc.breast.softrand.ci}{[-1.88,+3.11]}
\setnum{bpc.breast.softrand.p}{0.707}
\setnum{bpc.breast.bempsent.rel}{+2.53\%}
\setnum{bpc.breast.bempsent.ci}{[+0.37,+4.72]}
\setnum{bpc.breast.bempsent.p}{0.026}
\setnum{bpc.breast.mde.hard}{1.96\%}
\setnum{bpc.breast.mde.soft}{1.91\%}
\setnum{bpc.breast.pc.overmde}{0.0}
\setnum{bpc.breast.xenv.correct}{-0.53\%}
\setnum{bpc.breast.xenv.wrong}{+0.78\%}
\setnum{bpc.breast.xenv.offset}{+1.31\%}
\setnum{bpc.breast.xenv.rhowithin}{0.64}
\setnum{bpc.breast.xenv.rhocross}{0.25}
\setnum{bpc.breast.xenv.inflation}{1.45}
\setnum{bpc.pneumonia.pc.rel}{-7.82\%}
\setnum{bpc.pneumonia.pc.ci}{[-9.21,-6.43]}
\setnum{bpc.pneumonia.pc.fav}{71/80}
\setnum{bpc.pneumonia.pc.p}{<10^{-4}}
\setnum{bpc.pneumonia.pc.gate}{passes}
\setnum{bpc.pneumonia.entrand.rel}{-9.09\%}
\setnum{bpc.pneumonia.entrand.ci}{[-10.28,-7.90]}
\setnum{bpc.pneumonia.entrand.fav}{76/80}
\setnum{bpc.pneumonia.entrand.p}{<10^{-4}}
\setnum{bpc.pneumonia.env.fleet}{0.0248}
\setnum{bpc.pneumonia.env.stored}{0.0248}
\setnum{bpc.pneumonia.env.relpct}{+0.21\%}
\setnum{bpc.pneumonia.hard.rel}{-0.59\%}
\setnum{bpc.pneumonia.hard.ci}{[-1.18,-0.00]}
\setnum{bpc.pneumonia.hard.fav}{49/80}
\setnum{bpc.pneumonia.hard.rawp}{0.020}
\setnum{bpc.pneumonia.hard.holmp}{0.117}
\setnum{bpc.pneumonia.hard.bemps}{0.0248}
\setnum{bpc.pneumonia.hard.dusal}{0.0247}
\setnum{bpc.pneumonia.soft.rel}{-0.21\%}
\setnum{bpc.pneumonia.soft.ci}{[-0.93,+0.49]}
\setnum{bpc.pneumonia.soft.fav}{40/80}
\setnum{bpc.pneumonia.soft.rawp}{0.385}
\setnum{bpc.pneumonia.soft.holmp}{1.000}
\setnum{bpc.pneumonia.soft.bemps}{0.0248}
\setnum{bpc.pneumonia.soft.dusal}{0.0248}
\setnum{bpc.pneumonia.hardent.rel}{+0.79\%}
\setnum{bpc.pneumonia.hardent.ci}{[+0.10,+1.50]}
\setnum{bpc.pneumonia.hardent.p}{0.061}
\setnum{bpc.pneumonia.softent.rel}{+1.18\%}
\setnum{bpc.pneumonia.softent.ci}{[+0.43,+1.94]}
\setnum{bpc.pneumonia.softent.p}{0.006}
\setnum{bpc.pneumonia.hardrand.rel}{-8.37\%}
\setnum{bpc.pneumonia.hardrand.ci}{[-9.68,-7.08]}
\setnum{bpc.pneumonia.hardrand.p}{<10^{-4}}
\setnum{bpc.pneumonia.softrand.rel}{-8.02\%}
\setnum{bpc.pneumonia.softrand.ci}{[-9.38,-6.66]}
\setnum{bpc.pneumonia.softrand.p}{<10^{-4}}
\setnum{bpc.pneumonia.bempsent.rel}{+1.39\%}
\setnum{bpc.pneumonia.bempsent.ci}{[+0.61,+2.19]}
\setnum{bpc.pneumonia.bempsent.p}{0.002}
\setnum{bpc.pneumonia.mde.hard}{0.75\%}
\setnum{bpc.pneumonia.mde.soft}{0.91\%}
\setnum{bpc.pneumonia.pc.overmde}{10.4}
\setnum{bpc.pneumonia.xenv.correct}{-0.59\%}
\setnum{bpc.pneumonia.xenv.wrong}{-0.39\%}
\setnum{bpc.pneumonia.xenv.offset}{+0.21\%}
\setnum{bpc.pneumonia.xenv.rhowithin}{0.62}
\setnum{bpc.pneumonia.xenv.rhocross}{0.18}
\setnum{bpc.pneumonia.xenv.inflation}{1.44}
\setnum{bpc.ade.pc.rel}{-8.88\%}
\setnum{bpc.ade.pc.ci}{[-9.89,-7.85]}
\setnum{bpc.ade.pc.fav}{76/80}
\setnum{bpc.ade.pc.p}{<10^{-4}}
\setnum{bpc.ade.pc.gate}{passes}
\setnum{bpc.ade.entrand.rel}{-9.91\%}
\setnum{bpc.ade.entrand.ci}{[-10.83,-8.99]}
\setnum{bpc.ade.entrand.fav}{79/80}
\setnum{bpc.ade.entrand.p}{<10^{-4}}
\setnum{bpc.ade.env.fleet}{0.1354}
\setnum{bpc.ade.env.stored}{0.1369}
\setnum{bpc.ade.env.relpct}{-1.05\%}
\setnum{bpc.ade.hard.rel}{+0.57\%}
\setnum{bpc.ade.hard.ci}{[-0.22,+1.36]}
\setnum{bpc.ade.hard.fav}{35/80}
\setnum{bpc.ade.hard.rawp}{0.937}
\setnum{bpc.ade.hard.holmp}{1.000}
\setnum{bpc.ade.hard.bemps}{0.1354}
\setnum{bpc.ade.hard.dusal}{0.1362}
\setnum{bpc.ade.soft.rel}{-0.03\%}
\setnum{bpc.ade.soft.ci}{[-0.77,+0.70]}
\setnum{bpc.ade.soft.fav}{40/80}
\setnum{bpc.ade.soft.rawp}{0.510}
\setnum{bpc.ade.soft.holmp}{1.000}
\setnum{bpc.ade.soft.bemps}{0.1354}
\setnum{bpc.ade.soft.dusal}{0.1354}
\setnum{bpc.ade.hardent.rel}{+1.73\%}
\setnum{bpc.ade.hardent.ci}{[+1.01,+2.44]}
\setnum{bpc.ade.hardent.p}{<10^{-4}}
\setnum{bpc.ade.softent.rel}{+1.12\%}
\setnum{bpc.ade.softent.ci}{[+0.36,+1.87]}
\setnum{bpc.ade.softent.p}{0.005}
\setnum{bpc.ade.hardrand.rel}{-8.35\%}
\setnum{bpc.ade.hardrand.ci}{[-9.21,-7.49]}
\setnum{bpc.ade.hardrand.p}{<10^{-4}}
\setnum{bpc.ade.softrand.rel}{-8.90\%}
\setnum{bpc.ade.softrand.ci}{[-9.81,-7.99]}
\setnum{bpc.ade.softrand.p}{<10^{-4}}
\setnum{bpc.ade.bempsent.rel}{+1.15\%}
\setnum{bpc.ade.bempsent.ci}{[+0.36,+1.93]}
\setnum{bpc.ade.bempsent.p}{0.010}
\setnum{bpc.ade.mde.hard}{1.01\%}
\setnum{bpc.ade.mde.soft}{0.94\%}
\setnum{bpc.ade.pc.overmde}{8.8}
\setnum{bpc.ade.xenv.correct}{+0.57\%}
\setnum{bpc.ade.xenv.wrong}{-0.49\%}
\setnum{bpc.ade.xenv.offset}{-1.05\%}
\setnum{bpc.ade.xenv.rhowithin}{0.34}
\setnum{bpc.ade.xenv.rhocross}{0.20}
\setnum{bpc.ade.xenv.inflation}{1.10}
\setnum{bpc.bempsent.holm3max}{0.026}

\setnum{fa.family}{6}
\setnum{fa.supported}{0}
\setnum{fa.minrawp}{0.168}
\setnum{fa.minholm}{1.000}
\setnum{fa.nruns}{1,320}
\setnum{fa.seeds}{300--379}
\setnum{fa.path.seeds}{300--359}
\setnum{fa.path.status}{dropped before any confirmatory run}
\setnum{fa.commit}{e415d20}
\setnum{fa.fingerprint}{01a867b1e3feda06}
\setnum{fa.pilot.seeds}{290--294}
\setnum{fa.pilot.threshold}{30}
\setnum{fa.pilot.ade.threshold}{60}
\setnum{fa.pilot.blood.r0}{48}
\setnum{fa.pilot.blood.r1}{34}
\setnum{fa.pilot.blood.verdict}{passes}
\setnum{fa.pilot.ade.r0}{95}
\setnum{fa.pilot.ade.r1}{74}
\setnum{fa.pilot.ade.verdict}{passes}
\setnum{fa.pilot.path.r0}{49}
\setnum{fa.pilot.path.r1}{26}
\setnum{fa.pilot.path.verdict}{fails}
\setnum{fa.blood.n}{80}
\setnum{fa.blood.batch}{50}
\setnum{fa.blood.pc.rel}{-2.75\%}
\setnum{fa.blood.pc.ci}{[-4.44,-1.03]}
\setnum{fa.blood.pc.fav}{53/80}
\setnum{fa.blood.pc.p}{0.002}
\setnum{fa.blood.pc.gate}{passes}
\setnum{fa.blood.hard.rel}{+0.64\%}
\setnum{fa.blood.hard.ci}{[-0.29,+1.58]}
\setnum{fa.blood.hard.fav}{36/80}
\setnum{fa.blood.hard.rawp}{0.902}
\setnum{fa.blood.hard.holmp}{1.000}
\setnum{fa.blood.hard.bemps}{0.0506}
\setnum{fa.blood.hard.dusal}{0.0509}
\setnum{fa.blood.soft.rel}{+1.04\%}
\setnum{fa.blood.soft.ci}{[+0.18,+1.92]}
\setnum{fa.blood.soft.fav}{34/80}
\setnum{fa.blood.soft.rawp}{0.980}
\setnum{fa.blood.soft.holmp}{1.000}
\setnum{fa.blood.soft.bemps}{0.0506}
\setnum{fa.blood.soft.dusal}{0.0511}
\setnum{fa.blood.perm.rel}{+0.57\%}
\setnum{fa.blood.perm.ci}{[-0.58,+1.69]}
\setnum{fa.blood.perm.p}{0.272}
\setnum{fa.blood.hardperm.rel}{+0.07\%}
\setnum{fa.blood.hardperm.ci}{[-1.07,+1.26]}
\setnum{fa.blood.hardperm.p}{0.446}
\setnum{fa.blood.hardent.rel}{-4.32\%}
\setnum{fa.blood.hardent.ci}{[-6.06,-2.59]}
\setnum{fa.blood.hardent.p}{<10^{-4}}
\setnum{fa.blood.entrand.rel}{+2.30\%}
\setnum{fa.blood.entrand.ci}{[+0.67,+3.97]}
\setnum{fa.blood.entrand.p}{0.019}
\setnum{fa.blood.overlap.hb.r0.med}{49}
\setnum{fa.blood.overlap.hb.r0.min}{46}
\setnum{fa.blood.overlap.hb.r0.max}{50}
\setnum{fa.blood.overlap.hb.r1.med}{41}
\setnum{fa.blood.overlap.hb.r1.min}{18}
\setnum{fa.blood.overlap.hb.r1.max}{50}
\setnum{fa.blood.overlap.hb.r5.med}{5}
\setnum{fa.blood.overlap.hb.r5.min}{0}
\setnum{fa.blood.overlap.hb.r5.max}{10}
\setnum{fa.blood.overlap.hp.r0.med}{48}
\setnum{fa.blood.overlap.hp.r0.min}{45}
\setnum{fa.blood.overlap.hp.r0.max}{50}
\setnum{fa.blood.overlap.hp.r1.med}{36}
\setnum{fa.blood.overlap.hp.r1.min}{16}
\setnum{fa.blood.overlap.hp.r1.max}{49}
\setnum{fa.blood.overlap.hp.r5.med}{5}
\setnum{fa.blood.overlap.hp.r5.min}{1}
\setnum{fa.blood.overlap.hp.r5.max}{17}
\setnum{fa.blood.overlap.sb.r0.med}{49}
\setnum{fa.blood.overlap.sb.r0.min}{46}
\setnum{fa.blood.overlap.sb.r0.max}{50}
\setnum{fa.blood.overlap.sb.r1.med}{43}
\setnum{fa.blood.overlap.sb.r1.min}{18}
\setnum{fa.blood.overlap.sb.r1.max}{50}
\setnum{fa.blood.overlap.sb.r5.med}{5}
\setnum{fa.blood.overlap.sb.r5.min}{0}
\setnum{fa.blood.overlap.sb.r5.max}{18}
\setnum{fa.blood.within.random}{0.469}
\setnum{fa.blood.within.entropy}{0.415}
\setnum{fa.blood.within.bemps}{0.503}
\setnum{fa.blood.within.hard}{0.502}
\setnum{fa.blood.within.soft}{0.503}
\setnum{fa.blood.within.permuted}{0.509}
\setnum{fa.ade.n}{80}
\setnum{fa.ade.batch}{100}
\setnum{fa.ade.pc.rel}{-0.50\%}
\setnum{fa.ade.pc.ci}{[-1.13,+0.13]}
\setnum{fa.ade.pc.fav}{43/80}
\setnum{fa.ade.pc.p}{0.143}
\setnum{fa.ade.pc.gate}{fails}
\setnum{fa.ade.hard.rel}{-0.03\%}
\setnum{fa.ade.hard.ci}{[-0.28,+0.23]}
\setnum{fa.ade.hard.fav}{41/80}
\setnum{fa.ade.hard.rawp}{0.348}
\setnum{fa.ade.hard.holmp}{1.000}
\setnum{fa.ade.hard.bemps}{0.1808}
\setnum{fa.ade.hard.dusal}{0.1807}
\setnum{fa.ade.soft.rel}{-0.10\%}
\setnum{fa.ade.soft.ci}{[-0.36,+0.16]}
\setnum{fa.ade.soft.fav}{41/80}
\setnum{fa.ade.soft.rawp}{0.168}
\setnum{fa.ade.soft.holmp}{1.000}
\setnum{fa.ade.soft.bemps}{0.1808}
\setnum{fa.ade.soft.dusal}{0.1806}
\setnum{fa.ade.perm.rel}{+0.19\%}
\setnum{fa.ade.perm.ci}{[-0.09,+0.49]}
\setnum{fa.ade.perm.p}{0.347}
\setnum{fa.ade.hardperm.rel}{-0.22\%}
\setnum{fa.ade.hardperm.ci}{[-0.50,+0.05]}
\setnum{fa.ade.hardperm.p}{0.102}
\setnum{fa.ade.hardent.rel}{-0.36\%}
\setnum{fa.ade.hardent.ci}{[-0.91,+0.21]}
\setnum{fa.ade.hardent.p}{0.181}
\setnum{fa.ade.entrand.rel}{-0.17\%}
\setnum{fa.ade.entrand.ci}{[-0.91,+0.59]}
\setnum{fa.ade.entrand.p}{0.502}
\setnum{fa.ade.overlap.hb.r0.med}{94}
\setnum{fa.ade.overlap.hb.r0.min}{8}
\setnum{fa.ade.overlap.hb.r0.max}{100}
\setnum{fa.ade.overlap.hb.r1.med}{74}
\setnum{fa.ade.overlap.hb.r1.min}{19}
\setnum{fa.ade.overlap.hb.r1.max}{97}
\setnum{fa.ade.overlap.hb.r5.med}{69}
\setnum{fa.ade.overlap.hb.r5.min}{36}
\setnum{fa.ade.overlap.hb.r5.max}{83}
\setnum{fa.ade.overlap.hp.r0.med}{94}
\setnum{fa.ade.overlap.hp.r0.min}{69}
\setnum{fa.ade.overlap.hp.r0.max}{100}
\setnum{fa.ade.overlap.hp.r1.med}{74}
\setnum{fa.ade.overlap.hp.r1.min}{37}
\setnum{fa.ade.overlap.hp.r1.max}{96}
\setnum{fa.ade.overlap.hp.r5.med}{65}
\setnum{fa.ade.overlap.hp.r5.min}{42}
\setnum{fa.ade.overlap.hp.r5.max}{83}
\setnum{fa.ade.overlap.sb.r0.med}{94}
\setnum{fa.ade.overlap.sb.r0.min}{8}
\setnum{fa.ade.overlap.sb.r0.max}{100}
\setnum{fa.ade.overlap.sb.r1.med}{75}
\setnum{fa.ade.overlap.sb.r1.min}{20}
\setnum{fa.ade.overlap.sb.r1.max}{98}
\setnum{fa.ade.overlap.sb.r5.med}{71}
\setnum{fa.ade.overlap.sb.r5.min}{42}
\setnum{fa.ade.overlap.sb.r5.max}{87}
\setnum{fa.ade.within.random}{0.000}
\setnum{fa.ade.within.entropy}{0.000}
\setnum{fa.ade.within.bemps}{0.000}
\setnum{fa.ade.within.hard}{0.000}
\setnum{fa.ade.within.soft}{0.000}
\setnum{fa.ade.within.permuted}{0.000}
\setnum{fa.path.n}{60}
\setnum{fa.path.batch}{50}
\setnum{fa.path.pc.rel}{-8.31\%}
\setnum{fa.path.pc.ci}{[-10.10,-6.51]}
\setnum{fa.path.pc.fav}{51/60}
\setnum{fa.path.pc.p}{<10^{-4}}
\setnum{fa.path.pc.gate}{passes}
\setnum{fa.path.hard.rel}{-0.33\%}
\setnum{fa.path.hard.ci}{[-1.45,+0.76]}
\setnum{fa.path.hard.fav}{29/60}
\setnum{fa.path.hard.rawp}{0.412}
\setnum{fa.path.hard.holmp}{1.000}
\setnum{fa.path.hard.bemps}{0.0424}
\setnum{fa.path.hard.dusal}{0.0422}
\setnum{fa.path.soft.rel}{-0.26\%}
\setnum{fa.path.soft.ci}{[-1.26,+0.75]}
\setnum{fa.path.soft.fav}{32/60}
\setnum{fa.path.soft.rawp}{0.236}
\setnum{fa.path.soft.holmp}{1.000}
\setnum{fa.path.soft.bemps}{0.0424}
\setnum{fa.path.soft.dusal}{0.0423}
\setnum{fa.path.perm.rel}{-0.25\%}
\setnum{fa.path.perm.ci}{[-1.24,+0.71]}
\setnum{fa.path.perm.p}{0.921}
\setnum{fa.path.hardperm.rel}{-0.08\%}
\setnum{fa.path.hardperm.ci}{[-1.19,+1.06]}
\setnum{fa.path.hardperm.p}{0.295}
\setnum{fa.path.hardent.rel}{-10.15\%}
\setnum{fa.path.hardent.ci}{[-13.19,-7.39]}
\setnum{fa.path.hardent.p}{<10^{-4}}
\setnum{fa.path.entrand.rel}{+1.71\%}
\setnum{fa.path.entrand.ci}{[-0.98,+4.50]}
\setnum{fa.path.entrand.p}{0.419}
\setnum{fa.path.overlap.hb.r0.med}{49}
\setnum{fa.path.overlap.hb.r0.min}{46}
\setnum{fa.path.overlap.hb.r0.max}{50}
\setnum{fa.path.overlap.hb.r1.med}{34}
\setnum{fa.path.overlap.hb.r1.min}{8}
\setnum{fa.path.overlap.hb.r1.max}{50}
\setnum{fa.path.overlap.hb.r5.med}{1}
\setnum{fa.path.overlap.hb.r5.min}{0}
\setnum{fa.path.overlap.hb.r5.max}{5}
\setnum{fa.path.overlap.hp.r0.med}{49}
\setnum{fa.path.overlap.hp.r0.min}{46}
\setnum{fa.path.overlap.hp.r0.max}{50}
\setnum{fa.path.overlap.hp.r1.med}{24}
\setnum{fa.path.overlap.hp.r1.min}{7}
\setnum{fa.path.overlap.hp.r1.max}{50}
\setnum{fa.path.overlap.hp.r5.med}{1}
\setnum{fa.path.overlap.hp.r5.min}{0}
\setnum{fa.path.overlap.hp.r5.max}{4}
\setnum{fa.path.overlap.sb.r0.med}{49}
\setnum{fa.path.overlap.sb.r0.min}{47}
\setnum{fa.path.overlap.sb.r0.max}{50}
\setnum{fa.path.overlap.sb.r1.med}{37}
\setnum{fa.path.overlap.sb.r1.min}{9}
\setnum{fa.path.overlap.sb.r1.max}{50}
\setnum{fa.path.overlap.sb.r5.med}{1}
\setnum{fa.path.overlap.sb.r5.min}{0}
\setnum{fa.path.overlap.sb.r5.max}{7}
\setnum{fa.path.within.random}{0.555}
\setnum{fa.path.within.entropy}{0.482}
\setnum{fa.path.within.bemps}{0.680}
\setnum{fa.path.within.hard}{0.677}
\setnum{fa.path.within.soft}{0.677}
\setnum{fa.path.within.permuted}{0.687}
\setnum{fa.x.blood.hardent.ens}{-7.53\%}
\setnum{fa.x.blood.hardent.lap}{-4.32\%}
\setnum{fa.x.blood.entrand.ens}{-3.41\%}
\setnum{fa.x.blood.entrand.lap}{+2.30\%}
\setnum{fa.x.blood.pc.ens}{-10.07\%}
\setnum{fa.x.blood.pc.lap}{-2.75\%}
\setnum{fa.x.path.hardent.ens}{+5.07\%}
\setnum{fa.x.path.hardent.lap}{-10.15\%}
\setnum{fa.x.path.entrand.ens}{-8.14\%}
\setnum{fa.x.path.entrand.lap}{+1.71\%}
\setnum{fa.x.path.pc.ens}{-3.64\%}
\setnum{fa.x.path.pc.lap}{-8.31\%}
\setnum{fa.x.ade.pc.ens}{-8.88\%}
\setnum{fa.x.ade.pc.lap}{-0.50\%}
\setnum{fa.x.path.hardent.swing}{15.2}

\setnum{div.family}{4}
\setnum{div.supported}{3}
\setnum{div.ntasks}{4}
\setnum{div.minrawp}{0.0004}
\setnum{div.minholm}{0.002}
\setnum{div.nruns}{600}
\setnum{div.seeds}{100--179 (binary), 300--379 (multi-action)}
\setnum{div.commit}{64ee8bc}
\setnum{div.fingerprint}{cbae67f775ea1732}
\setnum{div.second.supported}{3}
\setnum{div.second.minholm}{0.006}
\setnum{div.second.minrel}{-3.10\%}
\setnum{div.second.maxrel}{-1.12\%}
\setnum{div.gate.ntasks}{4}
\setnum{div.gate.verdict}{passes}
\setnum{div.blood.n}{80}
\setnum{div.blood.hard.rel}{-0.37\%}
\setnum{div.blood.hard.ci}{[-1.73,+0.97]}
\setnum{div.blood.hard.fav}{44/80}
\setnum{div.blood.hard.rawp}{0.225}
\setnum{div.blood.hard.holmp}{0.225}
\setnum{div.blood.hard.mde}{1.73\%}
\setnum{div.blood.bemps.rel}{-1.12\%}
\setnum{div.blood.bemps.ci}{[-2.50,+0.20]}
\setnum{div.blood.bemps.fav}{39/80}
\setnum{div.blood.bemps.rawp}{0.138}
\setnum{div.blood.bemps.holmp}{0.138}
\setnum{div.blood.bemps.mde}{1.72\%}
\setnum{div.blood.pc.rel}{-10.07\%}
\setnum{div.blood.pc.gate}{passes}
\setnum{div.blood.overlap.r0}{0}
\setnum{div.blood.overlap.r1}{0}
\setnum{div.blood.overlap.r5}{0}
\setnum{div.blood.batch}{50}
\setnum{div.blood.pool}{11,799}
\setnum{div.blood.k}{50}
\setnum{div.blood.mean.harddiv}{0.0311}
\setnum{div.blood.mean.hardtopb}{0.0312}
\setnum{div.blood.mean.bempsdiv}{0.0310}
\setnum{div.blood.mean.bempstopb}{0.0314}
\setnum{div.blood.hdbt.rel}{-1.04\%}
\setnum{div.blood.hdbt.ci}{[-2.58,+0.42]}
\setnum{div.blood.hdbt.p}{0.250}
\setnum{div.blood.util.rel}{+0.08\%}
\setnum{div.blood.util.ci}{[-1.23,+1.41]}
\setnum{div.blood.util.p}{0.930}
\setnum{div.blood.xenv.ncross}{46}
\setnum{div.blood.xenv.nsame}{34}
\setnum{div.blood.xenv.cross}{+0.01\%}
\setnum{div.blood.xenv.same}{-0.86\%}
\setnum{div.path.n}{60}
\setnum{div.path.hard.rel}{-3.85\%}
\setnum{div.path.hard.ci}{[-6.11,-1.69]}
\setnum{div.path.hard.fav}{42/60}
\setnum{div.path.hard.rawp}{0.0004}
\setnum{div.path.hard.holmp}{0.002}
\setnum{div.path.hard.mde}{2.83\%}
\setnum{div.path.bemps.rel}{-3.10\%}
\setnum{div.path.bemps.ci}{[-5.57,-0.65]}
\setnum{div.path.bemps.fav}{40/60}
\setnum{div.path.bemps.rawp}{0.008}
\setnum{div.path.bemps.holmp}{0.015}
\setnum{div.path.bemps.mde}{3.14\%}
\setnum{div.path.pc.rel}{-3.64\%}
\setnum{div.path.pc.gate}{passes}
\setnum{div.path.overlap.r0}{0}
\setnum{div.path.overlap.r1}{0}
\setnum{div.path.overlap.r5}{0}
\setnum{div.path.batch}{50}
\setnum{div.path.pool}{20,000}
\setnum{div.path.k}{50}
\setnum{div.path.mean.harddiv}{0.0392}
\setnum{div.path.mean.hardtopb}{0.0408}
\setnum{div.path.mean.bempsdiv}{0.0395}
\setnum{div.path.mean.bempstopb}{0.0407}
\setnum{div.path.hdbt.rel}{-3.69\%}
\setnum{div.path.hdbt.ci}{[-6.29,-1.07]}
\setnum{div.path.hdbt.p}{0.005}
\setnum{div.path.util.rel}{-0.61\%}
\setnum{div.path.util.ci}{[-2.71,+1.46]}
\setnum{div.path.util.p}{0.734}
\setnum{div.path.xenv.ncross}{40}
\setnum{div.path.xenv.nsame}{20}
\setnum{div.path.xenv.cross}{-4.20\%}
\setnum{div.path.xenv.same}{-3.14\%}
\setnum{div.pneumonia.n}{80}
\setnum{div.pneumonia.hard.rel}{-1.09\%}
\setnum{div.pneumonia.hard.ci}{[-1.82,-0.34]}
\setnum{div.pneumonia.hard.fav}{48/80}
\setnum{div.pneumonia.hard.rawp}{0.003}
\setnum{div.pneumonia.hard.holmp}{0.008}
\setnum{div.pneumonia.hard.mde}{0.94\%}
\setnum{div.pneumonia.bemps.rel}{-1.27\%}
\setnum{div.pneumonia.bemps.ci}{[-2.06,-0.48]}
\setnum{div.pneumonia.bemps.fav}{45/80}
\setnum{div.pneumonia.bemps.rawp}{0.003}
\setnum{div.pneumonia.bemps.holmp}{0.008}
\setnum{div.pneumonia.bemps.mde}{1.01\%}
\setnum{div.pneumonia.pc.rel}{-7.82\%}
\setnum{div.pneumonia.pc.gate}{passes}
\setnum{div.pneumonia.overlap.r0}{10}
\setnum{div.pneumonia.overlap.r1}{2}
\setnum{div.pneumonia.overlap.r5}{3}
\setnum{div.pneumonia.batch}{50}
\setnum{div.pneumonia.pool}{4,608}
\setnum{div.pneumonia.k}{50}
\setnum{div.pneumonia.mean.harddiv}{0.0244}
\setnum{div.pneumonia.mean.hardtopb}{0.0247}
\setnum{div.pneumonia.mean.bempsdiv}{0.0245}
\setnum{div.pneumonia.mean.bempstopb}{0.0248}
\setnum{div.pneumonia.hdbt.rel}{-1.67\%}
\setnum{div.pneumonia.hdbt.ci}{[-2.46,-0.89]}
\setnum{div.pneumonia.hdbt.p}{<10^{-4}}
\setnum{div.pneumonia.util.rel}{-0.41\%}
\setnum{div.pneumonia.util.ci}{[-1.09,+0.26]}
\setnum{div.pneumonia.util.p}{0.389}
\setnum{div.pneumonia.xenv.ncross}{80}
\setnum{div.pneumonia.xenv.nsame}{0}
\setnum{div.pneumonia.xenv.cross}{-1.09\%}
\setnum{div.pneumonia.xenv.same}{n/a}
\setnum{div.ade.n}{80}
\setnum{div.ade.hard.rel}{-1.16\%}
\setnum{div.ade.hard.ci}{[-1.90,-0.41]}
\setnum{div.ade.hard.fav}{48/80}
\setnum{div.ade.hard.rawp}{0.003}
\setnum{div.ade.hard.holmp}{0.008}
\setnum{div.ade.hard.mde}{0.96\%}
\setnum{div.ade.bemps.rel}{-1.38\%}
\setnum{div.ade.bemps.ci}{[-2.23,-0.52]}
\setnum{div.ade.bemps.fav}{49/80}
\setnum{div.ade.bemps.rawp}{0.002}
\setnum{div.ade.bemps.holmp}{0.006}
\setnum{div.ade.bemps.mde}{1.09\%}
\setnum{div.ade.pc.rel}{-8.88\%}
\setnum{div.ade.pc.gate}{passes}
\setnum{div.ade.overlap.r0}{35}
\setnum{div.ade.overlap.r1}{10}
\setnum{div.ade.overlap.r5}{6}
\setnum{div.ade.batch}{100}
\setnum{div.ade.pool}{4,101}
\setnum{div.ade.k}{100}
\setnum{div.ade.mean.harddiv}{0.1346}
\setnum{div.ade.mean.hardtopb}{0.1362}
\setnum{div.ade.mean.bempsdiv}{0.1336}
\setnum{div.ade.mean.bempstopb}{0.1354}
\setnum{div.ade.hdbt.rel}{-0.59\%}
\setnum{div.ade.hdbt.ci}{[-1.41,+0.22]}
\setnum{div.ade.hdbt.p}{0.180}
\setnum{div.ade.util.rel}{+0.80\%}
\setnum{div.ade.util.ci}{[+0.05,+1.56]}
\setnum{div.ade.util.p}{0.053}
\setnum{div.ade.xenv.ncross}{0}
\setnum{div.ade.xenv.nsame}{80}
\setnum{div.ade.xenv.cross}{n/a}
\setnum{div.ade.xenv.same}{-1.16\%}

\newtheorem{assumption}{Assumption}
\newtheorem{lemma}{Lemma}
\newtheorem{theorem}{Theorem}
\newtheorem{proposition}{Proposition}
\newtheorem{corollary}{Corollary}

\newcommand{\X}{\mathcal{X}}
\newcommand{\Y}{\mathcal{Y}}
\newcommand{\A}{\mathcal{A}}
\newcommand{\D}{\mathcal{D}}
\newcommand{\U}{\mathcal{U}}
\newcommand{\DeltaY}{\Delta(\Y)}
\renewcommand{\E}{\mathbb{E}}
\newcommand{\Reg}{\operatorname{Reg}}
\renewcommand{\ri}{\operatorname{ri}}
\newcommand{\argmaxx}{\operatorname*{arg\,max}}
\newcommand{\argminn}{\operatorname*{arg\,min}}
\DeclareAcronym{al}{
  short = AL ,
  long = active learning
}
\DeclareAcronym{dusal}{
  short = DUSAL ,
  long = Domain-Utility-Sensitive Active Learning
}
\DeclareAcronym{bemps}{
  short = BEMPS ,
  long = Bayesian Estimate of Mean Proper Scores
}
\DeclareAcronym{bald}{
  short = BALD ,
  long = Bayesian Active Learning by Disagreement
}
\DeclareAcronym{badge}{
  short = BADGE ,
  long = Batch Active Learning by Diverse Gradient Embeddings
}
\DeclareAcronym{epig}{
  short = EPIG ,
  long = expected predictive information gain
}
\DeclareAcronym{evsi}{
  short = EVSI ,
  long = expected value of sample information
}
\DeclareAcronym{softmocu}{
  short = Soft-MOCU ,
  long = soft mean objective cost of uncertainty
}
\DeclareAcronym{ldbal}{
  short = LD-BAL ,
  long = Loss-Driven Bayesian Active Learning
}
\DeclareAcronym{kl}{
  short = KL ,
  long = Kullback--Leibler
}
\DeclareAcronym{mc}{
  short = MC ,
  long = Monte Carlo
}

\DeclareAcronym{aulc}{
  short = AULC ,
  long = area under the learning curve
}
\DeclareAcronym{auroc}{
  short = AUROC ,
  long = area under the receiver operating characteristic curve
}
\DeclareAcronym{auprc}{
  short = AUPRC ,
  long = area under the precision--recall curve
}
\DeclareAcronym{ece}{
  short = ECE ,
  long = expected calibration error
}
\DeclareAcronym{nll}{
  short = NLL ,
  long = negative log-likelihood
}
\DeclareAcronym{ce}{
  short = CE ,
  long = cross-entropy
}
\DeclareAcronym{bh}{
  short = BH ,
  long = Bayes-value Hard training score
}
\DeclareAcronym{fn}{
  short = FN ,
  long = false negative
}
\DeclareAcronym{fp}{
  short = FP ,
  long = false positive
}
\DeclareAcronym{ci}{
  short = CI ,
  long = confidence interval
}
\DeclareAcronym{se}{
  short = SE ,
  long = standard error
}
\DeclareAcronym{ade}{
  short = ADE ,
  long = adverse drug event
}
\DeclareAcronym{mde}{
  short = MDE ,
  long = minimum detectable effect
}
\DeclareAcronym{ucb}{
  short = UCB ,
  long = upper confidence bound
}
\DeclareAcronym{ols}{
  short = OLS ,
  long = ordinary least squares
}
\DeclareAcronym{sd}{
  short = SD ,
  long = standard deviation
}
\DeclareAcronym{gpu}{
  short = GPU ,
  long = graphics processing unit
}

\newcommand{\method}{\acs{dusal}}
\newcommand{\methodhard}{\acs{dusal}-Hard}
\newcommand{\methodsoft}{\acs{dusal}-Soft}
\newcommand{\methoddiv}{\acs{dusal}-Div}
\renewcommand{\KL}{\operatorname{\acs{kl}}}
\newcommand{\EVSI}{\operatorname{\acs{evsi}}}

\newcommand{\Acq}{\operatorname{Acq}}
\newcommand{\Aeff}{\mathcal{A}_{\mathrm{eff}}}
\newcommand{\Ldec}{L_U^{\mathrm{dec}}}
\newcommand{\LCdec}{L_C^{\mathrm{dec}}}

\title{\bfseries Decision-Aware Bayesian Active Learning\\with Strictly Proper Scores}
\author{Lan Du$^{1}$ \qquad Xiangwen Yang$^{2}$ \qquad Jianping Gou$^{3}$ \qquad Gang Liu$^{4}$\\[4pt]
  \small $^{1}$Monash University, Australia \qquad $^{2}$University of Sydney, Australia\\
  \small $^{3}$Southwest University, China\\
  \small $^{4}$College of Computer Science and Technology,\\
  \small Harbin Engineering University, CHINA\\
  \small\texttt{Lan.Du@monash.edu}}
\date{}

\definecolor{DUSALHardColor}{HTML}{1F5A94}
\definecolor{DUSALSoftColor}{HTML}{6A3D9A}
\definecolor{DUSALAdverseColor}{HTML}{B04A00}
\providecommand{\hardsetting}[1]{\textcolor{DUSALHardColor}{\textbf{#1}}}
\providecommand{\softsetting}[1]{\textcolor{DUSALSoftColor}{\textbf{#1}}}
\providecommand{\bestcell}[1]{\mathbf{#1}}
\providecommand{\secondcell}[1]{\underline{#1}}
\providecommand{\favdelta}[1]{\textcolor{DUSALHardColor}{\mathbf{#1}}}
\providecommand{\adversedelta}[1]{\textcolor{DUSALAdverseColor}{#1}}

\begin{document}

\maketitle

\begin{abstract}
A label that substantially improves a probability estimate may leave the
preferred action unchanged. How should a Bayesian active learner value
a smaller improvement that changes the decision? We introduce
\acf{dusal} for classification with a finite set of actions and a specified
utility for each action and outcome. \methodhard{} adds normalized Bayes
value to the potential of a strictly proper score. The resulting score
penalizes misreported probabilities in expectation by the sum of predictive
divergence and scaled decision regret. Within the stated convex class, this identity determines
the augmentation up to affine terms. Under exact Bayesian updating, the
value of a label separates into expected predictive improvement and the
expected value of acting on the new information. \methodsoft{} can also
distinguish updates that leave the preferred action unchanged.
In controlled finite models, these mechanisms reduce decision regret and
expose a trade-off with probability accuracy. On five public medical
classification tasks, utility changes which labels are selected. Neither
variant shows a cost reduction over the matched predictive rule,
\acf{bemps}, that survives Holm correction. Diversifying batches reduces
cost for both Hard and \acs{bemps} on three of four tasks. One of these
tasks involves text, and its reconstructed split contains duplicate
sentences across training and test sets. The results distinguish changes
in label selection from improvements in decisions.

\end{abstract}

\section{Introduction}
\label{sec:introduction}
Which fault report should a maintenance team investigate next? Resolving
one case may greatly improve a model's probability estimates without
changing which vehicles it flags for inspection. Another may change the
estimates only slightly, yet reverse an inspection decision. The Scania
air-pressure-system challenge assigns a cost of 10 to an unnecessary
inspection and 500 to a missed fault \citep{ScaniaAPS2016}. These costs
apply to future decisions, not to labeling a report. Inspection motivates
our question; our public-data experiments concern medical classification.

Pool-based \acf{al} chooses which examples to label under a fixed budget.
\acs{bemps} values a label by the expected improvement in a proper score
across a target population
\citep{TanDuBuntine2021}. A strictly proper score gives the highest
expected reward only to the true probability distribution
\citep{Savage1971,GneitingRaftery2007,WaghmareZiegel2026}. A second approach
values information by the improvement in the action taken after seeing it
\citep{DeGroot1962,ChalonerVerdinelli1995}. The two approaches can rank
labels differently even when they use the same model and target population.

\begin{samepage}
\textbf{When do the rankings differ?}
Consider the two independent queries in our controlled example E1.
Each label reveals which of two equally likely states governs the
outcome probability at one reference input. A false negative costs 19 and a false positive costs 1,
so at positive-class probability $p$ the minimum expected cost is
$R(p)=\min\{19p,1-p\}$. The preferred action changes at $p=0.05$.

\begin{center}
\small
\begin{tabular}{@{}lccrrr@{}}
\toprule
Query & Current $p$ & Possible updates $p'$ &
  Predictive gain & Decision gain & Combined gain\\
\midrule
$A$ & 0.048 & 0.008 or 0.088 & 0.0016 & 0.0200 & \textbf{0.0216}\\
$B$ & 0.500 & 0.390 or 0.610 & \textbf{0.0121} & 0 & 0.0121\\
\bottomrule
\end{tabular}
\end{center}

With the quadratic score, the predictive gain is $\mathbb E[(p'-p)^2]$.
\acs{bemps} therefore chooses $B$. Both updates for $B$ leave the
positive action optimal. For $A$, the expected cost falls from $0.912$ to
$(0.152+0.912)/2=0.532$. Dividing the difference by the largest possible
regret, 19, gives a decision gain of $0.0200$. With unit weight on this
gain, our Hard rule chooses $A$. The values are per affected reference
input; equal reference weights halve both rows without changing either
ranking. More generally, weighting the decision gain by $\lambda$ reverses
the predictive ranking precisely when $0.0200\lambda>0.0121-0.0016$,
or $\lambda>0.525$.
\end{samepage}

\textbf{How much do the costs matter?}
Keep the two hypothetical queries fixed but substitute the Scania penalties.
The threshold falls to $10/(500+10)\simeq 1.96\%$. The two updates for
$A$ still straddle it, but the normalized decision gain is now
$(9.52-(4+9.12)/2)/500=0.00592$. With $\lambda=1$, the combined gain
for $A$ is $0.00752$, below $0.0121$ for $B$. Both rules now choose $B$.
The prospect of changing an action matters only to the extent that its
expected benefit offsets the predictive gain forgone elsewhere.

\textbf{Which score gives this trade-off?}
Changing the action threshold at evaluation time cannot change which
labels a learner has already acquired. Weighting a prediction loss by
class costs can change which probabilities it rewards
\citep{HernandezOralloEtAl2012}. We ask how a Bayesian active learner can
reward accurate probability estimates while accounting for the excess cost
of a decision based on an inaccurate estimate. We introduce \acf{dusal},
which uses a table with one row per action and one column per outcome.
Several outcomes can call for the same action, yet the cost of that action
can differ across outcomes. Our main contribution is a scoring framework
that connects probability estimation, decision regret and label selection.

\begin{enumerate}[label=\textbf{\arabic*.},itemsep=3pt,topsep=3pt]
\item \textbf{Forecasts and decisions.} \methodhard{} adds normalized Bayes
value to the potential of a strictly proper score. The expected score gap is
exactly the predictive divergence plus scaled decision regret
(Theorem~\ref{thm:strict}). The converse identifies the convex augmentation
up to affine terms (Theorem~\ref{thm:characterization}).
\item \textbf{Which labels matter.} Under exact updating, Hard adds a
scaled \acf{evsi} to \acs{bemps} (Theorem~\ref{thm:acquisition}).
\methodsoft{} responds to relative action utilities even when no single
label changes the optimal action. We give sufficient conditions for
convergence of the single-query process (Theorem~\ref{thm:convergence}).
\item \textbf{Evidence at finite budgets.} Exact models isolate when these
rules reduce regret and when retaining predictive accuracy costs decision
performance. Five public medical tasks provide a separate evaluation
with learned predictors and research-defined costs. On the recorded
splits, diversification reduces cost for both Hard and \acs{bemps}
on three of four tasks (see Appendix~\ref{app:data} for text overlap);
utility-specific gains over matched \acs{bemps} remain unconfirmed.
\end{enumerate}

\section{Related Work}
\label{sec:related}

\textbf{Predictive Bayesian acquisition and batch diversity.}
Uncertainty and model-change criteria \citep{Settles2009} include
\acf{bald} and BatchBALD \citep{HoulsbyEtAl2011,GalEtAl2017,KirschEtAl2019}.
\Acf{epig} averages predictive mutual information over a target distribution
\citep{BickfordSmithEtAl2023EPIG}, analogous to our deployment distribution.
\citet{TanDuBuntine2021} derive \acs{bemps} from expected proper-score
improvement and prove convergence. Their batch rule clusters the
highest-scoring fraction of candidates by their expected score changes
across reference inputs and selects the candidate nearest each centroid.
Core-set, \acf{badge}, and uncertainty herding diversify representations,
gradients, or coverage \citep{SenerSavarese2018,AshEtAl2020,BaeEtAl2025}.
\methoddiv{} adapts the \acs{bemps} batch rule to utility-tailored scores
and weights the reference inputs by their deployment probabilities.
We cluster the entire eligible candidate set without first filtering by
score. Applying this same rule to \acs{bemps} separates the contribution
of the utility term from that of the batch rule.

\textbf{Decision-aware and loss-driven acquisition.}
\citet{DeGroot1962}'s information criterion gives \acs{evsi} when loss is
negative utility. Methods target decision regions
\citep{JavdaniEtAl2014}, treatment-effect decisions \citep{SundinEtAl2019},
optimal-decision uncertainty \citep{FilstroffEtAl2024}, or operational cost
through \acf{softmocu} \citep{ZhaoEtAl2021}. Amortized design learns
query and decision policies \citep{HuangEtAl2024DecisionBED}. \Acf{ldbal}
derives acquisition from a terminal loss \citep{HuangEtAl2026LossDriven}.
With matched Bayesian updating and target distribution, the negative
\method{} score yields our exact one-query objective. \method{} supplies
invariant utility-derived proper scores and Hard's exact-regret characterization.
Subgradients handle action ties; \acs{ldbal}'s
weighted-Bregman theorem assumes differentiable potentials.

\textbf{Utility-tailored scores and calibration.}
Bayes acts induce proper scores and decision discrepancies
\citep{Dawid2007,GrunwaldDawid2004}, within the proper-score/Bregman framework
\citep{GneitingRaftery2007,Ovcharov2018,WaghmareZiegel2026}.
Decision-tailored scoring \citep{JohnstoneJoseWinkler2011} includes proper
losses and generalized variance for random probability estimates
\citep{SmithEtAl2026DecisionTailored}. \method{} applies this Bregman-variance
form to posterior predictives. Related work constructs task-specific proper
losses through local curvature matching \citep{PlaudEtAl2026}, trains
predictors through downstream optimization
\citep{WilderEtAl2019,ElmachtoubGrigas2022}, or evaluates and improves
decision-aware calibration
\citep{ZhaoEtAl2021DecisionCalibration,HegazyEtAl2026UtilityCalibration}.
\method{} instead uses a deployment utility table to select training labels.
Its Hard construction combines a strictly proper predictive score with an
exact decision-regret contribution, characterized up to affine terms.
Under exact Bayesian updating, the resulting acquisition separates predictive
score improvement from decision information, making the role of utility explicit.

\textbf{Annotation cost and deployment utility.}
\method{} values training labels by deployment utility, distinct from
KnapsackBALD's unequal annotation costs \citep{DossouEtAl2026} and test
acquisition at decision time \citep{PiskorzEtAl2025,RuhrbergEstevezEtAl2025}.
Imbalance-aware and biomedical acquisition address class coverage, redundancy,
or uncertainty in pretrained models
\citep{NuggehalliEtAl2025,ZhangEtAl2026FoundationPriors,LuthEtAl2026,XieEtAl2026}
and complement the deployment-utility objective studied here.

\section{Utility-Tailored Proper-Score Active Learning}
\label{sec:method}

A query is a request for one training label. An action is a choice made
using the resulting predictor, often at a different input. For example,
labeling a training record may change whether future equipment is sent
for inspection. The utility table specifies the consequences of each
action, while the reference distribution specifies whose predictions
matter. We first define a score for one prediction, then average its
expected improvement to rank queries.

Let $\X$ be the input space, $\Y=\{1,\ldots,K\}$ the outcome space, and
$\DeltaY=\{p\in\mathbb R^K:p_y\geq0\ \forall y\in\Y,
\sum_{y\in\Y}p_y=1\}$ the probability simplex. After
$n$ queries, the learner has a labeled set $L_n$, an unlabeled pool $\U_n$, a
posterior $\pi_n(\theta)=p(\theta\mid L_n)$ over a model parameter
$\theta\in\Theta$, and posterior predictive distribution
$p_n(y\mid x)=\E_{\theta\sim\pi_n}[p(y\mid x,\theta)]$.

Let $\A=\{1,\ldots,M\}$ be a finite set of deployment actions and
$U\in\mathbb R^{M\times K}$ an action--utility table, where $U(a,y)$ is the
utility of action $a$ under outcome $y$. The action count $M$ may differ from
$K$; deployment utility is distinct from labeling cost. Writing
$u_a=(U(a,1),\ldots,U(a,K))^\top$, the Bayes value at predictive distribution
$p$ is $V_U(p)=\max_{a\in\A}u_a^\top p$. An action attaining this maximum is
Bayes optimal, and its Bayes region contains all such $p$. Decision boundaries
require jointly optimal actions, not merely pairwise utility equality
(Appendix~\ref{app:maps}).

A fixed probability measure $\mu$ on $\X$ represents deployment; score
improvement is averaged over $z\sim\mu$. An unlabeled reference cohort
$E=\{z_m\}_{m=1}^N$ defines the
empirical measure $\widehat\mu=\sum_{m=1}^N\omega_m\delta_{z_m}$, where
$\delta_{z_m}$ is a point mass at $z_m$, $\omega_m\geq0$, and
$\sum_m\omega_m=1$. Without an external cohort, the initial pool is a declared
proxy; either way, reference points and weights are fixed before acquisition.
They remain fixed across rounds. Larger weights give reference inputs more
influence on acquisition and can change rankings; unlike $\lambda$, they specify
the population, not the utility contribution. We report no dedicated cohort or weight
sensitivity study or deployment-shift test, so finite-budget performance under
alternative reference choices remains unmeasured.

Hard and Soft specify utility-derived potentials; Div is a batch-selection
extension using their score-change profiles (Appendix
Table~\ref{tab:variants}). We use Hard and Soft as shorthand where unambiguous.
Theorems~\ref{thm:strict}--\ref{thm:characterization} justify the score,
Theorem~\ref{thm:acquisition} gives its acquisition rule, and
Theorem~\ref{thm:convergence} establishes conditional convergence.
Section~\ref{sec:experiments} tests mechanisms and finite-budget effects.

\subsection{Bayes-value augmentation of a proper score}
\label{sec:maps}

Let $H:\D_H\to\mathbb R$ be a finite convex potential on a convex prediction domain
$\D_H\subseteq\DeltaY$. At each $q\in\D_H$, choose a finite relative
subgradient $h_H(q)$ satisfying
$H(p)\geq H(q)+\langle h_H(q),p-q\rangle$ for every $p\in\D_H$. The resulting
score and Bregman divergence are
\begin{equation}
  S_H(q,y)=H(q)+\langle e_y-q,h_H(q)\rangle,\qquad
  D_H(p,q)=H(p)-H(q)-\langle h_H(q),p-q\rangle,
  \label{eq:base-score}
\end{equation}
where $e_y\in\DeltaY$ places unit mass on outcome $y$. We assume
$D_H(p,q)>0$ whenever $p\neq q$, so $S_H$ is strictly proper on $\D_H$.
Algorithms~\ref{alg:main}--\ref{alg:div} (Appendix~\ref{app:algorithms}) default to the quadratic base
$H_{\rm quad}(p)=\|p\|_2^2/2$ on the full simplex, for which
$h_{H_{\rm quad}}(q)=q$ and
$D_{H_{\rm quad}}(p,q)=\|p-q\|_2^2/2$. Other bases require finite relative
subgradients throughout their declared prediction domains.

To prevent redundant actions from changing normalization and acquisition,
first collapse rows
$a$ and $b$ when $u_a^\top p=u_b^\top p$ for every $p\in\D_H$. Write
$\ri(\D_H)$ for its relative interior. Among the remaining rows, retain
action $a$ exactly when some $p\in\ri(\D_H)$ satisfies
$u_a^\top p>u_b^\top p$ for every $b\in\A\setminus\{a\}$; call this set
$\Aeff$. Discarded rows are envelope-redundant, including dominated actions
and actions optimal only at ties. Lemma~\ref{lem:effective-actions} ensures
$\Aeff$ is nonempty and preserves $V_U$ on $\D_H$.

Because reduction can remove tied actions, we define the deployment tie rule
afterward. All subsequent maxima use $\Aeff$:
\[
  V_U(p)=\max_{a\in\Aeff}u_a^\top p,
  \qquad
  a_U(p)\in\argmaxx_{a\in\Aeff}u_a^\top p,
\]
The rule returns $a_U(p)$; regret
$\Reg_U(q;p)=V_U(p)-u_{a_U(q)}^\top p$ evaluates the action selected by prediction
$q$ under distribution $p$. We normalize by the largest attainable regret:
\begin{equation}
  \Ldec
  =\sup_{a\in\Aeff,\,p\in\D_H}\{V_U(p)-u_a^\top p\}
  =\sup_{p,q\in\D_H}\Reg_U(q;p).
  \label{eq:decision-scale}
\end{equation}
The supremum allows $\D_H$ to be relatively open. On the full simplex it has
the closed form
\[
  \Ldec=\max_{a,b\in\Aeff,\,y\in\Y}\{U(b,y)-U(a,y)\}.
\]
Let $\bar U_y^{\rm eff}=|\Aeff|^{-1}\sum_{a\in\Aeff}U(a,y)$. If
$\Ldec>0$, define
$\widetilde U(a,y)=\{U(a,y)-\bar U_y^{\rm eff}\}/\Ldec$ and let
$\widetilde u_a$ denote its $a$th row as a column vector. If $\Ldec=0$, set
$\widetilde U=0$. Centering removes outcome-specific offsets shared by all
actions; scaling confines normalized regret to $[0,1]$.

For a dimensionless utility strength $\lambda\geq0$, \methodhard{}
(Algorithm~\ref{alg:main}) augments the base potential by the normalized Bayes
value:
\begin{equation}
  G_{H,U,\lambda}(p)
  =H(p)
  +\lambda\max_{a\in\Aeff}\widetilde u_a^\top p.
  \label{eq:exact-potential}
\end{equation}
The maximum is convex and piecewise linear; it is nondifferentiable only on
envelope-active tie sets. We call $H$ $m_H$-strongly convex when some $m_H>0$
satisfies
$D_H(p,q)\geq m_H\|p-q\|_2^2/2$ for all $p,q\in\D_H$. Convex augmentation
preserves this bound, so $G_{H,U,\lambda}$ remains
$m_H$-strongly convex.

For prediction $q$, let $a_q=a_U(q)$. The linear function
$p\mapsto\widetilde u_{a_q}^{\top}p$ touches the maximum in
Eq.~\eqref{eq:exact-potential} at $q$ and never exceeds it. Thus its
slope is a valid subgradient of the normalized Bayes value even at
a tie. Using the same selected action in the score and divergence gives
$g_{H,U,\lambda}(q)=h_H(q)+\lambda\widetilde u_{a_q}$. The generalized Savage
construction \citep{Savage1971,GneitingRaftery2007,WaghmareZiegel2026} then
yields
\begin{equation}
  S_{H,U,\lambda}(q,y)
  =G_{H,U,\lambda}(q)+\langle e_y-q,g_{H,U,\lambda}(q)\rangle
  =S_H(q,y)+\lambda\widetilde U(a_q,y).
  \label{eq:exact-score}
\end{equation}
Writing $S(q,p)=\sum_y p_yS(q,y)$ for the expected score under $p$, the
selected Bregman divergence is
\[
  D_{H,U,\lambda}(p,q)=G_{H,U,\lambda}(p)-G_{H,U,\lambda}(q)
  -\langle g_{H,U,\lambda}(q),p-q\rangle.
\]
The next theorem explains what is gained by adding utility without
sacrificing truthful probability estimation. Reporting an incorrect
distribution incurs the base-score penalty and, if it selects a worse action,
an additional normalized decision-regret penalty. The selected subgradient
makes this statement valid even at action ties.

\begin{theorem}[Utility augmentation and exact regret decomposition]
\label{thm:strict}
Let $U$ have finite entries and $\lambda\geq0$. If $\Ldec>0$, then every
$p,q\in\D_H$ satisfy
\begin{equation}
  S_{H,U,\lambda}(p,p)-S_{H,U,\lambda}(q,p)
  =D_{H,U,\lambda}(p,q)
  =D_H(p,q)
   +\frac{\lambda}{\Ldec}\Reg_U(q;p).
  \label{eq:exact-regret}
\end{equation}
If $\Ldec=0$, then $G_{H,U,\lambda}=H$ and
$D_{H,U,\lambda}=D_H$. Thus $S_{H,U,\lambda}$ is strictly proper. Its
potential, outcome-wise selected score, and divergence are unchanged under
$U'=cU+\bm 1_M\bm o^\top$ for every $c>0$ and $\bm o\in\mathbb R^K$, where
$\bm 1_M$ is the $M$-vector of ones. On $\D_H$, its potential, expected scores
$S_{H,U,\lambda}(q,p)$, selected divergence, and decision regret are unchanged
under adding or removing actions discarded by the effective-action reduction.
If $\operatorname{aff}(\D_H)=\operatorname{aff}(\DeltaY)$, the outcome-wise
selected score is unchanged under this reduction.
If $H$ is $m_H$-strongly convex, then
$D_{H,U,\lambda}(p,q)\geq m_H\|p-q\|_2^2/2$.
\end{theorem}

Theorem~\ref{thm:strict} is proved in
Appendix~\ref{app:proofs}.
The regret term is classical decision-problem discrepancy
\citep{GrunwaldDawid2004,Dawid2007}.
The converse asks whether another convex augmentation could give the
same exact regret identity. Within the stated class, Bayes value is forced
up to affine terms, which contribute no divergence. This characterizes the
construction, not all possible decision-aware acquisition rules.

\begin{theorem}[Exact-regret characterization]
\label{thm:characterization}
Fix the effective decision problem and let $F:\D_H\to\mathbb R$ be finite and
convex. For a selected finite relative subgradient $f(q)$, define
$D_F(p,q)=F(p)-F(q)-\langle f(q),p-q\rangle$. Given $\kappa\geq0$,
\begin{equation}
  D_F(p,q)=\kappa\Reg_U(q;p)\quad\text{for every }p,q\in\D_H
  \label{eq:characterization-condition}
\end{equation}
if and only if $F=\kappa V_U+\ell$ on $\D_H$ for an affine function $\ell$,
with a compatible selection of relative subgradients. Thus Bayes value is the
unique exact-regret augmentation up to affine terms, which do not affect score
divergence or acquisition. The proof is in Appendix~\ref{app:proofs}.
\end{theorem}

The quadratic-base score and divergence are Brier quantities plus normalized
utility and regret, respectively
(Appendix~\ref{app:maps}). For $\lambda>0$, Eq.~\eqref{eq:exact-regret} gives
$\Reg_U(q;p)\leq (\Ldec/\lambda)D_{H,U,\lambda}(p,q)$. Because
$\Reg_U(q;p)\leq \Ldec$ and
$\tfrac12\|p-q\|_2^2\leq1$ on the simplex, $\lambda$ directly controls the
maximum normalized-regret contribution relative to the quadratic base.
Unlike weighting $\log q_y$ by $c_y$, which elicits cost-distorted probabilities,
Eq.~\eqref{eq:exact-score} derives the outcome term and correction from one
potential, preserving the optimum
\citep{GneitingRanjan2011}.
For decision costs $C$, set $U=-C$ and apply the same
reduction. With Bayes risk $R_C(p)=\min_{a\in\Aeff}c_a^\top p$, scale $\LCdec$,
and tie-broken Bayes action $a_C(q)$, the divergence for $\LCdec>0$ is
\begin{equation}
  D_{H,C,\lambda}(p,q)=D_H(p,q)+
  \tfrac{\lambda}{\LCdec}\{c_{a_C(q)}^\top p-R_C(p)\}.
  \label{eq:cost-divergence}
\end{equation}
The added term measures normalized excess decision cost; it is set to zero for $\LCdec=0$.
With binary false-negative and false-positive costs, the Bayes-risk threshold is
$t^\star=c_{\rm FP}/(c_{\rm FN}+c_{\rm FP})$. Updates within one action region
give no utility gain; updates spanning $t^\star$ do. Appendix~\ref{app:maps} gives the equivalent potential and
score, the full binary derivation, and the fixed-quadratic comparison.

\subsection{Soft utility-gap geometry}
\label{sec:smooth-map}

For differentiable $H$, \methodsoft{} smooths the hard maximum with
log-sum-exp over $\Aeff$, avoiding curvature from redundant rows. For
temperature $\tau>0$, define
\begin{equation}
  V_{U,\tau}(p)=\tau\log\sum_{a\in\Aeff}
  \exp(\widetilde u_a^\top p/\tau),
  \qquad
  G^{\rm soft}_{H,U,\lambda,\tau}(p)=H(p)+\lambda V_{U,\tau}(p).
  \label{eq:smooth-potential}
\end{equation}
Let $\rho_a(p)\propto\exp(\widetilde u_a^\top p/\tau)$ be the resulting soft
action probabilities. Additional curvature follows utility-gap directions
$\widetilde u_a-\widetilde u_b$, normal to the corresponding indifference
hyperplanes. At any fixed $p$ with a unique optimal action, this additional
curvature vanishes as $\tau\downarrow0$.
Appendix~\ref{app:maps} gives the gradient, Hessian, and local metric.

The resulting divergence has a closed form in terms of \acf{kl} divergence.
\begin{proposition}[Soft divergence]
\label{prop:smooth}
The potential $G^{\rm soft}_{H,U,\lambda,\tau}$ generates a strictly proper
score, has the representation invariances stated in
Theorem~\ref{thm:strict}, and has divergence
\begin{equation}
  D^{\rm soft}_{H,U,\lambda,\tau}(p,q)
  =D_H(p,q)+\lambda\tau
  \KL\{\rho(q)\,\|\,\rho(p)\}.
  \label{eq:smooth-divergence}
\end{equation}
Here $\KL(r\|s)=\sum_{a\in\Aeff}r_a\log(r_a/s_a)$. As $\tau\downarrow0$,
$V_{U,\tau}(p)\to\max_{a\in\Aeff}\widetilde u_a^\top p$. For fixed
$\tau>0$, the \acs{kl} term measures displacement between induced soft action
distributions; unlike \methodhard{}, it is not literal decision regret.
The proof is in Appendix~\ref{app:score-proofs}.
\end{proposition}

\subsection{Expected-score acquisition}
\label{sec:acquisition}

\begin{figure}[!ht]
\centering
\begin{tikzpicture}[font=\small,
  stage/.style={draw=DUSALHardColor!80,fill=DUSALHardColor!4,
     minimum height=15mm,text width=.192\linewidth,inner sep=4pt,align=center},
  link/.style={-{Stealth[length=2mm]},thick,draw=DUSALHardColor}]
\node[stage] (a) at (0,0) {Choose a\\candidate $x$\\from the pool};
\node[stage] (b) at (.249\linewidth,0) {Try each possible\\label for $x$\\in the model};
\node[stage] (c) at (.498\linewidth,0) {Average gains\\over labels and\\reference inputs};
\node[stage,draw=DUSALSoftColor,fill=DUSALSoftColor!5] (d) at (.747\linewidth,0)
  {Query the winner\\and update with\\its actual label};
\draw[link] (a)--(b); \draw[link] (b)--(c); \draw[link] (c)--(d);
\draw[link] (c.south) -- ++(0,-.37) -| (a.south);
\node[below,fill=white,inner sep=1.5pt] at (.249\linewidth,-.94) {Repeat for all candidates};
\end{tikzpicture}
\caption{One acquisition round. For Hard, the gain includes both predictive
improvement and the value of changing the action at a reference input.
The query and the affected reference input need not coincide. Batch
selection replaces the single winner with a group of candidates.}
\label{fig:query-loop}
\end{figure}
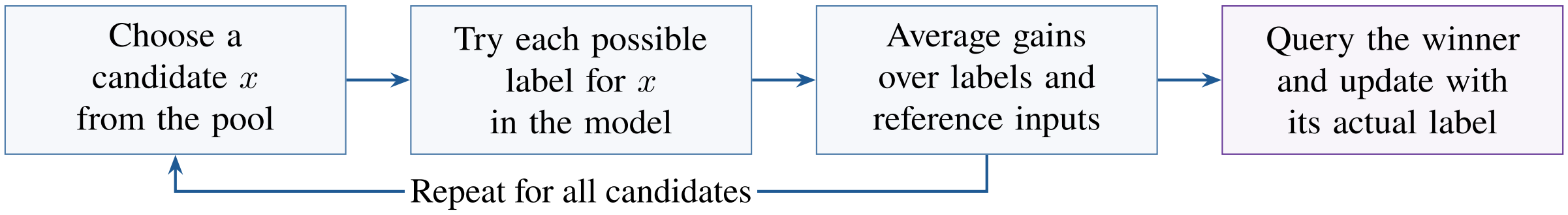

A label can improve probability estimates at the reference inputs.
It can also reveal that a different action would yield higher expected
utility. Hard values both improvements. Figure~\ref{fig:query-loop}
distinguishes the hypothetical updates used to rank candidates from
the update made after observing the chosen label. Only the latter uses
the annotation budget.

For a candidate $x$ and hypothetical
label $\widetilde y$ with
$p_n(\widetilde y\mid x)>0$, the hypothetical posterior and predictive are
$\pi_n^{x,\widetilde y}(\theta)\propto
\pi_n(\theta)p(\widetilde y\mid x,\theta)$ and
$p_n^{x,\widetilde y}(\cdot\mid z)$. Let $\widetilde Y$ denote the corresponding
random hypothetical label. For either the fixed hard or soft potential $G$ and
its Savage score $S_G$, define the current deployment score and the gain from
querying $x$ by
\begin{align}
  Q_G(L_n)&=\E_{z\sim\mu}\E_{\theta\sim\pi_n}
  \sum_y p(y\mid z,\theta)S_G(p_n(\cdot\mid z),y)
  =\E_{z\sim\mu}G(p_n(\cdot\mid z)),\label{eq:qalpha}\\
  \Acq_G(x\mid L_n)&=\E_{\widetilde Y\sim p_n(\cdot\mid x)}
  [Q_G(L_n\cup\{(x,\widetilde Y)\})]-Q_G(L_n).
  \label{eq:acquisition}
\end{align}
The expressions for $Q_G$ agree because $p_n$ is the posterior mean predictive.
Exact single-query \method{} maximizes Eq.~\eqref{eq:acquisition}.

To express this gain as reduced posterior disagreement, let $D_G$ be the
selected Bregman divergence of $G$, $\mathbb P_\theta$ the joint law of
candidate states, adaptive queries, labels, and policy randomization under
model $\theta$, and
$\mathbb P$ its prior-predictive mixture under $\pi_0$. For
$p_\theta^z=p(\cdot\mid z,\theta)$ and
$p_n^z=p_n(\cdot\mid z)$, let
$\mathcal V_{n+1}^{x,\widetilde Y}$ denote the dispersion after the
hypothetical update at $x$, and define
\begin{align}
  \delta_n(z)&=\E_{\theta\sim\pi_n}D_G(p_\theta^z,p_n^z),
  &\mathcal V_n&=\E_{z\sim\mu}\delta_n(z),\nonumber\\
  \Delta_n(x)&=\mathcal V_n-
  \E_{\widetilde Y\sim p_n(\cdot\mid x)}
  [\mathcal V_{n+1}^{x,\widetilde Y}],
  \label{eq:dispersion}
\end{align}
Here $\delta_n(z)$ is local posterior score dispersion, $\mathcal V_n$ its
deployment average, and $\Delta_n(x)$ its expected decrease. For fixed $x$,
write $p=p_n(\cdot\mid z)$, $P'=p_n^{x,\widetilde Y}(\cdot\mid z)$, and
$\E_{z,\widetilde Y}$ for averaging over $z\sim\mu$ and
$\widetilde Y\sim p_n(\cdot\mid x)$. Exact Bayesian updating gives
$\E_{\widetilde Y}[P']=p$. The next theorem equates expected score improvement
with expected reduction in posterior dispersion. For Hard, it isolates the
value of decision information beyond base-score learning.

\begin{theorem}[Acquisition and dispersion decomposition]
\label{thm:acquisition}
Suppose all model and hypothetical posterior predictives lie in the declared
prediction domain and the displayed expectations are finite. Under exact
hypothetical Bayesian updating, every available candidate satisfies
\begin{equation}
  \Acq_G(x\mid L_n)
  =\E_{z,\widetilde Y}D_G(P',p)=\Delta_n(x).
  \label{eq:acquisition-identity}
\end{equation}
For \methodhard{} with $\Ldec>0$, define the utility \acs{evsi} by
$\EVSI_U(x\mid L_n):=
\E_z\{\E_{\widetilde Y}V_U(P')-V_U(p)\}$. Then this common quantity is
\begin{align}
  \Acq_{H,U,\lambda}(x\mid L_n)
  &=\E_{z,\widetilde Y}\left[D_H(P',p)+
    \frac{\lambda}{\Ldec}\Reg_U(p;P')\right]
    \label{eq:exact-acquisition}\\
  &=\underbrace{\E_{z,\widetilde Y}D_H(P',p)}_{
       \Acq_{H}(x\mid L_n)}
    +\frac{\lambda}{\Ldec}
     \underbrace{\E_z\{\E_{\widetilde Y}V_U(P')-V_U(p)\}}_{
       \EVSI_U(x\mid L_n)}.\nonumber
\end{align}
For $\Ldec=0$, it reduces to $\E_{z,\widetilde Y}D_H(P',p)$. For
\methodsoft{},
\begin{equation}
  \Acq^{\rm soft}_{H,U,\lambda,\tau}(x\mid L_n)
  =\E_{z,\widetilde Y}\left[D_H(P',p)+\lambda\tau
  \KL\{\rho(p)\,\|\,\rho(P')\}\right].
  \label{eq:smooth-acquisition}
\end{equation}
\end{theorem}

The \acs{evsi} term is DeGroot's information for loss $-U$ \citep{DeGroot1962}:
current $p$ selects the action and updated $P'$ evaluates it. Utility gain
arises when the update reveals a better action; the base learns probabilities
for the same reference inputs. Exact acquisition and dispersion retain
representation invariance and are tie-independent. Theorem~\ref{thm:acquisition}
and Corollary~\ref{cor:tie-independence} are proved in
Appendix~\ref{app:acquisition-proof}.

\textbf{Exact identities and practical updates.}
Strict propriety concerns how a probability forecast is scored. The value assigned to a query also depends on the update used to predict its effect.
Algorithm~\ref{alg:practical}'s hypothetical reweighting exactly updates the
current frozen finite ensemble: label-averaged updated predictives recover the
current predictive, so Theorem~\ref{thm:acquisition} applies within that model.
Retraining changes the ensemble, rather than following
Theorem~\ref{thm:convergence}'s fixed-model Bayesian recursion. This round-local
identity establishes neither fidelity to neural-network refitting nor an exact
posterior over network parameters. Appendix~\ref{app:algorithms} derives the
identity; Section~\ref{sec:exp-why} reports refit audits.
This identity concerns individual candidate scores; it does not make
top-$b$ or Div selection an optimizer of joint batch \acs{evsi}.

\subsection{Posterior-score convergence and decision consequences}
\label{sec:convergence}

A finite pool eventually runs out of labels. To study what happens as
the number of queries grows, we consider a stream or replenished pool.
The model class, input space and outcome space are finite, the true model has
positive prior mass, and updating is exact. Candidate generation and
selection may depend on past observations but supply no further
information about the true model.

Theorem~\ref{thm:acquisition} identifies each query's value with the
expected decrease in posterior disagreement. Our convergence proof uses
two progress conditions. Whenever disagreement exceeds a positive level,
some available query must offer a gain bounded away from zero. The
policy must also capture a fixed fraction of the best available gain
eventually, or repeatedly select informative queries whenever disagreement
recurs. Assumption~\ref{ass:convergence} in
Appendix~\ref{app:convergence-proof} gives the precise conditions.
\begin{theorem}[Posterior-score convergence and decision consequences]
\label{thm:convergence}
Under Assumption~\ref{ass:convergence}, with
$\mathbb P_{\theta^\star}$-probability one, the resulting exact single-query
process satisfies $\mathcal V_n\to0$ and
$D_G(p_{\theta^\star}^z,p_n^z)\to0$ simultaneously for every $z$ with
$\mu(z)>0$.
For \methodhard{} at each such $z$, regret is zero if $\Ldec=0$; if
$\lambda>0$ and $\Ldec>0$,
\[
  \Reg_U(p_n^z;p_{\theta^\star}^z)
  \leq \frac{\Ldec}{\lambda}
  D_G(p_{\theta^\star}^z,p_n^z)\to0.
\]
If, additionally, $H$ is $m_H$-strongly convex for some $m_H>0$, then for either
proposed potential $D_H(p_{\theta^\star}^z,p_n^z)\to0$
and $p_n^z\to p_{\theta^\star}^z$, and decision regret
converges to zero for every $\lambda\geq0$. If the true Bayes action at
$z$ is unique and regret converges to zero, the learner eventually
selects that action at every subsequent round.
Proof: Appendix~\ref{app:convergence-proof}.
\end{theorem}

Under strong convexity, $\lambda=0$ reaches the same endpoint when its own
progress conditions hold. Utility changes acquisition and Hard directly
controls regret, without a proved rate or label-complexity advantage.
Lemma~\ref{lem:random-exploration} gives a sufficient exploration
condition for randomized policies. For batches,
\methoddiv{} clusters candidates by $N$ deployment-weighted score changes
and selects the point nearest each of $k$ centroids
(Appendix~\ref{app:algorithms}); convergence is unproved.

\setnum{audit.e4.tie.minpct}{14.3}
\setnum{audit.e4.tie.maxpct}{24.4}
\setnum{audit.chance.breast}{40.7\%}
\setnum{audit.chance.pneumonia}{78.3\%}
\setnum{audit.chance.ade}{63.4\%}
\setnum{audit.holm.mdefactor}{1.3}

\section{Experiments}
\label{sec:experiments}

We ask three questions. When do predictive and decision gains
favor different labels? Do such labels reduce the cost of decisions
made with a learned model? When a batch helps, how much of that improvement
comes from its composition rather than its utility score? Controlled problems
isolate the first question. The public-data studies address the other two
under fixed annotation budgets.

\subsection{Controlled decision problems}
\label{sec:exp-controlled}

\begin{table}[!t]
\centering

\caption{Controlled decisions under exact look-ahead. The comparator is
\acs{bemps} unless stated. E1 normalizes regret by total decision opportunity;
E4 uses native utility units and nuisance-first tie-breaking. Compare methods
within rows, not across problems. Arrows indicate the preferred direction.
AULC denotes area under the learning curve. Appendix Tables~\ref{tab:exact-mechanisms-appendix}
and~\ref{tab:e5-tradeoff} report one-step scores and all E5 endpoints.}
\label{tab:constructed-consequences}
\footnotesize
\begin{adjustbox}{max width=\linewidth}
\begin{tabular}{@{}llllrr@{}}
\toprule
Case & Property isolated & Variant & Endpoint & Comparator & \method{} \\
\midrule
E1 & Boundary crossing & \hardsetting{Hard} & Relevant modules queried $\uparrow$ & $\num{exact.e1.bemps.actionable}$ & $\num{exact.e1.hard.actionable}$ \\
   &                   &                    & Terminal normalized regret $\downarrow$ & $\num{exact.e1.bemps.finalregret}$ & $\num{exact.e1.hard.finalregret}$ \\
E2 & Utility at stake & \hardsetting{Hard} & Scores at two boundaries & $\num{exact.e2.bemps.scores}$ & $\num{exact.e2.hard.scores}$ \\
E4 & Within-region learning & \softsetting{Soft} & Mean cumulative regret $\downarrow$ (\num{exact.sequential.seeds} seeds) & $\num{exact.e4.bemps.cumregret}$ & $\num{exact.e4.soft.cumregret}$ \\
P3 & Complete action rows & \hardsetting{Hard}/\softsetting{Soft} & Query switches after changing the table & $\num{find.p3.bemps.switches}/\num{find.p3.worlds}$ & $\num{find.p3.hard.switches}/\num{find.p3.worlds}$ each \\
\midrule
E5 & Predictive trade-off & \hardsetting{Hard} & Brier \acs{aulc} $\downarrow$ (vs.\ utility-only) & $\num{find.e5.brier.utility}$ & $\num{find.e5.brier.hard}$ \\
   & (comparator: utility-only) &            & Mixed-cost regret \acs{aulc} $\downarrow$ & $\num{find.e5.mixed.utility}$ & $\num{find.e5.mixed.hard}$ \\
\bottomrule
\end{tabular}
\end{adjustbox}

\end{table}

We use finite-hypothesis models with exact posteriors and hypothetical updates to isolate how utility shapes acquisition. Across \num{exact.e0.repeats} randomized instances, the theoretical identities and invariances hold to within $\num{exact.e0.maxerr}$. Table~\ref{tab:constructed-consequences} summarizes the controlled comparisons.
The constructions isolate specific mechanisms rather than estimating how
often they occur in a population (Appendix~\ref{app:controlled-detail}).

\textbf{When one label can change the action.}
In the sequential extension of E1 (Section~\ref{sec:introduction}), Hard selects all \num{exact.e1.modules.actionable} decision-relevant modules, compared with none for \acs{bemps}, and eliminates terminal decision regret. E2 isolates sensitivity to decision stakes: when two queries induce equal predictive movement across different action boundaries, \acs{bemps} assigns equal scores, whereas Hard favors the query with greater decision value.

\textbf{When a single label is insufficient.}
Soft distinguishes information about the gap between the two best actions. In E4, neither candidate can change the optimal action in one update, so Hard's \acs{evsi} is zero. Soft nevertheless distinguishes the candidates through their utility gaps. Over \num{exact.sequential.seeds} paired seeds, with $\lambda=1$ and $\tau=0.02$, Soft reduces mean cumulative regret from \num{exact.e4.bemps.cumregret} for \acs{bemps} to \num{exact.e4.soft.cumregret}, a \num{exact.e4.reductionpct}\% reduction under nuisance-first tie-breaking. Reductions remain positive across all examined tie rules, ranging from \num{audit.e4.tie.minpct}\% to \num{audit.e4.tie.maxpct}\%.

\textbf{When outcome weights lose information.}
P3 tests whether the choice depends on the consequences of individual actions: across \num{find.p3.worlds} paired three-action perturbations, Hard and Soft change queries when action rows change but column sums stay fixed; \acs{bemps} and the column-weighted quadratic comparator do not. The experiment distinguishes sensitivity to a complete action table from sensitivity to a class weight; a switch by itself does not establish a cost reduction.

\textbf{Why retain a predictive term?}
E5 compares Hard with utility-only acquisition in \num{find.e5.worlds} paired finite worlds. Relative to utility-only acquisition, Hard reduces Brier and negative-log-likelihood \acsp{aulc} by \num{find.e5.brier.reductionpct} and \num{find.e5.nll.reductionpct}, but increases decision-regret \acs{aulc} at all three evaluation cost ratios, by \num{find.e5.mixed.increasepct} under their equal mixture. The gain in probability accuracy therefore comes at a measurable decision cost in this construction.

\begin{table}[!t]
\centering

\caption{Protocols fixed before each study's confirmatory runs. The
first four studies compare \acs{bemps}, Hard and Soft. The final row
counts only the two new Div methods.
Superscripts: $+$ positive control, $-$ wrong-table negative control,
$\circ$ cross-method agreement gate. Binary ratios are \acs{fn}:\acs{fp};
$\lambda=1$ (binary), \num{ga.lam} (grouped actions); $\dagger$ exploratory;
$\ddagger$ new runs paired with stored top-$b$ runs from the grouped-action and
replication studies after exact reproduction checks (Appendix~\ref{app:div-batch}).}
\label{tab:studies}
\footnotesize
\setlength{\tabcolsep}{3pt}
\begin{tabular}{@{}l>{\raggedright\arraybackslash}p{0.288\linewidth}>{\raggedright\arraybackslash}p{0.2\linewidth}r@{}}
\toprule
Study (posterior) & Tasks & Additional methods & Seeds / runs \\
\midrule
Binary confirmation (ensemble) & Breast $\num{disc.breast.sel.ratio}{:}1$, Pneumonia $\num{disc.pneumonia.sel.ratio}{:}1$, \acs{ade} $\num{disc.ade.sel.ratio}{:}1$ & -- & \num{conf.npairs} / \num{conf.nartifacts} \\
Replication (ensemble)$^{+}$ & the same; other hardware & random, entropy & \num{bpc.n} / \num{bpc.nruns} \\
Grouped actions (ensemble)$^{+-}$ & Blood $8{\to}2$ actions, Path $9{\to}2$ & random, entropy, wrong table & \num{ga.blood.n}, \num{ga.path.n} / \num{ga.nruns} \\
Laplace posterior$^{+-\circ}$ & Blood, \acs{ade}; Path$^\dagger$ & the same & \num{fa.blood.n}, \num{fa.ade.n}, \num{fa.path.n} / \num{fa.nruns} \\
Batch rule (ensemble)$^{+\ddagger}$ & Blood, Path, Pneumonia, \acs{ade} & Div with \acs{bemps} and Hard & \num{div.blood.n}, \num{div.path.n}, \num{div.pneumonia.n}, \num{div.ade.n} / \num{div.nruns} \\
\bottomrule
\end{tabular}

\end{table}

\subsection{Public-data protocol}
\label{sec:exp-protocol}

\textbf{Tasks and budgets.}
We study five medical classification tasks where labeling can require
specialist time \citep{BuddEtAl2021}. For the binary studies
(Table~\ref{tab:studies}), we fit five ResNet-18 models on BreastMNIST
and PneumoniaMNIST \citep{YangEtAl2023} and five MLP heads on frozen
PubMedBERT embeddings for \acf{ade} classification \citep{GurulingappaEtAl2012}.
In a reconstruction of the \acs{ade} split, 50 of 899 test rows repeat
sentences in training or validation. We therefore interpret all \acs{ade}
results as comparisons on the recorded split, not as estimates for
previously unseen sentences (Appendix~\ref{app:data}).

\begin{samepage}
The respective triples (initial labels, additional budget, batch size)
are $(40,300,20)$, $(100,1000,50)$ and $(100,1500,100)$, with retraining
after each batch. The grouped-action study uses batches of 50 and maps
eight blood cell classes (BloodMNIST) or nine tissue classes (PathMNIST)
to two actions. For example, a tissue classifier distinguishes nine
outcomes, but the decision is whether to flag the sample.\par
\end{samepage}

\textbf{Where the costs come from.}
The datasets do not specify action costs. For the binary tasks we assign
zero cost to correct declarations and one to a false positive. The positive
classes are malignancy, pneumonia and an adverse-drug-event mention.
We compared \num{disc.nratios} false-negative penalties from 1 to 99 on
validation data, using \num{disc.nseeds} paired seeds per setting. The
prespecified rule selected the smallest one-sided 95\% upper confidence
bound on the paired \method{} minus \acs{bemps} cost difference for each
task (Appendix~\ref{app:protocol-detail}). This deliberately favors settings
where validation suggested utility might help. Only \num{disc.ucbneg} of
\num{disc.ncells} validation bounds were below zero.

The selected ratios were $\num{disc.breast.sel.ratio}{:}1$ for BreastMNIST,
$\num{disc.pneumonia.sel.ratio}{:}1$ for PneumoniaMNIST and
$\num{disc.ade.sel.ratio}{:}1$ for \acs{ade}. They imply thresholds of
$0.40$, $0.10$ and $0.40$, respectively, distinct from E1's $0.05$.
We fixed these tables before testing on held-out data with \num{conf.npairs}
fresh paired seeds. They define benchmark decisions, not clinician-elicited
utilities or recommendations for care.

\textbf{What changes between methods?}
In the matched ensemble studies, all methods train with cross-entropy
and use the same cost-sensitive decision rule at evaluation. They differ
in which labels they request. Within a study, we match initial labels,
model architecture, training protocol, seed streams and reference cohort.
Setting $\lambda=0$ recovers \acs{bemps}, so holding the batch rule fixed
isolates the effect of utility on acquisition.

The replication adds random and entropy sampling
(Appendix~\ref{app:binary-replication}). The grouped-action study also
tests Hard with a permuted acquisition table, retaining the original
evaluation table (Appendix~\ref{sec:exp-grouped}). The Laplace study
uses five last-layer posterior draws on frozen, dimension-reduced features
(Appendix~\ref{sec:exp-faithful}). Its second-batch overlap criterion,
applied without inspecting outcomes, admits BloodMNIST and \acs{ade};
PathMNIST remains exploratory.

\textbf{Batch selection.}
Whereas top-$b$ selects the $b$ highest scores, Div clusters all
candidates by their deployment-weighted score changes and selects the
example nearest each of $b$ centroids. Both rules use the remaining pool
on BloodMNIST, PneumoniaMNIST and \acs{ade}, and sample
\num{div.path.pool} candidates on PathMNIST. We paired Div with stored
top-$b$ runs on the four tasks where \acs{bemps} improved on random
sampling, after checking exact reproduction (Appendix~\ref{app:div-batch}).

\textbf{Endpoint and inference.}
At each budget we average $C(a(q_i),y_i)/\Ldec$ over the same held-out
cases. Trapezoidal integration over label count, divided by the budget
range, gives the realized-cost \acf{aulc}. Lower values indicate lower
average decision cost over learning.

For the primary benefit tests we use one-sided exact paired signed-rank
randomization and Holm correction at $\alpha=\num{conf.alpha}$. The tests
assume independent, equally likely signs conditional on nonzero difference
magnitudes under the null. The marginal paired-bootstrap 95\% \acfp{ci}
describe variation across seeds on fixed splits. Each binary study tests
six utility contrasts. The grouped-action and Laplace studies each retain
six planned contrasts, of which four passed the eligibility criteria for
confirmatory testing. The excluded contrasts count as unsupported, not as
observed null effects. The batch study tests two four-task families, one
per score. Appendix~\ref{app:experimental-details} details the protocols
and diagnostics.

\subsection{Held-out decision cost}
\label{sec:exp-results}

\makeatletter
\newcommand{\reductionnum}[1]{%
  \expandafter\expandafter\expandafter\reductionnum@strip\csname num@#1\endcsname\@nil}
\def\reductionnum@strip-#1\@nil{#1}
\makeatother

\textbf{Utility augmentation.}
Neither Hard nor Soft shows a Holm-confirmed cost reduction over matched
\acs{bemps} (Table~\ref{tab:families}). Across the six binary confirmation
contrasts, the marginal one-sided 95\% benefit bounds range from
\num{bound.pneumonia.soft.benefit} to \num{bound.breast.soft.benefit}
of the observed baseline mean (Table~\ref{tab:conf-bounds}).
These bounds apply separately to each setting; they do not establish
equivalence. Soft's adverse marginal interval on BloodMNIST under Laplace
likewise does not establish harm after multiplicity adjustment.

\begin{table}[!t]
\centering

\caption{Effect of utility on held-out decision cost. Entries for Hard
and Soft are paired relative differences in realized-cost \acs{aulc}
from \acs{bemps}, with marginal 95\% intervals and Holm-adjusted $p$
values within each study. Negative values favor \method{}.
\acs{bemps} minus random is the positive control
(\hardsetting{bold blue}: statistically resolved; dash: not run).
\adversedelta{Orange}: adverse marginal interval. $\dagger$: exploratory,
unadjusted $p$.}
\label{tab:families}
\footnotesize
\setlength{\tabcolsep}{2pt}
\begin{tabular*}{\linewidth}{@{\extracolsep{\fill}}llrcrc@{}}
\toprule
Task & \acs{bemps}$-$random & \hardsetting{Hard} [95\% \acs{ci}] & $p$ & \softsetting{Soft} [95\% \acs{ci}] & $p$ \\
\midrule
\multicolumn{6}{@{}l}{\textit{Binary confirmation, ensemble}} \\
Breast $\num{conf.breast.hard.ratio}{:}1$ & -- & $\num{conf.breast.hard.relchg}\ [\num{conf.breast.hard.relcilow},\num{conf.breast.hard.relcihigh}]$ & $\num{conf.breast.hard.holmp}$ & $\num{conf.breast.soft.relchg}\ [\num{conf.breast.soft.relcilow},\num{conf.breast.soft.relcihigh}]$ & $\num{conf.breast.soft.holmp}$ \\
Pneumonia $\num{conf.pneumonia.hard.ratio}{:}1$ & -- & $\num{conf.pneumonia.hard.relchg}\ [\num{conf.pneumonia.hard.relcilow},\num{conf.pneumonia.hard.relcihigh}]$ & $\num{conf.pneumonia.hard.holmp}$ & $\num{conf.pneumonia.soft.relchg}\ [\num{conf.pneumonia.soft.relcilow},\num{conf.pneumonia.soft.relcihigh}]$ & $\num{conf.pneumonia.soft.holmp}$ \\
\acs{ade} $\num{conf.ade.hard.ratio}{:}1$ & -- & $\num{conf.ade.hard.relchg}\ [\num{conf.ade.hard.relcilow},\num{conf.ade.hard.relcihigh}]$ & $\num{conf.ade.hard.holmp}$ & $\num{conf.ade.soft.relchg}\ [\num{conf.ade.soft.relcilow},\num{conf.ade.soft.relcihigh}]$ & $\num{conf.ade.soft.holmp}$ \\
\multicolumn{6}{@{}l}{\textit{Replication, ensemble}} \\
Breast & $\num{bpc.breast.pc.rel}$ & $\num{bpc.breast.hard.rel}\ \num{bpc.breast.hard.ci}$ & $\num{bpc.breast.hard.holmp}$ & $\num{bpc.breast.soft.rel}\ \num{bpc.breast.soft.ci}$ & $\num{bpc.breast.soft.holmp}$ \\
Pneumonia & $\favdelta{\num{bpc.pneumonia.pc.rel}}$ & $\num{bpc.pneumonia.hard.rel}\ \num{bpc.pneumonia.hard.ci}$ & $\num{bpc.pneumonia.hard.holmp}$ & $\num{bpc.pneumonia.soft.rel}\ \num{bpc.pneumonia.soft.ci}$ & $\num{bpc.pneumonia.soft.holmp}$ \\
\acs{ade} & $\favdelta{\num{bpc.ade.pc.rel}}$ & $\num{bpc.ade.hard.rel}\ \num{bpc.ade.hard.ci}$ & $\num{bpc.ade.hard.holmp}$ & $\num{bpc.ade.soft.rel}\ \num{bpc.ade.soft.ci}$ & $\num{bpc.ade.soft.holmp}$ \\
\multicolumn{6}{@{}l}{\textit{Grouped actions, ensemble}} \\
Blood & $\favdelta{\num{ga.blood.pc.rel}}$ & $\num{ga.blood.hard.rel}\ \num{ga.blood.hard.ci}$ & $\num{ga.blood.hard.holmp}$ & $\num{ga.blood.soft.rel}\ \num{ga.blood.soft.ci}$ & $\num{ga.blood.soft.holmp}$ \\
Path & $\favdelta{\num{ga.path.pc.rel}}$ & $\num{ga.path.hard.rel}\ \num{ga.path.hard.ci}$ & $\num{ga.path.hard.holmp}$ & $\num{ga.path.soft.rel}\ \num{ga.path.soft.ci}$ & $\num{ga.path.soft.holmp}$ \\
\multicolumn{6}{@{}l}{\textit{Laplace posterior}} \\
Blood & $\favdelta{\num{fa.blood.pc.rel}}$ & $\num{fa.blood.hard.rel}\ \num{fa.blood.hard.ci}$ & $\num{fa.blood.hard.holmp}$ & $\adversedelta{\num{fa.blood.soft.rel}}\ \num{fa.blood.soft.ci}$ & $\num{fa.blood.soft.holmp}$ \\
\acs{ade} & $\num{fa.ade.pc.rel}$ & $\num{fa.ade.hard.rel}\ \num{fa.ade.hard.ci}$ & $\num{fa.ade.hard.holmp}$ & $\num{fa.ade.soft.rel}\ \num{fa.ade.soft.ci}$ & $\num{fa.ade.soft.holmp}$ \\
Path$^\dagger$ & $\favdelta{\num{fa.path.pc.rel}}$ & $\num{fa.path.hard.rel}\ \num{fa.path.hard.ci}$ & $\num{fa.path.hard.rawp}$ & $\num{fa.path.soft.rel}\ \num{fa.path.soft.ci}$ & $\num{fa.path.soft.rawp}$ \\
\bottomrule
\end{tabular*}
\end{table}

\begin{table}[!t]
\centering
\caption{Batch selection and utility. Negative relative changes in
realized-cost \acs{aulc} favor the first method. The first two comparisons
hold the score fixed and report percentage changes with marginal 95\%
intervals. Holm correction applies separately to each four-task family
(\hardsetting{bold blue}: significant reduction). The final column reports
only exploratory point estimates, holding Div fixed and using
\acs{bemps}-Div as the reference (Appendix~\ref{app:div-batch}).}
\label{tab:batch-comparisons}
\footnotesize
\setlength{\tabcolsep}{2pt}
\begin{tabular*}{\linewidth}{@{\extracolsep{\fill}}lrcrcr@{}}
\toprule
& \multicolumn{2}{c}{Hard-Div vs.\ Hard top-$b$}
& \multicolumn{2}{c}{\acs{bemps}-Div vs.\ \acs{bemps} top-$b$}
& \multicolumn{1}{c}{Hard-Div vs.\ \acs{bemps}-Div}\\
\cmidrule(lr){2-3}\cmidrule(lr){4-5}\cmidrule(l){6-6}
Task & Change [95\% \acs{ci}] & $p$ & Change [95\% \acs{ci}] & $p$ & Estimate \\
\midrule
Blood & $\num{div.blood.hard.rel}\ \num{div.blood.hard.ci}$ & $\num{div.blood.hard.holmp}$ & $\num{div.blood.bemps.rel}\ \num{div.blood.bemps.ci}$ & $\num{div.blood.bemps.holmp}$ & $\num{div.blood.util.rel}$ \\
Path & $\favdelta{\num{div.path.hard.rel}}\ \num{div.path.hard.ci}$ & $\num{div.path.hard.holmp}$ & $\favdelta{\num{div.path.bemps.rel}}\ \num{div.path.bemps.ci}$ & $\num{div.path.bemps.holmp}$ & $\num{div.path.util.rel}$ \\
Pneumonia & $\favdelta{\num{div.pneumonia.hard.rel}}\ \num{div.pneumonia.hard.ci}$ & $\num{div.pneumonia.hard.holmp}$ & $\favdelta{\num{div.pneumonia.bemps.rel}}\ \num{div.pneumonia.bemps.ci}$ & $\num{div.pneumonia.bemps.holmp}$ & $\num{div.pneumonia.util.rel}$ \\
\acs{ade} & $\favdelta{\num{div.ade.hard.rel}}\ \num{div.ade.hard.ci}$ & $\num{div.ade.hard.holmp}$ & $\favdelta{\num{div.ade.bemps.rel}}\ \num{div.ade.bemps.ci}$ & $\num{div.ade.bemps.holmp}$ & $\num{div.ade.util.rel}$ \\
\bottomrule
\end{tabular*}

\end{table}

\begin{samepage}
\textbf{Batch diversification.}
With the score held fixed, diversification reduces cost on three of
four tasks for both Hard and \acs{bemps} (Table~\ref{tab:batch-comparisons}).
Relative to Hard top-$b$, Hard-Div reduces realized-cost \acs{aulc} by
\reductionnum{div.path.hard.rel} on PathMNIST,
\reductionnum{div.pneumonia.hard.rel} on PneumoniaMNIST and
\reductionnum{div.ade.hard.rel} on \acs{ade}. All three reductions survive
Holm correction. The estimated reduction on BloodMNIST is
\reductionnum{div.blood.hard.rel}, below the study's approximate minimum
detectable effect of \num{div.blood.hard.mde}. With \acs{bemps}, the
estimated reductions range from \reductionnum{div.second.maxrel} to
\reductionnum{div.second.minrel} across the four tasks.\par
\end{samepage}

Holding diversification fixed asks a different question: does adding
utility improve the batch? The point estimates favor Hard-Div on
PathMNIST and PneumoniaMNIST and \acs{bemps}-Div on BloodMNIST and
\acs{ade}. These exploratory comparisons do not establish an additional
utility benefit (Appendix~\ref{app:div-batch}). The gains on the three
tasks thus support diversification under either score.

\begin{samepage}
\textbf{Baseline context.}
\acs{bemps} reduces cost relative to random sampling in five of seven confirmatory settings, with reductions ranging from \reductionnum{fa.blood.pc.rel} to \reductionnum{ga.blood.pc.rel}. The exceptions are BreastMNIST in the replication and \acs{ade} under Laplace. In the binary replication, entropy sampling had lower mean cost than
both \acs{bemps} and Hard on all three tasks. Relative to entropy, Hard's
cost was $\num{bpc.breast.hardent.rel}$ on BreastMNIST,
$\num{bpc.pneumonia.hardent.rel}$ on PneumoniaMNIST and
$\num{bpc.ade.hardent.rel}$ on \acs{ade}; not all paired differences were
statistically resolved (Table~\ref{tab:bpc-main}). Div's comparisons
isolate its benefit over top-$b$ selection. Table~\ref{tab:complexity}
compares computational cost with \acs{badge} and BatchBALD; the studies
do not compare decision performance against these methods.
Figure~\ref{fig:families-forest} and Appendix~\ref{app:binary-results}
provide the contrasts and controls.\par
\end{samepage}

\subsection{Acquisition diagnostics}
\label{sec:exp-why}

\begin{figure}[!t]
\centering
\includegraphics[width=0.88\linewidth]{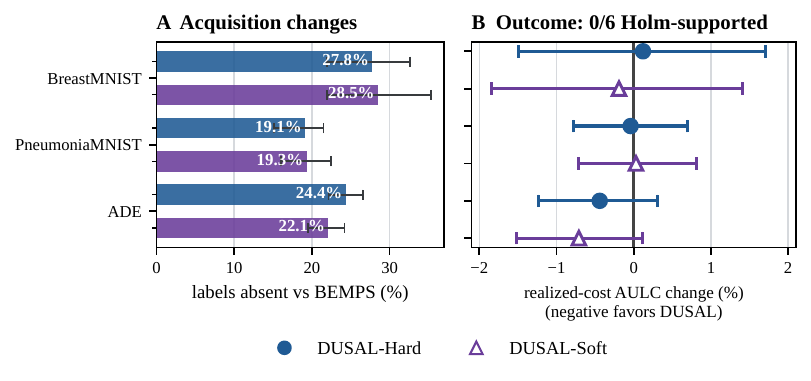}
\caption{Changing acquisition is distinct from reducing cost. Panels use separate cohorts. Within each
dataset the upper, blue row is \methodhard{} and the lower, purple row is
\methodsoft{}. \textbf{(A)}
For equal-sized sets with Jaccard similarity $J$, $(1-J)/(1+J)$ is the fraction of \method{} labels absent from \acs{bemps}. Bars show means and whiskers show ranges over
\num{disc.nseeds} validation seeds. \textbf{(B)} Realized-cost \acs{aulc}
$\overline{\Delta}/\overline{\mathrm{BEMPS}}$ over \num{conf.npairs} fresh test
seeds; intervals are marginal paired-bootstrap 95\% absolute-$\Delta$ \acsp{ci}
divided by the observed \acs{bemps} mean. Negative favors DUSAL; all intervals
cross zero and no contrast passes Holm.}
\label{fig:primary-chain}
\end{figure}

Figure~\ref{fig:primary-chain} contrasts changes in the selected labels
with the held-out cost differences. First-round Hard utility shares are \num{eshare.breast.r1p5.hard}, \num{eshare.pneumonia.r9.hard}, and \num{eshare.ade.r1p5.hard} at the selected BreastMNIST, PneumoniaMNIST, and \acs{ade} costs; grouped-action shares are \num{ga.blood.hard.evsishare} on BloodMNIST and \num{ga.path.hard.evsishare} on PathMNIST. In the binary validation diagnostics at the selected costs, \num{jac.selected.absent.range} of acquired items are absent from matched \acs{bemps} runs. Varying $\lambda\in\{1,4,8\}$ changes the first batch, while reproducible cost improvements remain unconfirmed (Appendix~\ref{app:lambda}).

Hard values improvements in deployment actions. Under exact updating, its utility term vanishes if the current Bayes action remains optimal after every positive-probability hypothetical update at almost every reference input (Theorem~\ref{thm:acquisition}). Base acquisition then remains intact, even before predictive uncertainty vanishes. If this holds for every candidate, Hard recovers the matched base-score ranking; a small but nonzero utility term can still change near-tied rankings.

On BloodMNIST, permuted- and true-table acquisition have similar whole-run Jaccard overlaps with \acs{bemps} (\num{ga.blood.permuted.jacfull} versus \num{ga.blood.hard.jacfull}), so selection differences alone do not establish useful decision alignment. Median Hard--\acs{bemps} batch overlap is \num{ga.blood.overlap.r0med}/50 initially and \num{ga.blood.overlap.r1med}/50 in the second ensemble batch; second-batch Laplace overlap is \num{fa.blood.overlap.hb.r1.med}/50 (Figure~\ref{fig:mechanism}\textbf{A}). This measures policy agreement along different acquisition histories, not hypothetical-update fidelity against matched refits.

Div changes first-batch composition substantially, sharing a median \num{div.blood.overlap.r0} of \num{div.blood.batch} items with Hard top-$b$ on BloodMNIST and \num{div.path.overlap.r0} on PathMNIST. Exploratory curves show early gains on PneumoniaMNIST and \acs{ade} diminishing by the final batch; PathMNIST retains gains throughout (Appendix~\ref{app:div-batch}). This pattern is consistent with batch redundancy mattering most when labels are scarce.

Ensemble Hard/\acs{bemps} acquisition takes \num{ga.blood.time.hard.acq}/\num{ga.blood.time.bemps.acq} seconds per round on BloodMNIST and \num{ga.path.time.hard.acq}/\num{ga.path.time.bemps.acq} on PathMNIST. Complete BloodMNIST runs with retraining take \num{ga.blood.time.hard.total}/\num{ga.blood.time.bemps.total} minutes on one GPU, giving smaller proportional overhead (Appendix~\ref{app:why-detail}). These timings describe the implementation, not exact Bayesian look-ahead.

Baseline ordering depends on the pipeline: Hard's relative cost against entropy on PathMNIST is \num{ga.path.hardent.rel} under the ensemble and \num{fa.x.path.hardent.lap} under Laplace. Representation and training also change, preventing attribution to posterior fidelity alone. The refit audits address a separate question: does hypothetical finite reweighting agree with retraining? The earlier Bregman-displacement audit is not a test of refit expected score gain (Appendix~\ref{app:update-sensitivity}). The direct-gain audit uses frozen-feature last-layer models: median ranking correlations between finite reweighting and refit are $\num{find.refit.bemps.finite_rho}$, $\num{find.refit.hard.finite_rho}$, and $\num{find.refit.soft.finite_rho}$ for \acs{bemps}, Hard, and Soft. Refit replicas themselves miss the stability gates, leaving full-network fidelity unresolved (Appendix~\ref{app:direct-q}). These diagnostics neither invalidate the round-local finite-model identity nor establish why the public-data utility contrasts remain unconfirmed. Appendices~\ref{app:posterior-backends} and~\ref{app:why-detail} report additional posterior and timing diagnostics.

\long\def\DUSALExperimentAppendix{%
\section{Experimental Details and Supporting Results}
\label{app:experimental-details}

The controlled problems are detailed in Appendix~\ref{app:controlled-detail}.
For the public-data studies, the main comparisons are in
Appendices~\ref{app:binary-results}--\ref{sec:exp-faithful} and
\ref{app:div-batch}. Appendix~\ref{app:direct-q} compares hypothetical
updates with refitting. We report earlier studies separately in
Appendix~\ref{app:historical} and document the provenance of both sets
of results in Appendix~\ref{app:provenance}.

\subsection{Controlled decision problems in detail}
\label{app:controlled-detail}

We first remove every approximation. In finite hypothesis models the
posterior, the hypothetical updates, and both terms of
Eq.~\eqref{eq:exact-acquisition} are available in closed form, so policies
differ through their scores alone. Across \num{exact.e0.repeats} randomized
instances the identities and invariances of Section~\ref{sec:method} hold to
within $\num{exact.e0.maxerr}$, and every analytic expectation reported below
agrees with an independent \num{exact.mc.repeats}-draw \acl{mc} estimate.
The constructions below isolate one property of the utility term each, and
Table~\ref{tab:constructed-consequences} collects their outcomes. We keep the
labels of the frozen mechanism corpus: E0 verifies the identities and
invariances themselves, E1 and E2 concern queries that can cross a decision
boundary, E3 and its randomized extension P3 concern complete action rows, E4
concerns updates confined to one action region, E5 compares \methodhard{} with
acquisition driven by utility alone, and E6 is a batch-selector fixture. One-step scores for E3 and
E6 appear in Appendix Table~\ref{tab:exact-mechanisms-appendix}, which
lists every one-step fixture.

The first property is sensitivity to boundary crossing, which constructions E1
and E2 isolate. A binary screening table with a $19{:}1$ false-negative to false-positive cost
has Bayes threshold $0.05$. One candidate's label can carry a prediction
across this threshold; a nuisance candidate produces a larger expected change
in probability but can never change an action. \acs{bemps} scores the pair
$\num{exact.e1.bemps.scores}$ and queries the nuisance candidate. The
\acs{evsi} term raises only the first score, to $\num{exact.e1.hard.scores}$,
and reverses the choice. In the analytic sequential extension, which repeats
this one-step comparison over \num{exact.e1.modules.actionable}
decision-relevant and \num{exact.e1.modules.actionable} nuisance modules,
Hard spends its budget on
$\num{exact.e1.hard.actionable}$ decision-relevant modules and \acs{bemps} on
$\num{exact.e1.bemps.actionable}$, so terminal normalized regret is
$\num{exact.e1.hard.finalregret}$ versus $\num{exact.e1.bemps.finalregret}$.
Construction E2 adds a three-action triage table in which two queries cross
different boundaries with equal predictive movement: \acs{bemps} ties them
($\num{exact.e2.bemps.scores}$), whereas Hard separates them by the size of
the decision consequence ($\num{exact.e2.hard.scores}$).

The same argument explains the motivation for Soft: the Hard utility
term is exactly zero when no single label can cross a boundary. Construction
E4 places both candidates inside one action region, and Hard accordingly ties a
decision-relevant and a nuisance query at $\num{exact.e4.hard.scores}$, while
the utility-gap curvature of Soft (Eq.~\ref{eq:boundary-metric}) separates
them ($\num{exact.e4.soft.scores}$). In the associated shared-latent
sequential simulation (\num{exact.sequential.seeds} paired seeds, $\lambda=1$,
$\tau=0.02$, nuisance-first tie-breaking for \acs{bemps}), Soft lowers mean
cumulative regret from \num{exact.e4.bemps.cumregret} to
\num{exact.e4.soft.cumregret}, a $\num{exact.e4.reductionpct}\%$ reduction.
Because \acs{bemps} scores the two queries almost equally, the size of this
reduction depends on how its near-ties are broken. Over nuisance-first,
decision-relevant-first, and random tie-breaking, with and without a numerical
tolerance, it ranges from $\num{audit.e4.tie.minpct}\%$ to
$\num{audit.e4.tie.maxpct}\%$; its direction never changes.

The constructions so far are binary, where
Proposition~\ref{prop:binary-quadratic} shows that cost-weighting a quadratic
score cannot alter exact rankings. Construction P3 probes the multi-action
counterpart, in which a utility table is more than a set of outcome weights. In \num{find.p3.worlds} paired worlds, generated as small
martingale-preserving perturbations of one three-action construction, we
change the action rows of the utility table while holding every column sum
fixed, leaving the comparator's column-sum weights unchanged. Hard and Soft switch their
selected query in \num{find.p3.hard.switches} and \num{find.p3.soft.switches}
worlds; \acs{bemps} and a column-weighted quadratic score switch in
\num{find.p3.bemps.switches} and \num{find.p3.legacy.switches}.

The last construction, E5, turns from what the utility term adds to what the
proper-score base costs, since retaining that base is a design choice rather
than a necessity.
Against utility-only acquisition in 100 paired finite worlds, Hard lowers the
budget-normalized \acf{aulc} of the Brier score by
\num{find.e5.brier.reductionpct} and of the \acf{nll} by
\num{find.e5.nll.reductionpct}, but its decision-regret \acs{aulc} is
higher at each of three evaluation cost ratios, by
\num{find.e5.mixed.increasepct} under their equal mixture (Appendix
Table~\ref{tab:e5-tradeoff}). \method{} therefore trades some finite-budget
decision regret for probability accuracy.

Together, the constructions isolate the role of decision information. Under exact look-ahead the utility term
redirects queries where Theorem~\ref{thm:acquisition} says it should, and in
E1 and E4 the redirection lowers decision regret. They are designed unit
tests of the mechanism: they show what the utility term does when candidates
carry boundary-crossing value (Hard) or utility-gap value (Soft) that the
base score underrates, not how often such candidates occur. E5 adds that the
proper-score base costs regret relative to utility-only acquisition. Whether
the mechanism yields a benefit with learned, approximate posteriors on public
medical tasks is the subject of the remaining sections.

\subsection{Exact finite-model results}

\begin{table}[!t]
\centering
\caption{Exact mechanism gates. Scores separated by a slash follow the
candidate order shown. All analytic expectations pass independent \num{exact.mc.repeats}-draw
\acl{mc} checks. These are constructed mechanism tests, not estimates of
medical performance.}
\label{tab:exact-mechanisms-appendix}
\small
\begin{adjustbox}{max width=\linewidth}
\begin{tabular}{@{}llll@{}}
\toprule
Gate & Candidate order & Comparator & Current construction \\
\midrule
E1: boundary crossing & actionable/nuisance & \acs{bemps} $\num{exact.e1.bemps.scores}$ & Hard $\num{exact.e1.hard.scores}$ \\
E2: consequence magnitude & low/high boundary & \acs{bemps} $\num{exact.e2.bemps.scores}$ & Hard $\num{exact.e2.hard.scores}$ \\
E3: complete rows & $x_A/x_B$ & \acs{bemps} selects $x_B$ under both $U$ & Hard selects $x_A/x_B$ under $U_A/U_B$ \\
E4: within-region geometry & actionable/nuisance & Hard $\num{exact.e4.hard.scores}$ & Soft $\num{exact.e4.soft.scores}$ \\
\bottomrule
\end{tabular}
\end{adjustbox}
\end{table}

\paragraph{Full action rows preserve policy distinctions.}
E3 and its P3 extension hold column sums fixed while changing complete action
rows. Hard and Soft change their selected query with the policy in all
\num{find.p3.hard.switches} and \num{find.p3.soft.switches} paired P3 worlds,
respectively; \acs{bemps} and the legacy quadratic construction do not.
Together with Proposition~\ref{prop:binary-quadratic}, this identifies a
representational limitation of fixed quadratic weighting. It does not establish
that DUSAL is the only remedy or that it improves public-data performance.

\paragraph{Boundary-crossing and within-region learning.}
The E1 sequential extension selects all \num{exact.e1.modules.actionable}
actionable modules with Hard and none with \acs{bemps}. Its deterministic
expected-opportunity curves end at regret \num{exact.e1.hard.finalregret}
versus \num{exact.e1.bemps.finalregret}, normalized by the construction's total
available opportunity, not by the public-data decision scale. Only E1's Random
control uses repeated seeds. In the shared-latent E4 simulation, Soft at
$\lambda=1,\tau=0.02$ reduces mean cumulative native regret from
\num{exact.e4.bemps.cumregret} to \num{exact.e4.soft.cumregret} over
\num{exact.sequential.seeds} paired seeds. That sequential comparison is
Soft versus \acs{bemps}; the Hard tie is a one-step result. These are
constructed consequences, not general performance guarantees. Hard's utility
term vanishes when all positive-probability hypothetical updates stay in one
Bayes-action region; its base term remains. E1's nuisance query illustrates
this condition with the identical full score $\num{exact.e1.nuisance.score}$.

\paragraph{Prediction--decision trade-off.}
E5 compares Hard ($\lambda=1$) with utility-only acquisition under the same binary $19{:}1$
table, finite posterior, and normalized utility weight. Each of 100 paired
worlds contains 32 hypotheses, 200 reference points, 25 candidates, and an
eight-query budget; no neural training loss differs between arms. Budget-averaged
decision regret is evaluated under three cost ratios and their equal mixture.
Table~\ref{tab:e5-tradeoff} reports all endpoints: Hard improves Brier and \acs{nll},
but incurs higher regret at every tested ratio, including the acquisition
ratio. Thus preserving a strictly proper score is a principled probabilistic
objective, not empirical robustness to cost misspecification or a guarantee of
best finite-budget decisions. The example quantifies a trade-off that would be
hidden by reporting only predictive metrics.

\begin{table}[!t]
\centering
\caption{E5 prediction--decision trade-off. Entries are mean AULCs over 100
paired finite worlds: each trajectory is integrated trapezoidally over steps
0--8 and divided by 8. All endpoints are lower-is-better. Regret uses each table's
native cost units, and ``mixture'' averages the three regrets equally. Relative
change is $(\overline{\mathrm{Hard}}-\overline{\mathrm{utility\mbox{-}only}})/
\overline{\mathrm{utility\mbox{-}only}}$. The last column counts worlds in
which Hard is strictly better, not a significance test. Bold marks the lower
unrounded mean within each row only; metrics have different scales.}
\label{tab:e5-tradeoff}
\footnotesize
\begin{tabular}{@{}lrrrr@{}}
\toprule
Endpoint (AULC) & Hard & Utility-only & Relative change & Hard better / 100 \\
\midrule
Regret, $15{:}1$ & $\num{find.e5.r15.hard}$ & $\bestcell{\num{find.e5.r15.utility}}$ & $\adversedelta{\num{find.e5.r15.relpct}}$ & \num{find.e5.r15.wins} \\
Regret, $19{:}1$ & $\num{find.e5.r19.hard}$ & $\bestcell{\num{find.e5.r19.utility}}$ & $\adversedelta{\num{find.e5.r19.relpct}}$ & \num{find.e5.r19.wins} \\
Regret, $25{:}1$ & $\num{find.e5.r25.hard}$ & $\bestcell{\num{find.e5.r25.utility}}$ & $\adversedelta{\num{find.e5.r25.relpct}}$ & \num{find.e5.r25.wins} \\
Regret, mixture & $\num{find.e5.mixed.hard}$ & $\bestcell{\num{find.e5.mixed.utility}}$ & $\adversedelta{\num{find.e5.mixed.relpct}}$ & \num{find.e5.mixed.wins} \\
\midrule
Brier & $\bestcell{\num{find.e5.brier.hard}}$ & $\num{find.e5.brier.utility}$ & $\num{find.e5.brier.relpct}$ & \num{find.e5.brier.wins} \\
\acs{nll} & $\bestcell{\num{find.e5.nll.hard}}$ & $\num{find.e5.nll.utility}$ & $\num{find.e5.nll.relpct}$ & \num{find.e5.nll.wins} \\
\bottomrule
\end{tabular}
\end{table}

\paragraph{Batch-selector coverage.}
E6 is a separate \num{exact.e6.rows}-row fixture with manually specified
scores and embeddings, not an end-to-end Bayesian experiment from a common
generative model. Its Hard-based DIV selector covers
\num{exact.e6.div.coverage} actionable modules versus
\num{exact.e6.scalar.coverage} for scalar Hard. The stored ``normalized regret''
is defined as $1-\mathrm{coverage}/4$: the resulting
\num{exact.e6.div.regret} versus \num{exact.e6.scalar.regret} is the same
coverage result, not a second decision outcome. Comparisons with other
selectors also change fabricated input geometry, so they cannot isolate a
single component or establish public-data \methoddiv{} efficacy. The batch
study in Appendix~\ref{app:div-batch} evaluates the latter directly.

\subsection{Data, preprocessing, and declared decision problems}
\label{app:data}

PneumoniaMNIST contains 4,708/524/624 official train/validation/test images,
uses label 0 for normal and label 1 for pneumonia, and is distributed under CC
BY 4.0 as part of MedMNIST v2 \citep{YangEtAl2023}. BreastMNIST has 546/78/156
official images with label 0 for malignant and label 1 for normal/benign. We
use the official $28\times28$ grayscale representation, convert to a tensor,
and normalize with mean and standard deviation 0.5; no augmentation is
applied.

For \acs{ade}, the preprocessing script reads the training split of
\texttt{SetFit/ade\_corpus\_v2\_classification}
\citep{GurulingappaEtAl2012}. By default, it samples up to 6,000 texts
in proportion to class size, then constructs a stratified 70/15/15
split (seed 0 for each step, with per-class counts rounded down).
The default encoder, \texttt{NeuML/pubmedbert-base-embeddings}, produces
the frozen 768-dimensional sentence embeddings used by the MLP.
The recorded split contains 4,201 training, 899 validation and
899 test examples. Each run starts with 100 labeled training examples,
leaving 4,101 candidates. The cached split is fixed across runs; the
cache format does not retain source record IDs or model revision IDs.

The protocol reserves test rows for evaluation. Initial and acquired labels
come from the training split; the reference cohort is sampled once from the
initial unlabeled training pool and fixed for the run.

\paragraph{Sentence overlap in \acs{ade}.}
The split assigns rows, not unique sentences. We replayed the sampling and
partitioning steps on the public training file (SetFit revision
\texttt{0d5751865d26}). The reconstructed 5,999 rows contain 5,718 distinct
sentences. Exact text matches link 42 of 899 test rows to the training pool,
including 41 of 262 positive test rows. Another eight test rows match
validation but not training, for 50 test rows in total. Of 899 validation
rows, 55 match the training pool. Ignoring case and repeated whitespace
gives the same counts.

These counts reproduce the recorded split sizes but have not been verified
against the original embedding cache. A match in the pool does not establish
that its label was acquired. The reported \acs{ade} comparisons use the
original split throughout; the effect of overlap on their magnitude and
direction is unknown. Assessing generalization to unseen sentences requires
grouping duplicate texts before splitting and repeating selection and evaluation.

\begin{table}[!t]
\centering
\caption{Per-dataset protocol of the frozen cost search and confirmation, read
back from stored run configurations. $N_{\rm val}$ is the discovery evaluation
split; $N_{\rm test}$ is the sealed confirmation split; $N_{\rm ref}$ is the
fixed, uniformly weighted reference cohort. The positive class carries the
false-negative cost. Checkpoints include the initial evaluation and one
evaluation after each acquired batch.}
\label{tab:protocol}
\scriptsize
\begin{adjustbox}{max width=\linewidth}
\begin{tabular}{@{}lrrrrrrrrll@{}}
\toprule
Dataset & Pool & $N_{\rm ref}$ & $N_{\rm val}$ & $N_{\rm test}$ & Init & Budget & Batch & \makecell{Evaluation\\checkpoints} & Backbone & Positive class \\
\midrule
BreastMNIST & 506 & 506 & \num{disc.breast.neval} & 156 & 40 & 300 & 20 & 16 & ResNet-18 $\times5$, 50 ep & label 0 (malignant) \\
PneumoniaMNIST & 4,608 & 1,024 & \num{disc.pneumonia.neval} & 624 & 100 & 1,000 & 50 & 21 & ResNet-18 $\times5$, 50 ep & label 1 (pneumonia) \\
\acs{ade} & 4,101 & 1,024 & \num{disc.ade.neval} & 899 & 100 & 1,500 & 100 & 16 & MLP $\times5$, 30 ep & label 1 (event) \\
\bottomrule
\end{tabular}
\end{adjustbox}
\end{table}

The cost-discovery and confirmation problems are binary with action $a$ declaring class
$a$: $C(a,y)=c_{\rm FN}$ when $a$ is the negative declaration and $y$ the
positive class, $C(a,y)=c_{\rm FP}$ for the reverse, and zero on the
diagonal. With $c_{\rm FP}=1$ the sweep sets $c_{\rm FN}$ to the cost ratio,
so the Bayes threshold on the positive-class probability is
$t^\star=1/(1+c_{\rm FN})$ and $\Ldec=c_{\rm FN}$. The ratios are research
specifications; they were not elicited from clinicians and are not deployment
recommendations. Positive scalar cost rescaling does not change the Bayes
action or normalized endpoint; adding an outcome-only offset can translate the
absolute endpoint while preserving paired contrasts on the same outcomes.

For the selected binary problems, the protocol gives the following costs.
Rows index the declared class and columns the observed class, both in
dataset order $(0,1)$, with $U=-C$:
\[
 C_{\rm Breast,bin}=\begin{pmatrix}0&1\\1.5&0\end{pmatrix},\quad
 C_{\rm Pneumonia}=\begin{pmatrix}0&9\\1&0\end{pmatrix},\quad
 C_{\rm ADE}=\begin{pmatrix}0&1.5\\1&0\end{pmatrix}.
\]
The false-negative cost changes position because the positive class is
0 for BreastMNIST and 1 for PneumoniaMNIST and \acs{ade}.

R-CORE and the posterior-backend study use two additional stylized rectangular
cost tables. In row order, the actions are discharge, further assessment
and intervention for BreastMNIST, and routine follow-up, expedited review
and urgent referral for RetinaMNIST. Columns follow the native class order:
\[
 C_{\rm Breast}=
 \begin{pmatrix}25&0\\2&2\\0&8\end{pmatrix},\qquad
 C_{\rm Retina}=
 \begin{pmatrix}0&0&4&12&20\\1&1&0&3&8\\6&6&2&0&0\end{pmatrix}.
\]
RetinaMNIST has 1,080/120/400 official images and five ordered grades
\citep{YangEtAl2023}. All three actions in each table are effective on the
declared simplex. These tasks test rectangular action semantics, not clinical
validity of the numerical costs.

\subsection{Metric semantics}

Secondary summaries use \acf{auroc}, \acf{auprc}, macro-F1, the Brier score,
\acf{nll}, and \acf{ece}.

\begin{table}[!t]
\centering
\caption{Metric definitions after the endpoint correction. Reference-action
regret is relative to a fitted model predictive, rather than the true
conditional distribution or observed clinical outcomes.}
\label{tab:metric-semantics}
\small
\begin{adjustbox}{max width=\linewidth}
\begin{tabular}{@{}p{.27\linewidth}p{.55\linewidth}l@{}}
\toprule
Metric & Definition and role & Direction \\
\midrule
Realized cost norm. & Held-out $N^{-1}\sum_i C(a(q_i),y_i)/\Ldec$; public-data endpoint & lower \\
Reference-action regret norm. & $N^{-1}\sum_i\Reg_U(q_i;p_{\rm ref,i})/\Ldec$ for a fully supervised \acs{ce} predictive; optional diagnostic & lower \\
\acs{auroc}/\acs{auprc}/macro-F1 & Predictive discrimination summaries; secondary & higher \\
Brier/\acs{nll}/\acs{ece} & Probability accuracy/calibration summaries; secondary & lower \\
Hard \acs{evsi} & Expected Hard decision-regret term in acquisition; mechanism diagnostic & -- \\
Soft action \acs{kl} & Expected $\lambda\tau\KL\{\rho(q)\Vert\rho(p)\}$ contribution; not \acs{evsi} & -- \\
Hard non-base share & Round-0 $\sum_x(\text{Hard}-\text{\acs{bemps}})/\sum_x\text{Hard}$; normalized declared-cost \acs{evsi} share & -- \\
Soft non-base share & Round-0 $\sum_x(\text{Soft}-\text{\acs{bemps}})/\sum_x\text{Soft}$; soft-action $\lambda\tau\KL$ share, not \acs{evsi} & -- \\
\bottomrule
\end{tabular}
\end{adjustbox}
\end{table}

\Acs{aulc} is the trapezoidal integral over the observed increasing label budgets,
divided by the budget range. Thus it is an average over the measured learning
curve, not an unnormalized area. The estimand is conditional on the fixed
benchmark tasks; bootstrap intervals therefore resample seeds, not datasets.
The one-sided limits below bound the paired difference. They are not equivalence
tests, and nonsignificance alone does not establish equivalence.

\subsection{Matched-control protocol of the binary confirmation}
\label{app:protocol-detail}

Moving to public data replaces the exact posterior by a retrained deep
ensemble and the exact update by an approximation. The protocol is built so
that, despite these changes, a difference between arms can still be attributed
to the utility term.

We use BreastMNIST and PneumoniaMNIST \citep{YangEtAl2023} and binary
\acf{ade} classification. The image tasks use five-member ResNet-18 ensembles;
\acs{ade} uses five MLP heads on frozen PubMedBERT embeddings. Label budgets of
300, 1,000, and 1,500 are added to small initial sets, and the ensemble is
retrained after every acquired batch (Appendix Table~\ref{tab:protocol}).

The comparison is a matched control. \acs{bemps} is \method{} with
$\lambda=0$, and we compare it with \methodhard{}
($\lambda=1$) and \methodsoft{} ($\lambda=1$, $\tau=0.05$). Within a seed all
arms share \acf{ce} training, ensemble and seed streams, initial labels, and a
fixed reference cohort. They consequently start from the same fitted model and
score the same candidates, and at the first round their score difference is
exactly the utility term. The term is cheap: on BloodMNIST acquisition takes
\num{ga.blood.time.hard.acq} s per round for \methodhard{} against
\num{ga.blood.time.bemps.acq} s for \acs{bemps}, and on PathMNIST
\num{ga.path.time.hard.acq} s against \num{ga.path.time.bemps.acq} s, while
retraining the ensemble takes about \num{ga.blood.time.bemps.train} s per round
for every arm, so a full run costs \num{ga.blood.time.hard.total} against
\num{ga.blood.time.bemps.total} minutes on one GPU (Appendix
Table~\ref{tab:ga-scan} lists every arm).

A matched control still requires a decision problem. The utility table is an
input to \method{}, and the benchmarks do not supply one. Instead of fixing
costs by hand, a validation-only search compares the
three arms at \num{disc.nratios} \acf{fn} to \acf{fp} cost ratios
(\acs{fn}:\acs{fp}) from $1{:}1$ to $99{:}1$, with \num{disc.nseeds} paired seeds per cell (\num{disc.nruns}
runs) and test labels unread. A rule fixed beforehand selects, per dataset,
the cell with the lowest one-sided 95\% upper confidence bound on the paired
\method{}$-$\acs{bemps} difference: $\num{disc.breast.sel.ratio}{:}1$ for
BreastMNIST, $\num{disc.pneumonia.sel.ratio}{:}1$ for PneumoniaMNIST, and
$\num{disc.ade.sel.ratio}{:}1$ for \acs{ade} (Appendix
Table~\ref{tab:disc-sweep}). The search thus places the confirmation where validation evidence was most
favorable to \method{}, although that evidence is weak: only
\num{disc.ucbneg} of the \num{disc.ncells} validation bounds lie below zero,
about the number expected by chance (\num{disc.expectedfp}). The ratios define
research decision problems and are not clinical recommendations. All three are
binary two-action problems; Appendix~\ref{sec:exp-grouped} separately studies
multiclass outcomes grouped into deployment actions.

Test rows were reserved for confirmation; for possible sentence overlap
on \acs{ade}, see Appendix~\ref{app:data}. All three
arms are rerun at the selected costs on \num{conf.npairs} fresh
seeds, disjoint from the validation seeds, and evaluated on held-out test
splits (\num{conf.nartifacts} runs). The endpoint is the budget-normalized
\acf{aulc} of held-out realized cost divided by the decision scale $\Ldec$
(Appendix Table~\ref{tab:metric-semantics}); the estimand is \method{} minus
\acs{bemps}, so negative values favor \method{}. The \num{conf.family}
contrasts (three tasks, Hard and Soft) form one family, tested by one-sided
exact paired signed-rank randomization with Holm control at
$\alpha=\num{conf.alpha}$ and accompanied by \num{conf.boot}-replicate paired
bootstrap 95\% \acfp{ci}. The analysis plan, including a commitment not to search
further costs after an unsupported result, was fixed before confirmation
(Appendix~\ref{app:cost-search}).

\subsection{Frozen cost search and fresh-seed confirmation}
\label{app:cost-search}

\paragraph{Selection rule.}
Discovery evaluated every cell on the validation split with test labels sealed
(the selection record stores \texttt{test\_set\_accessed=\num{disc.testaccessed}}).
A cell is eligible if at least 80\% of seeds are nondegenerate in action, at
least 50\% of seeds change their acquired set relative to \acs{bemps}, the
mean acquired-set Jaccard distance is at least 0.01, and the positive action
carries at least 1\% mass. Among eligible cells the rule ranks by one-sided
95\% \acs{ucb} of the paired \acs{aulc} difference (20,000 paired-bootstrap
replicates), then paired mean, then cost-grid order, Hard before Soft, and
selects the top cell per dataset; the analyzer refuses to select from an
unsealed split. Every one of the \num{disc.ncells} cells was eligible. Only
\num{disc.ucbneg} validation UCBs fall below zero, each by less than $10^{-4}$,
versus the nominal count \num{disc.expectedfp}; dependence among cells means
this count is not a calibrated null test.

\begin{table}[!t]
\centering
\caption{Complete validation cost sweep: relative change in realized-cost
\acs{aulc}, \method{} versus \acs{bemps}, over \num{disc.nseeds} paired seeds
per cell (negative favors \method{}). $t^\star$ is the Bayes threshold on the
positive-class probability. Bold marks the \num{disc.ucbneg} cells whose
one-sided 95\% \acs{ucb} lies below zero; the selected cell per dataset is the
eligible cell with the lowest \acs{ucb}.}
\label{tab:disc-sweep}
\scriptsize
\begin{adjustbox}{max width=\linewidth}
\begin{tabular}{@{}rr|rr|rr|rr@{}}
\toprule
\acs{fn}:\acs{fp} & $t^\star$ & \multicolumn{2}{c|}{BreastMNIST} & \multicolumn{2}{c|}{PneumoniaMNIST} & \multicolumn{2}{c}{\acs{ade}} \\
 & & \hardsetting{Hard} & \softsetting{Soft} & \hardsetting{Hard} & \softsetting{Soft} & \hardsetting{Hard} & \softsetting{Soft} \\
\midrule
1 & .500 & $\num{disc.breast.r1.hard.relchg}$ & $\num{disc.breast.r1.soft.relchg}$ & $\num{disc.pneumonia.r1.hard.relchg}$ & $\num{disc.pneumonia.r1.soft.relchg}$ & $\num{disc.ade.r1.hard.relchg}$ & $\num{disc.ade.r1.soft.relchg}$ \\
1.5 & .400 & $\num{disc.breast.r1p5.hard.relchg}$ & $\favdelta{\num{disc.breast.r1p5.soft.relchg}}$ & $\num{disc.pneumonia.r1p5.hard.relchg}$ & $\num{disc.pneumonia.r1p5.soft.relchg}$ & $\num{disc.ade.r1p5.hard.relchg}$ & $\num{disc.ade.r1p5.soft.relchg}$ \\
2 & .333 & $\num{disc.breast.r2.hard.relchg}$ & $\num{disc.breast.r2.soft.relchg}$ & $\num{disc.pneumonia.r2.hard.relchg}$ & $\num{disc.pneumonia.r2.soft.relchg}$ & $\num{disc.ade.r2.hard.relchg}$ & $\num{disc.ade.r2.soft.relchg}$ \\
3 & .250 & $\num{disc.breast.r3.hard.relchg}$ & $\num{disc.breast.r3.soft.relchg}$ & $\num{disc.pneumonia.r3.hard.relchg}$ & $\num{disc.pneumonia.r3.soft.relchg}$ & $\num{disc.ade.r3.hard.relchg}$ & $\num{disc.ade.r3.soft.relchg}$ \\
4 & .200 & $\num{disc.breast.r4.hard.relchg}$ & $\num{disc.breast.r4.soft.relchg}$ & $\num{disc.pneumonia.r4.hard.relchg}$ & $\num{disc.pneumonia.r4.soft.relchg}$ & $\num{disc.ade.r4.hard.relchg}$ & $\num{disc.ade.r4.soft.relchg}$ \\
6 & .143 & $\num{disc.breast.r6.hard.relchg}$ & $\num{disc.breast.r6.soft.relchg}$ & $\num{disc.pneumonia.r6.hard.relchg}$ & $\num{disc.pneumonia.r6.soft.relchg}$ & $\num{disc.ade.r6.hard.relchg}$ & $\num{disc.ade.r6.soft.relchg}$ \\
9 & .100 & $\num{disc.breast.r9.hard.relchg}$ & $\num{disc.breast.r9.soft.relchg}$ & $\favdelta{\num{disc.pneumonia.r9.hard.relchg}}$ & $\favdelta{\num{disc.pneumonia.r9.soft.relchg}}$ & $\num{disc.ade.r9.hard.relchg}$ & $\num{disc.ade.r9.soft.relchg}$ \\
13 & .071 & $\num{disc.breast.r13.hard.relchg}$ & $\num{disc.breast.r13.soft.relchg}$ & $\num{disc.pneumonia.r13.hard.relchg}$ & $\num{disc.pneumonia.r13.soft.relchg}$ & $\num{disc.ade.r13.hard.relchg}$ & $\num{disc.ade.r13.soft.relchg}$ \\
19 & .050 & $\num{disc.breast.r19.hard.relchg}$ & $\num{disc.breast.r19.soft.relchg}$ & $\num{disc.pneumonia.r19.hard.relchg}$ & $\num{disc.pneumonia.r19.soft.relchg}$ & $\num{disc.ade.r19.hard.relchg}$ & $\num{disc.ade.r19.soft.relchg}$ \\
29 & .033 & $\num{disc.breast.r29.hard.relchg}$ & $\num{disc.breast.r29.soft.relchg}$ & $\num{disc.pneumonia.r29.hard.relchg}$ & $\num{disc.pneumonia.r29.soft.relchg}$ & $\num{disc.ade.r29.hard.relchg}$ & $\num{disc.ade.r29.soft.relchg}$ \\
49 & .020 & $\num{disc.breast.r49.hard.relchg}$ & $\num{disc.breast.r49.soft.relchg}$ & $\num{disc.pneumonia.r49.hard.relchg}$ & $\num{disc.pneumonia.r49.soft.relchg}$ & $\num{disc.ade.r49.hard.relchg}$ & $\num{disc.ade.r49.soft.relchg}$ \\
99 & .010 & $\num{disc.breast.r99.hard.relchg}$ & $\num{disc.breast.r99.soft.relchg}$ & $\num{disc.pneumonia.r99.hard.relchg}$ & $\num{disc.pneumonia.r99.soft.relchg}$ & $\num{disc.ade.r99.hard.relchg}$ & $\num{disc.ade.r99.soft.relchg}$ \\
\midrule
\multicolumn{2}{l|}{Spearman($\log$ ratio, rel.\ change)} & $\num{disc.trend.breast.hard.rho}$ & $\num{disc.trend.breast.soft.rho}$ & $\num{disc.trend.pneumonia.hard.rho}$ & $\num{disc.trend.pneumonia.soft.rho}$ & $\num{disc.trend.ade.hard.rho}$ & $\num{disc.trend.ade.soft.rho}$ \\
\bottomrule
\end{tabular}
\end{adjustbox}
\end{table}

\paragraph{Confirmation protocol.}
The confirmation manifest (SHA-256 prefix \texttt{\num{conf.manifest.sha}})
binds the selection record (\texttt{\num{conf.selection.sha}}), launcher
(\texttt{\num{conf.launcher.sha}}), source commit \texttt{\num{conf.commit}},
and code fingerprint \texttt{\num{conf.fingerprint}}; all
\num{conf.nimmutable} per-run scientific files are indexed by content hash
(\texttt{\num{conf.index.sha}}). Seeds \num{conf.seeds} are disjoint from the
discovery seeds \num{disc.seeds}. For each binary confirmation contrast,
we subtract the \acs{bemps} cost \acs{aulc} from the variant's within each
seed. We discard exact zeros and rank absolute differences, assigning tied
values their average rank. Under the signed-rank null, conditional on the
magnitudes, the nonzero signs are independent fair coin flips. The exact
one-sided $p$ value is the probability that the rank sum for negative
differences is at least as large as observed ($p=1$ if all differences
vanish). This null is stronger than a zero mean alone.

We report the mean difference with the 2.5th and 97.5th percentiles of
\num{conf.boot} bootstrap means obtained by resampling paired seeds.
The success rule requires a negative mean and Holm-adjusted
$p<\num{conf.alpha}$ across \num{conf.family} contrasts. The frozen claim
limit restricts any supported contrast to
its dataset--cost pair under the executed acquisition-only \acs{ce} protocol,
and the no-rescue rule forbids further cost search for this claim once the
family is unsupported.

\begin{table}[!t]
\centering
\caption[Fresh-seed effects at validation-selected costs.]{Fresh-seed effects at the
validation-selected costs (\num{conf.npairs} paired fresh test seeds per row).
``AULC B/D'' lists the \acs{bemps}/DUSAL normalized realized-cost \acs{aulc}
means; lower is better. $\Delta=\text{DUSAL}-\text{\acs{bemps}}$, and the
bracketed values are its two-sided marginal paired-bootstrap 95\% \acs{ci}.
Relative change is $\Delta/\text{BEMPS}$, so negative favors DUSAL. ``Fav.''
counts seeds with $\Delta<0$; the final column gives one-sided exact raw/Holm
$p$ values over the six prespecified contrasts. No contrast meets the success
rule.}
\label{tab:conf-primary}
\footnotesize
\begin{adjustbox}{max width=\linewidth}
\begin{tabular}{@{}llccrcc@{}}
\toprule
\makecell[l]{Dataset\\(\acs{fn}:\acs{fp})} & Arm &
\makecell{AULC\\B / D} & \makecell{$\Delta$ [95\% \acs{ci}]\\(absolute)} &
Rel.\ change & Fav. & \makecell{$p$\\raw / Holm} \\
\midrule
\multirow{2}{*}{\makecell[l]{BreastMNIST\\$\num{conf.breast.hard.ratio}{:}1$}} & \hardsetting{Hard} & $\num{conf.breast.hard.bemps}/\num{conf.breast.hard.dusal}$ & $\num{conf.breast.hard.delta}\ [\num{conf.breast.hard.cilow},\num{conf.breast.hard.cihigh}]$ & $\num{conf.breast.hard.relchg}$ & \num{conf.breast.hard.favorable} & $\num{conf.breast.hard.rawp}/\num{conf.breast.hard.holmp}$ \\
 & \softsetting{Soft} & $\num{conf.breast.soft.bemps}/\num{conf.breast.soft.dusal}$ & $\num{conf.breast.soft.delta}\ [\num{conf.breast.soft.cilow},\num{conf.breast.soft.cihigh}]$ & $\num{conf.breast.soft.relchg}$ & \num{conf.breast.soft.favorable} & $\num{conf.breast.soft.rawp}/\num{conf.breast.soft.holmp}$ \\
\addlinespace
\multirow{2}{*}{\makecell[l]{PneumoniaMNIST\\$\num{conf.pneumonia.hard.ratio}{:}1$}} & \hardsetting{Hard} & $\num{conf.pneumonia.hard.bemps}/\num{conf.pneumonia.hard.dusal}$ & $\num{conf.pneumonia.hard.delta}\ [\num{conf.pneumonia.hard.cilow},\num{conf.pneumonia.hard.cihigh}]$ & $\num{conf.pneumonia.hard.relchg}$ & \num{conf.pneumonia.hard.favorable} & $\num{conf.pneumonia.hard.rawp}/\num{conf.pneumonia.hard.holmp}$ \\
 & \softsetting{Soft} & $\num{conf.pneumonia.soft.bemps}/\num{conf.pneumonia.soft.dusal}$ & $\num{conf.pneumonia.soft.delta}\ [\num{conf.pneumonia.soft.cilow},\num{conf.pneumonia.soft.cihigh}]$ & $\num{conf.pneumonia.soft.relchg}$ & \num{conf.pneumonia.soft.favorable} & $\num{conf.pneumonia.soft.rawp}/\num{conf.pneumonia.soft.holmp}$ \\
\addlinespace
\multirow{2}{*}{\makecell[l]{\acs{ade}\\$\num{conf.ade.hard.ratio}{:}1$}} & \hardsetting{Hard} & $\num{conf.ade.hard.bemps}/\num{conf.ade.hard.dusal}$ & $\num{conf.ade.hard.delta}\ [\num{conf.ade.hard.cilow},\num{conf.ade.hard.cihigh}]$ & $\num{conf.ade.hard.relchg}$ & \num{conf.ade.hard.favorable} & $\num{conf.ade.hard.rawp}/\num{conf.ade.hard.holmp}$ \\
 & \softsetting{Soft} & $\num{conf.ade.soft.bemps}/\num{conf.ade.soft.dusal}$ & $\num{conf.ade.soft.delta}\ [\num{conf.ade.soft.cilow},\num{conf.ade.soft.cihigh}]$ & $\num{conf.ade.soft.relchg}$ & \num{conf.ade.soft.favorable} & $\num{conf.ade.soft.rawp}/\num{conf.ade.soft.holmp}$ \\
\bottomrule
\end{tabular}
\end{adjustbox}
\end{table}

\begin{table}[!t]
\centering
\caption{Precision and approximate sensitivity of the binary confirmation.
The benefit bound negates the one-sided 95\% bootstrap lower limit on the
mean paired difference and divides by the observed \acs{bemps} mean.
The paired standard deviation (\acs{sd}) uses the same denominator.
For $n$ seeds the approximate \acs{mde} is
$2.486\,\mathrm{sd}/\sqrt{n}$ (normal approximation, 80\% power,
one-sided $\alpha=0.05$). This is a planning estimate, not the power of
the Holm-adjusted signed-rank test. The discovery sweep used
\num{disc.nseeds} seeds.}
\label{tab:conf-bounds}
\small
\begin{adjustbox}{max width=\linewidth}
\begin{tabular}{@{}llrrrrrr@{}}
\toprule
Dataset & Arm & Benefit bound & \acs{sd} & \acs{mde}$_{20}$ & \acs{mde}$_{40}$ & \acs{mde}$_{80}$ & \acs{mde}$_{160}$ \\
\midrule
BreastMNIST & Hard & \num{bound.breast.hard.benefit} & \num{mde.breast.hard.sdpct} & \num{mde.breast.hard.n20} & \num{mde.breast.hard.n40} & \num{mde.breast.hard.n80} & \num{mde.breast.hard.n160} \\
 & Soft & \num{bound.breast.soft.benefit} & \num{mde.breast.soft.sdpct} & \num{mde.breast.soft.n20} & \num{mde.breast.soft.n40} & \num{mde.breast.soft.n80} & \num{mde.breast.soft.n160} \\
PneumoniaMNIST & Hard & \num{bound.pneumonia.hard.benefit} & \num{mde.pneumonia.hard.sdpct} & \num{mde.pneumonia.hard.n20} & \num{mde.pneumonia.hard.n40} & \num{mde.pneumonia.hard.n80} & \num{mde.pneumonia.hard.n160} \\
 & Soft & \num{bound.pneumonia.soft.benefit} & \num{mde.pneumonia.soft.sdpct} & \num{mde.pneumonia.soft.n20} & \num{mde.pneumonia.soft.n40} & \num{mde.pneumonia.soft.n80} & \num{mde.pneumonia.soft.n160} \\
\acs{ade} & Hard & \num{bound.ade.hard.benefit} & \num{mde.ade.hard.sdpct} & \num{mde.ade.hard.n20} & \num{mde.ade.hard.n40} & \num{mde.ade.hard.n80} & \num{mde.ade.hard.n160} \\
 & Soft & \num{bound.ade.soft.benefit} & \num{mde.ade.soft.sdpct} & \num{mde.ade.soft.n20} & \num{mde.ade.soft.n40} & \num{mde.ade.soft.n80} & \num{mde.ade.soft.n160} \\
\bottomrule
\end{tabular}
\end{adjustbox}
\end{table}

These aggregate bounds summarize whole learning curves. Figure~\ref{fig:learning-curves}
shows the BreastMNIST contrast across budgets; the validation advantage is
not recovered on the test seeds.

\begin{figure}[!t]
\centering
\includegraphics[width=\linewidth]{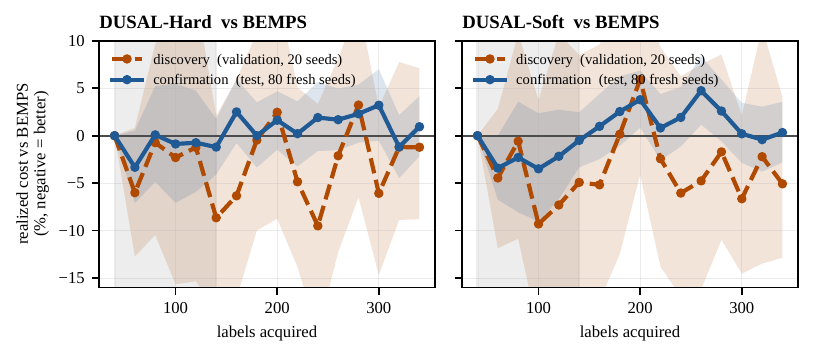}
\caption[Per-budget paired realized-cost difference on BreastMNIST.]{Per-budget paired difference in realized cost on BreastMNIST at
$1.5{:}1$, discovery (validation, \num{disc.nseeds} seeds) against
confirmation (test, \num{conf.npairs} fresh seeds), with paired-bootstrap 95\%
bands; relative effects use the ratio of means, matching the \acs{aulc}
convention. The discovery curve lies below zero across most of the budget;
the confirmation curve is slightly negative early and drifts positive after
about 150 labels, so  no sustained or phase-specific advantage
is visible. The shaded first third is the window later
pre-registered as the $\lambda$ studies' secondary endpoint.}
\label{fig:learning-curves}
\end{figure}

\subsection{Binary confirmation and replication: full results}
\label{app:binary-results}

We first examine which labels the methods acquire. In all
\num{eshare.round0.identical} first-round comparisons the arms score
identical candidate indices, which confirms the matched design. From that common start
the arms diverge: at the selected costs, on average
\num{jac.selected.absent.range} of the labels acquired by \method{} over a run
are absent from the matched \acs{bemps} run (Figure~\ref{fig:primary-chain}A).
The pattern is not specific to the selected costs. Across all
\num{disc.ncells} validation cells the paired-seed mean Jaccard similarity of
the acquired sets lies between \num{jac.min} and \num{jac.max}. For scale, two
independent uniformly random acquisitions of the same size would differ by
$1-b/N$, that is \num{audit.chance.breast}, \num{audit.chance.pneumonia}, and
\num{audit.chance.ade} on the three tasks for budget $b$ and pool size $N$, so
matched \method{} and \acs{bemps} runs remain far more alike than unrelated
runs.

The fractions are measured on the validation cohort. This study has no
utility-free, magnitude-matched perturbation control; the permuted-table
diagnostic in Appendix~\ref{sec:exp-grouped} is a different comparison.
Full-run overlap changes little
on the utility weight: on BreastMNIST it is \num{lam.breast20.l1.jac},
\num{lam.breast20.l4.jac}, and \num{lam.breast20.l8.jac} for
$\lambda=1,4,8$ (Appendix Table~\ref{tab:lambda-diag}), whereas the first
batch keeps changing with $\lambda$ (Appendix Table~\ref{tab:lamfree}). Changing the utility weight alters the first batch, and subsequent histories also differ; what fraction of the
full-run difference reflects decision-relevant selection, rather than
trajectory divergence after any early change, is not identified.

\begin{table}[!t]
\centering

\caption{Fresh-seed confirmation at the validation-selected costs: normalized
realized-cost \acs{aulc} on held-out test splits, mean over
\num{conf.npairs} paired seeds (lower is better). $\Delta$ is \method{} minus
\acs{bemps} with a two-sided marginal paired-bootstrap 95\% \acs{ci}; ``Rel.''
is $\Delta$ over the \acs{bemps} mean, so negative favors \method{}. ``Bound''
expresses the marginal one-sided 95\% benefit limit as a percentage of the
observed baseline. The \acf{mde} is a nominal normal approximation
(Table~\ref{tab:conf-bounds}). Holm-adjusted $p$ values cover all
\num{conf.family} contrasts.
Raw $p$ values and favorable-seed counts are in Appendix
Table~\ref{tab:conf-primary}. No interval excludes zero, so no entry is
highlighted.}
\label{tab:conf-main}
\footnotesize
\begin{adjustbox}{max width=\linewidth}
\begin{tabular}{@{}llccccrrc@{}}
\toprule
Dataset (\acs{fn}:\acs{fp}) & Variant & \acs{bemps}\,$\downarrow$ & \method{}\,$\downarrow$ & $\Delta$ [95\% \acs{ci}] & Rel.\ $\downarrow$ & Bound & \acs{mde} & Holm $p$ \\
\midrule
BreastMNIST ($\num{conf.breast.hard.ratio}{:}1$) & \hardsetting{Hard} & $\num{conf.breast.hard.bemps}$ & $\num{conf.breast.hard.dusal}$ & $\num{conf.breast.hard.delta}\ [\num{conf.breast.hard.cilow},\num{conf.breast.hard.cihigh}]$ & $\num{conf.breast.hard.relchg}$ & \num{bound.breast.hard.benefit} & \num{mde.breast.hard.n80} & $\num{conf.breast.hard.holmp}$ \\
 & \softsetting{Soft} & $\num{conf.breast.soft.bemps}$ & $\num{conf.breast.soft.dusal}$ & $\num{conf.breast.soft.delta}\ [\num{conf.breast.soft.cilow},\num{conf.breast.soft.cihigh}]$ & $\num{conf.breast.soft.relchg}$ & \num{bound.breast.soft.benefit} & \num{mde.breast.soft.n80} & $\num{conf.breast.soft.holmp}$ \\
\addlinespace
PneumoniaMNIST ($\num{conf.pneumonia.hard.ratio}{:}1$) & \hardsetting{Hard} & $\num{conf.pneumonia.hard.bemps}$ & $\num{conf.pneumonia.hard.dusal}$ & $\num{conf.pneumonia.hard.delta}\ [\num{conf.pneumonia.hard.cilow},\num{conf.pneumonia.hard.cihigh}]$ & $\num{conf.pneumonia.hard.relchg}$ & \num{bound.pneumonia.hard.benefit} & \num{mde.pneumonia.hard.n80} & $\num{conf.pneumonia.hard.holmp}$ \\
 & \softsetting{Soft} & $\num{conf.pneumonia.soft.bemps}$ & $\num{conf.pneumonia.soft.dusal}$ & $\num{conf.pneumonia.soft.delta}\ [\num{conf.pneumonia.soft.cilow},\num{conf.pneumonia.soft.cihigh}]$ & $\num{conf.pneumonia.soft.relchg}$ & \num{bound.pneumonia.soft.benefit} & \num{mde.pneumonia.soft.n80} & $\num{conf.pneumonia.soft.holmp}$ \\
\addlinespace
\acs{ade} ($\num{conf.ade.hard.ratio}{:}1$) & \hardsetting{Hard} & $\num{conf.ade.hard.bemps}$ & $\num{conf.ade.hard.dusal}$ & $\num{conf.ade.hard.delta}\ [\num{conf.ade.hard.cilow},\num{conf.ade.hard.cihigh}]$ & $\num{conf.ade.hard.relchg}$ & \num{bound.ade.hard.benefit} & \num{mde.ade.hard.n80} & $\num{conf.ade.hard.holmp}$ \\
 & \softsetting{Soft} & $\num{conf.ade.soft.bemps}$ & $\num{conf.ade.soft.dusal}$ & $\num{conf.ade.soft.delta}\ [\num{conf.ade.soft.cilow},\num{conf.ade.soft.cihigh}]$ & $\num{conf.ade.soft.relchg}$ & \num{bound.ade.soft.benefit} & \num{mde.ade.soft.n80} & $\num{conf.ade.soft.holmp}$ \\
\bottomrule
\end{tabular}
\end{adjustbox}

\end{table}

Do the different selections lower held-out decision cost? Table~\ref{tab:conf-main} reports every prespecified
contrast, and none is supported. The six point estimates lie within
$\num{conf.ade.soft.relchg}$ to $\num{conf.breast.hard.relchg}$ of the
\acs{bemps} mean, four favoring \method{} and two favoring \acs{bemps}, and
all six intervals contain zero. The smallest raw one-sided $p$ value,
\num{conf.minrawp} for \acs{ade} Soft, becomes \num{conf.minholm} after Holm
correction (Figure~\ref{fig:primary-chain}B).

With \num{conf.npairs} paired seeds the nominal \acs{mde} ranges from
\num{mde.pneumonia.hard.n80} to \num{mde.breast.soft.n80}. Using
$\alpha/\num{conf.family}$, the most stringent Holm threshold, increases
these approximations by a factor of about \num{audit.holm.mdefactor}.
The marginal benefit bounds range from \num{bound.pneumonia.soft.benefit}
to \num{bound.breast.soft.benefit} (Table~\ref{tab:conf-bounds}).
They are neither simultaneous bounds nor equivalence tests.
Precision is not the same as assay sensitivity,
however: the confirmation family contains no arm known to beat \acs{bemps} on
these tasks. A replication with two further arms tests whether acquisition
benefits against random sampling are detectable on the same endpoints.

The replication reruns all three arms together with random and entropy
sampling on the same three decision problems, costs, \num{bpc.n} seeds,
endpoint and Holm family (\num{bpc.nruns} runs), with the analysis fixed
before launch (Appendix~\ref{app:binary-replication}). It runs on different
hardware and library versions from the confirmation, and every arm is rerun
rather than only the two new ones, because runs from different environments
do not pair: the same seed, initial labels and random streams give a
different first-round model on the two machines, and pairing across them
would have injected an environment offset larger than the effect under test
and of either sign (Appendix~\ref{app:binary-replication}). The replication
therefore also asks whether the null depends on the environment it was
measured in.

The \acs{bemps}--random control passes on two tasks, but not the third.
On PneumoniaMNIST \acs{bemps} lowers realized-cost \acs{aulc} relative to
random sampling by \num{bpc.pneumonia.pc.rel}\ \num{bpc.pneumonia.pc.ci}
(\num{bpc.pneumonia.pc.fav} seeds favourable, $p\num{bpc.pneumonia.pc.p}$)
and on \acs{ade} by \num{bpc.ade.pc.rel}\ \num{bpc.ade.pc.ci}
($p\num{bpc.ade.pc.p}$), so the prespecified positive control passes on
both. On BreastMNIST it fails: \acs{bemps} and random sampling differ by
\num{bpc.breast.pc.rel}\ \num{bpc.breast.pc.ci}, with
\num{bpc.breast.pc.fav} seeds favorable. The estimate and its interval do not
establish an exactly zero effect. Entropy sampling separates from random
(\num{bpc.breast.entrand.rel}, $p=\num{bpc.breast.entrand.p}$), so the task
admits a detectable acquisition effect, but the \acs{bemps} control remains
unresolved. The BreastMNIST utility contrasts still estimate differences
against \acs{bemps}; they do not establish equivalence or detectable headroom
above that baseline.

The replication also finds no Holm-supported utility benefit among its \num{bpc.family} contrasts
(Appendix Table~\ref{tab:bpc-main}); the point estimates lie between
\num{bpc.pneumonia.hard.rel} and \num{bpc.breast.soft.rel}, and the smallest
raw one-sided $p$ value, \num{bpc.minrawp} for PneumoniaMNIST Hard
(\num{bpc.pneumonia.hard.rel}\ \num{bpc.pneumonia.hard.ci}), becomes
\num{bpc.minholm} after Holm correction. What the passing controls add is a
point of comparison. On PneumoniaMNIST and \acs{ade} the approximate
\acs{mde} for Hard is \num{bpc.pneumonia.mde.hard} and
\num{bpc.ade.mde.hard}, respectively. The measured advantage of
\acs{bemps} over random sampling is \num{bpc.pneumonia.pc.overmde} and
\num{bpc.ade.pc.overmde} times these estimates. The \acs{bemps} means
differ from the original confirmation by \num{bpc.breast.env.relpct},
\num{bpc.pneumonia.env.relpct} and \num{bpc.ade.env.relpct} across the two
environments (Appendix~\ref{app:binary-replication}), so the null is not a
property of one machine.

One further pattern in the replication bears on what a utility term refines.
Plain entropy sampling beats \acs{bemps} on all three tasks (\acs{bemps}
$-$ entropy \num{bpc.breast.bempsent.rel}, \num{bpc.pneumonia.bempsent.rel}
and \num{bpc.ade.bempsent.rel}, all three surviving Holm correction over the
three tasks with largest adjusted $p=\num{bpc.bempsent.holm3max}$), and
\methodhard{} inherits the deficit (\num{bpc.ade.hardent.rel} against
entropy on \acs{ade}, $p\num{bpc.ade.hardent.p}$).
Appendix~\ref{sec:exp-grouped} finds the same ordering on PathMNIST and the
reverse on BloodMNIST, and Appendix~\ref{sec:exp-faithful} shows that the
ordering changes with the posterior, representation, and training pipeline.

\subsection{Binary replication with random and entropy arms}
\label{app:binary-replication}

The replication of Section~\ref{sec:exp-results} reruns the confirmation's
three decision problems, costs and seeds \num{bpc.seeds} with five arms:
random and entropy sampling, \acs{bemps}, \methodhard{} and \methodsoft{}
at $\lambda=1$ (\num{bpc.nruns} runs, commit \texttt{\num{bpc.commit}}).
Its analysis was fixed before launch: a positive control per task
(\acs{bemps} minus random, gate passed when the bootstrap interval's upper
bound is below zero), the six Hard and Soft contrasts against \acs{bemps} as
a Holm family, the \acs{bemps} means against the stored confirmation as a
descriptive environment comparison, and the entropy comparisons as
secondaries. The unit of work was a seed block: all five arms of a seed ran
in one worker on one device, so every paired contrast is formed within a
single environment, and seeds rather than arms were distributed across
machines.

\begin{table}[!t]
\centering
\caption{Binary replication with random and entropy arms: paired relative
difference in normalized realized-cost \acs{aulc} over the comparator mean
(negative favors the first arm) with marginal paired-bootstrap 95\%
\acsp{ci}, $n=\num{bpc.n}$ seeds per task. Family rows show Holm-adjusted
$p$ values; control and secondary rows show raw two-sided $p$ values. The
\acs{bemps} $-$ entropy row is exploratory. \hardsetting{Bold blue} marks an
interval that excludes zero in the favorable direction.}
\label{tab:bpc-main}
\footnotesize
\begin{adjustbox}{max width=\linewidth}
\begin{tabular}{@{}llrcrcrc@{}}
\toprule
 & Contrast & \multicolumn{2}{c}{BreastMNIST} & \multicolumn{2}{c}{PneumoniaMNIST} & \multicolumn{2}{c}{\acs{ade}} \\
\cmidrule(lr){3-4}\cmidrule(lr){5-6}\cmidrule(lr){7-8}
 & & Rel.\ $\downarrow$ [95\% \acs{ci}] & $p$ & Rel.\ $\downarrow$ [95\% \acs{ci}] & $p$ & Rel.\ $\downarrow$ [95\% \acs{ci}] & $p$ \\
\midrule
\multirow{2}{*}{Controls}
 & \acs{bemps} $-$ random & $\num{bpc.breast.pc.rel}\ \num{bpc.breast.pc.ci}$ & $\num{bpc.breast.pc.p}$ & $\favdelta{\num{bpc.pneumonia.pc.rel}}\ \num{bpc.pneumonia.pc.ci}$ & $\num{bpc.pneumonia.pc.p}$ & $\favdelta{\num{bpc.ade.pc.rel}}\ \num{bpc.ade.pc.ci}$ & $\num{bpc.ade.pc.p}$ \\
 & entropy $-$ random & $\num{bpc.breast.entrand.rel}\ \num{bpc.breast.entrand.ci}$ & $\num{bpc.breast.entrand.p}$ & $\favdelta{\num{bpc.pneumonia.entrand.rel}}\ \num{bpc.pneumonia.entrand.ci}$ & $\num{bpc.pneumonia.entrand.p}$ & $\favdelta{\num{bpc.ade.entrand.rel}}\ \num{bpc.ade.entrand.ci}$ & $\num{bpc.ade.entrand.p}$ \\
\addlinespace
\multirow{2}{*}{\makecell[l]{Holm\\family}}
 & \hardsetting{Hard} $-$ \acs{bemps} & $\num{bpc.breast.hard.rel}\ \num{bpc.breast.hard.ci}$ & $\num{bpc.breast.hard.holmp}$ & $\num{bpc.pneumonia.hard.rel}\ \num{bpc.pneumonia.hard.ci}$ & $\num{bpc.pneumonia.hard.holmp}$ & $\num{bpc.ade.hard.rel}\ \num{bpc.ade.hard.ci}$ & $\num{bpc.ade.hard.holmp}$ \\
 & \softsetting{Soft} $-$ \acs{bemps} & $\num{bpc.breast.soft.rel}\ \num{bpc.breast.soft.ci}$ & $\num{bpc.breast.soft.holmp}$ & $\num{bpc.pneumonia.soft.rel}\ \num{bpc.pneumonia.soft.ci}$ & $\num{bpc.pneumonia.soft.holmp}$ & $\num{bpc.ade.soft.rel}\ \num{bpc.ade.soft.ci}$ & $\num{bpc.ade.soft.holmp}$ \\
\addlinespace
\multirow{2}{*}{Secondary}
 & \hardsetting{Hard} $-$ entropy & $\num{bpc.breast.hardent.rel}\ \num{bpc.breast.hardent.ci}$ & $\num{bpc.breast.hardent.p}$ & $\num{bpc.pneumonia.hardent.rel}\ \num{bpc.pneumonia.hardent.ci}$ & $\num{bpc.pneumonia.hardent.p}$ & $\num{bpc.ade.hardent.rel}\ \num{bpc.ade.hardent.ci}$ & $\num{bpc.ade.hardent.p}$ \\
 & \acs{bemps} $-$ entropy & $\num{bpc.breast.bempsent.rel}\ \num{bpc.breast.bempsent.ci}$ & $\num{bpc.breast.bempsent.p}$ & $\num{bpc.pneumonia.bempsent.rel}\ \num{bpc.pneumonia.bempsent.ci}$ & $\num{bpc.pneumonia.bempsent.p}$ & $\num{bpc.ade.bempsent.rel}\ \num{bpc.ade.bempsent.ci}$ & $\num{bpc.ade.bempsent.p}$ \\
\bottomrule
\end{tabular}
\end{adjustbox}
\end{table}

At this seed count, the approximate \acs{mde} values for BreastMNIST,
PneumoniaMNIST and \acs{ade} are \num{bpc.breast.mde.hard},
\num{bpc.pneumonia.mde.hard} and \num{bpc.ade.mde.hard} for Hard
(\num{bpc.breast.mde.soft}, \num{bpc.pneumonia.mde.soft} and
\num{bpc.ade.mde.soft} for Soft). These estimates describe sensitivity,
not a cutoff below which effects cannot be detected.

Every arm was rerun, rather than only the two new ones, because runs from
different environments do not pair. The replication ran on different
hardware and library versions from the stored confirmation, and under the
same seed, initial labels and random streams the first-round model differs
between the two. The paired correlation of \methodhard{} with \acs{bemps}
falls from \num{bpc.breast.xenv.rhowithin} within one environment to
\num{bpc.breast.xenv.rhocross} across the two on BreastMNIST
(\num{bpc.pneumonia.xenv.rhowithin} to \num{bpc.pneumonia.xenv.rhocross} on
PneumoniaMNIST, \num{bpc.ade.xenv.rhowithin} to \num{bpc.ade.xenv.rhocross}
on \acs{ade}), inflating the \acs{mde} by \num{bpc.breast.xenv.inflation},
\num{bpc.pneumonia.xenv.inflation} and \num{bpc.ade.xenv.inflation} times;
and the environment shifts the \acs{bemps} mean by
\num{bpc.breast.xenv.offset}, \num{bpc.pneumonia.xenv.offset} and
\num{bpc.ade.xenv.offset}, which on two of the three tasks exceeds the
effect under test. Pairing the new \methodhard{} runs against the stored
\acs{bemps} runs would have reported \num{bpc.breast.xenv.wrong},
\num{bpc.pneumonia.xenv.wrong} and \num{bpc.ade.xenv.wrong} in place of the
within-environment \num{bpc.breast.xenv.correct},
\num{bpc.pneumonia.xenv.correct} and \num{bpc.ade.xenv.correct}, reversing
the sign on BreastMNIST and \acs{ade}; the offset is systematic, so more
seeds would not remove it. The aggregate \acs{bemps} means nevertheless
agree across environments (\num{bpc.breast.env.fleet} against
\num{bpc.breast.env.stored} on BreastMNIST, \num{bpc.pneumonia.env.fleet}
against \num{bpc.pneumonia.env.stored} on PneumoniaMNIST and
\num{bpc.ade.env.fleet} against \num{bpc.ade.env.stored} on \acs{ade}), which
is the sense in which the null does not depend on the machine.

\subsection{Grouped-action confirmation with acquisition controls}
\label{sec:exp-grouped}

This study evaluates multiclass outcomes mapped to fewer deployment actions. BloodMNIST has eight classes and PathMNIST nine, each mapped to two actions with $\Ldec=\num{ga.blood.ldec}$. A proposed three-action DermaMNIST condition was excluded by the pilot gate. Six arms share the seed, initial labels, training rules, ensemble construction, and reference cohort: random, entropy, \acs{bemps}, Hard, Soft, and Hard acquiring under a permuted cost table. Evaluation always uses the true table.

The wrong-table arm permutes outcome columns. On BloodMNIST it moves the penalty for auto-accepting an immature granulocyte onto neutrophils and the erythroblast penalty onto monocytes; on PathMNIST it moves the tumour penalty onto mucus and the stroma penalty onto smooth muscle. Column permutation preserves the multiset of columns and, on the full simplex, the effective-action structure and decision scale. It need not preserve utility-score magnitudes on the observed predictive distributions. The comparison is a specification diagnostic motivated by negative-control reasoning \citep{LipsitchEtAl2010} and randomization-based sensitivity checks \citep{AdebayoEtAl2018}, not an identification result establishing a unique causal mechanism.

The available study summaries specify the decision scales and the column
changes above, but not every entry of the original $2\times 8$ and
$2\times 9$ tables. Neither the scale nor these changes uniquely determine
the costs. Exact replication of the grouped-action comparisons requires
the original numerical tables and class ordering.

An outcome-blind pilot selected the smallest $\lambda\in\{1,2,4,8\}$ whose mean first-batch Jaccard overlap with \acs{bemps} was at most \num{ga.pilot.threshold}. BloodMNIST and PathMNIST entered at $\lambda=\num{ga.lam}$; DermaMNIST was \num{ga.derma.status} at overlap \num{ga.pilot.derma.jaccard}. The two excluded contrasts remain in the planned family of \num{ga.family} but are not empirical null observations. Confirmation used \num{ga.blood.n} and \num{ga.path.n} fresh seeds, respectively, with the primary endpoint and inference procedure of Section~\ref{sec:exp-protocol}.

\paragraph{Decision-cost comparisons.}
\acs{bemps} improves on random by \num{ga.blood.pc.rel}\ \num{ga.blood.pc.ci} on BloodMNIST (\num{ga.blood.pc.fav} favorable seeds, $p\num{ga.blood.pc.p}$) and \num{ga.path.pc.rel}\ \num{ga.path.pc.ci} on PathMNIST ($p=\num{ga.path.pc.p}$). None of the four evaluated Hard/Soft contrasts passes the planned Holm correction; the smallest adjusted value is \num{ga.minholm}. Their estimates span \num{ga.blood.hard.rel} to \num{ga.blood.soft.rel}. The controls detect acquisition benefits; they establish neither a zero utility effect nor scope for improvement over \acs{bemps}.

The permuted-table estimates against \acs{bemps} are \num{ga.blood.perm.rel} ($p=\num{ga.blood.perm.p}$) and \num{ga.path.perm.rel} ($p=\num{ga.path.perm.p}$). Hard's whole-run Jaccard overlap with \acs{bemps} is \num{ga.blood.hard.jacfull} and \num{ga.path.hard.jacfull}; the corresponding wrong-table values are \num{ga.blood.permuted.jacfull} and \num{ga.path.permuted.jacfull}. Similar overlap summaries do not establish identical rankings, acquired examples, or mechanisms. They show that acquisition divergence alone cannot demonstrate useful alignment with the true decision problem.

\paragraph{Batch agreement and score activity.}
BloodMNIST scores all \num{ga.blood.overlap.ncand} candidates. Hard and \acs{bemps} share a median \num{ga.blood.overlap.r0med} of \num{ga.blood.batch.size} first-batch items (range \num{ga.blood.overlap.r0min}--\num{ga.blood.overlap.r0max}); Hard and the wrong-table arm share \num{ga.blood.overlap.permr0}. After retraining on labeled sets differing by at most \num{ga.blood.overlap.maxdiff} items in 210, second-batch Hard--\acs{bemps} overlap is \num{ga.blood.overlap.r1med} (range \num{ga.blood.overlap.r1min}--\num{ga.blood.overlap.r1max}; chance \num{ga.blood.overlap.chance}), and Hard--wrong-table overlap is \num{ga.blood.overlap.permr1}. These comparisons concern different policies with different updated training sets. They do not directly measure agreement between a hypothetical update and the subsequent refit on the same data, nor show that acquisition stops influencing later rounds.

The Hard utility term is active for \num{ga.blood.evsi.act.first} of candidates initially and \num{ga.blood.evsi.act.last} in the last round. Its reported score shares are \num{ga.blood.hard.evsishare} and \num{ga.path.hard.evsishare} on BloodMNIST and PathMNIST. Nevertheless, the fractions of acquired items whose two most probable classes belong to the same action group are close: Hard/\acs{bemps}/wrong-table shares are \num{ga.blood.within.hard}/\num{ga.blood.within.bemps}/\num{ga.blood.within.permuted} on BloodMNIST and \num{ga.path.within.hard}/\num{ga.path.within.bemps}/\num{ga.path.within.permuted} on PathMNIST. This statistic captures only one aspect of decision-relevant acquisition.

\paragraph{Secondary endpoints and baselines.}
Across \num{ga.scan.n_tests} Hard/Soft contrasts on \num{ga.scan.n_endpoints} secondary endpoints, \num{ga.scan.holm_survivors} survive Holm correction (Table~\ref{tab:ga-scan}). The most expensive error is \num{ga.blood.scan.worstcellrate.hard.rel} rarer for BloodMNIST Hard ($p=\num{ga.blood.scan.worstcellrate.hard.p}$) and \num{ga.path.scan.worstcellrate.soft.rel} rarer for PathMNIST Soft ($p=\num{ga.path.scan.worstcellrate.soft.p}$), without resolved improvements. Nominal $p<0.05$ counts are \num{ga.scan.uncorrected.hard}, \num{ga.scan.uncorrected.soft}, and \num{ga.scan.uncorrected.permuted} for Hard, Soft, and the wrong table. These exploratory counts illustrate multiplicity and do not identify beneficial mechanisms.

Entropy improves on random by \num{ga.path.entrand.rel}\ \num{ga.path.entrand.ci} on PathMNIST. Hard is \num{ga.path.hardent.rel}\ \num{ga.path.hardent.ci} worse than entropy there ($p=\num{ga.path.hardent.p}$), but \num{ga.blood.hardent.rel} better on BloodMNIST ($p\num{ga.blood.hardent.p}$). Thus baseline ordering depends on the evaluated task and pipeline. The Laplace comparison below changes the learning pipeline as well as the posterior approximation.

\begin{figure}[!t]
\centering

\includegraphics[width=\linewidth]{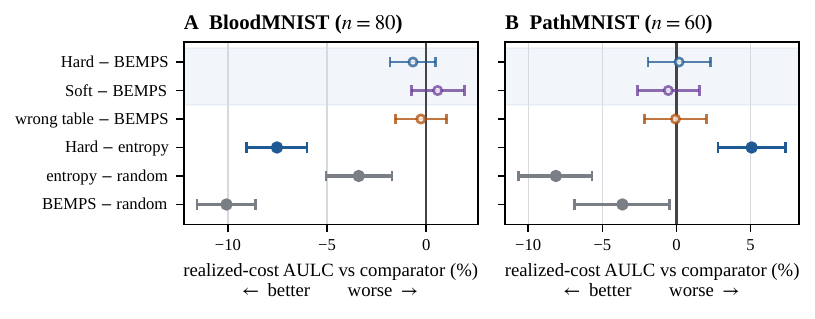}
\caption{Evaluated contrasts in grouped-action confirmation, as a
paired relative difference in realized-cost \acs{aulc} with a marginal
paired-bootstrap 95\% \acs{ci}. Filled markers denote an interval that excludes
zero. The shaded band is the Holm family of Table~\ref{tab:ga-main}; the rows
below it are the controls and the entropy comparisons, ``wrong table'' being
\methodhard{} run with the tumour and immature-granulocyte penalties moved onto
mucus and neutrophils. On the same seeds the design detects a
\num{ga.blood.pc.rel} advantage of \acs{bemps} over random sampling and a
\num{ga.blood.hardent.rel} advantage of Hard over entropy, but no Hard/Soft
advantage over matched \acs{bemps} passes Holm correction.}
\label{fig:ga-forest}

\end{figure}

\begin{table}[!t]
\centering

\caption{Multi-action confirmation: normalized realized-cost \acs{aulc} on
held-out test splits at $\lambda=\num{ga.lam}$, mean over paired fresh seeds
(lower is better). The top block is the prespecified positive control and the
wrong-table control, which acquires under a cost table that penalizes
auto-accepting a neutrophil instead of an immature granulocyte (BloodMNIST)
and leaving mucus unflagged instead of tumour (PathMNIST); the middle block is
the Holm family of Appendix~\ref{sec:exp-grouped}. ``Rel.'' is the paired difference over the
comparator mean, so negative favors the first arm, and brackets are marginal
paired-bootstrap 95\% \acsp{ci}. \hardsetting{Bold blue} marks an interval that
excludes zero in the favorable direction and \adversedelta{orange} one that
excludes zero adversely; plain entries are unresolved. DermaMNIST was dropped by
the outcome-blind delivery rule and its two contrasts count as unsupported.}
\label{tab:ga-main}
\footnotesize
\begin{adjustbox}{max width=\linewidth}
\begin{tabular}{@{}llrcrc@{}}
\toprule
 & Contrast & \multicolumn{2}{c}{BloodMNIST ($n=\num{ga.blood.n}$)} & \multicolumn{2}{c}{PathMNIST ($n=\num{ga.path.n}$)} \\
\cmidrule(lr){3-4}\cmidrule(lr){5-6}
 & & Rel.\ $\downarrow$ [95\% \acs{ci}] & $p$ & Rel.\ $\downarrow$ [95\% \acs{ci}] & $p$ \\
\midrule
\multirow{2}{*}{Controls}
 & \acs{bemps} $-$ random & $\favdelta{\num{ga.blood.pc.rel}}\ \num{ga.blood.pc.ci}$ & $\num{ga.blood.pc.p}$ & $\favdelta{\num{ga.path.pc.rel}}\ \num{ga.path.pc.ci}$ & $\num{ga.path.pc.p}$ \\
 & wrong table $-$ \acs{bemps} & $\num{ga.blood.perm.rel}\ \num{ga.blood.perm.ci}$ & $\num{ga.blood.perm.p}$ & $\num{ga.path.perm.rel}\ \num{ga.path.perm.ci}$ & $\num{ga.path.perm.p}$ \\
\addlinespace
\multirow{2}{*}{\makecell[l]{Holm\\family}}
 & \hardsetting{Hard} $-$ \acs{bemps} & $\num{ga.blood.hard.rel}\ \num{ga.blood.hard.ci}$ & $\num{ga.blood.hard.holmp}$ & $\num{ga.path.hard.rel}\ \num{ga.path.hard.ci}$ & $\num{ga.path.hard.holmp}$ \\
 & \softsetting{Soft} $-$ \acs{bemps} & $\num{ga.blood.soft.rel}\ \num{ga.blood.soft.ci}$ & $\num{ga.blood.soft.holmp}$ & $\num{ga.path.soft.rel}\ \num{ga.path.soft.ci}$ & $\num{ga.path.soft.holmp}$ \\
\addlinespace
\multirow{2}{*}{Secondary}
 & entropy $-$ random & $\favdelta{\num{ga.blood.entrand.rel}}\ \num{ga.blood.entrand.ci}$ & $\num{ga.blood.entrand.p}$ & $\favdelta{\num{ga.path.entrand.rel}}\ \num{ga.path.entrand.ci}$ & $\num{ga.path.entrand.p}$ \\
 & \hardsetting{Hard} $-$ entropy & $\favdelta{\num{ga.blood.hardent.rel}}\ \num{ga.blood.hardent.ci}$ & $\num{ga.blood.hardent.p}$ & $\adversedelta{\num{ga.path.hardent.rel}}\ \num{ga.path.hardent.ci}$ & $\num{ga.path.hardent.p}$ \\
\bottomrule
\end{tabular}
\end{adjustbox}

\end{table}

\begin{figure}[!t]
\centering

\includegraphics[width=\linewidth]{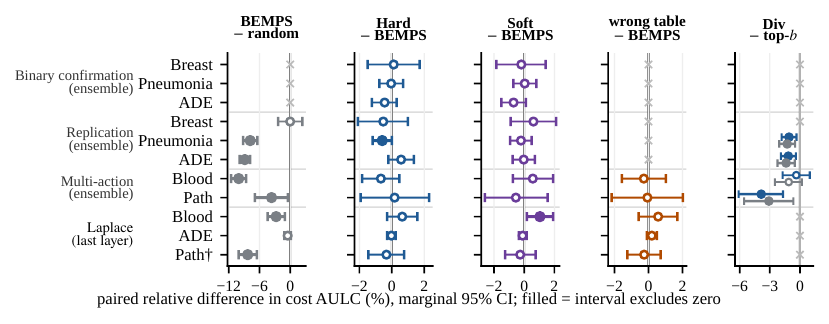}
\caption{Contrasts and controls from Tables~\ref{tab:families}
and~\ref{tab:batch-comparisons}, including the
batch-rule comparisons paired with stored top-$b$ runs. Filled: interval
excludes zero; cross: arm not run; $\dagger$: exploratory. In the final panel,
the upper blue marker denotes Div applied to Hard and the lower grey marker
Div applied to \acs{bemps}. Their similar gains support the contribution of
batch diversity without utility augmentation. No confirmatory Hard/Soft benefit over \acs{bemps} passes
Holm correction. Intervals are marginal, not equivalence bounds; wrong-table
arms diagnose utility specification.}
\label{fig:families-forest}

\end{figure}

\begin{figure}[!t]
\centering

\includegraphics[width=\linewidth]{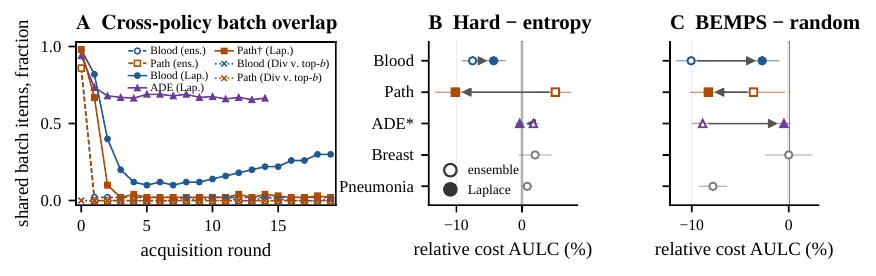}
\caption{\textbf{(A)} Items shared by two batches per round, median over
seeds, as a fraction of the batch. \methodhard{} against \acs{bemps}: under the
ensemble (hollow, dashed) agreement drops after the first batch; under the
Laplace pipeline (filled, solid) agreement is higher; colour and shape
identify the task. On both ensemble tasks, \methoddiv{} and Hard top-$b$
(dotted, crosses) have zero median overlap at every round, unlike the high
initial overlap between Hard and \acs{bemps}
(Section~\ref{sec:exp-why}). \textbf{(B, C)} Base-rule
ordering under two learning pipelines on the same tasks, seeds and costs (95\%
\acsp{ci}; arrows from ensemble to Laplace); asterisk: replication on different
seeds; $\dagger$: exploratory condition.}
\label{fig:mechanism}

\end{figure}

\subsection{Laplace-posterior confirmation}
\label{sec:exp-faithful}

This study changes the retrained ensemble to a Laplace last-layer posterior on frozen features, with five draws used for finite posterior reweighting. It retains the grouped-action decision problems, costs and $\lambda=\num{ga.lam}$, the binary \acs{ade} problem, and the six acquisition arms. Feature extraction, dimensionality reduction, and the fitted model also change; the comparison does not isolate posterior approximation alone. Appendix~\ref{app:faithful} gives the pipeline, seeds, and predeclared gate (\num{fa.nruns} runs).

The outcome-blind pilot uses second-round overlap between the Hard and \acs{bemps} batches as an operational agreement gate. Thresholds are \num{fa.pilot.threshold} of \num{fa.blood.batch} items for the image tasks and \num{fa.pilot.ade.threshold} of \num{fa.ade.batch} for \acs{ade}. BloodMNIST and \acs{ade} pass at \num{fa.pilot.blood.r1} and \num{fa.pilot.ade.r1}; PathMNIST reaches \num{fa.pilot.path.r1} and is excluded from confirmation but evaluated separately as exploratory. Its two planned contrasts count as unsupported, not as completed confirmatory tests. Passing this gate establishes cross-method batch agreement, not fidelity of hypothetical updates to actual refits or exact Bayesian updating.

On the confirmatory seeds, second-batch Hard--\acs{bemps} overlap is \num{fa.blood.overlap.hb.r1.med} of \num{fa.blood.batch} on BloodMNIST (range \num{fa.blood.overlap.hb.r1.min}--\num{fa.blood.overlap.hb.r1.max}) and \num{fa.ade.overlap.hb.r1.med} of \num{fa.ade.batch} on \acs{ade}. Sixth-round values are \num{fa.blood.overlap.hb.r5.med} and \num{fa.ade.overlap.hb.r5.med}. Agreement can therefore change substantially over a run even after the initial gate passes.

\paragraph{Decision cost.}
The planned family has \num{fa.supported}/\num{fa.family} supported contrasts;
the smallest adjusted $p$ among the evaluated confirmatory contrasts is
\num{fa.minholm}. The grouped-action and binary-replication families have
\num{ga.supported}/\num{ga.family} and \num{bpc.supported}/\num{bpc.family}
supported contrasts, respectively. Planned but excluded contrasts are included
in these denominators, not treated as completed tests.

BloodMNIST resolves a \acs{bemps} advantage over random sampling of \num{fa.blood.pc.rel}\ \num{fa.blood.pc.ci} ($p=\num{fa.blood.pc.p}$). Hard is \num{fa.blood.hard.rel}\ \num{fa.blood.hard.ci} relative to \acs{bemps}, and Soft is \num{fa.blood.soft.rel}\ \num{fa.blood.soft.ci}. Soft's marginal interval excludes zero adversely, but the reported primary tests are one-sided tests of benefit, not multiplicity-adjusted tests of harm. The \acs{ade} control is unresolved (\num{fa.ade.pc.rel}\ \num{fa.ade.pc.ci}, $p=\num{fa.ade.pc.p}$); Hard and Soft estimates are \num{fa.ade.hard.rel} and \num{fa.ade.soft.rel}. None of the evaluated confirmatory contrasts passes Holm correction. Exploratory PathMNIST resolves the random control at \num{fa.path.pc.rel}, with unresolved Hard and Soft estimates of \num{fa.path.hard.rel} and \num{fa.path.soft.rel}.

The wrong-table estimates against \acs{bemps} are \num{fa.blood.perm.rel}, \num{fa.ade.perm.rel}, and \num{fa.path.perm.rel}; Hard against the wrong table is \num{fa.blood.hardperm.rel}, \num{fa.ade.hardperm.rel}, and \num{fa.path.hardperm.rel}. BloodMNIST second-batch Hard--wrong-table overlap is \num{fa.blood.overlap.hp.r1.med}, close to Hard--\acs{bemps}. Together with the acquired-composition summaries in Appendix~\ref{app:faithful}, these results do not establish useful alignment with the true table, but neither do they prove that decision content is unused.

\paragraph{Pipeline dependence.}
On PathMNIST, Hard's relative cost against entropy changes from \num{fa.x.path.hardent.ens} under the ensemble to \num{fa.x.path.hardent.lap} under Laplace, a \num{fa.x.path.hardent.swing}-point change. BloodMNIST retains its favorable sign (\num{fa.x.blood.hardent.ens} versus \num{fa.x.blood.hardent.lap}). The \acs{bemps}--random contrasts change from \num{fa.x.blood.pc.ens} to \num{fa.x.blood.pc.lap} on BloodMNIST and from \num{fa.x.path.pc.ens} to \num{fa.x.path.pc.lap} on PathMNIST; the \acs{ade} comparison changes from \num{fa.x.ade.pc.ens} to \num{fa.x.ade.pc.lap} on different seeds. These observations establish sensitivity to the evaluated learning pipeline, not a unique causal role for posterior fidelity. BloodMNIST simultaneously passes the agreement gate and shows an acquisition benefit over random, while neither utility variant establishes an additional benefit.

\begin{figure}[!t]
\centering

\includegraphics[width=\linewidth]{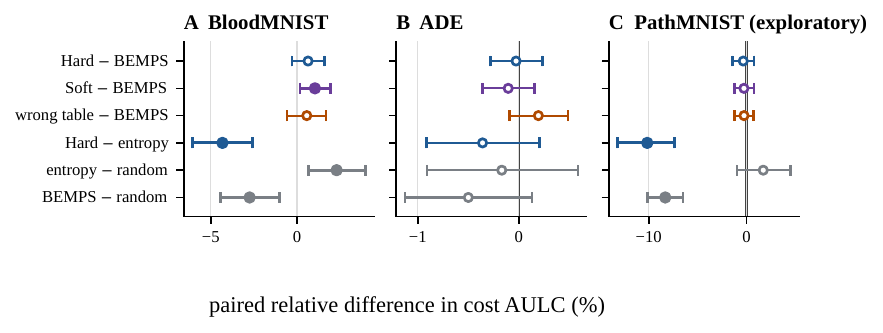}
\caption{Evaluated contrasts of the Laplace-posterior study, in
the format of Figure~\ref{fig:ga-forest}: paired relative difference in
realized-cost \acs{aulc} with a marginal paired-bootstrap 95\% \acs{ci},
filled markers marking an interval that excludes zero. Panels A and B are
the Holm family; panel C is the exploratory PathMNIST condition that failed
the agreement gate and is never pooled. The BloodMNIST design detects the positive control and a
\num{fa.blood.hardent.rel} advantage of Hard over entropy, and Soft is
above \acs{bemps} with a marginal interval excluding zero, not a Holm-adjusted
test of harm. On PathMNIST the sign of the
Hard--entropy comparison is the reverse of Figure~\ref{fig:ga-forest}B on the
same seeds.}
\label{fig:fa-forest}

\end{figure}

\begin{table}[!t]
\centering

\caption{Laplace-posterior confirmation: normalized realized-cost \acs{aulc}
on held-out test splits under a Laplace last-layer posterior, mean over
paired fresh seeds (lower is better), in the format of
Table~\ref{tab:ga-main}. BloodMNIST and \acs{ade} form the Holm family;
PathMNIST failed the outcome-blind agreement gate, is exploratory, and
shows raw $p$ values. ``Rel.'' is the paired difference over the comparator
mean, so negative favors the first arm; brackets are marginal
paired-bootstrap 95\% \acsp{ci}. \hardsetting{Bold blue} marks an interval
excluding zero favorably; \adversedelta{orange} marks adverse exclusion.}
\label{tab:fa-main}
\footnotesize
\begin{adjustbox}{max width=\linewidth}
\begin{tabular}{@{}llrcrcrc@{}}
\toprule
 & Contrast & \multicolumn{2}{c}{BloodMNIST ($n=\num{fa.blood.n}$)} & \multicolumn{2}{c}{\acs{ade} ($n=\num{fa.ade.n}$)} & \multicolumn{2}{c}{PathMNIST, exploratory ($n=\num{fa.path.n}$)} \\
\cmidrule(lr){3-4}\cmidrule(lr){5-6}\cmidrule(lr){7-8}
 & & Rel.\ $\downarrow$ [95\% \acs{ci}] & $p$ & Rel.\ $\downarrow$ [95\% \acs{ci}] & $p$ & Rel.\ $\downarrow$ [95\% \acs{ci}] & raw $p$ \\
\midrule
\multirow{2}{*}{Controls}
 & \acs{bemps} $-$ random & $\favdelta{\num{fa.blood.pc.rel}}\ \num{fa.blood.pc.ci}$ & $\num{fa.blood.pc.p}$ & $\num{fa.ade.pc.rel}\ \num{fa.ade.pc.ci}$ & $\num{fa.ade.pc.p}$ & $\favdelta{\num{fa.path.pc.rel}}\ \num{fa.path.pc.ci}$ & $\num{fa.path.pc.p}$ \\
 & wrong table $-$ \acs{bemps} & $\num{fa.blood.perm.rel}\ \num{fa.blood.perm.ci}$ & $\num{fa.blood.perm.p}$ & $\num{fa.ade.perm.rel}\ \num{fa.ade.perm.ci}$ & $\num{fa.ade.perm.p}$ & $\num{fa.path.perm.rel}\ \num{fa.path.perm.ci}$ & $\num{fa.path.perm.p}$ \\
\addlinespace
\multirow{2}{*}{\makecell[l]{Holm\\family}}
 & \hardsetting{Hard} $-$ \acs{bemps} & $\num{fa.blood.hard.rel}\ \num{fa.blood.hard.ci}$ & $\num{fa.blood.hard.holmp}$ & $\num{fa.ade.hard.rel}\ \num{fa.ade.hard.ci}$ & $\num{fa.ade.hard.holmp}$ & $\num{fa.path.hard.rel}\ \num{fa.path.hard.ci}$ & $\num{fa.path.hard.rawp}$ \\
 & \softsetting{Soft} $-$ \acs{bemps} & $\adversedelta{\num{fa.blood.soft.rel}}\ \num{fa.blood.soft.ci}$ & $\num{fa.blood.soft.holmp}$ & $\num{fa.ade.soft.rel}\ \num{fa.ade.soft.ci}$ & $\num{fa.ade.soft.holmp}$ & $\num{fa.path.soft.rel}\ \num{fa.path.soft.ci}$ & $\num{fa.path.soft.rawp}$ \\
\addlinespace
\multirow{2}{*}{Secondary}
 & entropy $-$ random & $\adversedelta{\num{fa.blood.entrand.rel}}\ \num{fa.blood.entrand.ci}$ & $\num{fa.blood.entrand.p}$ & $\num{fa.ade.entrand.rel}\ \num{fa.ade.entrand.ci}$ & $\num{fa.ade.entrand.p}$ & $\num{fa.path.entrand.rel}\ \num{fa.path.entrand.ci}$ & $\num{fa.path.entrand.p}$ \\
 & \hardsetting{Hard} $-$ entropy & $\favdelta{\num{fa.blood.hardent.rel}}\ \num{fa.blood.hardent.ci}$ & $\num{fa.blood.hardent.p}$ & $\num{fa.ade.hardent.rel}\ \num{fa.ade.hardent.ci}$ & $\num{fa.ade.hardent.p}$ & $\favdelta{\num{fa.path.hardent.rel}}\ \num{fa.path.hardent.ci}$ & $\num{fa.path.hardent.p}$ \\
\bottomrule
\end{tabular}
\end{adjustbox}

\end{table}

\subsection{Laplace posterior and cross-method agreement gate}
\label{app:faithful}

The posterior of Section~\ref{sec:exp-faithful} is a Laplace approximation
over the weights of a multinomial logistic last layer on frozen features:
ImageNet ResNet-18 penultimate features for the image tasks and PubMedBERT
embeddings for \acs{ade}, standardized and projected to 32 principal
components plus a bias. The layer is fit to its maximum-a-posteriori weights
by Newton's method under a Gaussian prior of unit precision, and $K=5$
posterior members are drawn from the Gaussian centred at that fit with the
inverse Hessian as covariance, using common random numbers per member seed so
that a hypothetical update reweights a fixed draw rather than resampling it.
No network is retrained. Decision problems, costs, $\lambda$, endpoint,
family, test and Holm control are those of Sections~\ref{sec:exp-grouped}
and~\ref{sec:exp-results} (\acs{ade} at the replication's $1.5{:}1$ cost and
$\lambda=1$); seeds are \num{fa.seeds} for BloodMNIST and \acs{ade} and
\num{fa.path.seeds} for PathMNIST (\num{fa.nruns} runs, commit
\texttt{\num{fa.commit}}). The protocol, including the gate below and the
status of PathMNIST, was frozen before any confirmatory run.

The gate measures agreement between methods, not update fidelity.
On pilot seeds \num{fa.pilot.seeds} with two acquisition rounds, a task
entered the family only if the median second-round overlap between the
\methodhard{} and \acs{bemps} batches reached \num{fa.pilot.threshold} of
\num{fa.blood.batch} (\num{fa.pilot.ade.threshold} of \num{fa.ade.batch} on
\acs{ade}). BloodMNIST gave \num{fa.pilot.blood.r1} and \acs{ade}
\num{fa.pilot.ade.r1} and entered; PathMNIST gave \num{fa.pilot.path.r1} and
was dropped, its two contrasts counting as unsupported in the family of
\num{fa.family}. Before any confirmatory outcome was read, PathMNIST was
nevertheless scheduled in full as an exploratory intermediate-persistence
condition, to be reported in its own block and never pooled; that is its
status in Table~\ref{tab:fa-main} and Figure~\ref{fig:fa-forest}. Table~\ref{tab:fa-persistence} reports the resulting batch overlaps.
BloodMNIST
and \acs{ade} ran on one machine; the PathMNIST seed blocks were distributed
over four, each seed's six arms on one of them.

\begin{table}[!t]
\centering
\caption{Cross-method batch agreement under the Laplace last-layer
posterior: items shared between the batches two arms select in the same
round, as median [min, max] over seeds, out of a batch of
\num{fa.blood.batch} (\num{fa.ade.batch} on \acs{ade}). Round 0 is the
common first batch; from round 1 onward each arm scores candidates with its
own updated posterior. Under the retrained ensemble the corresponding
BloodMNIST round-1 median was \num{ga.blood.overlap.r1med}.}
\label{tab:fa-persistence}
\footnotesize
\begin{adjustbox}{max width=\linewidth}
\begin{tabular}{@{}lccc|ccc|ccc@{}}
\toprule
 & \multicolumn{3}{c|}{BloodMNIST} & \multicolumn{3}{c|}{\acs{ade}} & \multicolumn{3}{c}{PathMNIST (exploratory)} \\
Arms & round 0 & round 1 & round 5 & round 0 & round 1 & round 5 & round 0 & round 1 & round 5 \\
\midrule
Hard, \acs{bemps} & \num{fa.blood.overlap.hb.r0.med} [\num{fa.blood.overlap.hb.r0.min}, \num{fa.blood.overlap.hb.r0.max}] & \num{fa.blood.overlap.hb.r1.med} [\num{fa.blood.overlap.hb.r1.min}, \num{fa.blood.overlap.hb.r1.max}] & \num{fa.blood.overlap.hb.r5.med} [\num{fa.blood.overlap.hb.r5.min}, \num{fa.blood.overlap.hb.r5.max}] & \num{fa.ade.overlap.hb.r0.med} [\num{fa.ade.overlap.hb.r0.min}, \num{fa.ade.overlap.hb.r0.max}] & \num{fa.ade.overlap.hb.r1.med} [\num{fa.ade.overlap.hb.r1.min}, \num{fa.ade.overlap.hb.r1.max}] & \num{fa.ade.overlap.hb.r5.med} [\num{fa.ade.overlap.hb.r5.min}, \num{fa.ade.overlap.hb.r5.max}] & \num{fa.path.overlap.hb.r0.med} [\num{fa.path.overlap.hb.r0.min}, \num{fa.path.overlap.hb.r0.max}] & \num{fa.path.overlap.hb.r1.med} [\num{fa.path.overlap.hb.r1.min}, \num{fa.path.overlap.hb.r1.max}] & \num{fa.path.overlap.hb.r5.med} [\num{fa.path.overlap.hb.r5.min}, \num{fa.path.overlap.hb.r5.max}] \\
Hard, wrong table & \num{fa.blood.overlap.hp.r0.med} [\num{fa.blood.overlap.hp.r0.min}, \num{fa.blood.overlap.hp.r0.max}] & \num{fa.blood.overlap.hp.r1.med} [\num{fa.blood.overlap.hp.r1.min}, \num{fa.blood.overlap.hp.r1.max}] & \num{fa.blood.overlap.hp.r5.med} [\num{fa.blood.overlap.hp.r5.min}, \num{fa.blood.overlap.hp.r5.max}] & \num{fa.ade.overlap.hp.r0.med} [\num{fa.ade.overlap.hp.r0.min}, \num{fa.ade.overlap.hp.r0.max}] & \num{fa.ade.overlap.hp.r1.med} [\num{fa.ade.overlap.hp.r1.min}, \num{fa.ade.overlap.hp.r1.max}] & \num{fa.ade.overlap.hp.r5.med} [\num{fa.ade.overlap.hp.r5.min}, \num{fa.ade.overlap.hp.r5.max}] & \num{fa.path.overlap.hp.r0.med} [\num{fa.path.overlap.hp.r0.min}, \num{fa.path.overlap.hp.r0.max}] & \num{fa.path.overlap.hp.r1.med} [\num{fa.path.overlap.hp.r1.min}, \num{fa.path.overlap.hp.r1.max}] & \num{fa.path.overlap.hp.r5.med} [\num{fa.path.overlap.hp.r5.min}, \num{fa.path.overlap.hp.r5.max}] \\
Soft, \acs{bemps} & \num{fa.blood.overlap.sb.r0.med} [\num{fa.blood.overlap.sb.r0.min}, \num{fa.blood.overlap.sb.r0.max}] & \num{fa.blood.overlap.sb.r1.med} [\num{fa.blood.overlap.sb.r1.min}, \num{fa.blood.overlap.sb.r1.max}] & \num{fa.blood.overlap.sb.r5.med} [\num{fa.blood.overlap.sb.r5.min}, \num{fa.blood.overlap.sb.r5.max}] & \num{fa.ade.overlap.sb.r0.med} [\num{fa.ade.overlap.sb.r0.min}, \num{fa.ade.overlap.sb.r0.max}] & \num{fa.ade.overlap.sb.r1.med} [\num{fa.ade.overlap.sb.r1.min}, \num{fa.ade.overlap.sb.r1.max}] & \num{fa.ade.overlap.sb.r5.med} [\num{fa.ade.overlap.sb.r5.min}, \num{fa.ade.overlap.sb.r5.max}] & \num{fa.path.overlap.sb.r0.med} [\num{fa.path.overlap.sb.r0.min}, \num{fa.path.overlap.sb.r0.max}] & \num{fa.path.overlap.sb.r1.med} [\num{fa.path.overlap.sb.r1.min}, \num{fa.path.overlap.sb.r1.max}] & \num{fa.path.overlap.sb.r5.med} [\num{fa.path.overlap.sb.r5.min}, \num{fa.path.overlap.sb.r5.max}] \\
\bottomrule
\end{tabular}
\end{adjustbox}
\end{table}

The within-action share of acquired items, the composition statistic of
Section~\ref{sec:exp-grouped}, is \num{fa.blood.within.random},
\num{fa.blood.within.entropy}, \num{fa.blood.within.bemps},
\num{fa.blood.within.hard}, \num{fa.blood.within.soft} and
\num{fa.blood.within.permuted} for random, entropy, \acs{bemps}, Hard, Soft
and the wrong table on BloodMNIST, and \num{fa.path.within.random},
\num{fa.path.within.entropy}, \num{fa.path.within.bemps},
\num{fa.path.within.hard}, \num{fa.path.within.soft} and
\num{fa.path.within.permuted} on PathMNIST; it is undefined for the two-class
\acs{ade} problem. The methods using either the original or the permuted
utility table select similar proportions to \acs{bemps} on this measure.
Similar proportions need not imply that the same records were selected.

\subsection{Batch selection: results and reproducibility checks}
\label{app:div-batch}

\methoddiv{} applies Algorithm~\ref{alg:embedding} followed by
Algorithm~\ref{alg:div}. Each candidate has one score-change coordinate per
frozen reference point, with coordinate $m$ scaled by $\sqrt{\omega_m}$.
Lloyd $k$-means runs in double precision over the candidate set, with $k$
equal to the realized batch size. Empty clusters are repaired by the geometric
farthest-member rule, and the candidate nearest each recomputed centroid is
selected. The scalar acquisition value does not enter the within-cluster choice.
Both batch rules follow the parent study's candidate sampling protocol.
They score the full remaining pool on BloodMNIST (initially \num{div.blood.pool}),
PneumoniaMNIST (\num{div.pneumonia.pool}) and \acs{ade} (\num{div.ade.pool}).
On PathMNIST each round uses a uniform sample of \num{div.path.pool}
remaining candidates drawn without replacement. The realized $k$ is
\num{div.blood.k} on the three batch-50 tasks and \num{div.ade.k} on \acs{ade}.

The two Div variants add \num{div.nruns} runs. Each uses seeds 100--179
on PneumoniaMNIST and \acs{ade}, 300--379 on BloodMNIST, and
\num{div.path.n} paired seeds on PathMNIST. The archived summary gives
the grouped-action range (300--379) but does not identify the PathMNIST
subset. Each run is paired with the stored top-$b$ run for the same
task and seed (Appendices~\ref{sec:exp-grouped} and~\ref{app:binary-replication}).
The paired corpora share the code fingerprint \texttt{\num{div.fingerprint}}
(commit \texttt{\num{div.commit}}); the new arms use configuration overrides
on the same checkout. Before confirmation, we reran one stored arm per task
on a different machine. The reproducibility gate required identical code
fingerprints, realized costs at every round, acquired indices, and endpoints.
The gate \num{div.gate.verdict} on \num{div.gate.ntasks} of \num{div.ntasks}
tasks. BreastMNIST was excluded before any \methoddiv{} run because its positive
control was inconclusive (Table~\ref{tab:bpc-main}). This exclusion follows
the study's eligibility rule, not evidence that batch selection cannot help.

\begin{table}[!t]
\centering
\caption{Complete confirmatory batch-selection results. $\Delta$ is the paired
relative difference in realized-cost \acs{aulc} from top-$b$ selection under
the same score; negative values favour \methoddiv{}. ``fav'' counts seeds with
lower cost. The approximate \acs{mde} uses the nominal convention
$2.486\,\mathrm{sd}/\sqrt{n}$. Holm correction is applied separately
within each four-task family.}
\label{tab:div-main}
\footnotesize
\setlength{\tabcolsep}{3pt}
\begin{tabular*}{\linewidth}{@{\extracolsep{\fill}}lrlrrrr@{}}
\toprule
Task & $n$ & $\Delta$ [95\% \acs{ci}] & fav & raw $p$ & Holm $p$ & \acs{mde} \\
\midrule
\multicolumn{7}{@{}l}{\textit{Primary family: Hard-Div $-$ Hard top-$b$}} \\
Blood & \num{div.blood.n} & $\num{div.blood.hard.rel}\ \num{div.blood.hard.ci}$ & \num{div.blood.hard.fav} & \num{div.blood.hard.rawp} & \num{div.blood.hard.holmp} & \num{div.blood.hard.mde} \\
Path & \num{div.path.n} & $\num{div.path.hard.rel}\ \num{div.path.hard.ci}$ & \num{div.path.hard.fav} & \num{div.path.hard.rawp} & \num{div.path.hard.holmp} & \num{div.path.hard.mde} \\
Pneumonia & \num{div.pneumonia.n} & $\num{div.pneumonia.hard.rel}\ \num{div.pneumonia.hard.ci}$ & \num{div.pneumonia.hard.fav} & \num{div.pneumonia.hard.rawp} & \num{div.pneumonia.hard.holmp} & \num{div.pneumonia.hard.mde} \\
\acs{ade} & \num{div.ade.n} & $\num{div.ade.hard.rel}\ \num{div.ade.hard.ci}$ & \num{div.ade.hard.fav} & \num{div.ade.hard.rawp} & \num{div.ade.hard.holmp} & \num{div.ade.hard.mde} \\
\addlinespace
\multicolumn{7}{@{}l}{\textit{Second family: \acs{bemps}-Div $-$ \acs{bemps} top-$b$}} \\
Blood & \num{div.blood.n} & $\num{div.blood.bemps.rel}\ \num{div.blood.bemps.ci}$ & \num{div.blood.bemps.fav} & \num{div.blood.bemps.rawp} & \num{div.blood.bemps.holmp} & \num{div.blood.bemps.mde} \\
Path & \num{div.path.n} & $\num{div.path.bemps.rel}\ \num{div.path.bemps.ci}$ & \num{div.path.bemps.fav} & \num{div.path.bemps.rawp} & \num{div.path.bemps.holmp} & \num{div.path.bemps.mde} \\
Pneumonia & \num{div.pneumonia.n} & $\num{div.pneumonia.bemps.rel}\ \num{div.pneumonia.bemps.ci}$ & \num{div.pneumonia.bemps.fav} & \num{div.pneumonia.bemps.rawp} & \num{div.pneumonia.bemps.holmp} & \num{div.pneumonia.bemps.mde} \\
\acs{ade} & \num{div.ade.n} & $\num{div.ade.bemps.rel}\ \num{div.ade.bemps.ci}$ & \num{div.ade.bemps.fav} & \num{div.ade.bemps.rawp} & \num{div.ade.bemps.holmp} & \num{div.ade.bemps.mde} \\
\bottomrule
\end{tabular*}
\end{table}

Table~\ref{tab:div-main} reports both confirmatory families. The direct
comparison below instead holds Div fixed and changes the score. We report
the paired relative change in realized-cost \acs{aulc} for Hard-Div
relative to \acs{bemps}-Div. Negative values favor Hard-Div.

\begin{center}
\footnotesize
\begin{tabular}{@{}lrrr@{}}
\toprule
\multicolumn{4}{c}{Exploratory: Hard-Div relative to \acs{bemps}-Div} \\
\midrule
Task & Change & Archived interval (\%) & Reported $p$ \\
\midrule
BloodMNIST & $\num{div.blood.util.rel}$ & $\num{div.blood.util.ci}$ & \num{div.blood.util.p} \\
PathMNIST & $\num{div.path.util.rel}$ & $\num{div.path.util.ci}$ & \num{div.path.util.p} \\
PneumoniaMNIST & $\num{div.pneumonia.util.rel}$ & $\num{div.pneumonia.util.ci}$ & \num{div.pneumonia.util.p} \\
\acs{ade} & $\num{div.ade.util.rel}$ & $\num{div.ade.util.ci}$ & \num{div.ade.util.p} \\
\bottomrule
\end{tabular}
\end{center}

The archived summaries label these intervals as marginal 95\% intervals
and the $p$ values as unadjusted. We could not verify the interval
construction, test statistic or sidedness. We retain these numbers for
completeness and interpret only the point estimates in
Table~\ref{tab:batch-comparisons}. These exploratory comparisons do not
establish an incremental benefit from utility.

Against \acs{bemps} top-$b$, Hard-Div gives
\num{div.path.hdbt.rel} \num{div.path.hdbt.ci} on PathMNIST and
\num{div.pneumonia.hdbt.rel} \num{div.pneumonia.hdbt.ci} on PneumoniaMNIST;
the other two contrasts are inconclusive.

Three exploratory analyses describe the result's scope. First, Div changes
batch composition substantially. Median first-batch overlap with Hard top-$b$
is \num{div.blood.overlap.r0} of \num{div.blood.batch} on BloodMNIST and
\num{div.path.overlap.r0} on PathMNIST. On \acs{ade}, overlap falls from
\num{div.ade.overlap.r0} of \num{div.ade.batch} to \num{div.ade.overlap.r5} by
the sixth batch. Second, on PneumoniaMNIST and \acs{ade}, the gain peaks before
the tenth batch and returns to zero by the final batch; only PathMNIST retains
the gain throughout the schedule. This pattern is consistent with batch
redundancy being most costly when the labelled set is small. Third, gains
occur in both within-machine and cross-machine comparisons. The
\num{div.ade.xenv.nsame} within-machine \acs{ade} pairs give
\num{div.ade.xenv.same}, and the \num{div.pneumonia.xenv.ncross} cross-machine
PneumoniaMNIST pairs give \num{div.pneumonia.xenv.cross}. PathMNIST gives
\num{div.path.xenv.cross} across machines and \num{div.path.xenv.same} within
machines. These exploratory analyses have no multiplicity correction.

\subsection{Mechanism characterization}

How large the utility term is, and whether a larger term goes with a better
outcome, can be read off the discovery sweep. Figure~\ref{fig:eshare} plots
both across all \num{disc.ncells} cells, and Table~\ref{tab:eshare-sel} gives
the same quantities by cost ratio.

\begin{figure}[!t]
\centering
\includegraphics[width=\linewidth]{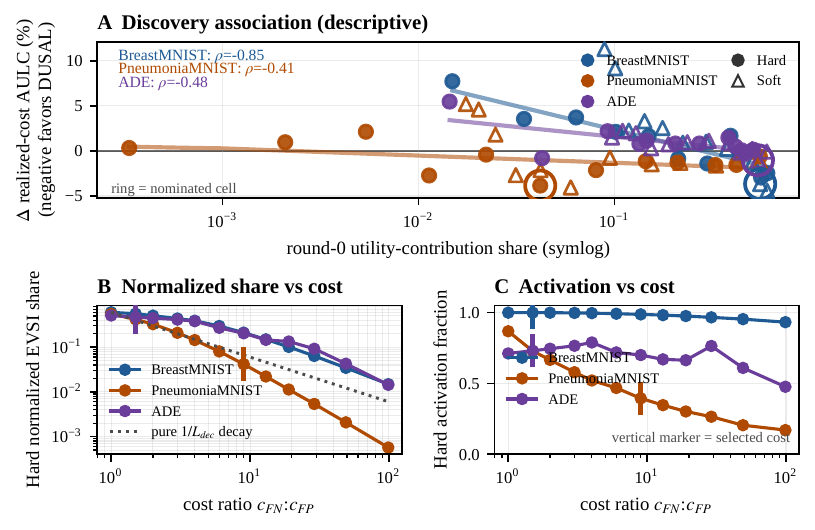}
\caption[Utility contribution across the exploratory discovery sweep.]{Utility
contribution across the exploratory discovery sweep. \textbf{(A)} Validation
relative realized-cost \acs{aulc} versus the round-0 non-base acquisition share
for \num{disc.nratios} cost ratios $\times$ three tasks $\times$ two variants
(\num{disc.ncells} cells; \num{disc.nseeds} paired seeds each). For Hard, the
non-base term is normalized declared-cost \acs{evsi}; for Soft, it is the
soft-action $\lambda\tau\KL$ term and is not decision-regret \acs{evsi}. Filled circles denote
Hard and open triangles Soft; lines and $\rho$ values are descriptive Hard-only
fits, not confirmatory predictors or causal estimates. Rings mark the
nominated Hard or Soft cell in panel A; panel B's dotted curve shows pure
$1/\Ldec$ decay; panel C reports the fraction of candidates whose normalized
utility contribution exceeds $10^{-15}$, with vertical markers at each
selected cost, and panel B's horizontal axis is the \acs{fn}:\acs{fp} ratio,
which equals $\Ldec$. Hard activation at the selected PneumoniaMNIST ratio is
\num{eshare.pneumonia.sel.hard.act}.}
\label{fig:eshare}
\end{figure}

\begin{table}[!t]
\centering
\caption{Round-0 \acs{evsi} share of the Hard acquisition (top) and fraction of
candidates with a utility contribution above $10^{-15}$ (bottom), by cost
ratio. Both quantities are computed directly from stored round-0 traces; every
arm shares the fitted state and candidate indices, so the arm difference is the
utility term itself. The validation-selected costs are marked. With $\lambda=1$, the share
contains an explicit $1/\Ldec$ factor; if the raw \acs{evsi}-to-\acs{bemps}
ratio were fixed, its odds $s/(1-s)$ would decay as $1/\Ldec$. For each seed,
the raw $\sum\acs{evsi}/\sum\text{\acs{bemps}}$ ratio equals
$\Ldec\,s/(1-s)$. We transform each seed before averaging, not the mean share.
The ratio of these raw-ratio means is $\num{eshare.breast.rawgrow}\times$ on
BreastMNIST and $\num{eshare.ade.rawgrow}\times$ on \acs{ade} from $1{:}1$
to $99{:}1$, so a small normalized share need not mean an inactive mechanism.
On PneumoniaMNIST it falls to $\num{eshare.pneumonia.rawgrow}\times$, alongside
lower activation. These are descriptive, posterior-conditional diagnostics,
not predictors of downstream efficacy.}
\label{tab:eshare-sel}
\scriptsize
\begin{adjustbox}{max width=\linewidth}
\begin{tabular}{@{}l|rrrrrrrrrrrr@{}}
\toprule
\acs{fn}:\acs{fp} & 1 & 1.5 & 2 & 3 & 4 & 6 & 9 & 13 & 19 & 29 & 49 & 99 \\
\midrule
\multicolumn{13}{l}{\emph{\acs{evsi} share}} \\
BreastMNIST & $\num{eshare.breast.r1.hard}$ & $\bestcell{\num{eshare.breast.r1p5.hard}}$ & $\num{eshare.breast.r2.hard}$ & $\num{eshare.breast.r3.hard}$ & $\num{eshare.breast.r4.hard}$ & $\num{eshare.breast.r6.hard}$ & $\num{eshare.breast.r9.hard}$ & $\num{eshare.breast.r13.hard}$ & $\num{eshare.breast.r19.hard}$ & $\num{eshare.breast.r29.hard}$ & $\num{eshare.breast.r49.hard}$ & $\num{eshare.breast.r99.hard}$ \\
PneumoniaMNIST & $\num{eshare.pneumonia.r1.hard}$ & $\num{eshare.pneumonia.r1p5.hard}$ & $\num{eshare.pneumonia.r2.hard}$ & $\num{eshare.pneumonia.r3.hard}$ & $\num{eshare.pneumonia.r4.hard}$ & $\num{eshare.pneumonia.r6.hard}$ & $\bestcell{\num{eshare.pneumonia.r9.hard}}$ & $\num{eshare.pneumonia.r13.hard}$ & $\num{eshare.pneumonia.r19.hard}$ & $\num{eshare.pneumonia.r29.hard}$ & $\num{eshare.pneumonia.r49.hard}$ & $\num{eshare.pneumonia.r99.hard}$ \\
\acs{ade} & $\num{eshare.ade.r1.hard}$ & $\bestcell{\num{eshare.ade.r1p5.hard}}$ & $\num{eshare.ade.r2.hard}$ & $\num{eshare.ade.r3.hard}$ & $\num{eshare.ade.r4.hard}$ & $\num{eshare.ade.r6.hard}$ & $\num{eshare.ade.r9.hard}$ & $\num{eshare.ade.r13.hard}$ & $\num{eshare.ade.r19.hard}$ & $\num{eshare.ade.r29.hard}$ & $\num{eshare.ade.r49.hard}$ & $\num{eshare.ade.r99.hard}$ \\
\midrule
\multicolumn{13}{l}{\emph{Activation rate (fraction with normalized utility contribution $>10^{-15}$)}} \\
BreastMNIST & $\num{eshare.breast.r1.hard.act}$ & $\bestcell{\num{eshare.breast.r1p5.hard.act}}$ & $\num{eshare.breast.r2.hard.act}$ & $\num{eshare.breast.r3.hard.act}$ & $\num{eshare.breast.r4.hard.act}$ & $\num{eshare.breast.r6.hard.act}$ & $\num{eshare.breast.r9.hard.act}$ & $\num{eshare.breast.r13.hard.act}$ & $\num{eshare.breast.r19.hard.act}$ & $\num{eshare.breast.r29.hard.act}$ & $\num{eshare.breast.r49.hard.act}$ & $\num{eshare.breast.r99.hard.act}$ \\
PneumoniaMNIST & $\num{eshare.pneumonia.r1.hard.act}$ & $\num{eshare.pneumonia.r1p5.hard.act}$ & $\num{eshare.pneumonia.r2.hard.act}$ & $\num{eshare.pneumonia.r3.hard.act}$ & $\num{eshare.pneumonia.r4.hard.act}$ & $\num{eshare.pneumonia.r6.hard.act}$ & $\bestcell{\num{eshare.pneumonia.r9.hard.act}}$ & $\num{eshare.pneumonia.r13.hard.act}$ & $\num{eshare.pneumonia.r19.hard.act}$ & $\num{eshare.pneumonia.r29.hard.act}$ & $\num{eshare.pneumonia.r49.hard.act}$ & $\num{eshare.pneumonia.r99.hard.act}$ \\
\acs{ade} & $\num{eshare.ade.r1.hard.act}$ & $\bestcell{\num{eshare.ade.r1p5.hard.act}}$ & $\num{eshare.ade.r2.hard.act}$ & $\num{eshare.ade.r3.hard.act}$ & $\num{eshare.ade.r4.hard.act}$ & $\num{eshare.ade.r6.hard.act}$ & $\num{eshare.ade.r9.hard.act}$ & $\num{eshare.ade.r13.hard.act}$ & $\num{eshare.ade.r19.hard.act}$ & $\num{eshare.ade.r29.hard.act}$ & $\num{eshare.ade.r49.hard.act}$ & $\num{eshare.ade.r99.hard.act}$ \\
\bottomrule
\end{tabular}
\end{adjustbox}
\end{table}

Round-0 candidate sets agreed exactly in \num{eshare.round0.identical} arm
comparisons, allowing us to extract the utility term directly. A
probability-space boundary-mass proxy, $|p-t^\star|<\epsilon$, is misleading
here: with saturated predictions, a band around a tail threshold can include
many points that remain far from the boundary in log-odds and do not cross it
under a one-label update. We therefore report the directly extracted term.
Over whole trajectories the acquired-index Jaccard similarity between
\method{} and \acs{bemps} is between \num{jac.min} and \num{jac.max} across all
\num{disc.ncells} cells; at the selected cells it is
$\num{jac.breast.sel.hard}$/$\num{jac.breast.sel.soft}$ (BreastMNIST
Hard/Soft), $\num{jac.pneumonia.sel.hard}$/$\num{jac.pneumonia.sel.soft}$
(PneumoniaMNIST), and $\num{jac.ade.sel.hard}$/$\num{jac.ade.sel.soft}$
(\acs{ade}). The base acquisition value $\mathbb E[D_H(P',p)]$ measures
how far one label moves the reference predictive. Its per-round median
candidate, summarized by the median over rounds and seeds at the selected
ratio, is $\num{acq.pneumonia.median}$ on PneumoniaMNIST (per-round maximum
candidate, same summary, $\num{acq.pneumonia.max}$), $\num{acq.ade.median}$
on \acs{ade} (maximum $\num{acq.ade.max}$), and $\num{acq.breast.median}$ on
BreastMNIST (maximum $\num{acq.breast.max}$); at round~0 alone the medians are
larger but the ordering is the same.
When score separations are small, finite-reweighting or retraining variation
may change acquisition rankings. Section~\ref{app:update-sensitivity} measures
ranking agreement directly. This diagnostic characterizes update sensitivity
without identifying the cause of the confirmation null.

\begin{table}[!t]
\centering
\caption{Round-0 top-$b$ selection under a hypothetical utility weight,
computed without new runs. Because the utility term enters linearly,
$\mathrm{value}(\lambda)=\text{\acs{bemps}}+\lambda\,[(1/\Ldec)\,\acs{evsi}]$
and both terms are recoverable from the stored round-0 traces, so the batch
selected under any $\lambda$ is arithmetic. Entries are the Jaccard similarity
of the top-$b$ batch to the $\lambda=0$ batch. At the $1.5{:}1$ cells used
by the $\lambda$ studies, selection saturates by $\lambda\approx8$, which
fixed their levels; at PneumoniaMNIST $9{:}1$, where few candidates are
active, the batch keeps changing up to $\lambda=32$.}
\label{tab:lamfree}
\small
\begin{adjustbox}{max width=\linewidth}
\begin{tabular}{@{}lrr|rrrrrrrr@{}}
\toprule
Dataset & \acs{fn}:\acs{fp} & $b$ & $\lambda{=}0.25$ & 0.5 & 1 & 2 & 4 & 8 & 16 & 32 \\
\midrule
BreastMNIST & 1.5 & 20 & $\num{lamfree.breast.r1p5.l0p25}$ & $\num{lamfree.breast.r1p5.l0p5}$ & $\num{lamfree.breast.r1p5.l1}$ & $\num{lamfree.breast.r1p5.l2}$ & $\num{lamfree.breast.r1p5.l4}$ & $\num{lamfree.breast.r1p5.l8}$ & $\num{lamfree.breast.r1p5.l16}$ & $\num{lamfree.breast.r1p5.l32}$ \\
PneumoniaMNIST & 1.5 & 50 & $\num{lamfree.pneumonia.r1p5.l0p25}$ & $\num{lamfree.pneumonia.r1p5.l0p5}$ & $\num{lamfree.pneumonia.r1p5.l1}$ & $\num{lamfree.pneumonia.r1p5.l2}$ & $\num{lamfree.pneumonia.r1p5.l4}$ & $\num{lamfree.pneumonia.r1p5.l8}$ & $\num{lamfree.pneumonia.r1p5.l16}$ & $\num{lamfree.pneumonia.r1p5.l32}$ \\
PneumoniaMNIST & 9 & 50 & $\num{lamfree.pneumonia.r9.l0p25}$ & $\num{lamfree.pneumonia.r9.l0p5}$ & $\num{lamfree.pneumonia.r9.l1}$ & $\num{lamfree.pneumonia.r9.l2}$ & $\num{lamfree.pneumonia.r9.l4}$ & $\num{lamfree.pneumonia.r9.l8}$ & $\num{lamfree.pneumonia.r9.l16}$ & $\num{lamfree.pneumonia.r9.l32}$ \\
\acs{ade} & 1.5 & 100 & $\num{lamfree.ade.r1p5.l0p25}$ & $\num{lamfree.ade.r1p5.l0p5}$ & $\num{lamfree.ade.r1p5.l1}$ & $\num{lamfree.ade.r1p5.l2}$ & $\num{lamfree.ade.r1p5.l4}$ & $\num{lamfree.ade.r1p5.l8}$ & $\num{lamfree.ade.r1p5.l16}$ & $\num{lamfree.ade.r1p5.l32}$ \\
\bottomrule
\end{tabular}
\end{adjustbox}
\end{table}

\subsection{Utility-weight mechanism studies}
\label{app:lambda}

\paragraph{Registration and scope.}
Both studies were registered before the confirmation family completed. Their
primary analyses, secondary endpoints, and relation to the confirmation were
fixed in advance: they vary $\lambda$ at a fixed cost ratio to characterize
the mechanism, report every direction of effect, and cannot revise the
confirmation conclusion. They ran on separate hardware and a different
framework build from the confirmation campaign. Comparisons therefore remain
within each study and are not pooled with Table~\ref{tab:conf-primary}.
Levels are $\lambda\in\{\num{lam.levels}\}$,
with $\lambda=0$ the paired \acs{bemps} baseline and the levels bounded by
Table~\ref{tab:lamfree}; the arm is \methodhard{} with the Hard potential; the
cost ratio is $\num{lam.ade.ratio}{:}1$, chosen by the registration's
mechanism criterion (round-0 activation near one and \acs{evsi} share above
0.3, Table~\ref{tab:eshare-sel}) rather than by observed performance; protocols otherwise follow
Table~\ref{tab:protocol}; evaluation is on the validation split. Seeds are
\num{lam.ade.seeds} (\acs{ade}) and \num{lam.breast20.seeds} (BreastMNIST),
disjoint from discovery and confirmation. The primary is the within-seed
\acs{ols} slope of \acs{aulc} on $\log(1+\lambda)$, null slope zero,
two-sided; the pre-registered secondary is partial \acs{aulc} over the first
third of the budget grid. After the BreastMNIST result at
\num{lam.breast20.n} seeds proved unresolved, the sample was extended by a
cohort of \num{lam.breastrep.n} seeds (\num{lam.breastrep.seeds}); the
extension was declared before it ran as an independent replication analyzed
first and on its own, with the pooled \num{lam.breastpool.n}-seed estimate
descriptive only, no $p$ value, and no further extension in either direction.

\begin{table}[!t]
\centering
\caption{Utility-weight studies. Each cohort pairs every $\lambda$ with
$\lambda=0$ within seed; entries are relative change in realized-cost
\acs{aulc} (negative favors the larger weight), favorable seed counts (seeds
with a negative paired difference; for the slope, seeds with a negative
slope), and two-sided paired-bootstrap 95\% \acsp{ci} on the paired
difference (on the slope for the slope rows). The primary is the within-seed
slope on $\log(1+\lambda)$ with its two-sided bootstrap $p$; ``first third''
is the pre-registered secondary, partial \acs{aulc} over the first third of
the budget grid. The BreastMNIST $n=\num{lam.breastrep.n}$ cohort is the
pre-declared independent replication of the $n=\num{lam.breast20.n}$ cohort;
the pooled estimate is descriptive and carries no $p$ value by design.}
\label{tab:lambda}
\small
\begin{adjustbox}{max width=\linewidth}
\begin{tabular}{@{}llrrl@{}}
\toprule
Cohort & Contrast & Rel.\ change & Favorable & 95\% \acs{ci} \\
\midrule
\acs{ade}, $n=\num{lam.ade.n}$ & $\lambda{=}1$ vs $0$ & $\num{lam.ade.l1.relchg}$ & \num{lam.ade.l1.favorable} & $[\num{lam.ade.l1.cilow},\;\num{lam.ade.l1.cihigh}]$ \\
 & $\lambda{=}4$ vs $0$ & $\num{lam.ade.l4.relchg}$ & \num{lam.ade.l4.favorable} & $[\num{lam.ade.l4.cilow},\;\num{lam.ade.l4.cihigh}]$ \\
 & $\lambda{=}8$ vs $0$ & $\num{lam.ade.l8.relchg}$ & \num{lam.ade.l8.favorable} & $[\num{lam.ade.l8.cilow},\;\num{lam.ade.l8.cihigh}]$ \\
 & slope on $\log(1+\lambda)$ & $\num{lam.ade.slope.relchg}$ & \num{lam.ade.slope.neg} & $[\num{lam.ade.slope.cilow},\;\num{lam.ade.slope.cihigh}]$; $p$: \num{lam.ade.slope.p} \\
 & first third, $\lambda{=}8$ vs $0$ & $\num{lam.ade.early.l8.relchg}$ & \num{lam.ade.early.l8.favorable} & $[\num{lam.ade.early.l8.cilow},\;\num{lam.ade.early.l8.cihigh}]$ \\
\midrule
BreastMNIST, $n=\num{lam.breast20.n}$ & $\lambda{=}1$ vs $0$ & $\num{lam.breast20.l1.relchg}$ & \num{lam.breast20.l1.favorable} & $[\num{lam.breast20.l1.cilow},\;\num{lam.breast20.l1.cihigh}]$ \\
 & $\lambda{=}4$ vs $0$ & $\num{lam.breast20.l4.relchg}$ & \num{lam.breast20.l4.favorable} & $[\num{lam.breast20.l4.cilow},\;\num{lam.breast20.l4.cihigh}]$ \\
 & $\lambda{=}8$ vs $0$ & $\num{lam.breast20.l8.relchg}$ & \num{lam.breast20.l8.favorable} & $[\num{lam.breast20.l8.cilow},\;\num{lam.breast20.l8.cihigh}]$ \\
 & slope on $\log(1+\lambda)$ & $\num{lam.breast20.slope.relchg}$ & \num{lam.breast20.slope.neg} & $[\num{lam.breast20.slope.cilow},\;\num{lam.breast20.slope.cihigh}]$; $p$: \num{lam.breast20.slope.p} \\
 & first third, $\lambda{=}8$ vs $0$ & $\num{lam.breast20.early.l8.relchg}$ & \num{lam.breast20.early.l8.favorable} & $[\num{lam.breast20.early.l8.cilow},\;\num{lam.breast20.early.l8.cihigh}]$ \\
\midrule
BreastMNIST replication, $n=\num{lam.breastrep.n}$ & $\lambda{=}1$ vs $0$ & $\num{lam.breastrep.l1.relchg}$ & \num{lam.breastrep.l1.favorable} & $[\num{lam.breastrep.l1.cilow},\;\num{lam.breastrep.l1.cihigh}]$ \\
 & $\lambda{=}4$ vs $0$ & $\num{lam.breastrep.l4.relchg}$ & \num{lam.breastrep.l4.favorable} & $[\num{lam.breastrep.l4.cilow},\;\num{lam.breastrep.l4.cihigh}]$ \\
 & $\lambda{=}8$ vs $0$ & $\num{lam.breastrep.l8.relchg}$ & \num{lam.breastrep.l8.favorable} & $[\num{lam.breastrep.l8.cilow},\;\num{lam.breastrep.l8.cihigh}]$ \\
 & slope on $\log(1+\lambda)$ & $\num{lam.breastrep.slope.relchg}$ & \num{lam.breastrep.slope.neg} & $[\num{lam.breastrep.slope.cilow},\;\num{lam.breastrep.slope.cihigh}]$; $p$: \num{lam.breastrep.slope.p} \\
 & first third, $\lambda{=}8$ vs $0$ & $\num{lam.breastrep.early.l8.relchg}$ & \num{lam.breastrep.early.l8.favorable} & $[\num{lam.breastrep.early.l8.cilow},\;\num{lam.breastrep.early.l8.cihigh}]$ \\
\midrule
BreastMNIST pooled, $n=\num{lam.breastpool.n}$ & $\lambda{=}1$ vs $0$ & $\num{lam.breastpool.l1.relchg}$ & \num{lam.breastpool.l1.favorable} & $[\num{lam.breastpool.l1.cilow},\;\num{lam.breastpool.l1.cihigh}]$ \\
 & $\lambda{=}4$ vs $0$ & $\num{lam.breastpool.l4.relchg}$ & \num{lam.breastpool.l4.favorable} & $[\num{lam.breastpool.l4.cilow},\;\num{lam.breastpool.l4.cihigh}]$ \\
 & $\lambda{=}8$ vs $0$ & $\num{lam.breastpool.l8.relchg}$ & \num{lam.breastpool.l8.favorable} & $[\num{lam.breastpool.l8.cilow},\;\num{lam.breastpool.l8.cihigh}]$ \\
 & slope on $\log(1+\lambda)$ & $\num{lam.breastpool.slope.relchg}$ & \num{lam.breastpool.slope.neg} & $[\num{lam.breastpool.slope.cilow},\;\num{lam.breastpool.slope.cihigh}]$; $p$: not reported (escalated sample) \\
 & first third, $\lambda{=}8$ vs $0$ & $\num{lam.breastpool.early.l8.relchg}$ & \num{lam.breastpool.early.l8.favorable} & $[\num{lam.breastpool.early.l8.cilow},\;\num{lam.breastpool.early.l8.cihigh}]$ \\
\bottomrule
\end{tabular}
\end{adjustbox}
\end{table}

\begin{table}[!t]
\centering
\caption{What $\lambda$ changes and what it does not. Jaccard is the
similarity of the full acquired index set to the $\lambda=0$ set; ``differ''
is the mean number of acquired labels not in the $\lambda=0$ set (of 1,500
on \acs{ade}, 300 on BreastMNIST). \acs{auroc} and \acs{ece} are \acs{aulc}
means over seeds.}
\label{tab:lambda-diag}
\scriptsize
\begin{adjustbox}{max width=\linewidth}
\begin{tabular}{@{}l|rrrr|rrrr|rrrr@{}}
\toprule
 & \multicolumn{4}{c|}{\acs{ade}, $n=\num{lam.ade.n}$} & \multicolumn{4}{c|}{BreastMNIST, $n=\num{lam.breast20.n}$} & \multicolumn{4}{c}{BreastMNIST replication, $n=\num{lam.breastrep.n}$} \\
$\lambda$ & Jaccard & differ & \acs{auroc} & \acs{ece} & Jaccard & differ & \acs{auroc} & \acs{ece} & Jaccard & differ & \acs{auroc} & \acs{ece} \\
\midrule
0 & $\num{lam.ade.l0.jac}$ & $\num{lam.ade.l0.ndiff}$ & $\num{lam.ade.l0.auroc}$ & $\num{lam.ade.l0.ece}$ & $\num{lam.breast20.l0.jac}$ & $\num{lam.breast20.l0.ndiff}$ & $\num{lam.breast20.l0.auroc}$ & $\num{lam.breast20.l0.ece}$ & $\num{lam.breastrep.l0.jac}$ & $\num{lam.breastrep.l0.ndiff}$ & $\num{lam.breastrep.l0.auroc}$ & $\num{lam.breastrep.l0.ece}$ \\
1 & $\num{lam.ade.l1.jac}$ & $\num{lam.ade.l1.ndiff}$ & $\num{lam.ade.l1.auroc}$ & $\num{lam.ade.l1.ece}$ & $\num{lam.breast20.l1.jac}$ & $\num{lam.breast20.l1.ndiff}$ & $\num{lam.breast20.l1.auroc}$ & $\num{lam.breast20.l1.ece}$ & $\num{lam.breastrep.l1.jac}$ & $\num{lam.breastrep.l1.ndiff}$ & $\num{lam.breastrep.l1.auroc}$ & $\num{lam.breastrep.l1.ece}$ \\
4 & $\num{lam.ade.l4.jac}$ & $\num{lam.ade.l4.ndiff}$ & $\num{lam.ade.l4.auroc}$ & $\num{lam.ade.l4.ece}$ & $\num{lam.breast20.l4.jac}$ & $\num{lam.breast20.l4.ndiff}$ & $\num{lam.breast20.l4.auroc}$ & $\num{lam.breast20.l4.ece}$ & $\num{lam.breastrep.l4.jac}$ & $\num{lam.breastrep.l4.ndiff}$ & $\num{lam.breastrep.l4.auroc}$ & $\num{lam.breastrep.l4.ece}$ \\
8 & $\num{lam.ade.l8.jac}$ & $\num{lam.ade.l8.ndiff}$ & $\num{lam.ade.l8.auroc}$ & $\num{lam.ade.l8.ece}$ & $\num{lam.breast20.l8.jac}$ & $\num{lam.breast20.l8.ndiff}$ & $\num{lam.breast20.l8.auroc}$ & $\num{lam.breast20.l8.ece}$ & $\num{lam.breastrep.l8.jac}$ & $\num{lam.breastrep.l8.ndiff}$ & $\num{lam.breastrep.l8.auroc}$ & $\num{lam.breastrep.l8.ece}$ \\
\bottomrule
\end{tabular}
\end{adjustbox}
\end{table}

\paragraph{Effects of utility weight.}
On \acs{ade} the slope is $\num{lam.ade.slope}$ per unit $\log(1+\lambda)$
($\num{lam.ade.slope.relchg}$ of baseline; $p=\num{lam.ade.slope.p}$;
\num{lam.ade.slope.neg} seeds negative), and the pre-registered early-budget
secondary is adverse and monotone in $\lambda$ ($\lambda=8$:
$\num{lam.ade.early.l8.relchg}$, two-sided bootstrap
$p=\num{lam.ade.early.l8.p}$, which survives a Holm correction over the three
levels compared, although a paired $t$ test does not); because the
registration fixed the window but not the level, it is reported as a
descriptive direction rather than a prespecified contrast. On BreastMNIST the first cohort's $\lambda=1$
contrast, $\num{lam.breast20.l1.relchg}$ with \num{lam.breast20.l1.favorable}
favorable seeds, sits at that cohort's own \acs{mde} of
\num{lam.breast20.mde} (paired \acs{sd} \num{lam.breast20.sdpct} of
baseline), the three levels are pairwise inseparable
($|t|=\num{lam.breast20.pair.l1l4.t}$, $\num{lam.breast20.pair.l1l8.t}$,
$\num{lam.breast20.pair.l4l8.t}$ for $1$ vs $4$, $1$ vs $8$, $4$ vs $8$), and
the ordering is non-monotone. The independent replication cohort is flat
(slope $\num{lam.breastrep.slope}$, $p=\num{lam.breastrep.slope.p}$;
$\lambda=1$: $\num{lam.breastrep.l1.relchg}$), which is also what the
\num{conf.npairs}-seed confirmation of the same dataset--cost pair found for
$\lambda=1$ ($\num{conf.breast.hard.relchg}$; the $\lambda$
study evaluates on the validation split and the confirmation on the test
split). In every cohort $\lambda$ changes about a quarter of the acquired
labels; on \acs{ade} and in the replication cohort  realized cost, \acs{auroc}, and
\acs{ece} show little descriptive change and no consistent dose response
(Table~\ref{tab:lambda-diag}), while the
first BreastMNIST cohort's marginal intervals at $\lambda=1$ and $8$ exclude
zero without a resolved slope. At equal run
budget a dose-response is \num{lam.eff.l4}$\times$ less precise for the
range contrast than a two-arm comparison (\num{lam.eff.l6}$\times$ at six
levels). The design trades precision for information about the response shape
and a possible optimum; it does not offer a power advantage.

\subsection{Bregman plug-in update sensitivity}
\label{app:update-sensitivity}

The practical acquisition exactly reweights the current finite ensemble by a
hypothetical label. Between active-learning rounds, however, the code trains a
new ensemble from scratch. This is not the fixed-$\Theta$ sequential posterior
recursion assumed by the convergence theorem. The diagnostic compares the
finite-support acquisition with expected Bregman displacement from the current
predictive after one-step and converged hypothetical refits on the same frozen
candidate sets. A refit need not satisfy the predictive-martingale identity, so
the latter displacement is not generally equal to expected potential gain and
must not be called refit acquisition. Its 30 blocks (three tasks, ten seeds)
and 270 method/update rows pass all artifact checks. The three audited tasks
are Breast U2, Retina U3, and the binary \acs{ade} task; the PneumoniaMNIST
confirmation task is not among them, so the diagnostic characterizes the
update operator, not that specific confirmation cell.

\begin{table}[!t]
\centering
\caption{Median ranking agreement relative to converged-refit Bregman plug-in
displacement. Each cell summarizes ten seeds. $\rho$ is Spearman correlation,
``top-10'' is set overlap, and ``selected pct.'' is the converged-refit plug-in
percentile of the approximation's selected candidate. The converged-refit
plug-in self-comparison is 1.0 by construction. These are update-sensitivity
diagnostics, not refit expected-score-gain acquisition estimates.}
\label{tab:update-fidelity}
\scriptsize
\begin{adjustbox}{max width=\linewidth}
\begin{tabular}{@{}llrrrrrr@{}}
\toprule
Task & Method & \multicolumn{3}{c}{Finite reweight} & \multicolumn{3}{c}{One-step refit} \\
\cmidrule(lr){3-5}\cmidrule(l){6-8}
 & & $\rho$ & top-10 & selected pct. & $\rho$ & top-10 & selected pct. \\
\midrule
Breast U2 & \acs{bemps} & $\num{uf.breast.bemps.finite.rho}$ & $\num{uf.breast.bemps.finite.top}$ & $\num{uf.breast.bemps.finite.pct}$ & $\num{uf.breast.bemps.onestep.rho}$ & $\num{uf.breast.bemps.onestep.top}$ & $\num{uf.breast.bemps.onestep.pct}$ \\
 & Hard & $\num{uf.breast.hard.finite.rho}$ & $\num{uf.breast.hard.finite.top}$ & $\num{uf.breast.hard.finite.pct}$ & $\num{uf.breast.hard.onestep.rho}$ & $\num{uf.breast.hard.onestep.top}$ & $\num{uf.breast.hard.onestep.pct}$ \\
 & Soft & $\num{uf.breast.soft.finite.rho}$ & $\num{uf.breast.soft.finite.top}$ & $\num{uf.breast.soft.finite.pct}$ & $\num{uf.breast.soft.onestep.rho}$ & $\num{uf.breast.soft.onestep.top}$ & $\num{uf.breast.soft.onestep.pct}$ \\
Retina U3 & \acs{bemps} & $\num{uf.retina.bemps.finite.rho}$ & $\num{uf.retina.bemps.finite.top}$ & $\num{uf.retina.bemps.finite.pct}$ & $\num{uf.retina.bemps.onestep.rho}$ & $\num{uf.retina.bemps.onestep.top}$ & $\num{uf.retina.bemps.onestep.pct}$ \\
 & Hard & $\num{uf.retina.hard.finite.rho}$ & $\num{uf.retina.hard.finite.top}$ & $\num{uf.retina.hard.finite.pct}$ & $\num{uf.retina.hard.onestep.rho}$ & $\num{uf.retina.hard.onestep.top}$ & $\num{uf.retina.hard.onestep.pct}$ \\
 & Soft & $\num{uf.retina.soft.finite.rho}$ & $\num{uf.retina.soft.finite.top}$ & $\num{uf.retina.soft.finite.pct}$ & $\num{uf.retina.soft.onestep.rho}$ & $\num{uf.retina.soft.onestep.top}$ & $\num{uf.retina.soft.onestep.pct}$ \\
\acs{ade} & \acs{bemps} & $\num{uf.ade.bemps.finite.rho}$ & $\num{uf.ade.bemps.finite.top}$ & $\num{uf.ade.bemps.finite.pct}$ & $\num{uf.ade.bemps.onestep.rho}$ & $\num{uf.ade.bemps.onestep.top}$ & $\num{uf.ade.bemps.onestep.pct}$ \\
 & Hard & $\num{uf.ade.hard.finite.rho}$ & $\num{uf.ade.hard.finite.top}$ & $\num{uf.ade.hard.finite.pct}$ & $\num{uf.ade.hard.onestep.rho}$ & $\num{uf.ade.hard.onestep.top}$ & $\num{uf.ade.hard.onestep.pct}$ \\
 & Soft & $\num{uf.ade.soft.finite.rho}$ & $\num{uf.ade.soft.finite.top}$ & $\num{uf.ade.soft.finite.pct}$ & $\num{uf.ade.soft.onestep.rho}$ & $\num{uf.ade.soft.onestep.top}$ & $\num{uf.ade.soft.onestep.pct}$ \\
\bottomrule
\end{tabular}
\end{adjustbox}
\end{table}

Table~\ref{tab:update-fidelity} gives the per-task agreements.
The frozen overall median-$\rho$ gate was 0.40, with a dataset--method floor of
0.15. Overall finite-reweight medians are
$\num{uf.overall.bemps.rho}$/$\num{uf.overall.hard.rho}$/$\num{uf.overall.soft.rho}$ for
\acs{bemps}/Hard/Soft; all fail the overall gate, and all Retina finite-reweight rows
fail the floor, giving the classification \textsc{posterior-sensitive}.
This establishes disagreement with the refit Bregman plug-in, rather than
with a refit expected-score-gain ranking; the exact finite-support identity
is unchanged. Both \acs{bemps} and \method{} fail the agreement gate.
Table~\ref{tab:conf-primary} compares the executed finite-ensemble/retraining
pipelines, but the diagnostic limits how directly their results can be
attributed to the exact acquisitions in Theorem~\ref{thm:acquisition}.
This earlier diagnostic has no refit-versus-refit
replication control; the subsequent direct-Q study below supplies one for a
frozen last-layer model. Neither diagnostic alone identifies why the
full-network public-data pipelines have similar decision cost.

\subsection{Direct expected-potential-gain refit audit}
\label{app:direct-q}

The \num{find.refit.blocks}-block REFIT-Q study evaluates direct expected
potential gain on a fixed cohort,
\[
\widehat A_{Q,G}(x)=
\mathbb E_{Y\sim\bar p_n(\cdot\mid x)}\mathbb E_{z\sim\mu}
\left[G\!\left(\bar p_{\rm refit}^{x,Y}(\cdot\mid z)\right)
-G\!\left(\bar p_n(\cdot\mid z)\right)\right],
\]
where each $\bar p$ averages members at the individual reference point $z$
before applying $G$; it does not average reference predictions before applying
the potential or substitute a Bregman displacement. The three tasks are
Breast U2, Retina U3, and binary \acs{ade} at $19{:}1$, with ten fresh seeds
30--39. Frozen features feed a CE-trained last-layer model with a Gaussian
prior and Laplace approximation: each block uses 20 posterior draws,
32 candidates, and 128 reference items. These are hypothetical-update
diagnostics, not full-network active-learning trajectories.

All \num{find.refit.rows} method/update rows pass the immutable-artifact and
direct-Q recomputation audit. Converged refits A and B use different initial
states and independent antithetic draw banks, providing a replication control
that the earlier plug-in diagnostic lacks. Table~\ref{tab:direct-q} shows both
comparisons. The pooled A/B median correlation
$\num{find.refit.replicate_rho}$ and top-10 overlap
$\num{find.refit.replicate_top}$ miss the frozen $0.80/0.70$ gates, yielding
\textsc{refit-mc-sensitive}, not a fidelity pass. Consequently the refit
reference itself is insufficiently stable for attributing disagreement solely
to finite reweighting. This finding motivates separating initialization and
posterior-sampling variability before testing a full-network correction; it
does not invalidate the finite-model identity or establish a cause of the
public-data null.

\begin{table}[!t]
\centering
\caption{Direct-Q ranking audit, distinct from the Bregman plug-in audit.
Each entry is a median Spearman correlation over all 30 task--seed blocks
for the indicated method, not a median of dataset medians. The left column
compares finite reweighting with converged refit A; the right compares
converged refit replicas B and A. Higher agreement is better, but neither
column is an efficacy endpoint or comparison against an exact posterior.}
\label{tab:direct-q}
\footnotesize
\begin{tabular}{@{}lrr@{}}
\toprule
Method & Finite reweight vs. A & Refit B vs. A \\
\midrule
\acs{bemps} & $\num{find.refit.bemps.finite_rho}$ & $\num{find.refit.bemps.replicate_rho}$ \\
Hard & $\num{find.refit.hard.finite_rho}$ & $\num{find.refit.hard.replicate_rho}$ \\
Soft & $\num{find.refit.soft.finite_rho}$ & $\num{find.refit.soft.replicate_rho}$ \\
\bottomrule
\end{tabular}
\end{table}

\subsection{Posterior-backend sensitivity: selection changes, no established benefit}
\label{app:posterior-backends}

A separately frozen family contains \num{find.mc.runs} runs: Breast U2,
Retina U3, and binary \acs{ade} at $19{:}1$, crossed with three posterior
configurations and three acquisition methods on seeds 260--269. Within every
backend, \acs{bemps}, Hard ($\lambda=1$), and Soft
($\lambda=1,\tau=0.05$) share CE training, initial labels, reference cohort,
and seed streams. E5 is a five-network ensemble without dropout; M20/M50
train one network with dropout probability 0.3 and use respectively 20/50
replayable head masks, locked across candidate, reference, and test predictions
within a round. E5 versus MC therefore changes both training regularization
and posterior approximation, not only the sample count. Total labeled-set sizes
range from 10--110, 25--216, and 100--1,600; fixed reference sizes are 536,
1,024, and 1,024.

This family was executed independently, out of the parent campaign's frozen
stage order; that deviation is recorded in its standalone provenance. Its
scientific manifest, all \num{find.mc.runs} runs, and all associated prediction,
target-measure, support, and acquisition files pass the complete audit. It is
not a replication or extension of the original six dataset-specific
confirmation contrasts: tasks, costs, budgets, and the aggregate estimand
differ.

\paragraph{No aggregate cost contrast passes Holm correction.}
For each seed, the primary effect is the equal-weight mean of the three
task-specific normalized realized-cost AULC differences. The six Hard/Soft
$\times$ backend contrasts use ten paired seed-level units and one Holm
family, not 30 independent task--seed units. None passes. Hard--M20 has a
nominal one-sided $p=\num{find.mc.M20.hard.p}$ but
Holm $p=\num{find.mc.M20.hard.holm}$; its marginal interval does not override
the family rule (Table~\ref{tab:mc-primary}). The four prespecified
backend interactions also remain unresolved; nonsignificance is not backend
equivalence. Tables~\ref{tab:mc-absolute} and \ref{tab:mc-domain-deltas}
retain all task-specific results rather than promoting favorable cells.

\begin{table}[!t]
\centering
\caption{Complete frozen posterior-sensitivity inference. Top: DUSAL minus
\acs{bemps} normalized realized-cost AULC, averaged equally over the three
fixed tasks within each of ten seeds; negative favors DUSAL. Bottom:
MC-minus-E5 differences of those effects, not new efficacy contrasts.
Intervals are marginal paired-bootstrap 95\% CIs. Primary $p$ values are
one-sided with Holm-6; interaction $p$ values are two-sided with Holm-4.
No adjusted test rejects. The two families are separate from the original
720-run confirmation.}
\label{tab:mc-primary}
\footnotesize
\begin{tabular}{@{}llrrrr@{}}
\toprule
Backend & Method & Mean $\Delta$ & Marginal 95\% CI & Raw $p$ & Holm $p$ \\
\midrule
E5 & Hard & $\num{find.mc.E5.hard.delta}$ & $\num{find.mc.E5.hard.ci}$ & $\num{find.mc.E5.hard.p}$ & $\num{find.mc.E5.hard.holm}$ \\
E5 & Soft & $\num{find.mc.E5.soft.delta}$ & $\num{find.mc.E5.soft.ci}$ & $\num{find.mc.E5.soft.p}$ & $\num{find.mc.E5.soft.holm}$ \\
M20 & Hard & $\num{find.mc.M20.hard.delta}$ & $\num{find.mc.M20.hard.ci}$ & $\num{find.mc.M20.hard.p}$ & $\num{find.mc.M20.hard.holm}$ \\
M20 & Soft & $\num{find.mc.M20.soft.delta}$ & $\num{find.mc.M20.soft.ci}$ & $\num{find.mc.M20.soft.p}$ & $\num{find.mc.M20.soft.holm}$ \\
M50 & Hard & $\num{find.mc.M50.hard.delta}$ & $\num{find.mc.M50.hard.ci}$ & $\num{find.mc.M50.hard.p}$ & $\num{find.mc.M50.hard.holm}$ \\
M50 & Soft & $\num{find.mc.M50.soft.delta}$ & $\num{find.mc.M50.soft.ci}$ & $\num{find.mc.M50.soft.p}$ & $\num{find.mc.M50.soft.holm}$ \\
\midrule
M20--E5 & Hard & $\num{find.mc.interaction.M20.hard.delta}$ & $\num{find.mc.interaction.M20.hard.ci}$ & $\num{find.mc.interaction.M20.hard.p}$ & $\num{find.mc.interaction.M20.hard.holm}$ \\
M20--E5 & Soft & $\num{find.mc.interaction.M20.soft.delta}$ & $\num{find.mc.interaction.M20.soft.ci}$ & $\num{find.mc.interaction.M20.soft.p}$ & $\num{find.mc.interaction.M20.soft.holm}$ \\
M50--E5 & Hard & $\num{find.mc.interaction.M50.hard.delta}$ & $\num{find.mc.interaction.M50.hard.ci}$ & $\num{find.mc.interaction.M50.hard.p}$ & $\num{find.mc.interaction.M50.hard.holm}$ \\
M50--E5 & Soft & $\num{find.mc.interaction.M50.soft.delta}$ & $\num{find.mc.interaction.M50.soft.ci}$ & $\num{find.mc.interaction.M50.soft.p}$ & $\num{find.mc.interaction.M50.soft.holm}$ \\
\bottomrule
\end{tabular}
\end{table}

\begin{table}[!t]
\centering
\caption{All task--backend absolute results in the independent posterior
family. Entries are mean $\pm$ sample standard deviation of normalized
realized-cost AULC over ten seeds; lower is better. All columns use CE training.
Comparisons of acquisition methods hold the backend fixed; comparisons across
backends also change the model configuration. Per-task summaries are
descriptive, not the frozen equal-task primary estimand.}
\label{tab:mc-absolute}
\footnotesize
\begin{tabular}{@{}llrrr@{}}
\toprule
Task & Backend & \acs{bemps} & Hard & Soft \\
\midrule
Breast U2 & E5 & $\num{find.mc.breast.E5.base.mean}\pm\num{find.mc.breast.E5.base.sd}$ & $\num{find.mc.breast.E5.hard.mean}\pm\num{find.mc.breast.E5.hard.sd}$ & $\num{find.mc.breast.E5.soft.mean}\pm\num{find.mc.breast.E5.soft.sd}$ \\
 & M20 & $\num{find.mc.breast.M20.base.mean}\pm\num{find.mc.breast.M20.base.sd}$ & $\num{find.mc.breast.M20.hard.mean}\pm\num{find.mc.breast.M20.hard.sd}$ & $\num{find.mc.breast.M20.soft.mean}\pm\num{find.mc.breast.M20.soft.sd}$ \\
 & M50 & $\num{find.mc.breast.M50.base.mean}\pm\num{find.mc.breast.M50.base.sd}$ & $\num{find.mc.breast.M50.hard.mean}\pm\num{find.mc.breast.M50.hard.sd}$ & $\num{find.mc.breast.M50.soft.mean}\pm\num{find.mc.breast.M50.soft.sd}$ \\
\midrule
Retina U3 & E5 & $\num{find.mc.retina.E5.base.mean}\pm\num{find.mc.retina.E5.base.sd}$ & $\num{find.mc.retina.E5.hard.mean}\pm\num{find.mc.retina.E5.hard.sd}$ & $\num{find.mc.retina.E5.soft.mean}\pm\num{find.mc.retina.E5.soft.sd}$ \\
 & M20 & $\num{find.mc.retina.M20.base.mean}\pm\num{find.mc.retina.M20.base.sd}$ & $\num{find.mc.retina.M20.hard.mean}\pm\num{find.mc.retina.M20.hard.sd}$ & $\num{find.mc.retina.M20.soft.mean}\pm\num{find.mc.retina.M20.soft.sd}$ \\
 & M50 & $\num{find.mc.retina.M50.base.mean}\pm\num{find.mc.retina.M50.base.sd}$ & $\num{find.mc.retina.M50.hard.mean}\pm\num{find.mc.retina.M50.hard.sd}$ & $\num{find.mc.retina.M50.soft.mean}\pm\num{find.mc.retina.M50.soft.sd}$ \\
\midrule
\acs{ade} $19{:}1$ & E5 & $\num{find.mc.ade.E5.base.mean}\pm\num{find.mc.ade.E5.base.sd}$ & $\num{find.mc.ade.E5.hard.mean}\pm\num{find.mc.ade.E5.hard.sd}$ & $\num{find.mc.ade.E5.soft.mean}\pm\num{find.mc.ade.E5.soft.sd}$ \\
 & M20 & $\num{find.mc.ade.M20.base.mean}\pm\num{find.mc.ade.M20.base.sd}$ & $\num{find.mc.ade.M20.hard.mean}\pm\num{find.mc.ade.M20.hard.sd}$ & $\num{find.mc.ade.M20.soft.mean}\pm\num{find.mc.ade.M20.soft.sd}$ \\
 & M50 & $\num{find.mc.ade.M50.base.mean}\pm\num{find.mc.ade.M50.base.sd}$ & $\num{find.mc.ade.M50.hard.mean}\pm\num{find.mc.ade.M50.hard.sd}$ & $\num{find.mc.ade.M50.soft.mean}\pm\num{find.mc.ade.M50.soft.sd}$ \\
\bottomrule
\end{tabular}
\end{table}

\begin{table}[!t]
\centering
\caption{All task-specific DUSAL-minus-\acs{bemps} contrasts from
Table~\ref{tab:mc-absolute}. Negative means lower normalized realized-cost
AULC. These post-hoc CIs use 40,000 paired-seed bootstrap resamples at ten
seeds and are marginal 95\% intervals conditional on the fixed test cohort;
they do not replace the six aggregate Holm tests or
support selection of a best dataset/backend after inspection.}
\label{tab:mc-domain-deltas}
\footnotesize
\begin{tabular}{@{}lllrr@{}}
\toprule
Task & Backend & Method & Mean $\Delta$ & Marginal 95\% CI \\
\midrule
Breast U2 & E5 & Hard & $\num{find.mc.breast.E5.hard.delta}$ & $\num{find.mc.breast.E5.hard.ci}$ \\
 & & Soft & $\num{find.mc.breast.E5.soft.delta}$ & $\num{find.mc.breast.E5.soft.ci}$ \\
 & M20 & Hard & $\num{find.mc.breast.M20.hard.delta}$ & $\num{find.mc.breast.M20.hard.ci}$ \\
 & & Soft & $\num{find.mc.breast.M20.soft.delta}$ & $\num{find.mc.breast.M20.soft.ci}$ \\
 & M50 & Hard & $\num{find.mc.breast.M50.hard.delta}$ & $\num{find.mc.breast.M50.hard.ci}$ \\
 & & Soft & $\num{find.mc.breast.M50.soft.delta}$ & $\num{find.mc.breast.M50.soft.ci}$ \\
\midrule
Retina U3 & E5 & Hard & $\num{find.mc.retina.E5.hard.delta}$ & $\num{find.mc.retina.E5.hard.ci}$ \\
 & & Soft & $\num{find.mc.retina.E5.soft.delta}$ & $\num{find.mc.retina.E5.soft.ci}$ \\
 & M20 & Hard & $\num{find.mc.retina.M20.hard.delta}$ & $\num{find.mc.retina.M20.hard.ci}$ \\
 & & Soft & $\num{find.mc.retina.M20.soft.delta}$ & $\num{find.mc.retina.M20.soft.ci}$ \\
 & M50 & Hard & $\num{find.mc.retina.M50.hard.delta}$ & $\num{find.mc.retina.M50.hard.ci}$ \\
 & & Soft & $\num{find.mc.retina.M50.soft.delta}$ & $\num{find.mc.retina.M50.soft.ci}$ \\
\midrule
\acs{ade} $19{:}1$ & E5 & Hard & $\num{find.mc.ade.E5.hard.delta}$ & $\num{find.mc.ade.E5.hard.ci}$ \\
 & & Soft & $\num{find.mc.ade.E5.soft.delta}$ & $\num{find.mc.ade.E5.soft.ci}$ \\
 & M20 & Hard & $\num{find.mc.ade.M20.hard.delta}$ & $\num{find.mc.ade.M20.hard.ci}$ \\
 & & Soft & $\num{find.mc.ade.M20.soft.delta}$ & $\num{find.mc.ade.M20.soft.ci}$ \\
 & M50 & Hard & $\num{find.mc.ade.M50.hard.delta}$ & $\num{find.mc.ade.M50.hard.ci}$ \\
 & & Soft & $\num{find.mc.ade.M50.soft.delta}$ & $\num{find.mc.ade.M50.soft.ci}$ \\
\bottomrule
\end{tabular}
\end{table}

\paragraph{Initial-batch sensitivity.}
We additionally compare initial batches within this same family, using the
same ordered candidate IDs, seed blocks, and overlap definition on both axes
(Table~\ref{tab:round0-replacement}). Within a backend, changing acquisition
replaces a minority of the first batch; changing posterior configuration
replaces substantially more in these tasks. Even M20 versus M50 replaces
$\num{find.round0.M50vsM20.pooled.replacement}$ on average across the fixed
tasks and methods. This is a post-hoc descriptive result, not a test that
posterior approximation causes the efficacy null: E5--MC includes a training
change, MC supports are not a same-parent nested-draw experiment, and no
full-network retraining noise floor is measured here. Its practical implication
is narrower: reproducible acquisition requires the posterior/support policy as
well as the score formula to be specified.

\begin{table}[!t]
\centering
\caption{Same-family round-0 batch replacement. For equal-sized batches
$A,B$, replacement is $1-|A\cap B|/|A|$, not $1-$Jaccard. All saved selections
were replayed from stable descending raw scores and matched candidate IDs.
Panel A averages over three fixed tasks and ten seeds; panel B uses the same
units, stratifies by fixed acquisition method, and then averages methods in
the last column. These percentages describe selection sensitivity, not efficacy
or causal variance.}
\label{tab:round0-replacement}
\footnotesize
\begin{tabular}{@{}lrr@{}}
\toprule
\multicolumn{3}{l}{A: change acquisition, hold backend fixed} \\
Backend & Hard vs. \acs{bemps} & Soft vs. \acs{bemps} \\
\midrule
E5 & $\num{find.round0.E5.hard.replacement}$ & $\num{find.round0.E5.soft.replacement}$ \\
M20 & $\num{find.round0.M20.hard.replacement}$ & $\num{find.round0.M20.soft.replacement}$ \\
M50 & $\num{find.round0.M50.hard.replacement}$ & $\num{find.round0.M50.soft.replacement}$ \\
\bottomrule
\end{tabular}
\par\medskip
\begin{tabular}{@{}lrrrr@{}}
\toprule
\multicolumn{5}{l}{B: change backend, hold acquisition fixed} \\
Backend pair & \acs{bemps} & Hard & Soft & Mean \\
\midrule
M20 / E5 & $\num{find.round0.M20vsE5.base.replacement}$ & $\num{find.round0.M20vsE5.hard.replacement}$ & $\num{find.round0.M20vsE5.soft.replacement}$ & $\num{find.round0.M20vsE5.pooled.replacement}$ \\
M50 / E5 & $\num{find.round0.M50vsE5.base.replacement}$ & $\num{find.round0.M50vsE5.hard.replacement}$ & $\num{find.round0.M50vsE5.soft.replacement}$ & $\num{find.round0.M50vsE5.pooled.replacement}$ \\
M50 / M20 & $\num{find.round0.M50vsM20.base.replacement}$ & $\num{find.round0.M50vsM20.hard.replacement}$ & $\num{find.round0.M50vsM20.soft.replacement}$ & $\num{find.round0.M50vsM20.pooled.replacement}$ \\
\bottomrule
\end{tabular}
\end{table}

\subsection{Scope of the acquisition diagnostics}
\label{app:why-detail}

Utility augmentation modestly increases runtime in the reported ensemble runs.
Acquisition takes \num{ga.blood.time.hard.acq} seconds per round for Hard and
\num{ga.blood.time.bemps.acq} for \acs{bemps} on BloodMNIST, compared with
\num{ga.path.time.hard.acq} and \num{ga.path.time.bemps.acq} on PathMNIST.
Complete BloodMNIST runs take \num{ga.blood.time.hard.total} and
\num{ga.blood.time.bemps.total} minutes, respectively, on one GPU. These timings
describe the evaluated implementation and retraining, not general complexity.

The following diagnostics address possible explanations for the unsupported public-data improvements. They are not an exhaustive identification of causes, and descriptive agreement is distinct from a test of decision benefit.

\paragraph{Utility activity and weight.}
At the selected binary costs, first-round utility shares are \num{eshare.breast.r1p5.hard}, \num{eshare.pneumonia.r9.hard}, and \num{eshare.ade.r1p5.hard}, with nonzero contributions for \num{eshare.breast.r1p5.hard.act}, \num{eshare.pneumonia.r9.hard.act}, and \num{eshare.ade.r1p5.hard.act} of candidates. Thus inactive EVSI is not a general explanation, although it can matter at particular costs or rounds. PneumoniaMNIST at $9{:}1$ has \acs{bemps} sensitivity \num{find.op.pneumonia.sensitivity} and normalized cost \num{conf.pneumonia.hard.bemps}. Weight studies up to $\lambda=8$ do not find a reproducible improvement. This bounds the evidence for the tested weights, not every possible weighting scheme.

\paragraph{Cost asymmetry and detectable effects.}
In validation, relative cost increases with the ratio on BreastMNIST (Spearman \num{disc.trend.breast.hard.rho} for Hard and \num{disc.trend.breast.soft.rho} for Soft) and \acs{ade} Soft (\num{disc.trend.ade.soft.rho}). BreastMNIST estimates at $99{:}1$ are \num{disc.breast.r99.hard.relchg} and \num{disc.breast.r99.soft.relchg}. These exploratory trends do not support a general claim that stronger asymmetry improves utility-aware acquisition. The positive controls detect larger acquisition effects in several settings, but do not establish equivalence between DUSAL and \acs{bemps} or quantify remaining achievable improvement.

\paragraph{Update approximations and batch agreement.}
In the separate frozen-feature Laplace audit, finite-reweighting scores correlate with converged-refit gains at \num{find.refit.bemps.finite_rho}, \num{find.refit.hard.finite_rho}, and \num{find.refit.soft.finite_rho}. Independent refits correlate at \num{find.refit.bemps.replicate_rho}, \num{find.refit.hard.replicate_rho}, and \num{find.refit.soft.replicate_rho}. These are direct update-comparison diagnostics for that setting, not measurements of the deep-ensemble pipeline as a whole. Conversely, the confirmation studies' cross-arm batch overlaps compare different policies after different labels. They do not validate hypothetical updates against matched refits. The Laplace gate therefore leaves update fidelity unresolved despite improved cross-method agreement.

\paragraph{Interpretation.}
The wrong-table controls show that acquired-set divergence alone is insufficient evidence of decision benefit. Similar aggregate overlaps and composition statistics do not prove identical decision content. Backend comparisons change representation and learning choices as well as posterior approximation. Their baseline reversals are pipeline-dependent findings, not evidence that posterior fidelity uniquely determines acquisition performance. Finally, lower declared cost need not imply fewer missed cases: the unresolved BreastMNIST Soft estimate combines more false negatives with fewer false positives, while \acs{ade} Soft shows the reverse (Appendix~\ref{app:error-decomposition}). None of these diagnostics establishes clinical safety or efficacy.

\subsection{Decision opportunities and limits of extrapolation}
\label{sec:exp-where}

Theorem~\ref{thm:acquisition} identifies when Hard can add decision value: a hypothetical observation must reveal a better action on a set of reference inputs with positive deployment mass. In the binary case, updates with mass strictly on both sides of the threshold give a positive utility gap; updates confined to one action region give zero. This is a statement about the acquisition component, not a sufficient condition for better realized learning curves. Relative candidate rankings also depend on the base term, $\lambda$, the posterior, and the reference population.

Changing a cost ratio changes both the normalization and the action boundary. It need not monotonically change normalized EVSI or performance, because hypothetical updates and the available decision opportunities can change too. In the validation sweep, mean relative differences over $1{:}1$--$2{:}1$ favor DUSAL on all six dataset--variant pairs: \num{ga.sweep.low.breast.hard}, \num{ga.sweep.low.breast.soft}, \num{ga.sweep.low.pneumonia.hard}, \num{ga.sweep.low.pneumonia.soft}, \num{ga.sweep.low.ade.hard}, and \num{ga.sweep.low.ade.soft}. Over $19{:}1$--$99{:}1$, the corresponding values are \num{ga.sweep.high.breast.hard}, \num{ga.sweep.high.breast.soft}, \num{ga.sweep.high.pneumonia.hard}, \num{ga.sweep.high.pneumonia.soft}, \num{ga.sweep.high.ade.hard}, and \num{ga.sweep.high.ade.soft}. These exploratory summaries use \num{disc.nseeds} seeds; they do not establish a favorable clinical cost regime. Fresh confirmation at the selected costs does not resolve the proposed improvement.

Complete-row utility can distinguish decision problems that a column-weighted quadratic summary cannot, as P3 demonstrates. Fewer actions than outcomes are neither required by DUSAL nor proved necessary for an advantage. The grouped-action public tasks exercise this setting but do not establish a benefit. Likewise, E5's \num{find.e5.brier.reductionpct} Brier improvement over utility-only acquisition is a controlled prediction--decision trade-off, not evidence of a clinical advantage.

Future tests can target reference predictions near consequential boundaries and compare candidate rankings under directly validated hypothetical updates. Utilities should be justified externally, and endpoints fixed before evaluation. These are testable design considerations, not conditions under which the present experiments prove that DUSAL will outperform its base rule.

\subsection{Secondary-endpoint scan of the multi-action confirmation}
\label{app:ga-scan}

Every scalar the runs recorded per round was evaluated as a paired
budget-normalized \acs{aulc} contrast against \acs{bemps}. The scan is
exploratory: the confirmatory family is closed, and the no-rescue rule forbids
using these endpoints to revive it. All \num{ga.scan.n_tests} Hard and Soft
contrasts were corrected together by Holm and \num{ga.scan.holm_survivors}
survive. The wrong-table arm is shown beside them as the negative control.

\begin{table}[!t]
\centering
\caption{Secondary endpoints of the multi-action confirmation: paired relative
change against \acs{bemps} (\%) with the raw one-sided $p$ value in
parentheses; ``high-stakes share'' is two-sided. Negative favors the arm for
cost-type endpoints and positive for the others. No Hard or Soft entry survives
Holm correction over the \num{ga.scan.n_tests}-test scan.}
\label{tab:ga-scan}
\scriptsize
\begin{adjustbox}{max width=\linewidth}
\begin{tabular}{@{}l|ccc|ccc@{}}
\toprule
 & \multicolumn{3}{c|}{BloodMNIST ($n=\num{ga.blood.n}$)} & \multicolumn{3}{c}{PathMNIST ($n=\num{ga.path.n}$)} \\
Endpoint (\acs{aulc}) & Hard & Soft & Wrong table & Hard & Soft & Wrong table \\
\midrule
Recall on penalized classes & $\num{ga.blood.scan.severerecall.hard.rel}$ (\num{ga.blood.scan.severerecall.hard.p}) & $\num{ga.blood.scan.severerecall.soft.rel}$ (\num{ga.blood.scan.severerecall.soft.p}) & $\num{ga.blood.scan.severerecall.permuted.rel}$ (\num{ga.blood.scan.severerecall.permuted.p}) & $\num{ga.path.scan.severerecall.hard.rel}$ (\num{ga.path.scan.severerecall.hard.p}) & $\num{ga.path.scan.severerecall.soft.rel}$ (\num{ga.path.scan.severerecall.soft.p}) & $\num{ga.path.scan.severerecall.permuted.rel}$ (\num{ga.path.scan.severerecall.permuted.p}) \\
Net benefit & $\num{ga.blood.scan.netbenefit.hard.rel}$ (\num{ga.blood.scan.netbenefit.hard.p}) & $\num{ga.blood.scan.netbenefit.soft.rel}$ (\num{ga.blood.scan.netbenefit.soft.p}) & $\num{ga.blood.scan.netbenefit.permuted.rel}$ (\num{ga.blood.scan.netbenefit.permuted.p}) & $\num{ga.path.scan.netbenefit.hard.rel}$ (\num{ga.path.scan.netbenefit.hard.p}) & $\num{ga.path.scan.netbenefit.soft.rel}$ (\num{ga.path.scan.netbenefit.soft.p}) & $\num{ga.path.scan.netbenefit.permuted.rel}$ (\num{ga.path.scan.netbenefit.permuted.p}) \\
Accuracy & $\num{ga.blood.scan.accuracy.hard.rel}$ (\num{ga.blood.scan.accuracy.hard.p}) & $\num{ga.blood.scan.accuracy.soft.rel}$ (\num{ga.blood.scan.accuracy.soft.p}) & $\num{ga.blood.scan.accuracy.permuted.rel}$ (\num{ga.blood.scan.accuracy.permuted.p}) & $\num{ga.path.scan.accuracy.hard.rel}$ (\num{ga.path.scan.accuracy.hard.p}) & $\num{ga.path.scan.accuracy.soft.rel}$ (\num{ga.path.scan.accuracy.soft.p}) & $\num{ga.path.scan.accuracy.permuted.rel}$ (\num{ga.path.scan.accuracy.permuted.p}) \\
Macro-F1 & $\num{ga.blood.scan.macrof1.hard.rel}$ (\num{ga.blood.scan.macrof1.hard.p}) & $\num{ga.blood.scan.macrof1.soft.rel}$ (\num{ga.blood.scan.macrof1.soft.p}) & $\num{ga.blood.scan.macrof1.permuted.rel}$ (\num{ga.blood.scan.macrof1.permuted.p}) & $\num{ga.path.scan.macrof1.hard.rel}$ (\num{ga.path.scan.macrof1.hard.p}) & $\num{ga.path.scan.macrof1.soft.rel}$ (\num{ga.path.scan.macrof1.soft.p}) & $\num{ga.path.scan.macrof1.permuted.rel}$ (\num{ga.path.scan.macrof1.permuted.p}) \\
AUROC & $\num{ga.blood.scan.auroc.hard.rel}$ (\num{ga.blood.scan.auroc.hard.p}) & $\num{ga.blood.scan.auroc.soft.rel}$ (\num{ga.blood.scan.auroc.soft.p}) & $\num{ga.blood.scan.auroc.permuted.rel}$ (\num{ga.blood.scan.auroc.permuted.p}) & $\num{ga.path.scan.auroc.hard.rel}$ (\num{ga.path.scan.auroc.hard.p}) & $\num{ga.path.scan.auroc.soft.rel}$ (\num{ga.path.scan.auroc.soft.p}) & $\num{ga.path.scan.auroc.permuted.rel}$ (\num{ga.path.scan.auroc.permuted.p}) \\
AUPRC & $\num{ga.blood.scan.auprc.hard.rel}$ (\num{ga.blood.scan.auprc.hard.p}) & $\num{ga.blood.scan.auprc.soft.rel}$ (\num{ga.blood.scan.auprc.soft.p}) & $\num{ga.blood.scan.auprc.permuted.rel}$ (\num{ga.blood.scan.auprc.permuted.p}) & $\num{ga.path.scan.auprc.hard.rel}$ (\num{ga.path.scan.auprc.hard.p}) & $\num{ga.path.scan.auprc.soft.rel}$ (\num{ga.path.scan.auprc.soft.p}) & $\num{ga.path.scan.auprc.permuted.rel}$ (\num{ga.path.scan.auprc.permuted.p}) \\
Brier score & $\num{ga.blood.scan.brier.hard.rel}$ (\num{ga.blood.scan.brier.hard.p}) & $\num{ga.blood.scan.brier.soft.rel}$ (\num{ga.blood.scan.brier.soft.p}) & $\num{ga.blood.scan.brier.permuted.rel}$ (\num{ga.blood.scan.brier.permuted.p}) & $\num{ga.path.scan.brier.hard.rel}$ (\num{ga.path.scan.brier.hard.p}) & $\num{ga.path.scan.brier.soft.rel}$ (\num{ga.path.scan.brier.soft.p}) & $\num{ga.path.scan.brier.permuted.rel}$ (\num{ga.path.scan.brier.permuted.p}) \\
NLL & $\num{ga.blood.scan.nll.hard.rel}$ (\num{ga.blood.scan.nll.hard.p}) & $\num{ga.blood.scan.nll.soft.rel}$ (\num{ga.blood.scan.nll.soft.p}) & $\num{ga.blood.scan.nll.permuted.rel}$ (\num{ga.blood.scan.nll.permuted.p}) & $\num{ga.path.scan.nll.hard.rel}$ (\num{ga.path.scan.nll.hard.p}) & $\num{ga.path.scan.nll.soft.rel}$ (\num{ga.path.scan.nll.soft.p}) & $\num{ga.path.scan.nll.permuted.rel}$ (\num{ga.path.scan.nll.permuted.p}) \\
ECE & $\num{ga.blood.scan.ece.hard.rel}$ (\num{ga.blood.scan.ece.hard.p}) & $\num{ga.blood.scan.ece.soft.rel}$ (\num{ga.blood.scan.ece.soft.p}) & $\num{ga.blood.scan.ece.permuted.rel}$ (\num{ga.blood.scan.ece.permuted.p}) & $\num{ga.path.scan.ece.hard.rel}$ (\num{ga.path.scan.ece.hard.p}) & $\num{ga.path.scan.ece.soft.rel}$ (\num{ga.path.scan.ece.soft.p}) & $\num{ga.path.scan.ece.permuted.rel}$ (\num{ga.path.scan.ece.permuted.p}) \\
Realized cost (primary) & $\num{ga.blood.scan.realizedcostnorm.hard.rel}$ (\num{ga.blood.scan.realizedcostnorm.hard.p}) & $\num{ga.blood.scan.realizedcostnorm.soft.rel}$ (\num{ga.blood.scan.realizedcostnorm.soft.p}) & $\num{ga.blood.scan.realizedcostnorm.permuted.rel}$ (\num{ga.blood.scan.realizedcostnorm.permuted.p}) & $\num{ga.path.scan.realizedcostnorm.hard.rel}$ (\num{ga.path.scan.realizedcostnorm.hard.p}) & $\num{ga.path.scan.realizedcostnorm.soft.rel}$ (\num{ga.path.scan.realizedcostnorm.soft.p}) & $\num{ga.path.scan.realizedcostnorm.permuted.rel}$ (\num{ga.path.scan.realizedcostnorm.permuted.p}) \\
Realized cost, first third & $\num{ga.blood.scan.earlycost.hard.rel}$ (\num{ga.blood.scan.earlycost.hard.p}) & $\num{ga.blood.scan.earlycost.soft.rel}$ (\num{ga.blood.scan.earlycost.soft.p}) & $\num{ga.blood.scan.earlycost.permuted.rel}$ (\num{ga.blood.scan.earlycost.permuted.p}) & $\num{ga.path.scan.earlycost.hard.rel}$ (\num{ga.path.scan.earlycost.hard.p}) & $\num{ga.path.scan.earlycost.soft.rel}$ (\num{ga.path.scan.earlycost.soft.p}) & $\num{ga.path.scan.earlycost.permuted.rel}$ (\num{ga.path.scan.earlycost.permuted.p}) \\
Realized cost, last third & $\num{ga.blood.scan.latecost.hard.rel}$ (\num{ga.blood.scan.latecost.hard.p}) & $\num{ga.blood.scan.latecost.soft.rel}$ (\num{ga.blood.scan.latecost.soft.p}) & $\num{ga.blood.scan.latecost.permuted.rel}$ (\num{ga.blood.scan.latecost.permuted.p}) & $\num{ga.path.scan.latecost.hard.rel}$ (\num{ga.path.scan.latecost.hard.p}) & $\num{ga.path.scan.latecost.soft.rel}$ (\num{ga.path.scan.latecost.soft.p}) & $\num{ga.path.scan.latecost.permuted.rel}$ (\num{ga.path.scan.latecost.permuted.p}) \\
Realized cost, final round & $\num{ga.blood.scan.finalcost.hard.rel}$ (\num{ga.blood.scan.finalcost.hard.p}) & $\num{ga.blood.scan.finalcost.soft.rel}$ (\num{ga.blood.scan.finalcost.soft.p}) & $\num{ga.blood.scan.finalcost.permuted.rel}$ (\num{ga.blood.scan.finalcost.permuted.p}) & $\num{ga.path.scan.finalcost.hard.rel}$ (\num{ga.path.scan.finalcost.hard.p}) & $\num{ga.path.scan.finalcost.soft.rel}$ (\num{ga.path.scan.finalcost.soft.p}) & $\num{ga.path.scan.finalcost.permuted.rel}$ (\num{ga.path.scan.finalcost.permuted.p}) \\
High-stakes share of acquired labels & $\num{ga.blood.scan.acqhighstakesfrac.hard.rel}$ (\num{ga.blood.scan.acqhighstakesfrac.hard.p}) & $\num{ga.blood.scan.acqhighstakesfrac.soft.rel}$ (\num{ga.blood.scan.acqhighstakesfrac.soft.p}) & $\num{ga.blood.scan.acqhighstakesfrac.permuted.rel}$ (\num{ga.blood.scan.acqhighstakesfrac.permuted.p}) & $\num{ga.path.scan.acqhighstakesfrac.hard.rel}$ (\num{ga.path.scan.acqhighstakesfrac.hard.p}) & $\num{ga.path.scan.acqhighstakesfrac.soft.rel}$ (\num{ga.path.scan.acqhighstakesfrac.soft.p}) & $\num{ga.path.scan.acqhighstakesfrac.permuted.rel}$ (\num{ga.path.scan.acqhighstakesfrac.permuted.p}) \\
Most expensive error, rate & $\num{ga.blood.scan.worstcellrate.hard.rel}$ (\num{ga.blood.scan.worstcellrate.hard.p}) & $\num{ga.blood.scan.worstcellrate.soft.rel}$ (\num{ga.blood.scan.worstcellrate.soft.p}) & $\num{ga.blood.scan.worstcellrate.permuted.rel}$ (\num{ga.blood.scan.worstcellrate.permuted.p}) & $\num{ga.path.scan.worstcellrate.hard.rel}$ (\num{ga.path.scan.worstcellrate.hard.p}) & $\num{ga.path.scan.worstcellrate.soft.rel}$ (\num{ga.path.scan.worstcellrate.soft.p}) & $\num{ga.path.scan.worstcellrate.permuted.rel}$ (\num{ga.path.scan.worstcellrate.permuted.p}) \\
Any costly error, rate & $\num{ga.blood.scan.anyerrorrate.hard.rel}$ (\num{ga.blood.scan.anyerrorrate.hard.p}) & $\num{ga.blood.scan.anyerrorrate.soft.rel}$ (\num{ga.blood.scan.anyerrorrate.soft.p}) & $\num{ga.blood.scan.anyerrorrate.permuted.rel}$ (\num{ga.blood.scan.anyerrorrate.permuted.p}) & $\num{ga.path.scan.anyerrorrate.hard.rel}$ (\num{ga.path.scan.anyerrorrate.hard.p}) & $\num{ga.path.scan.anyerrorrate.soft.rel}$ (\num{ga.path.scan.anyerrorrate.soft.p}) & $\num{ga.path.scan.anyerrorrate.permuted.rel}$ (\num{ga.path.scan.anyerrorrate.permuted.p}) \\
\bottomrule
\end{tabular}
\end{adjustbox}
\end{table}

\subsection{Error decomposition: lower declared cost is not a sensitivity guarantee}
\label{app:error-decomposition}

The finite cost objective trades errors; it does not impose a hard sensitivity
constraint. We reconstruct FN and FP components from all saved confirmation
rounds and independently replay the final operating point from saved
probabilities. For fixed positive-class prevalence $\pi$ and ratio $r{:}1$,
normalized realized cost is
$[r\pi(1-\mathrm{sensitivity})+(1-\pi)(1-\mathrm{specificity})]/r$.
Integrating each term over the original label budgets exactly reconstructs
the primary AULC contrasts. Table~\ref{tab:error-decomposition} gives all six
comparisons, without changing the frozen efficacy tests.

At PneumoniaMNIST's selected $9{:}1$ cost, \acs{bemps} already has
$\num{find.op.pneumonia.sensitivity}$ budget-average sensitivity, and FP
accounts for $\num{find.op.pneumonia.fp_share}$ of its normalized cost.
High FN penalty therefore need not mean that FN dominates the residual
observed cost. BreastMNIST Soft's small favorable cost point estimate combines
more FN with fewer FP; ADE Soft shows the reverse trade-off. Neither component
change is resolved by its interval. Reporting both errors makes the assumed
cost objective interpretable without translating a cost point estimate into
fewer missed patients or clinical safety.

\begin{table}[!t]
\centering
\caption{Post-hoc error decomposition of the original 720 confirmation runs.
Entries are DUSAL-minus-\acs{bemps} differences in budget-averaged errors per
1,000 fixed test examples, with marginal 95\% paired-seed bootstrap intervals
(80 seeds, 40,000 resamples). Negative means fewer errors; all intervals
include zero. These are integrated rates, not cumulative event counts,
distinct patients, or projected hospital outcomes; ADE units are text items.
Both arms use CE training.}
\label{tab:error-decomposition}
\footnotesize
\begin{tabular}{@{}llrr@{}}
\toprule
Dataset / FN:FP & Method & $\Delta$ FN / 1,000 [95\% CI] & $\Delta$ FP / 1,000 [95\% CI] \\
\midrule
BreastMNIST $1.5{:}1$ & Hard & $\num{find.op.breast.hard.fn}\;\num{find.op.breast.hard.fnci}$ & $\num{find.op.breast.hard.fp}\;\num{find.op.breast.hard.fpci}$ \\
 & Soft & $\num{find.op.breast.soft.fn}\;\num{find.op.breast.soft.fnci}$ & $\num{find.op.breast.soft.fp}\;\num{find.op.breast.soft.fpci}$ \\
PneumoniaMNIST $9{:}1$ & Hard & $\num{find.op.pneumonia.hard.fn}\;\num{find.op.pneumonia.hard.fnci}$ & $\num{find.op.pneumonia.hard.fp}\;\num{find.op.pneumonia.hard.fpci}$ \\
 & Soft & $\num{find.op.pneumonia.soft.fn}\;\num{find.op.pneumonia.soft.fnci}$ & $\num{find.op.pneumonia.soft.fp}\;\num{find.op.pneumonia.soft.fpci}$ \\
\acs{ade} $1.5{:}1$ & Hard & $\num{find.op.ade.hard.fn}\;\num{find.op.ade.hard.fnci}$ & $\num{find.op.ade.hard.fp}\;\num{find.op.ade.hard.fpci}$ \\
 & Soft & $\num{find.op.ade.soft.fn}\;\num{find.op.ade.soft.fnci}$ & $\num{find.op.ade.soft.fp}\;\num{find.op.ade.soft.fpci}$ \\
\bottomrule
\end{tabular}
\end{table}

\clearpage
\section{Earlier Studies and Retrospective Analyses}
\label{app:historical}

The following studies document earlier choices of endpoint, training
loss and acquisition rule. We report them separately because their
protocols differ from those of the five studies in
Table~\ref{tab:studies}. In particular, agreement with a reference model
and calibration of predicted probabilities answer different questions
from the cost of decisions on held-out outcomes.

\subsection{Earlier PneumoniaMNIST replication (R-FULL)}
\label{app:rfull}

R-FULL is the frozen 20-seed PneumoniaMNIST replication that preceded the cost
search. It compares the same three arms at two research-specified ratios,
$4{:}1$ and $9{:}1$, starting from 100 labels and acquiring 1,000 labels in
batches of 50 with a fixed 1,024-point uniformly weighted reference cohort;
the 120 artifacts record acquired indices, observed labels, class and action
counts, acquisition ranks, source commit, source-content fingerprint, and the
declared cost table. It was frozen as an independent replication after an
exploratory cost sweep and is not represented as the original preregistration.
Hard has a locked two-ratio family tested by one-sided exact paired sign flips
with Holm control at $0.05$; Soft is a separately labeled secondary family;
20,000 paired-seed bootstrap resamples give the displayed two-sided marginal
percentile intervals.

\begin{table}[!t]
\centering
\caption[Outcome-identified PneumoniaMNIST R-FULL results.]{Outcome-identified PneumoniaMNIST R-FULL results. Each row contains
\num{rfull.npairs} paired seeds and reports normalized realized-cost \acs{aulc}
(lower is better). $\Delta$ is \method{} minus \acs{bemps};  relative change is
$\Delta/\text{BEMPS}$, matching Table~\ref{tab:conf-primary}; negative favors
\method{}. Intervals are two-sided marginal
(multiplicity-unadjusted) paired-bootstrap 95\% \acsp{ci}; raw $p$ values are
one-sided exact paired sign flips. Hard's Holm values belong to its locked
two-ratio primary family; Soft is a separate secondary family. Blue bold marks
favorable point-estimate direction only. Soft at $4{:}1$ is the sole marginal
interval excluding zero, but neither Holm-corrected family rejects a contrast.}
\label{tab:rfull-primary}
\small
\begin{adjustbox}{max width=\linewidth}
\begin{tabular}{@{}llrrrrrrr@{}}
\toprule
Arm & \acs{fn}:\acs{fp} & \acs{bemps} & \method{} & $\Delta$ &  Rel.\ change & 95\% \acs{ci} & Raw $p$ & Holm $p$ \\
\midrule
\hardsetting{Hard} & $4{:}1$ & $\num{rfull.hard.r4.bemps}$ & $\num{rfull.hard.r4.dusal}$ & $\favdelta{\num{rfull.hard.r4.delta}}$ & $-\num{rfull.hard.r4.relative}$ & $[\num{rfull.hard.r4.cilow},\;\num{rfull.hard.r4.cihigh}]$ & $\num{rfull.hard.r4.rawp}$ & $\num{rfull.hard.r4.holmp}$ \\
\hardsetting{Hard} & $9{:}1$ & $\num{rfull.hard.r9.bemps}$ & $\num{rfull.hard.r9.dusal}$ & $\favdelta{\num{rfull.hard.r9.delta}}$ & $-\num{rfull.hard.r9.relative}$ & $[\num{rfull.hard.r9.cilow},\;\num{rfull.hard.r9.cihigh}]$ & $\num{rfull.hard.r9.rawp}$ & $\num{rfull.hard.r9.holmp}$ \\
\softsetting{Soft} & $4{:}1$ & $\num{rfull.soft.r4.bemps}$ & $\num{rfull.soft.r4.dusal}$ & $\favdelta{\num{rfull.soft.r4.delta}}$ & $-\num{rfull.soft.r4.relative}$ & $[\num{rfull.soft.r4.cilow},\;\num{rfull.soft.r4.cihigh}]$ & $\num{rfull.soft.r4.rawp}$ & $\num{rfull.soft.r4.holmp}$ \\
\softsetting{Soft} & $9{:}1$ & $\num{rfull.soft.r9.bemps}$ & $\num{rfull.soft.r9.dusal}$ & $\favdelta{\num{rfull.soft.r9.delta}}$ & $-\num{rfull.soft.r9.relative}$ & $[\num{rfull.soft.r9.cilow},\;\num{rfull.soft.r9.cihigh}]$ & $\num{rfull.soft.r9.rawp}$ & $\num{rfull.soft.r9.holmp}$ \\
\bottomrule
\end{tabular}
\end{adjustbox}
\end{table}

All four R-FULL point estimates favor \method{} over matched \acs{bemps}, with
descriptive relative changes of
$-\num{rfull.hard.r4.relative}$ and $-\num{rfull.hard.r9.relative}$ for Hard
and $-\num{rfull.soft.r4.relative}$ and $-\num{rfull.soft.r9.relative}$ for
Soft at $4{:}1$ and $9{:}1$, respectively,
and favorable paired-seed fractions from 13/20 to 14/20. The Hard raw exact
sign-flip values are $\num{rfull.hard.r4.rawp}$ and $\num{rfull.hard.r9.rawp}$,
becoming $\num{rfull.hard.r4.holmp}$ at both ratios after its locked Holm-2
correction; the Soft values are $\num{rfull.soft.r4.rawp}$ and
$\num{rfull.soft.r9.rawp}$, becoming $\num{rfull.soft.r4.holmp}$ in its
separate Holm-2 family. Neither family rejects a contrast (0/2 each). The
consistent direction at 20 seeds is the same pattern the cost search showed on
validation, and the same $9{:}1$ cost table entered the confirmation family
through the discovery rule with \num{conf.npairs} fresh seeds, where the
relative changes are $\num{conf.pneumonia.hard.relchg}$ and
$\num{conf.pneumonia.soft.relchg}$ (Table~\ref{tab:conf-primary}). The favorable
R-FULL direction was not sustained at the larger sample. The 20-seed contrasts
remain unresolved. Figure~\ref{fig:corrected-evidence} shows these four effects
beside the update-operator agreement of Appendix~\ref{app:update-sensitivity},
the two diagnostics that together motivated the larger confirmation.

\begin{figure}[!t]
\centering
\includegraphics[width=\linewidth]{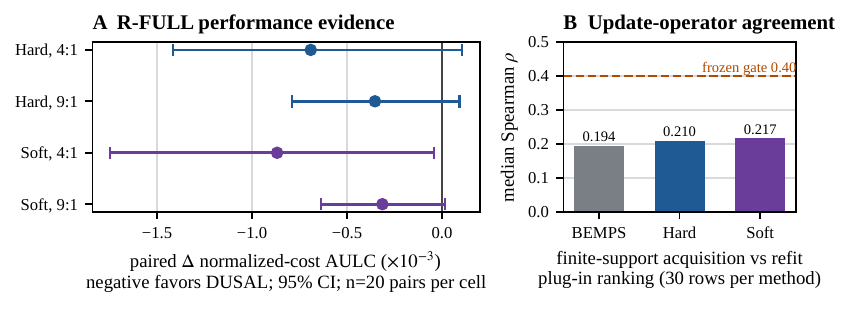}
\caption{R-FULL and update-sensitivity evidence. \textbf{Left:}
the four paired realized-cost \acs{aulc} effects from
Table~\ref{tab:rfull-primary}; negative values favor \method{} and bars are
marginal, multiplicity-unadjusted paired-bootstrap 95\% intervals. Family-wise
decisions use the Holm values in Table~\ref{tab:rfull-primary}. \textbf{Right:}
median Spearman agreement between
the exact finite-support acquisition ranking and the converged-refit Bregman
plug-in displacement ranking for \acs{bemps}, Hard, and Soft, aggregated over three
audited tasks and ten seeds per task. The dashed line is the frozen $0.40$
overall gate. The audit is provenance-valid but classified
\textsc{posterior-sensitive}; a passed integrity audit is not a passed
agreement gate, and this panel does not estimate refit expected score gain.}
\label{fig:corrected-evidence}
\end{figure}

\subsection{Retrospective matched-loss factorial under two estimands}
\label{app:matched-loss-two-estimands}

Table~\ref{tab:hard-factorial-realized-by-dataset} summarizes ten current
Bayes-value benchmarks, including \acs{ade}, using held-out normalized
realized-cost \acs{aulc}. The retrospective study crossed acquisition
$\{\text{\acs{bemps}},\text{Hard}\}$ with either \acs{ce} training or the
\acf{bh}. Its four cells are A: \acs{bemps}+\acs{ce}, B: Hard+\acs{ce},
C: \acs{bemps}+\acs{bh}, and D: Hard+\acs{bh}. Thus B--A holds \acs{ce}
fixed, while D--C holds \acs{bh} fixed; A versus C and B versus D instead
change the training loss while holding acquisition fixed. As
noted in Section~\ref{app:training-loss-corrections}, \acs{bh} has the same gradient
as quadratic/Brier training almost everywhere and is not evidence for a smooth
utility-dependent Hard training gradient. The displayed S: Soft+\acs{ce} arm comes
from the separately frozen 100-run Soft acquisition extension at $\tau=0.1$;
it is not a fifth factorial cell and reuses A as its matched control. A--D
contain 400 runs and S contains 100, with the same ten seeds per displayed
cell. Because the outcome-identified endpoint was reconstructed after these
artifacts were observed, both tables are descriptive, not confirmatory.

\begin{table}[!t]
\centering
\caption{Cross-dataset current Bayes-value results: retrospective held-out
normalized realized-cost \acs{aulc} by dataset and setting (lower is better).
Entries are mean $\pm$ sample standard deviation over ten matched seeds.  Bold
and underlining mark the lowest and second-lowest unrounded means within each
dataset; these are descriptive ranks, not significance claims.  The endpoint
was adopted after the artifacts were observed, so the table does not establish
confirmatory superiority.}
\label{tab:hard-factorial-realized-by-dataset}
\tiny
\begin{adjustbox}{max width=\linewidth}
\begin{tabular}{@{}lccccc@{}}
\toprule
Dataset & A: \acs{bemps}+\acs{ce} & \hardsetting{B: Hard+\acs{ce}} & C: \acs{bemps}+\acs{bh} & \hardsetting{D: Hard+\acs{bh}} & \softsetting{S: Soft+\acs{ce}} \\
\midrule
\acs{ade} & $\num{hf.ade.realized.A}$ & $\num{hf.ade.realized.B}$ & $\bestcell{\num{hf.ade.realized.C}}$ & $\secondcell{\num{hf.ade.realized.D}}$ & $\num{hf.ade.realized.S}$ \\
BloodMNIST & $\num{hf.bloodmnist.realized.A}$ & $\num{hf.bloodmnist.realized.B}$ & $\secondcell{\num{hf.bloodmnist.realized.C}}$ & $\bestcell{\num{hf.bloodmnist.realized.D}}$ & $\num{hf.bloodmnist.realized.S}$ \\
BreastMNIST & $\num{hf.breastmnist.realized.A}$ & $\secondcell{\num{hf.breastmnist.realized.B}}$ & $\num{hf.breastmnist.realized.C}$ & $\num{hf.breastmnist.realized.D}$ & $\bestcell{\num{hf.breastmnist.realized.S}}$ \\
DermaMNIST & $\num{hf.dermamnist.realized.A}$ & $\num{hf.dermamnist.realized.B}$ & $\bestcell{\num{hf.dermamnist.realized.C}}$ & $\secondcell{\num{hf.dermamnist.realized.D}}$ & $\num{hf.dermamnist.realized.S}$ \\
ISIC2020 & $\bestcell{\num{hf.isic2020.realized.A}}$ & $\secondcell{\num{hf.isic2020.realized.B}}$ & $\num{hf.isic2020.realized.C}$ & $\num{hf.isic2020.realized.D}$ & $\num{hf.isic2020.realized.S}$ \\
MedAbstracts & $\num{hf.medabstracts.realized.A}$ & $\num{hf.medabstracts.realized.B}$ & $\secondcell{\num{hf.medabstracts.realized.C}}$ & $\bestcell{\num{hf.medabstracts.realized.D}}$ & $\num{hf.medabstracts.realized.S}$ \\
OCTMNIST & $\num{hf.octmnist.realized.A}$ & $\bestcell{\num{hf.octmnist.realized.B}}$ & $\num{hf.octmnist.realized.C}$ & $\num{hf.octmnist.realized.D}$ & $\secondcell{\num{hf.octmnist.realized.S}}$ \\
PathMNIST & $\num{hf.pathmnist.realized.A}$ & $\num{hf.pathmnist.realized.B}$ & $\bestcell{\num{hf.pathmnist.realized.C}}$ & $\secondcell{\num{hf.pathmnist.realized.D}}$ & $\num{hf.pathmnist.realized.S}$ \\
PneumoniaMNIST & $\num{hf.pneumoniamnist.realized.A}$ & $\num{hf.pneumoniamnist.realized.B}$ & $\bestcell{\num{hf.pneumoniamnist.realized.C}}$ & $\num{hf.pneumoniamnist.realized.D}$ & $\secondcell{\num{hf.pneumoniamnist.realized.S}}$ \\
RetinaMNIST & $\secondcell{\num{hf.retinamnist.realized.A}}$ & $\num{hf.retinamnist.realized.B}$ & $\num{hf.retinamnist.realized.C}$ & $\num{hf.retinamnist.realized.D}$ & $\bestcell{\num{hf.retinamnist.realized.S}}$ \\
\bottomrule
\end{tabular}
\end{adjustbox}
\end{table}

\begin{table}[!t]
\centering
\caption{Historical fully-supervised-reference action-regret \acs{aulc} for the same
trajectories and settings (lower is better).  Each value measures the regret
of the model-selected action relative to the action selected by a separately
trained fully supervised \acs{ce} predictive, normalized by the decision scale.
That predictive is neither the true $p^*(y\mid x)$ nor an observed clinical
outcome, so this is a model-relative diagnostic rather than population or
clinical regret. Entries follow
Table~\ref{tab:hard-factorial-realized-by-dataset}.}
\label{tab:hard-factorial-reference-by-dataset}
\tiny
\begin{adjustbox}{max width=\linewidth}
\begin{tabular}{@{}lccccc@{}}
\toprule
Dataset & A: \acs{bemps}+\acs{ce} & \hardsetting{B: Hard+\acs{ce}} & C: \acs{bemps}+\acs{bh} & \hardsetting{D: Hard+\acs{bh}} & \softsetting{S: Soft+\acs{ce}} \\
\midrule
\acs{ade} & $\num{hf.ade.reference.A}$ & $\num{hf.ade.reference.B}$ & $\bestcell{\num{hf.ade.reference.C}}$ & $\secondcell{\num{hf.ade.reference.D}}$ & $\num{hf.ade.reference.S}$ \\
BloodMNIST & $\num{hf.bloodmnist.reference.A}$ & $\num{hf.bloodmnist.reference.B}$ & $\secondcell{\num{hf.bloodmnist.reference.C}}$ & $\bestcell{\num{hf.bloodmnist.reference.D}}$ & $\num{hf.bloodmnist.reference.S}$ \\
BreastMNIST & $\num{hf.breastmnist.reference.A}$ & $\secondcell{\num{hf.breastmnist.reference.B}}$ & $\num{hf.breastmnist.reference.C}$ & $\num{hf.breastmnist.reference.D}$ & $\bestcell{\num{hf.breastmnist.reference.S}}$ \\
DermaMNIST & $\bestcell{\num{hf.dermamnist.reference.A}}$ & $\num{hf.dermamnist.reference.B}$ & $\num{hf.dermamnist.reference.C}$ & $\secondcell{\num{hf.dermamnist.reference.D}}$ & $\num{hf.dermamnist.reference.S}$ \\
ISIC2020 & $\num{hf.isic2020.reference.A}$ & $\bestcell{\num{hf.isic2020.reference.B}}$ & $\num{hf.isic2020.reference.C}$ & $\num{hf.isic2020.reference.D}$ & $\secondcell{\num{hf.isic2020.reference.S}}$ \\
MedAbstracts & $\num{hf.medabstracts.reference.A}$ & $\num{hf.medabstracts.reference.B}$ & $\secondcell{\num{hf.medabstracts.reference.C}}$ & $\bestcell{\num{hf.medabstracts.reference.D}}$ & $\num{hf.medabstracts.reference.S}$ \\
OCTMNIST & $\num{hf.octmnist.reference.A}$ & $\num{hf.octmnist.reference.B}$ & $\secondcell{\num{hf.octmnist.reference.C}}$ & $\bestcell{\num{hf.octmnist.reference.D}}$ & $\num{hf.octmnist.reference.S}$ \\
PathMNIST & $\num{hf.pathmnist.reference.A}$ & $\num{hf.pathmnist.reference.B}$ & $\bestcell{\num{hf.pathmnist.reference.C}}$ & $\secondcell{\num{hf.pathmnist.reference.D}}$ & $\num{hf.pathmnist.reference.S}$ \\
PneumoniaMNIST & $\num{hf.pneumoniamnist.reference.A}$ & $\num{hf.pneumoniamnist.reference.B}$ & $\secondcell{\num{hf.pneumoniamnist.reference.C}}$ & $\bestcell{\num{hf.pneumoniamnist.reference.D}}$ & $\num{hf.pneumoniamnist.reference.S}$ \\
RetinaMNIST & $\num{hf.retinamnist.reference.A}$ & $\num{hf.retinamnist.reference.B}$ & $\bestcell{\num{hf.retinamnist.reference.C}}$ & $\secondcell{\num{hf.retinamnist.reference.D}}$ & $\num{hf.retinamnist.reference.S}$ \\
\bottomrule
\end{tabular}
\end{adjustbox}
\end{table}

The lowest descriptive mean varies across datasets and settings; no one arm
dominates this retrospective overview. Tables~\ref{tab:hard-factorial-realized-by-dataset}
and~\ref{tab:hard-factorial-reference-by-dataset} summarize the same
trajectories, not independent replications.  The leading two descriptive ranks
change between estimands on DermaMNIST, ISIC2020, OCTMNIST, PneumoniaMNIST, and
RetinaMNIST. The outcome-based realized-cost endpoint and the model-relative
reference-action diagnostic therefore answer different questions.

\subsection{Retrospective R-CORE analysis}

R-CORE's frozen endpoint used the fully supervised reference-model proxy. The
240 raw artifacts are complete; the recorded ``blocked'' state came from an
analysis import failure, not a failed scientific audit. We reconstructed the
outcome-identified endpoint from every stored round. Because that correction
was made after observing the artifacts, Table~\ref{tab:rcore-absolute} is
descriptive, and the paired tests are two-sided rather than a new superiority
family.

\begin{table}[!t]
\centering
\caption{R-CORE retrospective normalized realized-cost \acs{aulc}, mean $\pm$
standard deviation over 20 seeds. All arms use \acs{ce}. Lower is better. These
absolute summaries include every frozen arm and do not confer confirmatory
status on the corrected endpoint.}
\label{tab:rcore-absolute}
\small
\begin{adjustbox}{max width=\linewidth}
\begin{tabular}{@{}lrrrrrr@{}}
\toprule
Task & Random & Entropy & \acs{bald} & \acs{bemps} & Hard & Soft \\
\midrule
Breast U2 & $.15345\pm.03850$ & $.12970\pm.02109$ & $.13182\pm.02810$ & $.13647\pm.01910$ & $.14022\pm.01950$ & $.13623\pm.01680$ \\
Retina U3 & $.08616\pm.00724$ & $.08975\pm.01120$ & $.08963\pm.00732$ & $.09067\pm.00986$ & $.09038\pm.00802$ & $.09083\pm.00759$ \\
\bottomrule
\end{tabular}
\end{adjustbox}
\end{table}

Against \acs{bemps}, Hard's paired mean differences are $+0.003752$ on Breast
(95\% \acs{ci} $[-0.007326,0.014258]$) and $-0.000293$ on Retina
($[-0.002017,0.001464]$). Soft's are $-0.000241$
($[-0.010172,0.010218]$) and $+0.000155$
($[-0.002026,0.002431]$), respectively. All retrospective Holm-adjusted
two-sided sign-flip values equal 1.0. The Breast Hard contrast changes
direction relative to the old reference-predictive proxy, illustrating why the
proxy cannot be treated as the public-data estimand. On Retina U3, random
sampling has the lowest descriptive mean among all six arms. On Breast U2,
entropy sampling has the lowest mean and Hard the second-highest. These
differences are unresolved at this seed count: the Breast paired-difference
standard deviation implies a relative \acs{mde} near 10\% at 20 seeds. The
table therefore establishes neither a reliable ranking of the six methods
nor an advantage of \acs{bemps} over these simpler controls.

\subsection{Historical raw-calibration gains: a distinct training-pipeline finding}
\label{app:legacy-calibration}

\paragraph{Historical pipeline.}
The earliest diagonal-quadratic pipeline produced lower raw calibration error
on several datasets. We report this observation separately from the current
acquisition tests and call the archived pipeline \emph{Legacy-Q}. It uses the superseded
diagonal-quadratic acquisition and a weighted quadratic proper-score training
loss ($\lambda_{\rm acq}=1$, $\lambda_{\rm loss}=2$). Its comparators are
random acquisition with CE, quadratic \acs{bemps} with CE, and \acs{bemps}
with class-weighted CE. The comparison therefore changes training as well as
acquisition; the observed calibration gap cannot be assigned to acquisition
alone. Both unweighted CE and Brier scoring are strictly proper, so this is
not a proper-versus-improper explanation of the CE comparison.

\paragraph{Endpoint and retrospective reconstruction.}
We use all ten datasets from the original core suite and the intersection of
available seeds across the four specified arms within each dataset
(\num{legacycal.core.nruns} runs). Extra runs in only one arm do not enlarge
its effective sample. Raw top-label \acs{ece} uses the ensemble-mean
prediction: with 15 equal-width confidence bins, it is the sum of bin mass
times the absolute difference between bin accuracy and mean confidence. No
post-hoc calibration is applied. Each trajectory's ECE AULC is its trapezoidal
integral over labelled-set size divided by the budget span; the final-round
ECE is a separate endpoint. We reconstruct the former from all saved round
metrics and replay the latter from saved predictions.

\paragraph{Calibration improves during learning, but not on every task or endpoint.}
Legacy-Q has lower mean ECE AULC than \acs{bemps}+CE on
\num{legacycal.aulc.lower_count} of \num{legacycal.datasets} datasets
(Table~\ref{tab:legacy-ece-aulc}). The reductions on PathMNIST, DermaMNIST,
and \acs{ade} are respectively \num{legacycal.pathmnist.aulc.redpct}\%,
\num{legacycal.dermamnist.aulc.redpct}\%, and
\num{legacycal.ade.aulc.redpct}\% relative to the paired baseline mean.
These quantify observed differences in raw confidence--accuracy
agreement, not percentage-point changes in predictive accuracy. The final
endpoint favors Legacy-Q on \num{legacycal.final.lower_count} datasets;
Table~\ref{tab:legacy-ece-final} retains every dataset and all four arms,
including reversals. Figure~\ref{fig:legacy-calibration} directly compares
the two endpoints without choosing the more favorable one for each dataset.

\begin{table}[!t]
\centering
\caption{Historical raw ECE AULC, not current Bayes-value acquisition.
Entries are mean $\pm$ sample standard deviation over the common seeds shown
in $n$; lower is better. Random/\acs{bemps} use CE, WCE is \acs{bemps}
with class-weighted CE, and Legacy-Q uses the archived weighted quadratic
training loss. Bold denotes the lowest unrounded mean among these four
pipelines within a row, not significance or superiority to all training
objectives. Relative reduction is
$100(\overline{\mathrm{BEMPS}}-\overline{\mathrm{Legacy\mbox{-}Q}})/
\overline{\mathrm{BEMPS}}$; negative means worse. Executable-source identity
is unverified for this historical corpus.}
\label{tab:legacy-ece-aulc}
\footnotesize
\begin{adjustbox}{max width=\linewidth}
\begin{tabular}{@{}lrrrrrr@{}}
\toprule
Dataset & $n$ & Random+CE & \acs{bemps}+CE & WCE & Legacy-Q & Reduction (\%) \\
\midrule
PathMNIST & \num{legacycal.pathmnist.n} & $\num{legacycal.pathmnist.random.aulc.cell}$ & $\num{legacycal.pathmnist.bemps.aulc.cell}$ & $\num{legacycal.pathmnist.wce.aulc.cell}$ & $\num{legacycal.pathmnist.legacy.aulc.cell}$ & $\num{legacycal.pathmnist.aulc.redpct}$ \\
OCTMNIST & \num{legacycal.octmnist.n} & $\num{legacycal.octmnist.random.aulc.cell}$ & $\num{legacycal.octmnist.bemps.aulc.cell}$ & $\num{legacycal.octmnist.wce.aulc.cell}$ & $\num{legacycal.octmnist.legacy.aulc.cell}$ & $\num{legacycal.octmnist.aulc.redpct}$ \\
DermaMNIST & \num{legacycal.dermamnist.n} & $\num{legacycal.dermamnist.random.aulc.cell}$ & $\num{legacycal.dermamnist.bemps.aulc.cell}$ & $\num{legacycal.dermamnist.wce.aulc.cell}$ & $\num{legacycal.dermamnist.legacy.aulc.cell}$ & $\num{legacycal.dermamnist.aulc.redpct}$ \\
BloodMNIST & \num{legacycal.bloodmnist.n} & $\num{legacycal.bloodmnist.random.aulc.cell}$ & $\num{legacycal.bloodmnist.bemps.aulc.cell}$ & $\num{legacycal.bloodmnist.wce.aulc.cell}$ & $\num{legacycal.bloodmnist.legacy.aulc.cell}$ & $\num{legacycal.bloodmnist.aulc.redpct}$ \\
RetinaMNIST & \num{legacycal.retinamnist.n} & $\num{legacycal.retinamnist.random.aulc.cell}$ & $\num{legacycal.retinamnist.bemps.aulc.cell}$ & $\num{legacycal.retinamnist.wce.aulc.cell}$ & $\num{legacycal.retinamnist.legacy.aulc.cell}$ & $\num{legacycal.retinamnist.aulc.redpct}$ \\
BreastMNIST & \num{legacycal.breastmnist.n} & $\num{legacycal.breastmnist.random.aulc.cell}$ & $\num{legacycal.breastmnist.bemps.aulc.cell}$ & $\num{legacycal.breastmnist.wce.aulc.cell}$ & $\num{legacycal.breastmnist.legacy.aulc.cell}$ & $\num{legacycal.breastmnist.aulc.redpct}$ \\
ISIC2020 & \num{legacycal.isic2020.n} & $\num{legacycal.isic2020.random.aulc.cell}$ & $\num{legacycal.isic2020.bemps.aulc.cell}$ & $\num{legacycal.isic2020.wce.aulc.cell}$ & $\num{legacycal.isic2020.legacy.aulc.cell}$ & $\num{legacycal.isic2020.aulc.redpct}$ \\
PneumoniaMNIST & \num{legacycal.pneumoniamnist.n} & $\num{legacycal.pneumoniamnist.random.aulc.cell}$ & $\num{legacycal.pneumoniamnist.bemps.aulc.cell}$ & $\num{legacycal.pneumoniamnist.wce.aulc.cell}$ & $\num{legacycal.pneumoniamnist.legacy.aulc.cell}$ & $\num{legacycal.pneumoniamnist.aulc.redpct}$ \\
\acs{ade} & \num{legacycal.ade.n} & $\num{legacycal.ade.random.aulc.cell}$ & $\num{legacycal.ade.bemps.aulc.cell}$ & $\num{legacycal.ade.wce.aulc.cell}$ & $\num{legacycal.ade.legacy.aulc.cell}$ & $\num{legacycal.ade.aulc.redpct}$ \\
MedAbstracts & \num{legacycal.medabstracts.n} & $\num{legacycal.medabstracts.random.aulc.cell}$ & $\num{legacycal.medabstracts.bemps.aulc.cell}$ & $\num{legacycal.medabstracts.wce.aulc.cell}$ & $\num{legacycal.medabstracts.legacy.aulc.cell}$ & $\num{legacycal.medabstracts.aulc.redpct}$ \\
\bottomrule
\end{tabular}
\end{adjustbox}
\end{table}

\begin{table}[!t]
\centering
\caption{Historical final-round raw ECE on exactly the same runs and common
seeds as Table~\ref{tab:legacy-ece-aulc}. Mean $\pm$ sample standard deviation;
lower is better. Bold is a within-row descriptive rank among four pipelines,
not an inferential claim. This table reports the terminal prediction, whereas
the preceding table summarizes calibration throughout the label budget.}
\label{tab:legacy-ece-final}
\footnotesize
\begin{adjustbox}{max width=\linewidth}
\begin{tabular}{@{}lrrrrr@{}}
\toprule
Dataset & Random+CE & \acs{bemps}+CE & WCE & Legacy-Q & Reduction (\%) \\
\midrule
PathMNIST & $\num{legacycal.pathmnist.random.final.cell}$ & $\num{legacycal.pathmnist.bemps.final.cell}$ & $\num{legacycal.pathmnist.wce.final.cell}$ & $\num{legacycal.pathmnist.legacy.final.cell}$ & $\num{legacycal.pathmnist.final.redpct}$ \\
OCTMNIST & $\num{legacycal.octmnist.random.final.cell}$ & $\num{legacycal.octmnist.bemps.final.cell}$ & $\num{legacycal.octmnist.wce.final.cell}$ & $\num{legacycal.octmnist.legacy.final.cell}$ & $\num{legacycal.octmnist.final.redpct}$ \\
DermaMNIST & $\num{legacycal.dermamnist.random.final.cell}$ & $\num{legacycal.dermamnist.bemps.final.cell}$ & $\num{legacycal.dermamnist.wce.final.cell}$ & $\num{legacycal.dermamnist.legacy.final.cell}$ & $\num{legacycal.dermamnist.final.redpct}$ \\
BloodMNIST & $\num{legacycal.bloodmnist.random.final.cell}$ & $\num{legacycal.bloodmnist.bemps.final.cell}$ & $\num{legacycal.bloodmnist.wce.final.cell}$ & $\num{legacycal.bloodmnist.legacy.final.cell}$ & $\num{legacycal.bloodmnist.final.redpct}$ \\
RetinaMNIST & $\num{legacycal.retinamnist.random.final.cell}$ & $\num{legacycal.retinamnist.bemps.final.cell}$ & $\num{legacycal.retinamnist.wce.final.cell}$ & $\num{legacycal.retinamnist.legacy.final.cell}$ & $\num{legacycal.retinamnist.final.redpct}$ \\
BreastMNIST & $\num{legacycal.breastmnist.random.final.cell}$ & $\num{legacycal.breastmnist.bemps.final.cell}$ & $\num{legacycal.breastmnist.wce.final.cell}$ & $\num{legacycal.breastmnist.legacy.final.cell}$ & $\num{legacycal.breastmnist.final.redpct}$ \\
ISIC2020 & $\num{legacycal.isic2020.random.final.cell}$ & $\num{legacycal.isic2020.bemps.final.cell}$ & $\num{legacycal.isic2020.wce.final.cell}$ & $\num{legacycal.isic2020.legacy.final.cell}$ & $\num{legacycal.isic2020.final.redpct}$ \\
PneumoniaMNIST & $\num{legacycal.pneumoniamnist.random.final.cell}$ & $\num{legacycal.pneumoniamnist.bemps.final.cell}$ & $\num{legacycal.pneumoniamnist.wce.final.cell}$ & $\num{legacycal.pneumoniamnist.legacy.final.cell}$ & $\num{legacycal.pneumoniamnist.final.redpct}$ \\
\acs{ade} & $\num{legacycal.ade.random.final.cell}$ & $\num{legacycal.ade.bemps.final.cell}$ & $\num{legacycal.ade.wce.final.cell}$ & $\num{legacycal.ade.legacy.final.cell}$ & $\num{legacycal.ade.final.redpct}$ \\
MedAbstracts & $\num{legacycal.medabstracts.random.final.cell}$ & $\num{legacycal.medabstracts.bemps.final.cell}$ & $\num{legacycal.medabstracts.wce.final.cell}$ & $\num{legacycal.medabstracts.legacy.final.cell}$ & $\num{legacycal.medabstracts.final.redpct}$ \\
\bottomrule
\end{tabular}
\end{adjustbox}
\end{table}

\begin{figure}[!t]
\centering
\includegraphics[width=\linewidth]{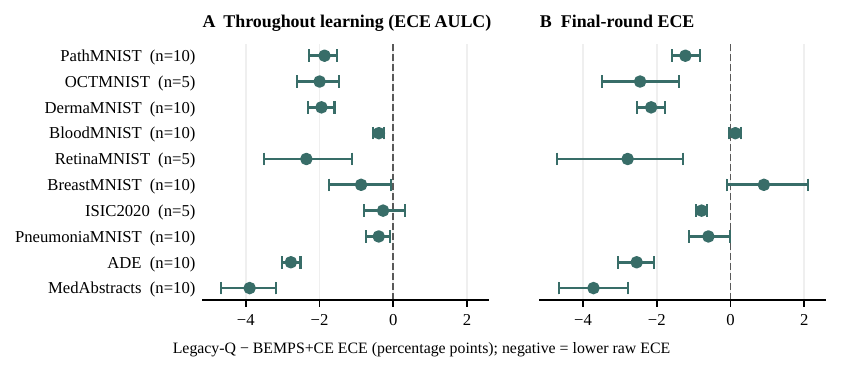}
\caption{Historical raw-calibration differences across all ten core datasets.
Points are Legacy-Q minus \acs{bemps}+CE ECE in percentage points
($100\Delta$, not relative reduction); negative favors Legacy-Q.
The panels separate budget-normalized AULC from final-round ECE. Error bars
are post-hoc marginal 95\% paired-seed bootstrap intervals (40,000 resamples),
conditional on the recorded test cohorts. They do not adjust for multiplicity
or quantify historical environment/source uncertainty, and are not current
Hard/Soft efficacy tests. Dataset order is fixed across panels, not ranked by
effect size.}
\label{fig:legacy-calibration}
\end{figure}

\paragraph{Recorded training and acquisition controls.}
The archived component controls hold either the acquisition or the training
objective fixed in their recorded configurations
(Table~\ref{tab:legacy-ece-controls}). On PathMNIST, \acs{bemps}+CE and
Legacy-Q acquisition+CE yield ECE AULCs
$\num{legacycal.decomp.pathmnist.bemps.aulc.mean}$ and
$\num{legacycal.decomp.pathmnist.dace.aulc.mean}$, whereas switching to the
legacy loss at fixed \acs{bemps} acquisition yields
$\num{legacycal.decomp.pathmnist.badl.aulc.mean}$. This supports reading the
historical result as a training-pipeline calibration finding rather than a
large acquisition effect. The weighted-quadratic versus unweighted-Brier
contrast has mixed directions across tasks: the result is not evidence that
utility curvature uniquely improves calibration. These are retrospective
contrasts of recorded runs, not source-verified causal components.

\begin{table}[!t]
\centering
\caption{Historical ECE AULC controls on common seeds within each dataset.
Entries are paired mean differences; negative means lower ECE. ``Acq@CE''
switches \acs{bemps} to legacy acquisition with CE fixed; ``Acq@QL'' makes
the same switch with the legacy quadratic loss (QL) fixed. ``QL--CE'' compares
QL with CE at fixed \acs{bemps} acquisition. ``QL--Brier'' changes
training curvature from $\lambda_{\rm loss}=0$ to 2 under legacy acquisition.
The last column is not a Hard/Soft comparison. Source identity remains
unverified; no cell is promoted to a new significant or causal effect.}
\label{tab:legacy-ece-controls}
\footnotesize
\begin{tabular}{@{}lrrrr@{}}
\toprule
Dataset & Acq@CE & Acq@QL & QL--CE & QL--Brier \\
\midrule
PathMNIST & $\num{legacycal.decomp.pathmnist.acq_ce.aulc.delta}$ & $\num{legacycal.decomp.pathmnist.acq_dl.aulc.delta}$ & $\num{legacycal.decomp.pathmnist.loss_bemps.aulc.delta}$ & $\num{legacycal.decomp.pathmnist.curvature.aulc.delta}$ \\
OCTMNIST & $\num{legacycal.decomp.octmnist.acq_ce.aulc.delta}$ & $\num{legacycal.decomp.octmnist.acq_dl.aulc.delta}$ & $\num{legacycal.decomp.octmnist.loss_bemps.aulc.delta}$ & $\num{legacycal.decomp.octmnist.curvature.aulc.delta}$ \\
DermaMNIST & $\num{legacycal.decomp.dermamnist.acq_ce.aulc.delta}$ & $\num{legacycal.decomp.dermamnist.acq_dl.aulc.delta}$ & $\num{legacycal.decomp.dermamnist.loss_bemps.aulc.delta}$ & $\num{legacycal.decomp.dermamnist.curvature.aulc.delta}$ \\
BloodMNIST & $\num{legacycal.decomp.bloodmnist.acq_ce.aulc.delta}$ & $\num{legacycal.decomp.bloodmnist.acq_dl.aulc.delta}$ & $\num{legacycal.decomp.bloodmnist.loss_bemps.aulc.delta}$ & $\num{legacycal.decomp.bloodmnist.curvature.aulc.delta}$ \\
RetinaMNIST & $\num{legacycal.decomp.retinamnist.acq_ce.aulc.delta}$ & $\num{legacycal.decomp.retinamnist.acq_dl.aulc.delta}$ & $\num{legacycal.decomp.retinamnist.loss_bemps.aulc.delta}$ & $\num{legacycal.decomp.retinamnist.curvature.aulc.delta}$ \\
BreastMNIST & $\num{legacycal.decomp.breastmnist.acq_ce.aulc.delta}$ & $\num{legacycal.decomp.breastmnist.acq_dl.aulc.delta}$ & $\num{legacycal.decomp.breastmnist.loss_bemps.aulc.delta}$ & $\num{legacycal.decomp.breastmnist.curvature.aulc.delta}$ \\
ISIC2020 & $\num{legacycal.decomp.isic2020.acq_ce.aulc.delta}$ & $\num{legacycal.decomp.isic2020.acq_dl.aulc.delta}$ & $\num{legacycal.decomp.isic2020.loss_bemps.aulc.delta}$ & $\num{legacycal.decomp.isic2020.curvature.aulc.delta}$ \\
PneumoniaMNIST & $\num{legacycal.decomp.pneumoniamnist.acq_ce.aulc.delta}$ & $\num{legacycal.decomp.pneumoniamnist.acq_dl.aulc.delta}$ & $\num{legacycal.decomp.pneumoniamnist.loss_bemps.aulc.delta}$ & $\num{legacycal.decomp.pneumoniamnist.curvature.aulc.delta}$ \\
\acs{ade} & $\num{legacycal.decomp.ade.acq_ce.aulc.delta}$ & $\num{legacycal.decomp.ade.acq_dl.aulc.delta}$ & $\num{legacycal.decomp.ade.loss_bemps.aulc.delta}$ & $\num{legacycal.decomp.ade.curvature.aulc.delta}$ \\
MedAbstracts & $\num{legacycal.decomp.medabstracts.acq_ce.aulc.delta}$ & $\num{legacycal.decomp.medabstracts.acq_dl.aulc.delta}$ & $\num{legacycal.decomp.medabstracts.loss_bemps.aulc.delta}$ & $\num{legacycal.decomp.medabstracts.curvature.aulc.delta}$ \\
\bottomrule
\end{tabular}
\end{table}

\paragraph{Interpretation.}
When a workflow consumes probabilities without a separate recalibration step,
raw confidence--accuracy agreement is a distinct empirical objective from
acquisition efficiency or realized decision cost. The archived results show
that training-objective choice can accompany appreciable improvements in that
quantity; they motivate testing training and acquisition as separate components.
Top-label ECE alone does not establish class-specific calibration, lower
false-negative rates, or clinical benefit. Nor do these tables establish
superiority to all training losses or to a properly held-out recalibrated
baseline. Earlier evaluation-set-fitted foils do not provide that comparison.

\paragraph{Provenance boundary.}
All historical numbers here are retrospective. Stored configuration fields
identify the intended pipeline, but the original records lack a verifiable
source-commit/content-fingerprint pair; matching round-0 metrics cannot repair
that omission. Recorded worker/configuration differences also preclude treating
every historical contrast as a fully controlled intervention. The new script
\texttt{scripts/gen\_numbers\_legacy\_calibration.py} records present-day
result/prediction hashes and recomputes the metrics; this verifies numerical
reconstruction, not execution provenance. We retain the raw-ECE results as
historical observations without carrying over their earlier significance
labels or treating them as evidence for the current method.

\subsection{Training-loss and mechanism-diagnostic corrections}
\label{app:training-loss-corrections}

The literal Hard Bayes-value Savage loss contains an action-dependent affine
term, but its gradient with respect to predicted probabilities equals the
quadratic/Brier gradient almost everywhere. Consequently the historical
Hard-factorial C/D arms test Brier-like versus \acs{ce} training; they do not identify
a utility-tailored Hard training gradient or a ``complete utility-tailored
pipeline.'' Soft's utility-dependent curvature permits a differentiable,
matched training-loss experiment in future work.

Hard and Soft diagnostics must also remain semantically disjoint. For Hard,
the non-base acquisition contribution is literal \acs{evsi} and licenses
$\Reg_U(q;p)\leq(\Ldec/\lambda)D_{H,U,\lambda}(p,q)$. For finite-temperature
Soft, the contribution is $\lambda\tau\KL$ between soft action
distributions; it is neither clinical regret nor \acs{evsi}, and the Hard sharp bound
does not apply. Hypothetical outcomes are enumerated exactly. Reference
uncertainty is therefore computed across the $R$ reference units after summing
over outcomes. Uniform cohorts use the ordinary reference-unit \acf{se};
future boundary-mixture cohorts use the mixture ratio estimator's influence
function, while Kish effective sample size is descriptive only. The old
$K\times R$ pseudo-sample \acs{se} was anticonservative. Historical
Soft \texttt{evsi\_*} labels and Hard/Soft \texttt{frac\_pos}/\acs{se} values are not
pooled with corrected diagnostics; the round-0 \acs{evsi} share and activation
rate of Table~\ref{tab:eshare-sel} are computed from stored acquisition traces
and do not require the unstored per-round member predictives.

For the same fixed-potential reason, an automatically calibrated Soft
temperature is resolved from the initial posterior/reference cohort once and
then frozen for the run. Re-solving $\tau$ each round would define a changing
potential $G_n$ and fall outside the acquisition and convergence statements.
All historical $\tau$ sweeps remain exploratory sensitivity analyses; no
temperature is selected after inspection. The cost-search and confirmation
manifests fixed $\tau=0.05$ before execution.

\FloatBarrier
\section{Evidence and Reproducibility}
\label{app:provenance}
\subsection{Artifact verification and study scope}

Table~\ref{tab:evidence-ledger} reports the checks recorded for each study.
For the current Bayes-value method, these checks required the full-row
implementation in the recorded source revision and agreement with the
manifest on method, score, cost orientation, label schedule, posterior
policy, reference cohort and code fingerprint. They did not test sentence
independence across \acs{ade} partitions (Appendix~\ref{app:data}).
The original \acs{ade} cache and complete grouped-action cost tables were
unavailable for independent rechecking in this revision
(Appendix~\ref{sec:exp-grouped}). The historical calibration analysis reconstructs recorded
metrics but cannot verify the original executable source. We report it as
evidence about the earlier pipeline, separate from current acquisition results.

\begin{table}[!t]
\centering
\caption{Study inventory and verification status. ``PASS'' records that the declared
files and numerical identities passed the original study checks; inferential status
is reported separately. The 2,000
historical current Bayes-value trajectories can be re-expressed on held-out
realized cost without \acf{gpu} reruns. The 3,225 legacy artifacts use
superseded score maps, mixed protocols, or inadequate executable provenance and
are excluded from current-method claims.}
\label{tab:evidence-ledger}
\scriptsize
\begin{adjustbox}{max width=\linewidth}
\begin{tabular}{@{}p{.28\linewidth}rrlp{.36\linewidth}@{}}
\toprule
Corpus & Units & Artifacts & Audit/role & Licensed conclusion \\
\midrule
Exact mechanisms E0--E4 & $\num{exact.e0e4.units}$ & 1 & PASS, exact & Algebra, invariances, and constructed rankings \\
Finite-world/selector E5--E6/P3 & \num{exact.extension.rows} rows & 1 & PASS, constructed & Prediction--decision trade-off, full-row policies, artificial batch coverage \\
Cost discovery (validation only) & \num{disc.nseeds} paired seeds, \num{disc.ncells} cells & \num{disc.nruns} & PASS; exploratory selection, test sealed & Per-dataset cost selection; no test-set claim \\
Fresh-seed confirmation & \num{conf.npairs} paired seeds, \num{conf.family} contrasts & \num{conf.nartifacts} & PASS; primary Holm family & \num{conf.supported}/\num{conf.family} supported; bounded null; no-rescue rule in force \\
$\lambda$ mechanism studies & 20+80 paired seeds & \num{lam.ade.nruns}+\num{lam.breast.nruns} & registered exploratory; separate environment & No reproducible improvement in two registered Hard-weight studies; never pooled with the family \\
R-FULL Pneumonia replication & 20 paired seeds & 120 & PASS integrity; Hard 0/2, Soft 0/2 & Favorable point estimates at 20 seeds; not sustained at 80 \\
Binary replication with controls & \num{bpc.n} paired seeds, 3 tasks & \num{bpc.nruns} & PASS; separate Holm family & \num{bpc.supported}/\num{bpc.family} supported; confirmed positive-control benefit on two of three tasks \\
Multi-action confirmation & \num{ga.blood.n}, \num{ga.path.n} paired seeds & \num{ga.nruns} & PASS; separate Holm family & \num{ga.supported}/\num{ga.family} supported; similar outcomes under wrong-table and true-table acquisition \\
Laplace-posterior confirmation & \num{fa.blood.n}, \num{fa.ade.n}, \num{fa.path.n} paired seeds & \num{fa.nruns} & PASS; separate Holm family & \num{fa.supported}/\num{fa.family} supported; one task exploratory after its gate \\
Batch rule & \num{div.blood.n}, \num{div.path.n}, \num{div.pneumonia.n}, \num{div.ade.n} paired seeds & \num{div.nruns} & PASS; two Holm families of \num{div.family} & \num{div.supported}/\num{div.family} supported in each; paired with stored top-$b$ runs after reproduction checks \\
Bregman refit sensitivity & 270 rows & 30 blocks & PASS; \textsc{posterior-sensitive} & Plug-in update agreement, not refit acquisition or efficacy \\
Direct-Q refit sensitivity & 360 rows & 30 blocks & PASS; \textsc{refit-mc-sensitive} & Direct potential gain and A/B refit replication; limited to frozen last-layer models \\
Posterior-backend sensitivity & 10 seeds, 3 tasks & \num{find.mc.runs} & PASS; separate Holm family & 0/6 supported; independent execution with disclosed stage-order deviation \\
R-CORE S1 & 20 paired seeds & 240 & PASS; retrospective & Descriptive realized-cost summaries only \\
Hard-factorial & 10 paired seeds, 10 tasks & 400 & PASS; retrospective & Acquisition sensitivity; Hard-score training is Brier-gradient-equivalent \\
Initial Soft and $\tau$ extension & 10 paired seeds, 10 tasks & 100+300 & PASS; exploratory & Temperature sensitivity; no confirmatory replacement \\
Breast and three-task cost sweeps & 20 paired seeds & 300+900 & PASS; exploratory & Cost sensitivity; no post hoc primary \\
Superseded diagonal/mixed corpus & -- & 3,225 & excluded & No current Hard/Soft claim \\
Historical calibration subset & \num{legacycal.datasets} tasks, paired seeds & \num{legacycal.core.nruns} core runs & retrospective; source-unverified & Raw ECE of the earlier pipeline only; additional loss controls in Appendix~\ref{app:legacy-calibration} \\
\bottomrule
\end{tabular}
\end{adjustbox}
\end{table}

The five retrospective studies of the current Bayes-value method contain 2,000 trajectories;
with R-CORE they total 2,240. Every round stores a finite expected utility
(EU), a positive decision scale, and a label budget, so normalized realized-cost
\acs{aulc} is reconstructed as $-\mathrm{EU}/\Ldec$ without refitting. This endpoint
correction was made after those artifacts were observed. Their exhaustive
cell summaries and input-file hashes are recorded in the machine-readable
\texttt{dusal\_current\_bv\_realized\_cost\_reanalysis\_v1} supplement; they
remain exploratory and separate from the frozen confirmation family.
The frozen files contain Python's nonstandard not-a-number (\texttt{NaN}) token for unavailable
ancillary metrics; the audit records all such tokens and separately requires
every quantity consumed by the corrected analysis to be finite.

\subsection{Provenance and rerun boundary}

Table~\ref{tab:provenance} records the code revision and source-content
fingerprint used for each study's runs.

\begin{table}[!t]
\centering
\caption{Key immutable provenance identifiers. Hashes identify executable
content or manifests; mutable coordinator logs and queue state are not
scientific artifacts.}
\label{tab:provenance}
\scriptsize
\begin{adjustbox}{max width=\linewidth}
\begin{tabular}{@{}llll@{}}
\toprule
Corpus & Source commit & Content hash & Manifest/raw/audit SHA-256 prefix \\
\midrule
Exact E0--E4 & \texttt{0edc8ea} & \texttt{2982f8fdf0db698e} & \texttt{5e010bcb82065a73} \\
R-CORE exact/S1 & \texttt{ddd074b} & \texttt{9f79af20404bfbd1} & stored with each audit \\
R-FULL scientific runs & \texttt{bbbc9eb} & \texttt{4966d7d7399501c2} & \texttt{62719c0c7fd61972}/\texttt{f217ebf101f88015} \\
R-FULL analysis recovery & \texttt{81507b3} & \texttt{9e5d8f5e44adabe3} & \texttt{526c572c265a9386}/\texttt{0899f6f374238d60} \\
Update sensitivity & \texttt{bbbc9eb} & \texttt{4966d7d7399501c2} & \texttt{ebcb9b9c4a116652} \\
Cost discovery & \texttt{\num{conf.commit}} & \texttt{\num{conf.fingerprint}} & selection \texttt{\num{disc.selection.sha}} \\
Fresh-seed confirmation & \texttt{\num{conf.commit}} & \texttt{\num{conf.fingerprint}} & manifest \texttt{\num{conf.manifest.sha}}/index \texttt{\num{conf.index.sha}}/audit \texttt{\num{conf.audit.sha}} \\
$\lambda$ studies & \texttt{\num{conf.commit}} (remote checkout) & -- & registered protocol; separate build, never pooled \\
Binary replication, five arms & \texttt{\num{bpc.commit}} & \texttt{\num{bpc.fingerprint}} & report \texttt{analysis/binary\_pc\_v1/final\_report.json} \\
Laplace posterior study & \texttt{\num{fa.commit}} & \texttt{\num{fa.fingerprint}} & report \texttt{analysis/faithful\_v1/final\_report.json} \\
Multi-action confirmation & \texttt{\num{ga.commit}} & \texttt{\num{ga.fingerprint}} & reported with the study \\
Batch rule & \texttt{\num{div.commit}} & \texttt{\num{div.fingerprint}} & same fingerprint as the paired top-$b$ runs \\
\bottomrule
\end{tabular}
\end{adjustbox}
\end{table}

The R-FULL audit matched all 600 per-run scientific files (120 each of
\texttt{result.json}, resolved configuration, prediction sidecar, acquisition
trace, and target-measure sidecar) to the frozen backup checksum index. The
first analysis attempt reported 240 semantic-hash errors because its validator
renormalized already normalized 624-element evaluation weights, changing each
stored value by one floating-point unit before recomputing the byte-level hash.
The recovery validator preserves a persisted, hash-addressed vector after
checking its mass and semantic digest. A length-624 regression and the full test
suite pass; a fresh independent replay returns 120 artifacts and zero errors,
and an independent implementation reproduces every paired statistic. The raw
artifacts and frozen ledger were not modified. Mutable coordinator
state, including its log and \texttt{experiment\_todo.json}, is excluded
from the scientific checksum claim. The cost-search and confirmation stages
index \num{disc.nimmutable} and \num{conf.nimmutable} per-run scientific files
respectively; every number in Tables~\ref{tab:conf-primary},
\ref{tab:disc-sweep}, \ref{tab:conf-bounds}, \ref{tab:eshare-sel},
\ref{tab:lamfree}, \ref{tab:lambda}, and~\ref{tab:lambda-diag} is regenerated
from those artifacts by a deterministic script with fixed bootstrap seeds and
byte-matches the numerical binding file.

The additional E5/P3, posterior-family, initial-batch, error-decomposition, and
direct-Q bindings are regenerated by
\texttt{scripts/gen\_numbers\_findings.py}. It checks the exact trace digest,
all \num{find.mc.artifacts} posterior-family files,
\num{find.op.artifacts} confirmation result/prediction files, and
\num{find.refit.artifacts} direct-Q indexed files. It recomputes E5 AULCs,
the six frozen MC primary tests and four interactions, all initial selections,
the error-component contrasts, and pooled direct-Q medians. The generated
block records source digests and separates post-hoc from frozen analyses;
the original artifacts are unchanged.

Stored held-out utility and decision scales recover realized cost for all
2,240 complete Bayes-value trajectories in the reanalysis without retraining.
Testing full-network update fidelity, utility-based training gradients or
new tasks with externally specified costs requires new runs. Each study
should fix the source revision, manifest, worker and member seeds, and
prospective cost tests, and retain the acquired indices.
}

\FloatBarrier
\section{Discussion and Conclusion}
\label{sec:limitations}
The choice of a predictive score determines which improvements an active
learner rewards. For a fixed decision problem, adding normalized Bayes
value adds the scaled excess cost of the chosen action to the predictive
divergence. The converse specifies how much freedom
remains in this construction. Under exact updating, the same decomposition
explains a practical distinction: an uncertain prediction can be valuable
to refine even when learning its label has no immediate decision value.

\textbf{When can utility change the choice?}
For a fixed candidate pool and positive utility weight, Hard can displace
a predictive winner only when the extra decision value offsets the
difference in predictive gain. This requires information about actions
at the reference inputs, not simply high uncertainty at the queried input.
E1 illustrates such a reversal. E4 identifies a different regime:
several observations may matter jointly even when no single observation
can change the action. Soft responds to movement within an action region,
but its smoothed gain is not the expected reduction in decision cost.
E5 shows why the predictive term matters when the probabilities themselves
will be used for more than one decision.

\begin{samepage}
\textbf{What carries over to learned predictors?}
On the five medical tasks, the utility term changed annotation priorities.
The matched comparisons attribute the demonstrated cost gains to
diversification; they leave an incremental gain from utility unresolved.
For \acs{ade}, possible sentence overlap across splits also limits what
we can infer about performance on new text.
The convergence theorem assumes a finite well-specified model, exact
updates, ignorable candidate generation and policy-specific progress.
It gives neither a finite-budget advantage nor a guarantee for batches.
Strict propriety is a property of the reporting incentive, not a guarantee
of calibration after fitting a model on a small selected sample.\par
\end{samepage}

\textbf{Which comparison would establish a practical advantage?}
Holding the decision rule fixed separates the value of choosing labels
from the value of setting a cost-sensitive threshold. A stronger test
would compare Hard with a rule that simply queries the example closest
to that threshold. The latter needs no hypothetical update but ignores
how one label changes predictions elsewhere. A comparison with
cost-weighted training on the same acquired labels would isolate the
effect of fitting the predictor. Neither comparison is resolved by
the diversification results.

Does the estimated value of a label predict its benefit after retraining?
A paired experiment could start two learners at the same checkpoint, let
each query its preferred label, then compare their decisions on the same
held-out cases. For batches, replacing just one member of a
\acs{bemps}-Div batch with a utility-selected alternative would test the
incremental value of that choice. Comparisons with \acs{badge} and
BatchBALD would address a separate question: how well does the batch
rule compete with other diversity strategies? Tasks with independently
specified costs, such as the inspection problem in
Section~\ref{sec:introduction}, would separate the choice of decision
problem from the search for a favorable acquisition policy.

\subsection*{Use of generative AI}
The authors used generative AI tools to help identify, summarize and analyze
literature, critique experimental designs, interpret results, draft and edit the
manuscript, format references, create or modify figures, and write and review
code. The authors are responsible for the mathematical claims, empirical
findings, references, figures and software.

\clearpage
\bibliographystyle{plainnat}
\bibliography{references}

\clearpage
\appendix
\raggedbottom

\section{Bayes-Value Score Details}
\label{app:maps}

\begin{table}[!t]
\centering
\caption{The score variants and batch extension of \method{}. Hard and Soft augment
the potential $H$ of the same strictly proper score using the action--utility table $U$
and dimensionless weight $\lambda\ge0$; $\Aeff$ is the effective action
set and $\widetilde u_a$ the $a$th normalized utility row. ``Shorthand'' is the
name used in the experimental sections.}
\label{tab:variants}
\small
\begin{tabular*}{\linewidth}{@{\extracolsep{\fill}}ll>{\raggedright\arraybackslash}p{.31\linewidth}>{\raggedright\arraybackslash}p{.31\linewidth}@{}}
\toprule
Name & Shorthand & Augmentation of $H$ & What it is for \\
\midrule
\hardsetting{\methodhard{}} & Hard &
$+\,\lambda\max_{a\in\Aeff}\widetilde u_a^\top p$, the normalized Bayes value
(Eq.~\eqref{eq:exact-potential}) &
Exact decision-regret decomposition (Thm.~\ref{thm:strict}); acquisition splits
into \acs{bemps} plus scaled \acs{evsi} (Thm.~\ref{thm:acquisition}) \\
\addlinespace
\softsetting{\methodsoft{}} & Soft &
$+\,\lambda\tau\log\sum_{a\in\Aeff}\exp(\widetilde u_a^\top p/\tau)$, a
temperature-$\tau$ smoothing of that maximum (Eq.~\eqref{eq:smooth-potential}) &
Soft can distinguish updates within one Bayes-action region. There,
Hard's utility gain is zero but its predictive gain can be positive. \\
\addlinespace
\methoddiv{} & Div &
No change to $H$; a batch rule over deployment-weighted score-change profiles
(Appendix~\ref{app:algorithms}) &
Batch diversity; lower cost on three of four public tasks,
with similar gains using base scores
(Section~\ref{sec:exp-results})
 \\
\bottomrule
\end{tabular*}
\end{table}

\paragraph{Bayes regions and pairwise boundaries.}
For each $a\in\Aeff$, define its Bayes region on the declared prediction domain by
\[
  \mathcal R_a=\{p\in\D_H:u_a^\top p=V_U(p)\}.
\]
For distinct $a,b\in\Aeff$, their pairwise indifference set and jointly optimal
part are
\[
  \mathcal H_{ab}=\{p\in\D_H:(u_a-u_b)^\top p=0\},\qquad
  \mathcal B_{ab}=\mathcal R_a\cap\mathcal R_b
  =\{p\in\D_H:u_a^\top p=u_b^\top p=V_U(p)\}.
\]
Thus $\mathcal B_{ab}\subseteq\mathcal H_{ab}$ contains exactly the points
where $a$ and $b$ are jointly Bayes optimal. At a point in
$\mathcal H_{ab}\setminus\mathcal B_{ab}$, the two actions have equal expected
utility but a third action is strictly better. Their equality therefore does
not mark a decision boundary between $a$ and $b$.

\begin{lemma}[Effective actions and decision-regret scale]
\label{lem:effective-actions}
First collapse rows $a$ and $b$ for which
$u_a^\top p=u_b^\top p$ at every $p\in\D_H$. Among the remaining rows, let
$\Aeff$ contain action $a$ exactly when there is a point
$p\in\ri(\D_H)$ such that $u_a^\top p>u_b^\top p$ for every
$b\in\A\setminus\{a\}$.
Then $\Aeff$ is nonempty and
\[
  \max_{a\in\A}u_a^\top p=\max_{a\in\Aeff}u_a^\top p
  \quad\text{for every }p\in\D_H.
\]
The set, its envelope, and $\Ldec$ are unchanged by adding or deleting an
action that fails this strict-optimality criterion. This statement preserves
the Bayes value, not the full identity of actions tied on envelope-active sets.
If $\operatorname{aff}(\D_H)=\operatorname{aff}(\DeltaY)$, rows collapsed in
the first step agree outcome by outcome. On a lower-dimensional $\D_H$, they
need only define the same affine functional on $\D_H$.
Under $U'=cU+\bm 1_M\bm o^\top$ with $c>0$,
$\Aeff$ is unchanged and $L_{U'}^{\rm dec}=c\Ldec$. On $\D_H=\DeltaY$,
Eq.~\eqref{eq:decision-scale} has the finite closed form displayed in
Section~\ref{sec:maps}.
\end{lemma}

\begin{proof}
After duplicate collapse, the expected-utility functions
$p\mapsto u_a^\top p$ are distinct on $\D_H$. For each pair, their equality
set is therefore a proper hyperplane relative to the affine hull of $\D_H$
(or is empty).
Finitely many such hyperplanes cannot cover $\ri(\D_H)$, so away from their
union all action utilities are distinct and the maximizing action is unique.
This proves $\Aeff\neq\emptyset$. For any $p\in\D_H$, choose a sequence of
such generic points in $\ri(\D_H)$ converging to $p$. Each point has a
maximizer in $\Aeff$; because the action set is finite, some action appears
along a subsequence. Continuity shows that this action also maximizes at $p$,
which proves envelope preservation. An envelope-redundant row cannot create a
unique-maximizer region; if it agrees with another row on a relatively open
set, duplicate collapse identifies them. It therefore changes neither
$\Aeff$ nor the envelope.

Positive affine transformation preserves every strict action comparison and
gives $V_{U'}(p)=cV_U(p)+\bm o^\top p$. Hence each regret and its supremum in
Eq.~\eqref{eq:decision-scale} scale by $c$. On $\DeltaY$,
\[
\begin{aligned}
\Ldec
&=\max_{a\in\Aeff}\sup_{p\in\DeltaY}
  \max_{b\in\Aeff}(u_b-u_a)^\top p\\
&=\max_{a,b\in\Aeff,\,y\in\Y}\{U(b,y)-U(a,y)\},
\end{aligned}
\]
because a linear function on the simplex is maximized at a vertex. For a
relatively open prediction domain the corresponding value is a supremum, which is
why Eq.~\eqref{eq:decision-scale} does not assume attainment.
\end{proof}

For a polyhedral prediction domain and more than one distinct row, the reduction is
computable by one linear program per action. Writing
$\operatorname{cl}(\D_H)$ for the closure of the prediction domain, solve
\[
  \gamma_a^\star=\max_{p\in\operatorname{cl}(\D_H),\,\gamma}\gamma
  \quad\text{subject to}\quad
  (u_a-u_b)^\top p\geq\gamma
  \quad\text{for every }b\in\A\setminus\{a\}.
\]
Action $a$ is retained exactly when $\gamma_a^\star>0$; continuity makes this
equivalent to strict optimality somewhere in $\ri(\D_H)$. A value
$\gamma_a^\star\leq0$ therefore identifies a removable row. This criterion
captures more than componentwise dominance. On the binary simplex, for
example, let
$u_1=(2,0)^\top$, $u_2=(0,2)^\top$, and $u_3=(0.9,0.9)^\top$.
Neither $u_1$ nor $u_2$ dominates $u_3$ componentwise, yet
$\max\{u_1^\top p,u_2^\top p\}\geq1>u_3^\top p$ for every $p$, so action 3 is
envelope redundant. Replacing $u_3$ by $(1,1)^\top$ makes it optimal only at
$p=(1/2,1/2)$, where all three actions tie; it still defines no uniquely
optimal region. This is why \method{} fixes its tie rule after forming $\Aeff$.

\paragraph{Canonicalization.}
The effective-action center satisfies
$\bar U_y^{\rm eff}=|\Aeff|^{-1}\sum_{a\in\Aeff}U(a,y)$. Therefore
$\bar U_y^{{\rm eff}\prime}=c\bar U_y^{\rm eff}+o_y$ and, when
$\Ldec>0$, $\widetilde U'=\widetilde U$. Lemma~\ref{lem:effective-actions}
also shows that envelope-redundant rows never enter the center or scale. If the
representative of a collapsed equivalence class changes on a lower-dimensional
domain, the ambient center can change, but the normalized Bayes-value function
on $\D_H$ does not. If $\Ldec=0$, the deployable effective actions have zero
regret throughout $\D_H$, so the utility augmentation is set to zero. In
particular, adding $(-\chi,-\chi)$ to binary rows $(1,0)$ and $(0,1)$ leaves
$\Aeff$, $\Ldec=1$, and both \method{} potentials unchanged for every $\chi>0$.

\paragraph{Lower-dimensional prediction domains.}
Let $\D_H=\{p\in\Delta(\{1,2,3\}):p_1=p_2\}$ and take three utility
rows $u_a=(1,0,0)^\top$, $u_b=(0,1,0)^\top$ and $u_c=(0,0,1)^\top$.
Actions $a$ and $b$ agree in expectation throughout $\D_H$. Collapsing
them leaves two effective actions: their representative and $c$.
The decision scale is one, attained at $p=(0,0,1)^\top$ by choosing
the representative instead of $c$. At $q=(0.4,0.4,0.2)^\top$ the
representative is optimal. For outcome 1 the centered utility term in
Eq.~\eqref{eq:exact-score} is $\lambda/2$ if we retain $a$ and zero
if we retain $b$. Nevertheless, the expected score and divergence agree
on $\D_H$, since $(u_a-u_b)^\top p=0$ for every $p\in\D_H$. If
$\operatorname{aff}(\D_H)=\operatorname{aff}(\DeltaY)$, equality of their
functionals on $\D_H$ extends to every simplex vertex and forces equality of
all outcome-wise entries.

\paragraph{Quadratic instance.}
For $H_{\rm quad}(p)=\|p\|_2^2/2$ and $\Ldec>0$,
\begingroup
\small
\begin{equation}
  S_{H_{\rm quad},U,\lambda}(q,y)
  =q_y-\tfrac12\|q\|_2^2+\lambda\widetilde U(a_q,y),\quad
  D_{H_{\rm quad},U,\lambda}(p,q)
  =\tfrac12\|p-q\|_2^2+\tfrac{\lambda}{\Ldec}\Reg_U(q;p).
  \label{eq:quadratic-instance}
\end{equation}
\endgroup
When $\Ldec=0$, both reduce to their base-score counterparts.

\paragraph{Cost representation.}
For $C\in\mathbb R^{M\times K}$, let
$c_a=(C(a,1),\ldots,C(a,K))^\top$, set $U=-C$, and apply the effective-action
reduction. Define
\[
  R_C(p)=\min_{a\in\Aeff}c_a^\top p,
  \qquad
  \LCdec=\sup_{a\in\Aeff,\,p\in\D_H}\{c_a^\top p-R_C(p)\}.
\]
When $\LCdec>0$, the potential and score are, up to an affine potential and its
outcome-only score term,
\begingroup
\small
\begin{equation}
  G_{H,C,\lambda}(p)\equiv H(p)-\tfrac{\lambda}{\LCdec}R_C(p),\quad
  S_{H,C,\lambda}(q,y)\equiv S_H(q,y)-\tfrac{\lambda}{\LCdec}C_{a_C(q),y},
  \label{eq:cost-form}
\end{equation}
\endgroup
where $a_C(q)$ is the tie-broken minimizer of $c_a^\top q$ over $\Aeff$.
Their divergence is Eq.~\eqref{eq:cost-divergence}. The symbol $\equiv$ omits
terms independent of the prediction, which affect neither divergence nor
acquisition. To verify Eq.~\eqref{eq:cost-form}, let
$\bar c^{\rm eff}=|\Aeff|^{-1}\sum_{a\in\Aeff}c_a$. Then
\[
  \max_{a\in\Aeff}\widetilde u_a^\top p
  =\frac{(\bar c^{\rm eff})^\top p-R_C(p)}{\LCdec}.
\]
The first term is affine and does not affect Bregman divergence. It adds only
the outcome-specific constant
$\lambda\bar c_y^{\rm eff}/\LCdec$ to the score, which is independent of the
prediction. This verifies Eq.~\eqref{eq:cost-form} without changing propriety, acquisition rankings, or
the divergence in Eq.~\eqref{eq:cost-divergence}.

\paragraph{Binary threshold behavior.}
Relabel binary outcomes and actions as $\{0,1\}$. For
$C=\left(\begin{smallmatrix}0&c_{\rm FN}\\c_{\rm FP}&0\end{smallmatrix}\right)$
and $t=\Pr(Y=1)$, the two action risks are
$R_0(t)=c_{\rm FN}t$ and $R_1(t)=c_{\rm FP}(1-t)$. Their intersection is
$t^\star=c_{\rm FP}/(c_{\rm FN}+c_{\rm FP})$. With current probability $t$
and martingale update $T'$, the utility part of acquisition is
\[
  \frac{\lambda}{\LCdec}\{R_C(t)-\E R_C(T')\}.
\]
Because $R_C$ is affine on either side of $t^\star$, this Jensen gap is zero if
$T'$ stays in one action region and positive if a nondegenerate update places
mass on both sides of the threshold.

\begin{proposition}[Binary fixed-quadratic degeneracy]
\label{prop:binary-quadratic}
Let $G_A(q)=q^\top A q/2$ for a fixed symmetric matrix $A$ that is positive
on the binary simplex tangent space. Under exact hypothetical updating, the
query ranking induced by $G_A$ is identical to that induced by the unweighted
quadratic potential.
\end{proposition}

\begin{proof}
For $s,t\in[0,1]$, write $q(t)=(1-t,t)=e_0+td$ with
$d=(-1,1)^\top$. Along the simplex, $G_A(q(t))$ is a scalar quadratic whose
second derivative is the positive constant
$\alpha_A=d^\top A d$. Hence
\[
  D_A(q(s),q(t))=\tfrac12\alpha_A(s-t)^2.
\]
By Theorem~\ref{thm:acquisition}, the acquisition for every candidate is the
expectation of this divergence after its hypothetical update. Relative to the
unweighted quadratic, it is therefore multiplied by the same positive
constant $\alpha_A/(d^\top d)$ for every candidate, leaving all rankings
unchanged.
\end{proof}

\paragraph{Soft derivatives.}
Let $r_a(p)=\exp(\widetilde u_a^\top p/\tau)$ and
$\rho_a(p)=r_a(p)/\sum_{b\in\Aeff}r_b(p)$. Standard log-partition
differentiation gives
\[
  \nabla V_{U,\tau}(p)=\widetilde U_{\rm eff}^\top\rho(p),\qquad
  \nabla^2V_{U,\tau}(p)=\frac1\tau\widetilde U_{\rm eff}^\top
  \{\operatorname{Diag}\rho(p)-\rho(p)\rho(p)^\top\}
  \widetilde U_{\rm eff}.
\]
For the quadratic base, setting
$\Sigma_\rho(p)=\operatorname{Diag}\rho(p)-\rho(p)\rho(p)^\top$ gives
\begin{equation}
  \nabla G^{\rm soft}(p)=p+\lambda\widetilde U_{\rm eff}^\top\rho(p),
  \qquad
  \nabla^2G^{\rm soft}(p)=I_K+\frac{\lambda}{\tau}
  \widetilde U_{\rm eff}^\top\Sigma_\rho(p)\widetilde U_{\rm eff}.
  \label{eq:smooth-hessian}
\end{equation}
The covariance matrix has the pairwise form
\[
  \widetilde U_{\rm eff}^\top
  \{\operatorname{Diag}\rho(p)-\rho(p)\rho(p)^\top\}\widetilde U_{\rm eff}
  =\frac12\sum_{a,b\in\Aeff}\rho_a(p)\rho_b(p)
  (\widetilde u_a-\widetilde u_b)(\widetilde u_a-\widetilde u_b)^\top,
\]
which gives the tangent-direction quadratic form
\begin{equation}
  h^\top\nabla^2G^{\rm soft}(p)h
  =\|h\|_2^2+\frac{\lambda}{2\tau}
  \sum_{a,b\in\Aeff}\rho_a(p)\rho_b(p)
  \{(\widetilde u_a-\widetilde u_b)^\top h\}^2.
  \label{eq:boundary-metric}
\end{equation}
If $|\Aeff|>1$ and $a^\star$ uniquely maximizes normalized utility at $p$, let
\[
  \gamma(p)=\min_{b\in\Aeff\setminus\{a^\star\}}
  (\widetilde u_{a^\star}-\widetilde u_b)^\top p>0.
\]
Then
\[
  1-\rho_{a^\star}(p)
  =\frac{\sum_{b\neq a^\star}
    \exp\{-[(\widetilde u_{a^\star}-\widetilde u_b)^\top p]/\tau\}}
  {1+\sum_{b\neq a^\star}
    \exp\{-[(\widetilde u_{a^\star}-\widetilde u_b)^\top p]/\tau\}}
  \leq(|\Aeff|-1)e^{-\gamma(p)/\tau}.
\]
For fixed $p$ with $\gamma(p)>0$, the soft weights concentrate on
$a^\star$ as $\tau\downarrow0$. Each nonzero summand in the curvature
correction in Eq.~\eqref{eq:boundary-metric} involves at least one
suboptimal action. For fixed $h$ the correction is therefore
$O(e^{-\gamma(p)/\tau}/\tau)$ and tends to zero. For $|\Aeff|=1$
it is identically zero.

\section{Formal Proofs}
\label{app:proofs}

\subsection{Hard and soft score properties}
\label{app:score-proofs}

\begin{proof}[Proof of Theorem~\ref{thm:strict}]
If $\Ldec=0$, canonicalization sets $\widetilde U=0$, so every claim reduces
to the corresponding base-score claim. Suppose $\Ldec>0$. The maximum of
finitely many affine functions is finite and convex. Because
$a_q=a_U(q)\in\Aeff$ attains that maximum, $\widetilde u_{a_q}$ is a valid
subgradient of $p\mapsto\max_{a\in\Aeff}\widetilde u_a^\top p$ at $q$. Hence
$g_{H,U,\lambda}(q)=h_H(q)+\lambda\widetilde u_{a_q}$ is a valid selected
subgradient of $G_{H,U,\lambda}$, including at action ties. Substitution in the
generalized Savage construction gives
\[
\begin{aligned}
S_{H,U,\lambda}(q,y)
&=H(q)+\lambda\widetilde u_{a_q}^\top q
  +\langle e_y-q,h_H(q)+\lambda\widetilde u_{a_q}\rangle\\
&=S_H(q,y)+\lambda\widetilde U(a_q,y),
\end{aligned}
\]
which proves Eq.~\eqref{eq:exact-score}.

Taking expectation under $p$ and using
$\max_{a\in\Aeff}\widetilde u_a^\top p
=\widetilde u_{a_U(p)}^\top p$ yields
\[
\begin{aligned}
S_{H,U,\lambda}(p,p)-S_{H,U,\lambda}(q,p)
&=D_H(p,q)+\lambda\{\max_{a\in\Aeff}\widetilde u_a^\top p
                         -\widetilde u_{a_q}^\top p\}\\
&=D_H(p,q)+\frac{\lambda}{\Ldec}
  \{V_U(p)-u_{a_q}^\top p\}.
\end{aligned}
\]
The effective-action center cancels in the second equality.
The same expected-score difference equals the selected generalized Bregman
divergence by its definition. It is strictly positive whenever $p\neq q$
because $D_H(p,q)>0$; thus the augmented score is strictly proper. If $H$ is
$m_H$-strongly convex, its selected Bregman divergence is at least
$m_H\|p-q\|_2^2/2$, and adding nonnegative regret proves the stated bound.
Under a positive affine utility transformation, the canonicalization argument
in Appendix~\ref{app:maps} gives $\widetilde U'=\widetilde U$ exactly, proving
outcome-wise score invariance. Adding or removing an envelope-redundant action
does not change $\Aeff$. If instead the representative of a collapsed action
class changes, Lemma~\ref{lem:effective-actions} and the lower-dimensional-domain
argument show that the normalized Bayes-value functions agree on $\D_H$ and
that any difference between corresponding selected subgradients annihilates
$p-q$ for $p,q\in\D_H$. Hence the potential, expected scores, selected
divergence, and regret agree on $\D_H$. When
$\operatorname{aff}(\D_H)=\operatorname{aff}(\DeltaY)$, equivalent rows agree
outcome by outcome, which proves the final score-invariance claim.
\end{proof}

\begin{proof}[Proof of Theorem~\ref{thm:characterization}]
For $a_q=a_U(q)$,
\[
  D_{V_U}(p,q)
  =V_U(p)-V_U(q)-u_{a_q}^\top(p-q)
  =V_U(p)-u_{a_q}^\top p
  =\Reg_U(q;p).
\]
Let $f(q)$ be the selected relative subgradient of $F$ and set
$J=F-\kappa V_U$ and $j(q)=f(q)-\kappa u_{a_q}$. The assumed identity gives
$J(p)-J(q)-\langle j(q),p-q\rangle=0$ for every $p,q\in\D_H$.
Fixing $q_0$ shows
$J(p)=J(q_0)+\langle j(q_0),p-q_0\rangle$ throughout $\D_H$, so $J$ is affine
there. Conversely, adding an affine function to $\kappa V_U$ and selecting its
affine gradient plus $\kappa u_{a_q}$ leaves the divergence equal to
$\kappa D_{V_U}=\kappa\Reg_U$.
\end{proof}

\begin{proof}[Proof of Proposition~\ref{prop:smooth}]
For the log-partition term, the softmax definition gives
\[
  \log\frac{\rho_a(q)}{\rho_a(p)}
  =\frac{\widetilde u_a^\top(q-p)}{\tau}
   -\frac{V_{U,\tau}(q)-V_{U,\tau}(p)}{\tau}.
\]
Multiplying by $\tau\rho_a(q)$, summing over $a\in\Aeff$, and using
$\nabla V_{U,\tau}(q)=\sum_{a\in\Aeff}\rho_a(q)\widetilde u_a$ gives
\[
  \tau\KL\{\rho(q)\|\rho(p)\}
  =V_{U,\tau}(p)-V_{U,\tau}(q)
   -\langle\nabla V_{U,\tau}(q),p-q\rangle.
\]
Adding the base divergence $D_H$ proves
Eq.~\eqref{eq:smooth-divergence}. Since $D_H(p,q)>0$ for $p\neq q$ and the \acs{kl}
term is nonnegative, the soft score is strictly proper. Canonicalization and
$\Aeff$ are unchanged under positive affine utility transformations. Under
effective-action reduction, corresponding normalized logits agree on $\D_H$;
their gradients can differ only in directions annihilating $p-q$ for
$p,q\in\D_H$. Thus the soft potential, expected scores, and divergence obey
the invariance qualifications in Theorem~\ref{thm:strict}; full-dimensionality
also gives outcome-wise score invariance.
Finally,
\[
  \max_{a\in\Aeff}\widetilde u_a^\top p
  \leq V_{U,\tau}(p)
  \leq\max_{a\in\Aeff}\widetilde u_a^\top p+\tau\log|\Aeff|,
\]
which proves pointwise convergence as $\tau\downarrow0$.
\end{proof}

\subsection{Acquisition identity}
\label{app:acquisition-proof}

\begin{proof}[Proof of Theorem~\ref{thm:acquisition}]
For fixed $z$, abbreviate $p_\theta^z=p(\cdot\mid z,\theta)$. Since
$p_n^z=\E_{\theta\sim\pi_n}p_\theta^z$, the generalized Savage linear term
cancels for any selected subgradient $g_G(p_n^z)$, and averaging this identity
over $z\sim\mu$ gives
\[
\begin{aligned}
  \E_{\theta\sim\pi_n}
  \sum_y p_\theta^z(y)S_G(p_n^z,y)
  &=
  G(p_n^z)+
  \left\langle
    \E_{\theta\sim\pi_n}p_\theta^z-p_n^z,
    g_G(p_n^z)
  \right\rangle\\
  &=G(p_n^z),\\
  \mathcal V_n
  &=\E_{z\sim\mu}\E_{\theta\sim\pi_n}G(p_\theta^z)-Q_G(L_n).
\end{aligned}
\]
After querying $x$ and averaging its label under the posterior predictive,
the Bayesian tower property leaves the conditional expectation of the first
term unchanged, while the second term becomes
$\E_{\widetilde y}[Q_G(L_n\cup\{(x,\widetilde y)\})]$. Subtracting the expected
$\mathcal V_{n+1}$ from $\mathcal V_n$ yields
$\Delta_n(x)=\Acq_G(x\mid L_n)$.

For the pointwise acquisition form, let
$P'_{x,z}=p_n^{x,\widetilde Y}(\cdot\mid z)$, abbreviate it as $P'$, and set
$p=p_n^z$. The Bayesian averaging identity gives
$\E_{\widetilde Y}[P']=p$, so
\[
\begin{aligned}
  \E_{\widetilde Y}D_G(P',p)
  &=\E_{\widetilde Y}G(P')-G(p)
    -\langle g_G(p),\E_{\widetilde Y}P'-p\rangle\\
  &=\E_{\widetilde Y}G(P')-G(p).
\end{aligned}
\]
Averaging over $z\sim\mu$ and substituting
Eqs.~\eqref{eq:exact-regret} and~\eqref{eq:smooth-divergence} gives
Eqs.~\eqref{eq:exact-acquisition} and~\eqref{eq:smooth-acquisition},
respectively. For the second line of Eq.~\eqref{eq:exact-acquisition}, let
$a_p=a_U(p)$. The averaging identity and optimality at $p$ give
\[
  \E_{\widetilde Y}\Reg_U(p;P')
  =\E_{\widetilde Y}V_U(P')-u_{a_p}^\top\E_{\widetilde Y}P'
  =\E_{\widetilde Y}V_U(P')-V_U(p),
\]
which is the expected value-of-sample-information representation.
\end{proof}

\begin{corollary}[Tie independence of exact acquisition]
\label{cor:tie-independence}
For a fixed potential $G$, the exact quantities $Q_G$, $\Acq_G$,
$\mathcal V_n$, and $\Delta_n$ do not depend on which valid subgradient is
selected at a nondifferentiable point of $G$. Individual scores and pairwise selected
divergences can depend on that selection.
\end{corollary}

\begin{proof}[Proof of Corollary~\ref{cor:tie-independence}]
The cancellations in the preceding proof give
$Q_G(L_n)=\E_zG(p_n^z)$ and
$\mathcal V_n=\E_z\{\E_{\theta\sim\pi_n}G(p_\theta^z)-G(p_n^z)\}$.
Neither expression contains the selected subgradient. Their conditional
increments, $\Acq_G$ and $\Delta_n$, are therefore also independent of that
selection. Without posterior or hypothetical-label averaging, the linear term
need not cancel, so an individual score or selected divergence can change at a
nondifferentiable point of $G$.
\end{proof}

\subsection{Posterior mass and convergence}
\label{app:convergence-proof}

Let $\mathcal Z_n$ collect all nonlabel information available before the
round-$n$ label, including candidate state and policy randomization; $\mathcal
Z_0$ also contains the initial pool and, if random, the reference cohort. Define
the pre-label sigma-field $\mathcal F_n=\sigma(L_n,\mathcal Z_0,\ldots,\mathcal
Z_n)$. Here $L_n$ records the labeled observations
in order, including repetitions. In a replenished stream a repeated
input denotes a fresh observation, not a second read of the same label.
We interpret $L_n\cup\{(x,y)\}$ as appending one observation.

\begin{assumption}[Finite informative exact-Bayesian process]
\label{ass:convergence}
$\X$, $\Y$, and $\Theta$ are finite, the true model $\theta^\star$ has
$\pi_0(\theta^\star)>0$, and Bayesian updates are exact. Every model predictive
and posterior predictive lies in $\D_H$, $\mathcal V_0<\infty$, and all inputs
defining $G$ remain fixed. The nonempty candidate set $\mathcal C_n$ and selected
$x_n\in\mathcal C_n$ are $\mathcal F_n$-measurable. For every $n$,
$\vartheta\in\Theta$, and $y\in\Y$, candidate generation and pre-label policy
randomization are sequentially ignorable and labels follow the model:
\begin{equation}
  \mathbb P(\theta=\vartheta\mid\mathcal F_n)=\pi_n(\vartheta),\qquad
  \mathbb P_\vartheta(Y_n=y\mid\mathcal F_n)=p(y\mid x_n,\vartheta),
  \label{eq:candidate-ignorability}
\end{equation}
where $Y_n$ denotes the new observation at round $n$ and the first identity
holds $\mathbb P$-almost surely.
For every $\varepsilon\in\mathbb Q_{>0}$, a deterministic $c_\varepsilon>0$
satisfies, $\mathbb P_{\theta^\star}$-almost surely for all $n$,
$\mathcal V_n\geq\varepsilon\Rightarrow
\max_{x\in\mathcal C_n}\Delta_n(x)\geq c_\varepsilon$. Under the same true-model law, either
(i) some deterministic $\beta_{\rm gr}\in(0,1]$ makes
$\Delta_n(x_n)\geq\beta_{\rm gr}\max_{x\in\mathcal C_n}\Delta_n(x)$ eventually almost surely;
or (ii), for every such $\varepsilon$, $\mathcal V_n\geq\varepsilon$ infinitely
often implies $\Delta_n(x_n)\geq c_\varepsilon$ infinitely often, almost surely.
\end{assumption}

Condition~\eqref{eq:candidate-ignorability} allows the process to adapt to
$L_n$, but rules out additional information about $\theta$. It is satisfied by
fixed pools and by $\theta$-invariant candidate and policy kernels.
Theorem~\ref{thm:acquisition} then gives
\begin{equation}
  \mathbb P(Y_n=y\mid\mathcal F_n)=p_n(y\mid x_n),\qquad
  \E_{\mathbb P}[\mathcal V_{n+1}\mid\mathcal F_n]
  =\mathcal V_n-\Delta_n(x_n).
  \label{eq:actual-drift}
\end{equation}

\begin{lemma}[True posterior mass is eventually bounded below]
\label{lem:true-mass}
Under Assumption~\ref{ass:convergence}, there exist a random
$\underline\pi_\star>0$ and an almost surely finite $N_\star$
such that $\pi_n(\theta^\star)\geq\underline\pi_\star$ for all
$n\geq N_\star$.
\end{lemma}

\begin{proof}
Under the true-data law $\mathbb P_{\theta^\star}$, define for
$\theta\neq\theta^\star$
\[
  \Lambda_n(\theta)=
  \prod_{i<n}
  \frac{p(Y_i\mid x_i,\theta)}
       {p(Y_i\mid x_i,\theta^\star)}.
\]
Here $x_i$ is the queried input and $Y_i$ its observed label at round $i$.
By Eq.~\eqref{eq:candidate-ignorability}, the nonlabel history contributes no
additional parameter-dependent factor to posterior odds, so $\Lambda_n$ is the
remaining adaptive label-likelihood ratio.
Each likelihood-ratio factor is evaluated only on the true-support event
$p(Y_i\mid x_i,\theta^\star)>0$. Values on histories containing a
$\mathbb P_{\theta^\star}$-null outcome may be assigned arbitrarily.
The adaptive $x_n$ is $\mathcal F_n$-measurable, and the conditional label law
in Assumption~\ref{ass:convergence} gives
\[
  \E_{\mathbb P_{\theta^\star}}
  [\Lambda_{n+1}(\theta)\mid\mathcal F_n]
  =
  \Lambda_n(\theta)
  \sum_{y:p(y\mid x_n,\theta^\star)>0}p(y\mid x_n,\theta)
  \leq \Lambda_n(\theta).
\]
Thus $\Lambda_n(\theta)$ is a nonnegative supermartingale and converges almost
surely to a finite limit. Bayes' rule on true-support histories and finiteness
of $\Theta$ give
\[
  \pi_n(\theta^\star)
  =
  \frac{\pi_0(\theta^\star)}
       {\pi_0(\theta^\star)+
        \sum_{\theta\neq\theta^\star}\pi_0(\theta)\Lambda_n(\theta)}
  \to
  \frac{\pi_0(\theta^\star)}
       {\pi_0(\theta^\star)+
        \sum_{\theta\neq\theta^\star}\pi_0(\theta)\Lambda_\infty(\theta)}
  =:\pi_\infty(\theta^\star)>0.
\]
Take $\underline\pi_\star=\pi_\infty(\theta^\star)/2$ and use convergence to
obtain $N_\star$.
\end{proof}

\begin{lemma}[Randomized persistent-exploration criterion]
\label{lem:random-exploration}
Let $\{\mathcal G_n\}$ be the filtration immediately before each policy draw,
so that $\mathcal G_n\subseteq\mathcal F_n\subseteq\mathcal G_{n+1}$, where
$\mathcal F_n$ includes the selected $x_n$ but precedes its label. Suppose
$\mathcal C_n$, $\mathcal V_n$, and
$\{\Delta_n(x):x\in\mathcal C_n\}$ are $\mathcal G_n$-measurable. If
every $\varepsilon\in\mathbb Q_{>0}$ has a deterministic $\eta_\varepsilon>0$
such that, almost surely for all $n$,
\begin{equation}
  \mathbb P_{\theta^\star}\!\left(
    \Delta_n(x_n)\geq c_\varepsilon\mid\mathcal G_n
  \right)
  \geq \eta_\varepsilon
  \bm 1\{\mathcal V_n\geq\varepsilon\},
  \label{eq:random-exploration}
\end{equation}
then policy branch (ii) in Assumption~\ref{ass:convergence} holds. In particular,
conditional uniform sampling satisfies this criterion when
$|\mathcal C_n|\leq M<\infty$ uniformly and the candidate-progress condition in
Assumption~\ref{ass:convergence} holds.
\end{lemma}

\begin{proof}
Fix $\varepsilon\in\mathbb Q_{>0}$ and let
$A_{n,\varepsilon}=\{\mathcal V_n\geq\varepsilon,
\Delta_n(x_n)\geq c_\varepsilon\}$. On
$\{\mathcal V_n\geq\varepsilon\ \mathrm{i.o.}\}$, the displayed lower bound
implies
$\sum_n\mathbb P_{\theta^\star}(A_{n,\varepsilon}\mid\mathcal G_n)=\infty$.
The conditional Borel--Cantelli lemma therefore gives
$A_{n,\varepsilon}$ infinitely often, proving branch (ii); countability of
$\mathbb Q_{>0}$ gives a common probability-one event. Under uniform sampling,
candidate progress makes at least one member of $\mathcal C_n$
$c_\varepsilon$-informative whenever $\mathcal V_n\geq\varepsilon$, so the
conditional selection probability is at least $1/M$.
\end{proof}

\begin{proof}[Proof of Theorem~\ref{thm:convergence}]
Let
$\mathbb P=\sum_\theta\pi_0(\theta)\mathbb P_\theta$ be the Bayesian
prior-mixture law. By Eq.~\eqref{eq:candidate-ignorability},
$\pi_n(\vartheta)=\mathbb P(\theta=\vartheta\mid\mathcal F_n)$ for every
$\vartheta\in\Theta$, so the posterior weights are $\mathcal F_n$-martingales.
Their fixed linear combinations $p_n^z=\sum_\vartheta
\pi_n(\vartheta)p_\vartheta^z$ are martingales as well. For either fixed \method{} potential,
the linear term cancels and
\[
  \delta_n(z)=\sum_\theta\pi_n(\theta)G(p_\theta^z)-G(p_n^z).
\]
The first term is a martingale and the second is a submartingale by convexity
of $G$. Therefore
\[
  \E_{\mathbb P}[\delta_{n+1}(z)\mid\mathcal F_n]
  \leq\delta_n(z),
\]
so $\mathcal V_n$ is a nonnegative supermartingale and converges almost surely.
Write $\zeta_n=\Delta_n(x_n)\geq0$ for the realized one-step progress. By
Eq.~\eqref{eq:actual-drift},
\[
  \E_{\mathbb P}[\mathcal V_{n+1}\mid\mathcal F_n]
  =\mathcal V_n-\zeta_n.
\]
Taking expectations and telescoping yields
\[
  \sum_{n=0}^{\infty}\E_{\mathbb P}[\zeta_n]
  \leq\E_{\mathbb P}[\mathcal V_0]<\infty.
\]
Tonelli's theorem gives $\sum_n\zeta_n<\infty$ $\mathbb P$-almost surely. Since
$\pi_0(\theta^\star)>0$, $\mathbb P_{\theta^\star}\ll\mathbb P$, so convergence
of $\mathcal V_n$ and summability also hold $\mathbb P_{\theta^\star}$-almost
surely. Countability of $\mathbb Q_{>0}$ gives a common
$\mathbb P_{\theta^\star}$-probability-one event for the progress and applicable
policy conditions in Assumption~\ref{ass:convergence}. Work on its intersection
with the convergence and summability events.

If $\mathbb P_{\theta^\star}(\mathcal V_\infty>0)>0$, then for some rational $\varepsilon>0$
the event $\Omega_\varepsilon=\{\mathcal V_\infty\geq\varepsilon\}$ has
positive probability. Its intersection with the common probability-one event
above still has positive probability, and there convergence implies
$\mathcal V_n\geq\varepsilon/2$ eventually. The progress condition then gives
$\max_{x\in\mathcal C_n}\Delta_n(x)\geq c_{\varepsilon/2}$. In the
$\beta_{\rm gr}$-greedy branch,
$\zeta_n\geq\beta_{\rm gr}c_{\varepsilon/2}$ eventually; in the persistent
exploration branch, $\zeta_n\geq c_{\varepsilon/2}$ infinitely often. Either
branch contradicts summability, so $\mathcal V_n\to0$
$\mathbb P_{\theta^\star}$-almost surely.

For $z\in\operatorname{supp}(\mu)$, finiteness of $\X$ and
nonnegativity give
$0\leq\delta_n(z)\leq \mathcal V_n/\mu(z)\to0$.
Lemma~\ref{lem:true-mass} then gives,
eventually,
\[
  D_G(p_{\theta^\star}^z,p_n^z)
  \leq
  \frac{\delta_n(z)}{\pi_n(\theta^\star)}
  \leq
  \frac{\delta_n(z)}{\underline\pi_\star}
  \to0.
\]
For the hard potential, regret is identically zero when $\Ldec=0$. If
$\lambda>0$ and $\Ldec>0$, Eq.~\eqref{eq:exact-regret} and nonnegativity of
$D_H$ give
\[
  \Reg_U(p_n^z;p_{\theta^\star}^z)
  \leq(\Ldec/\lambda)D_G(p_{\theta^\star}^z,p_n^z)\to0.
\]
This route does not use strong convexity.

Now suppose $H$ is $m_H$-strongly convex. For both proposed potentials,
Theorem~\ref{thm:strict} and Proposition~\ref{prop:smooth} give
\[
  D_G(p_{\theta^\star}^z,p_n^z)
  \geq D_H(p_{\theta^\star}^z,p_n^z)
  \geq\frac{m_H}{2}
  \|p_{\theta^\star}^z-p_n^z\|_2^2.
\]
Hence both base divergence and predictive error converge to zero. Let
$a_n=a_U(p_n^z)$ and let $a_\star$ be optimal under
$p_{\theta^\star}^z$. Optimality of $a_n$ under $p_n^z$ gives, for either
potential and every $\lambda\geq0$,
\[
\begin{aligned}
  \Reg_U(p_n^z;p_{\theta^\star}^z)
  &\leq
  |u_{a_\star}^\top(p_{\theta^\star}^z-p_n^z)|
  +|u_{a_n}^\top(p_n^z-p_{\theta^\star}^z)|\\
  &\leq2\max_{a\in\Aeff}\|u_a\|_\infty
  \|p_n^z-p_{\theta^\star}^z\|_1\to0.
\end{aligned}
\]
Finally, whenever either route has established regret convergence, uniqueness
of the true Bayes action gives a positive utility gap between it and every other
effective action. A different selected action would incur at least this gap, so
the true action is eventually selected.
\end{proof}

\section{Formal Algorithms}
\label{app:algorithms}

For reference point $z_m$, let $Q_{G,m}(L)$ denote
Eq.~\eqref{eq:qalpha} without the outer expectation over $z$. The weighted
score-change embedding is
\begin{align}
  g_{G,m}(x\mid L_n)
  &=\sum_{\widetilde y:\,p_n(\widetilde y\mid x)>0}p_n(\widetilde y\mid x)
  [Q_{G,m}(L_n\cup\{(x,\widetilde y)\})-Q_{G,m}(L_n)],\nonumber\\
  \bm v_G(x\mid L_n)
  &=\big(\sqrt{\omega_m}\,g_{G,m}(x\mid L_n)\big)_{m=1}^N.
  \label{eq:embedding}
\end{align}
Uniform weights recover the unweighted embedding up to a common scale.

\paragraph{Why square-root weights?}
For two candidates $x,x'$, Eq.~\eqref{eq:embedding} gives
\[
 \|\bm v_G(x\mid L_n)-\bm v_G(x'\mid L_n)\|_2^2
 =\sum_{m=1}^N\omega_m
 [g_{G,m}(x\mid L_n)-g_{G,m}(x'\mid L_n)]^2.
\]
Euclidean clustering therefore compares score-change profiles in the
deployment-weighted squared distance. Scaling coordinates by $\omega_m$
instead would incorrectly square the intended weights. With uniform weights,
the common factor $1/\sqrt{N}$ leaves the $k$-means objective's minimizers
unchanged; zero-weight coordinates make no contribution. Scalar acquisition
is instead the weighted mean $\sum_m\omega_m g_{G,m}(x\mid L_n)$.
Thus Div retains where a candidate improves scores, not just its total gain.

The same distance identity holds for the estimated gains used in
Algorithm~\ref{alg:embedding}.

\paragraph{Round-local finite-model updating.}
Let $w_j$ be normalized ensemble weights and $p_j(y\mid x)$ its frozen member
predictives. For a label with $p_n(y\mid x)>0$, hypothetical weights are
\[
 \begin{gathered}
 w_j^{x,y}=\frac{w_jp_j(y\mid x)}{p_n(y\mid x)},\qquad
 p_n^{x,y}(\cdot\mid z)=\sum_j w_j^{x,y}p_j(\cdot\mid z),\\
 \sum_{y:p_n(y\mid x)>0}p_n(y\mid x)p_n^{x,y}(\cdot\mid z)
 =p_n(\cdot\mid z).
 \end{gathered}
\]
The last identity follows by summing each member's label probabilities to
one. It justifies the exact acquisition decomposition for this finite model,
not agreement with a retrained ensemble. Algorithms~\ref{alg:main}
and~\ref{alg:practical} distinguish the exact sequential rule from the
practical fit--score--select loop. Appendices~\ref{app:update-sensitivity}
and~\ref{app:direct-q} evaluate hypothetical-update sensitivity.

\paragraph{Computational cost.}
Table~\ref{tab:complexity} excludes the fitted model, stored pool, and model
retraining after acquisition, which are shared across methods. Let
$P_n=|\mathcal C_n|$ be the number of candidates scored (the full pool
unless subsampled), $M_{\rm eff}=|\Aeff|$, $b_n$ the realized batch size, and
$I_{\rm km}$ the total number of Lloyd iterations. Let $C_{\rm upd}$ be the cost of
one candidate--label hypothetical update, $C_{\rm pred}$ one predictive
evaluation, and $C_{\rm pot}=O(M_{\rm eff}K)$ one hard-potential evaluation;
the temporary hypothetical state occupies $M_{\rm hyp}$ memory. For
BatchBALD, the \acf{mc} sample count $S_{\rm MC}$ is the number of stochastic
model samples and
$J_{b_n}=\min\{K^{b_n},J\}$ caps the enumerated or sampled joint-label
configurations. For \acs{badge}, $d_{\rm grad}=Kd$ is the last-layer gradient
embedding dimension for representation width $d$, and $C_{\rm grad}$ includes
forming one such embedding.

\begin{table}[!t]
\centering
\caption{Per-round acquisition complexity with streaming candidate scoring.}
\label{tab:complexity}
\scriptsize
\setlength{\tabcolsep}{3pt}
\begin{tabular}{@{}p{0.15\linewidth}p{0.49\linewidth}p{0.27\linewidth}@{}}
\toprule
Method & Time & Additional memory \\
\midrule
\methodhard{} &
$O\!\left(P_nK[C_{\rm upd}+N(C_{\rm pred}+C_{\rm pot})]\right)$ &
$O(NK+b_n+M_{\rm hyp})$ \\
\methoddiv{} &
$O\!\left(P_nK[C_{\rm upd}+N(C_{\rm pred}+C_{\rm pot})]
  +I_{\rm km}P_nb_nN\right)$ &
$O(P_nN+NK+b_nN+M_{\rm hyp})$ \\
BatchBALD &
$O\!\left(P_nS_{\rm MC}C_{\rm pred}
  +b_nP_nKS_{\rm MC}J_{b_n}\right)$ &
$O(P_nS_{\rm MC}K+J_{b_n}(S_{\rm MC}+K))$ \\
\acs{badge} &
$O\!\left(P_nC_{\rm grad}+P_nb_nd_{\rm grad}\right)$ &
$O(P_nd_{\rm grad})$ \\
\bottomrule
\end{tabular}
\end{table}

The first two rows of Table~\ref{tab:complexity} follow because each of the
$P_nK$ candidate--label hypotheses requires one hypothetical update and $N$
reference predictions. Once $\Aeff$ is fixed, direct hard-potential evaluation
costs $C_{\rm pot}=O(M_{\rm eff}K)$ per reference prediction; the soft
potential has the same order. \methodhard{} sums reference contributions as they are produced
and need not store a pool-by-reference array. \methoddiv{} instead retains
$P_nN$ expected score-change coordinates. Clustering all $P_n$ candidates with
$k=b_n$ adds $O(I_{\rm km}P_nb_nN)$ time and $O(b_nN)$ centroid storage. These are
streaming bounds; fully materializing every hypothetical class-probability
tensor would require substantially more memory and is unnecessary. In deep
implementations, the $P_nK$ hypothetical model updates may dominate reference
scoring and clustering; Table~\ref{tab:complexity} therefore keeps their cost
explicit as $C_{\rm upd}$.

The BatchBALD row uses its \acl{mc}-capped greedy bound
\citep{KirschEtAl2019}. Its $J_{b_n}$ factor grows exponentially with batch size
before truncation, and cached stochastic pool predictions occupy
$O(P_nS_{\rm MC}K)$
memory. The \acs{badge} row assumes the original $k$-means++ seeding over
$d_{\rm grad}$-dimensional gradient embeddings \citep{AshEtAl2020}; its $b_n$
center updates cost $O(P_nb_nd_{\rm grad})$ and the embedding matrix costs
$O(P_nd_{\rm grad})$ memory.
Neither baseline depends on $N$. Thus fixing the reference cohort makes \method{}
linear in the number of candidates for fixed batch size and iteration limits,
whereas taking $N=\Theta(P_n)$ makes its reference-scoring
work quadratic; \methoddiv{} also incurs quadratic embedding memory in that
regime. In practice, $N$ should therefore be fixed independently of $P_n$ or
controlled by a declared reference-cohort subsampling rule.

\begin{algorithm}[H]
\caption{Exact single-query \methodhard}
\label{alg:main}
\begin{algorithmic}[1]
\Require Pool $\U_0$, seed $L_0$, base potential $H$ and selected relative
subgradient $h_H$, utility table $U$,
strength $\lambda$, tie order, reference measure $\mu$, label budget $B$
\State Construct $\Aeff$, $\Ldec$, and $\widetilde U$; construct
$G_{H,U,\lambda}$ and $S_{H,U,\lambda}$ by
Eqs.~\eqref{eq:exact-potential}--\eqref{eq:exact-score}; freeze all inputs
\For{$n=0,\ldots,\min\{B,|\U_0|\}-1$}
  \State Update the exact posterior $\pi_n$ and predictive $p_n$
  \ForAll{$x\in \U_n$}
    \State Compute $\Acq_{H,U,\lambda}(x\mid L_n)$ by
    Eq.~\eqref{eq:acquisition}
  \EndFor
  \State $x_n\gets\argmaxx_{x\in \U_n}\Acq_{H,U,\lambda}(x\mid L_n)$
  \State Query $y_n$; set
  $L_{n+1}\gets L_n\cup\{(x_n,y_n)\}$ and
  $\U_{n+1}\gets \U_n\setminus\{x_n\}$
\EndFor
\end{algorithmic}
\end{algorithm}

\begin{algorithm}[H]
\caption{Practical pool-based \method}
\label{alg:practical}
\begin{algorithmic}[1]
\Require Pool $\U_0$, seed $L_0$, base potential $H$ (differentiable in soft
mode), utility table $U$, $\lambda$,
mode $\in\{\mathrm{hard},\mathrm{soft}\}$ (default hard),
$\tau$ if soft,
tie order, reference pool $E$, weights $\{\omega_m\}_{m=1}^N$, label budget
$B$, requested batch size $b\geq1$
\State Construct and freeze $\Aeff$, $\Ldec$, and $\widetilde U$
\If{mode is hard}
  \State Construct $G_{H,U,\lambda}$ by Eq.~\eqref{eq:exact-potential}
\Else
  \State Construct $G^{\rm soft}_{H,U,\lambda,\tau}$ over $\Aeff$ by
  Eq.~\eqref{eq:smooth-potential}
\EndIf
\State Freeze the score, utility parameters, tie order, and reference weights
\State $n\gets0$
\State Fit the probabilistic model or posterior approximation on $L_0$
\While{$|L_n|-|L_0|<B$ and $\U_n\neq\emptyset$}
  \State Set $\mathcal C_n\gets\U_n$ or draw the declared nonempty candidate subsample
  \State $b_n\gets\min\{b,B-(|L_n|-|L_0|),|\mathcal C_n|\}$
  \State Estimate $p_n$ on $\mathcal C_n$ and $E$
  \State Compute scalar acquisitions for plain \method, or the embeddings in
  Algorithm~\ref{alg:embedding} for \methoddiv
  \State Select the top-$b_n$ candidates for plain \method, or call
  Algorithm~\ref{alg:div} with $b_n$ for \methoddiv
  \State Query the selected records, add them to $L_n$ and remove them from $\U_n$ to obtain $L_{n+1},\U_{n+1}$
  \State $n\gets n+1$; refit or update the predictor using $L_n$
\EndWhile
\State \Return the final labeled set and probabilistic predictor
\end{algorithmic}
\end{algorithm}

\begin{algorithm}[H]
\caption{Utility-tailored score-change embeddings}
\label{alg:embedding}
\begin{algorithmic}[1]
\Require $L_n$, candidate set $\mathcal C_n$, predictor $p_n$, reference cohort
$E=\{z_1,\ldots,z_N\}$, weights $\omega_1,\ldots,\omega_N$, score $S_G$
\ForAll{$m=1,\ldots,N$}
  \State Estimate $\widehat Q_{G,m}(L_n)$
\EndFor
\ForAll{$x\in \mathcal C_n$}
  \ForAll{$\widetilde y\in\Y$ with $p_n(\widetilde y\mid x)>0$}
    \State Form $L_n^{x,\widetilde y}=L_n\cup\{(x,\widetilde y)\}$ and
    estimate $\widehat Q_{G,m}(L_n^{x,\widetilde y})$ for every $m$
  \EndFor
  \State Compute $\widehat g_{G,m}(x\mid L_n)$ for every $m$ by
  Eq.~\eqref{eq:embedding} and set
  $\widehat{\bm v}_G(x\mid L_n)=
  (\sqrt{\omega_m}\widehat g_{G,m}(x\mid L_n))_{m=1}^N$
\EndFor
\State \Return $\{\widehat{\bm v}_G(x\mid L_n):x\in \mathcal C_n\}$
\end{algorithmic}
\end{algorithm}

\begin{algorithm}[H]
\caption{Diversity-enhanced batch selection (\methoddiv)}
\label{alg:div}
\begin{algorithmic}[1]
\Require Candidates $\mathcal C_n$, embeddings $\widehat{\bm v}_G(x\mid L_n)$, batch size
$1\leq b_n\leq|\mathcal C_n|$
\State If $b_n=|\mathcal C_n|$, \Return $\mathcal C_n$
\State Cluster all candidate embeddings by $k$-means with $k=b_n$; retry up to seven times if any cluster is empty
\ForAll{remaining empty clusters}
  \State Among points in clusters of size at least two, find the point farthest from its own centroid
  \State Move that point to the empty cluster and update both centroids
\EndFor
\State Recompute the centroids $\bm\xi_j$ of the resulting clusters $\mathcal K_j$
\ForAll{$j=1,\ldots,b_n$}
  \State
  $x_j\gets\argminn_{x\in\mathcal K_j}
  \|\widehat{\bm v}_G(x\mid L_n)-\bm\xi_j\|_2^2$
\EndFor
\State \Return $\{x_1,\ldots,x_{b_n}\}$
\end{algorithmic}
\end{algorithm}

Algorithm~\ref{alg:div} resolves distance ties by candidate order. Each
repair fills one empty cluster without emptying another, even if all the
embeddings coincide. The algorithm uses every candidate supplied to it:
the full remaining pool on three tasks and a sample of \num{div.path.pool} on
PathMNIST (Appendix~\ref{app:div-batch}).

\section{Experimental Details and Supporting Results}
\label{app:experimental-details}

The controlled problems are detailed in Appendix~\ref{app:controlled-detail}.
For the public-data studies, the main comparisons are in
Appendices~\ref{app:binary-results}--\ref{sec:exp-faithful} and
\ref{app:div-batch}. Appendix~\ref{app:direct-q} compares hypothetical
updates with refitting. We report earlier studies separately in
Appendix~\ref{app:historical} and document the provenance of both sets
of results in Appendix~\ref{app:provenance}.

\subsection{Controlled decision problems in detail}
\label{app:controlled-detail}

We first remove every approximation. In finite hypothesis models the
posterior, the hypothetical updates, and both terms of
Eq.~\eqref{eq:exact-acquisition} are available in closed form, so policies
differ through their scores alone. Across \num{exact.e0.repeats} randomized
instances the identities and invariances of Section~\ref{sec:method} hold to
within $\num{exact.e0.maxerr}$, and every analytic expectation reported below
agrees with an independent \num{exact.mc.repeats}-draw \acl{mc} estimate.
The constructions below isolate one property of the utility term each, and
Table~\ref{tab:constructed-consequences} collects their outcomes. We keep the
labels of the frozen mechanism corpus: E0 verifies the identities and
invariances themselves, E1 and E2 concern queries that can cross a decision
boundary, E3 and its randomized extension P3 concern complete action rows, E4
concerns updates confined to one action region, E5 compares \methodhard{} with
acquisition driven by utility alone, and E6 is a batch-selector fixture. One-step scores for E3 and
E6 appear in Appendix Table~\ref{tab:exact-mechanisms-appendix}, which
lists every one-step fixture.

The first property is sensitivity to boundary crossing, which constructions E1
and E2 isolate. A binary screening table with a $19{:}1$ false-negative to false-positive cost
has Bayes threshold $0.05$. One candidate's label can carry a prediction
across this threshold; a nuisance candidate produces a larger expected change
in probability but can never change an action. \acs{bemps} scores the pair
$\num{exact.e1.bemps.scores}$ and queries the nuisance candidate. The
\acs{evsi} term raises only the first score, to $\num{exact.e1.hard.scores}$,
and reverses the choice. In the analytic sequential extension, which repeats
this one-step comparison over \num{exact.e1.modules.actionable}
decision-relevant and \num{exact.e1.modules.actionable} nuisance modules,
Hard spends its budget on
$\num{exact.e1.hard.actionable}$ decision-relevant modules and \acs{bemps} on
$\num{exact.e1.bemps.actionable}$, so terminal normalized regret is
$\num{exact.e1.hard.finalregret}$ versus $\num{exact.e1.bemps.finalregret}$.
Construction E2 adds a three-action triage table in which two queries cross
different boundaries with equal predictive movement: \acs{bemps} ties them
($\num{exact.e2.bemps.scores}$), whereas Hard separates them by the size of
the decision consequence ($\num{exact.e2.hard.scores}$).

The same argument explains the motivation for Soft: the Hard utility
term is exactly zero when no single label can cross a boundary. Construction
E4 places both candidates inside one action region, and Hard accordingly ties a
decision-relevant and a nuisance query at $\num{exact.e4.hard.scores}$, while
the utility-gap curvature of Soft (Eq.~\ref{eq:boundary-metric}) separates
them ($\num{exact.e4.soft.scores}$). In the associated shared-latent
sequential simulation (\num{exact.sequential.seeds} paired seeds, $\lambda=1$,
$\tau=0.02$, nuisance-first tie-breaking for \acs{bemps}), Soft lowers mean
cumulative regret from \num{exact.e4.bemps.cumregret} to
\num{exact.e4.soft.cumregret}, a $\num{exact.e4.reductionpct}\%$ reduction.
Because \acs{bemps} scores the two queries almost equally, the size of this
reduction depends on how its near-ties are broken. Over nuisance-first,
decision-relevant-first, and random tie-breaking, with and without a numerical
tolerance, it ranges from $\num{audit.e4.tie.minpct}\%$ to
$\num{audit.e4.tie.maxpct}\%$; its direction never changes.

The constructions so far are binary, where
Proposition~\ref{prop:binary-quadratic} shows that cost-weighting a quadratic
score cannot alter exact rankings. Construction P3 probes the multi-action
counterpart, in which a utility table is more than a set of outcome weights. In \num{find.p3.worlds} paired worlds, generated as small
martingale-preserving perturbations of one three-action construction, we
change the action rows of the utility table while holding every column sum
fixed, leaving the comparator's column-sum weights unchanged. Hard and Soft switch their
selected query in \num{find.p3.hard.switches} and \num{find.p3.soft.switches}
worlds; \acs{bemps} and a column-weighted quadratic score switch in
\num{find.p3.bemps.switches} and \num{find.p3.legacy.switches}.

The last construction, E5, turns from what the utility term adds to what the
proper-score base costs, since retaining that base is a design choice rather
than a necessity.
Against utility-only acquisition in 100 paired finite worlds, Hard lowers the
budget-normalized \acf{aulc} of the Brier score by
\num{find.e5.brier.reductionpct} and of the \acf{nll} by
\num{find.e5.nll.reductionpct}, but its decision-regret \acs{aulc} is
higher at each of three evaluation cost ratios, by
\num{find.e5.mixed.increasepct} under their equal mixture (Appendix
Table~\ref{tab:e5-tradeoff}). \method{} therefore trades some finite-budget
decision regret for probability accuracy.

Together, the constructions isolate the role of decision information. Under exact look-ahead the utility term
redirects queries where Theorem~\ref{thm:acquisition} says it should, and in
E1 and E4 the redirection lowers decision regret. They are designed unit
tests of the mechanism: they show what the utility term does when candidates
carry boundary-crossing value (Hard) or utility-gap value (Soft) that the
base score underrates, not how often such candidates occur. E5 adds that the
proper-score base costs regret relative to utility-only acquisition. Whether
the mechanism yields a benefit with learned, approximate posteriors on public
medical tasks is the subject of the remaining sections.

\subsection{Exact finite-model results}

\begin{table}[!t]
\centering
\caption{Exact mechanism gates. Scores separated by a slash follow the
candidate order shown. All analytic expectations pass independent \num{exact.mc.repeats}-draw
\acl{mc} checks. These are constructed mechanism tests, not estimates of
medical performance.}
\label{tab:exact-mechanisms-appendix}
\small
\begin{adjustbox}{max width=\linewidth}
\begin{tabular}{@{}llll@{}}
\toprule
Gate & Candidate order & Comparator & Current construction \\
\midrule
E1: boundary crossing & actionable/nuisance & \acs{bemps} $\num{exact.e1.bemps.scores}$ & Hard $\num{exact.e1.hard.scores}$ \\
E2: consequence magnitude & low/high boundary & \acs{bemps} $\num{exact.e2.bemps.scores}$ & Hard $\num{exact.e2.hard.scores}$ \\
E3: complete rows & $x_A/x_B$ & \acs{bemps} selects $x_B$ under both $U$ & Hard selects $x_A/x_B$ under $U_A/U_B$ \\
E4: within-region geometry & actionable/nuisance & Hard $\num{exact.e4.hard.scores}$ & Soft $\num{exact.e4.soft.scores}$ \\
\bottomrule
\end{tabular}
\end{adjustbox}
\end{table}

\paragraph{Full action rows preserve policy distinctions.}
E3 and its P3 extension hold column sums fixed while changing complete action
rows. Hard and Soft change their selected query with the policy in all
\num{find.p3.hard.switches} and \num{find.p3.soft.switches} paired P3 worlds,
respectively; \acs{bemps} and the legacy quadratic construction do not.
Together with Proposition~\ref{prop:binary-quadratic}, this identifies a
representational limitation of fixed quadratic weighting. It does not establish
that DUSAL is the only remedy or that it improves public-data performance.

\paragraph{Boundary-crossing and within-region learning.}
The E1 sequential extension selects all \num{exact.e1.modules.actionable}
actionable modules with Hard and none with \acs{bemps}. Its deterministic
expected-opportunity curves end at regret \num{exact.e1.hard.finalregret}
versus \num{exact.e1.bemps.finalregret}, normalized by the construction's total
available opportunity, not by the public-data decision scale. Only E1's Random
control uses repeated seeds. In the shared-latent E4 simulation, Soft at
$\lambda=1,\tau=0.02$ reduces mean cumulative native regret from
\num{exact.e4.bemps.cumregret} to \num{exact.e4.soft.cumregret} over
\num{exact.sequential.seeds} paired seeds. That sequential comparison is
Soft versus \acs{bemps}; the Hard tie is a one-step result. These are
constructed consequences, not general performance guarantees. Hard's utility
term vanishes when all positive-probability hypothetical updates stay in one
Bayes-action region; its base term remains. E1's nuisance query illustrates
this condition with the identical full score $\num{exact.e1.nuisance.score}$.

\paragraph{Prediction--decision trade-off.}
E5 compares Hard ($\lambda=1$) with utility-only acquisition under the same binary $19{:}1$
table, finite posterior, and normalized utility weight. Each of 100 paired
worlds contains 32 hypotheses, 200 reference points, 25 candidates, and an
eight-query budget; no neural training loss differs between arms. Budget-averaged
decision regret is evaluated under three cost ratios and their equal mixture.
Table~\ref{tab:e5-tradeoff} reports all endpoints: Hard improves Brier and \acs{nll},
but incurs higher regret at every tested ratio, including the acquisition
ratio. Thus preserving a strictly proper score is a principled probabilistic
objective, not empirical robustness to cost misspecification or a guarantee of
best finite-budget decisions. The example quantifies a trade-off that would be
hidden by reporting only predictive metrics.

\begin{table}[!t]
\centering
\caption{E5 prediction--decision trade-off. Entries are mean AULCs over 100
paired finite worlds: each trajectory is integrated trapezoidally over steps
0--8 and divided by 8. All endpoints are lower-is-better. Regret uses each table's
native cost units, and ``mixture'' averages the three regrets equally. Relative
change is $(\overline{\mathrm{Hard}}-\overline{\mathrm{utility\mbox{-}only}})/
\overline{\mathrm{utility\mbox{-}only}}$. The last column counts worlds in
which Hard is strictly better, not a significance test. Bold marks the lower
unrounded mean within each row only; metrics have different scales.}
\label{tab:e5-tradeoff}
\footnotesize
\begin{tabular}{@{}lrrrr@{}}
\toprule
Endpoint (AULC) & Hard & Utility-only & Relative change & Hard better / 100 \\
\midrule
Regret, $15{:}1$ & $\num{find.e5.r15.hard}$ & $\bestcell{\num{find.e5.r15.utility}}$ & $\adversedelta{\num{find.e5.r15.relpct}}$ & \num{find.e5.r15.wins} \\
Regret, $19{:}1$ & $\num{find.e5.r19.hard}$ & $\bestcell{\num{find.e5.r19.utility}}$ & $\adversedelta{\num{find.e5.r19.relpct}}$ & \num{find.e5.r19.wins} \\
Regret, $25{:}1$ & $\num{find.e5.r25.hard}$ & $\bestcell{\num{find.e5.r25.utility}}$ & $\adversedelta{\num{find.e5.r25.relpct}}$ & \num{find.e5.r25.wins} \\
Regret, mixture & $\num{find.e5.mixed.hard}$ & $\bestcell{\num{find.e5.mixed.utility}}$ & $\adversedelta{\num{find.e5.mixed.relpct}}$ & \num{find.e5.mixed.wins} \\
\midrule
Brier & $\bestcell{\num{find.e5.brier.hard}}$ & $\num{find.e5.brier.utility}$ & $\num{find.e5.brier.relpct}$ & \num{find.e5.brier.wins} \\
\acs{nll} & $\bestcell{\num{find.e5.nll.hard}}$ & $\num{find.e5.nll.utility}$ & $\num{find.e5.nll.relpct}$ & \num{find.e5.nll.wins} \\
\bottomrule
\end{tabular}
\end{table}

\paragraph{Batch-selector coverage.}
E6 is a separate \num{exact.e6.rows}-row fixture with manually specified
scores and embeddings, not an end-to-end Bayesian experiment from a common
generative model. Its Hard-based DIV selector covers
\num{exact.e6.div.coverage} actionable modules versus
\num{exact.e6.scalar.coverage} for scalar Hard. The stored ``normalized regret''
is defined as $1-\mathrm{coverage}/4$: the resulting
\num{exact.e6.div.regret} versus \num{exact.e6.scalar.regret} is the same
coverage result, not a second decision outcome. Comparisons with other
selectors also change fabricated input geometry, so they cannot isolate a
single component or establish public-data \methoddiv{} efficacy. The batch
study in Appendix~\ref{app:div-batch} evaluates the latter directly.

\subsection{Data, preprocessing, and declared decision problems}
\label{app:data}

PneumoniaMNIST contains 4,708/524/624 official train/validation/test images,
uses label 0 for normal and label 1 for pneumonia, and is distributed under CC
BY 4.0 as part of MedMNIST v2 \citep{YangEtAl2023}. BreastMNIST has 546/78/156
official images with label 0 for malignant and label 1 for normal/benign. We
use the official $28\times28$ grayscale representation, convert to a tensor,
and normalize with mean and standard deviation 0.5; no augmentation is
applied.

For \acs{ade}, the preprocessing script reads the training split of
\texttt{SetFit/ade\_corpus\_v2\_classification}
\citep{GurulingappaEtAl2012}. By default, it samples up to 6,000 texts
in proportion to class size, then constructs a stratified 70/15/15
split (seed 0 for each step, with per-class counts rounded down).
The default encoder, \texttt{NeuML/pubmedbert-base-embeddings}, produces
the frozen 768-dimensional sentence embeddings used by the MLP.
The recorded split contains 4,201 training, 899 validation and
899 test examples. Each run starts with 100 labeled training examples,
leaving 4,101 candidates. The cached split is fixed across runs; the
cache format does not retain source record IDs or model revision IDs.

The protocol reserves test rows for evaluation. Initial and acquired labels
come from the training split; the reference cohort is sampled once from the
initial unlabeled training pool and fixed for the run.

\paragraph{Sentence overlap in \acs{ade}.}
The split assigns rows, not unique sentences. We replayed the sampling and
partitioning steps on the public training file (SetFit revision
\texttt{0d5751865d26}). The reconstructed 5,999 rows contain 5,718 distinct
sentences. Exact text matches link 42 of 899 test rows to the training pool,
including 41 of 262 positive test rows. Another eight test rows match
validation but not training, for 50 test rows in total. Of 899 validation
rows, 55 match the training pool. Ignoring case and repeated whitespace
gives the same counts.

These counts reproduce the recorded split sizes but have not been verified
against the original embedding cache. A match in the pool does not establish
that its label was acquired. The reported \acs{ade} comparisons use the
original split throughout; the effect of overlap on their magnitude and
direction is unknown. Assessing generalization to unseen sentences requires
grouping duplicate texts before splitting and repeating selection and evaluation.

\begin{table}[!t]
\centering
\caption{Per-dataset protocol of the frozen cost search and confirmation, read
back from stored run configurations. $N_{\rm val}$ is the discovery evaluation
split; $N_{\rm test}$ is the sealed confirmation split; $N_{\rm ref}$ is the
fixed, uniformly weighted reference cohort. The positive class carries the
false-negative cost. Checkpoints include the initial evaluation and one
evaluation after each acquired batch.}
\label{tab:protocol}
\scriptsize
\begin{adjustbox}{max width=\linewidth}
\begin{tabular}{@{}lrrrrrrrrll@{}}
\toprule
Dataset & Pool & $N_{\rm ref}$ & $N_{\rm val}$ & $N_{\rm test}$ & Init & Budget & Batch & \makecell{Evaluation\\checkpoints} & Backbone & Positive class \\
\midrule
BreastMNIST & 506 & 506 & \num{disc.breast.neval} & 156 & 40 & 300 & 20 & 16 & ResNet-18 $\times5$, 50 ep & label 0 (malignant) \\
PneumoniaMNIST & 4,608 & 1,024 & \num{disc.pneumonia.neval} & 624 & 100 & 1,000 & 50 & 21 & ResNet-18 $\times5$, 50 ep & label 1 (pneumonia) \\
\acs{ade} & 4,101 & 1,024 & \num{disc.ade.neval} & 899 & 100 & 1,500 & 100 & 16 & MLP $\times5$, 30 ep & label 1 (event) \\
\bottomrule
\end{tabular}
\end{adjustbox}
\end{table}

The cost-discovery and confirmation problems are binary with action $a$ declaring class
$a$: $C(a,y)=c_{\rm FN}$ when $a$ is the negative declaration and $y$ the
positive class, $C(a,y)=c_{\rm FP}$ for the reverse, and zero on the
diagonal. With $c_{\rm FP}=1$ the sweep sets $c_{\rm FN}$ to the cost ratio,
so the Bayes threshold on the positive-class probability is
$t^\star=1/(1+c_{\rm FN})$ and $\Ldec=c_{\rm FN}$. The ratios are research
specifications; they were not elicited from clinicians and are not deployment
recommendations. Positive scalar cost rescaling does not change the Bayes
action or normalized endpoint; adding an outcome-only offset can translate the
absolute endpoint while preserving paired contrasts on the same outcomes.

For the selected binary problems, the protocol gives the following costs.
Rows index the declared class and columns the observed class, both in
dataset order $(0,1)$, with $U=-C$:
\[
 C_{\rm Breast,bin}=\begin{pmatrix}0&1\\1.5&0\end{pmatrix},\quad
 C_{\rm Pneumonia}=\begin{pmatrix}0&9\\1&0\end{pmatrix},\quad
 C_{\rm ADE}=\begin{pmatrix}0&1.5\\1&0\end{pmatrix}.
\]
The false-negative cost changes position because the positive class is
0 for BreastMNIST and 1 for PneumoniaMNIST and \acs{ade}.

R-CORE and the posterior-backend study use two additional stylized rectangular
cost tables. In row order, the actions are discharge, further assessment
and intervention for BreastMNIST, and routine follow-up, expedited review
and urgent referral for RetinaMNIST. Columns follow the native class order:
\[
 C_{\rm Breast}=
 \begin{pmatrix}25&0\\2&2\\0&8\end{pmatrix},\qquad
 C_{\rm Retina}=
 \begin{pmatrix}0&0&4&12&20\\1&1&0&3&8\\6&6&2&0&0\end{pmatrix}.
\]
RetinaMNIST has 1,080/120/400 official images and five ordered grades
\citep{YangEtAl2023}. All three actions in each table are effective on the
declared simplex. These tasks test rectangular action semantics, not clinical
validity of the numerical costs.

\subsection{Metric semantics}

Secondary summaries use \acf{auroc}, \acf{auprc}, macro-F1, the Brier score,
\acf{nll}, and \acf{ece}.

\begin{table}[!t]
\centering
\caption{Metric definitions after the endpoint correction. Reference-action
regret is relative to a fitted model predictive, rather than the true
conditional distribution or observed clinical outcomes.}
\label{tab:metric-semantics}
\small
\begin{adjustbox}{max width=\linewidth}
\begin{tabular}{@{}p{.27\linewidth}p{.55\linewidth}l@{}}
\toprule
Metric & Definition and role & Direction \\
\midrule
Realized cost norm. & Held-out $N^{-1}\sum_i C(a(q_i),y_i)/\Ldec$; public-data endpoint & lower \\
Reference-action regret norm. & $N^{-1}\sum_i\Reg_U(q_i;p_{\rm ref,i})/\Ldec$ for a fully supervised \acs{ce} predictive; optional diagnostic & lower \\
\acs{auroc}/\acs{auprc}/macro-F1 & Predictive discrimination summaries; secondary & higher \\
Brier/\acs{nll}/\acs{ece} & Probability accuracy/calibration summaries; secondary & lower \\
Hard \acs{evsi} & Expected Hard decision-regret term in acquisition; mechanism diagnostic & -- \\
Soft action \acs{kl} & Expected $\lambda\tau\KL\{\rho(q)\Vert\rho(p)\}$ contribution; not \acs{evsi} & -- \\
Hard non-base share & Round-0 $\sum_x(\text{Hard}-\text{\acs{bemps}})/\sum_x\text{Hard}$; normalized declared-cost \acs{evsi} share & -- \\
Soft non-base share & Round-0 $\sum_x(\text{Soft}-\text{\acs{bemps}})/\sum_x\text{Soft}$; soft-action $\lambda\tau\KL$ share, not \acs{evsi} & -- \\
\bottomrule
\end{tabular}
\end{adjustbox}
\end{table}

\Acs{aulc} is the trapezoidal integral over the observed increasing label budgets,
divided by the budget range. Thus it is an average over the measured learning
curve, not an unnormalized area. The estimand is conditional on the fixed
benchmark tasks; bootstrap intervals therefore resample seeds, not datasets.
The one-sided limits below bound the paired difference. They are not equivalence
tests, and nonsignificance alone does not establish equivalence.

\subsection{Matched-control protocol of the binary confirmation}
\label{app:protocol-detail}

Moving to public data replaces the exact posterior by a retrained deep
ensemble and the exact update by an approximation. The protocol is built so
that, despite these changes, a difference between arms can still be attributed
to the utility term.

We use BreastMNIST and PneumoniaMNIST \citep{YangEtAl2023} and binary
\acf{ade} classification. The image tasks use five-member ResNet-18 ensembles;
\acs{ade} uses five MLP heads on frozen PubMedBERT embeddings. Label budgets of
300, 1,000, and 1,500 are added to small initial sets, and the ensemble is
retrained after every acquired batch (Appendix Table~\ref{tab:protocol}).

The comparison is a matched control. \acs{bemps} is \method{} with
$\lambda=0$, and we compare it with \methodhard{}
($\lambda=1$) and \methodsoft{} ($\lambda=1$, $\tau=0.05$). Within a seed all
arms share \acf{ce} training, ensemble and seed streams, initial labels, and a
fixed reference cohort. They consequently start from the same fitted model and
score the same candidates, and at the first round their score difference is
exactly the utility term. The term is cheap: on BloodMNIST acquisition takes
\num{ga.blood.time.hard.acq} s per round for \methodhard{} against
\num{ga.blood.time.bemps.acq} s for \acs{bemps}, and on PathMNIST
\num{ga.path.time.hard.acq} s against \num{ga.path.time.bemps.acq} s, while
retraining the ensemble takes about \num{ga.blood.time.bemps.train} s per round
for every arm, so a full run costs \num{ga.blood.time.hard.total} against
\num{ga.blood.time.bemps.total} minutes on one GPU (Appendix
Table~\ref{tab:ga-scan} lists every arm).

A matched control still requires a decision problem. The utility table is an
input to \method{}, and the benchmarks do not supply one. Instead of fixing
costs by hand, a validation-only search compares the
three arms at \num{disc.nratios} \acf{fn} to \acf{fp} cost ratios
(\acs{fn}:\acs{fp}) from $1{:}1$ to $99{:}1$, with \num{disc.nseeds} paired seeds per cell (\num{disc.nruns}
runs) and test labels unread. A rule fixed beforehand selects, per dataset,
the cell with the lowest one-sided 95\% upper confidence bound on the paired
\method{}$-$\acs{bemps} difference: $\num{disc.breast.sel.ratio}{:}1$ for
BreastMNIST, $\num{disc.pneumonia.sel.ratio}{:}1$ for PneumoniaMNIST, and
$\num{disc.ade.sel.ratio}{:}1$ for \acs{ade} (Appendix
Table~\ref{tab:disc-sweep}). The search thus places the confirmation where validation evidence was most
favorable to \method{}, although that evidence is weak: only
\num{disc.ucbneg} of the \num{disc.ncells} validation bounds lie below zero,
about the number expected by chance (\num{disc.expectedfp}). The ratios define
research decision problems and are not clinical recommendations. All three are
binary two-action problems; Appendix~\ref{sec:exp-grouped} separately studies
multiclass outcomes grouped into deployment actions.

Test rows were reserved for confirmation; for possible sentence overlap
on \acs{ade}, see Appendix~\ref{app:data}. All three
arms are rerun at the selected costs on \num{conf.npairs} fresh
seeds, disjoint from the validation seeds, and evaluated on held-out test
splits (\num{conf.nartifacts} runs). The endpoint is the budget-normalized
\acf{aulc} of held-out realized cost divided by the decision scale $\Ldec$
(Appendix Table~\ref{tab:metric-semantics}); the estimand is \method{} minus
\acs{bemps}, so negative values favor \method{}. The \num{conf.family}
contrasts (three tasks, Hard and Soft) form one family, tested by one-sided
exact paired signed-rank randomization with Holm control at
$\alpha=\num{conf.alpha}$ and accompanied by \num{conf.boot}-replicate paired
bootstrap 95\% \acfp{ci}. The analysis plan, including a commitment not to search
further costs after an unsupported result, was fixed before confirmation
(Appendix~\ref{app:cost-search}).

\subsection{Frozen cost search and fresh-seed confirmation}
\label{app:cost-search}

\paragraph{Selection rule.}
Discovery evaluated every cell on the validation split with test labels sealed
(the selection record stores \texttt{test\_set\_accessed=\num{disc.testaccessed}}).
A cell is eligible if at least 80\% of seeds are nondegenerate in action, at
least 50\% of seeds change their acquired set relative to \acs{bemps}, the
mean acquired-set Jaccard distance is at least 0.01, and the positive action
carries at least 1\% mass. Among eligible cells the rule ranks by one-sided
95\% \acs{ucb} of the paired \acs{aulc} difference (20,000 paired-bootstrap
replicates), then paired mean, then cost-grid order, Hard before Soft, and
selects the top cell per dataset; the analyzer refuses to select from an
unsealed split. Every one of the \num{disc.ncells} cells was eligible. Only
\num{disc.ucbneg} validation UCBs fall below zero, each by less than $10^{-4}$,
versus the nominal count \num{disc.expectedfp}; dependence among cells means
this count is not a calibrated null test.

\begin{table}[!t]
\centering
\caption{Complete validation cost sweep: relative change in realized-cost
\acs{aulc}, \method{} versus \acs{bemps}, over \num{disc.nseeds} paired seeds
per cell (negative favors \method{}). $t^\star$ is the Bayes threshold on the
positive-class probability. Bold marks the \num{disc.ucbneg} cells whose
one-sided 95\% \acs{ucb} lies below zero; the selected cell per dataset is the
eligible cell with the lowest \acs{ucb}.}
\label{tab:disc-sweep}
\scriptsize
\begin{adjustbox}{max width=\linewidth}
\begin{tabular}{@{}rr|rr|rr|rr@{}}
\toprule
\acs{fn}:\acs{fp} & $t^\star$ & \multicolumn{2}{c|}{BreastMNIST} & \multicolumn{2}{c|}{PneumoniaMNIST} & \multicolumn{2}{c}{\acs{ade}} \\
 & & \hardsetting{Hard} & \softsetting{Soft} & \hardsetting{Hard} & \softsetting{Soft} & \hardsetting{Hard} & \softsetting{Soft} \\
\midrule
1 & .500 & $\num{disc.breast.r1.hard.relchg}$ & $\num{disc.breast.r1.soft.relchg}$ & $\num{disc.pneumonia.r1.hard.relchg}$ & $\num{disc.pneumonia.r1.soft.relchg}$ & $\num{disc.ade.r1.hard.relchg}$ & $\num{disc.ade.r1.soft.relchg}$ \\
1.5 & .400 & $\num{disc.breast.r1p5.hard.relchg}$ & $\favdelta{\num{disc.breast.r1p5.soft.relchg}}$ & $\num{disc.pneumonia.r1p5.hard.relchg}$ & $\num{disc.pneumonia.r1p5.soft.relchg}$ & $\num{disc.ade.r1p5.hard.relchg}$ & $\num{disc.ade.r1p5.soft.relchg}$ \\
2 & .333 & $\num{disc.breast.r2.hard.relchg}$ & $\num{disc.breast.r2.soft.relchg}$ & $\num{disc.pneumonia.r2.hard.relchg}$ & $\num{disc.pneumonia.r2.soft.relchg}$ & $\num{disc.ade.r2.hard.relchg}$ & $\num{disc.ade.r2.soft.relchg}$ \\
3 & .250 & $\num{disc.breast.r3.hard.relchg}$ & $\num{disc.breast.r3.soft.relchg}$ & $\num{disc.pneumonia.r3.hard.relchg}$ & $\num{disc.pneumonia.r3.soft.relchg}$ & $\num{disc.ade.r3.hard.relchg}$ & $\num{disc.ade.r3.soft.relchg}$ \\
4 & .200 & $\num{disc.breast.r4.hard.relchg}$ & $\num{disc.breast.r4.soft.relchg}$ & $\num{disc.pneumonia.r4.hard.relchg}$ & $\num{disc.pneumonia.r4.soft.relchg}$ & $\num{disc.ade.r4.hard.relchg}$ & $\num{disc.ade.r4.soft.relchg}$ \\
6 & .143 & $\num{disc.breast.r6.hard.relchg}$ & $\num{disc.breast.r6.soft.relchg}$ & $\num{disc.pneumonia.r6.hard.relchg}$ & $\num{disc.pneumonia.r6.soft.relchg}$ & $\num{disc.ade.r6.hard.relchg}$ & $\num{disc.ade.r6.soft.relchg}$ \\
9 & .100 & $\num{disc.breast.r9.hard.relchg}$ & $\num{disc.breast.r9.soft.relchg}$ & $\favdelta{\num{disc.pneumonia.r9.hard.relchg}}$ & $\favdelta{\num{disc.pneumonia.r9.soft.relchg}}$ & $\num{disc.ade.r9.hard.relchg}$ & $\num{disc.ade.r9.soft.relchg}$ \\
13 & .071 & $\num{disc.breast.r13.hard.relchg}$ & $\num{disc.breast.r13.soft.relchg}$ & $\num{disc.pneumonia.r13.hard.relchg}$ & $\num{disc.pneumonia.r13.soft.relchg}$ & $\num{disc.ade.r13.hard.relchg}$ & $\num{disc.ade.r13.soft.relchg}$ \\
19 & .050 & $\num{disc.breast.r19.hard.relchg}$ & $\num{disc.breast.r19.soft.relchg}$ & $\num{disc.pneumonia.r19.hard.relchg}$ & $\num{disc.pneumonia.r19.soft.relchg}$ & $\num{disc.ade.r19.hard.relchg}$ & $\num{disc.ade.r19.soft.relchg}$ \\
29 & .033 & $\num{disc.breast.r29.hard.relchg}$ & $\num{disc.breast.r29.soft.relchg}$ & $\num{disc.pneumonia.r29.hard.relchg}$ & $\num{disc.pneumonia.r29.soft.relchg}$ & $\num{disc.ade.r29.hard.relchg}$ & $\num{disc.ade.r29.soft.relchg}$ \\
49 & .020 & $\num{disc.breast.r49.hard.relchg}$ & $\num{disc.breast.r49.soft.relchg}$ & $\num{disc.pneumonia.r49.hard.relchg}$ & $\num{disc.pneumonia.r49.soft.relchg}$ & $\num{disc.ade.r49.hard.relchg}$ & $\num{disc.ade.r49.soft.relchg}$ \\
99 & .010 & $\num{disc.breast.r99.hard.relchg}$ & $\num{disc.breast.r99.soft.relchg}$ & $\num{disc.pneumonia.r99.hard.relchg}$ & $\num{disc.pneumonia.r99.soft.relchg}$ & $\num{disc.ade.r99.hard.relchg}$ & $\num{disc.ade.r99.soft.relchg}$ \\
\midrule
\multicolumn{2}{l|}{Spearman($\log$ ratio, rel.\ change)} & $\num{disc.trend.breast.hard.rho}$ & $\num{disc.trend.breast.soft.rho}$ & $\num{disc.trend.pneumonia.hard.rho}$ & $\num{disc.trend.pneumonia.soft.rho}$ & $\num{disc.trend.ade.hard.rho}$ & $\num{disc.trend.ade.soft.rho}$ \\
\bottomrule
\end{tabular}
\end{adjustbox}
\end{table}

\paragraph{Confirmation protocol.}
The confirmation manifest (SHA-256 prefix \texttt{\num{conf.manifest.sha}})
binds the selection record (\texttt{\num{conf.selection.sha}}), launcher
(\texttt{\num{conf.launcher.sha}}), source commit \texttt{\num{conf.commit}},
and code fingerprint \texttt{\num{conf.fingerprint}}; all
\num{conf.nimmutable} per-run scientific files are indexed by content hash
(\texttt{\num{conf.index.sha}}). Seeds \num{conf.seeds} are disjoint from the
discovery seeds \num{disc.seeds}. For each binary confirmation contrast,
we subtract the \acs{bemps} cost \acs{aulc} from the variant's within each
seed. We discard exact zeros and rank absolute differences, assigning tied
values their average rank. Under the signed-rank null, conditional on the
magnitudes, the nonzero signs are independent fair coin flips. The exact
one-sided $p$ value is the probability that the rank sum for negative
differences is at least as large as observed ($p=1$ if all differences
vanish). This null is stronger than a zero mean alone.

We report the mean difference with the 2.5th and 97.5th percentiles of
\num{conf.boot} bootstrap means obtained by resampling paired seeds.
The success rule requires a negative mean and Holm-adjusted
$p<\num{conf.alpha}$ across \num{conf.family} contrasts. The frozen claim
limit restricts any supported contrast to
its dataset--cost pair under the executed acquisition-only \acs{ce} protocol,
and the no-rescue rule forbids further cost search for this claim once the
family is unsupported.

\begin{table}[!t]
\centering
\caption[Fresh-seed effects at validation-selected costs.]{Fresh-seed effects at the
validation-selected costs (\num{conf.npairs} paired fresh test seeds per row).
``AULC B/D'' lists the \acs{bemps}/DUSAL normalized realized-cost \acs{aulc}
means; lower is better. $\Delta=\text{DUSAL}-\text{\acs{bemps}}$, and the
bracketed values are its two-sided marginal paired-bootstrap 95\% \acs{ci}.
Relative change is $\Delta/\text{BEMPS}$, so negative favors DUSAL. ``Fav.''
counts seeds with $\Delta<0$; the final column gives one-sided exact raw/Holm
$p$ values over the six prespecified contrasts. No contrast meets the success
rule.}
\label{tab:conf-primary}
\footnotesize
\begin{adjustbox}{max width=\linewidth}
\begin{tabular}{@{}llccrcc@{}}
\toprule
\makecell[l]{Dataset\\(\acs{fn}:\acs{fp})} & Arm &
\makecell{AULC\\B / D} & \makecell{$\Delta$ [95\% \acs{ci}]\\(absolute)} &
Rel.\ change & Fav. & \makecell{$p$\\raw / Holm} \\
\midrule
\multirow{2}{*}{\makecell[l]{BreastMNIST\\$\num{conf.breast.hard.ratio}{:}1$}} & \hardsetting{Hard} & $\num{conf.breast.hard.bemps}/\num{conf.breast.hard.dusal}$ & $\num{conf.breast.hard.delta}\ [\num{conf.breast.hard.cilow},\num{conf.breast.hard.cihigh}]$ & $\num{conf.breast.hard.relchg}$ & \num{conf.breast.hard.favorable} & $\num{conf.breast.hard.rawp}/\num{conf.breast.hard.holmp}$ \\
 & \softsetting{Soft} & $\num{conf.breast.soft.bemps}/\num{conf.breast.soft.dusal}$ & $\num{conf.breast.soft.delta}\ [\num{conf.breast.soft.cilow},\num{conf.breast.soft.cihigh}]$ & $\num{conf.breast.soft.relchg}$ & \num{conf.breast.soft.favorable} & $\num{conf.breast.soft.rawp}/\num{conf.breast.soft.holmp}$ \\
\addlinespace
\multirow{2}{*}{\makecell[l]{PneumoniaMNIST\\$\num{conf.pneumonia.hard.ratio}{:}1$}} & \hardsetting{Hard} & $\num{conf.pneumonia.hard.bemps}/\num{conf.pneumonia.hard.dusal}$ & $\num{conf.pneumonia.hard.delta}\ [\num{conf.pneumonia.hard.cilow},\num{conf.pneumonia.hard.cihigh}]$ & $\num{conf.pneumonia.hard.relchg}$ & \num{conf.pneumonia.hard.favorable} & $\num{conf.pneumonia.hard.rawp}/\num{conf.pneumonia.hard.holmp}$ \\
 & \softsetting{Soft} & $\num{conf.pneumonia.soft.bemps}/\num{conf.pneumonia.soft.dusal}$ & $\num{conf.pneumonia.soft.delta}\ [\num{conf.pneumonia.soft.cilow},\num{conf.pneumonia.soft.cihigh}]$ & $\num{conf.pneumonia.soft.relchg}$ & \num{conf.pneumonia.soft.favorable} & $\num{conf.pneumonia.soft.rawp}/\num{conf.pneumonia.soft.holmp}$ \\
\addlinespace
\multirow{2}{*}{\makecell[l]{\acs{ade}\\$\num{conf.ade.hard.ratio}{:}1$}} & \hardsetting{Hard} & $\num{conf.ade.hard.bemps}/\num{conf.ade.hard.dusal}$ & $\num{conf.ade.hard.delta}\ [\num{conf.ade.hard.cilow},\num{conf.ade.hard.cihigh}]$ & $\num{conf.ade.hard.relchg}$ & \num{conf.ade.hard.favorable} & $\num{conf.ade.hard.rawp}/\num{conf.ade.hard.holmp}$ \\
 & \softsetting{Soft} & $\num{conf.ade.soft.bemps}/\num{conf.ade.soft.dusal}$ & $\num{conf.ade.soft.delta}\ [\num{conf.ade.soft.cilow},\num{conf.ade.soft.cihigh}]$ & $\num{conf.ade.soft.relchg}$ & \num{conf.ade.soft.favorable} & $\num{conf.ade.soft.rawp}/\num{conf.ade.soft.holmp}$ \\
\bottomrule
\end{tabular}
\end{adjustbox}
\end{table}

\begin{table}[!t]
\centering
\caption{Precision and approximate sensitivity of the binary confirmation.
The benefit bound negates the one-sided 95\% bootstrap lower limit on the
mean paired difference and divides by the observed \acs{bemps} mean.
The paired standard deviation (\acs{sd}) uses the same denominator.
For $n$ seeds the approximate \acs{mde} is
$2.486\,\mathrm{sd}/\sqrt{n}$ (normal approximation, 80\% power,
one-sided $\alpha=0.05$). This is a planning estimate, not the power of
the Holm-adjusted signed-rank test. The discovery sweep used
\num{disc.nseeds} seeds.}
\label{tab:conf-bounds}
\small
\begin{adjustbox}{max width=\linewidth}
\begin{tabular}{@{}llrrrrrr@{}}
\toprule
Dataset & Arm & Benefit bound & \acs{sd} & \acs{mde}$_{20}$ & \acs{mde}$_{40}$ & \acs{mde}$_{80}$ & \acs{mde}$_{160}$ \\
\midrule
BreastMNIST & Hard & \num{bound.breast.hard.benefit} & \num{mde.breast.hard.sdpct} & \num{mde.breast.hard.n20} & \num{mde.breast.hard.n40} & \num{mde.breast.hard.n80} & \num{mde.breast.hard.n160} \\
 & Soft & \num{bound.breast.soft.benefit} & \num{mde.breast.soft.sdpct} & \num{mde.breast.soft.n20} & \num{mde.breast.soft.n40} & \num{mde.breast.soft.n80} & \num{mde.breast.soft.n160} \\
PneumoniaMNIST & Hard & \num{bound.pneumonia.hard.benefit} & \num{mde.pneumonia.hard.sdpct} & \num{mde.pneumonia.hard.n20} & \num{mde.pneumonia.hard.n40} & \num{mde.pneumonia.hard.n80} & \num{mde.pneumonia.hard.n160} \\
 & Soft & \num{bound.pneumonia.soft.benefit} & \num{mde.pneumonia.soft.sdpct} & \num{mde.pneumonia.soft.n20} & \num{mde.pneumonia.soft.n40} & \num{mde.pneumonia.soft.n80} & \num{mde.pneumonia.soft.n160} \\
\acs{ade} & Hard & \num{bound.ade.hard.benefit} & \num{mde.ade.hard.sdpct} & \num{mde.ade.hard.n20} & \num{mde.ade.hard.n40} & \num{mde.ade.hard.n80} & \num{mde.ade.hard.n160} \\
 & Soft & \num{bound.ade.soft.benefit} & \num{mde.ade.soft.sdpct} & \num{mde.ade.soft.n20} & \num{mde.ade.soft.n40} & \num{mde.ade.soft.n80} & \num{mde.ade.soft.n160} \\
\bottomrule
\end{tabular}
\end{adjustbox}
\end{table}

These aggregate bounds summarize whole learning curves. Figure~\ref{fig:learning-curves}
shows the BreastMNIST contrast across budgets; the validation advantage is
not recovered on the test seeds.

\begin{figure}[!t]
\centering
\includegraphics[width=\linewidth]{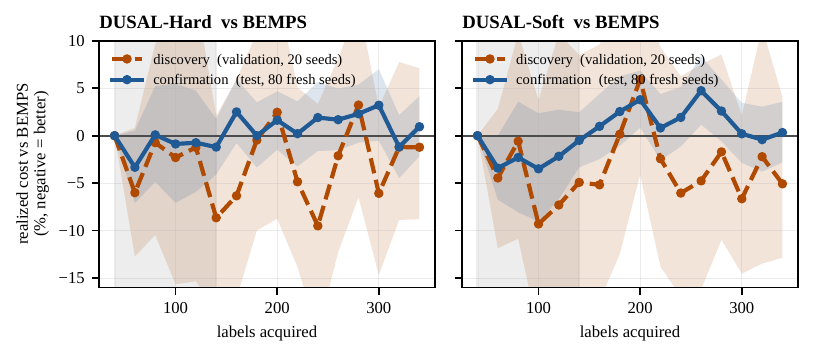}
\caption[Per-budget paired realized-cost difference on BreastMNIST.]{Per-budget paired difference in realized cost on BreastMNIST at
$1.5{:}1$, discovery (validation, \num{disc.nseeds} seeds) against
confirmation (test, \num{conf.npairs} fresh seeds), with paired-bootstrap 95\%
bands; relative effects use the ratio of means, matching the \acs{aulc}
convention. The discovery curve lies below zero across most of the budget;
the confirmation curve is slightly negative early and drifts positive after
about 150 labels, so  no sustained or phase-specific advantage
is visible. The shaded first third is the window later
pre-registered as the $\lambda$ studies' secondary endpoint.}
\label{fig:learning-curves}
\end{figure}

\subsection{Binary confirmation and replication: full results}
\label{app:binary-results}

We first examine which labels the methods acquire. In all
\num{eshare.round0.identical} first-round comparisons the arms score
identical candidate indices, which confirms the matched design. From that common start
the arms diverge: at the selected costs, on average
\num{jac.selected.absent.range} of the labels acquired by \method{} over a run
are absent from the matched \acs{bemps} run (Figure~\ref{fig:primary-chain}A).
The pattern is not specific to the selected costs. Across all
\num{disc.ncells} validation cells the paired-seed mean Jaccard similarity of
the acquired sets lies between \num{jac.min} and \num{jac.max}. For scale, two
independent uniformly random acquisitions of the same size would differ by
$1-b/N$, that is \num{audit.chance.breast}, \num{audit.chance.pneumonia}, and
\num{audit.chance.ade} on the three tasks for budget $b$ and pool size $N$, so
matched \method{} and \acs{bemps} runs remain far more alike than unrelated
runs.

The fractions are measured on the validation cohort. This study has no
utility-free, magnitude-matched perturbation control; the permuted-table
diagnostic in Appendix~\ref{sec:exp-grouped} is a different comparison.
Full-run overlap changes little
on the utility weight: on BreastMNIST it is \num{lam.breast20.l1.jac},
\num{lam.breast20.l4.jac}, and \num{lam.breast20.l8.jac} for
$\lambda=1,4,8$ (Appendix Table~\ref{tab:lambda-diag}), whereas the first
batch keeps changing with $\lambda$ (Appendix Table~\ref{tab:lamfree}). Changing the utility weight alters the first batch, and subsequent histories also differ; what fraction of the
full-run difference reflects decision-relevant selection, rather than
trajectory divergence after any early change, is not identified.

\begin{table}[!t]
\centering

\caption{Fresh-seed confirmation at the validation-selected costs: normalized
realized-cost \acs{aulc} on held-out test splits, mean over
\num{conf.npairs} paired seeds (lower is better). $\Delta$ is \method{} minus
\acs{bemps} with a two-sided marginal paired-bootstrap 95\% \acs{ci}; ``Rel.''
is $\Delta$ over the \acs{bemps} mean, so negative favors \method{}. ``Bound''
expresses the marginal one-sided 95\% benefit limit as a percentage of the
observed baseline. The \acf{mde} is a nominal normal approximation
(Table~\ref{tab:conf-bounds}). Holm-adjusted $p$ values cover all
\num{conf.family} contrasts.
Raw $p$ values and favorable-seed counts are in Appendix
Table~\ref{tab:conf-primary}. No interval excludes zero, so no entry is
highlighted.}
\label{tab:conf-main}
\footnotesize
\begin{adjustbox}{max width=\linewidth}
\begin{tabular}{@{}llccccrrc@{}}
\toprule
Dataset (\acs{fn}:\acs{fp}) & Variant & \acs{bemps}\,$\downarrow$ & \method{}\,$\downarrow$ & $\Delta$ [95\% \acs{ci}] & Rel.\ $\downarrow$ & Bound & \acs{mde} & Holm $p$ \\
\midrule
BreastMNIST ($\num{conf.breast.hard.ratio}{:}1$) & \hardsetting{Hard} & $\num{conf.breast.hard.bemps}$ & $\num{conf.breast.hard.dusal}$ & $\num{conf.breast.hard.delta}\ [\num{conf.breast.hard.cilow},\num{conf.breast.hard.cihigh}]$ & $\num{conf.breast.hard.relchg}$ & \num{bound.breast.hard.benefit} & \num{mde.breast.hard.n80} & $\num{conf.breast.hard.holmp}$ \\
 & \softsetting{Soft} & $\num{conf.breast.soft.bemps}$ & $\num{conf.breast.soft.dusal}$ & $\num{conf.breast.soft.delta}\ [\num{conf.breast.soft.cilow},\num{conf.breast.soft.cihigh}]$ & $\num{conf.breast.soft.relchg}$ & \num{bound.breast.soft.benefit} & \num{mde.breast.soft.n80} & $\num{conf.breast.soft.holmp}$ \\
\addlinespace
PneumoniaMNIST ($\num{conf.pneumonia.hard.ratio}{:}1$) & \hardsetting{Hard} & $\num{conf.pneumonia.hard.bemps}$ & $\num{conf.pneumonia.hard.dusal}$ & $\num{conf.pneumonia.hard.delta}\ [\num{conf.pneumonia.hard.cilow},\num{conf.pneumonia.hard.cihigh}]$ & $\num{conf.pneumonia.hard.relchg}$ & \num{bound.pneumonia.hard.benefit} & \num{mde.pneumonia.hard.n80} & $\num{conf.pneumonia.hard.holmp}$ \\
 & \softsetting{Soft} & $\num{conf.pneumonia.soft.bemps}$ & $\num{conf.pneumonia.soft.dusal}$ & $\num{conf.pneumonia.soft.delta}\ [\num{conf.pneumonia.soft.cilow},\num{conf.pneumonia.soft.cihigh}]$ & $\num{conf.pneumonia.soft.relchg}$ & \num{bound.pneumonia.soft.benefit} & \num{mde.pneumonia.soft.n80} & $\num{conf.pneumonia.soft.holmp}$ \\
\addlinespace
\acs{ade} ($\num{conf.ade.hard.ratio}{:}1$) & \hardsetting{Hard} & $\num{conf.ade.hard.bemps}$ & $\num{conf.ade.hard.dusal}$ & $\num{conf.ade.hard.delta}\ [\num{conf.ade.hard.cilow},\num{conf.ade.hard.cihigh}]$ & $\num{conf.ade.hard.relchg}$ & \num{bound.ade.hard.benefit} & \num{mde.ade.hard.n80} & $\num{conf.ade.hard.holmp}$ \\
 & \softsetting{Soft} & $\num{conf.ade.soft.bemps}$ & $\num{conf.ade.soft.dusal}$ & $\num{conf.ade.soft.delta}\ [\num{conf.ade.soft.cilow},\num{conf.ade.soft.cihigh}]$ & $\num{conf.ade.soft.relchg}$ & \num{bound.ade.soft.benefit} & \num{mde.ade.soft.n80} & $\num{conf.ade.soft.holmp}$ \\
\bottomrule
\end{tabular}
\end{adjustbox}

\end{table}

Do the different selections lower held-out decision cost? Table~\ref{tab:conf-main} reports every prespecified
contrast, and none is supported. The six point estimates lie within
$\num{conf.ade.soft.relchg}$ to $\num{conf.breast.hard.relchg}$ of the
\acs{bemps} mean, four favoring \method{} and two favoring \acs{bemps}, and
all six intervals contain zero. The smallest raw one-sided $p$ value,
\num{conf.minrawp} for \acs{ade} Soft, becomes \num{conf.minholm} after Holm
correction (Figure~\ref{fig:primary-chain}B).

With \num{conf.npairs} paired seeds the nominal \acs{mde} ranges from
\num{mde.pneumonia.hard.n80} to \num{mde.breast.soft.n80}. Using
$\alpha/\num{conf.family}$, the most stringent Holm threshold, increases
these approximations by a factor of about \num{audit.holm.mdefactor}.
The marginal benefit bounds range from \num{bound.pneumonia.soft.benefit}
to \num{bound.breast.soft.benefit} (Table~\ref{tab:conf-bounds}).
They are neither simultaneous bounds nor equivalence tests.
Precision is not the same as assay sensitivity,
however: the confirmation family contains no arm known to beat \acs{bemps} on
these tasks. A replication with two further arms tests whether acquisition
benefits against random sampling are detectable on the same endpoints.

The replication reruns all three arms together with random and entropy
sampling on the same three decision problems, costs, \num{bpc.n} seeds,
endpoint and Holm family (\num{bpc.nruns} runs), with the analysis fixed
before launch (Appendix~\ref{app:binary-replication}). It runs on different
hardware and library versions from the confirmation, and every arm is rerun
rather than only the two new ones, because runs from different environments
do not pair: the same seed, initial labels and random streams give a
different first-round model on the two machines, and pairing across them
would have injected an environment offset larger than the effect under test
and of either sign (Appendix~\ref{app:binary-replication}). The replication
therefore also asks whether the null depends on the environment it was
measured in.

The \acs{bemps}--random control passes on two tasks, but not the third.
On PneumoniaMNIST \acs{bemps} lowers realized-cost \acs{aulc} relative to
random sampling by \num{bpc.pneumonia.pc.rel}\ \num{bpc.pneumonia.pc.ci}
(\num{bpc.pneumonia.pc.fav} seeds favourable, $p\num{bpc.pneumonia.pc.p}$)
and on \acs{ade} by \num{bpc.ade.pc.rel}\ \num{bpc.ade.pc.ci}
($p\num{bpc.ade.pc.p}$), so the prespecified positive control passes on
both. On BreastMNIST it fails: \acs{bemps} and random sampling differ by
\num{bpc.breast.pc.rel}\ \num{bpc.breast.pc.ci}, with
\num{bpc.breast.pc.fav} seeds favorable. The estimate and its interval do not
establish an exactly zero effect. Entropy sampling separates from random
(\num{bpc.breast.entrand.rel}, $p=\num{bpc.breast.entrand.p}$), so the task
admits a detectable acquisition effect, but the \acs{bemps} control remains
unresolved. The BreastMNIST utility contrasts still estimate differences
against \acs{bemps}; they do not establish equivalence or detectable headroom
above that baseline.

The replication also finds no Holm-supported utility benefit among its \num{bpc.family} contrasts
(Appendix Table~\ref{tab:bpc-main}); the point estimates lie between
\num{bpc.pneumonia.hard.rel} and \num{bpc.breast.soft.rel}, and the smallest
raw one-sided $p$ value, \num{bpc.minrawp} for PneumoniaMNIST Hard
(\num{bpc.pneumonia.hard.rel}\ \num{bpc.pneumonia.hard.ci}), becomes
\num{bpc.minholm} after Holm correction. What the passing controls add is a
point of comparison. On PneumoniaMNIST and \acs{ade} the approximate
\acs{mde} for Hard is \num{bpc.pneumonia.mde.hard} and
\num{bpc.ade.mde.hard}, respectively. The measured advantage of
\acs{bemps} over random sampling is \num{bpc.pneumonia.pc.overmde} and
\num{bpc.ade.pc.overmde} times these estimates. The \acs{bemps} means
differ from the original confirmation by \num{bpc.breast.env.relpct},
\num{bpc.pneumonia.env.relpct} and \num{bpc.ade.env.relpct} across the two
environments (Appendix~\ref{app:binary-replication}), so the null is not a
property of one machine.

One further pattern in the replication bears on what a utility term refines.
Plain entropy sampling beats \acs{bemps} on all three tasks (\acs{bemps}
$-$ entropy \num{bpc.breast.bempsent.rel}, \num{bpc.pneumonia.bempsent.rel}
and \num{bpc.ade.bempsent.rel}, all three surviving Holm correction over the
three tasks with largest adjusted $p=\num{bpc.bempsent.holm3max}$), and
\methodhard{} inherits the deficit (\num{bpc.ade.hardent.rel} against
entropy on \acs{ade}, $p\num{bpc.ade.hardent.p}$).
Appendix~\ref{sec:exp-grouped} finds the same ordering on PathMNIST and the
reverse on BloodMNIST, and Appendix~\ref{sec:exp-faithful} shows that the
ordering changes with the posterior, representation, and training pipeline.

\subsection{Binary replication with random and entropy arms}
\label{app:binary-replication}

The replication of Section~\ref{sec:exp-results} reruns the confirmation's
three decision problems, costs and seeds \num{bpc.seeds} with five arms:
random and entropy sampling, \acs{bemps}, \methodhard{} and \methodsoft{}
at $\lambda=1$ (\num{bpc.nruns} runs, commit \texttt{\num{bpc.commit}}).
Its analysis was fixed before launch: a positive control per task
(\acs{bemps} minus random, gate passed when the bootstrap interval's upper
bound is below zero), the six Hard and Soft contrasts against \acs{bemps} as
a Holm family, the \acs{bemps} means against the stored confirmation as a
descriptive environment comparison, and the entropy comparisons as
secondaries. The unit of work was a seed block: all five arms of a seed ran
in one worker on one device, so every paired contrast is formed within a
single environment, and seeds rather than arms were distributed across
machines.

\begin{table}[!t]
\centering
\caption{Binary replication with random and entropy arms: paired relative
difference in normalized realized-cost \acs{aulc} over the comparator mean
(negative favors the first arm) with marginal paired-bootstrap 95\%
\acsp{ci}, $n=\num{bpc.n}$ seeds per task. Family rows show Holm-adjusted
$p$ values; control and secondary rows show raw two-sided $p$ values. The
\acs{bemps} $-$ entropy row is exploratory. \hardsetting{Bold blue} marks an
interval that excludes zero in the favorable direction.}
\label{tab:bpc-main}
\footnotesize
\begin{adjustbox}{max width=\linewidth}
\begin{tabular}{@{}llrcrcrc@{}}
\toprule
 & Contrast & \multicolumn{2}{c}{BreastMNIST} & \multicolumn{2}{c}{PneumoniaMNIST} & \multicolumn{2}{c}{\acs{ade}} \\
\cmidrule(lr){3-4}\cmidrule(lr){5-6}\cmidrule(lr){7-8}
 & & Rel.\ $\downarrow$ [95\% \acs{ci}] & $p$ & Rel.\ $\downarrow$ [95\% \acs{ci}] & $p$ & Rel.\ $\downarrow$ [95\% \acs{ci}] & $p$ \\
\midrule
\multirow{2}{*}{Controls}
 & \acs{bemps} $-$ random & $\num{bpc.breast.pc.rel}\ \num{bpc.breast.pc.ci}$ & $\num{bpc.breast.pc.p}$ & $\favdelta{\num{bpc.pneumonia.pc.rel}}\ \num{bpc.pneumonia.pc.ci}$ & $\num{bpc.pneumonia.pc.p}$ & $\favdelta{\num{bpc.ade.pc.rel}}\ \num{bpc.ade.pc.ci}$ & $\num{bpc.ade.pc.p}$ \\
 & entropy $-$ random & $\num{bpc.breast.entrand.rel}\ \num{bpc.breast.entrand.ci}$ & $\num{bpc.breast.entrand.p}$ & $\favdelta{\num{bpc.pneumonia.entrand.rel}}\ \num{bpc.pneumonia.entrand.ci}$ & $\num{bpc.pneumonia.entrand.p}$ & $\favdelta{\num{bpc.ade.entrand.rel}}\ \num{bpc.ade.entrand.ci}$ & $\num{bpc.ade.entrand.p}$ \\
\addlinespace
\multirow{2}{*}{\makecell[l]{Holm\\family}}
 & \hardsetting{Hard} $-$ \acs{bemps} & $\num{bpc.breast.hard.rel}\ \num{bpc.breast.hard.ci}$ & $\num{bpc.breast.hard.holmp}$ & $\num{bpc.pneumonia.hard.rel}\ \num{bpc.pneumonia.hard.ci}$ & $\num{bpc.pneumonia.hard.holmp}$ & $\num{bpc.ade.hard.rel}\ \num{bpc.ade.hard.ci}$ & $\num{bpc.ade.hard.holmp}$ \\
 & \softsetting{Soft} $-$ \acs{bemps} & $\num{bpc.breast.soft.rel}\ \num{bpc.breast.soft.ci}$ & $\num{bpc.breast.soft.holmp}$ & $\num{bpc.pneumonia.soft.rel}\ \num{bpc.pneumonia.soft.ci}$ & $\num{bpc.pneumonia.soft.holmp}$ & $\num{bpc.ade.soft.rel}\ \num{bpc.ade.soft.ci}$ & $\num{bpc.ade.soft.holmp}$ \\
\addlinespace
\multirow{2}{*}{Secondary}
 & \hardsetting{Hard} $-$ entropy & $\num{bpc.breast.hardent.rel}\ \num{bpc.breast.hardent.ci}$ & $\num{bpc.breast.hardent.p}$ & $\num{bpc.pneumonia.hardent.rel}\ \num{bpc.pneumonia.hardent.ci}$ & $\num{bpc.pneumonia.hardent.p}$ & $\num{bpc.ade.hardent.rel}\ \num{bpc.ade.hardent.ci}$ & $\num{bpc.ade.hardent.p}$ \\
 & \acs{bemps} $-$ entropy & $\num{bpc.breast.bempsent.rel}\ \num{bpc.breast.bempsent.ci}$ & $\num{bpc.breast.bempsent.p}$ & $\num{bpc.pneumonia.bempsent.rel}\ \num{bpc.pneumonia.bempsent.ci}$ & $\num{bpc.pneumonia.bempsent.p}$ & $\num{bpc.ade.bempsent.rel}\ \num{bpc.ade.bempsent.ci}$ & $\num{bpc.ade.bempsent.p}$ \\
\bottomrule
\end{tabular}
\end{adjustbox}
\end{table}

At this seed count, the approximate \acs{mde} values for BreastMNIST,
PneumoniaMNIST and \acs{ade} are \num{bpc.breast.mde.hard},
\num{bpc.pneumonia.mde.hard} and \num{bpc.ade.mde.hard} for Hard
(\num{bpc.breast.mde.soft}, \num{bpc.pneumonia.mde.soft} and
\num{bpc.ade.mde.soft} for Soft). These estimates describe sensitivity,
not a cutoff below which effects cannot be detected.

Every arm was rerun, rather than only the two new ones, because runs from
different environments do not pair. The replication ran on different
hardware and library versions from the stored confirmation, and under the
same seed, initial labels and random streams the first-round model differs
between the two. The paired correlation of \methodhard{} with \acs{bemps}
falls from \num{bpc.breast.xenv.rhowithin} within one environment to
\num{bpc.breast.xenv.rhocross} across the two on BreastMNIST
(\num{bpc.pneumonia.xenv.rhowithin} to \num{bpc.pneumonia.xenv.rhocross} on
PneumoniaMNIST, \num{bpc.ade.xenv.rhowithin} to \num{bpc.ade.xenv.rhocross}
on \acs{ade}), inflating the \acs{mde} by \num{bpc.breast.xenv.inflation},
\num{bpc.pneumonia.xenv.inflation} and \num{bpc.ade.xenv.inflation} times;
and the environment shifts the \acs{bemps} mean by
\num{bpc.breast.xenv.offset}, \num{bpc.pneumonia.xenv.offset} and
\num{bpc.ade.xenv.offset}, which on two of the three tasks exceeds the
effect under test. Pairing the new \methodhard{} runs against the stored
\acs{bemps} runs would have reported \num{bpc.breast.xenv.wrong},
\num{bpc.pneumonia.xenv.wrong} and \num{bpc.ade.xenv.wrong} in place of the
within-environment \num{bpc.breast.xenv.correct},
\num{bpc.pneumonia.xenv.correct} and \num{bpc.ade.xenv.correct}, reversing
the sign on BreastMNIST and \acs{ade}; the offset is systematic, so more
seeds would not remove it. The aggregate \acs{bemps} means nevertheless
agree across environments (\num{bpc.breast.env.fleet} against
\num{bpc.breast.env.stored} on BreastMNIST, \num{bpc.pneumonia.env.fleet}
against \num{bpc.pneumonia.env.stored} on PneumoniaMNIST and
\num{bpc.ade.env.fleet} against \num{bpc.ade.env.stored} on \acs{ade}), which
is the sense in which the null does not depend on the machine.

\subsection{Grouped-action confirmation with acquisition controls}
\label{sec:exp-grouped}

This study evaluates multiclass outcomes mapped to fewer deployment actions. BloodMNIST has eight classes and PathMNIST nine, each mapped to two actions with $\Ldec=\num{ga.blood.ldec}$. A proposed three-action DermaMNIST condition was excluded by the pilot gate. Six arms share the seed, initial labels, training rules, ensemble construction, and reference cohort: random, entropy, \acs{bemps}, Hard, Soft, and Hard acquiring under a permuted cost table. Evaluation always uses the true table.

The wrong-table arm permutes outcome columns. On BloodMNIST it moves the penalty for auto-accepting an immature granulocyte onto neutrophils and the erythroblast penalty onto monocytes; on PathMNIST it moves the tumour penalty onto mucus and the stroma penalty onto smooth muscle. Column permutation preserves the multiset of columns and, on the full simplex, the effective-action structure and decision scale. It need not preserve utility-score magnitudes on the observed predictive distributions. The comparison is a specification diagnostic motivated by negative-control reasoning \citep{LipsitchEtAl2010} and randomization-based sensitivity checks \citep{AdebayoEtAl2018}, not an identification result establishing a unique causal mechanism.

The available study summaries specify the decision scales and the column
changes above, but not every entry of the original $2\times 8$ and
$2\times 9$ tables. Neither the scale nor these changes uniquely determine
the costs. Exact replication of the grouped-action comparisons requires
the original numerical tables and class ordering.

An outcome-blind pilot selected the smallest $\lambda\in\{1,2,4,8\}$ whose mean first-batch Jaccard overlap with \acs{bemps} was at most \num{ga.pilot.threshold}. BloodMNIST and PathMNIST entered at $\lambda=\num{ga.lam}$; DermaMNIST was \num{ga.derma.status} at overlap \num{ga.pilot.derma.jaccard}. The two excluded contrasts remain in the planned family of \num{ga.family} but are not empirical null observations. Confirmation used \num{ga.blood.n} and \num{ga.path.n} fresh seeds, respectively, with the primary endpoint and inference procedure of Section~\ref{sec:exp-protocol}.

\paragraph{Decision-cost comparisons.}
\acs{bemps} improves on random by \num{ga.blood.pc.rel}\ \num{ga.blood.pc.ci} on BloodMNIST (\num{ga.blood.pc.fav} favorable seeds, $p\num{ga.blood.pc.p}$) and \num{ga.path.pc.rel}\ \num{ga.path.pc.ci} on PathMNIST ($p=\num{ga.path.pc.p}$). None of the four evaluated Hard/Soft contrasts passes the planned Holm correction; the smallest adjusted value is \num{ga.minholm}. Their estimates span \num{ga.blood.hard.rel} to \num{ga.blood.soft.rel}. The controls detect acquisition benefits; they establish neither a zero utility effect nor scope for improvement over \acs{bemps}.

The permuted-table estimates against \acs{bemps} are \num{ga.blood.perm.rel} ($p=\num{ga.blood.perm.p}$) and \num{ga.path.perm.rel} ($p=\num{ga.path.perm.p}$). Hard's whole-run Jaccard overlap with \acs{bemps} is \num{ga.blood.hard.jacfull} and \num{ga.path.hard.jacfull}; the corresponding wrong-table values are \num{ga.blood.permuted.jacfull} and \num{ga.path.permuted.jacfull}. Similar overlap summaries do not establish identical rankings, acquired examples, or mechanisms. They show that acquisition divergence alone cannot demonstrate useful alignment with the true decision problem.

\paragraph{Batch agreement and score activity.}
BloodMNIST scores all \num{ga.blood.overlap.ncand} candidates. Hard and \acs{bemps} share a median \num{ga.blood.overlap.r0med} of \num{ga.blood.batch.size} first-batch items (range \num{ga.blood.overlap.r0min}--\num{ga.blood.overlap.r0max}); Hard and the wrong-table arm share \num{ga.blood.overlap.permr0}. After retraining on labeled sets differing by at most \num{ga.blood.overlap.maxdiff} items in 210, second-batch Hard--\acs{bemps} overlap is \num{ga.blood.overlap.r1med} (range \num{ga.blood.overlap.r1min}--\num{ga.blood.overlap.r1max}; chance \num{ga.blood.overlap.chance}), and Hard--wrong-table overlap is \num{ga.blood.overlap.permr1}. These comparisons concern different policies with different updated training sets. They do not directly measure agreement between a hypothetical update and the subsequent refit on the same data, nor show that acquisition stops influencing later rounds.

The Hard utility term is active for \num{ga.blood.evsi.act.first} of candidates initially and \num{ga.blood.evsi.act.last} in the last round. Its reported score shares are \num{ga.blood.hard.evsishare} and \num{ga.path.hard.evsishare} on BloodMNIST and PathMNIST. Nevertheless, the fractions of acquired items whose two most probable classes belong to the same action group are close: Hard/\acs{bemps}/wrong-table shares are \num{ga.blood.within.hard}/\num{ga.blood.within.bemps}/\num{ga.blood.within.permuted} on BloodMNIST and \num{ga.path.within.hard}/\num{ga.path.within.bemps}/\num{ga.path.within.permuted} on PathMNIST. This statistic captures only one aspect of decision-relevant acquisition.

\paragraph{Secondary endpoints and baselines.}
Across \num{ga.scan.n_tests} Hard/Soft contrasts on \num{ga.scan.n_endpoints} secondary endpoints, \num{ga.scan.holm_survivors} survive Holm correction (Table~\ref{tab:ga-scan}). The most expensive error is \num{ga.blood.scan.worstcellrate.hard.rel} rarer for BloodMNIST Hard ($p=\num{ga.blood.scan.worstcellrate.hard.p}$) and \num{ga.path.scan.worstcellrate.soft.rel} rarer for PathMNIST Soft ($p=\num{ga.path.scan.worstcellrate.soft.p}$), without resolved improvements. Nominal $p<0.05$ counts are \num{ga.scan.uncorrected.hard}, \num{ga.scan.uncorrected.soft}, and \num{ga.scan.uncorrected.permuted} for Hard, Soft, and the wrong table. These exploratory counts illustrate multiplicity and do not identify beneficial mechanisms.

Entropy improves on random by \num{ga.path.entrand.rel}\ \num{ga.path.entrand.ci} on PathMNIST. Hard is \num{ga.path.hardent.rel}\ \num{ga.path.hardent.ci} worse than entropy there ($p=\num{ga.path.hardent.p}$), but \num{ga.blood.hardent.rel} better on BloodMNIST ($p\num{ga.blood.hardent.p}$). Thus baseline ordering depends on the evaluated task and pipeline. The Laplace comparison below changes the learning pipeline as well as the posterior approximation.

\begin{figure}[!t]
\centering

\includegraphics[width=\linewidth]{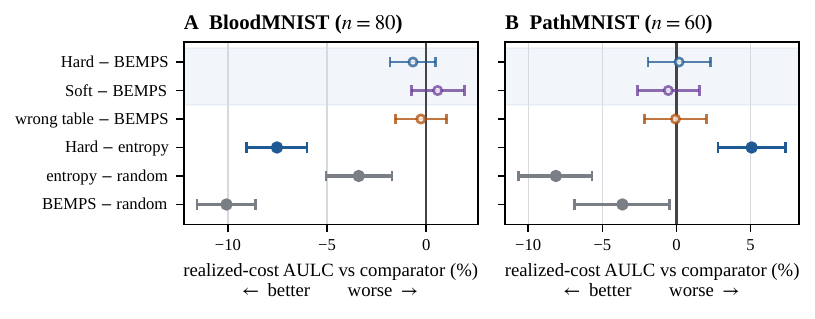}
\caption{Evaluated contrasts in grouped-action confirmation, as a
paired relative difference in realized-cost \acs{aulc} with a marginal
paired-bootstrap 95\% \acs{ci}. Filled markers denote an interval that excludes
zero. The shaded band is the Holm family of Table~\ref{tab:ga-main}; the rows
below it are the controls and the entropy comparisons, ``wrong table'' being
\methodhard{} run with the tumour and immature-granulocyte penalties moved onto
mucus and neutrophils. On the same seeds the design detects a
\num{ga.blood.pc.rel} advantage of \acs{bemps} over random sampling and a
\num{ga.blood.hardent.rel} advantage of Hard over entropy, but no Hard/Soft
advantage over matched \acs{bemps} passes Holm correction.}
\label{fig:ga-forest}

\end{figure}

\begin{table}[!t]
\centering

\caption{Multi-action confirmation: normalized realized-cost \acs{aulc} on
held-out test splits at $\lambda=\num{ga.lam}$, mean over paired fresh seeds
(lower is better). The top block is the prespecified positive control and the
wrong-table control, which acquires under a cost table that penalizes
auto-accepting a neutrophil instead of an immature granulocyte (BloodMNIST)
and leaving mucus unflagged instead of tumour (PathMNIST); the middle block is
the Holm family of Appendix~\ref{sec:exp-grouped}. ``Rel.'' is the paired difference over the
comparator mean, so negative favors the first arm, and brackets are marginal
paired-bootstrap 95\% \acsp{ci}. \hardsetting{Bold blue} marks an interval that
excludes zero in the favorable direction and \adversedelta{orange} one that
excludes zero adversely; plain entries are unresolved. DermaMNIST was dropped by
the outcome-blind delivery rule and its two contrasts count as unsupported.}
\label{tab:ga-main}
\footnotesize
\begin{adjustbox}{max width=\linewidth}
\begin{tabular}{@{}llrcrc@{}}
\toprule
 & Contrast & \multicolumn{2}{c}{BloodMNIST ($n=\num{ga.blood.n}$)} & \multicolumn{2}{c}{PathMNIST ($n=\num{ga.path.n}$)} \\
\cmidrule(lr){3-4}\cmidrule(lr){5-6}
 & & Rel.\ $\downarrow$ [95\% \acs{ci}] & $p$ & Rel.\ $\downarrow$ [95\% \acs{ci}] & $p$ \\
\midrule
\multirow{2}{*}{Controls}
 & \acs{bemps} $-$ random & $\favdelta{\num{ga.blood.pc.rel}}\ \num{ga.blood.pc.ci}$ & $\num{ga.blood.pc.p}$ & $\favdelta{\num{ga.path.pc.rel}}\ \num{ga.path.pc.ci}$ & $\num{ga.path.pc.p}$ \\
 & wrong table $-$ \acs{bemps} & $\num{ga.blood.perm.rel}\ \num{ga.blood.perm.ci}$ & $\num{ga.blood.perm.p}$ & $\num{ga.path.perm.rel}\ \num{ga.path.perm.ci}$ & $\num{ga.path.perm.p}$ \\
\addlinespace
\multirow{2}{*}{\makecell[l]{Holm\\family}}
 & \hardsetting{Hard} $-$ \acs{bemps} & $\num{ga.blood.hard.rel}\ \num{ga.blood.hard.ci}$ & $\num{ga.blood.hard.holmp}$ & $\num{ga.path.hard.rel}\ \num{ga.path.hard.ci}$ & $\num{ga.path.hard.holmp}$ \\
 & \softsetting{Soft} $-$ \acs{bemps} & $\num{ga.blood.soft.rel}\ \num{ga.blood.soft.ci}$ & $\num{ga.blood.soft.holmp}$ & $\num{ga.path.soft.rel}\ \num{ga.path.soft.ci}$ & $\num{ga.path.soft.holmp}$ \\
\addlinespace
\multirow{2}{*}{Secondary}
 & entropy $-$ random & $\favdelta{\num{ga.blood.entrand.rel}}\ \num{ga.blood.entrand.ci}$ & $\num{ga.blood.entrand.p}$ & $\favdelta{\num{ga.path.entrand.rel}}\ \num{ga.path.entrand.ci}$ & $\num{ga.path.entrand.p}$ \\
 & \hardsetting{Hard} $-$ entropy & $\favdelta{\num{ga.blood.hardent.rel}}\ \num{ga.blood.hardent.ci}$ & $\num{ga.blood.hardent.p}$ & $\adversedelta{\num{ga.path.hardent.rel}}\ \num{ga.path.hardent.ci}$ & $\num{ga.path.hardent.p}$ \\
\bottomrule
\end{tabular}
\end{adjustbox}

\end{table}

\begin{figure}[!t]
\centering

\includegraphics[width=\linewidth]{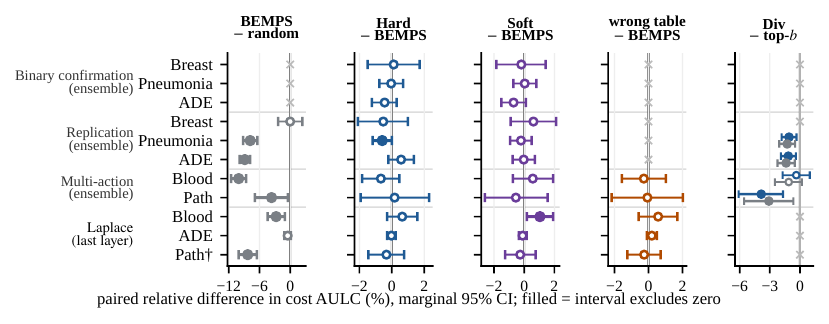}
\caption{Contrasts and controls from Tables~\ref{tab:families}
and~\ref{tab:batch-comparisons}, including the
batch-rule comparisons paired with stored top-$b$ runs. Filled: interval
excludes zero; cross: arm not run; $\dagger$: exploratory. In the final panel,
the upper blue marker denotes Div applied to Hard and the lower grey marker
Div applied to \acs{bemps}. Their similar gains support the contribution of
batch diversity without utility augmentation. No confirmatory Hard/Soft benefit over \acs{bemps} passes
Holm correction. Intervals are marginal, not equivalence bounds; wrong-table
arms diagnose utility specification.}
\label{fig:families-forest}

\end{figure}

\begin{figure}[!t]
\centering

\includegraphics[width=\linewidth]{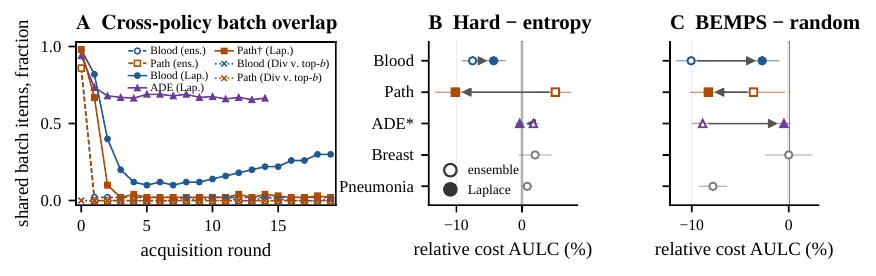}
\caption{\textbf{(A)} Items shared by two batches per round, median over
seeds, as a fraction of the batch. \methodhard{} against \acs{bemps}: under the
ensemble (hollow, dashed) agreement drops after the first batch; under the
Laplace pipeline (filled, solid) agreement is higher; colour and shape
identify the task. On both ensemble tasks, \methoddiv{} and Hard top-$b$
(dotted, crosses) have zero median overlap at every round, unlike the high
initial overlap between Hard and \acs{bemps}
(Section~\ref{sec:exp-why}). \textbf{(B, C)} Base-rule
ordering under two learning pipelines on the same tasks, seeds and costs (95\%
\acsp{ci}; arrows from ensemble to Laplace); asterisk: replication on different
seeds; $\dagger$: exploratory condition.}
\label{fig:mechanism}

\end{figure}

\subsection{Laplace-posterior confirmation}
\label{sec:exp-faithful}

This study changes the retrained ensemble to a Laplace last-layer posterior on frozen features, with five draws used for finite posterior reweighting. It retains the grouped-action decision problems, costs and $\lambda=\num{ga.lam}$, the binary \acs{ade} problem, and the six acquisition arms. Feature extraction, dimensionality reduction, and the fitted model also change; the comparison does not isolate posterior approximation alone. Appendix~\ref{app:faithful} gives the pipeline, seeds, and predeclared gate (\num{fa.nruns} runs).

The outcome-blind pilot uses second-round overlap between the Hard and \acs{bemps} batches as an operational agreement gate. Thresholds are \num{fa.pilot.threshold} of \num{fa.blood.batch} items for the image tasks and \num{fa.pilot.ade.threshold} of \num{fa.ade.batch} for \acs{ade}. BloodMNIST and \acs{ade} pass at \num{fa.pilot.blood.r1} and \num{fa.pilot.ade.r1}; PathMNIST reaches \num{fa.pilot.path.r1} and is excluded from confirmation but evaluated separately as exploratory. Its two planned contrasts count as unsupported, not as completed confirmatory tests. Passing this gate establishes cross-method batch agreement, not fidelity of hypothetical updates to actual refits or exact Bayesian updating.

On the confirmatory seeds, second-batch Hard--\acs{bemps} overlap is \num{fa.blood.overlap.hb.r1.med} of \num{fa.blood.batch} on BloodMNIST (range \num{fa.blood.overlap.hb.r1.min}--\num{fa.blood.overlap.hb.r1.max}) and \num{fa.ade.overlap.hb.r1.med} of \num{fa.ade.batch} on \acs{ade}. Sixth-round values are \num{fa.blood.overlap.hb.r5.med} and \num{fa.ade.overlap.hb.r5.med}. Agreement can therefore change substantially over a run even after the initial gate passes.

\paragraph{Decision cost.}
The planned family has \num{fa.supported}/\num{fa.family} supported contrasts;
the smallest adjusted $p$ among the evaluated confirmatory contrasts is
\num{fa.minholm}. The grouped-action and binary-replication families have
\num{ga.supported}/\num{ga.family} and \num{bpc.supported}/\num{bpc.family}
supported contrasts, respectively. Planned but excluded contrasts are included
in these denominators, not treated as completed tests.

BloodMNIST resolves a \acs{bemps} advantage over random sampling of \num{fa.blood.pc.rel}\ \num{fa.blood.pc.ci} ($p=\num{fa.blood.pc.p}$). Hard is \num{fa.blood.hard.rel}\ \num{fa.blood.hard.ci} relative to \acs{bemps}, and Soft is \num{fa.blood.soft.rel}\ \num{fa.blood.soft.ci}. Soft's marginal interval excludes zero adversely, but the reported primary tests are one-sided tests of benefit, not multiplicity-adjusted tests of harm. The \acs{ade} control is unresolved (\num{fa.ade.pc.rel}\ \num{fa.ade.pc.ci}, $p=\num{fa.ade.pc.p}$); Hard and Soft estimates are \num{fa.ade.hard.rel} and \num{fa.ade.soft.rel}. None of the evaluated confirmatory contrasts passes Holm correction. Exploratory PathMNIST resolves the random control at \num{fa.path.pc.rel}, with unresolved Hard and Soft estimates of \num{fa.path.hard.rel} and \num{fa.path.soft.rel}.

The wrong-table estimates against \acs{bemps} are \num{fa.blood.perm.rel}, \num{fa.ade.perm.rel}, and \num{fa.path.perm.rel}; Hard against the wrong table is \num{fa.blood.hardperm.rel}, \num{fa.ade.hardperm.rel}, and \num{fa.path.hardperm.rel}. BloodMNIST second-batch Hard--wrong-table overlap is \num{fa.blood.overlap.hp.r1.med}, close to Hard--\acs{bemps}. Together with the acquired-composition summaries in Appendix~\ref{app:faithful}, these results do not establish useful alignment with the true table, but neither do they prove that decision content is unused.

\paragraph{Pipeline dependence.}
On PathMNIST, Hard's relative cost against entropy changes from \num{fa.x.path.hardent.ens} under the ensemble to \num{fa.x.path.hardent.lap} under Laplace, a \num{fa.x.path.hardent.swing}-point change. BloodMNIST retains its favorable sign (\num{fa.x.blood.hardent.ens} versus \num{fa.x.blood.hardent.lap}). The \acs{bemps}--random contrasts change from \num{fa.x.blood.pc.ens} to \num{fa.x.blood.pc.lap} on BloodMNIST and from \num{fa.x.path.pc.ens} to \num{fa.x.path.pc.lap} on PathMNIST; the \acs{ade} comparison changes from \num{fa.x.ade.pc.ens} to \num{fa.x.ade.pc.lap} on different seeds. These observations establish sensitivity to the evaluated learning pipeline, not a unique causal role for posterior fidelity. BloodMNIST simultaneously passes the agreement gate and shows an acquisition benefit over random, while neither utility variant establishes an additional benefit.

\begin{figure}[!t]
\centering

\includegraphics[width=\linewidth]{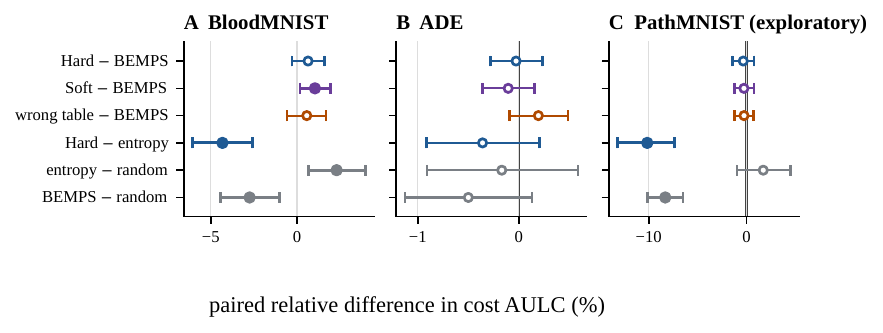}
\caption{Evaluated contrasts of the Laplace-posterior study, in
the format of Figure~\ref{fig:ga-forest}: paired relative difference in
realized-cost \acs{aulc} with a marginal paired-bootstrap 95\% \acs{ci},
filled markers marking an interval that excludes zero. Panels A and B are
the Holm family; panel C is the exploratory PathMNIST condition that failed
the agreement gate and is never pooled. The BloodMNIST design detects the positive control and a
\num{fa.blood.hardent.rel} advantage of Hard over entropy, and Soft is
above \acs{bemps} with a marginal interval excluding zero, not a Holm-adjusted
test of harm. On PathMNIST the sign of the
Hard--entropy comparison is the reverse of Figure~\ref{fig:ga-forest}B on the
same seeds.}
\label{fig:fa-forest}

\end{figure}

\begin{table}[!t]
\centering

\caption{Laplace-posterior confirmation: normalized realized-cost \acs{aulc}
on held-out test splits under a Laplace last-layer posterior, mean over
paired fresh seeds (lower is better), in the format of
Table~\ref{tab:ga-main}. BloodMNIST and \acs{ade} form the Holm family;
PathMNIST failed the outcome-blind agreement gate, is exploratory, and
shows raw $p$ values. ``Rel.'' is the paired difference over the comparator
mean, so negative favors the first arm; brackets are marginal
paired-bootstrap 95\% \acsp{ci}. \hardsetting{Bold blue} marks an interval
excluding zero favorably; \adversedelta{orange} marks adverse exclusion.}
\label{tab:fa-main}
\footnotesize
\begin{adjustbox}{max width=\linewidth}
\begin{tabular}{@{}llrcrcrc@{}}
\toprule
 & Contrast & \multicolumn{2}{c}{BloodMNIST ($n=\num{fa.blood.n}$)} & \multicolumn{2}{c}{\acs{ade} ($n=\num{fa.ade.n}$)} & \multicolumn{2}{c}{PathMNIST, exploratory ($n=\num{fa.path.n}$)} \\
\cmidrule(lr){3-4}\cmidrule(lr){5-6}\cmidrule(lr){7-8}
 & & Rel.\ $\downarrow$ [95\% \acs{ci}] & $p$ & Rel.\ $\downarrow$ [95\% \acs{ci}] & $p$ & Rel.\ $\downarrow$ [95\% \acs{ci}] & raw $p$ \\
\midrule
\multirow{2}{*}{Controls}
 & \acs{bemps} $-$ random & $\favdelta{\num{fa.blood.pc.rel}}\ \num{fa.blood.pc.ci}$ & $\num{fa.blood.pc.p}$ & $\num{fa.ade.pc.rel}\ \num{fa.ade.pc.ci}$ & $\num{fa.ade.pc.p}$ & $\favdelta{\num{fa.path.pc.rel}}\ \num{fa.path.pc.ci}$ & $\num{fa.path.pc.p}$ \\
 & wrong table $-$ \acs{bemps} & $\num{fa.blood.perm.rel}\ \num{fa.blood.perm.ci}$ & $\num{fa.blood.perm.p}$ & $\num{fa.ade.perm.rel}\ \num{fa.ade.perm.ci}$ & $\num{fa.ade.perm.p}$ & $\num{fa.path.perm.rel}\ \num{fa.path.perm.ci}$ & $\num{fa.path.perm.p}$ \\
\addlinespace
\multirow{2}{*}{\makecell[l]{Holm\\family}}
 & \hardsetting{Hard} $-$ \acs{bemps} & $\num{fa.blood.hard.rel}\ \num{fa.blood.hard.ci}$ & $\num{fa.blood.hard.holmp}$ & $\num{fa.ade.hard.rel}\ \num{fa.ade.hard.ci}$ & $\num{fa.ade.hard.holmp}$ & $\num{fa.path.hard.rel}\ \num{fa.path.hard.ci}$ & $\num{fa.path.hard.rawp}$ \\
 & \softsetting{Soft} $-$ \acs{bemps} & $\adversedelta{\num{fa.blood.soft.rel}}\ \num{fa.blood.soft.ci}$ & $\num{fa.blood.soft.holmp}$ & $\num{fa.ade.soft.rel}\ \num{fa.ade.soft.ci}$ & $\num{fa.ade.soft.holmp}$ & $\num{fa.path.soft.rel}\ \num{fa.path.soft.ci}$ & $\num{fa.path.soft.rawp}$ \\
\addlinespace
\multirow{2}{*}{Secondary}
 & entropy $-$ random & $\adversedelta{\num{fa.blood.entrand.rel}}\ \num{fa.blood.entrand.ci}$ & $\num{fa.blood.entrand.p}$ & $\num{fa.ade.entrand.rel}\ \num{fa.ade.entrand.ci}$ & $\num{fa.ade.entrand.p}$ & $\num{fa.path.entrand.rel}\ \num{fa.path.entrand.ci}$ & $\num{fa.path.entrand.p}$ \\
 & \hardsetting{Hard} $-$ entropy & $\favdelta{\num{fa.blood.hardent.rel}}\ \num{fa.blood.hardent.ci}$ & $\num{fa.blood.hardent.p}$ & $\num{fa.ade.hardent.rel}\ \num{fa.ade.hardent.ci}$ & $\num{fa.ade.hardent.p}$ & $\favdelta{\num{fa.path.hardent.rel}}\ \num{fa.path.hardent.ci}$ & $\num{fa.path.hardent.p}$ \\
\bottomrule
\end{tabular}
\end{adjustbox}

\end{table}

\subsection{Laplace posterior and cross-method agreement gate}
\label{app:faithful}

The posterior of Section~\ref{sec:exp-faithful} is a Laplace approximation
over the weights of a multinomial logistic last layer on frozen features:
ImageNet ResNet-18 penultimate features for the image tasks and PubMedBERT
embeddings for \acs{ade}, standardized and projected to 32 principal
components plus a bias. The layer is fit to its maximum-a-posteriori weights
by Newton's method under a Gaussian prior of unit precision, and $K=5$
posterior members are drawn from the Gaussian centred at that fit with the
inverse Hessian as covariance, using common random numbers per member seed so
that a hypothetical update reweights a fixed draw rather than resampling it.
No network is retrained. Decision problems, costs, $\lambda$, endpoint,
family, test and Holm control are those of Sections~\ref{sec:exp-grouped}
and~\ref{sec:exp-results} (\acs{ade} at the replication's $1.5{:}1$ cost and
$\lambda=1$); seeds are \num{fa.seeds} for BloodMNIST and \acs{ade} and
\num{fa.path.seeds} for PathMNIST (\num{fa.nruns} runs, commit
\texttt{\num{fa.commit}}). The protocol, including the gate below and the
status of PathMNIST, was frozen before any confirmatory run.

The gate measures agreement between methods, not update fidelity.
On pilot seeds \num{fa.pilot.seeds} with two acquisition rounds, a task
entered the family only if the median second-round overlap between the
\methodhard{} and \acs{bemps} batches reached \num{fa.pilot.threshold} of
\num{fa.blood.batch} (\num{fa.pilot.ade.threshold} of \num{fa.ade.batch} on
\acs{ade}). BloodMNIST gave \num{fa.pilot.blood.r1} and \acs{ade}
\num{fa.pilot.ade.r1} and entered; PathMNIST gave \num{fa.pilot.path.r1} and
was dropped, its two contrasts counting as unsupported in the family of
\num{fa.family}. Before any confirmatory outcome was read, PathMNIST was
nevertheless scheduled in full as an exploratory intermediate-persistence
condition, to be reported in its own block and never pooled; that is its
status in Table~\ref{tab:fa-main} and Figure~\ref{fig:fa-forest}. Table~\ref{tab:fa-persistence} reports the resulting batch overlaps.
BloodMNIST
and \acs{ade} ran on one machine; the PathMNIST seed blocks were distributed
over four, each seed's six arms on one of them.

\begin{table}[!t]
\centering
\caption{Cross-method batch agreement under the Laplace last-layer
posterior: items shared between the batches two arms select in the same
round, as median [min, max] over seeds, out of a batch of
\num{fa.blood.batch} (\num{fa.ade.batch} on \acs{ade}). Round 0 is the
common first batch; from round 1 onward each arm scores candidates with its
own updated posterior. Under the retrained ensemble the corresponding
BloodMNIST round-1 median was \num{ga.blood.overlap.r1med}.}
\label{tab:fa-persistence}
\footnotesize
\begin{adjustbox}{max width=\linewidth}
\begin{tabular}{@{}lccc|ccc|ccc@{}}
\toprule
 & \multicolumn{3}{c|}{BloodMNIST} & \multicolumn{3}{c|}{\acs{ade}} & \multicolumn{3}{c}{PathMNIST (exploratory)} \\
Arms & round 0 & round 1 & round 5 & round 0 & round 1 & round 5 & round 0 & round 1 & round 5 \\
\midrule
Hard, \acs{bemps} & \num{fa.blood.overlap.hb.r0.med} [\num{fa.blood.overlap.hb.r0.min}, \num{fa.blood.overlap.hb.r0.max}] & \num{fa.blood.overlap.hb.r1.med} [\num{fa.blood.overlap.hb.r1.min}, \num{fa.blood.overlap.hb.r1.max}] & \num{fa.blood.overlap.hb.r5.med} [\num{fa.blood.overlap.hb.r5.min}, \num{fa.blood.overlap.hb.r5.max}] & \num{fa.ade.overlap.hb.r0.med} [\num{fa.ade.overlap.hb.r0.min}, \num{fa.ade.overlap.hb.r0.max}] & \num{fa.ade.overlap.hb.r1.med} [\num{fa.ade.overlap.hb.r1.min}, \num{fa.ade.overlap.hb.r1.max}] & \num{fa.ade.overlap.hb.r5.med} [\num{fa.ade.overlap.hb.r5.min}, \num{fa.ade.overlap.hb.r5.max}] & \num{fa.path.overlap.hb.r0.med} [\num{fa.path.overlap.hb.r0.min}, \num{fa.path.overlap.hb.r0.max}] & \num{fa.path.overlap.hb.r1.med} [\num{fa.path.overlap.hb.r1.min}, \num{fa.path.overlap.hb.r1.max}] & \num{fa.path.overlap.hb.r5.med} [\num{fa.path.overlap.hb.r5.min}, \num{fa.path.overlap.hb.r5.max}] \\
Hard, wrong table & \num{fa.blood.overlap.hp.r0.med} [\num{fa.blood.overlap.hp.r0.min}, \num{fa.blood.overlap.hp.r0.max}] & \num{fa.blood.overlap.hp.r1.med} [\num{fa.blood.overlap.hp.r1.min}, \num{fa.blood.overlap.hp.r1.max}] & \num{fa.blood.overlap.hp.r5.med} [\num{fa.blood.overlap.hp.r5.min}, \num{fa.blood.overlap.hp.r5.max}] & \num{fa.ade.overlap.hp.r0.med} [\num{fa.ade.overlap.hp.r0.min}, \num{fa.ade.overlap.hp.r0.max}] & \num{fa.ade.overlap.hp.r1.med} [\num{fa.ade.overlap.hp.r1.min}, \num{fa.ade.overlap.hp.r1.max}] & \num{fa.ade.overlap.hp.r5.med} [\num{fa.ade.overlap.hp.r5.min}, \num{fa.ade.overlap.hp.r5.max}] & \num{fa.path.overlap.hp.r0.med} [\num{fa.path.overlap.hp.r0.min}, \num{fa.path.overlap.hp.r0.max}] & \num{fa.path.overlap.hp.r1.med} [\num{fa.path.overlap.hp.r1.min}, \num{fa.path.overlap.hp.r1.max}] & \num{fa.path.overlap.hp.r5.med} [\num{fa.path.overlap.hp.r5.min}, \num{fa.path.overlap.hp.r5.max}] \\
Soft, \acs{bemps} & \num{fa.blood.overlap.sb.r0.med} [\num{fa.blood.overlap.sb.r0.min}, \num{fa.blood.overlap.sb.r0.max}] & \num{fa.blood.overlap.sb.r1.med} [\num{fa.blood.overlap.sb.r1.min}, \num{fa.blood.overlap.sb.r1.max}] & \num{fa.blood.overlap.sb.r5.med} [\num{fa.blood.overlap.sb.r5.min}, \num{fa.blood.overlap.sb.r5.max}] & \num{fa.ade.overlap.sb.r0.med} [\num{fa.ade.overlap.sb.r0.min}, \num{fa.ade.overlap.sb.r0.max}] & \num{fa.ade.overlap.sb.r1.med} [\num{fa.ade.overlap.sb.r1.min}, \num{fa.ade.overlap.sb.r1.max}] & \num{fa.ade.overlap.sb.r5.med} [\num{fa.ade.overlap.sb.r5.min}, \num{fa.ade.overlap.sb.r5.max}] & \num{fa.path.overlap.sb.r0.med} [\num{fa.path.overlap.sb.r0.min}, \num{fa.path.overlap.sb.r0.max}] & \num{fa.path.overlap.sb.r1.med} [\num{fa.path.overlap.sb.r1.min}, \num{fa.path.overlap.sb.r1.max}] & \num{fa.path.overlap.sb.r5.med} [\num{fa.path.overlap.sb.r5.min}, \num{fa.path.overlap.sb.r5.max}] \\
\bottomrule
\end{tabular}
\end{adjustbox}
\end{table}

The within-action share of acquired items, the composition statistic of
Section~\ref{sec:exp-grouped}, is \num{fa.blood.within.random},
\num{fa.blood.within.entropy}, \num{fa.blood.within.bemps},
\num{fa.blood.within.hard}, \num{fa.blood.within.soft} and
\num{fa.blood.within.permuted} for random, entropy, \acs{bemps}, Hard, Soft
and the wrong table on BloodMNIST, and \num{fa.path.within.random},
\num{fa.path.within.entropy}, \num{fa.path.within.bemps},
\num{fa.path.within.hard}, \num{fa.path.within.soft} and
\num{fa.path.within.permuted} on PathMNIST; it is undefined for the two-class
\acs{ade} problem. The methods using either the original or the permuted
utility table select similar proportions to \acs{bemps} on this measure.
Similar proportions need not imply that the same records were selected.

\subsection{Batch selection: results and reproducibility checks}
\label{app:div-batch}

\methoddiv{} applies Algorithm~\ref{alg:embedding} followed by
Algorithm~\ref{alg:div}. Each candidate has one score-change coordinate per
frozen reference point, with coordinate $m$ scaled by $\sqrt{\omega_m}$.
Lloyd $k$-means runs in double precision over the candidate set, with $k$
equal to the realized batch size. Empty clusters are repaired by the geometric
farthest-member rule, and the candidate nearest each recomputed centroid is
selected. The scalar acquisition value does not enter the within-cluster choice.
Both batch rules follow the parent study's candidate sampling protocol.
They score the full remaining pool on BloodMNIST (initially \num{div.blood.pool}),
PneumoniaMNIST (\num{div.pneumonia.pool}) and \acs{ade} (\num{div.ade.pool}).
On PathMNIST each round uses a uniform sample of \num{div.path.pool}
remaining candidates drawn without replacement. The realized $k$ is
\num{div.blood.k} on the three batch-50 tasks and \num{div.ade.k} on \acs{ade}.

The two Div variants add \num{div.nruns} runs. Each uses seeds 100--179
on PneumoniaMNIST and \acs{ade}, 300--379 on BloodMNIST, and
\num{div.path.n} paired seeds on PathMNIST. The archived summary gives
the grouped-action range (300--379) but does not identify the PathMNIST
subset. Each run is paired with the stored top-$b$ run for the same
task and seed (Appendices~\ref{sec:exp-grouped} and~\ref{app:binary-replication}).
The paired corpora share the code fingerprint \texttt{\num{div.fingerprint}}
(commit \texttt{\num{div.commit}}); the new arms use configuration overrides
on the same checkout. Before confirmation, we reran one stored arm per task
on a different machine. The reproducibility gate required identical code
fingerprints, realized costs at every round, acquired indices, and endpoints.
The gate \num{div.gate.verdict} on \num{div.gate.ntasks} of \num{div.ntasks}
tasks. BreastMNIST was excluded before any \methoddiv{} run because its positive
control was inconclusive (Table~\ref{tab:bpc-main}). This exclusion follows
the study's eligibility rule, not evidence that batch selection cannot help.

\begin{table}[!t]
\centering
\caption{Complete confirmatory batch-selection results. $\Delta$ is the paired
relative difference in realized-cost \acs{aulc} from top-$b$ selection under
the same score; negative values favour \methoddiv{}. ``fav'' counts seeds with
lower cost. The approximate \acs{mde} uses the nominal convention
$2.486\,\mathrm{sd}/\sqrt{n}$. Holm correction is applied separately
within each four-task family.}
\label{tab:div-main}
\footnotesize
\setlength{\tabcolsep}{3pt}
\begin{tabular*}{\linewidth}{@{\extracolsep{\fill}}lrlrrrr@{}}
\toprule
Task & $n$ & $\Delta$ [95\% \acs{ci}] & fav & raw $p$ & Holm $p$ & \acs{mde} \\
\midrule
\multicolumn{7}{@{}l}{\textit{Primary family: Hard-Div $-$ Hard top-$b$}} \\
Blood & \num{div.blood.n} & $\num{div.blood.hard.rel}\ \num{div.blood.hard.ci}$ & \num{div.blood.hard.fav} & \num{div.blood.hard.rawp} & \num{div.blood.hard.holmp} & \num{div.blood.hard.mde} \\
Path & \num{div.path.n} & $\num{div.path.hard.rel}\ \num{div.path.hard.ci}$ & \num{div.path.hard.fav} & \num{div.path.hard.rawp} & \num{div.path.hard.holmp} & \num{div.path.hard.mde} \\
Pneumonia & \num{div.pneumonia.n} & $\num{div.pneumonia.hard.rel}\ \num{div.pneumonia.hard.ci}$ & \num{div.pneumonia.hard.fav} & \num{div.pneumonia.hard.rawp} & \num{div.pneumonia.hard.holmp} & \num{div.pneumonia.hard.mde} \\
\acs{ade} & \num{div.ade.n} & $\num{div.ade.hard.rel}\ \num{div.ade.hard.ci}$ & \num{div.ade.hard.fav} & \num{div.ade.hard.rawp} & \num{div.ade.hard.holmp} & \num{div.ade.hard.mde} \\
\addlinespace
\multicolumn{7}{@{}l}{\textit{Second family: \acs{bemps}-Div $-$ \acs{bemps} top-$b$}} \\
Blood & \num{div.blood.n} & $\num{div.blood.bemps.rel}\ \num{div.blood.bemps.ci}$ & \num{div.blood.bemps.fav} & \num{div.blood.bemps.rawp} & \num{div.blood.bemps.holmp} & \num{div.blood.bemps.mde} \\
Path & \num{div.path.n} & $\num{div.path.bemps.rel}\ \num{div.path.bemps.ci}$ & \num{div.path.bemps.fav} & \num{div.path.bemps.rawp} & \num{div.path.bemps.holmp} & \num{div.path.bemps.mde} \\
Pneumonia & \num{div.pneumonia.n} & $\num{div.pneumonia.bemps.rel}\ \num{div.pneumonia.bemps.ci}$ & \num{div.pneumonia.bemps.fav} & \num{div.pneumonia.bemps.rawp} & \num{div.pneumonia.bemps.holmp} & \num{div.pneumonia.bemps.mde} \\
\acs{ade} & \num{div.ade.n} & $\num{div.ade.bemps.rel}\ \num{div.ade.bemps.ci}$ & \num{div.ade.bemps.fav} & \num{div.ade.bemps.rawp} & \num{div.ade.bemps.holmp} & \num{div.ade.bemps.mde} \\
\bottomrule
\end{tabular*}
\end{table}

Table~\ref{tab:div-main} reports both confirmatory families. The direct
comparison below instead holds Div fixed and changes the score. We report
the paired relative change in realized-cost \acs{aulc} for Hard-Div
relative to \acs{bemps}-Div. Negative values favor Hard-Div.

\begin{center}
\footnotesize
\begin{tabular}{@{}lrrr@{}}
\toprule
\multicolumn{4}{c}{Exploratory: Hard-Div relative to \acs{bemps}-Div} \\
\midrule
Task & Change & Archived interval (\%) & Reported $p$ \\
\midrule
BloodMNIST & $\num{div.blood.util.rel}$ & $\num{div.blood.util.ci}$ & \num{div.blood.util.p} \\
PathMNIST & $\num{div.path.util.rel}$ & $\num{div.path.util.ci}$ & \num{div.path.util.p} \\
PneumoniaMNIST & $\num{div.pneumonia.util.rel}$ & $\num{div.pneumonia.util.ci}$ & \num{div.pneumonia.util.p} \\
\acs{ade} & $\num{div.ade.util.rel}$ & $\num{div.ade.util.ci}$ & \num{div.ade.util.p} \\
\bottomrule
\end{tabular}
\end{center}

The archived summaries label these intervals as marginal 95\% intervals
and the $p$ values as unadjusted. We could not verify the interval
construction, test statistic or sidedness. We retain these numbers for
completeness and interpret only the point estimates in
Table~\ref{tab:batch-comparisons}. These exploratory comparisons do not
establish an incremental benefit from utility.

Against \acs{bemps} top-$b$, Hard-Div gives
\num{div.path.hdbt.rel} \num{div.path.hdbt.ci} on PathMNIST and
\num{div.pneumonia.hdbt.rel} \num{div.pneumonia.hdbt.ci} on PneumoniaMNIST;
the other two contrasts are inconclusive.

Three exploratory analyses describe the result's scope. First, Div changes
batch composition substantially. Median first-batch overlap with Hard top-$b$
is \num{div.blood.overlap.r0} of \num{div.blood.batch} on BloodMNIST and
\num{div.path.overlap.r0} on PathMNIST. On \acs{ade}, overlap falls from
\num{div.ade.overlap.r0} of \num{div.ade.batch} to \num{div.ade.overlap.r5} by
the sixth batch. Second, on PneumoniaMNIST and \acs{ade}, the gain peaks before
the tenth batch and returns to zero by the final batch; only PathMNIST retains
the gain throughout the schedule. This pattern is consistent with batch
redundancy being most costly when the labelled set is small. Third, gains
occur in both within-machine and cross-machine comparisons. The
\num{div.ade.xenv.nsame} within-machine \acs{ade} pairs give
\num{div.ade.xenv.same}, and the \num{div.pneumonia.xenv.ncross} cross-machine
PneumoniaMNIST pairs give \num{div.pneumonia.xenv.cross}. PathMNIST gives
\num{div.path.xenv.cross} across machines and \num{div.path.xenv.same} within
machines. These exploratory analyses have no multiplicity correction.

\subsection{Mechanism characterization}

How large the utility term is, and whether a larger term goes with a better
outcome, can be read off the discovery sweep. Figure~\ref{fig:eshare} plots
both across all \num{disc.ncells} cells, and Table~\ref{tab:eshare-sel} gives
the same quantities by cost ratio.

\begin{figure}[!t]
\centering
\includegraphics[width=\linewidth]{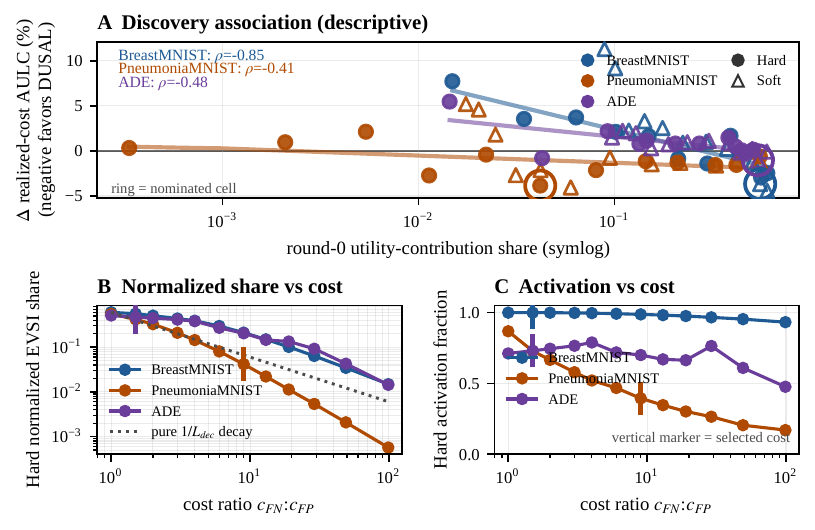}
\caption[Utility contribution across the exploratory discovery sweep.]{Utility
contribution across the exploratory discovery sweep. \textbf{(A)} Validation
relative realized-cost \acs{aulc} versus the round-0 non-base acquisition share
for \num{disc.nratios} cost ratios $\times$ three tasks $\times$ two variants
(\num{disc.ncells} cells; \num{disc.nseeds} paired seeds each). For Hard, the
non-base term is normalized declared-cost \acs{evsi}; for Soft, it is the
soft-action $\lambda\tau\KL$ term and is not decision-regret \acs{evsi}. Filled circles denote
Hard and open triangles Soft; lines and $\rho$ values are descriptive Hard-only
fits, not confirmatory predictors or causal estimates. Rings mark the
nominated Hard or Soft cell in panel A; panel B's dotted curve shows pure
$1/\Ldec$ decay; panel C reports the fraction of candidates whose normalized
utility contribution exceeds $10^{-15}$, with vertical markers at each
selected cost, and panel B's horizontal axis is the \acs{fn}:\acs{fp} ratio,
which equals $\Ldec$. Hard activation at the selected PneumoniaMNIST ratio is
\num{eshare.pneumonia.sel.hard.act}.}
\label{fig:eshare}
\end{figure}

\begin{table}[!t]
\centering
\caption{Round-0 \acs{evsi} share of the Hard acquisition (top) and fraction of
candidates with a utility contribution above $10^{-15}$ (bottom), by cost
ratio. Both quantities are computed directly from stored round-0 traces; every
arm shares the fitted state and candidate indices, so the arm difference is the
utility term itself. The validation-selected costs are marked. With $\lambda=1$, the share
contains an explicit $1/\Ldec$ factor; if the raw \acs{evsi}-to-\acs{bemps}
ratio were fixed, its odds $s/(1-s)$ would decay as $1/\Ldec$. For each seed,
the raw $\sum\acs{evsi}/\sum\text{\acs{bemps}}$ ratio equals
$\Ldec\,s/(1-s)$. We transform each seed before averaging, not the mean share.
The ratio of these raw-ratio means is $\num{eshare.breast.rawgrow}\times$ on
BreastMNIST and $\num{eshare.ade.rawgrow}\times$ on \acs{ade} from $1{:}1$
to $99{:}1$, so a small normalized share need not mean an inactive mechanism.
On PneumoniaMNIST it falls to $\num{eshare.pneumonia.rawgrow}\times$, alongside
lower activation. These are descriptive, posterior-conditional diagnostics,
not predictors of downstream efficacy.}
\label{tab:eshare-sel}
\scriptsize
\begin{adjustbox}{max width=\linewidth}
\begin{tabular}{@{}l|rrrrrrrrrrrr@{}}
\toprule
\acs{fn}:\acs{fp} & 1 & 1.5 & 2 & 3 & 4 & 6 & 9 & 13 & 19 & 29 & 49 & 99 \\
\midrule
\multicolumn{13}{l}{\emph{\acs{evsi} share}} \\
BreastMNIST & $\num{eshare.breast.r1.hard}$ & $\bestcell{\num{eshare.breast.r1p5.hard}}$ & $\num{eshare.breast.r2.hard}$ & $\num{eshare.breast.r3.hard}$ & $\num{eshare.breast.r4.hard}$ & $\num{eshare.breast.r6.hard}$ & $\num{eshare.breast.r9.hard}$ & $\num{eshare.breast.r13.hard}$ & $\num{eshare.breast.r19.hard}$ & $\num{eshare.breast.r29.hard}$ & $\num{eshare.breast.r49.hard}$ & $\num{eshare.breast.r99.hard}$ \\
PneumoniaMNIST & $\num{eshare.pneumonia.r1.hard}$ & $\num{eshare.pneumonia.r1p5.hard}$ & $\num{eshare.pneumonia.r2.hard}$ & $\num{eshare.pneumonia.r3.hard}$ & $\num{eshare.pneumonia.r4.hard}$ & $\num{eshare.pneumonia.r6.hard}$ & $\bestcell{\num{eshare.pneumonia.r9.hard}}$ & $\num{eshare.pneumonia.r13.hard}$ & $\num{eshare.pneumonia.r19.hard}$ & $\num{eshare.pneumonia.r29.hard}$ & $\num{eshare.pneumonia.r49.hard}$ & $\num{eshare.pneumonia.r99.hard}$ \\
\acs{ade} & $\num{eshare.ade.r1.hard}$ & $\bestcell{\num{eshare.ade.r1p5.hard}}$ & $\num{eshare.ade.r2.hard}$ & $\num{eshare.ade.r3.hard}$ & $\num{eshare.ade.r4.hard}$ & $\num{eshare.ade.r6.hard}$ & $\num{eshare.ade.r9.hard}$ & $\num{eshare.ade.r13.hard}$ & $\num{eshare.ade.r19.hard}$ & $\num{eshare.ade.r29.hard}$ & $\num{eshare.ade.r49.hard}$ & $\num{eshare.ade.r99.hard}$ \\
\midrule
\multicolumn{13}{l}{\emph{Activation rate (fraction with normalized utility contribution $>10^{-15}$)}} \\
BreastMNIST & $\num{eshare.breast.r1.hard.act}$ & $\bestcell{\num{eshare.breast.r1p5.hard.act}}$ & $\num{eshare.breast.r2.hard.act}$ & $\num{eshare.breast.r3.hard.act}$ & $\num{eshare.breast.r4.hard.act}$ & $\num{eshare.breast.r6.hard.act}$ & $\num{eshare.breast.r9.hard.act}$ & $\num{eshare.breast.r13.hard.act}$ & $\num{eshare.breast.r19.hard.act}$ & $\num{eshare.breast.r29.hard.act}$ & $\num{eshare.breast.r49.hard.act}$ & $\num{eshare.breast.r99.hard.act}$ \\
PneumoniaMNIST & $\num{eshare.pneumonia.r1.hard.act}$ & $\num{eshare.pneumonia.r1p5.hard.act}$ & $\num{eshare.pneumonia.r2.hard.act}$ & $\num{eshare.pneumonia.r3.hard.act}$ & $\num{eshare.pneumonia.r4.hard.act}$ & $\num{eshare.pneumonia.r6.hard.act}$ & $\bestcell{\num{eshare.pneumonia.r9.hard.act}}$ & $\num{eshare.pneumonia.r13.hard.act}$ & $\num{eshare.pneumonia.r19.hard.act}$ & $\num{eshare.pneumonia.r29.hard.act}$ & $\num{eshare.pneumonia.r49.hard.act}$ & $\num{eshare.pneumonia.r99.hard.act}$ \\
\acs{ade} & $\num{eshare.ade.r1.hard.act}$ & $\bestcell{\num{eshare.ade.r1p5.hard.act}}$ & $\num{eshare.ade.r2.hard.act}$ & $\num{eshare.ade.r3.hard.act}$ & $\num{eshare.ade.r4.hard.act}$ & $\num{eshare.ade.r6.hard.act}$ & $\num{eshare.ade.r9.hard.act}$ & $\num{eshare.ade.r13.hard.act}$ & $\num{eshare.ade.r19.hard.act}$ & $\num{eshare.ade.r29.hard.act}$ & $\num{eshare.ade.r49.hard.act}$ & $\num{eshare.ade.r99.hard.act}$ \\
\bottomrule
\end{tabular}
\end{adjustbox}
\end{table}

Round-0 candidate sets agreed exactly in \num{eshare.round0.identical} arm
comparisons, allowing us to extract the utility term directly. A
probability-space boundary-mass proxy, $|p-t^\star|<\epsilon$, is misleading
here: with saturated predictions, a band around a tail threshold can include
many points that remain far from the boundary in log-odds and do not cross it
under a one-label update. We therefore report the directly extracted term.
Over whole trajectories the acquired-index Jaccard similarity between
\method{} and \acs{bemps} is between \num{jac.min} and \num{jac.max} across all
\num{disc.ncells} cells; at the selected cells it is
$\num{jac.breast.sel.hard}$/$\num{jac.breast.sel.soft}$ (BreastMNIST
Hard/Soft), $\num{jac.pneumonia.sel.hard}$/$\num{jac.pneumonia.sel.soft}$
(PneumoniaMNIST), and $\num{jac.ade.sel.hard}$/$\num{jac.ade.sel.soft}$
(\acs{ade}). The base acquisition value $\mathbb E[D_H(P',p)]$ measures
how far one label moves the reference predictive. Its per-round median
candidate, summarized by the median over rounds and seeds at the selected
ratio, is $\num{acq.pneumonia.median}$ on PneumoniaMNIST (per-round maximum
candidate, same summary, $\num{acq.pneumonia.max}$), $\num{acq.ade.median}$
on \acs{ade} (maximum $\num{acq.ade.max}$), and $\num{acq.breast.median}$ on
BreastMNIST (maximum $\num{acq.breast.max}$); at round~0 alone the medians are
larger but the ordering is the same.
When score separations are small, finite-reweighting or retraining variation
may change acquisition rankings. Section~\ref{app:update-sensitivity} measures
ranking agreement directly. This diagnostic characterizes update sensitivity
without identifying the cause of the confirmation null.

\begin{table}[!t]
\centering
\caption{Round-0 top-$b$ selection under a hypothetical utility weight,
computed without new runs. Because the utility term enters linearly,
$\mathrm{value}(\lambda)=\text{\acs{bemps}}+\lambda\,[(1/\Ldec)\,\acs{evsi}]$
and both terms are recoverable from the stored round-0 traces, so the batch
selected under any $\lambda$ is arithmetic. Entries are the Jaccard similarity
of the top-$b$ batch to the $\lambda=0$ batch. At the $1.5{:}1$ cells used
by the $\lambda$ studies, selection saturates by $\lambda\approx8$, which
fixed their levels; at PneumoniaMNIST $9{:}1$, where few candidates are
active, the batch keeps changing up to $\lambda=32$.}
\label{tab:lamfree}
\small
\begin{adjustbox}{max width=\linewidth}
\begin{tabular}{@{}lrr|rrrrrrrr@{}}
\toprule
Dataset & \acs{fn}:\acs{fp} & $b$ & $\lambda{=}0.25$ & 0.5 & 1 & 2 & 4 & 8 & 16 & 32 \\
\midrule
BreastMNIST & 1.5 & 20 & $\num{lamfree.breast.r1p5.l0p25}$ & $\num{lamfree.breast.r1p5.l0p5}$ & $\num{lamfree.breast.r1p5.l1}$ & $\num{lamfree.breast.r1p5.l2}$ & $\num{lamfree.breast.r1p5.l4}$ & $\num{lamfree.breast.r1p5.l8}$ & $\num{lamfree.breast.r1p5.l16}$ & $\num{lamfree.breast.r1p5.l32}$ \\
PneumoniaMNIST & 1.5 & 50 & $\num{lamfree.pneumonia.r1p5.l0p25}$ & $\num{lamfree.pneumonia.r1p5.l0p5}$ & $\num{lamfree.pneumonia.r1p5.l1}$ & $\num{lamfree.pneumonia.r1p5.l2}$ & $\num{lamfree.pneumonia.r1p5.l4}$ & $\num{lamfree.pneumonia.r1p5.l8}$ & $\num{lamfree.pneumonia.r1p5.l16}$ & $\num{lamfree.pneumonia.r1p5.l32}$ \\
PneumoniaMNIST & 9 & 50 & $\num{lamfree.pneumonia.r9.l0p25}$ & $\num{lamfree.pneumonia.r9.l0p5}$ & $\num{lamfree.pneumonia.r9.l1}$ & $\num{lamfree.pneumonia.r9.l2}$ & $\num{lamfree.pneumonia.r9.l4}$ & $\num{lamfree.pneumonia.r9.l8}$ & $\num{lamfree.pneumonia.r9.l16}$ & $\num{lamfree.pneumonia.r9.l32}$ \\
\acs{ade} & 1.5 & 100 & $\num{lamfree.ade.r1p5.l0p25}$ & $\num{lamfree.ade.r1p5.l0p5}$ & $\num{lamfree.ade.r1p5.l1}$ & $\num{lamfree.ade.r1p5.l2}$ & $\num{lamfree.ade.r1p5.l4}$ & $\num{lamfree.ade.r1p5.l8}$ & $\num{lamfree.ade.r1p5.l16}$ & $\num{lamfree.ade.r1p5.l32}$ \\
\bottomrule
\end{tabular}
\end{adjustbox}
\end{table}

\subsection{Utility-weight mechanism studies}
\label{app:lambda}

\paragraph{Registration and scope.}
Both studies were registered before the confirmation family completed. Their
primary analyses, secondary endpoints, and relation to the confirmation were
fixed in advance: they vary $\lambda$ at a fixed cost ratio to characterize
the mechanism, report every direction of effect, and cannot revise the
confirmation conclusion. They ran on separate hardware and a different
framework build from the confirmation campaign. Comparisons therefore remain
within each study and are not pooled with Table~\ref{tab:conf-primary}.
Levels are $\lambda\in\{\num{lam.levels}\}$,
with $\lambda=0$ the paired \acs{bemps} baseline and the levels bounded by
Table~\ref{tab:lamfree}; the arm is \methodhard{} with the Hard potential; the
cost ratio is $\num{lam.ade.ratio}{:}1$, chosen by the registration's
mechanism criterion (round-0 activation near one and \acs{evsi} share above
0.3, Table~\ref{tab:eshare-sel}) rather than by observed performance; protocols otherwise follow
Table~\ref{tab:protocol}; evaluation is on the validation split. Seeds are
\num{lam.ade.seeds} (\acs{ade}) and \num{lam.breast20.seeds} (BreastMNIST),
disjoint from discovery and confirmation. The primary is the within-seed
\acs{ols} slope of \acs{aulc} on $\log(1+\lambda)$, null slope zero,
two-sided; the pre-registered secondary is partial \acs{aulc} over the first
third of the budget grid. After the BreastMNIST result at
\num{lam.breast20.n} seeds proved unresolved, the sample was extended by a
cohort of \num{lam.breastrep.n} seeds (\num{lam.breastrep.seeds}); the
extension was declared before it ran as an independent replication analyzed
first and on its own, with the pooled \num{lam.breastpool.n}-seed estimate
descriptive only, no $p$ value, and no further extension in either direction.

\begin{table}[!t]
\centering
\caption{Utility-weight studies. Each cohort pairs every $\lambda$ with
$\lambda=0$ within seed; entries are relative change in realized-cost
\acs{aulc} (negative favors the larger weight), favorable seed counts (seeds
with a negative paired difference; for the slope, seeds with a negative
slope), and two-sided paired-bootstrap 95\% \acsp{ci} on the paired
difference (on the slope for the slope rows). The primary is the within-seed
slope on $\log(1+\lambda)$ with its two-sided bootstrap $p$; ``first third''
is the pre-registered secondary, partial \acs{aulc} over the first third of
the budget grid. The BreastMNIST $n=\num{lam.breastrep.n}$ cohort is the
pre-declared independent replication of the $n=\num{lam.breast20.n}$ cohort;
the pooled estimate is descriptive and carries no $p$ value by design.}
\label{tab:lambda}
\small
\begin{adjustbox}{max width=\linewidth}
\begin{tabular}{@{}llrrl@{}}
\toprule
Cohort & Contrast & Rel.\ change & Favorable & 95\% \acs{ci} \\
\midrule
\acs{ade}, $n=\num{lam.ade.n}$ & $\lambda{=}1$ vs $0$ & $\num{lam.ade.l1.relchg}$ & \num{lam.ade.l1.favorable} & $[\num{lam.ade.l1.cilow},\;\num{lam.ade.l1.cihigh}]$ \\
 & $\lambda{=}4$ vs $0$ & $\num{lam.ade.l4.relchg}$ & \num{lam.ade.l4.favorable} & $[\num{lam.ade.l4.cilow},\;\num{lam.ade.l4.cihigh}]$ \\
 & $\lambda{=}8$ vs $0$ & $\num{lam.ade.l8.relchg}$ & \num{lam.ade.l8.favorable} & $[\num{lam.ade.l8.cilow},\;\num{lam.ade.l8.cihigh}]$ \\
 & slope on $\log(1+\lambda)$ & $\num{lam.ade.slope.relchg}$ & \num{lam.ade.slope.neg} & $[\num{lam.ade.slope.cilow},\;\num{lam.ade.slope.cihigh}]$; $p$: \num{lam.ade.slope.p} \\
 & first third, $\lambda{=}8$ vs $0$ & $\num{lam.ade.early.l8.relchg}$ & \num{lam.ade.early.l8.favorable} & $[\num{lam.ade.early.l8.cilow},\;\num{lam.ade.early.l8.cihigh}]$ \\
\midrule
BreastMNIST, $n=\num{lam.breast20.n}$ & $\lambda{=}1$ vs $0$ & $\num{lam.breast20.l1.relchg}$ & \num{lam.breast20.l1.favorable} & $[\num{lam.breast20.l1.cilow},\;\num{lam.breast20.l1.cihigh}]$ \\
 & $\lambda{=}4$ vs $0$ & $\num{lam.breast20.l4.relchg}$ & \num{lam.breast20.l4.favorable} & $[\num{lam.breast20.l4.cilow},\;\num{lam.breast20.l4.cihigh}]$ \\
 & $\lambda{=}8$ vs $0$ & $\num{lam.breast20.l8.relchg}$ & \num{lam.breast20.l8.favorable} & $[\num{lam.breast20.l8.cilow},\;\num{lam.breast20.l8.cihigh}]$ \\
 & slope on $\log(1+\lambda)$ & $\num{lam.breast20.slope.relchg}$ & \num{lam.breast20.slope.neg} & $[\num{lam.breast20.slope.cilow},\;\num{lam.breast20.slope.cihigh}]$; $p$: \num{lam.breast20.slope.p} \\
 & first third, $\lambda{=}8$ vs $0$ & $\num{lam.breast20.early.l8.relchg}$ & \num{lam.breast20.early.l8.favorable} & $[\num{lam.breast20.early.l8.cilow},\;\num{lam.breast20.early.l8.cihigh}]$ \\
\midrule
BreastMNIST replication, $n=\num{lam.breastrep.n}$ & $\lambda{=}1$ vs $0$ & $\num{lam.breastrep.l1.relchg}$ & \num{lam.breastrep.l1.favorable} & $[\num{lam.breastrep.l1.cilow},\;\num{lam.breastrep.l1.cihigh}]$ \\
 & $\lambda{=}4$ vs $0$ & $\num{lam.breastrep.l4.relchg}$ & \num{lam.breastrep.l4.favorable} & $[\num{lam.breastrep.l4.cilow},\;\num{lam.breastrep.l4.cihigh}]$ \\
 & $\lambda{=}8$ vs $0$ & $\num{lam.breastrep.l8.relchg}$ & \num{lam.breastrep.l8.favorable} & $[\num{lam.breastrep.l8.cilow},\;\num{lam.breastrep.l8.cihigh}]$ \\
 & slope on $\log(1+\lambda)$ & $\num{lam.breastrep.slope.relchg}$ & \num{lam.breastrep.slope.neg} & $[\num{lam.breastrep.slope.cilow},\;\num{lam.breastrep.slope.cihigh}]$; $p$: \num{lam.breastrep.slope.p} \\
 & first third, $\lambda{=}8$ vs $0$ & $\num{lam.breastrep.early.l8.relchg}$ & \num{lam.breastrep.early.l8.favorable} & $[\num{lam.breastrep.early.l8.cilow},\;\num{lam.breastrep.early.l8.cihigh}]$ \\
\midrule
BreastMNIST pooled, $n=\num{lam.breastpool.n}$ & $\lambda{=}1$ vs $0$ & $\num{lam.breastpool.l1.relchg}$ & \num{lam.breastpool.l1.favorable} & $[\num{lam.breastpool.l1.cilow},\;\num{lam.breastpool.l1.cihigh}]$ \\
 & $\lambda{=}4$ vs $0$ & $\num{lam.breastpool.l4.relchg}$ & \num{lam.breastpool.l4.favorable} & $[\num{lam.breastpool.l4.cilow},\;\num{lam.breastpool.l4.cihigh}]$ \\
 & $\lambda{=}8$ vs $0$ & $\num{lam.breastpool.l8.relchg}$ & \num{lam.breastpool.l8.favorable} & $[\num{lam.breastpool.l8.cilow},\;\num{lam.breastpool.l8.cihigh}]$ \\
 & slope on $\log(1+\lambda)$ & $\num{lam.breastpool.slope.relchg}$ & \num{lam.breastpool.slope.neg} & $[\num{lam.breastpool.slope.cilow},\;\num{lam.breastpool.slope.cihigh}]$; $p$: not reported (escalated sample) \\
 & first third, $\lambda{=}8$ vs $0$ & $\num{lam.breastpool.early.l8.relchg}$ & \num{lam.breastpool.early.l8.favorable} & $[\num{lam.breastpool.early.l8.cilow},\;\num{lam.breastpool.early.l8.cihigh}]$ \\
\bottomrule
\end{tabular}
\end{adjustbox}
\end{table}

\begin{table}[!t]
\centering
\caption{What $\lambda$ changes and what it does not. Jaccard is the
similarity of the full acquired index set to the $\lambda=0$ set; ``differ''
is the mean number of acquired labels not in the $\lambda=0$ set (of 1,500
on \acs{ade}, 300 on BreastMNIST). \acs{auroc} and \acs{ece} are \acs{aulc}
means over seeds.}
\label{tab:lambda-diag}
\scriptsize
\begin{adjustbox}{max width=\linewidth}
\begin{tabular}{@{}l|rrrr|rrrr|rrrr@{}}
\toprule
 & \multicolumn{4}{c|}{\acs{ade}, $n=\num{lam.ade.n}$} & \multicolumn{4}{c|}{BreastMNIST, $n=\num{lam.breast20.n}$} & \multicolumn{4}{c}{BreastMNIST replication, $n=\num{lam.breastrep.n}$} \\
$\lambda$ & Jaccard & differ & \acs{auroc} & \acs{ece} & Jaccard & differ & \acs{auroc} & \acs{ece} & Jaccard & differ & \acs{auroc} & \acs{ece} \\
\midrule
0 & $\num{lam.ade.l0.jac}$ & $\num{lam.ade.l0.ndiff}$ & $\num{lam.ade.l0.auroc}$ & $\num{lam.ade.l0.ece}$ & $\num{lam.breast20.l0.jac}$ & $\num{lam.breast20.l0.ndiff}$ & $\num{lam.breast20.l0.auroc}$ & $\num{lam.breast20.l0.ece}$ & $\num{lam.breastrep.l0.jac}$ & $\num{lam.breastrep.l0.ndiff}$ & $\num{lam.breastrep.l0.auroc}$ & $\num{lam.breastrep.l0.ece}$ \\
1 & $\num{lam.ade.l1.jac}$ & $\num{lam.ade.l1.ndiff}$ & $\num{lam.ade.l1.auroc}$ & $\num{lam.ade.l1.ece}$ & $\num{lam.breast20.l1.jac}$ & $\num{lam.breast20.l1.ndiff}$ & $\num{lam.breast20.l1.auroc}$ & $\num{lam.breast20.l1.ece}$ & $\num{lam.breastrep.l1.jac}$ & $\num{lam.breastrep.l1.ndiff}$ & $\num{lam.breastrep.l1.auroc}$ & $\num{lam.breastrep.l1.ece}$ \\
4 & $\num{lam.ade.l4.jac}$ & $\num{lam.ade.l4.ndiff}$ & $\num{lam.ade.l4.auroc}$ & $\num{lam.ade.l4.ece}$ & $\num{lam.breast20.l4.jac}$ & $\num{lam.breast20.l4.ndiff}$ & $\num{lam.breast20.l4.auroc}$ & $\num{lam.breast20.l4.ece}$ & $\num{lam.breastrep.l4.jac}$ & $\num{lam.breastrep.l4.ndiff}$ & $\num{lam.breastrep.l4.auroc}$ & $\num{lam.breastrep.l4.ece}$ \\
8 & $\num{lam.ade.l8.jac}$ & $\num{lam.ade.l8.ndiff}$ & $\num{lam.ade.l8.auroc}$ & $\num{lam.ade.l8.ece}$ & $\num{lam.breast20.l8.jac}$ & $\num{lam.breast20.l8.ndiff}$ & $\num{lam.breast20.l8.auroc}$ & $\num{lam.breast20.l8.ece}$ & $\num{lam.breastrep.l8.jac}$ & $\num{lam.breastrep.l8.ndiff}$ & $\num{lam.breastrep.l8.auroc}$ & $\num{lam.breastrep.l8.ece}$ \\
\bottomrule
\end{tabular}
\end{adjustbox}
\end{table}

\paragraph{Effects of utility weight.}
On \acs{ade} the slope is $\num{lam.ade.slope}$ per unit $\log(1+\lambda)$
($\num{lam.ade.slope.relchg}$ of baseline; $p=\num{lam.ade.slope.p}$;
\num{lam.ade.slope.neg} seeds negative), and the pre-registered early-budget
secondary is adverse and monotone in $\lambda$ ($\lambda=8$:
$\num{lam.ade.early.l8.relchg}$, two-sided bootstrap
$p=\num{lam.ade.early.l8.p}$, which survives a Holm correction over the three
levels compared, although a paired $t$ test does not); because the
registration fixed the window but not the level, it is reported as a
descriptive direction rather than a prespecified contrast. On BreastMNIST the first cohort's $\lambda=1$
contrast, $\num{lam.breast20.l1.relchg}$ with \num{lam.breast20.l1.favorable}
favorable seeds, sits at that cohort's own \acs{mde} of
\num{lam.breast20.mde} (paired \acs{sd} \num{lam.breast20.sdpct} of
baseline), the three levels are pairwise inseparable
($|t|=\num{lam.breast20.pair.l1l4.t}$, $\num{lam.breast20.pair.l1l8.t}$,
$\num{lam.breast20.pair.l4l8.t}$ for $1$ vs $4$, $1$ vs $8$, $4$ vs $8$), and
the ordering is non-monotone. The independent replication cohort is flat
(slope $\num{lam.breastrep.slope}$, $p=\num{lam.breastrep.slope.p}$;
$\lambda=1$: $\num{lam.breastrep.l1.relchg}$), which is also what the
\num{conf.npairs}-seed confirmation of the same dataset--cost pair found for
$\lambda=1$ ($\num{conf.breast.hard.relchg}$; the $\lambda$
study evaluates on the validation split and the confirmation on the test
split). In every cohort $\lambda$ changes about a quarter of the acquired
labels; on \acs{ade} and in the replication cohort  realized cost, \acs{auroc}, and
\acs{ece} show little descriptive change and no consistent dose response
(Table~\ref{tab:lambda-diag}), while the
first BreastMNIST cohort's marginal intervals at $\lambda=1$ and $8$ exclude
zero without a resolved slope. At equal run
budget a dose-response is \num{lam.eff.l4}$\times$ less precise for the
range contrast than a two-arm comparison (\num{lam.eff.l6}$\times$ at six
levels). The design trades precision for information about the response shape
and a possible optimum; it does not offer a power advantage.

\subsection{Bregman plug-in update sensitivity}
\label{app:update-sensitivity}

The practical acquisition exactly reweights the current finite ensemble by a
hypothetical label. Between active-learning rounds, however, the code trains a
new ensemble from scratch. This is not the fixed-$\Theta$ sequential posterior
recursion assumed by the convergence theorem. The diagnostic compares the
finite-support acquisition with expected Bregman displacement from the current
predictive after one-step and converged hypothetical refits on the same frozen
candidate sets. A refit need not satisfy the predictive-martingale identity, so
the latter displacement is not generally equal to expected potential gain and
must not be called refit acquisition. Its 30 blocks (three tasks, ten seeds)
and 270 method/update rows pass all artifact checks. The three audited tasks
are Breast U2, Retina U3, and the binary \acs{ade} task; the PneumoniaMNIST
confirmation task is not among them, so the diagnostic characterizes the
update operator, not that specific confirmation cell.

\begin{table}[!t]
\centering
\caption{Median ranking agreement relative to converged-refit Bregman plug-in
displacement. Each cell summarizes ten seeds. $\rho$ is Spearman correlation,
``top-10'' is set overlap, and ``selected pct.'' is the converged-refit plug-in
percentile of the approximation's selected candidate. The converged-refit
plug-in self-comparison is 1.0 by construction. These are update-sensitivity
diagnostics, not refit expected-score-gain acquisition estimates.}
\label{tab:update-fidelity}
\scriptsize
\begin{adjustbox}{max width=\linewidth}
\begin{tabular}{@{}llrrrrrr@{}}
\toprule
Task & Method & \multicolumn{3}{c}{Finite reweight} & \multicolumn{3}{c}{One-step refit} \\
\cmidrule(lr){3-5}\cmidrule(l){6-8}
 & & $\rho$ & top-10 & selected pct. & $\rho$ & top-10 & selected pct. \\
\midrule
Breast U2 & \acs{bemps} & $\num{uf.breast.bemps.finite.rho}$ & $\num{uf.breast.bemps.finite.top}$ & $\num{uf.breast.bemps.finite.pct}$ & $\num{uf.breast.bemps.onestep.rho}$ & $\num{uf.breast.bemps.onestep.top}$ & $\num{uf.breast.bemps.onestep.pct}$ \\
 & Hard & $\num{uf.breast.hard.finite.rho}$ & $\num{uf.breast.hard.finite.top}$ & $\num{uf.breast.hard.finite.pct}$ & $\num{uf.breast.hard.onestep.rho}$ & $\num{uf.breast.hard.onestep.top}$ & $\num{uf.breast.hard.onestep.pct}$ \\
 & Soft & $\num{uf.breast.soft.finite.rho}$ & $\num{uf.breast.soft.finite.top}$ & $\num{uf.breast.soft.finite.pct}$ & $\num{uf.breast.soft.onestep.rho}$ & $\num{uf.breast.soft.onestep.top}$ & $\num{uf.breast.soft.onestep.pct}$ \\
Retina U3 & \acs{bemps} & $\num{uf.retina.bemps.finite.rho}$ & $\num{uf.retina.bemps.finite.top}$ & $\num{uf.retina.bemps.finite.pct}$ & $\num{uf.retina.bemps.onestep.rho}$ & $\num{uf.retina.bemps.onestep.top}$ & $\num{uf.retina.bemps.onestep.pct}$ \\
 & Hard & $\num{uf.retina.hard.finite.rho}$ & $\num{uf.retina.hard.finite.top}$ & $\num{uf.retina.hard.finite.pct}$ & $\num{uf.retina.hard.onestep.rho}$ & $\num{uf.retina.hard.onestep.top}$ & $\num{uf.retina.hard.onestep.pct}$ \\
 & Soft & $\num{uf.retina.soft.finite.rho}$ & $\num{uf.retina.soft.finite.top}$ & $\num{uf.retina.soft.finite.pct}$ & $\num{uf.retina.soft.onestep.rho}$ & $\num{uf.retina.soft.onestep.top}$ & $\num{uf.retina.soft.onestep.pct}$ \\
\acs{ade} & \acs{bemps} & $\num{uf.ade.bemps.finite.rho}$ & $\num{uf.ade.bemps.finite.top}$ & $\num{uf.ade.bemps.finite.pct}$ & $\num{uf.ade.bemps.onestep.rho}$ & $\num{uf.ade.bemps.onestep.top}$ & $\num{uf.ade.bemps.onestep.pct}$ \\
 & Hard & $\num{uf.ade.hard.finite.rho}$ & $\num{uf.ade.hard.finite.top}$ & $\num{uf.ade.hard.finite.pct}$ & $\num{uf.ade.hard.onestep.rho}$ & $\num{uf.ade.hard.onestep.top}$ & $\num{uf.ade.hard.onestep.pct}$ \\
 & Soft & $\num{uf.ade.soft.finite.rho}$ & $\num{uf.ade.soft.finite.top}$ & $\num{uf.ade.soft.finite.pct}$ & $\num{uf.ade.soft.onestep.rho}$ & $\num{uf.ade.soft.onestep.top}$ & $\num{uf.ade.soft.onestep.pct}$ \\
\bottomrule
\end{tabular}
\end{adjustbox}
\end{table}

Table~\ref{tab:update-fidelity} gives the per-task agreements.
The frozen overall median-$\rho$ gate was 0.40, with a dataset--method floor of
0.15. Overall finite-reweight medians are
$\num{uf.overall.bemps.rho}$/$\num{uf.overall.hard.rho}$/$\num{uf.overall.soft.rho}$ for
\acs{bemps}/Hard/Soft; all fail the overall gate, and all Retina finite-reweight rows
fail the floor, giving the classification \textsc{posterior-sensitive}.
This establishes disagreement with the refit Bregman plug-in, rather than
with a refit expected-score-gain ranking; the exact finite-support identity
is unchanged. Both \acs{bemps} and \method{} fail the agreement gate.
Table~\ref{tab:conf-primary} compares the executed finite-ensemble/retraining
pipelines, but the diagnostic limits how directly their results can be
attributed to the exact acquisitions in Theorem~\ref{thm:acquisition}.
This earlier diagnostic has no refit-versus-refit
replication control; the subsequent direct-Q study below supplies one for a
frozen last-layer model. Neither diagnostic alone identifies why the
full-network public-data pipelines have similar decision cost.

\subsection{Direct expected-potential-gain refit audit}
\label{app:direct-q}

The \num{find.refit.blocks}-block REFIT-Q study evaluates direct expected
potential gain on a fixed cohort,
\[
\widehat A_{Q,G}(x)=
\mathbb E_{Y\sim\bar p_n(\cdot\mid x)}\mathbb E_{z\sim\mu}
\left[G\!\left(\bar p_{\rm refit}^{x,Y}(\cdot\mid z)\right)
-G\!\left(\bar p_n(\cdot\mid z)\right)\right],
\]
where each $\bar p$ averages members at the individual reference point $z$
before applying $G$; it does not average reference predictions before applying
the potential or substitute a Bregman displacement. The three tasks are
Breast U2, Retina U3, and binary \acs{ade} at $19{:}1$, with ten fresh seeds
30--39. Frozen features feed a CE-trained last-layer model with a Gaussian
prior and Laplace approximation: each block uses 20 posterior draws,
32 candidates, and 128 reference items. These are hypothetical-update
diagnostics, not full-network active-learning trajectories.

All \num{find.refit.rows} method/update rows pass the immutable-artifact and
direct-Q recomputation audit. Converged refits A and B use different initial
states and independent antithetic draw banks, providing a replication control
that the earlier plug-in diagnostic lacks. Table~\ref{tab:direct-q} shows both
comparisons. The pooled A/B median correlation
$\num{find.refit.replicate_rho}$ and top-10 overlap
$\num{find.refit.replicate_top}$ miss the frozen $0.80/0.70$ gates, yielding
\textsc{refit-mc-sensitive}, not a fidelity pass. Consequently the refit
reference itself is insufficiently stable for attributing disagreement solely
to finite reweighting. This finding motivates separating initialization and
posterior-sampling variability before testing a full-network correction; it
does not invalidate the finite-model identity or establish a cause of the
public-data null.

\begin{table}[!t]
\centering
\caption{Direct-Q ranking audit, distinct from the Bregman plug-in audit.
Each entry is a median Spearman correlation over all 30 task--seed blocks
for the indicated method, not a median of dataset medians. The left column
compares finite reweighting with converged refit A; the right compares
converged refit replicas B and A. Higher agreement is better, but neither
column is an efficacy endpoint or comparison against an exact posterior.}
\label{tab:direct-q}
\footnotesize
\begin{tabular}{@{}lrr@{}}
\toprule
Method & Finite reweight vs. A & Refit B vs. A \\
\midrule
\acs{bemps} & $\num{find.refit.bemps.finite_rho}$ & $\num{find.refit.bemps.replicate_rho}$ \\
Hard & $\num{find.refit.hard.finite_rho}$ & $\num{find.refit.hard.replicate_rho}$ \\
Soft & $\num{find.refit.soft.finite_rho}$ & $\num{find.refit.soft.replicate_rho}$ \\
\bottomrule
\end{tabular}
\end{table}

\subsection{Posterior-backend sensitivity: selection changes, no established benefit}
\label{app:posterior-backends}

A separately frozen family contains \num{find.mc.runs} runs: Breast U2,
Retina U3, and binary \acs{ade} at $19{:}1$, crossed with three posterior
configurations and three acquisition methods on seeds 260--269. Within every
backend, \acs{bemps}, Hard ($\lambda=1$), and Soft
($\lambda=1,\tau=0.05$) share CE training, initial labels, reference cohort,
and seed streams. E5 is a five-network ensemble without dropout; M20/M50
train one network with dropout probability 0.3 and use respectively 20/50
replayable head masks, locked across candidate, reference, and test predictions
within a round. E5 versus MC therefore changes both training regularization
and posterior approximation, not only the sample count. Total labeled-set sizes
range from 10--110, 25--216, and 100--1,600; fixed reference sizes are 536,
1,024, and 1,024.

This family was executed independently, out of the parent campaign's frozen
stage order; that deviation is recorded in its standalone provenance. Its
scientific manifest, all \num{find.mc.runs} runs, and all associated prediction,
target-measure, support, and acquisition files pass the complete audit. It is
not a replication or extension of the original six dataset-specific
confirmation contrasts: tasks, costs, budgets, and the aggregate estimand
differ.

\paragraph{No aggregate cost contrast passes Holm correction.}
For each seed, the primary effect is the equal-weight mean of the three
task-specific normalized realized-cost AULC differences. The six Hard/Soft
$\times$ backend contrasts use ten paired seed-level units and one Holm
family, not 30 independent task--seed units. None passes. Hard--M20 has a
nominal one-sided $p=\num{find.mc.M20.hard.p}$ but
Holm $p=\num{find.mc.M20.hard.holm}$; its marginal interval does not override
the family rule (Table~\ref{tab:mc-primary}). The four prespecified
backend interactions also remain unresolved; nonsignificance is not backend
equivalence. Tables~\ref{tab:mc-absolute} and \ref{tab:mc-domain-deltas}
retain all task-specific results rather than promoting favorable cells.

\begin{table}[!t]
\centering
\caption{Complete frozen posterior-sensitivity inference. Top: DUSAL minus
\acs{bemps} normalized realized-cost AULC, averaged equally over the three
fixed tasks within each of ten seeds; negative favors DUSAL. Bottom:
MC-minus-E5 differences of those effects, not new efficacy contrasts.
Intervals are marginal paired-bootstrap 95\% CIs. Primary $p$ values are
one-sided with Holm-6; interaction $p$ values are two-sided with Holm-4.
No adjusted test rejects. The two families are separate from the original
720-run confirmation.}
\label{tab:mc-primary}
\footnotesize
\begin{tabular}{@{}llrrrr@{}}
\toprule
Backend & Method & Mean $\Delta$ & Marginal 95\% CI & Raw $p$ & Holm $p$ \\
\midrule
E5 & Hard & $\num{find.mc.E5.hard.delta}$ & $\num{find.mc.E5.hard.ci}$ & $\num{find.mc.E5.hard.p}$ & $\num{find.mc.E5.hard.holm}$ \\
E5 & Soft & $\num{find.mc.E5.soft.delta}$ & $\num{find.mc.E5.soft.ci}$ & $\num{find.mc.E5.soft.p}$ & $\num{find.mc.E5.soft.holm}$ \\
M20 & Hard & $\num{find.mc.M20.hard.delta}$ & $\num{find.mc.M20.hard.ci}$ & $\num{find.mc.M20.hard.p}$ & $\num{find.mc.M20.hard.holm}$ \\
M20 & Soft & $\num{find.mc.M20.soft.delta}$ & $\num{find.mc.M20.soft.ci}$ & $\num{find.mc.M20.soft.p}$ & $\num{find.mc.M20.soft.holm}$ \\
M50 & Hard & $\num{find.mc.M50.hard.delta}$ & $\num{find.mc.M50.hard.ci}$ & $\num{find.mc.M50.hard.p}$ & $\num{find.mc.M50.hard.holm}$ \\
M50 & Soft & $\num{find.mc.M50.soft.delta}$ & $\num{find.mc.M50.soft.ci}$ & $\num{find.mc.M50.soft.p}$ & $\num{find.mc.M50.soft.holm}$ \\
\midrule
M20--E5 & Hard & $\num{find.mc.interaction.M20.hard.delta}$ & $\num{find.mc.interaction.M20.hard.ci}$ & $\num{find.mc.interaction.M20.hard.p}$ & $\num{find.mc.interaction.M20.hard.holm}$ \\
M20--E5 & Soft & $\num{find.mc.interaction.M20.soft.delta}$ & $\num{find.mc.interaction.M20.soft.ci}$ & $\num{find.mc.interaction.M20.soft.p}$ & $\num{find.mc.interaction.M20.soft.holm}$ \\
M50--E5 & Hard & $\num{find.mc.interaction.M50.hard.delta}$ & $\num{find.mc.interaction.M50.hard.ci}$ & $\num{find.mc.interaction.M50.hard.p}$ & $\num{find.mc.interaction.M50.hard.holm}$ \\
M50--E5 & Soft & $\num{find.mc.interaction.M50.soft.delta}$ & $\num{find.mc.interaction.M50.soft.ci}$ & $\num{find.mc.interaction.M50.soft.p}$ & $\num{find.mc.interaction.M50.soft.holm}$ \\
\bottomrule
\end{tabular}
\end{table}

\begin{table}[!t]
\centering
\caption{All task--backend absolute results in the independent posterior
family. Entries are mean $\pm$ sample standard deviation of normalized
realized-cost AULC over ten seeds; lower is better. All columns use CE training.
Comparisons of acquisition methods hold the backend fixed; comparisons across
backends also change the model configuration. Per-task summaries are
descriptive, not the frozen equal-task primary estimand.}
\label{tab:mc-absolute}
\footnotesize
\begin{tabular}{@{}llrrr@{}}
\toprule
Task & Backend & \acs{bemps} & Hard & Soft \\
\midrule
Breast U2 & E5 & $\num{find.mc.breast.E5.base.mean}\pm\num{find.mc.breast.E5.base.sd}$ & $\num{find.mc.breast.E5.hard.mean}\pm\num{find.mc.breast.E5.hard.sd}$ & $\num{find.mc.breast.E5.soft.mean}\pm\num{find.mc.breast.E5.soft.sd}$ \\
 & M20 & $\num{find.mc.breast.M20.base.mean}\pm\num{find.mc.breast.M20.base.sd}$ & $\num{find.mc.breast.M20.hard.mean}\pm\num{find.mc.breast.M20.hard.sd}$ & $\num{find.mc.breast.M20.soft.mean}\pm\num{find.mc.breast.M20.soft.sd}$ \\
 & M50 & $\num{find.mc.breast.M50.base.mean}\pm\num{find.mc.breast.M50.base.sd}$ & $\num{find.mc.breast.M50.hard.mean}\pm\num{find.mc.breast.M50.hard.sd}$ & $\num{find.mc.breast.M50.soft.mean}\pm\num{find.mc.breast.M50.soft.sd}$ \\
\midrule
Retina U3 & E5 & $\num{find.mc.retina.E5.base.mean}\pm\num{find.mc.retina.E5.base.sd}$ & $\num{find.mc.retina.E5.hard.mean}\pm\num{find.mc.retina.E5.hard.sd}$ & $\num{find.mc.retina.E5.soft.mean}\pm\num{find.mc.retina.E5.soft.sd}$ \\
 & M20 & $\num{find.mc.retina.M20.base.mean}\pm\num{find.mc.retina.M20.base.sd}$ & $\num{find.mc.retina.M20.hard.mean}\pm\num{find.mc.retina.M20.hard.sd}$ & $\num{find.mc.retina.M20.soft.mean}\pm\num{find.mc.retina.M20.soft.sd}$ \\
 & M50 & $\num{find.mc.retina.M50.base.mean}\pm\num{find.mc.retina.M50.base.sd}$ & $\num{find.mc.retina.M50.hard.mean}\pm\num{find.mc.retina.M50.hard.sd}$ & $\num{find.mc.retina.M50.soft.mean}\pm\num{find.mc.retina.M50.soft.sd}$ \\
\midrule
\acs{ade} $19{:}1$ & E5 & $\num{find.mc.ade.E5.base.mean}\pm\num{find.mc.ade.E5.base.sd}$ & $\num{find.mc.ade.E5.hard.mean}\pm\num{find.mc.ade.E5.hard.sd}$ & $\num{find.mc.ade.E5.soft.mean}\pm\num{find.mc.ade.E5.soft.sd}$ \\
 & M20 & $\num{find.mc.ade.M20.base.mean}\pm\num{find.mc.ade.M20.base.sd}$ & $\num{find.mc.ade.M20.hard.mean}\pm\num{find.mc.ade.M20.hard.sd}$ & $\num{find.mc.ade.M20.soft.mean}\pm\num{find.mc.ade.M20.soft.sd}$ \\
 & M50 & $\num{find.mc.ade.M50.base.mean}\pm\num{find.mc.ade.M50.base.sd}$ & $\num{find.mc.ade.M50.hard.mean}\pm\num{find.mc.ade.M50.hard.sd}$ & $\num{find.mc.ade.M50.soft.mean}\pm\num{find.mc.ade.M50.soft.sd}$ \\
\bottomrule
\end{tabular}
\end{table}

\begin{table}[!t]
\centering
\caption{All task-specific DUSAL-minus-\acs{bemps} contrasts from
Table~\ref{tab:mc-absolute}. Negative means lower normalized realized-cost
AULC. These post-hoc CIs use 40,000 paired-seed bootstrap resamples at ten
seeds and are marginal 95\% intervals conditional on the fixed test cohort;
they do not replace the six aggregate Holm tests or
support selection of a best dataset/backend after inspection.}
\label{tab:mc-domain-deltas}
\footnotesize
\begin{tabular}{@{}lllrr@{}}
\toprule
Task & Backend & Method & Mean $\Delta$ & Marginal 95\% CI \\
\midrule
Breast U2 & E5 & Hard & $\num{find.mc.breast.E5.hard.delta}$ & $\num{find.mc.breast.E5.hard.ci}$ \\
 & & Soft & $\num{find.mc.breast.E5.soft.delta}$ & $\num{find.mc.breast.E5.soft.ci}$ \\
 & M20 & Hard & $\num{find.mc.breast.M20.hard.delta}$ & $\num{find.mc.breast.M20.hard.ci}$ \\
 & & Soft & $\num{find.mc.breast.M20.soft.delta}$ & $\num{find.mc.breast.M20.soft.ci}$ \\
 & M50 & Hard & $\num{find.mc.breast.M50.hard.delta}$ & $\num{find.mc.breast.M50.hard.ci}$ \\
 & & Soft & $\num{find.mc.breast.M50.soft.delta}$ & $\num{find.mc.breast.M50.soft.ci}$ \\
\midrule
Retina U3 & E5 & Hard & $\num{find.mc.retina.E5.hard.delta}$ & $\num{find.mc.retina.E5.hard.ci}$ \\
 & & Soft & $\num{find.mc.retina.E5.soft.delta}$ & $\num{find.mc.retina.E5.soft.ci}$ \\
 & M20 & Hard & $\num{find.mc.retina.M20.hard.delta}$ & $\num{find.mc.retina.M20.hard.ci}$ \\
 & & Soft & $\num{find.mc.retina.M20.soft.delta}$ & $\num{find.mc.retina.M20.soft.ci}$ \\
 & M50 & Hard & $\num{find.mc.retina.M50.hard.delta}$ & $\num{find.mc.retina.M50.hard.ci}$ \\
 & & Soft & $\num{find.mc.retina.M50.soft.delta}$ & $\num{find.mc.retina.M50.soft.ci}$ \\
\midrule
\acs{ade} $19{:}1$ & E5 & Hard & $\num{find.mc.ade.E5.hard.delta}$ & $\num{find.mc.ade.E5.hard.ci}$ \\
 & & Soft & $\num{find.mc.ade.E5.soft.delta}$ & $\num{find.mc.ade.E5.soft.ci}$ \\
 & M20 & Hard & $\num{find.mc.ade.M20.hard.delta}$ & $\num{find.mc.ade.M20.hard.ci}$ \\
 & & Soft & $\num{find.mc.ade.M20.soft.delta}$ & $\num{find.mc.ade.M20.soft.ci}$ \\
 & M50 & Hard & $\num{find.mc.ade.M50.hard.delta}$ & $\num{find.mc.ade.M50.hard.ci}$ \\
 & & Soft & $\num{find.mc.ade.M50.soft.delta}$ & $\num{find.mc.ade.M50.soft.ci}$ \\
\bottomrule
\end{tabular}
\end{table}

\paragraph{Initial-batch sensitivity.}
We additionally compare initial batches within this same family, using the
same ordered candidate IDs, seed blocks, and overlap definition on both axes
(Table~\ref{tab:round0-replacement}). Within a backend, changing acquisition
replaces a minority of the first batch; changing posterior configuration
replaces substantially more in these tasks. Even M20 versus M50 replaces
$\num{find.round0.M50vsM20.pooled.replacement}$ on average across the fixed
tasks and methods. This is a post-hoc descriptive result, not a test that
posterior approximation causes the efficacy null: E5--MC includes a training
change, MC supports are not a same-parent nested-draw experiment, and no
full-network retraining noise floor is measured here. Its practical implication
is narrower: reproducible acquisition requires the posterior/support policy as
well as the score formula to be specified.

\begin{table}[!t]
\centering
\caption{Same-family round-0 batch replacement. For equal-sized batches
$A,B$, replacement is $1-|A\cap B|/|A|$, not $1-$Jaccard. All saved selections
were replayed from stable descending raw scores and matched candidate IDs.
Panel A averages over three fixed tasks and ten seeds; panel B uses the same
units, stratifies by fixed acquisition method, and then averages methods in
the last column. These percentages describe selection sensitivity, not efficacy
or causal variance.}
\label{tab:round0-replacement}
\footnotesize
\begin{tabular}{@{}lrr@{}}
\toprule
\multicolumn{3}{l}{A: change acquisition, hold backend fixed} \\
Backend & Hard vs. \acs{bemps} & Soft vs. \acs{bemps} \\
\midrule
E5 & $\num{find.round0.E5.hard.replacement}$ & $\num{find.round0.E5.soft.replacement}$ \\
M20 & $\num{find.round0.M20.hard.replacement}$ & $\num{find.round0.M20.soft.replacement}$ \\
M50 & $\num{find.round0.M50.hard.replacement}$ & $\num{find.round0.M50.soft.replacement}$ \\
\bottomrule
\end{tabular}
\par\medskip
\begin{tabular}{@{}lrrrr@{}}
\toprule
\multicolumn{5}{l}{B: change backend, hold acquisition fixed} \\
Backend pair & \acs{bemps} & Hard & Soft & Mean \\
\midrule
M20 / E5 & $\num{find.round0.M20vsE5.base.replacement}$ & $\num{find.round0.M20vsE5.hard.replacement}$ & $\num{find.round0.M20vsE5.soft.replacement}$ & $\num{find.round0.M20vsE5.pooled.replacement}$ \\
M50 / E5 & $\num{find.round0.M50vsE5.base.replacement}$ & $\num{find.round0.M50vsE5.hard.replacement}$ & $\num{find.round0.M50vsE5.soft.replacement}$ & $\num{find.round0.M50vsE5.pooled.replacement}$ \\
M50 / M20 & $\num{find.round0.M50vsM20.base.replacement}$ & $\num{find.round0.M50vsM20.hard.replacement}$ & $\num{find.round0.M50vsM20.soft.replacement}$ & $\num{find.round0.M50vsM20.pooled.replacement}$ \\
\bottomrule
\end{tabular}
\end{table}

\subsection{Scope of the acquisition diagnostics}
\label{app:why-detail}

Utility augmentation modestly increases runtime in the reported ensemble runs.
Acquisition takes \num{ga.blood.time.hard.acq} seconds per round for Hard and
\num{ga.blood.time.bemps.acq} for \acs{bemps} on BloodMNIST, compared with
\num{ga.path.time.hard.acq} and \num{ga.path.time.bemps.acq} on PathMNIST.
Complete BloodMNIST runs take \num{ga.blood.time.hard.total} and
\num{ga.blood.time.bemps.total} minutes, respectively, on one GPU. These timings
describe the evaluated implementation and retraining, not general complexity.

The following diagnostics address possible explanations for the unsupported public-data improvements. They are not an exhaustive identification of causes, and descriptive agreement is distinct from a test of decision benefit.

\paragraph{Utility activity and weight.}
At the selected binary costs, first-round utility shares are \num{eshare.breast.r1p5.hard}, \num{eshare.pneumonia.r9.hard}, and \num{eshare.ade.r1p5.hard}, with nonzero contributions for \num{eshare.breast.r1p5.hard.act}, \num{eshare.pneumonia.r9.hard.act}, and \num{eshare.ade.r1p5.hard.act} of candidates. Thus inactive EVSI is not a general explanation, although it can matter at particular costs or rounds. PneumoniaMNIST at $9{:}1$ has \acs{bemps} sensitivity \num{find.op.pneumonia.sensitivity} and normalized cost \num{conf.pneumonia.hard.bemps}. Weight studies up to $\lambda=8$ do not find a reproducible improvement. This bounds the evidence for the tested weights, not every possible weighting scheme.

\paragraph{Cost asymmetry and detectable effects.}
In validation, relative cost increases with the ratio on BreastMNIST (Spearman \num{disc.trend.breast.hard.rho} for Hard and \num{disc.trend.breast.soft.rho} for Soft) and \acs{ade} Soft (\num{disc.trend.ade.soft.rho}). BreastMNIST estimates at $99{:}1$ are \num{disc.breast.r99.hard.relchg} and \num{disc.breast.r99.soft.relchg}. These exploratory trends do not support a general claim that stronger asymmetry improves utility-aware acquisition. The positive controls detect larger acquisition effects in several settings, but do not establish equivalence between DUSAL and \acs{bemps} or quantify remaining achievable improvement.

\paragraph{Update approximations and batch agreement.}
In the separate frozen-feature Laplace audit, finite-reweighting scores correlate with converged-refit gains at \num{find.refit.bemps.finite_rho}, \num{find.refit.hard.finite_rho}, and \num{find.refit.soft.finite_rho}. Independent refits correlate at \num{find.refit.bemps.replicate_rho}, \num{find.refit.hard.replicate_rho}, and \num{find.refit.soft.replicate_rho}. These are direct update-comparison diagnostics for that setting, not measurements of the deep-ensemble pipeline as a whole. Conversely, the confirmation studies' cross-arm batch overlaps compare different policies after different labels. They do not validate hypothetical updates against matched refits. The Laplace gate therefore leaves update fidelity unresolved despite improved cross-method agreement.

\paragraph{Interpretation.}
The wrong-table controls show that acquired-set divergence alone is insufficient evidence of decision benefit. Similar aggregate overlaps and composition statistics do not prove identical decision content. Backend comparisons change representation and learning choices as well as posterior approximation. Their baseline reversals are pipeline-dependent findings, not evidence that posterior fidelity uniquely determines acquisition performance. Finally, lower declared cost need not imply fewer missed cases: the unresolved BreastMNIST Soft estimate combines more false negatives with fewer false positives, while \acs{ade} Soft shows the reverse (Appendix~\ref{app:error-decomposition}). None of these diagnostics establishes clinical safety or efficacy.

\subsection{Decision opportunities and limits of extrapolation}
\label{sec:exp-where}

Theorem~\ref{thm:acquisition} identifies when Hard can add decision value: a hypothetical observation must reveal a better action on a set of reference inputs with positive deployment mass. In the binary case, updates with mass strictly on both sides of the threshold give a positive utility gap; updates confined to one action region give zero. This is a statement about the acquisition component, not a sufficient condition for better realized learning curves. Relative candidate rankings also depend on the base term, $\lambda$, the posterior, and the reference population.

Changing a cost ratio changes both the normalization and the action boundary. It need not monotonically change normalized EVSI or performance, because hypothetical updates and the available decision opportunities can change too. In the validation sweep, mean relative differences over $1{:}1$--$2{:}1$ favor DUSAL on all six dataset--variant pairs: \num{ga.sweep.low.breast.hard}, \num{ga.sweep.low.breast.soft}, \num{ga.sweep.low.pneumonia.hard}, \num{ga.sweep.low.pneumonia.soft}, \num{ga.sweep.low.ade.hard}, and \num{ga.sweep.low.ade.soft}. Over $19{:}1$--$99{:}1$, the corresponding values are \num{ga.sweep.high.breast.hard}, \num{ga.sweep.high.breast.soft}, \num{ga.sweep.high.pneumonia.hard}, \num{ga.sweep.high.pneumonia.soft}, \num{ga.sweep.high.ade.hard}, and \num{ga.sweep.high.ade.soft}. These exploratory summaries use \num{disc.nseeds} seeds; they do not establish a favorable clinical cost regime. Fresh confirmation at the selected costs does not resolve the proposed improvement.

Complete-row utility can distinguish decision problems that a column-weighted quadratic summary cannot, as P3 demonstrates. Fewer actions than outcomes are neither required by DUSAL nor proved necessary for an advantage. The grouped-action public tasks exercise this setting but do not establish a benefit. Likewise, E5's \num{find.e5.brier.reductionpct} Brier improvement over utility-only acquisition is a controlled prediction--decision trade-off, not evidence of a clinical advantage.

Future tests can target reference predictions near consequential boundaries and compare candidate rankings under directly validated hypothetical updates. Utilities should be justified externally, and endpoints fixed before evaluation. These are testable design considerations, not conditions under which the present experiments prove that DUSAL will outperform its base rule.

\subsection{Secondary-endpoint scan of the multi-action confirmation}
\label{app:ga-scan}

Every scalar the runs recorded per round was evaluated as a paired
budget-normalized \acs{aulc} contrast against \acs{bemps}. The scan is
exploratory: the confirmatory family is closed, and the no-rescue rule forbids
using these endpoints to revive it. All \num{ga.scan.n_tests} Hard and Soft
contrasts were corrected together by Holm and \num{ga.scan.holm_survivors}
survive. The wrong-table arm is shown beside them as the negative control.

\begin{table}[!t]
\centering
\caption{Secondary endpoints of the multi-action confirmation: paired relative
change against \acs{bemps} (\%) with the raw one-sided $p$ value in
parentheses; ``high-stakes share'' is two-sided. Negative favors the arm for
cost-type endpoints and positive for the others. No Hard or Soft entry survives
Holm correction over the \num{ga.scan.n_tests}-test scan.}
\label{tab:ga-scan}
\scriptsize
\begin{adjustbox}{max width=\linewidth}
\begin{tabular}{@{}l|ccc|ccc@{}}
\toprule
 & \multicolumn{3}{c|}{BloodMNIST ($n=\num{ga.blood.n}$)} & \multicolumn{3}{c}{PathMNIST ($n=\num{ga.path.n}$)} \\
Endpoint (\acs{aulc}) & Hard & Soft & Wrong table & Hard & Soft & Wrong table \\
\midrule
Recall on penalized classes & $\num{ga.blood.scan.severerecall.hard.rel}$ (\num{ga.blood.scan.severerecall.hard.p}) & $\num{ga.blood.scan.severerecall.soft.rel}$ (\num{ga.blood.scan.severerecall.soft.p}) & $\num{ga.blood.scan.severerecall.permuted.rel}$ (\num{ga.blood.scan.severerecall.permuted.p}) & $\num{ga.path.scan.severerecall.hard.rel}$ (\num{ga.path.scan.severerecall.hard.p}) & $\num{ga.path.scan.severerecall.soft.rel}$ (\num{ga.path.scan.severerecall.soft.p}) & $\num{ga.path.scan.severerecall.permuted.rel}$ (\num{ga.path.scan.severerecall.permuted.p}) \\
Net benefit & $\num{ga.blood.scan.netbenefit.hard.rel}$ (\num{ga.blood.scan.netbenefit.hard.p}) & $\num{ga.blood.scan.netbenefit.soft.rel}$ (\num{ga.blood.scan.netbenefit.soft.p}) & $\num{ga.blood.scan.netbenefit.permuted.rel}$ (\num{ga.blood.scan.netbenefit.permuted.p}) & $\num{ga.path.scan.netbenefit.hard.rel}$ (\num{ga.path.scan.netbenefit.hard.p}) & $\num{ga.path.scan.netbenefit.soft.rel}$ (\num{ga.path.scan.netbenefit.soft.p}) & $\num{ga.path.scan.netbenefit.permuted.rel}$ (\num{ga.path.scan.netbenefit.permuted.p}) \\
Accuracy & $\num{ga.blood.scan.accuracy.hard.rel}$ (\num{ga.blood.scan.accuracy.hard.p}) & $\num{ga.blood.scan.accuracy.soft.rel}$ (\num{ga.blood.scan.accuracy.soft.p}) & $\num{ga.blood.scan.accuracy.permuted.rel}$ (\num{ga.blood.scan.accuracy.permuted.p}) & $\num{ga.path.scan.accuracy.hard.rel}$ (\num{ga.path.scan.accuracy.hard.p}) & $\num{ga.path.scan.accuracy.soft.rel}$ (\num{ga.path.scan.accuracy.soft.p}) & $\num{ga.path.scan.accuracy.permuted.rel}$ (\num{ga.path.scan.accuracy.permuted.p}) \\
Macro-F1 & $\num{ga.blood.scan.macrof1.hard.rel}$ (\num{ga.blood.scan.macrof1.hard.p}) & $\num{ga.blood.scan.macrof1.soft.rel}$ (\num{ga.blood.scan.macrof1.soft.p}) & $\num{ga.blood.scan.macrof1.permuted.rel}$ (\num{ga.blood.scan.macrof1.permuted.p}) & $\num{ga.path.scan.macrof1.hard.rel}$ (\num{ga.path.scan.macrof1.hard.p}) & $\num{ga.path.scan.macrof1.soft.rel}$ (\num{ga.path.scan.macrof1.soft.p}) & $\num{ga.path.scan.macrof1.permuted.rel}$ (\num{ga.path.scan.macrof1.permuted.p}) \\
AUROC & $\num{ga.blood.scan.auroc.hard.rel}$ (\num{ga.blood.scan.auroc.hard.p}) & $\num{ga.blood.scan.auroc.soft.rel}$ (\num{ga.blood.scan.auroc.soft.p}) & $\num{ga.blood.scan.auroc.permuted.rel}$ (\num{ga.blood.scan.auroc.permuted.p}) & $\num{ga.path.scan.auroc.hard.rel}$ (\num{ga.path.scan.auroc.hard.p}) & $\num{ga.path.scan.auroc.soft.rel}$ (\num{ga.path.scan.auroc.soft.p}) & $\num{ga.path.scan.auroc.permuted.rel}$ (\num{ga.path.scan.auroc.permuted.p}) \\
AUPRC & $\num{ga.blood.scan.auprc.hard.rel}$ (\num{ga.blood.scan.auprc.hard.p}) & $\num{ga.blood.scan.auprc.soft.rel}$ (\num{ga.blood.scan.auprc.soft.p}) & $\num{ga.blood.scan.auprc.permuted.rel}$ (\num{ga.blood.scan.auprc.permuted.p}) & $\num{ga.path.scan.auprc.hard.rel}$ (\num{ga.path.scan.auprc.hard.p}) & $\num{ga.path.scan.auprc.soft.rel}$ (\num{ga.path.scan.auprc.soft.p}) & $\num{ga.path.scan.auprc.permuted.rel}$ (\num{ga.path.scan.auprc.permuted.p}) \\
Brier score & $\num{ga.blood.scan.brier.hard.rel}$ (\num{ga.blood.scan.brier.hard.p}) & $\num{ga.blood.scan.brier.soft.rel}$ (\num{ga.blood.scan.brier.soft.p}) & $\num{ga.blood.scan.brier.permuted.rel}$ (\num{ga.blood.scan.brier.permuted.p}) & $\num{ga.path.scan.brier.hard.rel}$ (\num{ga.path.scan.brier.hard.p}) & $\num{ga.path.scan.brier.soft.rel}$ (\num{ga.path.scan.brier.soft.p}) & $\num{ga.path.scan.brier.permuted.rel}$ (\num{ga.path.scan.brier.permuted.p}) \\
NLL & $\num{ga.blood.scan.nll.hard.rel}$ (\num{ga.blood.scan.nll.hard.p}) & $\num{ga.blood.scan.nll.soft.rel}$ (\num{ga.blood.scan.nll.soft.p}) & $\num{ga.blood.scan.nll.permuted.rel}$ (\num{ga.blood.scan.nll.permuted.p}) & $\num{ga.path.scan.nll.hard.rel}$ (\num{ga.path.scan.nll.hard.p}) & $\num{ga.path.scan.nll.soft.rel}$ (\num{ga.path.scan.nll.soft.p}) & $\num{ga.path.scan.nll.permuted.rel}$ (\num{ga.path.scan.nll.permuted.p}) \\
ECE & $\num{ga.blood.scan.ece.hard.rel}$ (\num{ga.blood.scan.ece.hard.p}) & $\num{ga.blood.scan.ece.soft.rel}$ (\num{ga.blood.scan.ece.soft.p}) & $\num{ga.blood.scan.ece.permuted.rel}$ (\num{ga.blood.scan.ece.permuted.p}) & $\num{ga.path.scan.ece.hard.rel}$ (\num{ga.path.scan.ece.hard.p}) & $\num{ga.path.scan.ece.soft.rel}$ (\num{ga.path.scan.ece.soft.p}) & $\num{ga.path.scan.ece.permuted.rel}$ (\num{ga.path.scan.ece.permuted.p}) \\
Realized cost (primary) & $\num{ga.blood.scan.realizedcostnorm.hard.rel}$ (\num{ga.blood.scan.realizedcostnorm.hard.p}) & $\num{ga.blood.scan.realizedcostnorm.soft.rel}$ (\num{ga.blood.scan.realizedcostnorm.soft.p}) & $\num{ga.blood.scan.realizedcostnorm.permuted.rel}$ (\num{ga.blood.scan.realizedcostnorm.permuted.p}) & $\num{ga.path.scan.realizedcostnorm.hard.rel}$ (\num{ga.path.scan.realizedcostnorm.hard.p}) & $\num{ga.path.scan.realizedcostnorm.soft.rel}$ (\num{ga.path.scan.realizedcostnorm.soft.p}) & $\num{ga.path.scan.realizedcostnorm.permuted.rel}$ (\num{ga.path.scan.realizedcostnorm.permuted.p}) \\
Realized cost, first third & $\num{ga.blood.scan.earlycost.hard.rel}$ (\num{ga.blood.scan.earlycost.hard.p}) & $\num{ga.blood.scan.earlycost.soft.rel}$ (\num{ga.blood.scan.earlycost.soft.p}) & $\num{ga.blood.scan.earlycost.permuted.rel}$ (\num{ga.blood.scan.earlycost.permuted.p}) & $\num{ga.path.scan.earlycost.hard.rel}$ (\num{ga.path.scan.earlycost.hard.p}) & $\num{ga.path.scan.earlycost.soft.rel}$ (\num{ga.path.scan.earlycost.soft.p}) & $\num{ga.path.scan.earlycost.permuted.rel}$ (\num{ga.path.scan.earlycost.permuted.p}) \\
Realized cost, last third & $\num{ga.blood.scan.latecost.hard.rel}$ (\num{ga.blood.scan.latecost.hard.p}) & $\num{ga.blood.scan.latecost.soft.rel}$ (\num{ga.blood.scan.latecost.soft.p}) & $\num{ga.blood.scan.latecost.permuted.rel}$ (\num{ga.blood.scan.latecost.permuted.p}) & $\num{ga.path.scan.latecost.hard.rel}$ (\num{ga.path.scan.latecost.hard.p}) & $\num{ga.path.scan.latecost.soft.rel}$ (\num{ga.path.scan.latecost.soft.p}) & $\num{ga.path.scan.latecost.permuted.rel}$ (\num{ga.path.scan.latecost.permuted.p}) \\
Realized cost, final round & $\num{ga.blood.scan.finalcost.hard.rel}$ (\num{ga.blood.scan.finalcost.hard.p}) & $\num{ga.blood.scan.finalcost.soft.rel}$ (\num{ga.blood.scan.finalcost.soft.p}) & $\num{ga.blood.scan.finalcost.permuted.rel}$ (\num{ga.blood.scan.finalcost.permuted.p}) & $\num{ga.path.scan.finalcost.hard.rel}$ (\num{ga.path.scan.finalcost.hard.p}) & $\num{ga.path.scan.finalcost.soft.rel}$ (\num{ga.path.scan.finalcost.soft.p}) & $\num{ga.path.scan.finalcost.permuted.rel}$ (\num{ga.path.scan.finalcost.permuted.p}) \\
High-stakes share of acquired labels & $\num{ga.blood.scan.acqhighstakesfrac.hard.rel}$ (\num{ga.blood.scan.acqhighstakesfrac.hard.p}) & $\num{ga.blood.scan.acqhighstakesfrac.soft.rel}$ (\num{ga.blood.scan.acqhighstakesfrac.soft.p}) & $\num{ga.blood.scan.acqhighstakesfrac.permuted.rel}$ (\num{ga.blood.scan.acqhighstakesfrac.permuted.p}) & $\num{ga.path.scan.acqhighstakesfrac.hard.rel}$ (\num{ga.path.scan.acqhighstakesfrac.hard.p}) & $\num{ga.path.scan.acqhighstakesfrac.soft.rel}$ (\num{ga.path.scan.acqhighstakesfrac.soft.p}) & $\num{ga.path.scan.acqhighstakesfrac.permuted.rel}$ (\num{ga.path.scan.acqhighstakesfrac.permuted.p}) \\
Most expensive error, rate & $\num{ga.blood.scan.worstcellrate.hard.rel}$ (\num{ga.blood.scan.worstcellrate.hard.p}) & $\num{ga.blood.scan.worstcellrate.soft.rel}$ (\num{ga.blood.scan.worstcellrate.soft.p}) & $\num{ga.blood.scan.worstcellrate.permuted.rel}$ (\num{ga.blood.scan.worstcellrate.permuted.p}) & $\num{ga.path.scan.worstcellrate.hard.rel}$ (\num{ga.path.scan.worstcellrate.hard.p}) & $\num{ga.path.scan.worstcellrate.soft.rel}$ (\num{ga.path.scan.worstcellrate.soft.p}) & $\num{ga.path.scan.worstcellrate.permuted.rel}$ (\num{ga.path.scan.worstcellrate.permuted.p}) \\
Any costly error, rate & $\num{ga.blood.scan.anyerrorrate.hard.rel}$ (\num{ga.blood.scan.anyerrorrate.hard.p}) & $\num{ga.blood.scan.anyerrorrate.soft.rel}$ (\num{ga.blood.scan.anyerrorrate.soft.p}) & $\num{ga.blood.scan.anyerrorrate.permuted.rel}$ (\num{ga.blood.scan.anyerrorrate.permuted.p}) & $\num{ga.path.scan.anyerrorrate.hard.rel}$ (\num{ga.path.scan.anyerrorrate.hard.p}) & $\num{ga.path.scan.anyerrorrate.soft.rel}$ (\num{ga.path.scan.anyerrorrate.soft.p}) & $\num{ga.path.scan.anyerrorrate.permuted.rel}$ (\num{ga.path.scan.anyerrorrate.permuted.p}) \\
\bottomrule
\end{tabular}
\end{adjustbox}
\end{table}

\subsection{Error decomposition: lower declared cost is not a sensitivity guarantee}
\label{app:error-decomposition}

The finite cost objective trades errors; it does not impose a hard sensitivity
constraint. We reconstruct FN and FP components from all saved confirmation
rounds and independently replay the final operating point from saved
probabilities. For fixed positive-class prevalence $\pi$ and ratio $r{:}1$,
normalized realized cost is
$[r\pi(1-\mathrm{sensitivity})+(1-\pi)(1-\mathrm{specificity})]/r$.
Integrating each term over the original label budgets exactly reconstructs
the primary AULC contrasts. Table~\ref{tab:error-decomposition} gives all six
comparisons, without changing the frozen efficacy tests.

At PneumoniaMNIST's selected $9{:}1$ cost, \acs{bemps} already has
$\num{find.op.pneumonia.sensitivity}$ budget-average sensitivity, and FP
accounts for $\num{find.op.pneumonia.fp_share}$ of its normalized cost.
High FN penalty therefore need not mean that FN dominates the residual
observed cost. BreastMNIST Soft's small favorable cost point estimate combines
more FN with fewer FP; ADE Soft shows the reverse trade-off. Neither component
change is resolved by its interval. Reporting both errors makes the assumed
cost objective interpretable without translating a cost point estimate into
fewer missed patients or clinical safety.

\begin{table}[!t]
\centering
\caption{Post-hoc error decomposition of the original 720 confirmation runs.
Entries are DUSAL-minus-\acs{bemps} differences in budget-averaged errors per
1,000 fixed test examples, with marginal 95\% paired-seed bootstrap intervals
(80 seeds, 40,000 resamples). Negative means fewer errors; all intervals
include zero. These are integrated rates, not cumulative event counts,
distinct patients, or projected hospital outcomes; ADE units are text items.
Both arms use CE training.}
\label{tab:error-decomposition}
\footnotesize
\begin{tabular}{@{}llrr@{}}
\toprule
Dataset / FN:FP & Method & $\Delta$ FN / 1,000 [95\% CI] & $\Delta$ FP / 1,000 [95\% CI] \\
\midrule
BreastMNIST $1.5{:}1$ & Hard & $\num{find.op.breast.hard.fn}\;\num{find.op.breast.hard.fnci}$ & $\num{find.op.breast.hard.fp}\;\num{find.op.breast.hard.fpci}$ \\
 & Soft & $\num{find.op.breast.soft.fn}\;\num{find.op.breast.soft.fnci}$ & $\num{find.op.breast.soft.fp}\;\num{find.op.breast.soft.fpci}$ \\
PneumoniaMNIST $9{:}1$ & Hard & $\num{find.op.pneumonia.hard.fn}\;\num{find.op.pneumonia.hard.fnci}$ & $\num{find.op.pneumonia.hard.fp}\;\num{find.op.pneumonia.hard.fpci}$ \\
 & Soft & $\num{find.op.pneumonia.soft.fn}\;\num{find.op.pneumonia.soft.fnci}$ & $\num{find.op.pneumonia.soft.fp}\;\num{find.op.pneumonia.soft.fpci}$ \\
\acs{ade} $1.5{:}1$ & Hard & $\num{find.op.ade.hard.fn}\;\num{find.op.ade.hard.fnci}$ & $\num{find.op.ade.hard.fp}\;\num{find.op.ade.hard.fpci}$ \\
 & Soft & $\num{find.op.ade.soft.fn}\;\num{find.op.ade.soft.fnci}$ & $\num{find.op.ade.soft.fp}\;\num{find.op.ade.soft.fpci}$ \\
\bottomrule
\end{tabular}
\end{table}

\clearpage
\section{Earlier Studies and Retrospective Analyses}
\label{app:historical}

The following studies document earlier choices of endpoint, training
loss and acquisition rule. We report them separately because their
protocols differ from those of the five studies in
Table~\ref{tab:studies}. In particular, agreement with a reference model
and calibration of predicted probabilities answer different questions
from the cost of decisions on held-out outcomes.

\subsection{Earlier PneumoniaMNIST replication (R-FULL)}
\label{app:rfull}

R-FULL is the frozen 20-seed PneumoniaMNIST replication that preceded the cost
search. It compares the same three arms at two research-specified ratios,
$4{:}1$ and $9{:}1$, starting from 100 labels and acquiring 1,000 labels in
batches of 50 with a fixed 1,024-point uniformly weighted reference cohort;
the 120 artifacts record acquired indices, observed labels, class and action
counts, acquisition ranks, source commit, source-content fingerprint, and the
declared cost table. It was frozen as an independent replication after an
exploratory cost sweep and is not represented as the original preregistration.
Hard has a locked two-ratio family tested by one-sided exact paired sign flips
with Holm control at $0.05$; Soft is a separately labeled secondary family;
20,000 paired-seed bootstrap resamples give the displayed two-sided marginal
percentile intervals.

\begin{table}[!t]
\centering
\caption[Outcome-identified PneumoniaMNIST R-FULL results.]{Outcome-identified PneumoniaMNIST R-FULL results. Each row contains
\num{rfull.npairs} paired seeds and reports normalized realized-cost \acs{aulc}
(lower is better). $\Delta$ is \method{} minus \acs{bemps};  relative change is
$\Delta/\text{BEMPS}$, matching Table~\ref{tab:conf-primary}; negative favors
\method{}. Intervals are two-sided marginal
(multiplicity-unadjusted) paired-bootstrap 95\% \acsp{ci}; raw $p$ values are
one-sided exact paired sign flips. Hard's Holm values belong to its locked
two-ratio primary family; Soft is a separate secondary family. Blue bold marks
favorable point-estimate direction only. Soft at $4{:}1$ is the sole marginal
interval excluding zero, but neither Holm-corrected family rejects a contrast.}
\label{tab:rfull-primary}
\small
\begin{adjustbox}{max width=\linewidth}
\begin{tabular}{@{}llrrrrrrr@{}}
\toprule
Arm & \acs{fn}:\acs{fp} & \acs{bemps} & \method{} & $\Delta$ &  Rel.\ change & 95\% \acs{ci} & Raw $p$ & Holm $p$ \\
\midrule
\hardsetting{Hard} & $4{:}1$ & $\num{rfull.hard.r4.bemps}$ & $\num{rfull.hard.r4.dusal}$ & $\favdelta{\num{rfull.hard.r4.delta}}$ & $-\num{rfull.hard.r4.relative}$ & $[\num{rfull.hard.r4.cilow},\;\num{rfull.hard.r4.cihigh}]$ & $\num{rfull.hard.r4.rawp}$ & $\num{rfull.hard.r4.holmp}$ \\
\hardsetting{Hard} & $9{:}1$ & $\num{rfull.hard.r9.bemps}$ & $\num{rfull.hard.r9.dusal}$ & $\favdelta{\num{rfull.hard.r9.delta}}$ & $-\num{rfull.hard.r9.relative}$ & $[\num{rfull.hard.r9.cilow},\;\num{rfull.hard.r9.cihigh}]$ & $\num{rfull.hard.r9.rawp}$ & $\num{rfull.hard.r9.holmp}$ \\
\softsetting{Soft} & $4{:}1$ & $\num{rfull.soft.r4.bemps}$ & $\num{rfull.soft.r4.dusal}$ & $\favdelta{\num{rfull.soft.r4.delta}}$ & $-\num{rfull.soft.r4.relative}$ & $[\num{rfull.soft.r4.cilow},\;\num{rfull.soft.r4.cihigh}]$ & $\num{rfull.soft.r4.rawp}$ & $\num{rfull.soft.r4.holmp}$ \\
\softsetting{Soft} & $9{:}1$ & $\num{rfull.soft.r9.bemps}$ & $\num{rfull.soft.r9.dusal}$ & $\favdelta{\num{rfull.soft.r9.delta}}$ & $-\num{rfull.soft.r9.relative}$ & $[\num{rfull.soft.r9.cilow},\;\num{rfull.soft.r9.cihigh}]$ & $\num{rfull.soft.r9.rawp}$ & $\num{rfull.soft.r9.holmp}$ \\
\bottomrule
\end{tabular}
\end{adjustbox}
\end{table}

All four R-FULL point estimates favor \method{} over matched \acs{bemps}, with
descriptive relative changes of
$-\num{rfull.hard.r4.relative}$ and $-\num{rfull.hard.r9.relative}$ for Hard
and $-\num{rfull.soft.r4.relative}$ and $-\num{rfull.soft.r9.relative}$ for
Soft at $4{:}1$ and $9{:}1$, respectively,
and favorable paired-seed fractions from 13/20 to 14/20. The Hard raw exact
sign-flip values are $\num{rfull.hard.r4.rawp}$ and $\num{rfull.hard.r9.rawp}$,
becoming $\num{rfull.hard.r4.holmp}$ at both ratios after its locked Holm-2
correction; the Soft values are $\num{rfull.soft.r4.rawp}$ and
$\num{rfull.soft.r9.rawp}$, becoming $\num{rfull.soft.r4.holmp}$ in its
separate Holm-2 family. Neither family rejects a contrast (0/2 each). The
consistent direction at 20 seeds is the same pattern the cost search showed on
validation, and the same $9{:}1$ cost table entered the confirmation family
through the discovery rule with \num{conf.npairs} fresh seeds, where the
relative changes are $\num{conf.pneumonia.hard.relchg}$ and
$\num{conf.pneumonia.soft.relchg}$ (Table~\ref{tab:conf-primary}). The favorable
R-FULL direction was not sustained at the larger sample. The 20-seed contrasts
remain unresolved. Figure~\ref{fig:corrected-evidence} shows these four effects
beside the update-operator agreement of Appendix~\ref{app:update-sensitivity},
the two diagnostics that together motivated the larger confirmation.

\begin{figure}[!t]
\centering
\includegraphics[width=\linewidth]{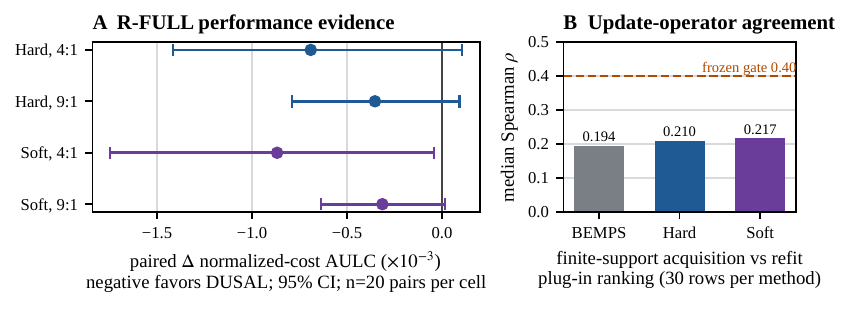}
\caption{R-FULL and update-sensitivity evidence. \textbf{Left:}
the four paired realized-cost \acs{aulc} effects from
Table~\ref{tab:rfull-primary}; negative values favor \method{} and bars are
marginal, multiplicity-unadjusted paired-bootstrap 95\% intervals. Family-wise
decisions use the Holm values in Table~\ref{tab:rfull-primary}. \textbf{Right:}
median Spearman agreement between
the exact finite-support acquisition ranking and the converged-refit Bregman
plug-in displacement ranking for \acs{bemps}, Hard, and Soft, aggregated over three
audited tasks and ten seeds per task. The dashed line is the frozen $0.40$
overall gate. The audit is provenance-valid but classified
\textsc{posterior-sensitive}; a passed integrity audit is not a passed
agreement gate, and this panel does not estimate refit expected score gain.}
\label{fig:corrected-evidence}
\end{figure}

\subsection{Retrospective matched-loss factorial under two estimands}
\label{app:matched-loss-two-estimands}

Table~\ref{tab:hard-factorial-realized-by-dataset} summarizes ten current
Bayes-value benchmarks, including \acs{ade}, using held-out normalized
realized-cost \acs{aulc}. The retrospective study crossed acquisition
$\{\text{\acs{bemps}},\text{Hard}\}$ with either \acs{ce} training or the
\acf{bh}. Its four cells are A: \acs{bemps}+\acs{ce}, B: Hard+\acs{ce},
C: \acs{bemps}+\acs{bh}, and D: Hard+\acs{bh}. Thus B--A holds \acs{ce}
fixed, while D--C holds \acs{bh} fixed; A versus C and B versus D instead
change the training loss while holding acquisition fixed. As
noted in Section~\ref{app:training-loss-corrections}, \acs{bh} has the same gradient
as quadratic/Brier training almost everywhere and is not evidence for a smooth
utility-dependent Hard training gradient. The displayed S: Soft+\acs{ce} arm comes
from the separately frozen 100-run Soft acquisition extension at $\tau=0.1$;
it is not a fifth factorial cell and reuses A as its matched control. A--D
contain 400 runs and S contains 100, with the same ten seeds per displayed
cell. Because the outcome-identified endpoint was reconstructed after these
artifacts were observed, both tables are descriptive, not confirmatory.

\begin{table}[!t]
\centering
\caption{Cross-dataset current Bayes-value results: retrospective held-out
normalized realized-cost \acs{aulc} by dataset and setting (lower is better).
Entries are mean $\pm$ sample standard deviation over ten matched seeds.  Bold
and underlining mark the lowest and second-lowest unrounded means within each
dataset; these are descriptive ranks, not significance claims.  The endpoint
was adopted after the artifacts were observed, so the table does not establish
confirmatory superiority.}
\label{tab:hard-factorial-realized-by-dataset}
\tiny
\begin{adjustbox}{max width=\linewidth}
\begin{tabular}{@{}lccccc@{}}
\toprule
Dataset & A: \acs{bemps}+\acs{ce} & \hardsetting{B: Hard+\acs{ce}} & C: \acs{bemps}+\acs{bh} & \hardsetting{D: Hard+\acs{bh}} & \softsetting{S: Soft+\acs{ce}} \\
\midrule
\acs{ade} & $\num{hf.ade.realized.A}$ & $\num{hf.ade.realized.B}$ & $\bestcell{\num{hf.ade.realized.C}}$ & $\secondcell{\num{hf.ade.realized.D}}$ & $\num{hf.ade.realized.S}$ \\
BloodMNIST & $\num{hf.bloodmnist.realized.A}$ & $\num{hf.bloodmnist.realized.B}$ & $\secondcell{\num{hf.bloodmnist.realized.C}}$ & $\bestcell{\num{hf.bloodmnist.realized.D}}$ & $\num{hf.bloodmnist.realized.S}$ \\
BreastMNIST & $\num{hf.breastmnist.realized.A}$ & $\secondcell{\num{hf.breastmnist.realized.B}}$ & $\num{hf.breastmnist.realized.C}$ & $\num{hf.breastmnist.realized.D}$ & $\bestcell{\num{hf.breastmnist.realized.S}}$ \\
DermaMNIST & $\num{hf.dermamnist.realized.A}$ & $\num{hf.dermamnist.realized.B}$ & $\bestcell{\num{hf.dermamnist.realized.C}}$ & $\secondcell{\num{hf.dermamnist.realized.D}}$ & $\num{hf.dermamnist.realized.S}$ \\
ISIC2020 & $\bestcell{\num{hf.isic2020.realized.A}}$ & $\secondcell{\num{hf.isic2020.realized.B}}$ & $\num{hf.isic2020.realized.C}$ & $\num{hf.isic2020.realized.D}$ & $\num{hf.isic2020.realized.S}$ \\
MedAbstracts & $\num{hf.medabstracts.realized.A}$ & $\num{hf.medabstracts.realized.B}$ & $\secondcell{\num{hf.medabstracts.realized.C}}$ & $\bestcell{\num{hf.medabstracts.realized.D}}$ & $\num{hf.medabstracts.realized.S}$ \\
OCTMNIST & $\num{hf.octmnist.realized.A}$ & $\bestcell{\num{hf.octmnist.realized.B}}$ & $\num{hf.octmnist.realized.C}$ & $\num{hf.octmnist.realized.D}$ & $\secondcell{\num{hf.octmnist.realized.S}}$ \\
PathMNIST & $\num{hf.pathmnist.realized.A}$ & $\num{hf.pathmnist.realized.B}$ & $\bestcell{\num{hf.pathmnist.realized.C}}$ & $\secondcell{\num{hf.pathmnist.realized.D}}$ & $\num{hf.pathmnist.realized.S}$ \\
PneumoniaMNIST & $\num{hf.pneumoniamnist.realized.A}$ & $\num{hf.pneumoniamnist.realized.B}$ & $\bestcell{\num{hf.pneumoniamnist.realized.C}}$ & $\num{hf.pneumoniamnist.realized.D}$ & $\secondcell{\num{hf.pneumoniamnist.realized.S}}$ \\
RetinaMNIST & $\secondcell{\num{hf.retinamnist.realized.A}}$ & $\num{hf.retinamnist.realized.B}$ & $\num{hf.retinamnist.realized.C}$ & $\num{hf.retinamnist.realized.D}$ & $\bestcell{\num{hf.retinamnist.realized.S}}$ \\
\bottomrule
\end{tabular}
\end{adjustbox}
\end{table}

\begin{table}[!t]
\centering
\caption{Historical fully-supervised-reference action-regret \acs{aulc} for the same
trajectories and settings (lower is better).  Each value measures the regret
of the model-selected action relative to the action selected by a separately
trained fully supervised \acs{ce} predictive, normalized by the decision scale.
That predictive is neither the true $p^*(y\mid x)$ nor an observed clinical
outcome, so this is a model-relative diagnostic rather than population or
clinical regret. Entries follow
Table~\ref{tab:hard-factorial-realized-by-dataset}.}
\label{tab:hard-factorial-reference-by-dataset}
\tiny
\begin{adjustbox}{max width=\linewidth}
\begin{tabular}{@{}lccccc@{}}
\toprule
Dataset & A: \acs{bemps}+\acs{ce} & \hardsetting{B: Hard+\acs{ce}} & C: \acs{bemps}+\acs{bh} & \hardsetting{D: Hard+\acs{bh}} & \softsetting{S: Soft+\acs{ce}} \\
\midrule
\acs{ade} & $\num{hf.ade.reference.A}$ & $\num{hf.ade.reference.B}$ & $\bestcell{\num{hf.ade.reference.C}}$ & $\secondcell{\num{hf.ade.reference.D}}$ & $\num{hf.ade.reference.S}$ \\
BloodMNIST & $\num{hf.bloodmnist.reference.A}$ & $\num{hf.bloodmnist.reference.B}$ & $\secondcell{\num{hf.bloodmnist.reference.C}}$ & $\bestcell{\num{hf.bloodmnist.reference.D}}$ & $\num{hf.bloodmnist.reference.S}$ \\
BreastMNIST & $\num{hf.breastmnist.reference.A}$ & $\secondcell{\num{hf.breastmnist.reference.B}}$ & $\num{hf.breastmnist.reference.C}$ & $\num{hf.breastmnist.reference.D}$ & $\bestcell{\num{hf.breastmnist.reference.S}}$ \\
DermaMNIST & $\bestcell{\num{hf.dermamnist.reference.A}}$ & $\num{hf.dermamnist.reference.B}$ & $\num{hf.dermamnist.reference.C}$ & $\secondcell{\num{hf.dermamnist.reference.D}}$ & $\num{hf.dermamnist.reference.S}$ \\
ISIC2020 & $\num{hf.isic2020.reference.A}$ & $\bestcell{\num{hf.isic2020.reference.B}}$ & $\num{hf.isic2020.reference.C}$ & $\num{hf.isic2020.reference.D}$ & $\secondcell{\num{hf.isic2020.reference.S}}$ \\
MedAbstracts & $\num{hf.medabstracts.reference.A}$ & $\num{hf.medabstracts.reference.B}$ & $\secondcell{\num{hf.medabstracts.reference.C}}$ & $\bestcell{\num{hf.medabstracts.reference.D}}$ & $\num{hf.medabstracts.reference.S}$ \\
OCTMNIST & $\num{hf.octmnist.reference.A}$ & $\num{hf.octmnist.reference.B}$ & $\secondcell{\num{hf.octmnist.reference.C}}$ & $\bestcell{\num{hf.octmnist.reference.D}}$ & $\num{hf.octmnist.reference.S}$ \\
PathMNIST & $\num{hf.pathmnist.reference.A}$ & $\num{hf.pathmnist.reference.B}$ & $\bestcell{\num{hf.pathmnist.reference.C}}$ & $\secondcell{\num{hf.pathmnist.reference.D}}$ & $\num{hf.pathmnist.reference.S}$ \\
PneumoniaMNIST & $\num{hf.pneumoniamnist.reference.A}$ & $\num{hf.pneumoniamnist.reference.B}$ & $\secondcell{\num{hf.pneumoniamnist.reference.C}}$ & $\bestcell{\num{hf.pneumoniamnist.reference.D}}$ & $\num{hf.pneumoniamnist.reference.S}$ \\
RetinaMNIST & $\num{hf.retinamnist.reference.A}$ & $\num{hf.retinamnist.reference.B}$ & $\bestcell{\num{hf.retinamnist.reference.C}}$ & $\secondcell{\num{hf.retinamnist.reference.D}}$ & $\num{hf.retinamnist.reference.S}$ \\
\bottomrule
\end{tabular}
\end{adjustbox}
\end{table}

The lowest descriptive mean varies across datasets and settings; no one arm
dominates this retrospective overview. Tables~\ref{tab:hard-factorial-realized-by-dataset}
and~\ref{tab:hard-factorial-reference-by-dataset} summarize the same
trajectories, not independent replications.  The leading two descriptive ranks
change between estimands on DermaMNIST, ISIC2020, OCTMNIST, PneumoniaMNIST, and
RetinaMNIST. The outcome-based realized-cost endpoint and the model-relative
reference-action diagnostic therefore answer different questions.

\subsection{Retrospective R-CORE analysis}

R-CORE's frozen endpoint used the fully supervised reference-model proxy. The
240 raw artifacts are complete; the recorded ``blocked'' state came from an
analysis import failure, not a failed scientific audit. We reconstructed the
outcome-identified endpoint from every stored round. Because that correction
was made after observing the artifacts, Table~\ref{tab:rcore-absolute} is
descriptive, and the paired tests are two-sided rather than a new superiority
family.

\begin{table}[!t]
\centering
\caption{R-CORE retrospective normalized realized-cost \acs{aulc}, mean $\pm$
standard deviation over 20 seeds. All arms use \acs{ce}. Lower is better. These
absolute summaries include every frozen arm and do not confer confirmatory
status on the corrected endpoint.}
\label{tab:rcore-absolute}
\small
\begin{adjustbox}{max width=\linewidth}
\begin{tabular}{@{}lrrrrrr@{}}
\toprule
Task & Random & Entropy & \acs{bald} & \acs{bemps} & Hard & Soft \\
\midrule
Breast U2 & $.15345\pm.03850$ & $.12970\pm.02109$ & $.13182\pm.02810$ & $.13647\pm.01910$ & $.14022\pm.01950$ & $.13623\pm.01680$ \\
Retina U3 & $.08616\pm.00724$ & $.08975\pm.01120$ & $.08963\pm.00732$ & $.09067\pm.00986$ & $.09038\pm.00802$ & $.09083\pm.00759$ \\
\bottomrule
\end{tabular}
\end{adjustbox}
\end{table}

Against \acs{bemps}, Hard's paired mean differences are $+0.003752$ on Breast
(95\% \acs{ci} $[-0.007326,0.014258]$) and $-0.000293$ on Retina
($[-0.002017,0.001464]$). Soft's are $-0.000241$
($[-0.010172,0.010218]$) and $+0.000155$
($[-0.002026,0.002431]$), respectively. All retrospective Holm-adjusted
two-sided sign-flip values equal 1.0. The Breast Hard contrast changes
direction relative to the old reference-predictive proxy, illustrating why the
proxy cannot be treated as the public-data estimand. On Retina U3, random
sampling has the lowest descriptive mean among all six arms. On Breast U2,
entropy sampling has the lowest mean and Hard the second-highest. These
differences are unresolved at this seed count: the Breast paired-difference
standard deviation implies a relative \acs{mde} near 10\% at 20 seeds. The
table therefore establishes neither a reliable ranking of the six methods
nor an advantage of \acs{bemps} over these simpler controls.

\subsection{Historical raw-calibration gains: a distinct training-pipeline finding}
\label{app:legacy-calibration}

\paragraph{Historical pipeline.}
The earliest diagonal-quadratic pipeline produced lower raw calibration error
on several datasets. We report this observation separately from the current
acquisition tests and call the archived pipeline \emph{Legacy-Q}. It uses the superseded
diagonal-quadratic acquisition and a weighted quadratic proper-score training
loss ($\lambda_{\rm acq}=1$, $\lambda_{\rm loss}=2$). Its comparators are
random acquisition with CE, quadratic \acs{bemps} with CE, and \acs{bemps}
with class-weighted CE. The comparison therefore changes training as well as
acquisition; the observed calibration gap cannot be assigned to acquisition
alone. Both unweighted CE and Brier scoring are strictly proper, so this is
not a proper-versus-improper explanation of the CE comparison.

\paragraph{Endpoint and retrospective reconstruction.}
We use all ten datasets from the original core suite and the intersection of
available seeds across the four specified arms within each dataset
(\num{legacycal.core.nruns} runs). Extra runs in only one arm do not enlarge
its effective sample. Raw top-label \acs{ece} uses the ensemble-mean
prediction: with 15 equal-width confidence bins, it is the sum of bin mass
times the absolute difference between bin accuracy and mean confidence. No
post-hoc calibration is applied. Each trajectory's ECE AULC is its trapezoidal
integral over labelled-set size divided by the budget span; the final-round
ECE is a separate endpoint. We reconstruct the former from all saved round
metrics and replay the latter from saved predictions.

\paragraph{Calibration improves during learning, but not on every task or endpoint.}
Legacy-Q has lower mean ECE AULC than \acs{bemps}+CE on
\num{legacycal.aulc.lower_count} of \num{legacycal.datasets} datasets
(Table~\ref{tab:legacy-ece-aulc}). The reductions on PathMNIST, DermaMNIST,
and \acs{ade} are respectively \num{legacycal.pathmnist.aulc.redpct}\%,
\num{legacycal.dermamnist.aulc.redpct}\%, and
\num{legacycal.ade.aulc.redpct}\% relative to the paired baseline mean.
These quantify observed differences in raw confidence--accuracy
agreement, not percentage-point changes in predictive accuracy. The final
endpoint favors Legacy-Q on \num{legacycal.final.lower_count} datasets;
Table~\ref{tab:legacy-ece-final} retains every dataset and all four arms,
including reversals. Figure~\ref{fig:legacy-calibration} directly compares
the two endpoints without choosing the more favorable one for each dataset.

\begin{table}[!t]
\centering
\caption{Historical raw ECE AULC, not current Bayes-value acquisition.
Entries are mean $\pm$ sample standard deviation over the common seeds shown
in $n$; lower is better. Random/\acs{bemps} use CE, WCE is \acs{bemps}
with class-weighted CE, and Legacy-Q uses the archived weighted quadratic
training loss. Bold denotes the lowest unrounded mean among these four
pipelines within a row, not significance or superiority to all training
objectives. Relative reduction is
$100(\overline{\mathrm{BEMPS}}-\overline{\mathrm{Legacy\mbox{-}Q}})/
\overline{\mathrm{BEMPS}}$; negative means worse. Executable-source identity
is unverified for this historical corpus.}
\label{tab:legacy-ece-aulc}
\footnotesize
\begin{adjustbox}{max width=\linewidth}
\begin{tabular}{@{}lrrrrrr@{}}
\toprule
Dataset & $n$ & Random+CE & \acs{bemps}+CE & WCE & Legacy-Q & Reduction (\%) \\
\midrule
PathMNIST & \num{legacycal.pathmnist.n} & $\num{legacycal.pathmnist.random.aulc.cell}$ & $\num{legacycal.pathmnist.bemps.aulc.cell}$ & $\num{legacycal.pathmnist.wce.aulc.cell}$ & $\num{legacycal.pathmnist.legacy.aulc.cell}$ & $\num{legacycal.pathmnist.aulc.redpct}$ \\
OCTMNIST & \num{legacycal.octmnist.n} & $\num{legacycal.octmnist.random.aulc.cell}$ & $\num{legacycal.octmnist.bemps.aulc.cell}$ & $\num{legacycal.octmnist.wce.aulc.cell}$ & $\num{legacycal.octmnist.legacy.aulc.cell}$ & $\num{legacycal.octmnist.aulc.redpct}$ \\
DermaMNIST & \num{legacycal.dermamnist.n} & $\num{legacycal.dermamnist.random.aulc.cell}$ & $\num{legacycal.dermamnist.bemps.aulc.cell}$ & $\num{legacycal.dermamnist.wce.aulc.cell}$ & $\num{legacycal.dermamnist.legacy.aulc.cell}$ & $\num{legacycal.dermamnist.aulc.redpct}$ \\
BloodMNIST & \num{legacycal.bloodmnist.n} & $\num{legacycal.bloodmnist.random.aulc.cell}$ & $\num{legacycal.bloodmnist.bemps.aulc.cell}$ & $\num{legacycal.bloodmnist.wce.aulc.cell}$ & $\num{legacycal.bloodmnist.legacy.aulc.cell}$ & $\num{legacycal.bloodmnist.aulc.redpct}$ \\
RetinaMNIST & \num{legacycal.retinamnist.n} & $\num{legacycal.retinamnist.random.aulc.cell}$ & $\num{legacycal.retinamnist.bemps.aulc.cell}$ & $\num{legacycal.retinamnist.wce.aulc.cell}$ & $\num{legacycal.retinamnist.legacy.aulc.cell}$ & $\num{legacycal.retinamnist.aulc.redpct}$ \\
BreastMNIST & \num{legacycal.breastmnist.n} & $\num{legacycal.breastmnist.random.aulc.cell}$ & $\num{legacycal.breastmnist.bemps.aulc.cell}$ & $\num{legacycal.breastmnist.wce.aulc.cell}$ & $\num{legacycal.breastmnist.legacy.aulc.cell}$ & $\num{legacycal.breastmnist.aulc.redpct}$ \\
ISIC2020 & \num{legacycal.isic2020.n} & $\num{legacycal.isic2020.random.aulc.cell}$ & $\num{legacycal.isic2020.bemps.aulc.cell}$ & $\num{legacycal.isic2020.wce.aulc.cell}$ & $\num{legacycal.isic2020.legacy.aulc.cell}$ & $\num{legacycal.isic2020.aulc.redpct}$ \\
PneumoniaMNIST & \num{legacycal.pneumoniamnist.n} & $\num{legacycal.pneumoniamnist.random.aulc.cell}$ & $\num{legacycal.pneumoniamnist.bemps.aulc.cell}$ & $\num{legacycal.pneumoniamnist.wce.aulc.cell}$ & $\num{legacycal.pneumoniamnist.legacy.aulc.cell}$ & $\num{legacycal.pneumoniamnist.aulc.redpct}$ \\
\acs{ade} & \num{legacycal.ade.n} & $\num{legacycal.ade.random.aulc.cell}$ & $\num{legacycal.ade.bemps.aulc.cell}$ & $\num{legacycal.ade.wce.aulc.cell}$ & $\num{legacycal.ade.legacy.aulc.cell}$ & $\num{legacycal.ade.aulc.redpct}$ \\
MedAbstracts & \num{legacycal.medabstracts.n} & $\num{legacycal.medabstracts.random.aulc.cell}$ & $\num{legacycal.medabstracts.bemps.aulc.cell}$ & $\num{legacycal.medabstracts.wce.aulc.cell}$ & $\num{legacycal.medabstracts.legacy.aulc.cell}$ & $\num{legacycal.medabstracts.aulc.redpct}$ \\
\bottomrule
\end{tabular}
\end{adjustbox}
\end{table}

\begin{table}[!t]
\centering
\caption{Historical final-round raw ECE on exactly the same runs and common
seeds as Table~\ref{tab:legacy-ece-aulc}. Mean $\pm$ sample standard deviation;
lower is better. Bold is a within-row descriptive rank among four pipelines,
not an inferential claim. This table reports the terminal prediction, whereas
the preceding table summarizes calibration throughout the label budget.}
\label{tab:legacy-ece-final}
\footnotesize
\begin{adjustbox}{max width=\linewidth}
\begin{tabular}{@{}lrrrrr@{}}
\toprule
Dataset & Random+CE & \acs{bemps}+CE & WCE & Legacy-Q & Reduction (\%) \\
\midrule
PathMNIST & $\num{legacycal.pathmnist.random.final.cell}$ & $\num{legacycal.pathmnist.bemps.final.cell}$ & $\num{legacycal.pathmnist.wce.final.cell}$ & $\num{legacycal.pathmnist.legacy.final.cell}$ & $\num{legacycal.pathmnist.final.redpct}$ \\
OCTMNIST & $\num{legacycal.octmnist.random.final.cell}$ & $\num{legacycal.octmnist.bemps.final.cell}$ & $\num{legacycal.octmnist.wce.final.cell}$ & $\num{legacycal.octmnist.legacy.final.cell}$ & $\num{legacycal.octmnist.final.redpct}$ \\
DermaMNIST & $\num{legacycal.dermamnist.random.final.cell}$ & $\num{legacycal.dermamnist.bemps.final.cell}$ & $\num{legacycal.dermamnist.wce.final.cell}$ & $\num{legacycal.dermamnist.legacy.final.cell}$ & $\num{legacycal.dermamnist.final.redpct}$ \\
BloodMNIST & $\num{legacycal.bloodmnist.random.final.cell}$ & $\num{legacycal.bloodmnist.bemps.final.cell}$ & $\num{legacycal.bloodmnist.wce.final.cell}$ & $\num{legacycal.bloodmnist.legacy.final.cell}$ & $\num{legacycal.bloodmnist.final.redpct}$ \\
RetinaMNIST & $\num{legacycal.retinamnist.random.final.cell}$ & $\num{legacycal.retinamnist.bemps.final.cell}$ & $\num{legacycal.retinamnist.wce.final.cell}$ & $\num{legacycal.retinamnist.legacy.final.cell}$ & $\num{legacycal.retinamnist.final.redpct}$ \\
BreastMNIST & $\num{legacycal.breastmnist.random.final.cell}$ & $\num{legacycal.breastmnist.bemps.final.cell}$ & $\num{legacycal.breastmnist.wce.final.cell}$ & $\num{legacycal.breastmnist.legacy.final.cell}$ & $\num{legacycal.breastmnist.final.redpct}$ \\
ISIC2020 & $\num{legacycal.isic2020.random.final.cell}$ & $\num{legacycal.isic2020.bemps.final.cell}$ & $\num{legacycal.isic2020.wce.final.cell}$ & $\num{legacycal.isic2020.legacy.final.cell}$ & $\num{legacycal.isic2020.final.redpct}$ \\
PneumoniaMNIST & $\num{legacycal.pneumoniamnist.random.final.cell}$ & $\num{legacycal.pneumoniamnist.bemps.final.cell}$ & $\num{legacycal.pneumoniamnist.wce.final.cell}$ & $\num{legacycal.pneumoniamnist.legacy.final.cell}$ & $\num{legacycal.pneumoniamnist.final.redpct}$ \\
\acs{ade} & $\num{legacycal.ade.random.final.cell}$ & $\num{legacycal.ade.bemps.final.cell}$ & $\num{legacycal.ade.wce.final.cell}$ & $\num{legacycal.ade.legacy.final.cell}$ & $\num{legacycal.ade.final.redpct}$ \\
MedAbstracts & $\num{legacycal.medabstracts.random.final.cell}$ & $\num{legacycal.medabstracts.bemps.final.cell}$ & $\num{legacycal.medabstracts.wce.final.cell}$ & $\num{legacycal.medabstracts.legacy.final.cell}$ & $\num{legacycal.medabstracts.final.redpct}$ \\
\bottomrule
\end{tabular}
\end{adjustbox}
\end{table}

\begin{figure}[!t]
\centering
\includegraphics[width=\linewidth]{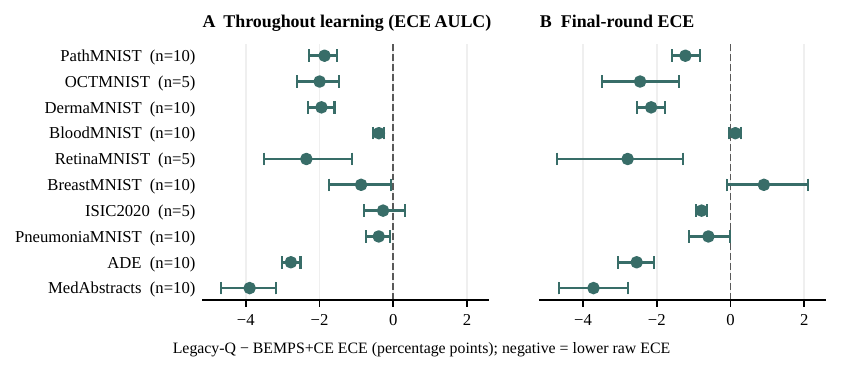}
\caption{Historical raw-calibration differences across all ten core datasets.
Points are Legacy-Q minus \acs{bemps}+CE ECE in percentage points
($100\Delta$, not relative reduction); negative favors Legacy-Q.
The panels separate budget-normalized AULC from final-round ECE. Error bars
are post-hoc marginal 95\% paired-seed bootstrap intervals (40,000 resamples),
conditional on the recorded test cohorts. They do not adjust for multiplicity
or quantify historical environment/source uncertainty, and are not current
Hard/Soft efficacy tests. Dataset order is fixed across panels, not ranked by
effect size.}
\label{fig:legacy-calibration}
\end{figure}

\paragraph{Recorded training and acquisition controls.}
The archived component controls hold either the acquisition or the training
objective fixed in their recorded configurations
(Table~\ref{tab:legacy-ece-controls}). On PathMNIST, \acs{bemps}+CE and
Legacy-Q acquisition+CE yield ECE AULCs
$\num{legacycal.decomp.pathmnist.bemps.aulc.mean}$ and
$\num{legacycal.decomp.pathmnist.dace.aulc.mean}$, whereas switching to the
legacy loss at fixed \acs{bemps} acquisition yields
$\num{legacycal.decomp.pathmnist.badl.aulc.mean}$. This supports reading the
historical result as a training-pipeline calibration finding rather than a
large acquisition effect. The weighted-quadratic versus unweighted-Brier
contrast has mixed directions across tasks: the result is not evidence that
utility curvature uniquely improves calibration. These are retrospective
contrasts of recorded runs, not source-verified causal components.

\begin{table}[!t]
\centering
\caption{Historical ECE AULC controls on common seeds within each dataset.
Entries are paired mean differences; negative means lower ECE. ``Acq@CE''
switches \acs{bemps} to legacy acquisition with CE fixed; ``Acq@QL'' makes
the same switch with the legacy quadratic loss (QL) fixed. ``QL--CE'' compares
QL with CE at fixed \acs{bemps} acquisition. ``QL--Brier'' changes
training curvature from $\lambda_{\rm loss}=0$ to 2 under legacy acquisition.
The last column is not a Hard/Soft comparison. Source identity remains
unverified; no cell is promoted to a new significant or causal effect.}
\label{tab:legacy-ece-controls}
\footnotesize
\begin{tabular}{@{}lrrrr@{}}
\toprule
Dataset & Acq@CE & Acq@QL & QL--CE & QL--Brier \\
\midrule
PathMNIST & $\num{legacycal.decomp.pathmnist.acq_ce.aulc.delta}$ & $\num{legacycal.decomp.pathmnist.acq_dl.aulc.delta}$ & $\num{legacycal.decomp.pathmnist.loss_bemps.aulc.delta}$ & $\num{legacycal.decomp.pathmnist.curvature.aulc.delta}$ \\
OCTMNIST & $\num{legacycal.decomp.octmnist.acq_ce.aulc.delta}$ & $\num{legacycal.decomp.octmnist.acq_dl.aulc.delta}$ & $\num{legacycal.decomp.octmnist.loss_bemps.aulc.delta}$ & $\num{legacycal.decomp.octmnist.curvature.aulc.delta}$ \\
DermaMNIST & $\num{legacycal.decomp.dermamnist.acq_ce.aulc.delta}$ & $\num{legacycal.decomp.dermamnist.acq_dl.aulc.delta}$ & $\num{legacycal.decomp.dermamnist.loss_bemps.aulc.delta}$ & $\num{legacycal.decomp.dermamnist.curvature.aulc.delta}$ \\
BloodMNIST & $\num{legacycal.decomp.bloodmnist.acq_ce.aulc.delta}$ & $\num{legacycal.decomp.bloodmnist.acq_dl.aulc.delta}$ & $\num{legacycal.decomp.bloodmnist.loss_bemps.aulc.delta}$ & $\num{legacycal.decomp.bloodmnist.curvature.aulc.delta}$ \\
RetinaMNIST & $\num{legacycal.decomp.retinamnist.acq_ce.aulc.delta}$ & $\num{legacycal.decomp.retinamnist.acq_dl.aulc.delta}$ & $\num{legacycal.decomp.retinamnist.loss_bemps.aulc.delta}$ & $\num{legacycal.decomp.retinamnist.curvature.aulc.delta}$ \\
BreastMNIST & $\num{legacycal.decomp.breastmnist.acq_ce.aulc.delta}$ & $\num{legacycal.decomp.breastmnist.acq_dl.aulc.delta}$ & $\num{legacycal.decomp.breastmnist.loss_bemps.aulc.delta}$ & $\num{legacycal.decomp.breastmnist.curvature.aulc.delta}$ \\
ISIC2020 & $\num{legacycal.decomp.isic2020.acq_ce.aulc.delta}$ & $\num{legacycal.decomp.isic2020.acq_dl.aulc.delta}$ & $\num{legacycal.decomp.isic2020.loss_bemps.aulc.delta}$ & $\num{legacycal.decomp.isic2020.curvature.aulc.delta}$ \\
PneumoniaMNIST & $\num{legacycal.decomp.pneumoniamnist.acq_ce.aulc.delta}$ & $\num{legacycal.decomp.pneumoniamnist.acq_dl.aulc.delta}$ & $\num{legacycal.decomp.pneumoniamnist.loss_bemps.aulc.delta}$ & $\num{legacycal.decomp.pneumoniamnist.curvature.aulc.delta}$ \\
\acs{ade} & $\num{legacycal.decomp.ade.acq_ce.aulc.delta}$ & $\num{legacycal.decomp.ade.acq_dl.aulc.delta}$ & $\num{legacycal.decomp.ade.loss_bemps.aulc.delta}$ & $\num{legacycal.decomp.ade.curvature.aulc.delta}$ \\
MedAbstracts & $\num{legacycal.decomp.medabstracts.acq_ce.aulc.delta}$ & $\num{legacycal.decomp.medabstracts.acq_dl.aulc.delta}$ & $\num{legacycal.decomp.medabstracts.loss_bemps.aulc.delta}$ & $\num{legacycal.decomp.medabstracts.curvature.aulc.delta}$ \\
\bottomrule
\end{tabular}
\end{table}

\paragraph{Interpretation.}
When a workflow consumes probabilities without a separate recalibration step,
raw confidence--accuracy agreement is a distinct empirical objective from
acquisition efficiency or realized decision cost. The archived results show
that training-objective choice can accompany appreciable improvements in that
quantity; they motivate testing training and acquisition as separate components.
Top-label ECE alone does not establish class-specific calibration, lower
false-negative rates, or clinical benefit. Nor do these tables establish
superiority to all training losses or to a properly held-out recalibrated
baseline. Earlier evaluation-set-fitted foils do not provide that comparison.

\paragraph{Provenance boundary.}
All historical numbers here are retrospective. Stored configuration fields
identify the intended pipeline, but the original records lack a verifiable
source-commit/content-fingerprint pair; matching round-0 metrics cannot repair
that omission. Recorded worker/configuration differences also preclude treating
every historical contrast as a fully controlled intervention. The new script
\texttt{scripts/gen\_numbers\_legacy\_calibration.py} records present-day
result/prediction hashes and recomputes the metrics; this verifies numerical
reconstruction, not execution provenance. We retain the raw-ECE results as
historical observations without carrying over their earlier significance
labels or treating them as evidence for the current method.

\subsection{Training-loss and mechanism-diagnostic corrections}
\label{app:training-loss-corrections}

The literal Hard Bayes-value Savage loss contains an action-dependent affine
term, but its gradient with respect to predicted probabilities equals the
quadratic/Brier gradient almost everywhere. Consequently the historical
Hard-factorial C/D arms test Brier-like versus \acs{ce} training; they do not identify
a utility-tailored Hard training gradient or a ``complete utility-tailored
pipeline.'' Soft's utility-dependent curvature permits a differentiable,
matched training-loss experiment in future work.

Hard and Soft diagnostics must also remain semantically disjoint. For Hard,
the non-base acquisition contribution is literal \acs{evsi} and licenses
$\Reg_U(q;p)\leq(\Ldec/\lambda)D_{H,U,\lambda}(p,q)$. For finite-temperature
Soft, the contribution is $\lambda\tau\KL$ between soft action
distributions; it is neither clinical regret nor \acs{evsi}, and the Hard sharp bound
does not apply. Hypothetical outcomes are enumerated exactly. Reference
uncertainty is therefore computed across the $R$ reference units after summing
over outcomes. Uniform cohorts use the ordinary reference-unit \acf{se};
future boundary-mixture cohorts use the mixture ratio estimator's influence
function, while Kish effective sample size is descriptive only. The old
$K\times R$ pseudo-sample \acs{se} was anticonservative. Historical
Soft \texttt{evsi\_*} labels and Hard/Soft \texttt{frac\_pos}/\acs{se} values are not
pooled with corrected diagnostics; the round-0 \acs{evsi} share and activation
rate of Table~\ref{tab:eshare-sel} are computed from stored acquisition traces
and do not require the unstored per-round member predictives.

For the same fixed-potential reason, an automatically calibrated Soft
temperature is resolved from the initial posterior/reference cohort once and
then frozen for the run. Re-solving $\tau$ each round would define a changing
potential $G_n$ and fall outside the acquisition and convergence statements.
All historical $\tau$ sweeps remain exploratory sensitivity analyses; no
temperature is selected after inspection. The cost-search and confirmation
manifests fixed $\tau=0.05$ before execution.

\FloatBarrier
\section{Evidence and Reproducibility}
\label{app:provenance}
\subsection{Artifact verification and study scope}

Table~\ref{tab:evidence-ledger} reports the checks recorded for each study.
For the current Bayes-value method, these checks required the full-row
implementation in the recorded source revision and agreement with the
manifest on method, score, cost orientation, label schedule, posterior
policy, reference cohort and code fingerprint. They did not test sentence
independence across \acs{ade} partitions (Appendix~\ref{app:data}).
The original \acs{ade} cache and complete grouped-action cost tables were
unavailable for independent rechecking in this revision
(Appendix~\ref{sec:exp-grouped}). The historical calibration analysis reconstructs recorded
metrics but cannot verify the original executable source. We report it as
evidence about the earlier pipeline, separate from current acquisition results.

\begin{table}[!t]
\centering
\caption{Study inventory and verification status. ``PASS'' records that the declared
files and numerical identities passed the original study checks; inferential status
is reported separately. The 2,000
historical current Bayes-value trajectories can be re-expressed on held-out
realized cost without \acf{gpu} reruns. The 3,225 legacy artifacts use
superseded score maps, mixed protocols, or inadequate executable provenance and
are excluded from current-method claims.}
\label{tab:evidence-ledger}
\scriptsize
\begin{adjustbox}{max width=\linewidth}
\begin{tabular}{@{}p{.28\linewidth}rrlp{.36\linewidth}@{}}
\toprule
Corpus & Units & Artifacts & Audit/role & Licensed conclusion \\
\midrule
Exact mechanisms E0--E4 & $\num{exact.e0e4.units}$ & 1 & PASS, exact & Algebra, invariances, and constructed rankings \\
Finite-world/selector E5--E6/P3 & \num{exact.extension.rows} rows & 1 & PASS, constructed & Prediction--decision trade-off, full-row policies, artificial batch coverage \\
Cost discovery (validation only) & \num{disc.nseeds} paired seeds, \num{disc.ncells} cells & \num{disc.nruns} & PASS; exploratory selection, test sealed & Per-dataset cost selection; no test-set claim \\
Fresh-seed confirmation & \num{conf.npairs} paired seeds, \num{conf.family} contrasts & \num{conf.nartifacts} & PASS; primary Holm family & \num{conf.supported}/\num{conf.family} supported; bounded null; no-rescue rule in force \\
$\lambda$ mechanism studies & 20+80 paired seeds & \num{lam.ade.nruns}+\num{lam.breast.nruns} & registered exploratory; separate environment & No reproducible improvement in two registered Hard-weight studies; never pooled with the family \\
R-FULL Pneumonia replication & 20 paired seeds & 120 & PASS integrity; Hard 0/2, Soft 0/2 & Favorable point estimates at 20 seeds; not sustained at 80 \\
Binary replication with controls & \num{bpc.n} paired seeds, 3 tasks & \num{bpc.nruns} & PASS; separate Holm family & \num{bpc.supported}/\num{bpc.family} supported; confirmed positive-control benefit on two of three tasks \\
Multi-action confirmation & \num{ga.blood.n}, \num{ga.path.n} paired seeds & \num{ga.nruns} & PASS; separate Holm family & \num{ga.supported}/\num{ga.family} supported; similar outcomes under wrong-table and true-table acquisition \\
Laplace-posterior confirmation & \num{fa.blood.n}, \num{fa.ade.n}, \num{fa.path.n} paired seeds & \num{fa.nruns} & PASS; separate Holm family & \num{fa.supported}/\num{fa.family} supported; one task exploratory after its gate \\
Batch rule & \num{div.blood.n}, \num{div.path.n}, \num{div.pneumonia.n}, \num{div.ade.n} paired seeds & \num{div.nruns} & PASS; two Holm families of \num{div.family} & \num{div.supported}/\num{div.family} supported in each; paired with stored top-$b$ runs after reproduction checks \\
Bregman refit sensitivity & 270 rows & 30 blocks & PASS; \textsc{posterior-sensitive} & Plug-in update agreement, not refit acquisition or efficacy \\
Direct-Q refit sensitivity & 360 rows & 30 blocks & PASS; \textsc{refit-mc-sensitive} & Direct potential gain and A/B refit replication; limited to frozen last-layer models \\
Posterior-backend sensitivity & 10 seeds, 3 tasks & \num{find.mc.runs} & PASS; separate Holm family & 0/6 supported; independent execution with disclosed stage-order deviation \\
R-CORE S1 & 20 paired seeds & 240 & PASS; retrospective & Descriptive realized-cost summaries only \\
Hard-factorial & 10 paired seeds, 10 tasks & 400 & PASS; retrospective & Acquisition sensitivity; Hard-score training is Brier-gradient-equivalent \\
Initial Soft and $\tau$ extension & 10 paired seeds, 10 tasks & 100+300 & PASS; exploratory & Temperature sensitivity; no confirmatory replacement \\
Breast and three-task cost sweeps & 20 paired seeds & 300+900 & PASS; exploratory & Cost sensitivity; no post hoc primary \\
Superseded diagonal/mixed corpus & -- & 3,225 & excluded & No current Hard/Soft claim \\
Historical calibration subset & \num{legacycal.datasets} tasks, paired seeds & \num{legacycal.core.nruns} core runs & retrospective; source-unverified & Raw ECE of the earlier pipeline only; additional loss controls in Appendix~\ref{app:legacy-calibration} \\
\bottomrule
\end{tabular}
\end{adjustbox}
\end{table}

The five retrospective studies of the current Bayes-value method contain 2,000 trajectories;
with R-CORE they total 2,240. Every round stores a finite expected utility
(EU), a positive decision scale, and a label budget, so normalized realized-cost
\acs{aulc} is reconstructed as $-\mathrm{EU}/\Ldec$ without refitting. This endpoint
correction was made after those artifacts were observed. Their exhaustive
cell summaries and input-file hashes are recorded in the machine-readable
\texttt{dusal\_current\_bv\_realized\_cost\_reanalysis\_v1} supplement; they
remain exploratory and separate from the frozen confirmation family.
The frozen files contain Python's nonstandard not-a-number (\texttt{NaN}) token for unavailable
ancillary metrics; the audit records all such tokens and separately requires
every quantity consumed by the corrected analysis to be finite.

\subsection{Provenance and rerun boundary}

Table~\ref{tab:provenance} records the code revision and source-content
fingerprint used for each study's runs.

\begin{table}[!t]
\centering
\caption{Key immutable provenance identifiers. Hashes identify executable
content or manifests; mutable coordinator logs and queue state are not
scientific artifacts.}
\label{tab:provenance}
\scriptsize
\begin{adjustbox}{max width=\linewidth}
\begin{tabular}{@{}llll@{}}
\toprule
Corpus & Source commit & Content hash & Manifest/raw/audit SHA-256 prefix \\
\midrule
Exact E0--E4 & \texttt{0edc8ea} & \texttt{2982f8fdf0db698e} & \texttt{5e010bcb82065a73} \\
R-CORE exact/S1 & \texttt{ddd074b} & \texttt{9f79af20404bfbd1} & stored with each audit \\
R-FULL scientific runs & \texttt{bbbc9eb} & \texttt{4966d7d7399501c2} & \texttt{62719c0c7fd61972}/\texttt{f217ebf101f88015} \\
R-FULL analysis recovery & \texttt{81507b3} & \texttt{9e5d8f5e44adabe3} & \texttt{526c572c265a9386}/\texttt{0899f6f374238d60} \\
Update sensitivity & \texttt{bbbc9eb} & \texttt{4966d7d7399501c2} & \texttt{ebcb9b9c4a116652} \\
Cost discovery & \texttt{\num{conf.commit}} & \texttt{\num{conf.fingerprint}} & selection \texttt{\num{disc.selection.sha}} \\
Fresh-seed confirmation & \texttt{\num{conf.commit}} & \texttt{\num{conf.fingerprint}} & manifest \texttt{\num{conf.manifest.sha}}/index \texttt{\num{conf.index.sha}}/audit \texttt{\num{conf.audit.sha}} \\
$\lambda$ studies & \texttt{\num{conf.commit}} (remote checkout) & -- & registered protocol; separate build, never pooled \\
Binary replication, five arms & \texttt{\num{bpc.commit}} & \texttt{\num{bpc.fingerprint}} & report \texttt{analysis/binary\_pc\_v1/final\_report.json} \\
Laplace posterior study & \texttt{\num{fa.commit}} & \texttt{\num{fa.fingerprint}} & report \texttt{analysis/faithful\_v1/final\_report.json} \\
Multi-action confirmation & \texttt{\num{ga.commit}} & \texttt{\num{ga.fingerprint}} & reported with the study \\
Batch rule & \texttt{\num{div.commit}} & \texttt{\num{div.fingerprint}} & same fingerprint as the paired top-$b$ runs \\
\bottomrule
\end{tabular}
\end{adjustbox}
\end{table}

The R-FULL audit matched all 600 per-run scientific files (120 each of
\texttt{result.json}, resolved configuration, prediction sidecar, acquisition
trace, and target-measure sidecar) to the frozen backup checksum index. The
first analysis attempt reported 240 semantic-hash errors because its validator
renormalized already normalized 624-element evaluation weights, changing each
stored value by one floating-point unit before recomputing the byte-level hash.
The recovery validator preserves a persisted, hash-addressed vector after
checking its mass and semantic digest. A length-624 regression and the full test
suite pass; a fresh independent replay returns 120 artifacts and zero errors,
and an independent implementation reproduces every paired statistic. The raw
artifacts and frozen ledger were not modified. Mutable coordinator
state, including its log and \texttt{experiment\_todo.json}, is excluded
from the scientific checksum claim. The cost-search and confirmation stages
index \num{disc.nimmutable} and \num{conf.nimmutable} per-run scientific files
respectively; every number in Tables~\ref{tab:conf-primary},
\ref{tab:disc-sweep}, \ref{tab:conf-bounds}, \ref{tab:eshare-sel},
\ref{tab:lamfree}, \ref{tab:lambda}, and~\ref{tab:lambda-diag} is regenerated
from those artifacts by a deterministic script with fixed bootstrap seeds and
byte-matches the numerical binding file.

The additional E5/P3, posterior-family, initial-batch, error-decomposition, and
direct-Q bindings are regenerated by
\texttt{scripts/gen\_numbers\_findings.py}. It checks the exact trace digest,
all \num{find.mc.artifacts} posterior-family files,
\num{find.op.artifacts} confirmation result/prediction files, and
\num{find.refit.artifacts} direct-Q indexed files. It recomputes E5 AULCs,
the six frozen MC primary tests and four interactions, all initial selections,
the error-component contrasts, and pooled direct-Q medians. The generated
block records source digests and separates post-hoc from frozen analyses;
the original artifacts are unchanged.

Stored held-out utility and decision scales recover realized cost for all
2,240 complete Bayes-value trajectories in the reanalysis without retraining.
Testing full-network update fidelity, utility-based training gradients or
new tasks with externally specified costs requires new runs. Each study
should fix the source revision, manifest, worker and member seeds, and
prospective cost tests, and retain the acquired indices.

\subsection{Reporting checklist}

\textbf{Decision problem.} Specify $H$, its domain and subgradient, Hard
or Soft, both utility tables and their provenance, action meanings,
$\Aeff$, discarded actions, $\Ldec$, tie order, $\lambda$ and $\tau$.
Check invariance to positive rescaling, outcome offsets and redundant actions.

\textbf{Learning protocol.} Record data splits, seeds, query indices,
reference cohort and weights, posterior and update code, candidate sampling,
stopping rule, and acquisition and training times. Distinguish a shared
candidate cap from a method-specific filter and report $k$ and batch size.
Count validation labels used for tuning or calibration in the annotation
budget or report them separately.

\textbf{Convergence.} Document sequential ignorability, progress conditions
and martingale residuals. Theorem~\ref{thm:convergence} does not cover
exhausted pools, approximate updates, nonignorable candidates or batches.

\end{document}